\pdftrailerid{}
\documentclass{egpubl}
\ConferenceSubmission
\usepackage[T1]{fontenc}
\usepackage[utf8]{inputenc}
\usepackage[english]{babel}
\usepackage{dfadobe}
\usepackage{cite}
\BibtexOrBiblatex
\electronicVersion
\PrintedOrElectronic
\usepackage[pdftex]{graphicx}
\usepackage{egweblnk}
\usepackage{amsmath,amssymb,booktabs,tabularx,array}
\usepackage{tikz}
\usetikzlibrary{arrows.meta,positioning,fit,calc,backgrounds}
\ifdefined\NoMicrotype\else\usepackage{microtype}\fi
\usepackage{placeins}
\usepackage{balance}
\definecolor{accent}{RGB}{35,90,98}
\definecolor{pale}{RGB}{238,244,244}
\definecolor{linecolor}{RGB}{165,186,190}
\graphicspath{{figures/}}
\usepackage{url}
\newcommand{\lead}[1]{\par\smallskip\noindent\textbf{#1.}\ }
\newcommand{\BAS}{\operatorname{BAS}}
\newcommand{\Description}[1]{}
\newcommand{\citep}[1]{\cite{#1}}
\newcommand{\citet}[1]{\cite{#1}}
\copyrightTextTitPag{}
\copyrightTextRunPag{}
\makeatletter
\def\ps@working{\def\@oddhead{\small\textit{Agentic Design of Architectural Brick Models}\hfill\thepage}\let\@evenhead\@oddhead\def\@oddfoot{}\let\@evenfoot\@oddfoot}
\def\ps@titlepage{\def\@oddhead{}\let\@evenhead\@oddhead\def\@oddfoot{}\let\@evenfoot\@oddfoot}
\makeatother

\renewcommand*{\HyperDestNameFilter}[1]{\jobname-#1}
\AtBeginDocument{\hypersetup{pdfauthor={Florian Rist; Jonathan Klein; Joël Jurg; Franziska S.-C. Lissel; Konstantin M. Klein; Dominik L. Michels},pdfcreator={LaTeX},pdfsubject={Technique-aware agentic architectural design},pdfkeywords={architectural abstraction, brick assemblies, agentic design}}}

\usepackage{etoolbox}
\makeatletter
\def\EG@protect@ssect{%
  \patchcmd{\SFB@ssect}{\edef}{\protected@edef}{\EG@protect@ssect}{}%
}
\EG@protect@ssect
\let\EG@protect@ssect\relax
\def\fnum@figure{Figure \thefigure}
\def\fnum@table{Table \thetable}

\makeatother

\newcommand{\ModelCount}{100}
\newcommand{\AssemblyCount}{102}
\newcommand{\BASthree}{\mathrm{BAS}_{3}}

\newcommand{\TechniqueCount}{19}

\makeatletter
\patchcmd{\@maketitle}{\vskip 35pt}{\vskip 12pt}{}{}
\patchcmd{\@maketitle}{\vskip 46pt}{\vskip 16pt}{}{}
\makeatother

\newcommand{\CreditsTeaser}{Images: \href{https://commons.wikimedia.org/wiki/File:Arch\_of\_Constantine\_(Rome)\_-\_South\_side,\_from\_Via\_triumphalis.jpg}{NikonZ7II (Paris Orlando)} (\href{https://creativecommons.org/licenses/by-sa/4.0}{CC BY-SA 4.0}); \href{https://commons.wikimedia.org/wiki/File:Phoenix\_Hall.jpg}{Sergeisemenov} (\href{https://creativecommons.org/licenses/by-sa/4.0/}{CC BY-SA 4.0}); \href{https://commons.wikimedia.org/wiki/File:Abu\_Simbel\_Temple\_2022.jpg}{Yasser.mahmoud} (\href{https://creativecommons.org/licenses/by-sa/4.0/}{CC BY-SA 4.0}); \href{https://commons.wikimedia.org/wiki/File:Baalbek\_Baccustempel.jpg}{Jan Hilgers} (\href{http://creativecommons.org/licenses/by-sa/3.0/}{CC BY-SA 3.0}).}
\newcommand{\CreditsRange}{Images: \href{https://commons.wikimedia.org/wiki/File:Acropolis\_-\_Bergama\_(Pergamon)\_-\_Turkey\_-\_10\_(5747249729).jpg}{Adam Jones from Kelowna, BC, Canada} (\href{https://creativecommons.org/licenses/by-sa/2.0}{CC BY-SA 2.0}); \href{https://commons.wikimedia.org/wiki/File:Dom\_(Deutzer\_Br\%C3\%BCcke).jpg}{Jörg Braukmann} (\href{https://creativecommons.org/licenses/by-sa/4.0}{CC BY-SA 4.0}); \href{https://en.wikipedia.org/wiki/File:Unit\%C3\%A9\_d\%27habitation\_Marseille,\_France.jpg}{Iantomferry} (\href{https://creativecommons.org/licenses/by-sa/4.0/}{CC-BY-SA-4.0}); \href{https://commons.wikimedia.org/wiki/File:Bauhaus-Dessau\_main\_building.jpg}{Cethegus (original uploader; own photograph, 2005)} (Public domain); \href{https://commons.wikimedia.org/wiki/File:Bahnhof\_Li\%C3\%A8ge\_Guillemins\_(160858743).jpeg}{Maex Kr} (\href{https://creativecommons.org/licenses/by/3.0}{CC BY 3.0}); \href{https://commons.wikimedia.org/wiki/File:Tokyo\_Tower\_2024.jpg}{Qian2007} (\href{https://creativecommons.org/licenses/by-sa/4.0}{CC BY-SA 4.0}); \href{https://commons.wikimedia.org/wiki/File:Old\_Jeddah\_-\_55362178648.jpg}{xiquinhosilva} (\href{https://creativecommons.org/licenses/by/4.0}{CC BY 4.0}); \href{https://commons.wikimedia.org/wiki/File:Paris\_-\_Centre\_Georges\_Pompidou.jpg}{Fred Romero} (\href{https://creativecommons.org/licenses/by/2.0}{CC BY 2.0}).}
\newcommand{\CreditsOrders}{Images: \href{https://commons.wikimedia.org/wiki/File:Speyer\_dom\_11.jpg}{Sail over} (\href{https://creativecommons.org/licenses/by-sa/3.0}{CC BY-SA 3.0}); \href{https://commons.wikimedia.org/wiki/File:Chartres\_-\_Cath\%C3\%A9drale\_1.JPG}{Marianne Casamance} (\href{https://creativecommons.org/licenses/by-sa/3.0}{CC BY-SA 3.0}); \href{https://commons.wikimedia.org/wiki/File:02\_Bramante\_Tempietto\_Exterior.jpg}{NateBergin} (\href{https://creativecommons.org/licenses/by/4.0}{CC BY 4.0}); \href{https://commons.wikimedia.org/wiki/File:C\%C3\%B3rdoba\_-\_Mezquita-Catedral\_-\_Interior\_-\_10.jpg}{Benjamin Smith} (\href{https://creativecommons.org/licenses/by-sa/4.0}{CC BY-SA 4.0}).}
\newcommand{\CreditsEinstein}{Images: \href{https://commons.wikimedia.org/wiki/File:Potsdam\_Telegrafenberg\_asv2023-09\_img4.jpg}{A.Savin, Wikipedia} (\href{https://artlibre.org/licence/lal/en/}{Free Art License 1.3}).}
\newcommand{\CreditsCodesign}{Images: \href{https://commons.wikimedia.org/wiki/File:Ramsis,\_Aswan\_Governorate,\_Egypt\_-\_panoramio.jpg}{youssef\_alam} (\href{https://creativecommons.org/licenses/by/3.0}{CC BY 3.0}); \href{https://commons.wikimedia.org/wiki/File:Pantheon\_(Rome)\_-\_Right\_side\_and\_front.jpg}{NikonZ7II} (\href{https://creativecommons.org/licenses/by-sa/4.0}{CC BY-SA 4.0}).}
\newcommand{\CreditsIteration}{Images: \href{https://commons.wikimedia.org/wiki/File:Baalbek\_Baccustempel.jpg}{Jan Hilgers} (\href{http://creativecommons.org/licenses/by-sa/3.0/}{CC BY-SA 3.0}).}

\title[Agentic Design of Architectural Brick Models]{Agentic Design of Architectural Brick Models}
\author[Florian Rist, Jonathan Klein, Joël Jurg, Franziska S.-C. Lissel, Konstantin M. Klein and Dominik L. Michels]{%
\parbox{\textwidth}{\centering Florian Rist$^{1}$, Jonathan Klein$^{1}$, Joël Jurg$^{2}$,\\
Franziska S.-C. Lissel$^{3}$, Konstantin M. Klein$^{2}$ and Dominik L. Michels$^{1,*}$}\\
$^{1}$KAUST \qquad $^{2}$UvA \qquad $^{3}$TUHH
}
\begin{document}
\raggedbottom
\teaser{\includegraphics[width=\linewidth]{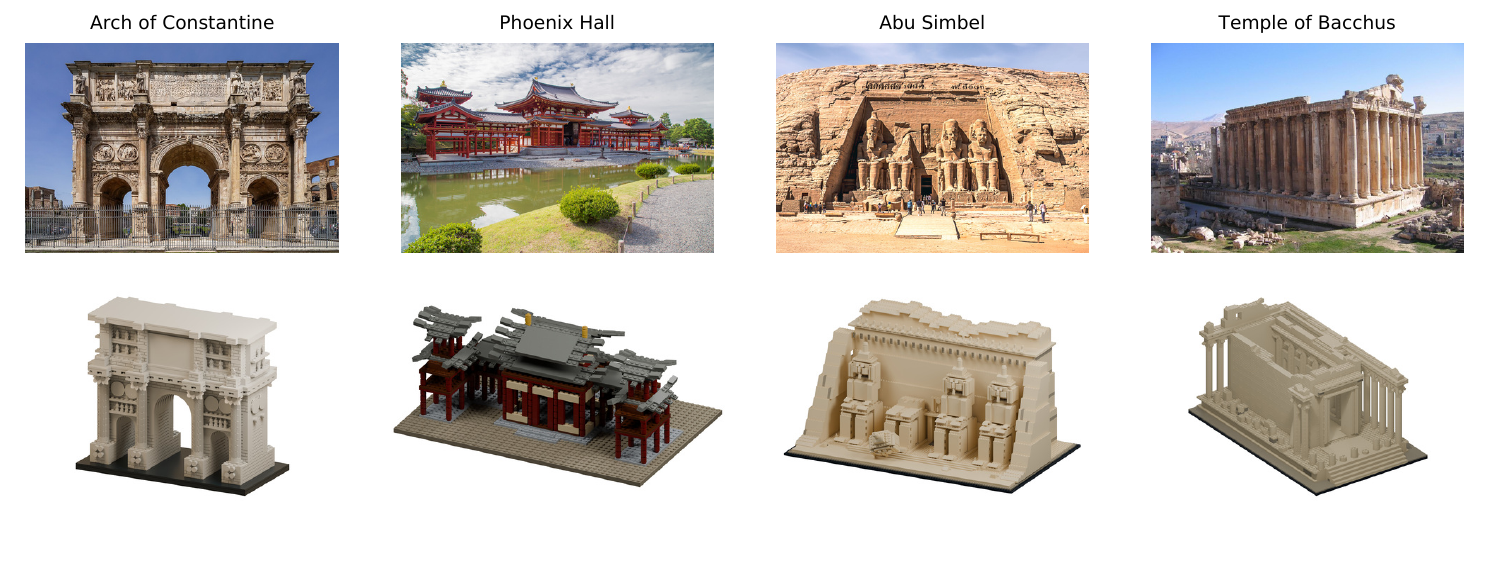}\caption{Architectural expression through part selection and construction technique. Reference photographs (top) and complete brick assemblies (bottom) show the Arch of Constantine, Byōdō-in Phoenix Hall, Abu Simbel, and the Temple of Bacchus. Column rhythm, layered roofs, sculptural facades, and spatial enclosure require different construction vocabularies. Photographs are cropped for alignment; models are displayed at different scales. \CreditsTeaser\label{fig:teaser}}}
\maketitle

\begin{abstract}
Architectural brick models require selective abstraction: characteristic features must remain recognizable through discrete, connected parts. Curved roofs, colonnades and Gothic tracery call for different construction techniques. We present an agentic design approach that connects reference features, representation scale, and explicit construction knowledge. A curated resource links techniques to shape principles, part families and verification conditions. Agents interpret references, select construction patterns and produce editable assemblies. Designers can guide them through textual feedback or brick-style concept images. The Brick Abstraction Score (BAS) combines silhouette, proportions, weighted architectural features, and perceptual similarity into a traceable diagnosis for revision. A curated collection of \ModelCount{} subject families demonstrates the approach across individual buildings, structural landmarks, terraced cities, skylines, and landscape settings, using LEGO-compatible digital parts. A retrospective technique audit and component analysis quantify vocabulary reuse and diagnostic complementarity; matched revision examples illustrate how component feedback directs local edits. Resource accounting, digital construction review, and a physically assembled demonstrator contextualize the results.
\end{abstract}
\begingroup
\renewcommand{\thefootnote}{*}
\footnotetext[1]{Corresponding author: \href{mailto:dominik.michels@kaust.edu.sa}{dominik.michels@kaust.edu.sa}. KAUST Computational Sciences Group, Campus Building 1, Floor 2, 23955-6900 Thuwal, KSA.}
\endgroup

\section{Introduction}
Architectural miniatures rely on selective abstraction: the Einstein Tower (Erich Mendelsohn) needs its articulated shaft (Fig.~\ref{fig:einstein}), the Phoenix Hall its layered roofs (Fig.~\ref{fig:teaser}), and Liège-Guillemins (Santiago Calatrava) its open curved ribs (Fig.~\ref{fig:range}). Uniform cuboids overlook a richer vocabulary: round bricks express columns, hinges set roof pitches, and flexible elements form continuous ribs. The key decision relates \emph{feature, construction technique, and scale}.

LEGO Architecture and its skylines exemplify selective abstraction~\cite{architecture,skylines}. Their diverse spatial and construction constraints make brick architecture a concrete test domain for agentic design.

We connect reference analysis, construction knowledge and iterative assembly, using a feature contract and BAS to identify revision priorities.

\lead{Contributions}
\begin{enumerate}
\item A technique-aware agentic design process that links architectural reference features to construction patterns and editable assemblies, supporting direct construction and human-selected image concepts.
\item A curated, structured resource of \TechniqueCount{} suitable construction techniques extracted and prepared for agent use. It connects shape features, part families, and verification conditions; an illustrated catalog and model evidence make these mappings inspectable.
\item An operational, reference-bound abstraction diagnostic: BAS combines geometric measurements and justified feature judgments, identifies component-level revision targets, and remains separate from construction validity.
\item A demonstration across \ModelCount{} subject families, with a quantitative audit of technique reuse, component distributions and dependence, targeted revision examples, and resource analyses. Editable assemblies and a physical demonstrator connect these diagnostics to concrete constructions.
\end{enumerate}

\section{Related Work}
\lead{Brick assembly generation}
Testuz et al.~\cite{testuz} generate constructable brick sculptures and instructions, while Luo et al.~\cite{luo} optimize assemblies under structural requirements. Learned approaches generate micro buildings~\cite{microbuildings} and text-conditioned stable structures~\cite{brickgpt}; BrickNet~\cite{bricknet}, Brick-Composer~\cite{brickcomposer}, and ResemBrick~\cite{resembrick} investigate graph-backed, multimodal, and photograph-driven assembly. Our focus is technique-aware architectural abstraction: scale selection and diagnostic feedback guide the representation of characteristic features. The portfolio illustrates this workflow without a comparative performance claim. Editable assemblies are delivered in BrickLink Studio, a digital brick-modeling application~\cite{studio}, using the LDraw ecosystem for part geometry and assembly representation~\cite{ldraw}.

\lead{Architectural grammars and shape programs}
Split grammars encode architectural composition and stylistic variation~\cite{instant}; inverse procedural modeling infers building mass and facade structure from images~\cite{nishida}. ShapeAssembly~\cite{shapeassembly} combines an executable language of hierarchical part proxies and attachments with learned program generation. ShapeMOD~\cite{shapemod} discovers reusable macros that compact such programs and expose meaningful editing parameters. More recently, ShapeLib~\cite{shapelib} uses language models to construct libraries of programmatic shape abstractions from design intent and examples. Our resource associates architectural features with constructions using catalogued interlocking parts and explicit connection conditions, rather than learning a new shape language.

\lead{Language-guided CAD and visual feedback}
Text2CAD~\cite{text2cad} learns to translate textual descriptions into sequential parametric CAD operations. Tool-using agents introduce an additional planning and execution layer: CAD-Assistant~\cite{cadassistant} combines vision-language reasoning with Python tools and the FreeCAD API, while CAD-Factory~\cite{cadfactory} separates hierarchical planning, program construction, and review, with rendered feedback supporting refinement. In graphics authoring, BlenderAlchemy~\cite{blenderalchemy} searches editing actions using a visual edit generator and state evaluator; generated reference images help ground abstract requests. We adapt iterative tool use and image-mediated exploration to architectural scale, discrete part substitution, and construction technique. BAS diagnoses appearance; connections and physical feasibility require separate checks.

\lead{Fabrication constraints and designer control}
Architectural paneling~\cite{paneling}, fabrication by example~\cite{fabrication}, and modular tensegrity design~\cite{tensegrity} demonstrate how reusable structures and fabrication constraints shape a design space. Linkage-based character design~\cite{linkagecharacters} combines mechanism topology selection with motion optimization. Worst-case rigidity analysis~\cite{worstrigidity} explicitly models deformable parts and mechanical joints to optimize assembly stiffness. Such formulations distinguish appearance-oriented assembly from verified functional design; language-model planning does not replace their guarantees. Human selection and targeted revision follow mixed-initiative principles~\cite{horvitz}. For perceptual assessment, BAS incorporates DreamSim~\cite{dreamsim}, an existing learned similarity model, alongside geometric and feature-based terms. Our contribution integrates these components for architectural brick design.

\section{Technique-Aware Agentic Design}
\label{sec:method}
\subsection{Design Task and Representation}
A task is $\mathcal T=(R,s,B,H_s,\mathcal K)$: references $R$, representation level $s$, size and part budget $B$, feature contract $H_s$, and construction knowledge $\mathcal K$. References include photographs, descriptions, maps, and additional views researched by the agent. $H_s$ specifies prioritized features, proportion intervals, evaluation views $\Pi$, and acceptable abstractions. We report physical dimensions because brick scale labels are not standardized.

An assembly consists of uniquely identified part instances:
\begin{equation}
 A=(a_i)_{i=1}^{n},\qquad a_i=(u_i,p_i,c_i,T_i,g_i)\,.
\end{equation}
Here $u_i$ identifies the instance, $p_i$ its part type, $c_i$ its color, and $g_i$ its subassembly. For rigid parts, $T_i\in SE(3)$ specifies rotation and translation. Flexible parts additionally require a curved local shape, nominal length, and end connections. Liège uses static LDraw submodels: their display segments are neither separately purchased parts nor a simulated elastic equilibrium.

A connection graph uses instances $u_i$ as nodes and evidenced connections as edges. The verification record $q$ distinguishes passed, violated, and unresolved conditions. We do not assume a complete connection graph for every example: spatial proximity alone does not establish a connection.

\begin{figure*}[t]\centering
\resizebox{\linewidth}{!}{\begin{tikzpicture}[font=\footnotesize\fontfamily{DejaVuSans-TLF}\selectfont,>=Latex,
 box/.style={draw=accent,rounded corners=1mm,fill=pale,align=center,inner sep=5pt},
 smallbox/.style={box,text width=31mm,minimum height=16mm},
 edge/.style={->,line width=.6pt,draw=accent},
 labeltext/.style={font=\scriptsize\fontfamily{DejaVuSans-TLF}\selectfont,align=center,fill=white,inner sep=1pt}]
\node[smallbox] (r) at (0,0) {\textmd{Reference analysis}\\References, scale, and budget\\Contract $H_s$ and views $\Pi$};
\node[smallbox] (d) at (4.25,0) {\textmd{Technique and design}\\Map $Z_t$ from $H_s,\mathcal K$\\Features and patterns\\Parameters};
\node[smallbox] (c) at (8.5,0) {\textmd{Construction}\\Revise $A_t$ to $A_{t+1}$\\CAD views $\hat I$};
\node[smallbox] (j) at (12.75,0) {\textmd{Diagnosis}\\$(G,P,F,V)\rightarrow\mathrm{BAS}$\\Construction check record $q$};
\draw[edge] (r)--node[labeltext,above]{$H_s$}(d);
\draw[edge] (d)--node[labeltext,above]{$Z$}(c);
\draw[edge] (c)--node[labeltext,above]{$A,\hat I$}(j);
\node[box,text width=45mm] (k) at (4.25,2.45) {\textmd{Construction knowledge $\mathcal K$}\\\TechniqueCount{} techniques; part catalog\\Offsets, SNOT, angles, curvature, ornament};
\draw[edge] (k.south)--node[labeltext,anchor=west,xshift=6pt,align=left]{Shape principle\\Connection condition}(d.north);
\node[box,text width=51mm,fill=white] (i) at (10.65,2.45) {\textmd{Optional concept $I$ + selection $u_I$}\\Generated or supplied\\brick-style image\\Design target $I\neq$ part assembly $A$};
\draw[edge,dashed] (i)--(c);
\node[box,text width=96mm,minimum height=20mm] (o) at (8.5,-2.6) {\textmd{Coordination $\mathcal A_O$ and targeted revision}\\$S_t=(A_t,H_s,Z_t,q_t,L_t,U_t)\,;$\quad $e_t\in\{\text{form},\text{technique},\text{detail},\text{repair}\}$\\Score / construction defect $\rightarrow$ targeted revision $\rightarrow$ check again};
\draw[edge] (j.south)--(12.75,-1.35)--(12.75,-1.6);
\draw[edge] (4.25,-1.6)--node[labeltext,left]{Change technique}(d.south);
\draw[edge] (o.north)--node[labeltext,right]{Local edit}(c.south);
\node[box,text width=30mm,fill=white] (u) at (0,-2.6) {\textmd{Human feedback $U$}\\Feature priorities\\Design selection\\Construction review};
\draw[edge] (u)--(o);
\end{tikzpicture}}
\caption{Technique-aware design loop. The mapping $Z$ translates reference features into construction techniques; image concepts and human feedback are optional inputs. Diagnosis and resource log $L_t$ inform the next revision. The diagram describes roles and information flow, implemented by separate agents or successive tasks of one tool-using agent.}\label{fig:workflow}
\end{figure*}
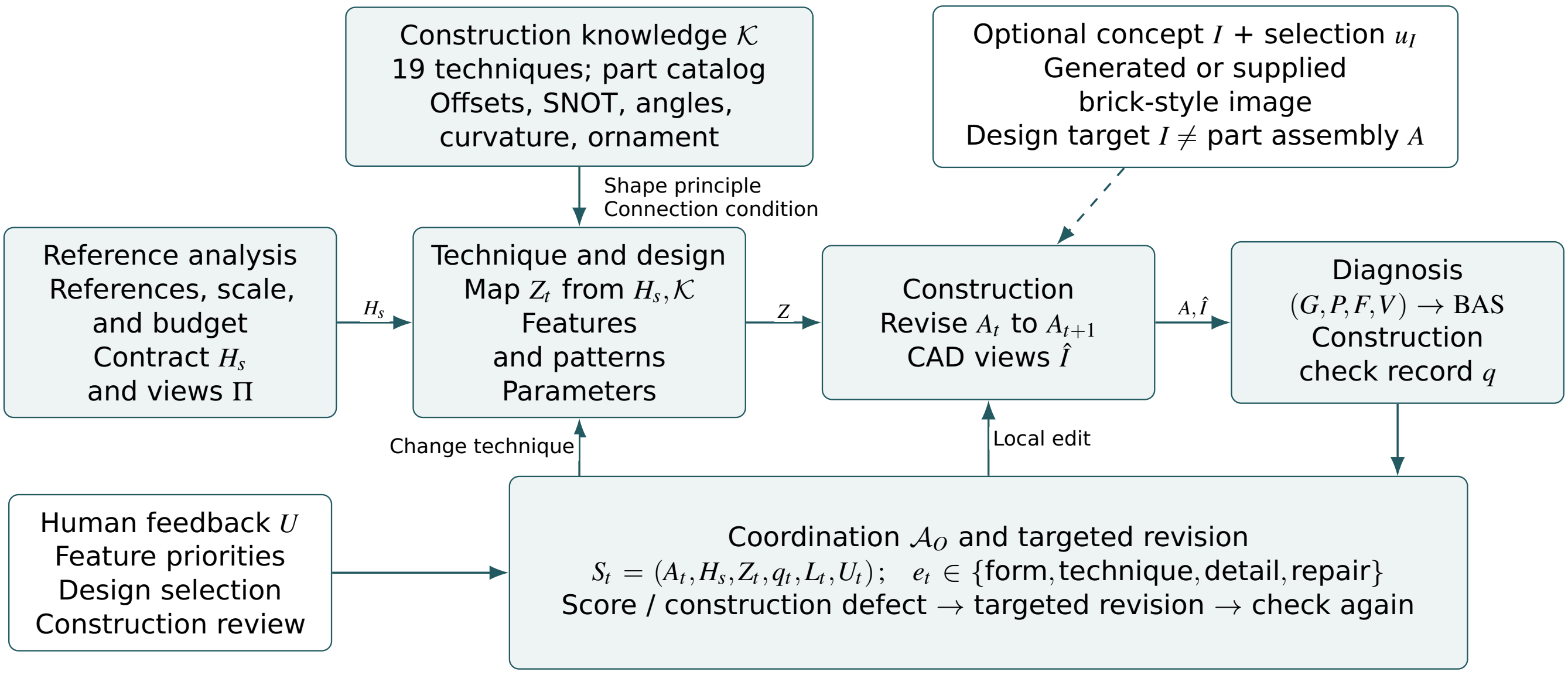

\subsection{Construction Knowledge as a Design Resource}
The resource covers offsets, sideways building (SNOT, ``studs not on top''), hinges, grid angles, curvature, flexible elements, texture, and ornament. Part lists, subassemblies, and poses establish use of \TechniqueCount{} techniques, illustrated in the Supplementary Material. We structure established methods for agent use rather than claim new underlying techniques.

\begin{figure}[t]\centering
\includegraphics[width=\columnwidth]{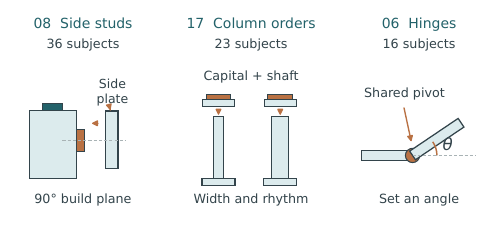}
\caption{Three common principles: orthogonal building with side studs; columns assembled from bases, shafts and capitals; and connected angular elements. Schematic diagrams follow catalogue entries 08, 17 and 06; the supplement gives parts, conditions and examples.}\label{fig:technique-principles}
\end{figure}

Formally, a pattern $k\in\mathcal K$ represents a shape principle, a part family, parameters, and connection conditions to check. The mapping
\begin{equation}
 Z=\{(h_j,k_j,\theta_j)\},\qquad k_j\in\mathcal K
\end{equation}
associates a reference feature $h_j$ in $H_s$ with a pattern and its parameters. A continuous roofline could use flexible ribs, hinges, or wedges, depending on span, openness, length, and attachment. The catalog links architectural features to part families and connection conditions used during construction. Figure~\ref{fig:technique-principles} makes three common choices concrete; their use is quantified in Section~\ref{sec:quantitative}.

\begin{table*}[t]\centering\small
\caption{From architectural features to evidenced construction techniques. Part identifiers give concrete examples, not full inventories. The Supplementary Material explains the 19 techniques with diagrams and CAD evidence. Model numbers refer to its illustrated catalog.}\label{tab:techniques}
\begin{tabularx}{\linewidth}{@{}>{\raggedright\arraybackslash}p{31mm}>{\raggedright\arraybackslash}p{37mm}X@{}}\toprule
Architectural feature & Examples (model no.) & Technique and implementation\\\midrule
Continuous, open roofline & Liège-Guillemins (66) & Twenty ribs, each formed from three flexible 24L hose sections; clips and hinge bearings (75c24, 15712, 3937/3938).\\
Pitched, layered roofs & Phoenix Hall (19); Pantheon (12) & Articulated roof panels with finger hinges (4275a/b, 4276b); assembly geometry expresses the form without a solid stepped shell.\\
Terraces and urban articulation & Pergamon (18) & Profile bricks (98283), small round-brick columns, and rotated house modules on turntables (3679/3680).\\
Relief, masonry, and cornices & Arch of Constantine (11); Bacchus (9) & Relief masonry (98283), sideways relief supports (87087 or 11211), round parts, and plant-shaped capitals (3941, 92947).\\
Open radial colonnade & Tempietto (32) & Sixteen-sided hinge rings (2429/2430), round-brick columns, and an open balustrade.\\
Round arches and apse & Speyer (22) & Native curved wall elements (48092) and arch bricks (3659); openings are geometric, not merely color markings.\\
Rose window and vertical hierarchy & Chartres (23) & Pin-mounted rose-window insert (2780, 33212) and differentiated tower bases; tracery remains stylized.\\
Colored, recessed facade bays & Unité d'Habitation (60) & Repeated recessed loggias, colored 1\,$\times$\,1 bricks and plate layers; splayed pilotis heads use inverted slopes.\\
Tapered spatial bracing & Tokyo Tower (72) & Technic beams and integer diagonal spacings, including the 3--4--5 principle; no arbitrarily scaled struts.\\
Exposed building services & Centre Pompidou (65) & External pipes using bars and side studs; six escalator flights with native hinges and transparent canopy elements (62360).\\
Compact mass and roof articulation & Einstein Tower (58) & Scale-dependent combinations of curved slopes and dome or cap elements; not one pattern uniformly enlarged.\\
Legible landmark sequence & Jeddah skyline (91) & SNOT Roshan using grille tiles (87087, 2412b), and the tower's three-winged 120-degree Technic core (57585, 6538b, 4519).\\\bottomrule
\end{tabularx}
\end{table*}

Table~\ref{tab:techniques} grounds these mappings in parts and subassemblies. Their use does not replace connection checks: a curved hose in CAD, for example, does not establish acceptable material strain.

\subsection{Roles, Image Concepts, and Feedback}
Figure~\ref{fig:workflow} distinguishes reference analysis $\mathcal A_R$, design selection $\mathcal A_D$, construction $\mathcal A_C$, diagnosis $\mathcal A_J$, and coordination $\mathcal A_O$. These roles can be performed by a tool-using agent or specialized subagents; they do not consistently imply five independent instances.

The direct route constructs from $R,H_s$; the concept-guided route receives a human-selected brick-style image $I\neq A$. Selection establishes direction and colors, not buildable connections.

The state $S_t=(A_t,H_s,Z_t,q_t,L_t,U_t)$ retains resource use in $L_t$ and feedback in $U_t$. Revisions address subassemblies, techniques, or composition. BAS diagnoses proportion errors and missing features; construction defects take priority. The discrete process is not gradient optimization and implies no convergence guarantee. Changed contracts require separate scores.

\section{The Brick Abstraction Score in Practice}
\label{sec:bas}
For a fixed reference contract with stored masks, landmarks, and feature annotations, we combine four finite components in $[0,1]$:
\begin{equation}
 \BAS=100\,G^{0.30}P^{0.25}F^{0.35}V^{0.10}\,.
\label{eq:bas}
\end{equation}
The positive exponents sum to one, giving $\BAS\in[0,100]$. Zero components yield zero; missing measurements invalidate the score. Weights prioritize features and geometry without independent calibration.

\lead{Geometry $G$}
Nonempty foreground masks are cropped, scaled isotropically to a common extent, and centered. This removes absolute size while retaining proportions. Let $\overline{\mathrm{IoU}}$ be mean soft silhouette overlap across fixed smoothing scales and $d_\partial$ the symmetric mean contour distance normalized by that common extent. With a fixed distance tolerance $\tau>0$,
\begin{equation}
 G=\tfrac12\overline{\mathrm{IoU}}+\tfrac12\exp(-d_\partial/\tau)\,.
\end{equation}
Smoothing reduces sensitivity to small contour differences. Views, normalization, and tolerances remain fixed across compared designs; the Supplementary Material gives the numerical implementation. No local image warping or candidate-specific camera search is used.

\lead{Proportions $P$}
Named landmarks define ratios $r_k$, such as height/shaft width. Target intervals $[l_k,u_k]$ allow digitization error, not unknown perspective distortion. For fixed identifiers and finite values $r_k>0$, $0<l_k\leq u_k$, and $w_k>0$,
\begin{equation}
 e_k=\frac{\max\{\log(l_k/r_k),\log(r_k/u_k),0\}}{\log2}\,,\quad
 P=\exp\!\left(-\frac{\sum_kw_ke_k}{\sum_kw_k}\right)\,.
\end{equation}
Unidentifiable mandatory landmarks make a contract incomplete. Removing a ratio requires an explicitly revised contract shared by all compared candidates.

\lead{Features $F$}
An evaluation agent assesses prioritized features in named image regions on the ordinal rubric $f\in\{0,.25,.5,.75,1\}$, from absent to clearly retained. Each judgment requires a nonempty justification and image coordinates. Evidenced absence receives zero; a missing annotation makes the input incomplete. Nonempty parent regions and leaf features have fixed, positive, finite weights. With parent budget $W_g$,
\begin{equation}
 F=\frac{\sum_g W_g\left(\sum_{j\in g}w_jf_j/\sum_{j\in g}w_j\right)}{\sum_g W_g}\,.
\end{equation}
The parent budget limits the total contribution of a region. Leaf identifiers and internal weights must also remain fixed across a comparison, because adding subfeatures could otherwise change the parent score.

\lead{Perceptual similarity $V$}
The stored DreamSim distance between paired views gives $V=\mathrm{clip}(1-d_{\mathrm{DreamSim}},0,1)$~\cite{dreamsim}. Cosine distance theoretically lies in $[0,2]$; $V$ saturates at zero for distances of one or greater. Nonfinite distances are invalid. $V$ is not a human similarity percentage.

\lead{Evaluation and revision}
Fixed views and feature contracts determine masks, landmarks, and feature evidence. Scripts compute $G,P,F$ and BAS; DreamSim supplies $V$. The agent justifies feature judgments and assists measurement. Weak components become revision targets, while construction validity $q$ remains separate.

BAS can guide the automated loop in Fig.~\ref{fig:workflow}: the diagnosis role scores a rendered candidate under the fixed contract, and the coordinator requests revision of deficient features or proportions. The assembly is then rendered and scored again. A stopping policy can terminate at a score target, exhausted token budget, or persistently small improvement; high BAS cannot override construction defects. Our metric-feedback pairs test targeted diagnosis. Fully automated stopping remains a generalization to evaluate, not an established optimum.

A validator checks identifiers, numerical domains, and image regions, not semantic correctness or buildability. The Supplementary Material provides procedures and component values; editable Studio models accompany the paper.

\lead{Components across the collection}
The 46 evaluated states use subject-specific contracts (Table~\ref{tab:corpus-bas}; full results in the Supplementary Material). Uncalibrated views affect $G,P$; differing contracts preclude a cross-building ranking. The Bonn skyline's Langer Eugen component (Egon Eiermann; Supplementary Material, model~88) combines recognizable features with weak proportions. Annotation by one unblinded agent provides traceable diagnosis, not independent validation.
\IfFileExists{corpus-bas-main.tex}{\begin{table}[t]
\centering\footnotesize\setlength{\tabcolsep}{2.3pt}
\caption{Retrospective BAS diagnoses of selected views. $G,P,F,V\in[0,1]$, BAS in $[0,100]$. \textsuperscript{*}Named subregion, not a score for the entire site. The Supplementary Material reports the 46 evaluated model states and contract scopes. Different contracts preclude a cross-building ranking.}
\label{tab:corpus-bas}
\begin{tabularx}{\columnwidth}{@{}Xrrrrr@{}}\toprule
Model / measured region & $G$ & $P$ & $F$ & $V$ & BAS\\\midrule
Marseille: loggias\textsuperscript{*} & 0.34 & 0.61 & 0.71 & 0.55 & 53.1\\
Liège: roof front\textsuperscript{*} & 0.63 & 0.59 & 0.58 & 0.50 & 58.8\\
Bonn: Langer Eugen\textsuperscript{*} & 0.38 & 0.28 & 0.67 & 0.55 & 44.5\\
Jeddah: planned tower\textsuperscript{*} & 0.22 & 0.46 & 0.33 & 0.54 & 33.5\\
Bacchus (S07) & 0.50 & 0.81 & 0.67 & 0.52 & 62.8\\
Arch of Constantine: front\textsuperscript{*} & 0.55 & 0.77 & 0.75 & 0.59 & 67.3\\
Phoenix Hall & 0.40 & 0.66 & 0.71 & 0.66 & 58.0\\
Pompidou: facade\textsuperscript{*} & 0.60 & 0.79 & 0.71 & 0.61 & 68.3\\
\bottomrule\end{tabularx}
\end{table}
}{}

\section{Architectural Results}
\subsection{Selection and Expressive Range}
The collection spans \ModelCount{} subjects and \AssemblyCount{} assemblies: buildings, structural landmarks, skylines, landscapes, two articulated prototypes, LC4 furniture (Fig.~\ref{fig:lc4}), and the Nennig mosaic. The supplement documents all subjects, architectural attributions, part counts and technique evidence. Photographs illustrate comparison; construction can use multiple images, texts, plans and reconstructions, rather than a single image.

Agents produced the assemblies; people specified tasks, references, concept choices and selected corrections.

\begin{figure*}[t]\centering
\includegraphics[width=\linewidth]{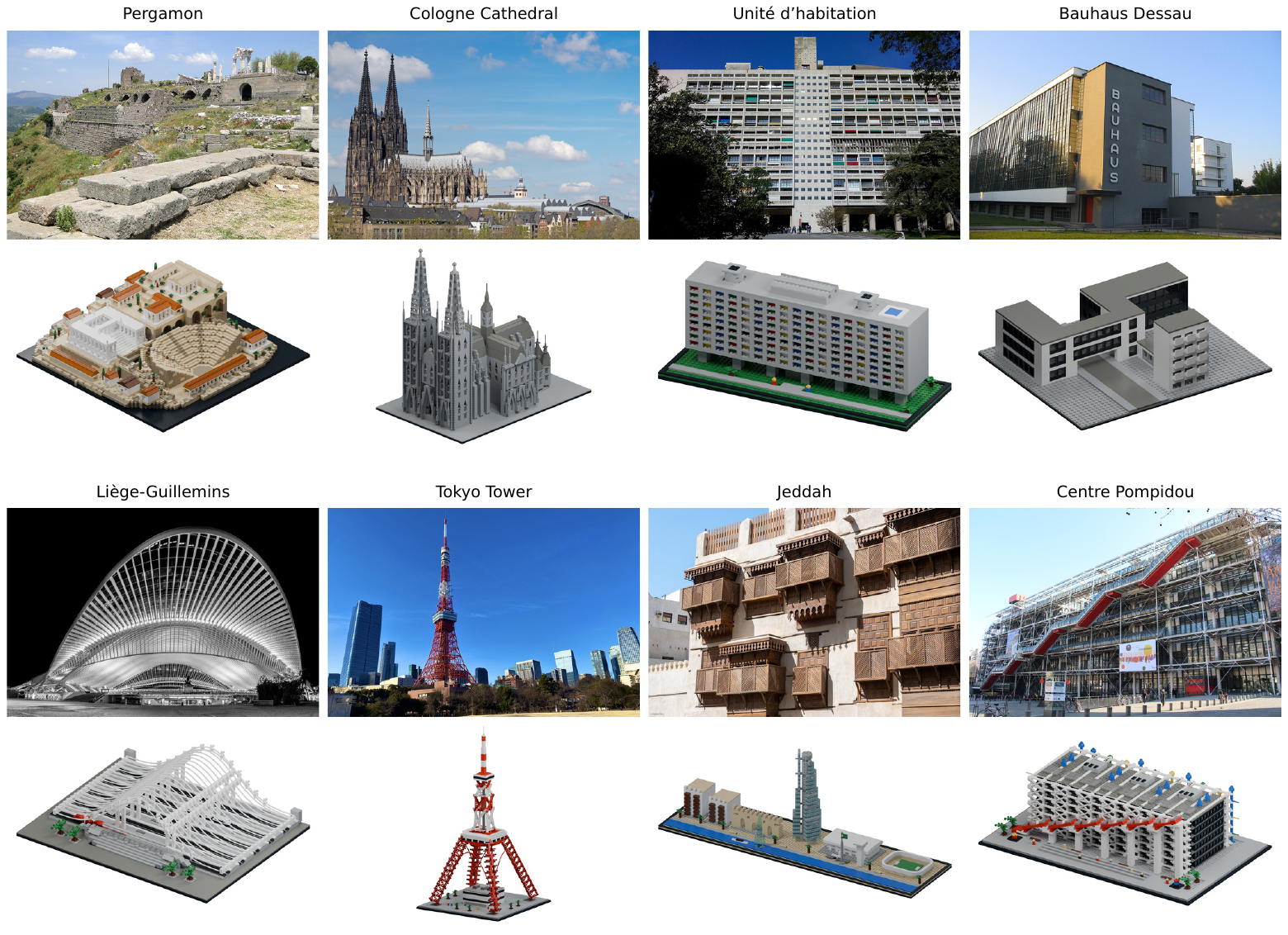}
\caption{References above brick assemblies: Pergamon, Cologne Cathedral, Unité d'Habitation, Bauhaus Dessau; Liège, Tokyo Tower, Jeddah and Pompidou. Jeddah Tower is by Adrian Smith + Gordon Gill Architecture. Pergamon pairs ruins with an intact interpretation; Jeddah's photograph shows traditional Roshan facades. Photographs are cropped for alignment; scales differ. \CreditsRange}\label{fig:range}
\end{figure*}

\lead{Rhythm, ornament, and spatial hierarchy}
The Arch of Constantine (Fig.~\ref{fig:teaser}) and Temple of Bacchus (Fig.~\ref{fig:iteration}) combine volumes with columns, cornices and relief. Layered roofs characterize Phoenix Hall; terraces, theater, vegetation and paths articulate Pergamon (Fig.~\ref{fig:range}). The Unité d'Habitation (Le Corbusier and atelier) uses a colored facade grid above an open base. Cologne Cathedral (Master Gerhard; completion by Zwirner and Voigtel) uses hinged lattice spires; Bauhaus Dessau (Walter Gropius) uses asymmetric volumes and a coarse window grid. Figure~\ref{fig:details} shows masonry, a hollow dome, layered roofs and joints.

\begin{figure*}[t]\centering
\includegraphics[width=\linewidth]{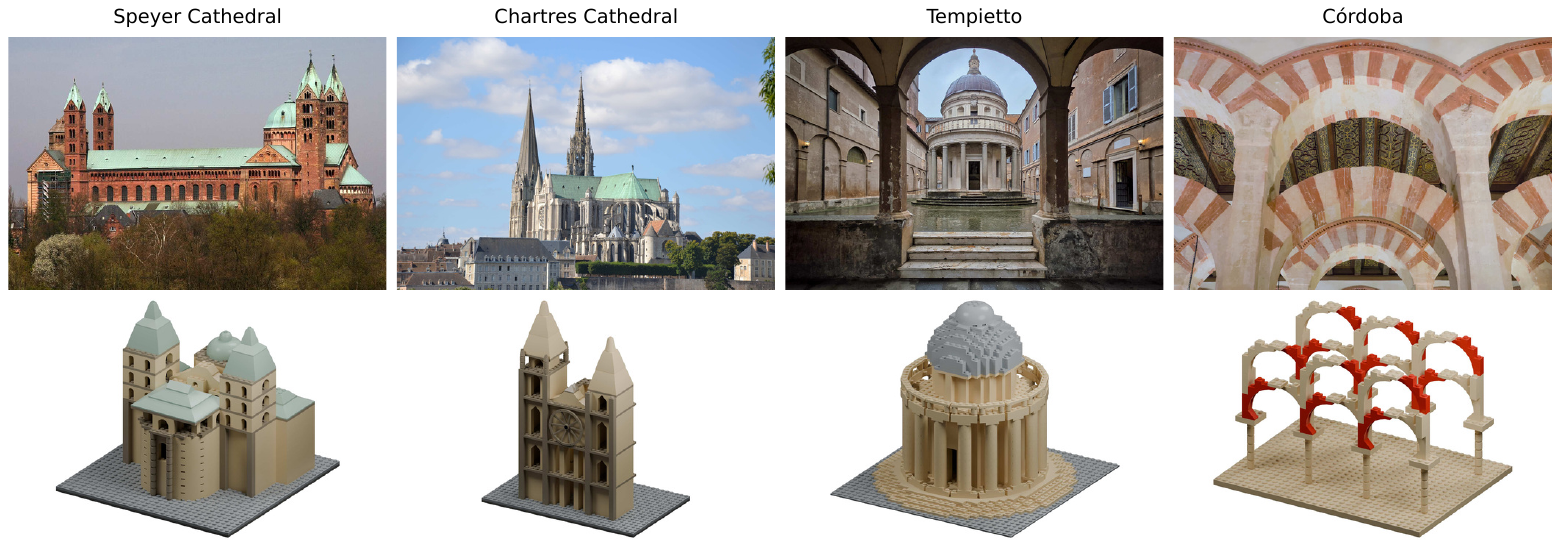}
\caption{Stylistic abstraction at small scales: Speyer Cathedral's Romanesque east end, Chartres Cathedral's Gothic verticality, the Renaissance Tempietto (Donato Bramante), and Córdoba's double arcades. Reference photographs appear above the corresponding brick assemblies. Speyer's nave is shortened; Córdoba depicts a hall fragment. Stylistic and proportional fidelity are distinct criteria. \CreditsOrders}\label{fig:orders}
\end{figure*}

\lead{Curvature and structural expression}
Flexible parts retain Liège's continuous, open ribs; Tokyo Tower (Tachu Naito) emphasizes taper, bracing and lower openings. Pompidou (Renzo Piano and Richard Rogers) translates services and circulation into visible subassemblies (Fig.~\ref{fig:range}). Its additional escalator supports compromise the real building's open space. Curves, openings and vertical accents distinguish Speyer, Chartres, the Tempietto and Córdoba (Fig.~\ref{fig:orders}).

\IfFileExists{figures/construction-details-latest.pdf}{
\begin{figure*}[t]\centering
\includegraphics[width=\linewidth]{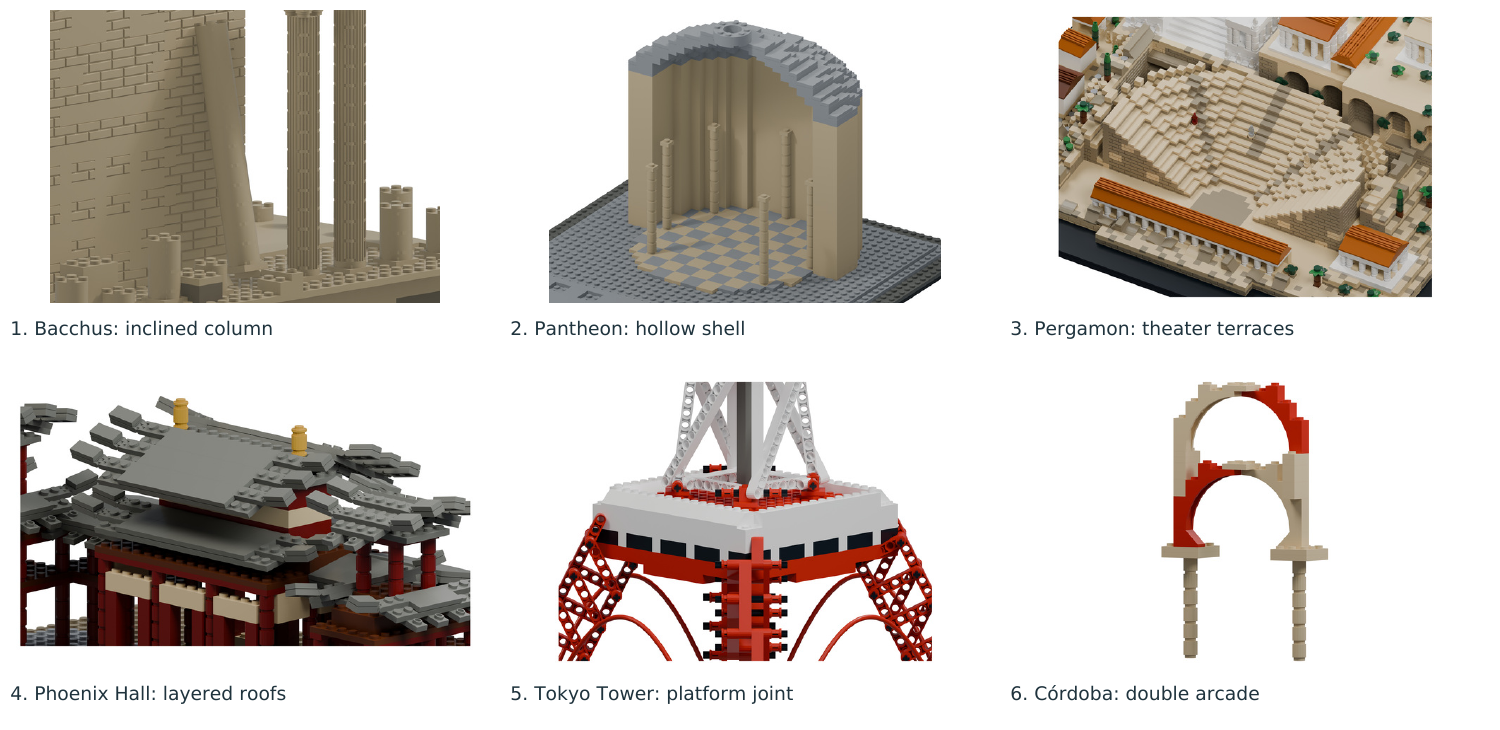}
\caption{Construction techniques at close range. Top: Bacchus's hinged leaning column and relief masonry, the Pantheon's hollow-dome refinement, and Pergamon's theater terraces. Bottom: Phoenix Hall's layered roofs, Tokyo Tower's platform connection, and Córdoba's double arcade. Cutaways expose existing native geometry. BAS measurements concern the separately identified comparison states.}\label{fig:details}
\end{figure*}
}{}

\subsection{Scale as an Abstraction Decision}
\begin{figure*}[t]\centering
\includegraphics[width=\linewidth]{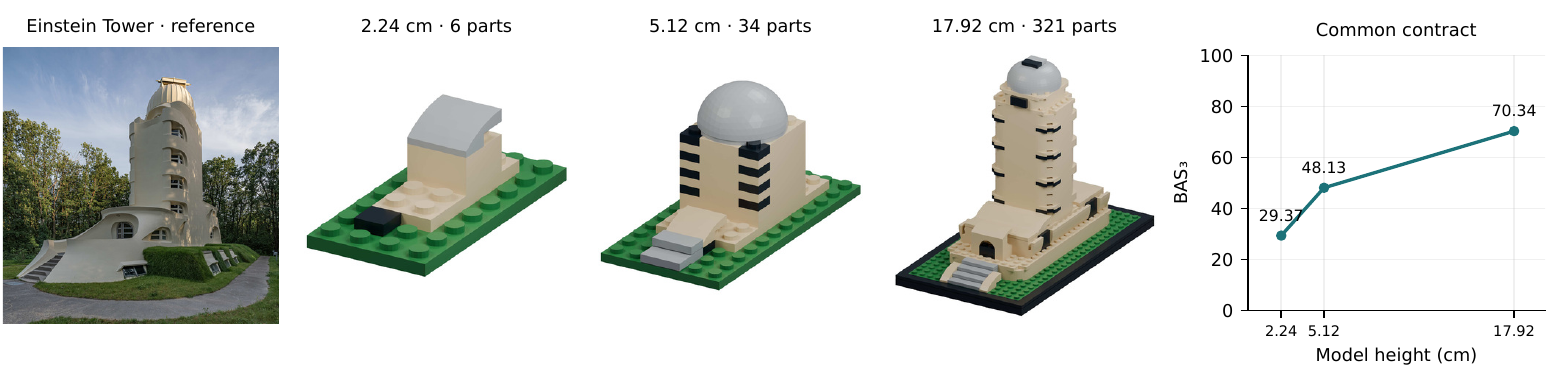}
\caption{Einstein Tower at three sizes, with a photograph selected for publication. Here $\BASthree$ denotes BAS evaluated with the same three proportion ratios at every size; the evaluation views are unchanged. Publication views are enlarged for comparison; actual heights are given above the models. \CreditsEinstein}\label{fig:einstein}
\end{figure*}
The Einstein Tower progresses from a condensed sign to an architectural miniature: at 2.24\,cm, parts convey its vertical form; at 5.12\,cm, body articulation and the upper volume become clearer; at 17.92\,cm, the entrance, transitions, and facade features emerge. All three are below minifigure scale.

We denote BAS under a common three-ratio proportion contract by $\BASthree$. Its ratios are measurable in every variant: dome width/shaft width, forebody width/shaft width, and dome height/dome width. Canopy proportions are undefined in the smallest model; its absent canopy is instead reflected in the feature component $F$. $\BASthree$ rises from 29.37 through 48.13 to 70.34 (Fig.~\ref{fig:einstein}). The Supplementary Material reports every component and a worked calculation. The curve illustrates added expressive capacity, not an optimal scale; larger designs using different techniques could improve further.

\subsection{Targeted Feedback and Human Concept Selection}
\begin{figure*}[t]\centering
\includegraphics[width=\linewidth]{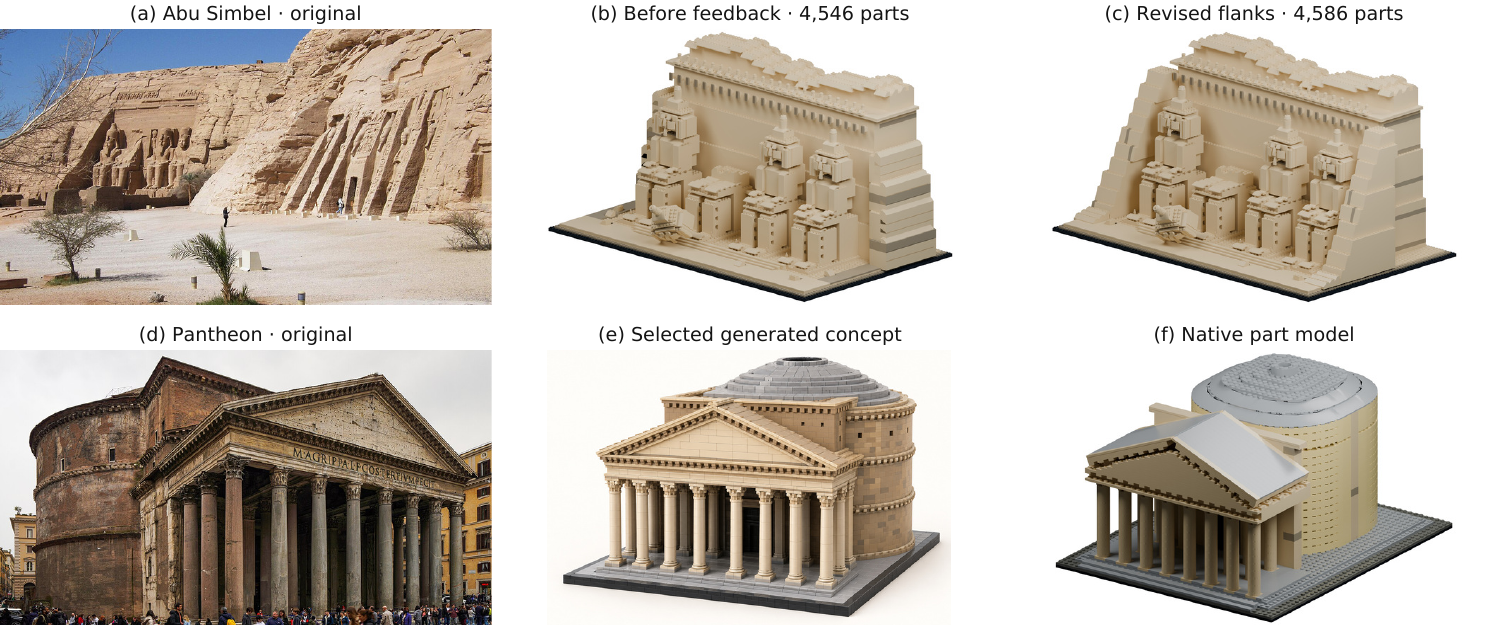}
\caption{Two forms of human intervention, each with an original reference. Top: Abu Simbel before and after feedback on its projecting rock flanks; the native assemblies use identical oblique cameras, scale and framing. Bottom: the selected generated Pantheon concept and the concept-guided part assembly D with a pitched portico roof. The hollow-dome construction is detailed in Fig.~\ref{fig:details}. A concept image does not establish realizable connections. \CreditsCodesign}\label{fig:codesign}
\end{figure*}

User feedback identifies underweighted perceptual priorities. For Abu Simbel (Fig.~\ref{fig:codesign}), the four colossal figures were already developed; a request for projecting rock flanks made their spatial setting the revision target. This changed the framing, rather than only surface detail.

Liège used generated proposals and a supplied brick-model reference. For the Pantheon (Fig.~\ref{fig:codesign}), human selection and feedback specified the pitched portico, round elements, and colors; the agent translated these into an assembly with a hinged roof. Concept images define targets, not connections.

\lead{Articulation as an additional abstraction constraint}
Tower Bridge and an Al-Bahar-inspired facade extend the supplement with explicit hinge axes, rigid moving groups, and closed/open views. The bridge uses two axle-mounted bascules; the facade uses individually hinged triangular shutters, simplifying the real umbrella mechanism. Prescribed motions illustrate articulation, not validated actuation or structural performance. An Escher-inspired courtyard closes the portfolio with three perpendicular stair orientations in one consistent spatial assembly.

\subsection{Construction Review}
Construction review is separate from BAS: visual similarity cannot establish valid connections. The authors judge the reviewed main-paper assemblies plausibly buildable, with one exception: Tokyo Tower's middle shaft contains unsupported members between its two platforms and needs revised connections. Its lower structure is plausible. These are manual assessments, not a construction guarantee; model pages document remaining load and interface questions. The Pantheon's hollow dome illustrates why interior inspection complements view-bound similarity.

\begin{figure*}[t]\centering
\includegraphics[width=\linewidth]{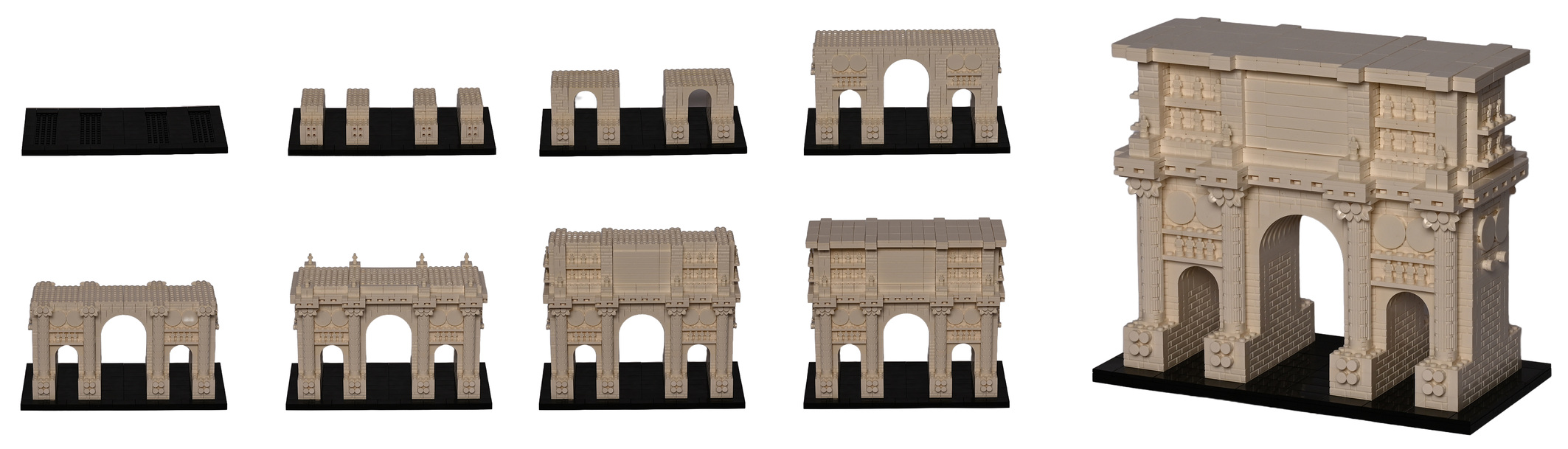}
\caption{Physical construction of the Arch of Constantine. Eight progress photographs at left show the base, piers, arches, and successive facade and roof details; the completed assembly appears at right. Photographs supplied by the authors. The corresponding digital model is shown in Fig.~\ref{fig:teaser}.}\label{fig:physical-demo}
\end{figure*}

A physical Arch of Constantine demonstrates transfer from the digital design to tangible parts (Fig.~\ref{fig:physical-demo}). Author photographs document the base, openings, facade details, and completed assembly. This complements digital review without establishing structural performance or buildability for the entire collection.

\begin{figure*}[t]\centering
\includegraphics[width=\linewidth]{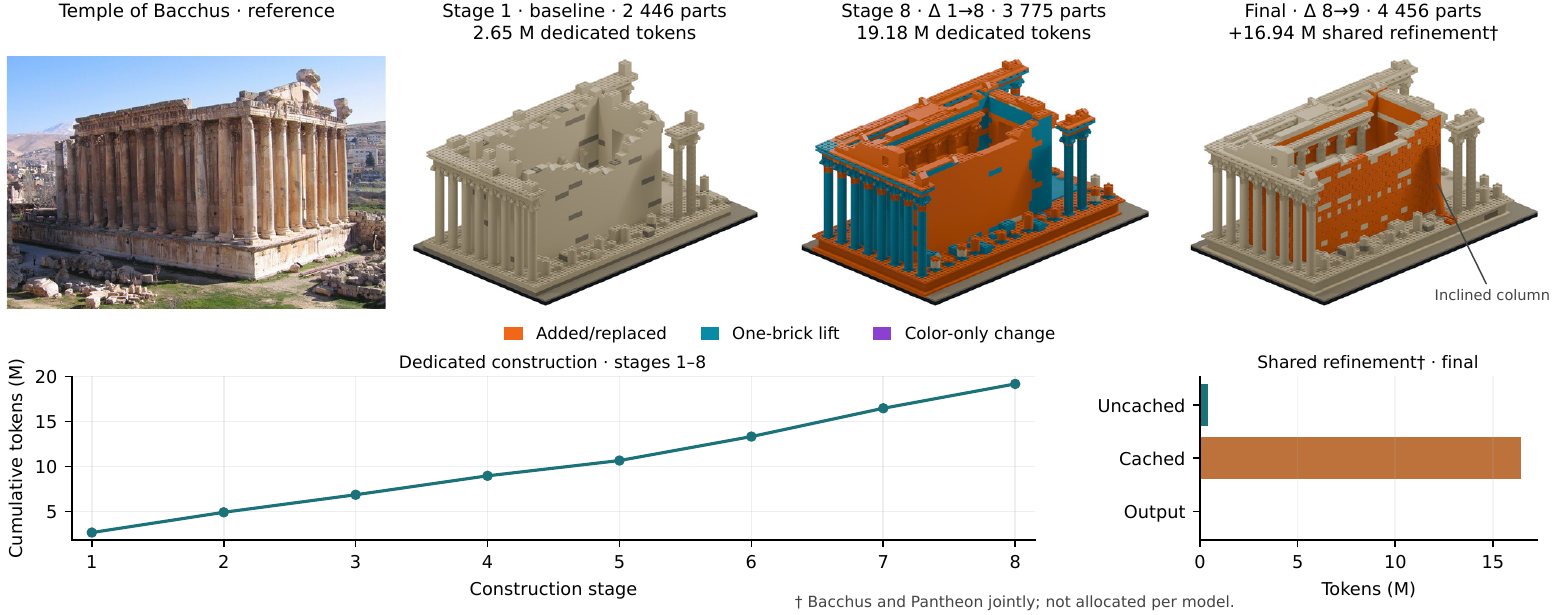}
\caption{Bacchus: reference, initial design, stage 8, and final assembly with the leaning column. Deltas compare consecutive displayed models: orange marks added/replaced placements, cyan a one-brick lift, and violet color changes; removals are omitted. Stages 1--8 use dedicated construction tokens; the final refinement shares 16.94 million tokens with Pantheon and coordination work. The uncolored final model appears in Fig.~\ref{fig:teaser}. \CreditsIteration}\label{fig:iteration}
\end{figure*}

\section{Resource Use and Efficient Revision}
\subsection{Recorded Costs of Selected Examples}
\begin{table*}[t]\centering\small\setlength{\tabcolsep}{2.5pt}
\caption{Selected assemblies: parts, recorded token scopes, and counterfactual API equivalents (USD). All columns reprice the same tokens, without a provider-quality comparison. Claude/MiniMax ranges vary cache writes; DeepSeek uses peak rates. Rates: 18 September 2026.}\label{tab:costs}
\begin{tabularx}{\linewidth}{@{}Xrrrrrrrl@{}}\toprule
 & & Million & OpenAI & Claude & DeepSeek & MiniMax & OpenAI & Added /\\
Model & Parts & tokens & Astra & Sonnet 5 & V4.1-Flash & M2.7 & Luna & scope\\\midrule
Phoenix Hall & 1\,163 & 3.736 & 6.79 & 1.36--1.43 & 0.11 & 0.30--0.31 & 0.14 & Dev.\\
Pergamon & 9\,688 & 12.962 & 19.27 & 3.85--3.97 & 0.25 & 0.93--0.95 & 0.40 & S1\\
Einstein Tower (three sizes) & 6/34/321 & 7.882 & 12.83 & 2.57--2.69 & 0.19 & 0.60--0.61 & 0.27 & E1/E2\\
Unité Marseille & 2\,094 & 0.483 & 0.98 & 0.20 & 0.02 & 0.04 & 0.02 & S4/S5\\
Liège & 2\,905 & 2.162 & 2.95 & 0.59--0.61 & 0.03 & 0.15 & 0.06 & S2/S3\\
Tokyo Tower & 1\,601 & 2.704 & 4.01 & 0.80--0.83 & 0.05 & 0.19--0.20 & 0.08 & Dev.\\
Jeddah skyline & 1\,652 & 1.842 & 3.71 & 0.74--0.78 & 0.06 & 0.16 & 0.08 & S4/S5\\
Temple of Bacchus & 4\,456 & 36.127 & 54.67 & 10.93--11.40 & 0.74 & 2.63--2.70 & 1.13 & 8 st. + R\\
Arch of Constantine & 3\,003 & 7.769 & 11.27 & 2.25--2.33 & 0.14 & 0.55--0.56 & 0.23 & S1\\
Speyer Cathedral & 693 & 4.523 & 7.55 & 1.51--1.58 & 0.11 & 0.35--0.36 & 0.16 & Dev.\\
Chartres Cathedral & 709 & 3.123 & 6.38 & 1.28--1.34 & 0.11 & 0.27--0.28 & 0.14 & Dev.\\
Tempietto & 1\,185 & 5.019 & 10.73 & 2.15--2.28 & 0.19 & 0.44--0.46 & 0.23 & Modules\\
Centre Pompidou & 4\,599 & 2.384 & 4.16 & 0.83--0.89 & 0.07 & 0.19--0.20 & 0.09 & S2/S3/S6\\
Abu Simbel & 4\,586 & 2.490 & 3.55 & 0.71--0.73 & 0.04 & 0.18 & 0.07 & S2/S3\\
Pantheon & 2\,797 & 42.682 & 60.94 & 12.19--12.60 & 0.76 & 3.01--3.07 & 1.26 & Pool + R\\
LC4 chaise longue & 109 & 1.244 & 2.46 & 0.49--0.51 & 0.04 & 0.10--0.11 & 0.05 & Design\\
\bottomrule\end{tabularx}
\par\smallskip\raggedright\footnotesize
Parts count complete selected assemblies. Token scopes differ and must not be summed: E1/E2 are Einstein family phases; S1--S6 shared phases; Dev. includes variants; Modules includes reusable radial modules; Pool is a shared co-design phase; Design is the LC4 subject construction window. R is the same 16.942-million-token Bacchus/Pantheon refinement scope in both rows. The supplement gives exact boundaries, cache sensitivity, and phase-level costs.
\end{table*}

Table~\ref{tab:costs} reports part counts and recorded work scopes. Bacchus and Pantheon share a refinement scope; Jeddah and Constantine exclude shared completion phases. Differing boundaries prevent cost rankings. The supplement separates phases and labels estimated traces.

For each response, we record input $I$, included cache hits $C$, and output $O$ (including reasoning). For hypothetically repriced cache-write amounts $W$,
\begin{equation}
 \begin{aligned}
 N&=I+O\,,\\
 D_m(W)&=10^{-6}[p^m_u(I-C-W)+p^m_wW\\
 &\qquad\qquad{}+p^m_cC+p^m_oO]\,.
 \end{aligned}
\end{equation}
Here $0\le W\le I-C$, with recorded $W=0$. Rates $p^m_u,p^m_c,p^m_w,p^m_o$ price uncached input, cache hits, cache writes, and output for tariff $m$. Claude/MiniMax table ranges vary only $W$, from zero to $I-C$. Lower tariffs reduce these \emph{calculated} equivalents~\cite{pricing,claudepricing,deepseekpricing,minimaxpricing}; a cheaper OpenAI class is also included. This compares tariffs, not provider quality. Migration requires remeasuring tokenization, cache behavior, output length, and task quality; ChatGPT subscriptions are not API prices.

Equivalents exclude bricks, labor, local rendering and unrecorded image/tool fees. The supplement gives a cache-free counterfactual; caching lowers prices, not processed token counts.

\subsection{Allocating Computation to Useful Revisions}
Bacchus stages 1--8 increase dedicated construction effort from 2.65 to 19.18 million tokens (Fig.~\ref{fig:iteration}). Portal and interior revisions improve legibility; subsequent local refinements bring diminishing visible gains. The final stage adds textured masonry and the characteristic leaning column, addressing explicit feature targets. Its 16.94-million-token scope also includes Pantheon and shared work, so it is shown separately. The sequence motivates stopping by residual deficiencies and expected benefit, rather than available budget alone.

Three synthetic audit pairs test resource savings: a compact brief saves 1,773 tokens and a filtered catalog 17,815; validator reuse adds 409. Geometry requirements match, but order and caching are uncontrolled. Savings at equal whole-building quality remain unproven (Supplementary Material).

\lead{Reducing physical part count}
Fine-grained construction can overuse small parts. Catalog-constrained consolidation retiles compatible, same-color layers of the Arch of Constantine, preserving color-labelled body envelopes, protected ornaments and exposed masonry. This separate digital candidate has not been physically rebuilt; altered interfaces require renewed connection review. Supplementary Material, Section~14 (\emph{Part Economy through Catalog-Constrained Consolidation}), gives the algorithm and comparison.

\section{Quantitative Analysis of Techniques and Diagnosis}
\label{sec:quantitative}
We distinguish 100 subject families for technique occurrence, 46 evaluated states associated with 41 subjects for BAS, and four revision branches sharing two starting models. Results describe a purposively selected collection, not a population. Scores may concern a named region or a different design state from the displayed assembly. The supplement gives annotations, contracts, component tables and further analyses.

\begin{figure*}[t]\centering
\includegraphics[width=\linewidth]{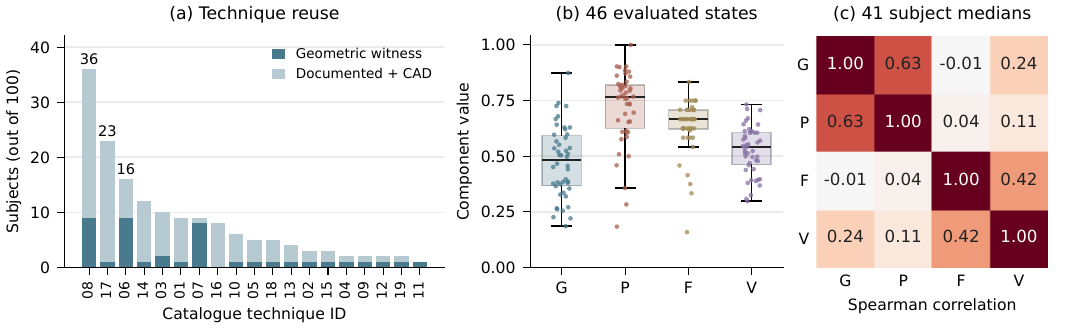}
\caption{Vocabulary and BAS diagnostics. (a) Subject--technique pairs: geometric witnesses versus documented, CAD-supported use; IDs follow the supplement. (b) All 46 observations with medians, quartiles and 1.5-IQR whiskers. (c) Spearman correlations of component-wise medians for 41 subjects. Aggregation equalizes subject weights without creating new contracts.}\label{fig:quantitative}
\end{figure*}

\subsection{A Reusable, Unevenly Represented Vocabulary}
One AI-assisted annotator audited the 19 principles against native assemblies, construction routines and documentation. Part identifiers located candidates; positive assignments additionally required a model-specific construction relationship. Unresolved cases were excluded. Each subject--technique pair counts once.

The audit identifies 158 supported subject--technique assignments across 71 subjects (Fig.~\ref{fig:quantitative}a). Side-stud connections occur in 36 subjects, microscale column orders in 23, and hinges in 16; Fig.~\ref{fig:technique-principles} illustrates these common choices. In contrast, explicit elastica profiles have one documented application. The vocabulary therefore transfers across designs while retaining specialized constructions for particular features. Counts are documented lower bounds, not exhaustive absence labels or causal evidence of catalogue benefit. Expert agreement remains unmeasured.

\subsection{Complementary Component Behaviour}
Across the 46 states, the medians of $G,P,F,V$ are $0.482$, $0.766$, $0.667$ and $0.541$ (Fig.~\ref{fig:quantitative}b). Geometry is numerically below the proportion component in 41 states. Perceptual similarity spans $[0.298,0.733]$, with only 24 observations in $[0.50,0.66]$: $V$ is not approximately constant over the measured collection, although its standard deviation is the smallest of the four components.

The strongest rank association is between $G$ and $P$: $r_s=0.629$ across states and $0.633$ after subject aggregation (Fig.~\ref{fig:quantitative}c). The corresponding subject-level associations of $F$ with $G$ and $P$ are $-0.006$ and $0.044$. Thus feature judgments are not numerically interchangeable with envelope geometry or proportions in this sample. These relationships motivate component-wise diagnosis without establishing perceptual validity or optimal weights. Calibrations and view contracts differ; lower numerical values need not indicate perceptually worse attributes.

\subsection{Illustrating Targeted Revision}
\label{sec:targeted-revision}
The Lion Gate and Pantheon each have two branches from the same starting assembly: qualitative critique A and component-informed feedback B. Reference masks, proportion contracts and BAS weights remain fixed within each comparison. Targets were saved before evaluation but not independently preregistered.

\begin{figure}[t]\centering
\includegraphics[width=\columnwidth]{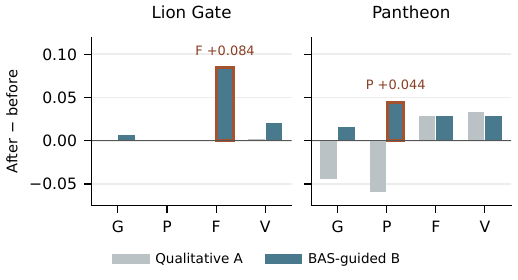}
\caption{Changes from each subject's starting model under qualitative critique A and BAS-informed feedback B. Outlined bars identify the diagnosed targets: Lion Gate's $F$ and Pantheon's $P$. Four branches share two baselines; they are not four independent experiments.}\label{fig:revision-deltas}
\end{figure}

Lion Gate B targets the relation between the opposed animals, raised paws and central pedestal; $F$ increases by $0.084$. Pantheon B targets upper-portico proportions; $P$ increases by $0.044$. In both cases the diagnosed target has the largest component increase (Fig.~\ref{fig:revision-deltas}). Aggregate BAS rises by $4.091$ and $2.782$, respectively. Pantheon A instead increases $F,V$ while decreasing $G,P$ and aggregate BAS, illustrating why local visual improvement need not improve every diagnostic.

These actionable edits do not establish a general success rate or causal advantage: A precedes B in the same constructor context, budgets differ, and there are only two subjects. Pantheon's $G,V$ cover the visible portico; concept-guided and hollow-dome designs are separate states. Stronger tests should randomize order and match budgets under fixed contracts.

\section{Discussion}
\lead{Transferable design principles}
Shared techniques support object-specific constructions: repetition creates rhythm, offsets differentiate profiles, and flexible parts retain continuous lines. Feedback prioritizes features; BAS diagnoses deficiencies without capturing every improvement.

\lead{Limits of architectural abstraction}
At its very small chosen scale, the Sphinx in the Giza skyline loses facial identity and body posture (Supplementary Material, model~2 and close views). Further iteration cannot arbitrarily replace missing spatial degrees of freedom. The overly narrow dark facade zone of the Bonn skyline's Langer Eugen component (Supplementary Material, model~88) and shortened nave of Speyer Cathedral (Fig.~\ref{fig:orders}) are instead proportional deficiencies of the designs. Pompidou's extra escalator supports (Fig.~\ref{fig:range}; Supplementary Material, model~65) expose another trade-off: a connection may intrude into a volume that is open in the original. These cases motivate separate diagnosis of representation capacity, form, and feature selection. 

\begin{figure}[t]\centering
\includegraphics[width=\columnwidth]{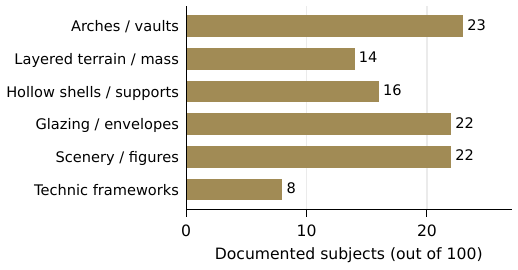}
\caption{Recurrent construction knowledge without a dedicated recipe among the 19 catalogue entries. Counts are documented lower bounds, with overlapping families. These are coverage gaps in the resource, not missing features or failure rates of the models.}\label{fig:catalogue-gaps}
\end{figure}

\lead{Next methodological steps}
The audit identifies recurring constructions without dedicated recipes (Fig.~\ref{fig:catalogue-gaps}): arches and vaults in at least 23 subjects, glazing in 22, and scenery or figures in 22. These are resource gaps, not necessarily missing model features. They motivate modules combining part selection, parameter bounds, bearing conditions and assembly order. Controlled ablations should test their effect on quality and efficiency.

Blinded, matched-budget trials should calibrate BAS and test technique knowledge, metric diagnosis and human selection separately. Geometric checks must complement visual assessment.

\begin{figure}[t]\centering
\includegraphics[width=\columnwidth]{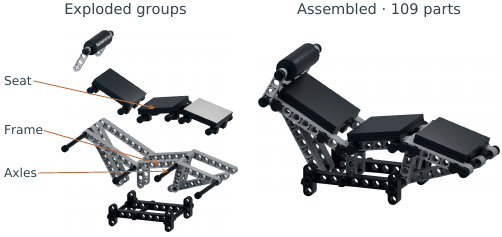}
\caption{LC4 by Le Corbusier, Pierre Jeanneret and Charlotte Perriand, 109 parts: exploded frame, axles and seat (left); assembled fixed pose (right). This is not a verified assembly sequence; sliding adjustment is omitted.}\label{fig:lc4}
\end{figure}

\lead{Toward functional design}
The LC4 (Fig.~\ref{fig:lc4}) relates seat geometry to a Technic frame and axles. Like Tower Bridge's bascules and the folding facade, it suggests a progression toward functional assemblies. Generating mechanisms from functional descriptions would additionally require joint-axis alignment, clearance checks, load analysis and task-level verification.

\section{Conclusion}
Architectural brick modeling makes generative design concrete: agents translate visual intentions into parts, techniques, and scale. Our editable assemblies connect varied architectural forms to inspectable construction knowledge. The technique audit documents reuse, BAS components provide distinct diagnostics, and targeted examples translate deficiencies into revisions. The physically assembled Arch of Constantine demonstrates transfer to tangible construction.

Part economy is an additional objective: consolidation reduces the Arch of Constantine from 3,003 to 2,026 parts (32.5\,\%) while preserving its architectural expression (Supplementary Material, Section~14). Joint optimization of part count, connections and assembly order could address unnecessary complexity. Limits remain in part vocabularies, view-dependent assessment, proportions and construction validation. Tower Bridge's bascules, the Al-Bahar facade and the Technic LC4 (Fig.~\ref{fig:lc4}) point toward functional models: users could specify a machine's behaviour and collaborate with an agent to construct and verify it.

\section*{Use of Generative AI}
The documented work used OpenAI Codex Desktop with GPT-6 Astra (\texttt{gpt-6-astra}), 14 September--1 October 2026; OpenAI image generation supported concept studies. The authors also used Anthropic Claude (author-reported: Opus 5.5, Max setting) to discuss and organize the 19 construction techniques. This use concerns knowledge preparation, not an additional generation evaluation. Tool-version details and preparatory exploratory use are disclosed in the Supplementary Material. AI was intrinsic to agentic construction and revision, and also supported coding and software routines, analysis, substantial drafting and editing, document organisation, visualisation, and publication-task automation.

The authors established the research direction, ideas, methodology and evaluation criteria, and remain responsible for the results. They checked intermediate and final models, measurements, figures and text against references and project evidence, correcting errors. Examples, protocols and limitations are documented in the supplement. Inputs were public references, web research and author-provided materials/instructions; no sensitive human-subject or confidential third-party research data were supplied.
\balance

\end{document}

\onecolumn\raggedbottom\maketitle
\begingroup
\renewcommand{\thefootnote}{*}
\footnotetext[1]{Corresponding author: \href{mailto:dominik.michels@kaust.edu.sa}{dominik.michels@kaust.edu.sa}. KAUST Computational Sciences Group, Campus Building 1, Floor 2, 23955-6900 Thuwal, KSA.}
\endgroup

\section{Guide to the Supplement}
This supplement begins with the quantitative analyses (Section~\ref{supp:quantitative}), followed by the measurement protocol, computational costs and construction techniques. The architectural model portfolio and its index conclude the supplement (Section~\ref{supp:portfolio}). The portfolio comprises 100 subjects and 102 brick assemblies: the Einstein Tower is shown at three sizes, while each remaining subject has one model. Monumental buildings, urban ensembles, skylines and landscape dioramas are complemented by two articulated architectural prototypes. Architectural ornament and furniture studies precede a final courtyard study with three perpendicular stair orientations.

\paragraph*{Reading the illustrations.}
A \emph{CAD view} is a rendering of the digital model's individual brick parts. A \emph{detail view} uses a closer camera to reveal construction features. In a \emph{cutaway view}, specified roof or wall assemblies are hidden to expose the interior; this is a display operation, not a physical cut through bricks. An \emph{exploded view} separates components to explain their assembly. Photographs, historical reconstructions, maps and generated concept images are labelled separately. Different panels need not share a viewpoint or display scale.

The reference photographs provide illustrative architectural comparisons. Construction inputs could include several views, descriptions, reconstructions and maps, with agents researching further information as needed. Historical city models are interpretations rather than archaeological reconstructions of a single date. Image credits appear alongside the illustrations.

\paragraph*{Construction knowledge and review.}
The authors extracted and organized construction techniques into a resource for agent-guided design. The illustrated catalogue describes 19 techniques used in the examples and relates them to model features and part assemblies. Manual inspection supports the construction assessment of the selected main-paper assemblies, with a documented exception for unsupported members between Tokyo Tower's two platforms (model~72). A physical build of the Arch of Constantine is documented in the main paper. The model pages identify unresolved geometric, structural, and representational limitations; a single physical demonstrator does not validate the whole collection.

\paragraph*{Use of generative AI.}
The documented design and manuscript work used OpenAI Codex Desktop with GPT-6 Astra (model identifier \texttt{gpt-6-astra}) from 14 September to 1 October 2026. The retained session metadata identify this model alias, not an immutable backend snapshot. The authors also report exploratory use of ChatGPT before this interval; exact dates and model versions for that preparatory activity were not retained. The authors additionally report using Anthropic Claude with Opus 5.5 at the Max setting to discuss and structure the catalogue of 19 construction techniques. These tool and model labels and the setting follow the authors' account; this use concerns preparation of the technique resource. OpenAI's integrated image-generation tool supplied concept images for image-guided studies. Its backend version was not recorded; these images are labelled as generated concepts, not photographs or evidence of a completed brick assembly. Final assembly views and construction animations are rendered from the native part geometry; generated concept imagery is not substituted for those model-derived views.

Generative AI was intrinsic to the agentic method: it assisted reference interpretation, technique selection, part-based construction, diagnosis, and iterative revision. It additionally supported coding and implementation routines, analysis, substantial drafting and editing, document organisation, figure preparation, visualisation, and automation of publication tasks. The authors determined the research direction, core ideas, scientific methodology, and evaluation criteria, and retain responsibility for the submitted content and conclusions.

The authors reviewed intermediate stages and final outputs, checking model features against architectural references and inspecting the reported measurements, code-derived results, figures, and text. Detected errors were corrected. The examples, worked score calculations, construction assessments, and recorded limitations in this supplement make that assessment inspectable; review does not imply that every assembly was physically built or that all structural behaviour was tested. The AI inputs comprised public architectural references and web research together with author-provided project materials and interaction. No sensitive human-subject or confidential third-party research data were supplied. Private interaction logs and account data are not included in the publication materials.

\clearpage\section{Exploratory Quantitative Analysis}
\label{supp:quantitative}
This section examines the construction vocabulary, size, scoring behaviour and interaction evidence in the portfolio. It complements the illustrated examples with descriptive measurements and identifies hypotheses for a controlled evaluation. Unmeasured designs are not assigned BAS values. The Brick Abstraction Score (BAS) combines geometry ($G$), proportions ($P$), feature fulfillment ($F$), and perceptual similarity ($V$); Section~\ref{supp:bas-method} gives the full measurement protocol.

\paragraph*{Units of analysis.}
There are 100 subject families and 102 selected native assemblies: the three Einstein Tower sizes form one family. Geometry uses all 102 assemblies, including bases, terrain and supports. Technique occurrence is counted once per subject, taking the union of its variants. The component analysis uses the 46 explicitly scoped evaluated states in Section~\ref{supp:corpus-bas}, associated with 41 subjects. A measured state can differ from the displayed portfolio assembly: each score contract identifies the assessed view, region and design state. The remaining 59 subjects have no component measurements. Four matched revision branches are analysed separately; they share two baselines and are not four independent subjects.

\paragraph*{Interpretation.}
This is a purposively selected design collection, not a random sample of architecture. Typology is an analyst-assigned description of the dominant represented object, with one class per subject. The classes support visual comparison rather than a historical-style taxonomy. No hypothesis tests or population confidence intervals are reported. Counts, ranges and correlations describe the retained evidence; they do not establish causal benefits of a technique, feedback or increased computation. Missing measurements are never replaced by zero.

\paragraph*{Reading guide.}
The analysis proceeds from the construction vocabulary to geometry, then BAS diagnostics and interaction evidence. Each view distinguishes what is measured from what remains a hypothesis. The technique and feedback annotations are retrospective, AI-assisted interpretations with explicit evidence rules; they are not an independent expert annotation study.

\begin{center}\small\renewcommand{\arraystretch}{1.22}
\begin{tabular}{@{}p{40mm}p{33mm}p{92mm}@{}}\toprule
Analysis & Coverage & Interpretation\\\midrule
Catalogue vocabulary & 100 subjects, 19 principles & Documented applications, not exhaustive absence labels.\\
Geometry & 102 native assemblies & Full-mesh physical bounds, including bases and terrain.\\
Nominal scale & 17 subjects & Retained dimension-specific design declarations.\\
BAS components & 46 states, 41 subjects & The assessed view, region and design state remain part of the measurement.\\
Targeted revision & 4 branches, 2 subjects & Matched descriptive examples, not independent randomized trials.\\
Human feedback & 57 items, 36 subjects & Documented requests; missing events do not demonstrate autonomy.\\
Resource accounting & 100 subject entries & Different scope classes are kept separate.\\\bottomrule
\end{tabular}\end{center}

\clearpage\subsection{Frequency of Construction Techniques}
A single AI-assisted annotator audited the 19 illustrated catalogue principles against the selected native assemblies, model documentation and construction routines. A positive application requires model-specific context, not merely the presence of a potentially relevant part identifier. A \emph{geometric witness} records a checked native datum or connection/pose relationship; \emph{documented + CAD-supported} requires a technique-specific source and relevant native assembly. Neither status certifies whole-model physical stability. Plausible but unresolved candidates are excluded. A blank assignment means no positive evidence assigned, not a proof of absence.
\begin{equation}
n_t=\sum_{i=1}^{100}\mathbf{1}\{\text{a supported application of technique }t\text{ is documented for subject }i\}\,.
\end{equation}
Each subject contributes at most once per technique; Einstein uses the union across its three sizes. Different techniques may coexist, so the percentages do not form a partition. Counts are conservative documented lower bounds from this retrospective audit, not detector recall or an exhaustive segmentation of the models. No independent expert inter-rater agreement was measured.
\begin{center}\includegraphics[width=\linewidth]{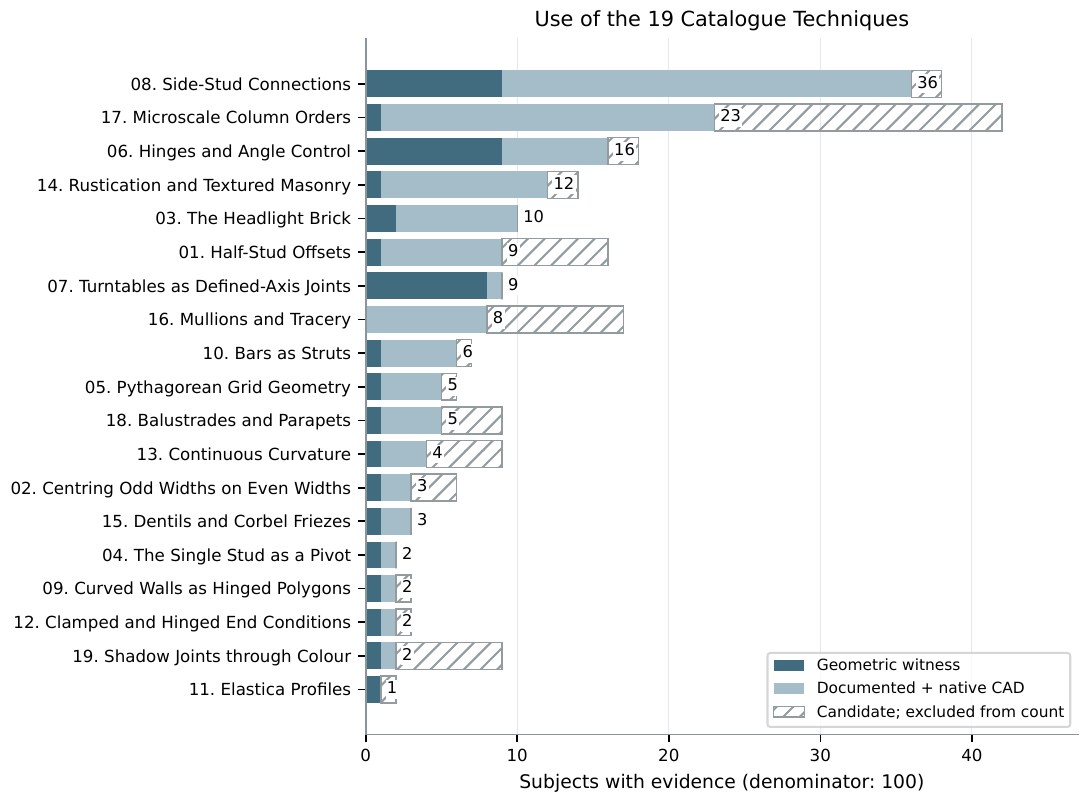}\end{center}
\noindent Q1. Filled bars count supported subjects; hatched extensions show unresolved candidates separately. Bar labels give the filled count. Technique numbers match the illustrated catalogue.

\paragraph*{Interpretation.} The audit supports 158 subject--technique applications across 71 subjects. Side-stud construction and microscale column orders recur broadly, whereas several specialized curve and end-condition principles have only a few documented applications. This supports a reusable but unevenly represented vocabulary; it does not measure the necessity or success rate of a technique.
\clearpage\subsection{Catalogue Coverage Gaps}
A catalogue gap here means recurrent construction knowledge without a dedicated recipe among the 19 entries. It does \emph{not} mean that the corresponding feature is absent or unsuccessful in a model. A general side-stud, hinge or offset principle can contribute without specifying the complete feature construction. The annotator grouped such additional knowledge into six families, using native/source context; families may overlap. No gap is inferred merely from an unassigned technique cell.
\begin{center}\includegraphics[width=\linewidth]{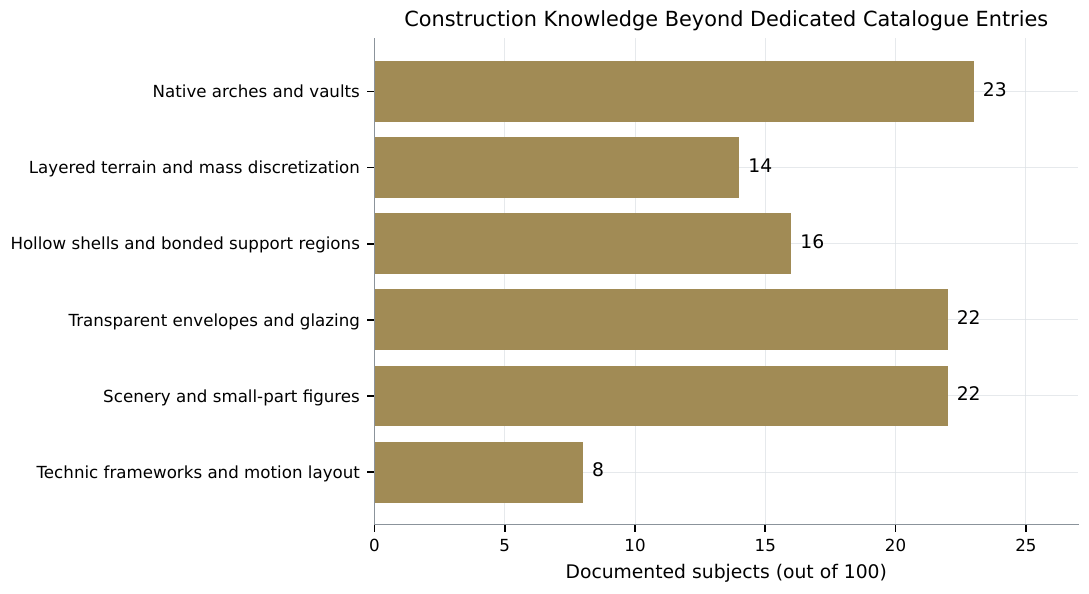}\end{center}
\noindent Q2. Documented lower-bound occurrence of six construction families lacking their own dedicated catalogue entry. These are roadmap frequencies, not failure rates.

\begin{description}
\item[Arches and vaults:] native span selection, support piers and bearing interfaces.
\item[Layered masses:] height fields, stepped terrain and annular contours distinct from continuously bent elements.
\item[Hollow structures:] shell thickness, cross-bonded floor regions, load paths and enclosed free space.
\item[Transparent envelopes:] compatible frames/inserts, glazing continuity and transparent shell support.
\item[Scenic construction:] water, vegetation, animal and human silhouettes, ornament and contextual vehicles.
\item[Technic frameworks:] pin/axle alignment, bearings, moving-part clearance and mechanism layout.
\end{description}
\paragraph*{Interpretation.} The vocabulary could expand from individual connection principles to feature-level recipes with explicit parameters and checks. The most frequently documented additional families are native arches, glazing and scenic construction. Their frequency motivates prioritization; it does not prove that adding recipes will improve outcomes without a controlled study.
\clearpage\subsection{One Feature, Several Constructions: Domes}
\begin{center}\includegraphics[width=\linewidth]{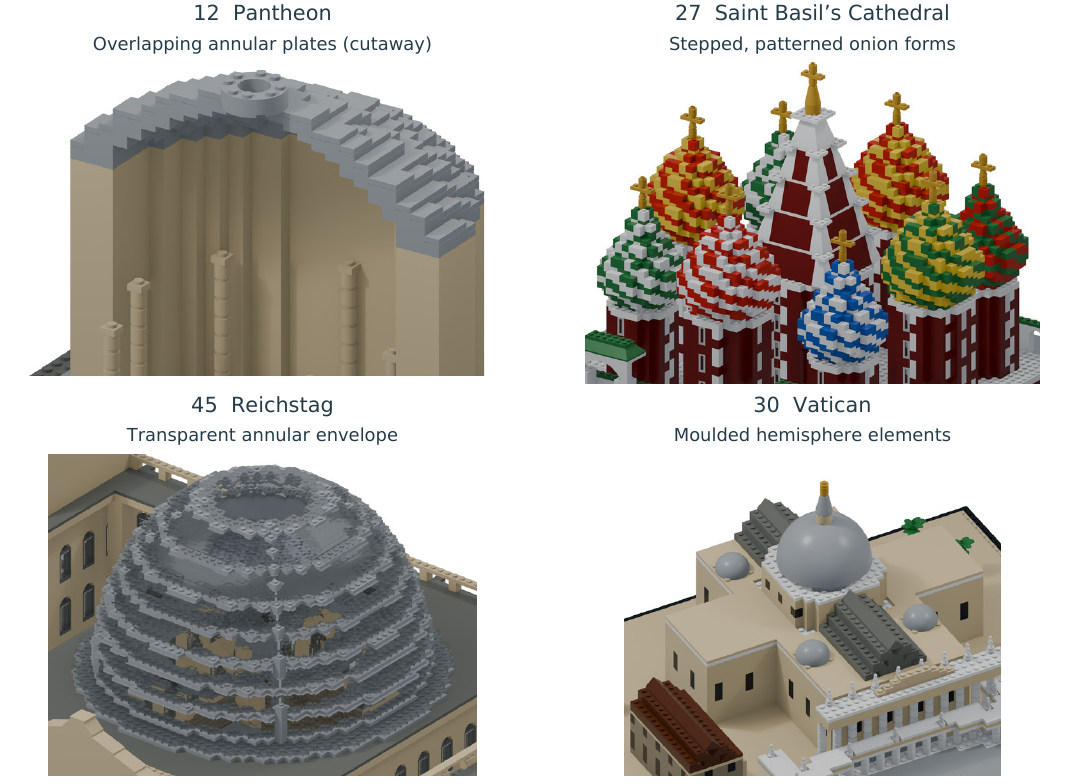}\end{center}
\noindent Q3. The Pantheon panel is a cutaway: a sector is hidden to expose the layered shell. The other panels are close views of their native assemblies. Four different dome interpretations use overlapping plate rings, stepped patterned masses, a transparent annular envelope and moulded hemisphere parts. Numbers before model names are portfolio identifiers throughout the four image plates. The selection compares constructions rather than ranking dome accuracy.
\clearpage\subsection{One Feature, Several Constructions: Colonnades}
\begin{center}\includegraphics[width=\linewidth]{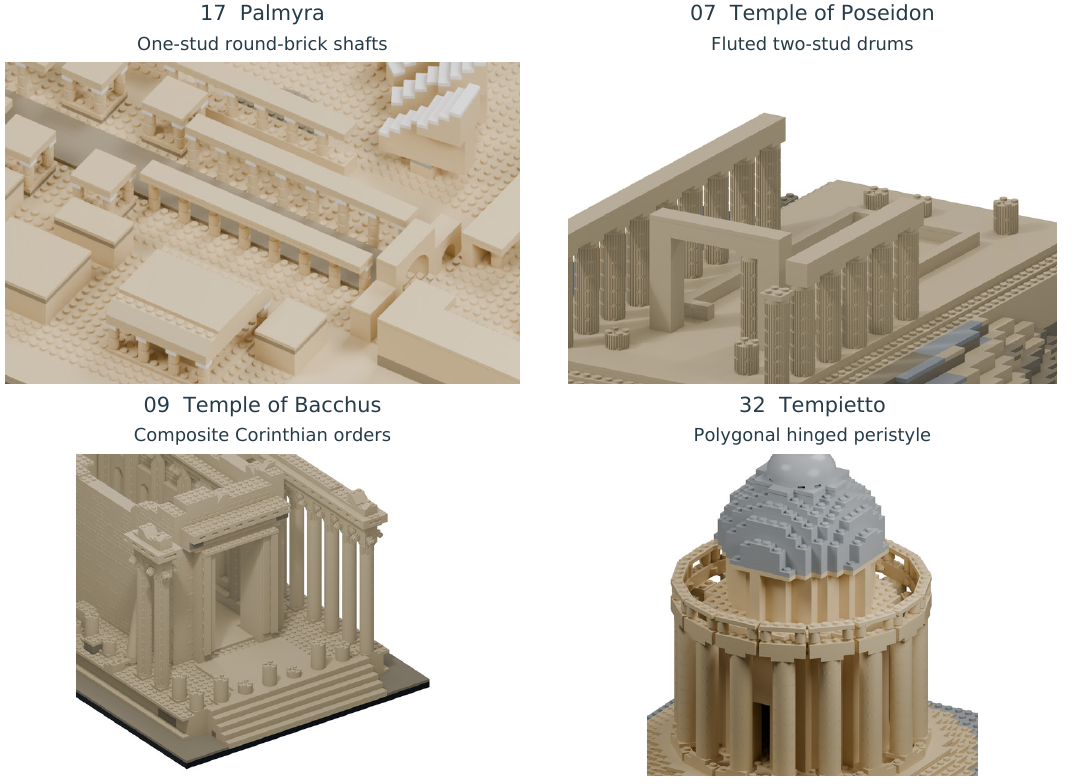}\end{center}
\noindent Q4. Round one-stud shafts, fluted larger drums, more articulated orders and a hinged polygonal peristyle express colonnades at different levels of abstraction. The views are cropped to the named feature and displayed at different image scales. All are native part assemblies; geometric closure and physical strength remain separate questions.
\clearpage\subsection{One Feature, Several Constructions: Roofs}
\begin{center}\includegraphics[width=\linewidth]{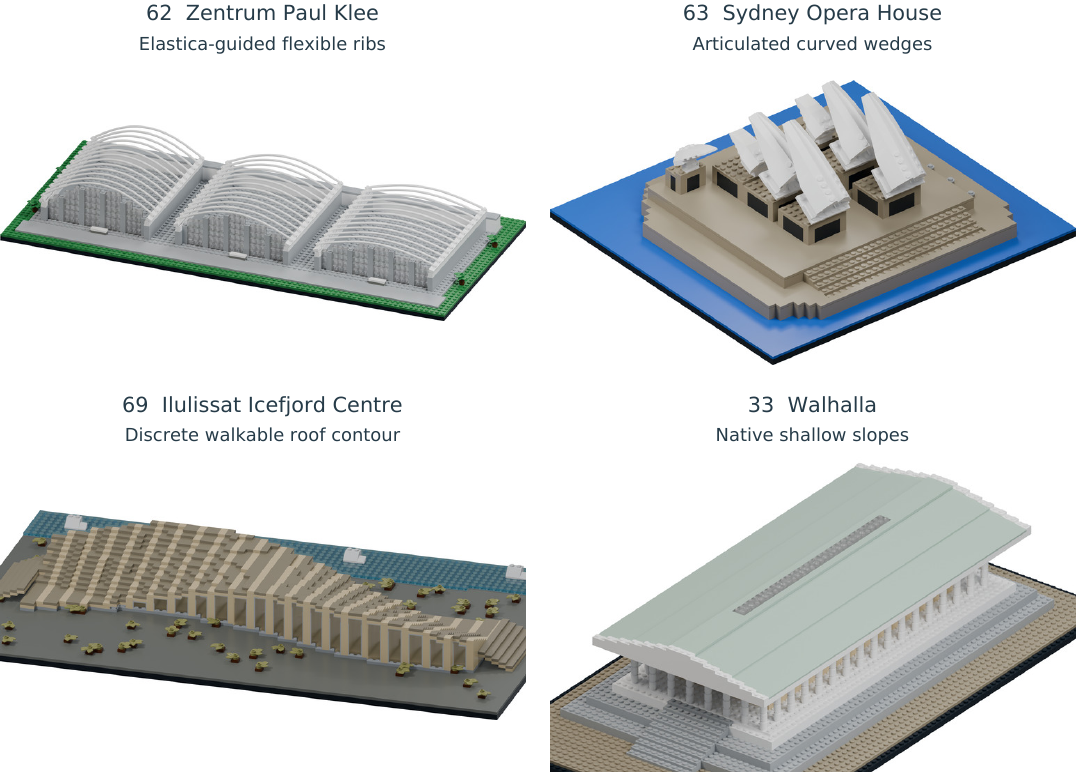}\end{center}
\noindent Q5. Flexible ribs, articulated shell planes, a discretized roof contour and shallow native slopes provide different ways to represent a roof. This is a qualitative demonstration of feature-to-technique choices, not evidence that one technique outperforms another for a common reference.
\clearpage\subsection{One Principle in Six Models: Hinges and Angle Control}
\begin{center}\includegraphics[width=\linewidth]{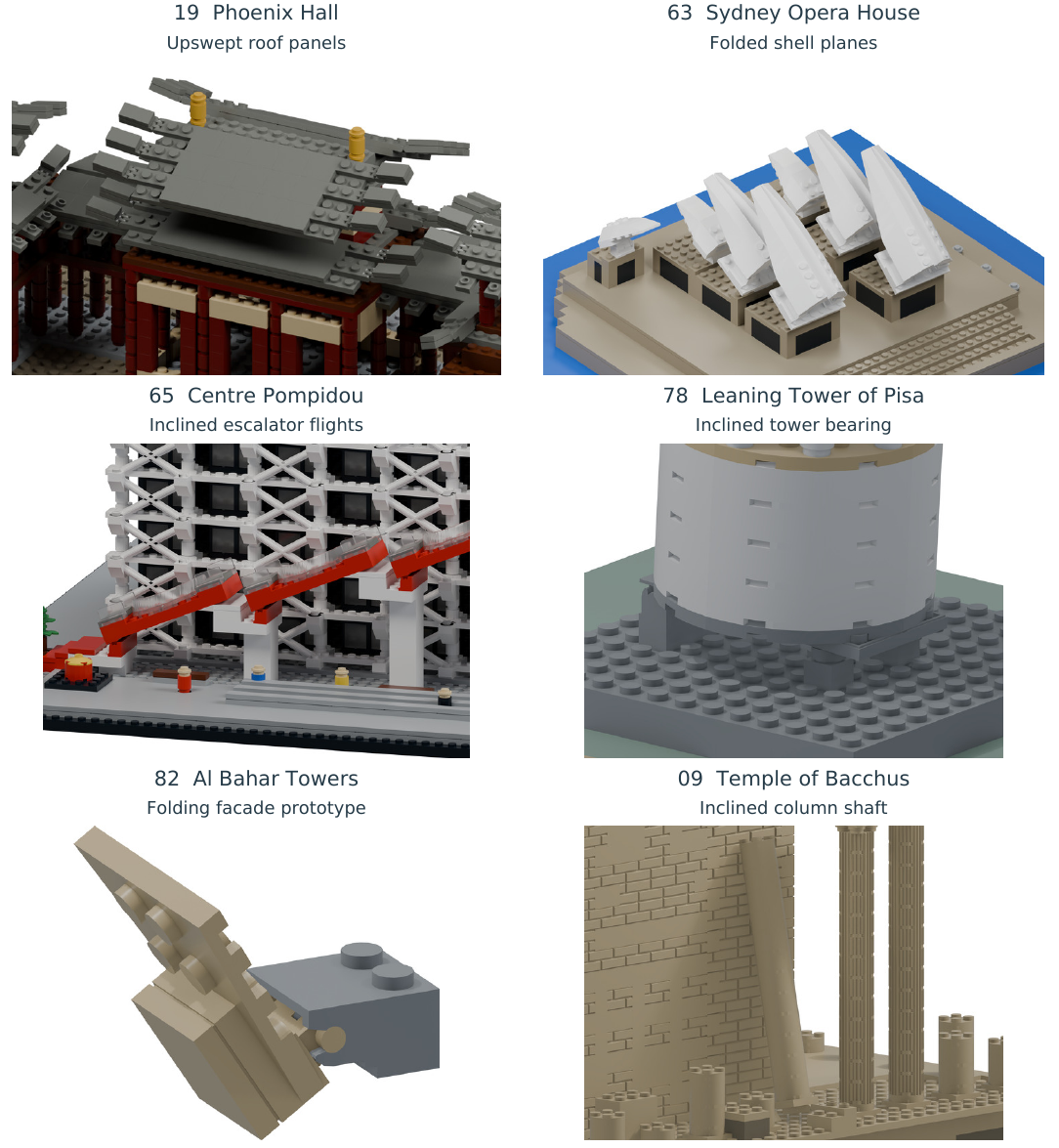}\end{center}
\noindent Q6. One catalogue principle sets roof pitch, shell-plane orientation, escalator inclination, tower tilt, a folding facade and a leaning column. Some joints locate a static angle; the facade panel is an articulated prototype whose mechanism differs from the real building. The views show the resulting assemblies, while the catalogue supplies the connection schematics. Shared terminology does not imply identical parts, load paths or motion functionality.
\clearpage\subsection{Physical Height and Part Count}
For assembly $i$, $N_i$ is the number of part instances. The world-space, axis-aligned bounds of the fully transformed native part meshes give width $W_i$, depth $D_i$ and height $H_i$ in centimetres, using $1\,\mathrm{LDU}=0.04\,\mathrm{cm}$. The measurement includes studs, the display base, terrain and model supports, and excludes the rendering floor. It is independent of the publication camera. Every mesh was resolved; all 102 counts agree with the corresponding selected assemblies.
\begin{equation}
\log_{10}N_i=\alpha+\beta\log_{10}H_i+\varepsilon_i\,.
\end{equation}
The line is an ordinary least-squares descriptive fit to the logarithms, not a physical scaling law.
\begin{center}\includegraphics[width=\linewidth]{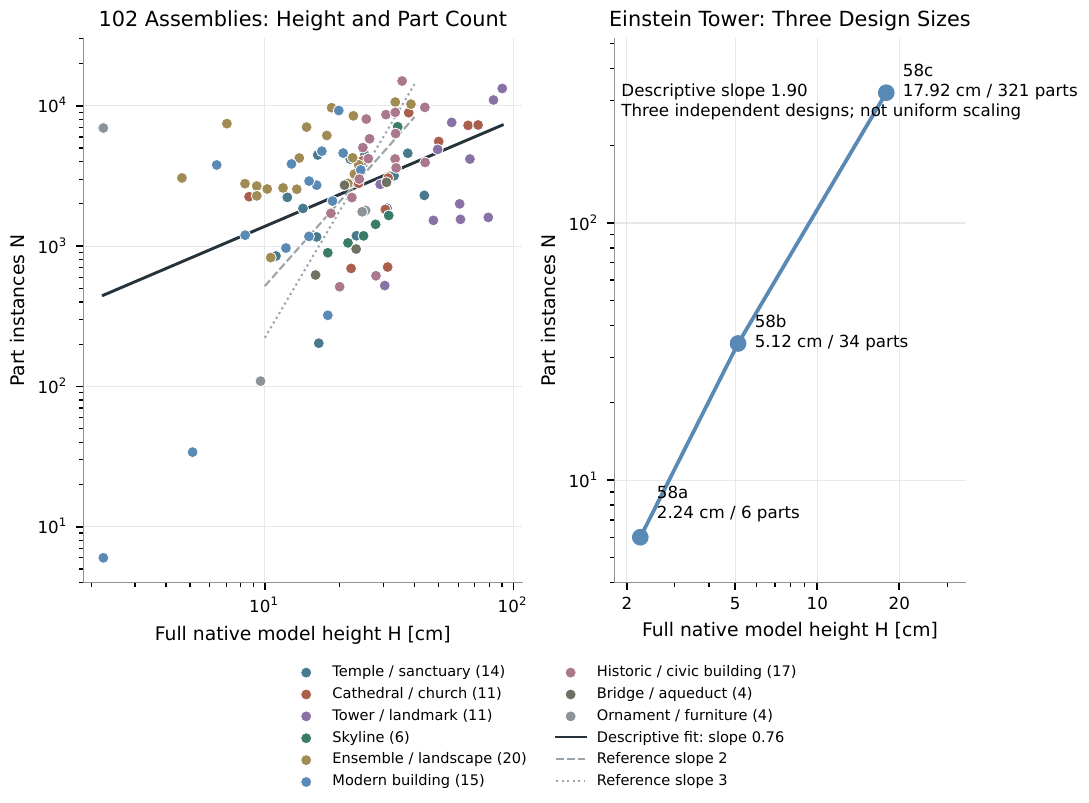}\end{center}
\noindent Q7. Native model height versus part count, coloured by typology. Reference slopes 2 and 3 are anchored at the collection medians solely as visual guides. The right panel isolates the three independently designed Einstein models.

The collection fit has slope 0.76 and $R^2=0.19$. Omitting the three Einstein states changes the slope to 0.37, demonstrating its sensitivity to the subject/size mixture. The within-subject Einstein fit has slope 1.90; three designs with changing part palettes do not establish a shell law.

\paragraph*{Interpretation.} Physical height alone explains relatively little of the collection's variation in part count. Footprint, terrain, open space, component size and design detail also matter. An exponent near two or three could characterize comparable uniformly refined shells or solids under additional assumptions; it cannot classify these heterogeneous models as hollow or solid.
\clearpage\subsection{Parts per Bounding-Box Volume}
We define the dimensioned assembly statistic
\begin{equation}
\rho_i^{\mathrm{box}}=\frac{N_i}{W_iD_iH_i}\quad[\text{parts}/\mathrm{cm}^3]\,.
\end{equation}
It counts discrete instances per enclosing box volume. It is neither plastic density nor an occupied-volume or void fraction: the denominator includes exterior air, and one part can have a very different size from another. A wide base or a slender tall landmark can reduce this value without changing an enclosed room.
\begin{center}\includegraphics[width=\linewidth]{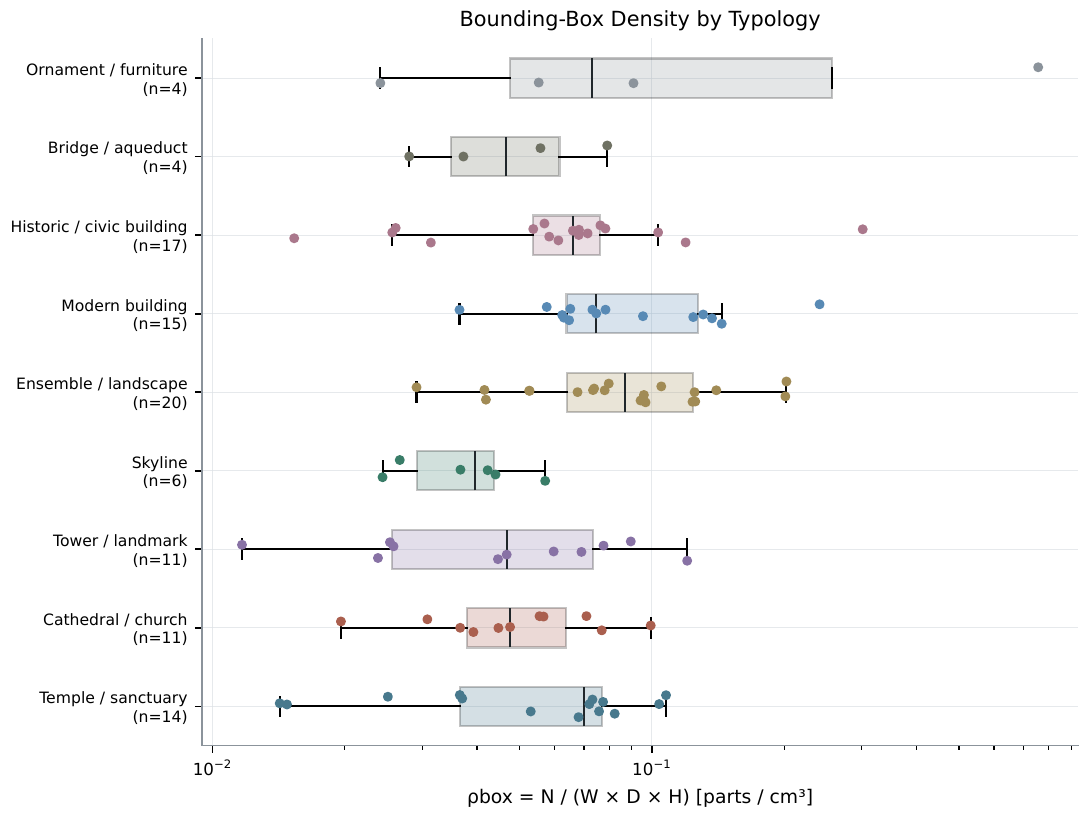}\end{center}
\noindent Q8. Boxes show quartiles and medians; whiskers extend to observed points within 1.5 interquartile ranges. All 102 observations are overlaid; vertical jitter has no numerical meaning. Colour categories match Q7.

The median is 0.0656 parts/cm$^3$. Tokyo Tower has the minimum (0.0117); the shallow Nennig mosaic has the maximum (0.7567). This contrast illustrates how aspect ratio and representation enter the statistic.

\paragraph*{Interpretation.} Bounding-box density describes spatial part economy, but is insufficient to evaluate hollow construction. A hollow-dome comparison should hold the object envelope and retained external features fixed and compare part counts directly, as in the consolidation study, or separately measure enclosed usable space.
\clearpage\subsection{Scale Declarations and Complete Size Ladder}
A numerical scale $1:x$ requires a specified correspondence between real and model dimensions. A preserved facade width need not imply the same vertical or site-spacing scale. Seventeen subjects retain an explicit approximate numerical declaration; their stated scopes and intervals are shown below. These are design declarations, not new measurements of architectural fidelity. The other 83 subjects have no retained uniform numerical declaration, or intentionally combine different scales. Assigning a single invented ratio to them would obscure precisely the abstraction being studied.
\begin{center}\includegraphics[width=\linewidth]{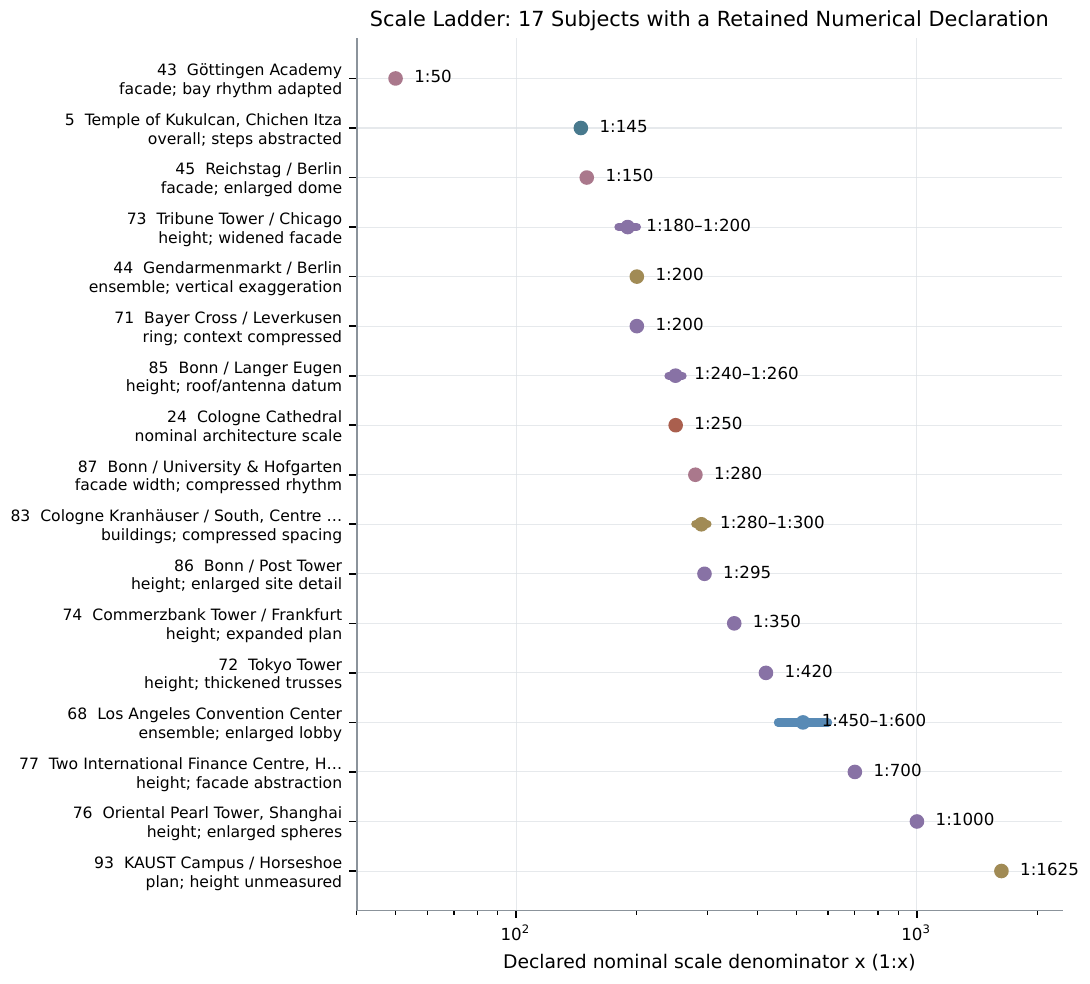}\end{center}
\noindent Q9. All 17 retained nominal scale declarations, sorted by their denominator (intervals by geometric midpoint). The bars retain declared ranges. Scope is printed beside each subject; dots without a range do not indicate exact survey accuracy.

\paragraph*{Interpretation.} Scale should be recorded as a dimension-specific contract rather than a single categorical label. The complete physical-height ladder on the next two pages complements the partial nominal-scale ladder without substituting centimetres for a real-world ratio.
\clearpage\subsection{Complete Size Ladder}
\begin{center}\includegraphics[width=\linewidth]{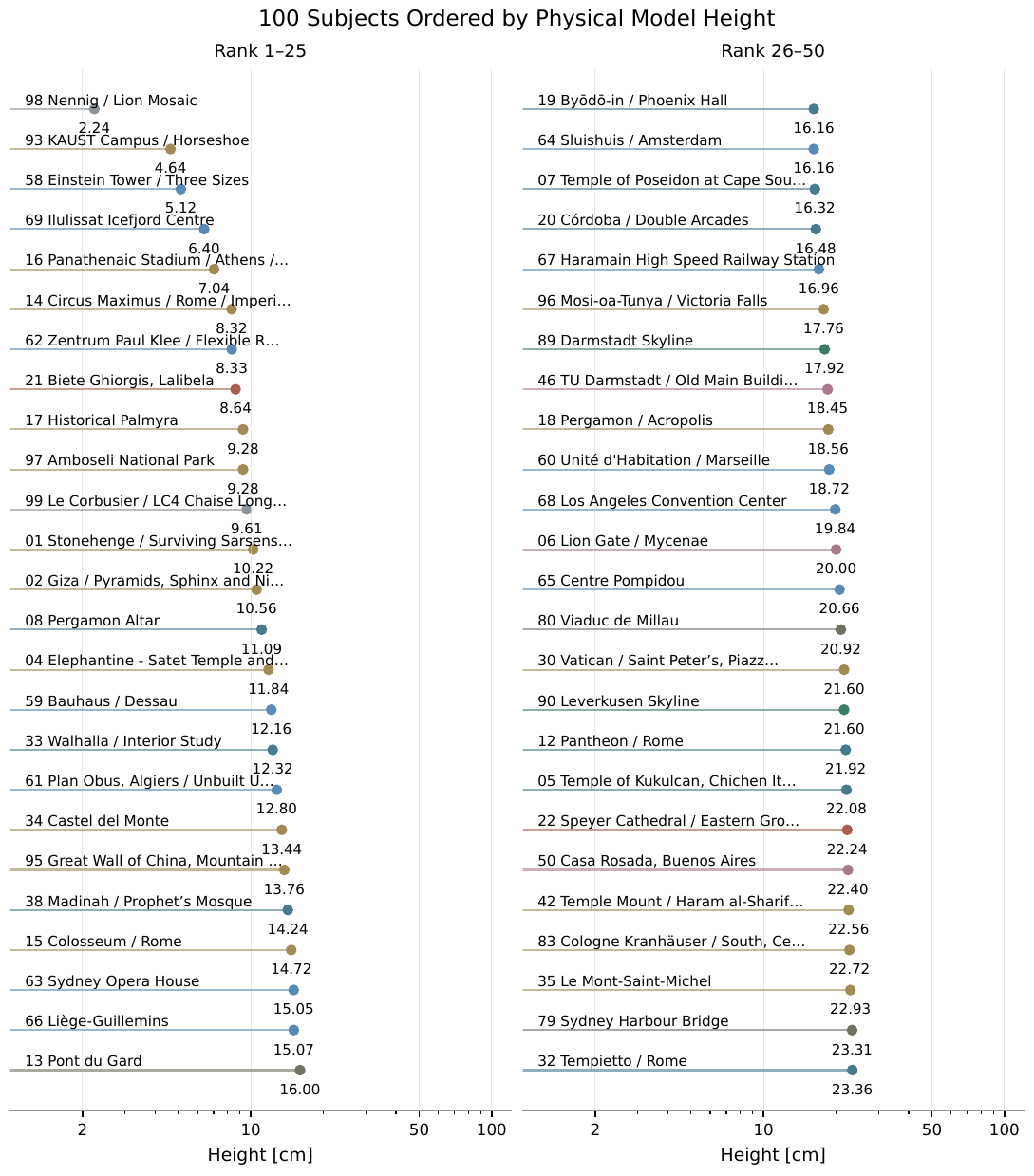}\end{center}
\noindent Q10. Height ranks 1--50. Numbers before titles are portfolio subject numbers; numbers below points are centimetres. The middle Einstein size represents that family only in this overview. All three assemblies remain in Q7 and the measurement table.

\clearpage\subsection{Complete Size Ladder (continued)}
\begin{center}\includegraphics[width=\linewidth]{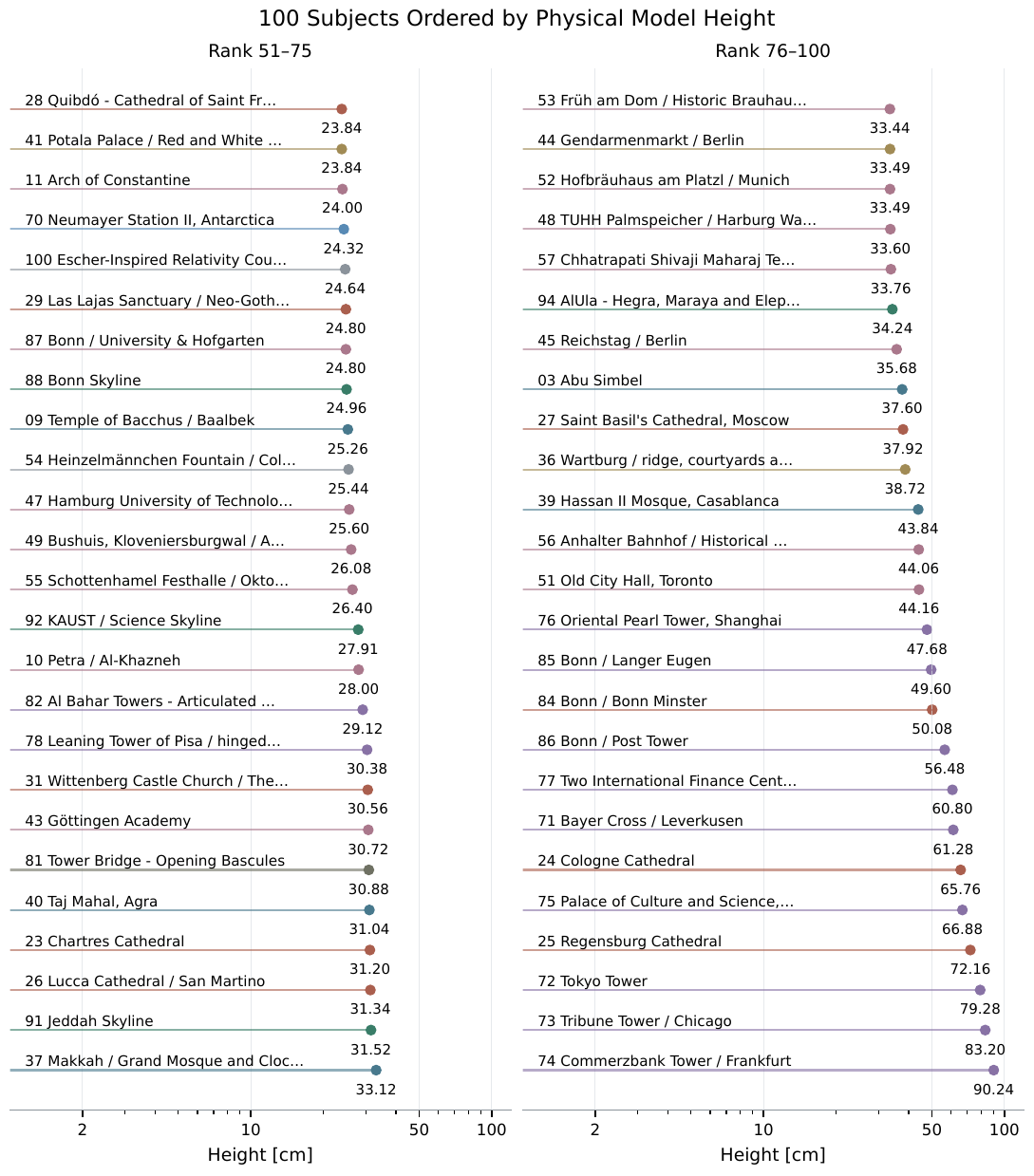}\end{center}
\noindent Q11. Height ranks 51--100. Numbers before titles are portfolio subject numbers; numbers below points are centimetres. The middle Einstein size represents that family only in this overview. All three assemblies remain in Q7 and the measurement table.

\clearpage\subsection{Distribution and Dynamic Range of BAS Components}
\begin{center}\includegraphics[width=\linewidth]{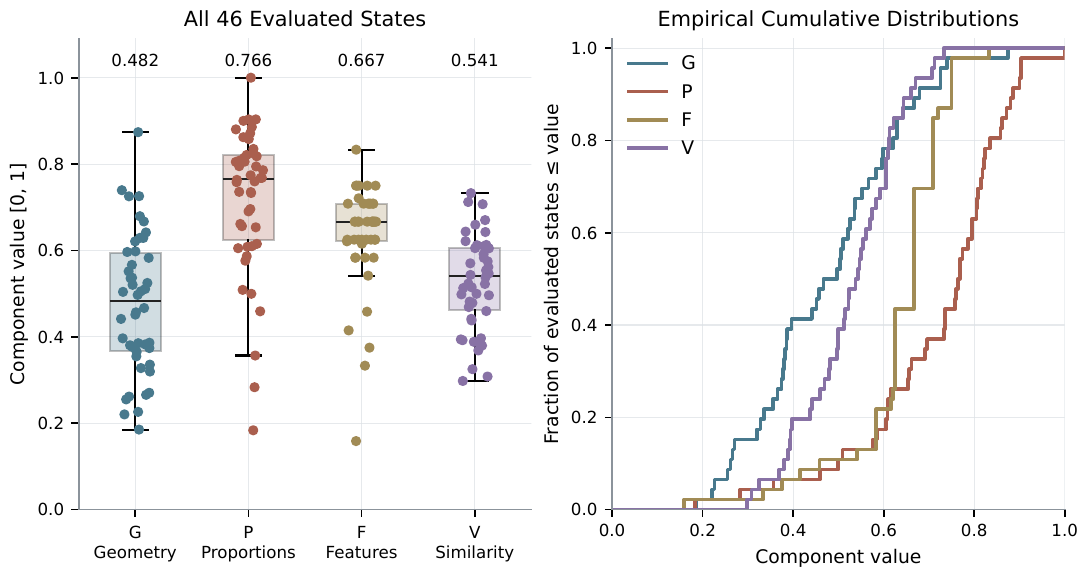}\end{center}
\noindent Q12. Boxes show the central 50\,\% and medians of the 46 retained evaluated states; whiskers follow the 1.5-IQR rule. All values are overlaid. Numbers above boxes are medians. The empirical cumulative curves expose tied feature ratings and tail behaviour.

\begin{center}\small\begin{tabular}{lrrrrrr}\toprule
Component & Min. & 25th pct. & Median & 75th pct. & Max. & SD\\\midrule
G & 0.185 & 0.368 & 0.482 & 0.593 & 0.874 & 0.159\\
P & 0.184 & 0.625 & 0.766 & 0.820 & 1.000 & 0.168\\
F & 0.159 & 0.622 & 0.667 & 0.708 & 0.833 & 0.120\\
V & 0.298 & 0.462 & 0.541 & 0.606 & 0.733 & 0.108\\
\bottomrule\end{tabular}\end{center}
$G<P$ in 41 of the 46 states. Only 24 of 46 values of $V$ fall in $[0.50,0.66]$; its full range is $[0.298,0.733]$. Thus $V$ has measurable variation, although its sample standard deviation is lower than those of the other components. The common six-feature ordinal rubric creates visible ties in $F$.

\paragraph*{Interpretation.} Geometry is numerically more restrictive than the proportion component in most measured states, while learned similarity is not constant. This does not show that geometry is objectively the weakest design attribute: component calibrations, view alignment, masks and annotation rubrics differ. The collection does not establish perceptually equal unit changes between components.
\clearpage\subsection{Component Dependence}
\begin{center}\includegraphics[width=\linewidth]{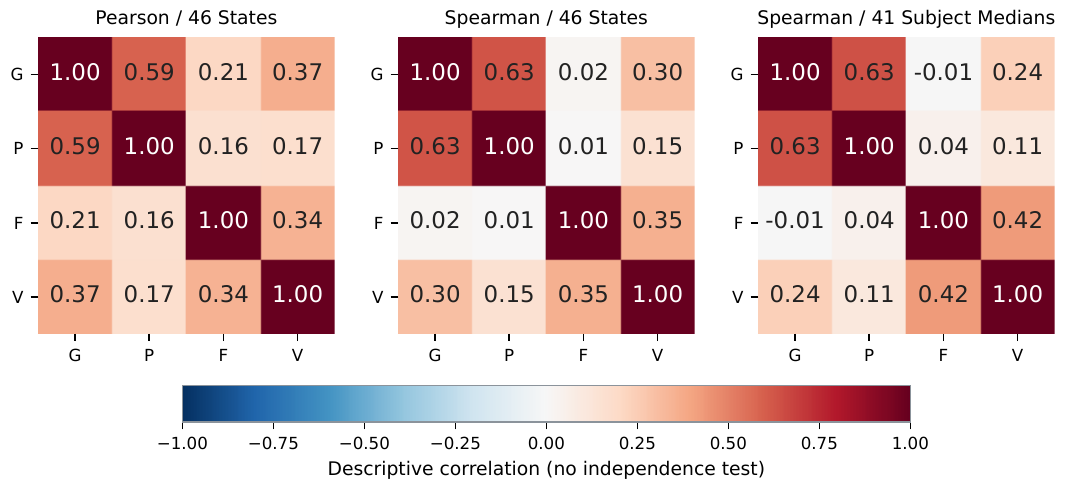}\end{center}
\noindent Q13. Pearson correlations measure linear association; Spearman correlations use average ranks for ties. The right matrix first replaces multiple evaluated states/regions of a subject by their component-wise medians, yielding 41 equally weighted subjects. This is a weighting sensitivity check, not a new BAS contract.

The largest off-diagonal rank correlation is between $G$ and $P$: $r_s=0.629$ across states and $0.633$ after subject aggregation. $F$ has near-zero rank correlation with $G$ and $P$ in both views. The state-wise rank correlations of $V$ with $G$, $P$ and $F$ are $0.299$, $0.150$ and $0.354$, respectively.

\paragraph*{Interpretation.} The component diagnostics are not numerically interchangeable in this sample. The weak relationships involving $F$ motivate retaining explicit feature annotations alongside envelope geometry and image similarity. Moderate correlation does not prove redundancy, and weak correlation does not establish perceptual validity or an optimal BAS weight. Those questions require independent judgements and controlled feature perturbations.
\clearpage\subsection{Do Targeted Revisions Improve the Intended Component?}
Four retained branches compare two shared starting models with a qualitative-reference condition A and a component-informed condition B. Saved target descriptions precede the recorded score evaluation; they are not an independently preregistered protocol. Revision-type labels below follow those descriptions, not the observed score changes. Reference masks, proportion contracts and component weights are fixed within each subject comparison.
\begin{equation}
\Delta c=c_{\mathrm{after}}-c_{\mathrm{before}},\qquad c\in\{G,P,F,V\}\,.
\end{equation}
\begin{center}\includegraphics[width=\linewidth]{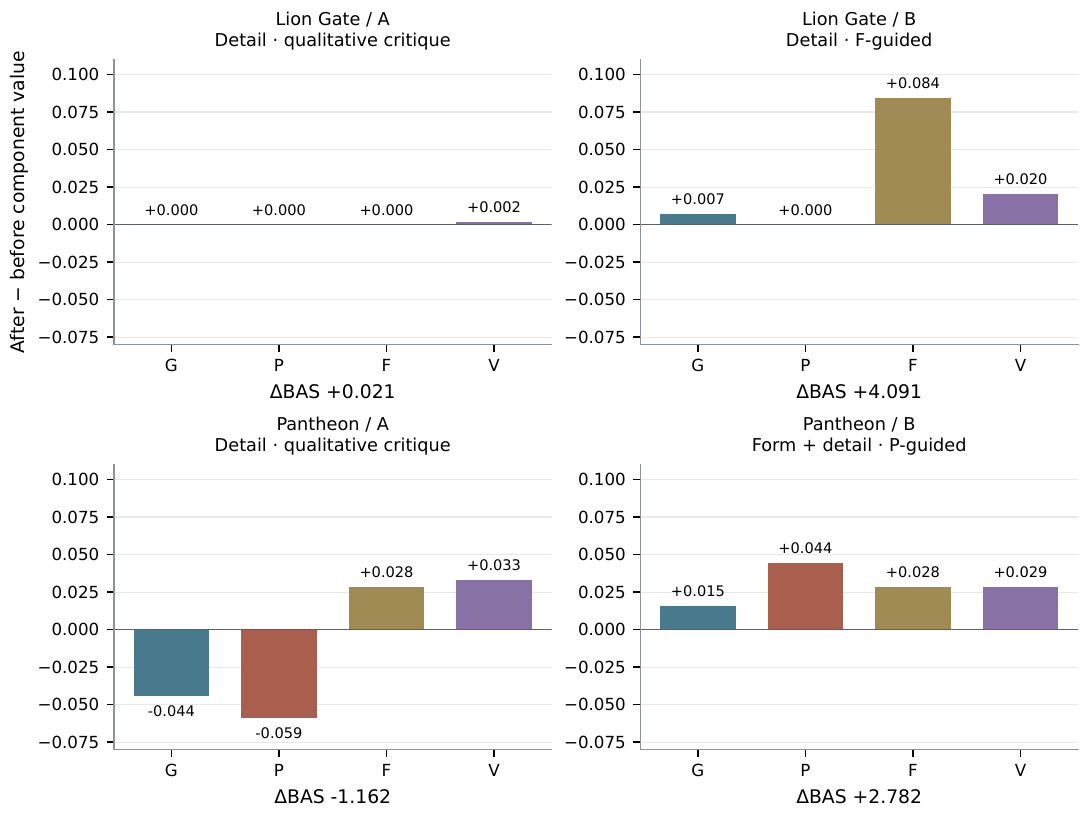}\end{center}
\noindent Q14. Component deltas for the four selected branches. Each panel is one branch, not a replicate. Lion Gate B targets feature relations; Pantheon B targets upper-portico proportions with a mixed form/detail intervention. A denotes qualitative critique; B denotes component feedback, not human versus autonomous design.

Lion Gate B has its largest component increase in the diagnosed target $F$ ($+0.084$); Pantheon B has its largest increase in $P$ ($+0.044$). For these two component-informed branches, both targets increase and exceed the other component deltas. The aggregate BAS changes are $+4.091$ and $+2.782$. In contrast, Pantheon A improves $F$ and $V$ but reduces $G$, $P$ and the aggregate BAS.

\paragraph*{Interpretation and coverage.} The two examples illustrate diagnostic steering and a possible trade-off between component improvements. They do not support a general revision hit rate: the same constructor saw A before B, effort was not token-matched, and both conditions share a baseline. No comparable numeric technique-only or repair-only branches are retained. Consequently those revision types are missing rather than zero-effect bars. A suitable next experiment would pre-register the target, randomize condition order and retain every candidate under a fixed budget.
\clearpage\subsection{Human Feedback and Autonomy Evidence}
An audited item is one subject and one requested goal in a design message. Related clauses are merged; a shared request for several subjects creates one item per subject. Initial creation briefs, permission to work independently, praise, portfolio selection and general manuscript formatting are excluded. Categories follow the request, not the resulting score. The audit covers retained model-specific request excerpts; it is a lower bound rather than a complete event-instrumented interaction history.
\begin{center}\includegraphics[width=\linewidth]{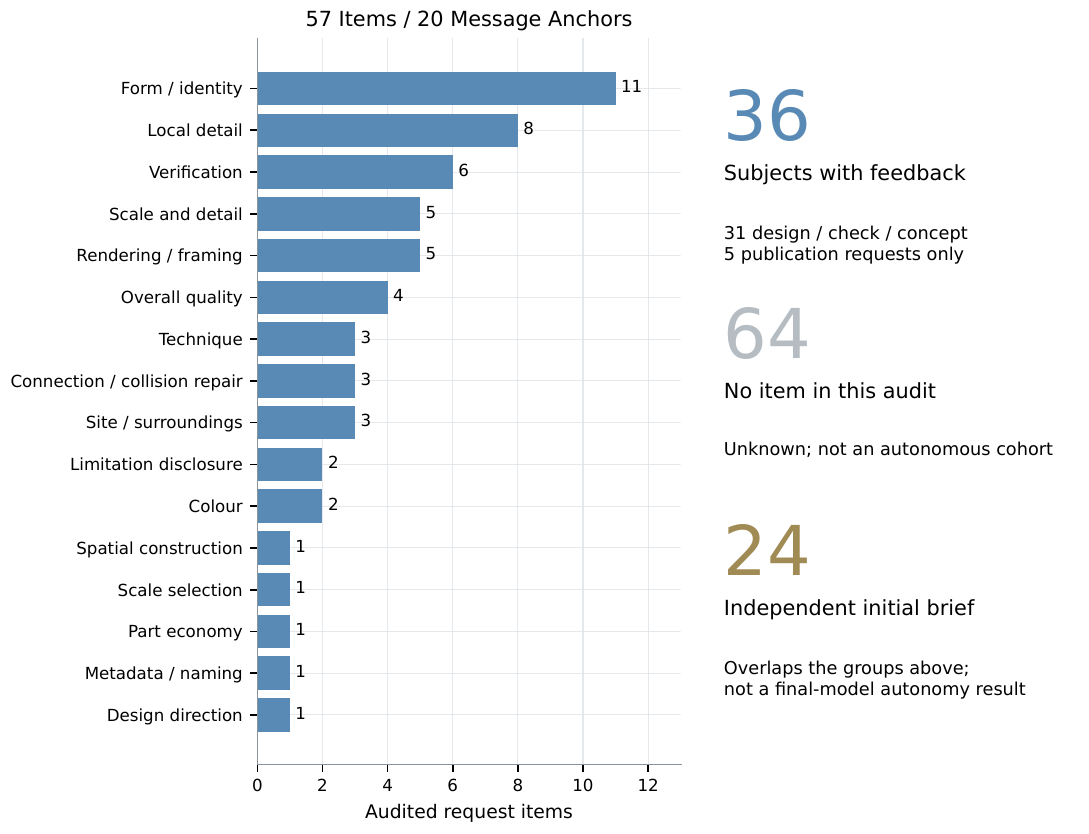}\end{center}
\noindent Q15. Fifty-seven coded items from 20 message anchors affect 36 subjects. The item categories form a partition; subject counts can overlap across categories. Of the items, 41 concern construction, six verification, two concept/scale selection and eight model-specific publication presentation. Priority levels were not recorded consistently, so no numeric priority histogram is inferred.

\paragraph*{Interpretation.} Human feedback in the retained examples addresses form, detail, scale, physical connections, contextual elements and presentation. Design, checking or concept feedback is documented for at least 31 subjects. The audit does not establish that the other 69 subjects were designed without feedback: five have publication-only records here and 64 have no audited item.

\clearpage\subsection{Coverage Before a Feedback Comparison}
\begin{center}\includegraphics[width=\linewidth]{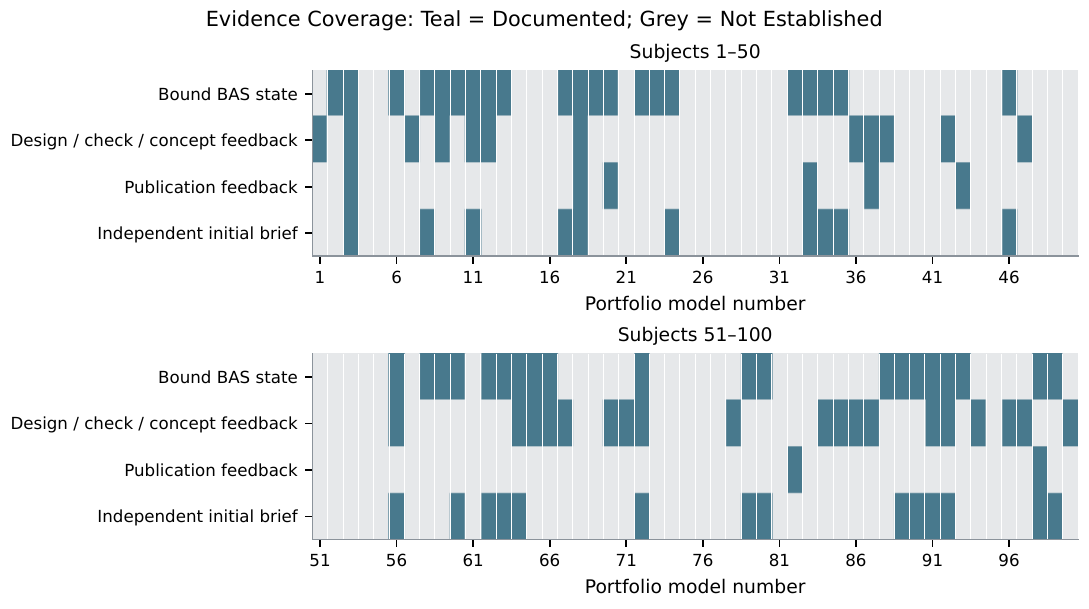}\end{center}
\noindent Q16. Subject-level evidence coverage for all 100 subjects. A coloured cell documents the named fact, not a successful outcome. A BAS state may cover a local region or an earlier design. The overlap of two coloured cells does not establish that a feedback event preceded that measured state.

An explicit request for independent execution and a corresponding initial native artifact are linked for 24 subject identifiers. This describes a bounded initial phase; it does not prove that the selected final model had no subsequent human influence. No complete-final-model autonomy rate can be established from these records. Missing event evidence is unknown, not a zero-intervention observation.

A BAS comparison labelled ``with human feedback'' versus ``without feedback'' would therefore create unsupported cohorts and potentially assign later requests to earlier scored states. We show the coverage matrix instead. The matched A/B experiments in Q14 concern agent-produced metric feedback, not human versus autonomous design.

\paragraph*{Interpretation.} The collection demonstrates both independent construction phases and human-guided revision, but a quantitative autonomy advantage remains unmeasured. A prospective event log should bind each request, its target and priority to the exact before/after assembly and score contract, while separating author feedback, agent critique and publication edits.
\clearpage\subsection{Typology Profiles}
The following profiles separate descriptive component behaviour from resource economy. We first replace repeated BAS states or regions of one subject by component-wise medians, then take the median across scored subjects in a typology. Each panel gives both its full subject count and BAS coverage. The size and technique axes use all subjects in that class: Einstein's density is the median of its three assemblies, while its technique mix is their union.
\begin{center}\includegraphics[width=\linewidth]{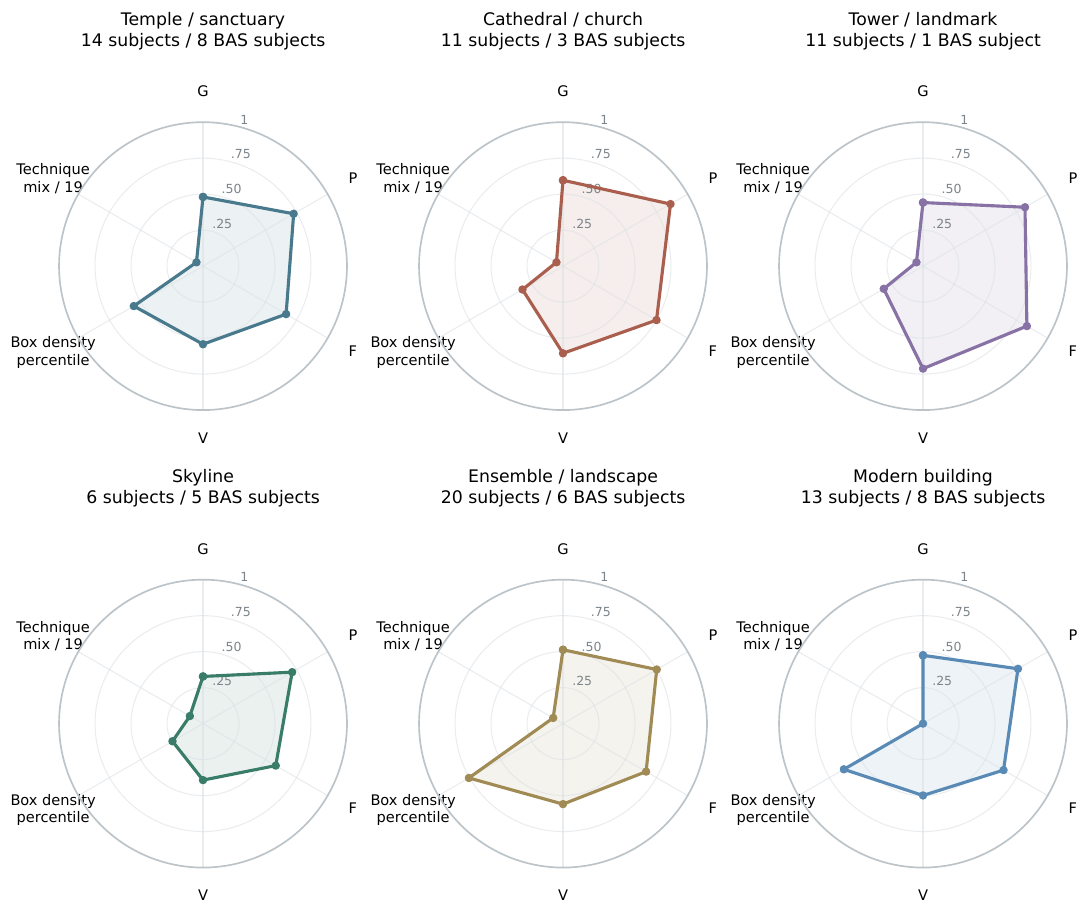}\end{center}
\noindent Q17. Six architectural typologies. $G,P,F,V$ retain their $[0,1]$ range. Technique mix is the confirmed lower-bound number of catalogue principles divided by 19. Box density is the mid-rank percentile among the 100 subject densities, $(\operatorname{rank}-0.5)/100$, with average ranks for ties. The resource axes and BAS axes can describe different subsets and states. Polygon area has no quality interpretation; larger is not necessarily better.

\paragraph*{Interpretation.} The profiles reveal differing representation and measurement coverage, rather than establishing which typology the method handles best. In particular, the tower BAS profile contains only Tokyo Tower, and several detailed buildings have no component evaluation. Technique counts are conservative evidence counts, not all construction operations; low counts do not imply a simple or poor model.
\clearpage\subsection{Tokens: A Separate, Scope-Stratified View}
Resource use is plotted separately from the radar because the retained token entries do not share a common measurement window. A shared scope may cover several subjects; an estimated allocation is not an isolated meter. Even dedicated scopes need not include the same phases. Averaging all entries by typology or folding a normalized token value into a common quality polygon would hide those differences.
\begin{center}\includegraphics[width=\linewidth]{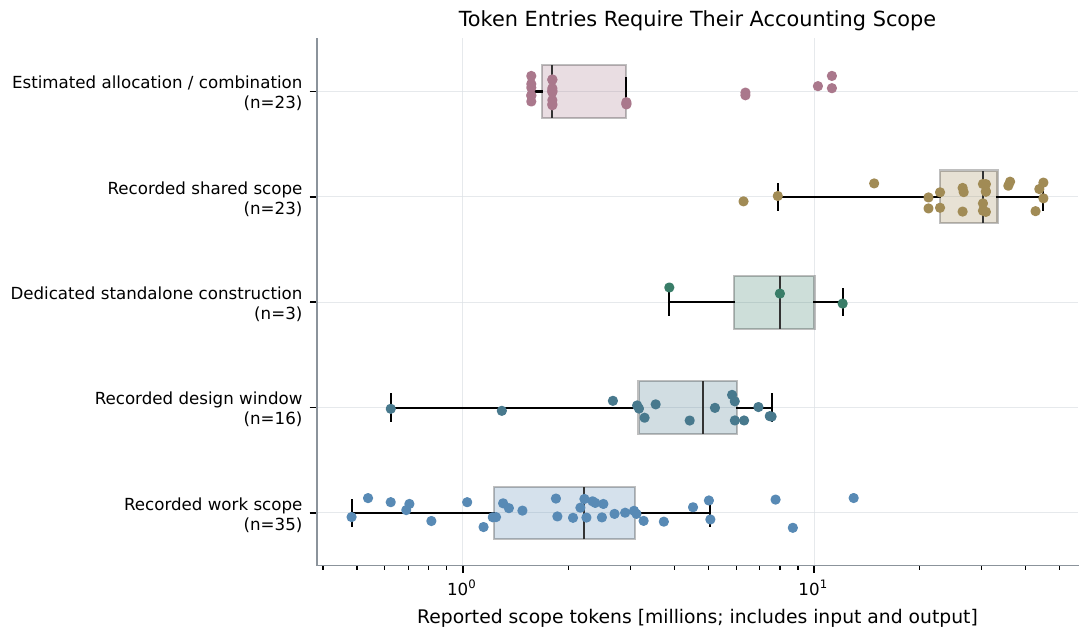}\end{center}
\noindent Q18. The 100 reported token entries, stratified by their recorded accounting status. Values include cached input, uncached input and output as recorded in the resource tables. Repeated shared scopes are not independent measurements and must not be summed. Points are subject entries, not distinct bills. The Bayer lettering revision is outside its retained metered window.

\begin{center}\small\begin{tabular}{lrrrr}\toprule
Scope class & Subjects & Min. & Median & Max.\\\midrule
Recorded work scope & 35 & 0.483 & 2.220 & 12.962\\
Recorded design window & 16 & 0.624 & 4.824 & 7.570\\
Dedicated standalone construction & 3 & 3.872 & 7.993 & 12.059\\
Recorded shared scope & 23 & 6.297 & 30.242 & 44.938\\
Estimated allocation / combination & 23 & 1.567 & 1.799 & 11.239\\
\bottomrule\end{tabular}\end{center}
All numeric columns after the count are millions of tokens; provider equivalents remain in the resource tables.

\paragraph*{Interpretation.} The collection permits transparent reporting of computational scopes, but not a uniform typology-level efficiency ranking. A prospective comparison should meter reference research, generation, validation and revision separately, retain cached/uncached/output counts and use fixed stopping criteria. The present chart is a provenance-aware description, not evidence that more tokens improve BAS or that one type of building is intrinsically cheaper.
\clearpage\subsection{Native Geometry and Scale Register}
The following table makes every geometry point traceable to a portfolio subject. Dimensions are measured from the complete native assembly, not a rendered silhouette. $\rho$ is parts/cm$^3$ of its axis-aligned box. A dash in the scale column means no retained uniform numerical declaration; it does not imply unit scale. Numerical ratios are approximate declarations with the scope specified in Q9. Einstein a/b/c are separate assemblies of subject 58.

\begingroup\small\setlength{\tabcolsep}{4pt}\renewcommand{\arraystretch}{1.10}
\begin{longtable}{@{}r p{64mm} r rrr r l@{}}\toprule
No. & Subject & Parts & W (cm) & D (cm) & H (cm) & $\rho$ & Scale\\\midrule\endfirsthead
\toprule No. & Subject & Parts & W (cm) & D (cm) & H (cm) & $\rho$ & Scale\\\midrule\endhead
\bottomrule\endfoot
1 & Stonehenge & 2552 & 64.00 & 57.60 & 10.22 & 0.0677 & --\\
2 & Giza · Pyramids, Sphinx and Nile & 828 & 51.22 & 19.20 & 10.56 & 0.0797 & --\\
3 & Abu Simbel & 4586 & 73.60 & 44.80 & 37.60 & 0.0370 & --\\
4 & Elephantine - Satet Temple and Nile Setting & 2597 & 64.00 & 46.40 & 11.84 & 0.0739 & --\\
5 & Temple of Kukulcan, Chichen Itza & 4169 & 51.20 & 51.20 & 22.08 & 0.0720 & 1:145\\
6 & Lion Gate · Mycenae & 513 & 22.40 & 9.60 & 20.00 & 0.1193 & --\\
7 & Temple of Poseidon at Cape Sounion & 4458 & 51.20 & 70.40 & 16.32 & 0.0758 & --\\
8 & Pergamon Altar & 850 & 35.20 & 32.00 & 11.09 & 0.0681 & --\\
9 & Temple of Bacchus · Baalbek & 4456 & 32.00 & 51.20 & 25.26 & 0.1077 & --\\
10 & Petra · Al-Khazneh & 614 & 24.00 & 12.80 & 28.00 & 0.0714 & --\\
11 & Arch of Constantine & 3003 & 28.80 & 14.40 & 24.00 & 0.3017 & --\\
12 & Pantheon · Rome & 2797 & 32.00 & 38.40 & 21.92 & 0.1038 & --\\
13 & Pont du Gard & 622 & 38.40 & 12.80 & 16.00 & 0.0791 & --\\
14 & Circus Maximus · Rome & 2785 & 99.20 & 35.20 & 8.32 & 0.0959 & --\\
15 & Colosseum · Rome & 7047 & 67.20 & 57.60 & 14.72 & 0.1237 & --\\
16 & Panathenaic Stadium · Athens & 7461 & 102.40 & 51.20 & 7.04 & 0.2023 & --\\
17 & Historical Palmyra & 2679 & 76.80 & 51.20 & 9.28 & 0.0734 & --\\
18 & Pergamon · Acropolis & 9688 & 61.28 & 60.80 & 18.56 & 0.1401 & --\\
19 & Byōdō-in · Phoenix Hall & 1163 & 38.40 & 25.60 & 16.16 & 0.0732 & --\\
20 & Córdoba · Double Arcades & 203 & 25.60 & 19.20 & 16.48 & 0.0251 & --\\
21 & Biete Ghiorgis, Lalibela & 2250 & 51.20 & 51.20 & 8.64 & 0.0993 & --\\
22 & Speyer Cathedral · Eastern Group & 693 & 25.60 & 25.60 & 22.24 & 0.0475 & --\\
23 & Chartres Cathedral & 709 & 25.60 & 16.00 & 31.20 & 0.0555 & --\\
24 & Cologne Cathedral & 7247 & 44.80 & 67.20 & 65.76 & 0.0366 & 1:250\\
25 & Regensburg Cathedral & 7298 & 57.60 & 89.60 & 72.16 & 0.0196 & --\\
26 & Lucca Cathedral & 3050 & 40.00 & 54.40 & 31.34 & 0.0447 & --\\
27 & Saint Basil's Cathedral, Moscow & 8925 & 57.60 & 57.60 & 37.92 & 0.0709 & --\\
28 & Quibdó - Cathedral of Saint Francis of Assisi & 2801 & 48.00 & 43.20 & 23.84 & 0.0567 & --\\
29 & Las Lajas Sanctuary & 4060 & 51.20 & 41.60 & 24.80 & 0.0769 & --\\
30 & Vatican & 2795 & 60.80 & 51.20 & 21.60 & 0.0416 & --\\
31 & Wittenberg Castle Church & 1826 & 56.00 & 27.20 & 30.56 & 0.0392 & --\\
32 & Tempietto · Rome & 1185 & 25.60 & 25.60 & 23.36 & 0.0774 & --\\
33 & Walhalla · Interior Study & 2226 & 35.20 & 62.40 & 12.32 & 0.0823 & --\\
34 & Castel del Monte & 2541 & 44.80 & 44.80 & 13.44 & 0.0942 & --\\
35 & Le Mont-Saint-Michel & 3264 & 51.20 & 52.80 & 22.93 & 0.0527 & --\\
36 & Wartburg & 10270 & 92.80 & 54.40 & 38.72 & 0.0525 & --\\
37 & Makkah & 3172 & 51.20 & 51.20 & 33.12 & 0.0365 & --\\
38 & Madinah & 1854 & 51.20 & 48.00 & 14.24 & 0.0530 & --\\
39 & Hassan II Mosque, Casablanca & 2298 & 64.00 & 57.60 & 43.84 & 0.0142 & --\\
40 & Taj Mahal, Agra & 1859 & 57.60 & 70.40 & 31.04 & 0.0148 & --\\
41 & Potala Palace & 3801 & 60.80 & 33.60 & 23.84 & 0.0780 & --\\
42 & Temple Mount / Haram al-Sharif & 4258 & 70.40 & 64.00 & 22.56 & 0.0419 & --\\
43 & Göttingen Academy & 8651 & 83.20 & 43.20 & 30.72 & 0.0783 & 1:50\\
44 & Gendarmenmarkt · Berlin & 10625 & 121.60 & 89.60 & 33.49 & 0.0291 & 1:200\\
45 & Reichstag · Berlin & 15013 & 102.40 & 70.40 & 35.68 & 0.0584 & 1:150\\
46 & TU Darmstadt · Old Main Building & 1712 & 59.20 & 25.60 & 18.45 & 0.0612 & --\\
47 & Hamburg University of Technology & 8041 & 86.40 & 35.20 & 25.60 & 0.1033 & --\\
48 & TUHH Palmspeicher & 6337 & 72.00 & 38.40 & 33.60 & 0.0682 & --\\
49 & Bushuis, Kloveniersburgwal & 4203 & 70.40 & 33.60 & 26.08 & 0.0681 & --\\
50 & Casa Rosada, Buenos Aires & 2218 & 70.40 & 44.80 & 22.40 & 0.0314 & --\\
51 & Old City Hall, Toronto & 3943 & 64.00 & 54.40 & 44.16 & 0.0256 & --\\
52 & Hofbräuhaus am Platzl & 8974 & 80.00 & 62.40 & 33.49 & 0.0537 & --\\
53 & Früh am Dom · Historic Brauhaus Frontage & 4181 & 51.20 & 32.00 & 33.44 & 0.0763 & --\\
54 & Heinzelmännchen Fountain · Cologne & 1795 & 83.20 & 35.20 & 25.44 & 0.0241 & --\\
55 & Schottenhamel Festhalle & 5817 & 67.20 & 57.60 & 26.40 & 0.0569 & --\\
56 & Anhalter Bahnhof · Historical Reconstruction & 9742 & 102.40 & 140.80 & 44.06 & 0.0153 & --\\
57 & Chhatrapati Shivaji Maharaj Terminus, Mumbai & 3610 & 80.00 & 51.20 & 33.76 & 0.0261 & --\\
58a & Einstein Tower · Three Sizes & 6 & 3.20 & 6.40 & 2.24 & 0.1308 & --\\
58b & Einstein Tower · Three Sizes & 34 & 4.80 & 9.60 & 5.12 & 0.1441 & --\\
58c & Einstein Tower · Three Sizes & 321 & 12.80 & 22.40 & 17.92 & 0.0625 & --\\
59 & Bauhaus · Dessau & 968 & 38.40 & 32.00 & 12.16 & 0.0648 & --\\
60 & Unité d'Habitation · Marseille & 2094 & 46.40 & 17.60 & 18.72 & 0.1370 & --\\
61 & Plan Obus, Algiers & 3851 & 70.40 & 44.80 & 12.80 & 0.0954 & --\\
62 & Zentrum Paul Klee · Flexible Roofs & 1196 & 68.80 & 32.00 & 8.33 & 0.0652 & --\\
63 & Sydney Opera House & 1172 & 38.40 & 35.20 & 15.05 & 0.0576 & --\\
64 & Sluishuis · Amsterdam & 2717 & 36.80 & 36.80 & 16.16 & 0.1242 & --\\
65 & Centre Pompidou & 4599 & 70.40 & 43.20 & 20.66 & 0.0732 & --\\
66 & Liège-Guillemins & 2905 & 57.60 & 44.80 & 15.07 & 0.0747 & --\\
67 & Haramain High Speed Railway Station & 4745 & 65.60 & 54.40 & 16.96 & 0.0784 & --\\
68 & Los Angeles Convention Center & 9253 & 102.40 & 72.25 & 19.84 & 0.0630 & 1:450--600\\
69 & Ilulissat Icefjord Centre & 3786 & 64.00 & 38.40 & 6.40 & 0.2407 & --\\
70 & Neumayer Station II, Antarctica & 3488 & 76.80 & 51.20 & 24.32 & 0.0365 & --\\
71 & Bayer Cross · Leverkusen & 1550 & 48.00 & 20.80 & 61.28 & 0.0253 & 1:200\\
72 & Tokyo Tower & 1601 & 41.60 & 41.60 & 79.28 & 0.0117 & 1:420\\
73 & Tribune Tower · Chicago & 10994 & 51.20 & 43.20 & 83.20 & 0.0597 & 1:180--200\\
74 & Commerzbank Tower · Frankfurt & 13282 & 51.20 & 41.60 & 90.24 & 0.0691 & 1:350\\
75 & Palace of Culture and Science, Warsaw & 4171 & 51.20 & 51.20 & 66.88 & 0.0238 & --\\
76 & Oriental Pearl Tower, Shanghai & 1525 & 35.20 & 35.20 & 47.68 & 0.0258 & 1:1000\\
77 & Two International Finance Centre, Hong Kong & 2000 & 28.80 & 25.60 & 60.80 & 0.0446 & 1:700\\
78 & Leaning Tower of Pisa & 523 & 19.20 & 19.20 & 30.38 & 0.0467 & --\\
79 & Sydney Harbour Bridge & 953 & 60.80 & 24.00 & 23.31 & 0.0280 & --\\
80 & Viaduc de Millau & 2717 & 112.00 & 20.80 & 20.92 & 0.0558 & --\\
81 & Tower Bridge - Opening Bascules & 2849 & 96.80 & 25.60 & 30.88 & 0.0372 & --\\
82 & Al Bahar Towers - Articulated Shading Facades & 2753 & 44.80 & 27.20 & 29.12 & 0.0776 & --\\
83 & Cologne Kranhäuser · South, Centre and North & 8482 & 83.20 & 46.40 & 22.72 & 0.0967 & 1:280--300\\
84 & Bonn · Bonn Minster & 5564 & 51.20 & 70.40 & 50.08 & 0.0308 & --\\
85 & Bonn · Langer Eugen & 4886 & 32.00 & 25.60 & 49.60 & 0.1202 & 1:240--260\\
86 & Bonn · Post Tower & 7609 & 44.80 & 33.60 & 56.48 & 0.0895 & 1:295\\
87 & Bonn · University \& Hofgarten & 5034 & 76.80 & 40.00 & 24.80 & 0.0661 & 1:280\\
88 & Bonn Skyline & 1183 & 57.60 & 14.40 & 24.96 & 0.0571 & --\\
89 & Darmstadt Skyline & 896 & 67.20 & 17.60 & 17.92 & 0.0423 & --\\
90 & Leverkusen Skyline & 1054 & 64.00 & 20.80 & 21.60 & 0.0367 & --\\
91 & Jeddah Skyline & 1652 & 89.60 & 24.00 & 31.52 & 0.0244 & --\\
92 & KAUST · Science Skyline & 1429 & 80.00 & 24.00 & 27.91 & 0.0267 & --\\
93 & KAUST Campus · Horseshoe & 3059 & 64.00 & 51.20 & 4.64 & 0.2012 & 1:1625\\
94 & AlUla - Hegra, Maraya and Elephant Rock & 7090 & 108.80 & 43.20 & 34.24 & 0.0441 & --\\
95 & Great Wall of China, Mountain Watchtowers & 4243 & 64.00 & 38.40 & 13.76 & 0.1255 & --\\
96 & Mosi-oa-Tunya / Victoria Falls & 6141 & 64.32 & 51.20 & 17.76 & 0.1050 & --\\
97 & Amboseli National Park & 2281 & 51.20 & 38.40 & 9.28 & 0.1250 & --\\
98 & Nennig · Lion Mosaic & 6943 & 64.00 & 64.00 & 2.24 & 0.7567 & --\\
99 & Le Corbusier · LC4 Chaise Longue & 109 & 15.62 & 8.00 & 9.61 & 0.0908 & --\\
100 & Escher-Inspired Relativity Courtyard & 1756 & 38.40 & 33.60 & 24.64 & 0.0552 & --\\
\end{longtable}\endgroup

\clearpage
\section{Computing the Brick Abstraction Score}
\label{supp:bas-method}
The Brick Abstraction Score (BAS) diagnoses preservation of form and architectural features under a \emph{reference contract}: reference images, visible region, camera rule, landmarks, proportion intervals, and feature rubric. Comparisons require this same contract and image preparation. BAS does not measure recognition probability, beauty, creativity, or buildability.

\paragraph*{Practical procedure.}
A reference agent marks the photograph's architectural mask and semantic endpoints. An evaluation agent locates corresponding endpoints in the rendering and rates features with nonempty supporting image regions and reasons. Geometry $G$, proportions $P$, and features $F$ follow from these annotations; learned similarity $V$ uses neural inference. Missing or invalid inputs are rejected.

\paragraph*{Mask normalization and geometry.}
Input masks are binarized at intensity 128; empty foregrounds are invalid. Each is cropped to its foreground bounding box and scaled isotropically to nominal longest side $0.82\cdot512=419.84$ pixels. Target dimensions are rounded to integers, with a one-pixel minimum, resized by nearest-neighbor interpolation, and centered on a $512\times512$ grid. The longest raster side is 420 pixels. Aspect ratio is preserved up to raster rounding; small details can disappear. No local deformation, reflection, or candidate-specific camera search is performed. For normalized masks $R,C$ and Gaussian filters $\mathcal G_\sigma$,
\begin{equation}
 I_\sigma=\frac{\sum_x\min\{(\mathcal G_\sigma*R)(x),(\mathcal G_\sigma*C)(x)\}}
 {\sum_x\max\{(\mathcal G_\sigma*R)(x),(\mathcal G_\sigma*C)(x)\}}\,,
 \qquad \sigma\in\{0.005\cdot512,\;0.02\cdot512\}=\{2.56,\;10.24\}\ \mathrm{px}\,.
\end{equation}
Contours $\partial R,\partial C$ are obtained by subtracting a binary erosion. Using the Euclidean distance to the nearest point on the other contour,
\begin{equation}
 d_\partial=\frac{1}{2(512\cdot0.82)}
 \left[\frac{\sum_{x\in\partial R}\operatorname{dist}(x,\partial C)}{|\partial R|}
 +\frac{\sum_{y\in\partial C}\operatorname{dist}(y,\partial R)}{|\partial C|}\right]\,,
 \qquad G=\tfrac14(I_{2.56}+I_{10.24})+\tfrac12e^{-d_\partial/0.05}\,.
\end{equation}
The distance $d_\partial$ need not be below one; its denominator uses the nominal extent, not contour length. For valid masks, $G\in[0,1]$ describes the declared projection and region. Mask semantics matter: filled envelopes and alpha masks can differ at internal openings.

\paragraph*{Proportions and features.}
A nonempty, fully specified proportion set requires finite numbers $0<l_k\leq u_k$, $r_k>0$, and $w_k>0$. The evaluator uses
\begin{equation}
 e_k=\frac{\max\{\ln(l_k/r_k),\ln(r_k/u_k),0\}}{\ln2}\,,
 \qquad P=\exp\!\left(-\frac{\sum_k w_ke_k}{\sum_k w_k}\right)\,.
\end{equation}
Values within the closed interval incur no error. For angular or positional quantities, the alternative error is $e_k=\max\{l_k-r_k,r_k-u_k,0\}/a_k$, with finite positive error unit $a_k$; measurements and bounds may then be negative. Einstein uses positive ratios only. Intervals express digitization allowances, not confidence or perspective correction. Feature levels $s_{gj}\in\{0,0.25,0.5,0.75,1\}$ are aggregated over nonempty parent groups with finite positive weights $W_g,w_{gj}$:
\begin{equation}
 F=\frac{\sum_g W_g\left(\sum_j w_{gj}s_{gj}/\sum_j w_{gj}\right)}{\sum_g W_g}\,.
\end{equation}
Building-specific anchors range from absent or incorrect to strong preservation. Evidenced absence receives zero; missing annotations are invalid. Subdivision preserves the parent budget but can alter internal weighting, so leaf identifiers and weights remain fixed across candidates.

\paragraph*{Learned image similarity and aggregate score.}
We used DreamSim ensemble 0.2.1 with DINO, CLIP, and OpenCLIP ViT-B/16 plus learned adapters. The isolated object occupies a nominal 82\,\% of a white square 512-pixel field. The official preprocessor converts to RGB and resizes bicubically to $224\times224$. For nonzero embeddings $f$,
\begin{equation}
 d_D=1-\cos(f(I_R),f(I_C))\,,\quad V=\operatorname{clip}(1-d_D,0,1)\,,\quad
 \mathrm{BAS}=100\,G^{0.30}P^{0.25}F^{0.35}V^{0.10}\,.
\end{equation}
Cosine distance lies theoretically in $[0,2]$. Distances at least one yield $V=0$; negative numerical deviations clip to $V=1$. Nonfinite distances are invalid. The positive exponents sum to one and are declared choices, not weights calibrated against human rankings. Thus BAS lies in $[0,100]$. Positive components are evaluated through an equivalent logarithmic sum; any zero component sets BAS to zero. A zero feature level need not make $F$ zero, and $V$'s exponent does not bound its influence to ten points.

\clearpage
\section{Einstein Tower: comparing three scales}
\label{supp:einstein-protocol}
The models are 2.24, 5.12, and 17.92\,cm tall and contain 6, 34, and 321 parts. Their common evaluation uses three ratios measurable at every scale and twelve architectural features. We denote the resulting score $\mathrm{BAS}_3$. The common specification was established retrospectively, after construction. Because the smallest model has no separable entrance canopy, canopy dimensions are not used as proportion targets for any of the three models; the feature rubric still penalizes an absent canopy.

\paragraph*{View and reference.}
The evaluation uses a $1000\times749$-pixel front photograph provided by AIP and credited to Thomas Wolf / Wüstenrot Stiftung. The visually approximated camera uses $12^\circ$ pitch, $0^\circ$ yaw, and a $35^\circ$ horizontal field of view; it was not calibrated. $G$ and $V$ concern the front, while oblique views support $F$. The reference mask includes the building envelope, entrance, and stairs, fills internal window/door holes, and excludes vegetation, shadows, pavement, and display bases. The candidate mask is derived from rendering alpha at threshold 128. These different mask constructions and residual projection differences are potential error sources.

\paragraph*{Landmarks and intervals.}
In the reference, the dome spans $(432,145)$ to $(553,145)$, the shaft $(421,280)$ to $(560,280)$, the forebody $(354,621)$ to $(613,621)$, and dome height $(494,69)$ to $(494,157)$. These lengths are 121, 139, 259, and 88 pixels. The table lists reference intervals and weights. In $P_3$, weights are divided by their sum 0.55, giving $5/11,3/11,3/11$.
\begin{center}\small
\begin{tabularx}{\linewidth}{@{}lXrrr@{}}\toprule
ID & Ratio & Reference value & Target interval & $w_k$\\\midrule
P01 & Dome width / shaft width & $121/139=0.870504$ & $[0.793103,0.954887]$ & 0.25\\
P03 & Forebody width / shaft width & $259/139=1.863309$ & $[1.703448,2.037594]$ & 0.15\\
P05 & Dome height / dome width & $88/121=0.727273$ & $[0.645669,0.817391]$ & 0.15\\\bottomrule
\end{tabularx}\end{center}
For example, a three-pixel allowance per endpoint gives P01 bounds $(121-6)/(139+6)$ and $(121+6)/(139-6)$. Intervals are not adjusted to individual candidates. Measured candidate ratios are:
\begin{center}\small\begin{tabular}{@{}lrrr@{}}\toprule
Model height & P01 & P03 & P05\\\midrule
2.24\,cm & $346/341=1.014663$ & $454/341=1.331378$ & $145/346=0.419075$\\
5.12\,cm & $282/305=0.924590$ & $327/305=1.072131$ & $144/282=0.510638$\\
17.92\,cm & $137/184=0.744565$ & $250/184=1.358696$ & $71/137=0.518248$\\\bottomrule
\end{tabular}\end{center}

\paragraph*{Components.}
The same reference contract gives the following values at all three scales.
\begin{center}\small\begin{tabular}{@{}lrrrrr@{}}\toprule
Height & $G$ & $P_3$ & $F$ & $V$ & $\mathrm{BAS}_3$\\\midrule
2.24\,cm & 0.255255 & 0.735760 & 0.158750 & 0.388543 & \textbf{29.374474}\\
5.12\,cm & 0.386420 & 0.759958 & 0.415000 & 0.498365 & \textbf{48.126774}\\
17.92\,cm & 0.725463 & 0.805024 & 0.621250 & 0.707142 & \textbf{70.344590}\\\bottomrule
\end{tabular}\end{center}
The increase characterizes these three realized designs. It does not isolate size from the design decisions made at each scale or establish an optimal scale.

\clearpage
\section{Einstein Tower: feature rubric and worked example}
\label{supp:einstein-example}
The table contains all twelve raw quarter-step judgments. $w$ is the within-group weight; the fixed parent budget $W$ appears in each group heading. Descriptions specify desired features, not their achieved preservation. A value of one means strong preservation of these relationships under the agreed abstraction, not photorealism or construction approval.
\begin{center}\small\renewcommand{\arraystretch}{1.12}
\begin{tabularx}{\linewidth}{@{}lXrrrr@{}}\toprule
ID & Evaluated feature & $w$ & 2.24\,cm & 5.12\,cm & 17.92\,cm\\\midrule
\multicolumn{6}{@{}l}{\emph{Massing: $W=0.34$}}\\
F01 & Hierarchy of tall shaft and low longitudinal body & 0.120 & 0.50 & 0.50 & 0.75\\
F02 & Relative mass of dome, shaft, and forebody & 0.090 & 0.25 & 0.50 & 0.50\\
F03 & Curved shoulder and continuous transitions & 0.130 & 0.00 & 0.25 & 0.50\\
\multicolumn{6}{@{}l}{\emph{Facade: $W=0.30$}}\\
F04 & Broad, continuously closed central front strip & 0.090 & 0.50 & 0.75 & 1.00\\
F05 & Exactly four levels of paired edge windows & 0.120 & 0.00 & 0.75 & 0.75\\
F06 & Recessed corner windows and curved brows & 0.090 & 0.00 & 0.25 & 0.50\\
\multicolumn{6}{@{}l}{\emph{Entrance: $W=0.18$}}\\
F07 & Vaulted entrance canopy connected to the body & 0.070 & 0.00 & 0.50 & 0.50\\
F08 & Central flight of steps and entrance landing & 0.055 & 0.25 & 0.50 & 0.75\\
F09 & Flared, continuously modeled stair cheeks & 0.055 & 0.00 & 0.00 & 0.50\\
\multicolumn{6}{@{}l}{\emph{Crowning: $W=0.18$}}\\
F10 & Rounded dome mass and neck & 0.070 & 0.25 & 0.50 & 0.75\\
F11 & Directional dome opening with cover & 0.060 & 0.00 & 0.00 & 0.25\\
F12 & Single small upper central opening & 0.050 & 0.00 & 0.00 & 0.50\\\bottomrule
\end{tabularx}\end{center}

\paragraph*{Concrete ordinal anchors.}
F05 distinguishes absent edge-window rhythm (0), one level or an undifferentiated strip (0.25), two/three pairs or four one-sided levels (0.5), four pairs with substantially incorrect spacing (0.75), and four consistently placed pairs (1). F07 distinguishes absent canopy (0), symbolic flat projection (0.25), recognizable simplified vault (0.5), curved canopy with imperfect body connection (0.75), and integrated broad vault (1). The same anchors and weights apply at all three scales.

\paragraph*{Complete calculation for the 5.12-cm model.}
The stored soft overlaps and contour term give
\begin{equation}
G=\tfrac14(0.5515380306+0.5593143437)+\tfrac12(0.2174130185)=0.3864196028\,.
\end{equation}
P01 lies inside its target interval and incurs zero error. The narrow forebody gives $e_{03}=0.6679767485$; the shallow dome gives $e_{05}=0.3384936688$. Thus,
\begin{equation}
P_3=\exp\!\left[-\frac{0.25\cdot0+0.15\cdot0.6679767485+0.15\cdot0.3384936688}{0.55}\right]=0.7599581356\,.
\end{equation}
The three massing judgments yield
\begin{equation}
F_{\mathrm{massing}}=\frac{0.12\cdot0.5+0.09\cdot0.5+0.13\cdot0.25}{0.34}=0.4044117647\,.
\end{equation}
Other parent scores are facade 0.6, entrance 0.3472222222, and crowning 0.1944444444. Consequently,
\begin{equation}
F=0.34\cdot0.4044117647+0.30\cdot0.6+0.18\cdot0.3472222222+0.18\cdot0.1944444444=0.415\,.
\end{equation}
The inferred DreamSim distance $d_D=0.5016349554$ gives $V=0.4983650446$. Combining all components,
\begin{equation}
\mathrm{BAS}_3=100(0.3864196028)^{0.30}(0.7599581356)^{0.25}(0.415)^{0.35}(0.4983650446)^{0.10}=48.1267742\,.
\end{equation}

\clearpage
\section{Pantheon: metric feedback and concept guidance}
\label{supp:pantheon}
States A--D compare qualitative revision, metric feedback, and image-guided construction. Their scores apply to those defined assemblies; the hollow-dome model in the portfolio is a separate spatial refinement.

\paragraph*{Evaluated architecture.}
An obelisk and people partly occlude the front reference. Both $G$ \emph{and} $V$ therefore concern only the visible roof, pediment, and frieze region, not a complete building envelope or the entire dome. Three proportion targets use projected portico width as denominator: pediment rise, interval $[0.21,0.27]$ and weight 0.4; visible shaft including capital height, $[0.31,0.43]$ and weight 0.4; and entablature depth, $[0.07,0.105]$ and weight 0.2. The approximately 43.3-m equality of interior height and diameter is not an exterior proportion target in this view.

The feature rubric also uses views of the complete assembly. Parent budgets are massing 0.35, classical front 0.45, and depth/details 0.20. The four components therefore have different spatial scopes. All variants below use the same architectural contract, although their construction conditions differ.
\begin{center}\small\renewcommand{\arraystretch}{1.15}
\begin{tabularx}{\linewidth}{@{}lXrrrrr@{}}\toprule
Stage & Design event & $G$ & $P$ & $F$ & $V$ & BAS\\\midrule
A & Qualitative revision & 0.706198 & 0.896689 & 0.744792 & 0.628620 & 75.489998\\
B & Revision with metric feedback & 0.765908 & 1.000000 & 0.744792 & 0.624307 & 79.433722\\
C & Generated image prior & 0.759922 & 1.000000 & 0.789583 & 0.610138 & 80.698008\\
D & Human-selected concept & 0.679295 & 0.903466 & 0.720833 & 0.605037 & 73.623405\\\bottomrule
\end{tabularx}\end{center}

\paragraph*{Controls and confounds in the A/B pair.}
A and B start from the same CAD model, receive the same footprint, height, and part-count limits, and allow at most two exports per condition. B additionally receives initial metric feedback. A preceded B in the same constructor context; order, task history, and cache were not counterbalanced, and token use differs. Condition and cost labels were concealed during endpoint annotation, but the subject and rubric were known, and evaluator and constructor used the same model family.

Pantheon B exceeds A by 3.943724 BAS points through $G$ and $P$. $F$ is unchanged and $V$ slightly decreases; an additional overall ordinal judgment remains at 4/5. In the similarly organized Lion Gate pair, BAS rises from 68.06 to 72.13 while the overall judgment remains 3/5. The metric identifies targeted geometric changes, but these exploratory comparisons do not isolate a causal advantage or independently establish perceptual improvement.

\paragraph*{Resources of the revision pairs.}
These counts cover constructor turns only. Shared initialization, reference work, and evaluation are not included as complete experimental-arm costs.
\begin{center}\small\begin{tabular}{@{}lr@{}}\toprule
Construction condition & Tokens\\\midrule
Pantheon A & 1\,589\,704\\
Pantheon B & 2\,115\,973\\
Lion Gate A & 1\,981\,998\\
Lion Gate B & 2\,513\,608\\\bottomrule
\end{tabular}\end{center}
Pantheon additionally requires shared initialization of 3\,400\,256 tokens and initial evaluation feedback of 608\,084 tokens. These are shared experimental costs, not included in the constructor-only rows above or the selected-model accounting below.

\paragraph*{Concept-guided variants.}
C uses a generated image prior; D follows explicit human concept selection with greater construction freedom. They are not resource-matched arms of A/B. D's lower BAS need not indicate poorer connections or a worse match to the selected concept: the architectural contract does not capture every new design priority. Construction validity is assessed separately from BAS.

\clearpage
\section{Token use of the main examples}
\label{supp:costs}
We count each response once within the design phases below. With input $I$, included cached input $C$, and output $O$, total tokens are $N=I+O$; reasoning is already included in $O$. Provider-specific monetary equivalents appear in Section~\ref{supp:provider-prices}. The records contain no separately charged cache writes or requests above the tariff's 272\,000-input-token threshold. Counts exclude local rendering, human work, bricks, and unrecorded tool or image-generation charges.
\begin{center}\small\setlength{\tabcolsep}{4pt}\renewcommand{\arraystretch}{1.12}
\begin{tabularx}{\linewidth}{@{}p{31mm}rX@{}}\toprule
Example / phase & Tokens & Recorded scope and additional shared phases\\\midrule
Phoenix Hall & 3\,735\,653 & Development and variants of the selected stage; excludes shared reference and coordination work.\\
Pergamon acropolis & 12\,961\,574 & Further elaboration, checking, and handover of the detailed design; initialized in S1.\\
Unité Marseille & 482\,719 & Dedicated design window; collection preparation and completion in S4/S5.\\
Liège, final version & 2\,162\,469 & Redesign with research, construction, and visual inspection; S2/S3 separate.\\
Tokyo Tower, final & 2\,704\,297 & Design window including concurrent atlas preparation; not an isolated model cost.\\
Jeddah skyline & 1\,842\,284 & Dedicated design window; shared work S4/S5 separate.\\
Temple of Bacchus & 19\,184\,619 & Eight constructor stages including discarded work; excludes shared coordination and separate reviews.\\
Arch of Constantine & 7\,769\,257 & Detailed reconstruction; final color adjustment in S1.\\
Speyer Cathedral & 4\,523\,485 & Development and variants of the displayed stage; shared source research excluded.\\
Chartres Cathedral & 3\,122\,626 & Development and variants of the displayed stage; same scope as Speyer.\\
Tempietto & 5\,019\,466 & Development including general radial families; not an isolated building cost.\\
Centre Pompidou & 2\,383\,570 & Redesign window; final checking S2, corrections S3, axis alignment S6 separate.\\
Abu Simbel & 2\,489\,900 & Research, redesign, and visual inspection; shared completion and corrections S2/S3 separate.\\
Pantheon & 25\,740\,139 & Recorded co-design phase with coordination, integration, hinged roof, rotunda, and review; not an isolated final-model cost.\\\midrule
E1: Einstein study & 7\,882\,354 & Shared construction and preparation, including additional exploratory variants; no per-size allocation.\\
E2: Einstein reference & 2\,139\,075 & Reference analysis and initial annotation; this task segment only.\\
S1 & 4\,225\,060 & Shared final coloring of Constantine and initial detailed Pergamon design.\\
S2 & 2\,939\,808 & Shared validation and publication of Liège, Abu Simbel, Anhalter Bahnhof, and Pompidou.\\
S3 & 4\,016\,017 & User corrections to these four architectural designs.\\
S4 & 3\,692\,562 & Shared preparation of a batch of 33 designs.\\
S5 & 4\,554\,243 & Shared completion of that batch.\\
S6 & 11\,579\,330 & Additional shared work and Pompidou axis alignment.\\\bottomrule
\end{tabularx}\end{center}
The rows describe recorded design phases, not complete isolated costs for every final CAD file. Shared phases S1--S6 are counted once; assigning each in full to every affected building would double-count effort. The Einstein total includes exploratory variants and is not a per-size estimate. Bacchus includes all eight constructor stages. Abu Simbel excludes its earlier small design. The Pantheon record includes shared co-design work; separate reference preparation, image-prior evaluation, and publication phases are not included.

\clearpage
\section{Technical efficiency pilots}
\label{supp:pilots-repro}
\paragraph*{Three measured strategy pairs.}
Six recorded runs perform the same narrow synthetic geometry audit: twelve axis-aligned integer cuboids and a predefined JSON response. Required outputs include bounding box, occupancy, collisions, direct support contacts, unsupported parts, bill of materials, and catalog availability. Two independent implementations, voxel-based and interval-based, agree on the expected result. This verifies the specific technical task, not the visual quality of complete architectural models or physical clutch connections.

The interventions are a compact rather than verbose brief, a filtered rather than full parts catalog, and reuse rather than rewriting of a validator. All six endpoints produce the same accepted JSON answer. $\Delta$ always denotes intervention minus baseline; elapsed time includes orchestration and is not pure inference time.
\begin{center}\small\renewcommand{\arraystretch}{1.15}
\begin{tabularx}{\linewidth}{@{}Xlrr@{}}\toprule
Strategy & Condition & Tokens & Time (s)\\\midrule
Brief & Verbose & 111\,430 & 38.961\\
 & Compact & 109\,657 & 34.295\\
 & $\Delta$ & $-1\,773$ & $-4.666$\\\addlinespace
Parts catalog & Full & 127\,498 & 40.250\\
 & Filtered & 109\,683 & 34.282\\
 & $\Delta$ & $-17\,815$ & $-5.968$\\\addlinespace
Validator & Rewrite & 109\,935 & 39.239\\
 & Reuse & 110\,344 & 25.480\\
 & $\Delta$ & $+409$ & $-13.759$\\\bottomrule
\end{tabularx}\end{center}
There is one observation per condition, no stochastic repetition, and no randomized order. Model and reasoning settings agree; cache states were observed, not controlled. Prior development of the reused helper is not charged to its reuse run. Here its shorter elapsed time accompanies \emph{more} tokens. All six runs required four responses. Identical acceptance establishes output equivalence for this technical task, not statistically supported savings or unchanged whole-building design quality. Hypothetical calculations without cache discounts or with halved cached context remain counterfactuals, not measured experiments.

\clearpage
\section{Temple of Bacchus: construction sequence and resource use}
\label{supp:bacchus-sequence}
Nine stages trace the design from its initial complete assembly to the masonry and leaning-column model. Stages 1--8 correspond to identifiers S00--S07 used in the evaluation tables. Stage 9 is the final 4,456-part assembly shown in the main-paper teaser. The color overlays compare each stage with its immediate predecessor; stage 1 is the baseline.

\noindent\makebox[\linewidth][c]{\includegraphics[width=\linewidth]{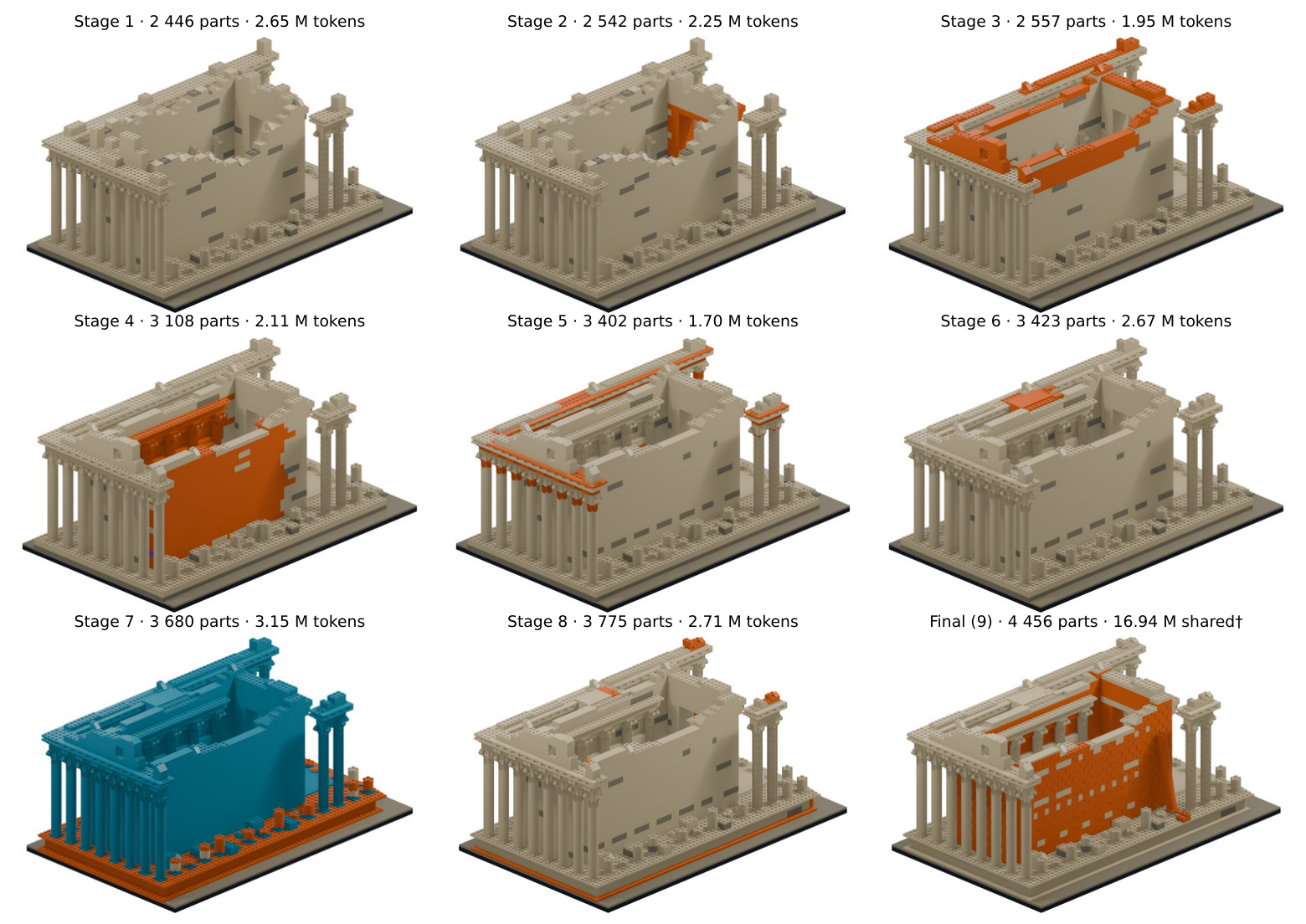}}\par
\noindent\textbf{Color key:} Orange marks added or changed placements without a unique match; purple, color-only changes; cyan, the verified rigid elevation of 2\,781 parts in stage 7 (S06); original design colors, unchanged placements. Removed parts are counted in the table but cannot appear in a rendering of its successor. A relocated or replaced placement is not necessarily a new physical brick.

\clearpage
\subsection*{Part changes and construction effort}
\begin{center}\small\begin{tabularx}{\linewidth}{@{}lrrrrX@{}}\toprule
Stage & Parts & Tokens (M) & Cum. tokens (M) & $+$ / $-$ & Qualitative focus\\\midrule
1 (S00) & 2446 & 2.650 & 2.650 & 0 / 0 & Complete initial design\\
2 (S01) & 2542 & 2.254 & 4.904 & 221 / 125 & Portal proportions and attachment\\
3 (S02) & 2557 & 1.952 & 6.856 & 149 / 134 & Broken cornice and rear opening\\
4 (S03) & 3108 & 2.107 & 8.963 & 1039 / 488 & Interior order and recessed spaces\\
5 (S04) & 3402 & 1.699 & 10.662 & 385 / 91 & Visible arches and layered ornament\\
6 (S05) & 3423 & 2.666 & 13.328 & 27 / 6 & Partial ceiling and coffers\\
7 (S06) & 3680 & 3.148 & 16.476 & 672 / 415 & Raised base and varied remains\\
8 (S07) & 3775 & 2.709 & 19.185 & 216 / 121 & Portal transition and base closure\\
9\textsuperscript{\dag} & 4456 & 16.942 & --- & 1407 / 726 & Relief masonry and inclined column\\
\bottomrule\end{tabularx}\end{center}
The $+$/$-$ columns count added/replaced and removed/replaced placements. Color changes and the verified lift are classified separately; relocating a part is not necessarily adding a new physical brick. Stage 9 retains 3,049 placements and adds/replaces 1,407 while removing/replacing 726, a net gain of 681 parts. Counts diagnose construction changes, not perceptual quality.

\textsuperscript{\dag}Stages 1--8 report constructor tokens only. Stage 9 reports a joint 16,942,119-token refinement scope shared with Pantheon, coordination, review, and publication preparation; it cannot be allocated exclusively to Bacchus or added to other rows carrying the same shared scope. Hence no per-Bacchus cumulative total is shown for stage 9. Its token mix is 422,831 uncached input, 16,460,928 cached input, and 58,360 output tokens. Diminishing visible returns are a qualitative observation, not a measured cost--quality function.
\par\smallskip
\noindent\textbf{Per-stage tariff comparison.} Each row reprices its stated observed token scope at the five API tariffs listed in Section~\ref{supp:provider-prices}, with $W=0$. These are USD equivalents, not repeated experiments. Cache-write and no-cache assumptions are detailed in Section~\ref{supp:provider-prices}.
\begin{center}\small\begin{tabular}{@{}lrrrrr@{}}\toprule
Stage & Astra & Sonnet 5 & DS Flash & M2.7 & Luna\\\midrule
1 (S00) & 4.618 & 0.924 & 0.070 & 0.207 & 0.097\\
2 (S01) & 3.245 & 0.649 & 0.041 & 0.160 & 0.067\\
3 (S02) & 3.646 & 0.729 & 0.062 & 0.160 & 0.075\\
4 (S03) & 4.069 & 0.814 & 0.066 & 0.174 & 0.087\\
5 (S04) & 2.784 & 0.557 & 0.040 & 0.128 & 0.059\\
6 (S05) & 3.744 & 0.749 & 0.045 & 0.186 & 0.078\\
7 (S06) & 4.320 & 0.864 & 0.050 & 0.217 & 0.090\\
8 (S07) & 4.638 & 0.928 & 0.069 & 0.210 & 0.098\\
9\textsuperscript{\dag} & 23.607 & 4.721 & 0.296 & 1.185 & 0.484\\
\bottomrule\end{tabular}\end{center}
\clearpage

\IfFileExists{corpus-bas-supp.tex}{\clearpage\section{BAS Components Across the Model Collection}
\label{supp:corpus-bas}
The following tables report geometry $G$, proportions $P$, features $F$, learned similarity $V$, and BAS for the 46 evaluated model states. Each score describes the specified view or architectural region. For a skyline, this may be one landmark rather than the complete composition. The evaluation is retrospective, and different subject-specific contracts prevent interpreting the rows as a universal quality ranking.

BAS components are available for the 46 states tabulated below; 59 subjects have no component measurements. The larger standalone Bayer Cross (71) and Bonn models (84--87) have no BAS measurements. Rows 88a--d assess the isolated compact landmark components retained in the Bonn skyline; the scores are not transferred to the larger assemblies. Each score is bound to its annotated geometry and view: Constantine uses the assessed color variant, Jeddah uses the tower region, Bacchus uses stage S07, and the Pantheon uses concept-guided state D. The Bacchus masonry/leaning-column design and Pantheon hollow-dome design are illustrated without extrapolating those scores. Articulated bascules, shutters, and the multi-orientation courtyard require motion or viewpoint criteria beyond the static BAS contract.

\paragraph*{Views and masks.}
Reference/rendering pairs were selected for visible correspondence before scoring. No camera calibration, perspective rectification, mirroring, or score-driven camera search was applied. RGB images were fitted, preserving aspect ratio, into a $620\times460$-pixel area centered on a white $640\times480$ canvas. These annotation views differ from the larger publication images. Traced polygons bound the visible architectural envelope, with enclosed openings filled. Consequently, $G$ measures the envelope; openings and structural articulation are assessed in $F$. Occluded geometry is not reconstructed. For $V$, the background outside the polygon is whitened and the object is scaled to nominal 82\,\% occupancy on a $512\times512$ canvas before DreamSim preprocessing. Background or occluders inside the filled envelope can still affect $V$.

\paragraph*{Proportion and feature rubric.}
Forty-one evaluated states use three equally weighted proportions and six features. P01 measures projected outer width/height; P02 and P03 describe two additional named relationships. For reference segment lengths $a,b>4$ pixels, a two-pixel allowance per endpoint gives the interval
\begin{equation}
[l,u]=\left[\frac{a-4}{b+4},\frac{a+4}{b-4}\right]\,.
\end{equation}
This is a digitization allowance, not a confidence interval or a correction for perspective error. Small reference elements consequently receive wider relative intervals. The six features form two equal parent groups, \emph{form and arrangement} and \emph{articulation and material expression}, each containing three equally weighted leaves. Levels are $0$ absent; $0.25$ rudimentary or heavily distorted; $0.5$ partially preserved with substantial simplification; $0.75$ largely clear with visible deviations; and $1$ clearly preserved within the named scope. Thus $F$ is their mean. Feature names, image regions, and visual justifications guide each assessment; missing annotations are not replaced with zero.

The three Einstein models use their common three-proportion, twelve-feature rubric (Section~\ref{supp:einstein-protocol}). Lion Gate uses four proportions and eight features; Pantheon uses three proportions and ten features (Section~\ref{supp:pantheon}). These detailed rubrics remain distinct from the six-feature collection protocol. All scores use the same aggregation exponents and DreamSim ensemble 0.2.1 described in Section~\ref{supp:bas-method}.

\paragraph*{Interpretation.}
The collection annotations were produced by an unblinded agent and have not been calibrated against independent human ratings. Residual viewpoint, occlusion, and mask differences can affect the components. Jeddah evaluates a rendering of the planned tower; KAUST campus evaluates a plan against a top view. These are diagnostic comparisons within their stated scopes, not scores for complete reconstructed buildings or evidence of a causal advantage of one design strategy.

\clearpage\subsection{Components for the Evaluated Model States}
\noindent Model numbers refer to the illustrated collection. Components are rounded to three decimals and BAS to two; calculations use unrounded values.\par\medskip
{\small\setlength{\tabcolsep}{3pt}\renewcommand{\arraystretch}{1.17}
\par\noindent\begin{tabularx}{\linewidth}{@{}r p{32mm} X rrrrr@{}}\toprule
No. & Model & Measured region & $G$ & $P$ & $F$ & $V$ & BAS\\\midrule
3 & Abu Simbel & Temple front & 0.383 & 0.758 & 0.708 & 0.570 & 58.61\\
2 & Giza & Great Pyramid & 0.262 & 0.733 & 0.750 & 0.369 & 50.65\\
6 & Lion Gate B & Portal and relief & 0.739 & 1.000 & 0.616 & 0.515 & 72.13\\
10 & Petra & Treasury facade & 0.667 & 0.871 & 0.583 & 0.622 & 67.57\\
8 & Pergamon Altar & Altar front & 0.226 & 0.605 & 0.625 & 0.523 & 44.91\\
9 & Temple of Bacchus (S07) & Standing temple ruins & 0.504 & 0.808 & 0.667 & 0.523 & 62.78\\
11 & Arch of Constantine & Arch front & 0.552 & 0.774 & 0.750 & 0.591 & 67.32\\
12 & Pantheon D & G/V: roof; P: front; F: multiple views & 0.679 & 0.903 & 0.721 & 0.605 & 73.62\\
13 & Pont du Gard & Three aqueduct bays & 0.583 & 0.795 & 0.708 & 0.438 & 65.55\\
19 & Phoenix Hall & Hall and wings & 0.397 & 0.656 & 0.708 & 0.660 & 57.98\\
20 & Córdoba & One double-arcade bay & 0.457 & 0.610 & 0.667 & 0.308 & 53.89\\
22 & Speyer & East end & 0.365 & 0.357 & 0.750 & 0.606 & 49.14\\
23 & Chartres & West facade & 0.597 & 0.903 & 0.625 & 0.543 & 66.64\\
24 & Cologne Cathedral & West facade & 0.726 & 0.862 & 0.750 & 0.643 & 75.72\\
32 & Tempietto & Circular temple & 0.536 & 0.886 & 0.625 & 0.562 & 64.42\\
33 & Walhalla & Outer colonnaded temple & 0.525 & 0.696 & 0.667 & 0.325 & 58.37\\
34 & Castel del Monte & Entrance wing & 0.505 & 0.735 & 0.583 & 0.460 & 57.81\\
17 & Palmyra & Colonnaded street segment & 0.874 & 0.768 & 0.667 & 0.733 & 75.62\\
18 & Pergamon, acropolis & Arcaded wall & 0.271 & 0.500 & 0.667 & 0.513 & 46.11\\
35 & Mont-Saint-Michel & Island and abbey & 0.567 & 0.806 & 0.667 & 0.606 & 65.93\\
46 & TU Darmstadt & Central projecting bay & 0.355 & 0.691 & 0.625 & 0.469 & 52.54\\
56 & Anhalter Bahnhof & Rear hall gable & 0.621 & 0.661 & 0.375 & 0.496 & 51.71\\
\bottomrule\end{tabularx}\par}

\medskip\noindent Anhalter Bahnhof is evaluated at the rear hall gable, where the front differs from the historical solid gable. Mont-Saint-Michel covers the island and abbey envelope. For architectural ensembles, a local measurement does not characterize the complete site.
\clearpage\subsection{Components for the Evaluated Model States (continued)}
\noindent Model numbers refer to the illustrated collection. Components are rounded to three decimals and BAS to two; calculations use unrounded values.\par\medskip
{\small\setlength{\tabcolsep}{3pt}\renewcommand{\arraystretch}{1.17}
\par\noindent\begin{tabularx}{\linewidth}{@{}r p{32mm} X rrrrr@{}}\toprule
No. & Model & Measured region & $G$ & $P$ & $F$ & $V$ & BAS\\\midrule
58a & Einstein 2.24 cm & Three-scale comparison & 0.255 & 0.736 & 0.159 & 0.389 & 29.37\\
58b & Einstein 5.12 cm & Three-scale comparison & 0.386 & 0.760 & 0.415 & 0.498 & 48.13\\
58c & Einstein 17.92 cm & Three-scale comparison & 0.725 & 0.805 & 0.621 & 0.707 & 70.34\\
59 & Bauhaus Dessau & Workshop wing & 0.511 & 0.821 & 0.542 & 0.394 & 57.21\\
60 & Marseille & Loggia segment & 0.336 & 0.609 & 0.708 & 0.547 & 53.12\\
62 & Zentrum Paul Klee & One roof wave & 0.452 & 0.880 & 0.625 & 0.442 & 59.65\\
63 & Sydney Opera House & Shell sequence & 0.385 & 0.654 & 0.708 & 0.479 & 55.61\\
64 & Sluishuis & Raised waterfront corner & 0.497 & 0.763 & 0.667 & 0.554 & 62.00\\
65 & Centre Pompidou & Services facade & 0.598 & 0.794 & 0.708 & 0.610 & 68.26\\
66 & Liège-Guillemins & Roof front & 0.629 & 0.587 & 0.583 & 0.500 & 58.84\\
72 & Tokyo Tower & Visible tower & 0.442 & 0.818 & 0.833 & 0.712 & 67.49\\
79 & Sydney Harbour Bridge & Main arch & 0.320 & 0.509 & 0.625 & 0.670 & 48.90\\
80 & Millau & Three central pylons & 0.374 & 0.576 & 0.708 & 0.613 & 54.75\\
88a & Bonn skyline & Langer Eugen, isolated component & 0.377 & 0.283 & 0.667 & 0.551 & 44.51\\
88b & Bonn skyline & Post Tower, isolated component & 0.381 & 0.615 & 0.667 & 0.397 & 52.44\\
88c & Bonn skyline & University component, corner pavilion & 0.642 & 0.815 & 0.667 & 0.482 & 67.08\\
88d & Bonn skyline & Minster module & 0.467 & 0.835 & 0.625 & 0.644 & 61.74\\
89 & Darmstadt skyline & Wedding Tower module & 0.537 & 0.900 & 0.583 & 0.392 & 60.96\\
90 & Leverkusen skyline & One bridge pylon & 0.185 & 0.184 & 0.458 & 0.298 & 26.63\\
91 & Jeddah skyline & Planned Jeddah Tower & 0.220 & 0.459 & 0.333 & 0.538 & 33.47\\
92 & KAUST skyline & Three laboratory volumes & 0.328 & 0.858 & 0.667 & 0.380 & 54.24\\
93 & KAUST campus & Laboratory group in plan & 0.520 & 0.825 & 0.750 & 0.612 & 67.44\\
98 & Nennig & Central medallion & 0.629 & 0.786 & 0.625 & 0.583 & 65.85\\
99 & LC4 & Chaise and base frame & 0.266 & 0.768 & 0.667 & 0.575 & 51.65\\
\bottomrule\end{tabularx}\par}

\medskip\noindent Einstein rows 58a--c use the same BAS$_3$ specification. Pantheon $G,V$ cover the roof, pediment, and frieze; $P$ covers front ratios, while $F$ uses front and oblique views. Skyline rows assess the named volumes. KAUST campus uses a plan/top-view comparison; LC4 views show different sides without mirroring.
\clearpage\subsection{Worked Example: Arch of Constantine}
The following measurements concern the visible architectural front; the fence and surroundings are not evaluated building elements. However, the filled envelope mask does not remove foreground fence pixels inside that front. This occlusion therefore remains in the RGB input to $V$. The reference is a photograph and the candidate is an existing CAD front view; residual projection differences are not corrected. The annotation image shows the $640\times480$ annotation grid with the envelope polygon (magenta), proportion endpoints (cyan), and feature rectangles (orange).
\begin{center}\includegraphics[width=\linewidth,trim=0 0 0 30bp,clip]{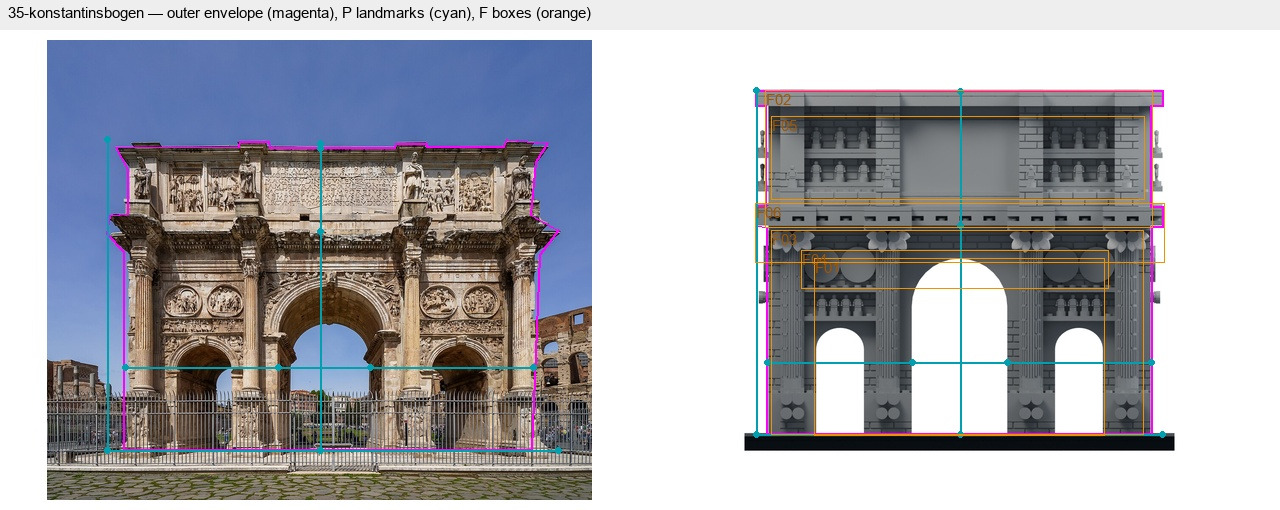}\end{center}
\noindent Each length pair denotes numerator/denominator in pixels of the $640\times480$ annotation view. $e_k$ is the logarithmic interval error from Section~\ref{supp:bas-method}.
{\small\setlength{\tabcolsep}{4pt}\par\noindent\begin{tabularx}{\linewidth}{@{}Xrrrrr@{}}\toprule
Ratio & Reference & Candidate & $[l,u]$ & $r_k$ & $e_k$\\\midrule
Projected outer width / height & 451/311 & 406/344 & [1.419; 1.482] & 1.180 & 0.266\\
Main arch width / front width & 92/408 & 95/384 & [0.214; 0.238] & 0.247 & 0.058\\
Attic height / total height & 83/307 & 134/343 & [0.254; 0.287] & 0.391 & 0.444\\
\bottomrule\end{tabularx}\par}\medskip
{\small\par\noindent\begin{tabularx}{\linewidth}{@{}p{45mm}rX@{}}\toprule Feature & Level & Visible evidence\\\midrule
Three hierarchical passages & 1.00 & One tall central opening and two smaller open round arches.\\
Wide attic zone & 0.75 & A large upper rectangular zone sits above a pronounced cornice.\\
Four projecting columns & 0.75 & Four slender, profiled supports articulate the front.\\
Round relief medallions & 0.75 & Four distinct round discs sit above the side passages.\\
Attic figures and relief bands & 0.50 & Small standing figures, but a large empty central inscription panel.\\
Cornice and capital profiles & 0.75 & Strongly layered cornices and leaf-like capitals are visible.\\
\bottomrule\end{tabularx}\par}
The soft IoUs are 0.764949 and 0.766657; normalized symmetric contour distance is 0.054299. Hence $G=0.551687$. The three equally weighted interval errors give $P=0.774078$; the six feature levels give $F=0.75$. The DreamSim distance is $d_D=0.408614$, giving $V=0.591386$.
\begin{equation}\mathrm{BAS}=100\cdot 0.551687^{0.30}\cdot 0.774078^{0.25}\cdot 0.75^{0.35}\cdot 0.591386^{0.10}\simeq 67.3229\,.\end{equation}
The excessively tall attic appears as a measured proportion deviation, while the feature component recognizes the three hierarchical passages. This illustrates how BAS separates proportional accuracy from the presence of characteristic features.
}{}
\clearpage
\section{Monetary Equivalents Across API Models}
\label{supp:provider-prices}
The tables apply five API tariffs to the same recorded token counts. They are \emph{counterfactual price comparisons}, not experiments conducted with all five models. Different tokenizers, cache behavior, output lengths, and design quality can change the cost of an actual model substitution. API prices are used rather than subscription fees.

For recorded input $I$, included cache hits $C$, and output $O$, we introduce hypothetical cache-write tokens $W$:
\begin{equation}
D_m(W)=10^{-6}\left[p^m_u(I-C-W)+p^m_w W+p^m_c C+p^m_o O\right]\,,\qquad 0\le W\le I-C\,.
\end{equation}
Recorded phases have $W=0$ and no requests attracting long-context surcharges. The comparison keeps observed cache hits fixed. For Sonnet and MiniMax, ranges additionally vary cache writes from $W=0$ to $W=I-C$; they illustrate a possible surcharge, not statistical uncertainty or guaranteed bounds on migrated runs. DeepSeek has no separate write surcharge. A second scenario removes cache discounts entirely: $D^0_m=10^{-6}(p^m_u I+p^m_o O)$.
\begin{center}\small\begin{tabularx}{\linewidth}{@{}Xrrrr@{}}\toprule
API model & Input & Cache read & Cache write & Output\\\midrule
OpenAI GPT-6 Astra & 10.000 & 1.000 & 12.500 & 50.000\\
Anthropic Claude Sonnet 5 & 2.000 & 0.200 & 2.500 & 10.000\\
DeepSeek-V4.1-Flash & 0.300 & 0.006 & 0.300 & 1.200\\
MiniMax-M2.7 & 0.300 & 0.060 & 0.375 & 1.200\\
OpenAI GPT-5.6 Luna & 0.200 & 0.020 & 0.250 & 1.200\\
\bottomrule\end{tabularx}\end{center}
All rates are USD per million tokens. Sonnet cache writes use the five-minute tariff. DeepSeek uses peak rates; its documented off-peak rates halve these values. Luna illustrates a less expensive model class from the same provider. This is not a ranking of provider quality. Batch discounts, regional surcharges, taxes, and separate tool or image-generation fees are excluded.

\noindent\textbf{Tariff basis (18 September 2026).} \href{https://developers.openai.com/api/docs/pricing}{OpenAI API Pricing}; \href{https://platform.claude.com/docs/en/about-claude/pricing}{Anthropic Pricing}; \href{https://api-docs.deepseek.com/quick_start/pricing/}{DeepSeek Pricing}; \href{https://platform.minimax.io/subscribe/token-plan?tab=api-enterprise}{MiniMax API Pricing}.
\clearpage
\subsection*{Phase-level tariff comparison}
The phases correspond to Section~\ref{supp:costs}. Shared effort is counted once; S6 also contains work outside the architectural examples, so its Pompidou share cannot be isolated. Values are USD; ranges include the hypothetical cache-write surcharge defined above.
\begin{center}\small\begin{tabularx}{\linewidth}{@{}Xrrrrr@{}}\toprule
Phase & Astra & Sonnet 5 & DS Flash & M2.7 & Luna\\\midrule
Phoenix Hall development & 6.79 & 1.36--1.43 & 0.11 & 0.30--0.31 & 0.14\\
Speyer development & 7.55 & 1.51--1.58 & 0.11 & 0.35--0.36 & 0.16\\
Chartres development & 6.38 & 1.28--1.34 & 0.11 & 0.27--0.28 & 0.14\\
Tempietto development & 10.73 & 2.15--2.28 & 0.19 & 0.44--0.46 & 0.23\\
Einstein study & 12.83 & 2.57--2.69 & 0.19 & 0.60--0.61 & 0.27\\
Einstein reference and initial annotation & 4.22 & 0.84--0.91 & 0.07 & 0.18--0.19 & 0.09\\
Marseille initial design & 0.98 & 0.20 & 0.02 & 0.04 & 0.02\\
Jeddah initial design & 3.71 & 0.74--0.78 & 0.06 & 0.16 & 0.08\\
Collection preparation & 5.71 & 1.14--1.21 & 0.08 & 0.27--0.28 & 0.12\\
Collection completion & 5.19 & 1.04--1.05 & 0.05 & 0.29 & 0.11\\
Liège redesign & 2.95 & 0.59--0.61 & 0.03 & 0.15 & 0.06\\
Pompidou redesign & 4.16 & 0.83--0.89 & 0.07 & 0.19--0.20 & 0.09\\
Four redesigns: completion & 3.75 & 0.75--0.77 & 0.04 & 0.20 & 0.08\\
Four user corrections & 7.22 & 1.44--1.53 & 0.11 & 0.32--0.33 & 0.15\\
Tokyo redesign & 4.01 & 0.80--0.83 & 0.05 & 0.19--0.20 & 0.08\\
S6: shared work / Pompidou & 17.20 & 3.44--3.60 & 0.23 & 0.84--0.86 & 0.36\\
Pergamon elaboration & 19.27 & 3.85--3.97 & 0.25 & 0.93--0.95 & 0.40\\
Pergamon start / Constantine color & 7.00 & 1.40--1.48 & 0.10 & 0.32--0.33 & 0.15\\
Arch of Constantine detailed design & 11.27 & 2.25--2.33 & 0.14 & 0.55--0.56 & 0.23\\
Bacchus s00--s07 & 31.06 & 6.21--6.47 & 0.44 & 1.44--1.48 & 0.65\\
Abu Simbel redesign & 3.55 & 0.71--0.73 & 0.04 & 0.18 & 0.07\\
Pantheon, approved image & 37.34 & 7.47--7.67 & 0.47 & 1.83--1.86 & 0.78\\
\bottomrule\end{tabularx}\end{center}
\clearpage
\subsection*{Sensitivity to absent cache reuse}
The same input and output counts are repriced without cache discounts. The difference from the preceding table illustrates the importance of context reuse; it is not a measured efficiency loss of another provider.
\begin{center}\small\begin{tabularx}{\linewidth}{@{}Xrrrrr@{}}\toprule
Phase & Astra & Sonnet 5 & DS Flash & M2.7 & Luna\\\midrule
Phoenix Hall development & 38.84 & 7.77 & 1.15 & 1.15 & 0.78\\
Speyer development & 46.63 & 9.33 & 1.39 & 1.39 & 0.94\\
Chartres development & 32.89 & 6.58 & 0.97 & 0.97 & 0.67\\
Tempietto development & 52.83 & 10.57 & 1.57 & 1.57 & 1.07\\
Einstein study & 81.09 & 16.22 & 2.42 & 2.42 & 1.63\\
Einstein reference and initial annotation & 22.18 & 4.44 & 0.66 & 0.66 & 0.45\\
Marseille initial design & 5.12 & 1.02 & 0.15 & 0.15 & 0.10\\
Jeddah initial design & 19.44 & 3.89 & 0.58 & 0.58 & 0.39\\
Collection preparation & 37.63 & 7.53 & 1.12 & 1.12 & 0.76\\
Collection completion & 45.84 & 9.17 & 1.37 & 1.37 & 0.92\\
Liège redesign & 22.03 & 4.41 & 0.66 & 0.66 & 0.44\\
Pompidou redesign & 24.46 & 4.89 & 0.73 & 0.73 & 0.49\\
Four redesigns: completion & 29.80 & 5.96 & 0.89 & 0.89 & 0.60\\
Four user corrections & 41.56 & 8.31 & 1.24 & 1.24 & 0.84\\
Tokyo redesign & 27.77 & 5.55 & 0.83 & 0.83 & 0.56\\
S6: shared work / Pompidou & 118.05 & 23.61 & 3.52 & 3.52 & 2.37\\
Pergamon elaboration & 133.01 & 26.60 & 3.96 & 3.96 & 2.68\\
Pergamon start / Constantine color & 43.36 & 8.67 & 1.29 & 1.29 & 0.87\\
Arch of Constantine detailed design & 79.40 & 15.88 & 2.37 & 2.37 & 1.60\\
Bacchus s00--s07 & 197.77 & 39.55 & 5.89 & 5.89 & 3.98\\
Abu Simbel redesign & 25.46 & 5.09 & 0.76 & 0.76 & 0.51\\
Pantheon, approved image & 263.86 & 52.77 & 7.87 & 7.87 & 5.31\\
\bottomrule\end{tabularx}\end{center}
Provider substitution remains a research strategy to test: less expensive models could handle reference retrieval, catalog filtering, or formal checks, while demanding design decisions are evaluated separately. Actual savings at equal final quality require new budget-controlled runs.

\clearpage\subsection{Collection-wide part counts and resource scopes}
\label{supp:collection-effort}
Every selected subject has a numeric token entry below. R denotes a named recorded work scope, which may include shared setup or helper corrections; S denotes an explicitly shared phase covering other models or tasks; E denotes an explicit estimate. Rows with shared or overlapping scopes must not be summed. They do not represent uniformly isolated costs of final files. Part counts describe the final displayed assemblies; the Einstein Tower has three variants.
The five monetary columns apply the tariff snapshot in Section~\ref{supp:provider-prices} to the documented token mix. They are counterfactual API equivalents, not invoices or provider-quality results. For estimated effort, the token mix is estimated as well. Sonnet and M2.7 intervals retain the hypothetical cache-write surcharge convention of the preceding tables.
For the eighteen source-documented subjects in Section~\ref{supp:allocation-scopes}, E denotes an equal allocation of a measured nine-model design scope. These are numeric estimates, not isolated model-specific measurements. For Neumayer II and Polarstern, the estimate combines that initial allocation with the separately recorded dedicated refinement scope described below.

The three enlarged Bonn standalone models use separately recorded construction scopes (Section~\ref{supp:bonn-costs}). Their compact skyline components remain inside the Bonn skyline accounting scope; publication work is separate.
The standalone Bayer Cross and Bonn Minster, Victoria Falls, Amboseli, TUHH, Haramain Station and KAUST science skyline report estimated shares of the construction/refinement scopes in Section~\ref{supp:targeted-refinements}. These are scope-specific costs, not complete lifetime costs. Poseidon's column-inventory correction and ancillary editorial work are covered by the separately reported coordination scope.
\begingroup\fontsize{8.5}{10}\selectfont\renewcommand{\arraystretch}{1.08}\setlength{\tabcolsep}{2.5pt}
The Bayer Cross token entry covers its recorded construction/refinement window; the lettering enlargement is not separately metered and is excluded from that value.
\begin{longtable}{@{}p{.44\linewidth}rrrrrrrr@{}}
\toprule Subject & Parts & M tokens & Type & Astra & Sonnet 5 & DS Flash & M2.7 & Luna\\\midrule\endfirsthead
\multicolumn{9}{l}{Collection-wide resource scopes (continued)}\\\toprule Subject & Parts & M tokens & Type & Astra & Sonnet 5 & DS Flash & M2.7 & Luna\\\midrule\endhead
\midrule\multicolumn{9}{r}{Continued on the next page}\\\endfoot
\bottomrule\endlastfoot
Stonehenge & 2552 & 26.468 & S & 36.23 & 7.25--7.57 & 0.44 & 1.83--1.88 & 0.74\\
Giza · Pyramids, Sphinx and Nile & 828 & 2.220 & R & 3.84 & 0.77--0.81 & 0.06 & 0.17--0.18 & 0.08\\
Abu Simbel & 4586 & 2.490 & R & 3.55 & 0.71--0.73 & 0.04 & 0.18 & 0.07\\
Elephantine & 2597 & 22.828 & S & 34.79 & 6.96--7.31 & 0.48 & 1.67--1.72 & 0.72\\
Temple of Kukulcan, Chichen Itza & 4169 & 1.567 & E & 2.30 & 0.46--0.48 & 0.03 & 0.11--0.12 & 0.05\\
Lion Gate · Mycenae & 513 & 2.514 & R & 4.15 & 0.83--0.86 & 0.06 & 0.19--0.20 & 0.09\\
Temple of Poseidon at Cape Sounion & 4458 & 1.799 & E & 2.54 & 0.51--0.53 & 0.03 & 0.13 & 0.05\\
Pergamon Altar & 850 & 0.691 & R & 1.17 & 0.23--0.24 & 0.02 & 0.05 & 0.02\\
Temple of Bacchus · Baalbek & 4456 & 36.127 & S & 54.67 & 10.93--11.40 & 0.74 & 2.63--2.70 & 1.13\\
Petra · Al-Khazneh & 614 & 5.068 & R & 7.73 & 1.55--1.62 & 0.11 & 0.37--0.38 & 0.16\\
Arch of Constantine & 3003 & 7.769 & R & 11.27 & 2.25--2.33 & 0.14 & 0.55--0.56 & 0.23\\
Pantheon · Rome & 2797 & 42.682 & S & 60.94 & 12.19--12.60 & 0.76 & 3.01--3.07 & 1.26\\
Pont du Gard & 622 & 2.341 & R & 4.32 & 0.86--0.89 & 0.07 & 0.19 & 0.09\\
Circus Maximus · Rome & 2785 & 3.174 & R & 5.12 & 1.02--1.09 & 0.08 & 0.24--0.25 & 0.11\\
Colosseum · Rome & 7047 & 6.944 & R & 10.23 & 2.05--2.15 & 0.14 & 0.50--0.52 & 0.21\\
Panathenaic Stadium · Athens & 7461 & 5.843 & R & 8.17 & 1.63--1.69 & 0.10 & 0.41--0.42 & 0.17\\
Historical Palmyra & 2679 & 1.218 & R & 1.88 & 0.38--0.39 & 0.03 & 0.09 & 0.04\\
Pergamon · Acropolis & 9688 & 12.962 & R & 19.27 & 3.85--3.97 & 0.25 & 0.93--0.95 & 0.40\\
Byōdō-in · Phoenix Hall & 1163 & 3.736 & R & 6.79 & 1.36--1.43 & 0.11 & 0.30--0.31 & 0.14\\
Córdoba · Double Arcades & 203 & 1.303 & R & 2.82 & 0.56--0.60 & 0.05 & 0.12 & 0.06\\
Biete Ghiorgis, Lalibela & 2250 & 1.799 & E & 2.54 & 0.51--0.53 & 0.03 & 0.13 & 0.05\\
Speyer Cathedral · Eastern Group & 693 & 4.523 & R & 7.55 & 1.51--1.58 & 0.11 & 0.35--0.36 & 0.16\\
Chartres Cathedral & 709 & 3.123 & R & 6.38 & 1.28--1.34 & 0.11 & 0.27--0.28 & 0.14\\
Cologne Cathedral & 7247 & 8.700 & R & 13.84 & 2.77--2.89 & 0.20 & 0.65--0.67 & 0.29\\
Regensburg Cathedral & 7298 & 2.676 & R & 4.02 & 0.80--0.84 & 0.05 & 0.19--0.20 & 0.08\\
Lucca Cathedral & 3050 & 30.242 & S & 43.32 & 8.66--9.03 & 0.55 & 2.14--2.20 & 0.89\\
Saint Basil's Cathedral, Moscow & 8925 & 1.799 & E & 2.54 & 0.51--0.53 & 0.03 & 0.13 & 0.05\\
Quibdó & 2801 & 22.828 & S & 34.79 & 6.96--7.31 & 0.48 & 1.67--1.72 & 0.72\\
Las Lajas Sanctuary & 4060 & 30.830 & S & 43.85 & 8.77--9.12 & 0.55 & 2.17--2.23 & 0.90\\
Vatican & 2795 & 30.830 & S & 43.85 & 8.77--9.12 & 0.55 & 2.17--2.23 & 0.90\\
Wittenberg Castle Church & 1826 & 30.242 & S & 43.32 & 8.66--9.03 & 0.55 & 2.14--2.20 & 0.89\\
Tempietto · Rome & 1185 & 5.019 & R & 10.73 & 2.15--2.28 & 0.19 & 0.44--0.46 & 0.23\\
Walhalla · Interior Study & 2226 & 1.479 & R & 2.23 & 0.45--0.46 & 0.03 & 0.11 & 0.05\\
Castel del Monte & 2541 & 1.859 & R & 3.30 & 0.66--0.68 & 0.05 & 0.15 & 0.07\\
Le Mont-Saint-Michel & 3264 & 2.250 & R & 3.25 & 0.65--0.67 & 0.04 & 0.16 & 0.07\\
Wartburg & 10270 & 21.163 & S & 28.21 & 5.64--5.84 & 0.33 & 1.45--1.48 & 0.58\\
Makkah Grand Mosque & 3172 & 30.830 & S & 43.85 & 8.77--9.12 & 0.55 & 2.17--2.23 & 0.90\\
Prophet’s Mosque, Madinah & 1854 & 26.468 & S & 36.23 & 7.25--7.57 & 0.44 & 1.83--1.88 & 0.74\\
Hassan II Mosque, Casablanca & 2298 & 1.799 & E & 2.54 & 0.51--0.53 & 0.03 & 0.13 & 0.05\\
Taj Mahal, Agra & 1859 & 1.799 & E & 2.54 & 0.51--0.53 & 0.03 & 0.13 & 0.05\\
Potala Palace & 3801 & 30.830 & S & 43.85 & 8.77--9.12 & 0.55 & 2.17--2.23 & 0.90\\
Temple Mount / Haram al-Sharif & 4258 & 26.659 & S & 36.58 & 7.32--7.61 & 0.45 & 1.85--1.89 & 0.75\\
Göttingen Academy & 8651 & 1.292 & R & 2.16 & 0.43--0.45 & 0.03 & 0.10 & 0.05\\
Gendarmenmarkt · Berlin & 10625 & 0.624 & R & 0.81 & 0.16--0.17 & 0.0089 & 0.04 & 0.02\\
Reichstag · Berlin & 15013 & 6.321 & R & 9.16 & 1.83--1.91 & 0.12 & 0.45--0.46 & 0.19\\
TU Darmstadt · Old Main Building & 1712 & 1.353 & R & 2.08 & 0.42--0.43 & 0.03 & 0.10 & 0.04\\
Hamburg University of Technology & 8041 & 2.923 & E & 3.75 & 0.75--0.77 & 0.04 & 0.20 & 0.08\\
TUHH Palmspeicher & 6337 & 5.222 & R & 6.48 & 1.30--1.32 & 0.07 & 0.34--0.35 & 0.13\\
Bushuis, Kloveniersburgwal & 4203 & 30.242 & S & 43.32 & 8.66--9.03 & 0.55 & 2.14--2.20 & 0.89\\
Casa Rosada, Buenos Aires & 2218 & 1.799 & E & 2.54 & 0.51--0.53 & 0.03 & 0.13 & 0.05\\
Old City Hall, Toronto & 3943 & 1.799 & E & 2.54 & 0.51--0.53 & 0.03 & 0.13 & 0.05\\
Hofbräuhaus am Platzl & 8974 & 7.478 & R & 10.32 & 2.06--2.15 & 0.13 & 0.52--0.53 & 0.21\\
Früh am Dom · Historic Brauhaus Frontage & 4181 & 5.950 & R & 7.57 & 1.51--1.55 & 0.08 & 0.40 & 0.16\\
Heinzelmännchen Fountain · Cologne & 1795 & 4.426 & R & 6.54 & 1.31--1.36 & 0.09 & 0.32--0.33 & 0.14\\
Schottenhamel Festhalle & 5817 & 7.570 & R & 9.43 & 1.89--1.92 & 0.10 & 0.50 & 0.19\\
Anhalter Bahnhof · Historical Reconstruction & 9742 & 2.060 & R & 2.88 & 0.58--0.59 & 0.03 & 0.14--0.15 & 0.06\\
Chhatrapati Shivaji Maharaj Terminus, Mumbai & 3610 & 1.799 & E & 2.54 & 0.51--0.53 & 0.03 & 0.13 & 0.05\\
Einstein Tower · Three Sizes & 6 / 34 / 321 & 7.882 & S & 12.83 & 2.57--2.69 & 0.19 & 0.60--0.61 & 0.27\\
Bauhaus · Dessau & 968 & 2.899 & R & 5.29 & 1.06--1.11 & 0.08 & 0.23--0.24 & 0.11\\
Unité d'Habitation · Marseille & 2094 & 0.483 & R & 0.98 & 0.20 & 0.02 & 0.04 & 0.02\\
Plan Obus, Algiers & 3851 & 1.567 & E & 2.30 & 0.46--0.48 & 0.03 & 0.11--0.12 & 0.05\\
Zentrum Paul Klee · Flexible Roofs & 1196 & 1.146 & R & 1.41 & 0.28--0.29 & 0.01 & 0.08 & 0.03\\
Sydney Opera House & 1172 & 3.272 & R & 5.62 & 1.12--1.22 & 0.09 & 0.26--0.27 & 0.12\\
Sluishuis · Amsterdam & 2717 & 0.624 & R & 1.10 & 0.22--0.23 & 0.02 & 0.05 & 0.02\\
Centre Pompidou & 4599 & 2.384 & R & 4.16 & 0.83--0.89 & 0.07 & 0.19--0.20 & 0.09\\
Liège-Guillemins & 2905 & 2.162 & R & 2.95 & 0.59--0.61 & 0.03 & 0.15 & 0.06\\
Haramain High Speed Railway Station & 4745 & 2.923 & E & 3.75 & 0.75--0.77 & 0.04 & 0.20 & 0.08\\
Los Angeles Convention Center & 9253 & 5.946 & R & 8.17 & 1.63--1.70 & 0.10 & 0.41--0.42 & 0.17\\
Ilulissat Icefjord Centre & 3786 & 1.567 & E & 2.30 & 0.46--0.48 & 0.03 & 0.11--0.12 & 0.05\\
Neumayer Station II and Polarstern, Antarctica & 3488 & 10.254 & E & 15.03 & 3.01--3.16 & 0.20 & 0.74--0.76 & 0.31\\
Bayer Cross · Leverkusen & 1550 & 6.378 & E & 8.90 & 1.78--1.84 & 0.11 & 0.45 & 0.18\\
Tokyo Tower & 1601 & 2.704 & R & 4.01 & 0.80--0.83 & 0.05 & 0.19--0.20 & 0.08\\
Tribune Tower · Chicago & 10994 & 3.293 & R & 5.71 & 1.14--1.23 & 0.09 & 0.26--0.27 & 0.12\\
Commerzbank Tower · Frankfurt & 13282 & 3.136 & R & 5.15 & 1.03--1.09 & 0.08 & 0.24--0.25 & 0.11\\
Palace of Culture and Science, Warsaw & 4171 & 1.799 & E & 2.54 & 0.51--0.53 & 0.03 & 0.13 & 0.05\\
Oriental Pearl Tower, Shanghai & 1525 & 1.567 & E & 2.30 & 0.46--0.48 & 0.03 & 0.11--0.12 & 0.05\\
Two International Finance Centre, Hong Kong & 2000 & 1.567 & E & 2.30 & 0.46--0.48 & 0.03 & 0.11--0.12 & 0.05\\
Leaning Tower of Pisa & 523 & 21.163 & S & 28.21 & 5.64--5.84 & 0.33 & 1.45--1.48 & 0.58\\
Sydney Harbour Bridge & 953 & 0.538 & R & 1.08 & 0.22 & 0.02 & 0.05 & 0.02\\
Viaduc de Millau & 2717 & 1.030 & R & 1.50 & 0.30--0.32 & 0.02 & 0.07--0.08 & 0.03\\
Tower Bridge & 2849 & 44.938 & S & 58.63 & 11.73--12.01 & 0.65 & 3.03--3.08 & 1.21\\
Al Bahar Towers & 2753 & 44.938 & S & 58.63 & 11.73--12.01 & 0.65 & 3.03--3.08 & 1.21\\
Cologne Kranhäuser · South, Centre and North & 8482 & 3.542 & R & 4.54 & 0.91--0.92 & 0.05 & 0.24 & 0.09\\
Bonn · Bonn Minster & 5564 & 6.378 & E & 8.90 & 1.78--1.84 & 0.11 & 0.45 & 0.18\\
Bonn · Langer Eugen & 4886 & 3.872 & R & 6.26 & 1.25--1.31 & 0.09 & 0.29--0.30 & 0.13\\
Bonn · Post Tower & 7609 & 12.059 & R & 16.68 & 3.34--3.45 & 0.20 & 0.84--0.86 & 0.34\\
Bonn · University \& Hofgarten & 5034 & 7.993 & R & 12.01 & 2.40--2.51 & 0.16 & 0.58--0.60 & 0.25\\
Bonn Skyline & 1183 & 43.744 & S & 62.27 & 12.45--12.99 & 0.79 & 3.09--3.17 & 1.28\\
Darmstadt Skyline & 896 & 0.814 & R & 1.58 & 0.32--0.34 & 0.03 & 0.07 & 0.03\\
Leverkusen Skyline & 1054 & 3.073 & R & 4.47 & 0.89--0.92 & 0.06 & 0.22 & 0.09\\
Jeddah Skyline & 1652 & 1.842 & R & 3.71 & 0.74--0.78 & 0.06 & 0.16 & 0.08\\
KAUST · Science Skyline & 1429 & 2.923 & E & 3.75 & 0.75--0.77 & 0.04 & 0.20 & 0.08\\
KAUST Campus · Horseshoe & 3059 & 6.297 & S & 10.77 & 2.15--2.28 & 0.17 & 0.49--0.51 & 0.22\\
AlUla & 7090 & 14.825 & S & 22.30 & 4.46--4.68 & 0.30 & 1.08--1.11 & 0.46\\
Great Wall of China, Mountain Watchtowers & 4243 & 1.567 & E & 2.30 & 0.46--0.48 & 0.03 & 0.11--0.12 & 0.05\\
Mosi-oa-Tunya / Victoria Falls & 6141 & 11.239 & E & 14.30 & 2.86--2.93 & 0.15 & 0.75--0.76 & 0.29\\
Amboseli National Park & 2281 & 11.239 & E & 14.30 & 2.86--2.93 & 0.15 & 0.75--0.76 & 0.29\\
Nennig · Lion Mosaic & 6943 & 0.705 & R & 1.15 & 0.23--0.24 & 0.02 & 0.05 & 0.02\\
Le Corbusier · LC4 Chaise Longue & 109 & 1.244 & R & 2.46 & 0.49--0.51 & 0.04 & 0.10--0.11 & 0.05\\
Escher-Inspired Relativity Courtyard & 1756 & 35.704 & S & 45.12 & 9.02--9.26 & 0.48 & 2.38--2.41 & 0.92\\
\end{longtable}\endgroup
\noindent\footnotesize All monetary columns are USD equivalents. R: recorded scope; S: shared scope; E: estimate. Input includes cache hits; output includes reasoning.\normalsize
\paragraph*{Individually recorded design windows.}
Individually recorded subjects use explicit sequential research, construction and preview-review windows in their design sessions. Completed response metadata, deduplicated by response identifier, are assigned to the active window. Boundary requests use their completion timestamp. This records the stated work scope. Joint attachment audits across several models are excluded from individual design totals and reported in the shared row; coordination, final media production and publication integration are also separate.
\paragraph*{Bacchus and Pantheon refinement scope.}
The two part counts describe the masonry/leaning-column Bacchus and hollow-dome Pantheon assemblies. Each row combines its dedicated construction scope with the same 16.942-million-token shared revision checkpoint scope, which also includes collection research, coordination, review, and document and media preparation. Final media processing and publishing outside that scope are excluded. That shared amount is counted once in the underlying response ledger and appears in both contextual totals; summing those model rows would double count it. The eight-stage Bacchus construction series and Pantheon comparison states A/B/D retain their separately defined token boundaries.
\begin{center}\small\setlength{\tabcolsep}{4pt}
\begin{tabularx}{\linewidth}{@{}Xrrrrrr@{}}\toprule
Additional shared scope & M tokens & Astra & Sonnet 5 & DS Flash & M2.7 & Luna\\\midrule
Shared design coordination and publication & 81.810 & 111.01 & 22.20 & 1.34 & 5.64 & 2.27\\
Shared coordination, revisions and preparation & 131.675 & 178.04 & 35.61 & 2.11 & 9.06 & 3.66\\
\bottomrule\end{tabularx}\end{center}
\noindent\footnotesize The shared row covers the recorded coordination and publication-preparation phase; subsequent editorial and media work is excluded. It is separate from the model-design windows, but includes the joint Bacchus/Pantheon revision checkpoint and therefore overlaps those two rows; it must not be added again. This row uses the recorded cache mix; hypothetical write ranges follow the convention in the tariff tables.\normalsize

\clearpage\section{Architectural Representation and Articulation}
\label{supp:extension}
The portfolio contains 100 subject families and 102 selected assemblies. Representation studies include individual landmarks, urban ensembles, landscape contexts, and articulated subassemblies. The component tables report the 46 evaluated states; no quantitative score is inferred solely from an illustrative rendering.

\paragraph*{Reference selection and construction.}
The collection covers religious precincts, institutional buildings, bridges, railway architecture, vernacular and archaeological settings. Examples include carved rock at Lalibela, a Doric sanctuary at Sounion, the buried Neumayer II station, the sinuous Ilulissat Icefjord Centre, skyline towers and the Los Angeles Convention Center. The latter depicts its established West/South Hall ensemble, not a prediction of an approved modernization. References were researched from architectural sources and openly licensed photographs. Sources identify the chosen object: the TUHH examples distinguish Building A from the Palmspeicher warehouse; Chocó uses the Cathedral of Saint Francis of Assisi in Quibdó; the Haramain example draws on Madinah station references; and Elephantine centers on a reconstruction of the Satet sanctuary. The Kenyan landscape depicts Amboseli; Mumbai uses Chhatrapati Shivaji Terminus (formerly Victoria Terminus). Plan Obus is an interpretation of Le Corbusier's unbuilt Algiers proposal, not an existing structure; its photograph is explicitly a city-context reference. Each model page identifies descriptive sources and image inputs, and distinguishes preserved features from schematic terrain, rear elevations, or omitted detail. Native part dimensions and rigid transforms are retained. Part counts include landscape and display bases.

\subsection{Rigid Articulation}
A moving group $g$ comprises parts sharing a rigid transform. For a unit axis $a_g$, pivot $c_g$ and joint angle $\theta_g$, the transformation of a point $x$ is
\begin{equation}
 x'_g=c_g+R(a_g,\theta_g)(x-c_g)\,.
\end{equation}
Here $R$ is a proper three-dimensional rotation. Consequently, distances between parts within the same group are preserved; prescribed motion alone does not establish connections, actuation, or load capacity. Closed and open poses use the same parts and therefore count as one assembly.

Tower Bridge uses two bascules on Technic axles, round bearing holes and retaining bushes. The leaves are operated manually; the axle locates the pivot but does not transmit drive torque through the circular beam holes. Decorative side cables do not support the deck. The model intentionally exposes small gaps around the pivots. Al-Bahar-inspired towers use pairs of native hinge elements (3937/3938) and rigid triangular wing plates. Each screen is independently articulated. Their kinematic structure differs substantially from the real folding umbrella mechanism: the original linkage, folding path, coordinated drive and solar control are not reconstructed.

Moving-to-static surface checks sample six evenly spaced angle fractions from closed to open, excluding the intended hinge-barrel and axle contact interfaces. Detected contacts led to revised bridge bearing clearances and an outward facade-opening direction. These bounded checks do not certify a continuous collision-free path, all static connections, friction, or physical stability. Individual model pages state additional limitations.

The final courtyard interprets Escher-like conflicting local up directions with three perpendicular stair orientations. Two side-stud-mounted assemblies complement the main floor and arch-supported stairs. All views retain the same complete three-dimensional assembly; the effect comes from the orientation of architectural elements, not from a hidden gap or an impossible closed path. This demonstrates a distinction between physically representable geometry and the implied directions in which a scene could be inhabited.

\subsection{Presentation Videos}
The companion browser gallery contains all 100 subject families and 102 editable assemblies, arranged alphabetically. Each entry provides reference photographs, an interactive native-part view, a build animation, a complete 360-degree view, and a downloadable Studio file. The viewer supports orbit, pan, zoom and per-part inspection. Displayed counts distinguish part instances from part types; a flexible hose remains one part.

Build animations interpolate parts toward their stored CAD placements and hold on the completed assembly before the turntable view. They illustrate geometry rather than a validated assembly plan or physical drop simulation. Additional Studio files provide opened configurations of Tower Bridge and the articulated facade. The accompanying short film introduces the method, demonstrates the browser and Studio interfaces, and presents selected examples, including the physical Arch of Constantine. The gallery provides individual inspection views for the complete collection.

\subsection{Resource Accounting for Shared Design Phases}
Construction uses shared agent contexts for research, construction, inspection and publication. Response-level token records therefore support shared work-phase totals, not isolated prices for every model. The tables below report recorded token types and tariff equivalents at the accounting snapshot. Collection-wide numeric entries and their scope classifications appear in Section~\ref{supp:collection-effort}; an unavailable trace is explicitly estimated rather than treated as zero. Separately recorded design windows and shared phases retain the scopes stated in their tables. Local CAD rendering and video encoding consume wall-clock compute but do not generate language-model tokens by themselves.
\subsection*{Recorded effort for religious, civic, and articulated studies}
This accounting snapshot aggregates completed model responses from one coordinating session and three parallel design sessions. It includes research, construction, inspection, publication and accounting work recorded at the reporting cutoff; later responses are excluded.
Input $I$ includes cached input $C$ and cache writes $W$; $I-C-W$ is uncached input. Output $O$ includes the reported reasoning subset $R$. Total tokens are $I+O$; neither $C$, $W$, nor $R$ is added again.
\begin{center}\scriptsize\setlength{\tabcolsep}{3pt}
\begin{tabularx}{\linewidth}{@{}Xrrrrrr@{}}\toprule
Scope & Input $I$ & Cached $C$ & Writes $W$ & Output $O$ & Total & Reasoning $R$\\\midrule
Coordination, kinetics and publication & 44\,764\,288 & 44\,188\,160 & 0 & 173\,696 & 44\,937\,984 & 67\,556\\
Six-model group A & 30\,109\,483 & 29\,376\,000 & 0 & 132\,170 & 30\,241\,653 & 32\,961\\
Six-model group B & 30\,690\,907 & 30\,001\,536 & 0 & 139\,147 & 30\,830\,054 & 37\,630\\
Six-model group C & 22\,711\,733 & 22\,014\,080 & 0 & 115\,947 & 22\,827\,680 & 37\,870\\
Total & 128\,276\,411 & 125\,579\,776 & 0 & 560\,960 & 128\,837\,371 & 176\,017\\
\bottomrule\end{tabularx}\end{center}
Group A comprises TU Hamburg Building A, Bushuis, Wartburg, Wittenberg Castle Church, Lucca Cathedral, and the Leaning Tower of Pisa. Group B comprises Mecca, the Prophet\textquotesingle{}s Mosque, Vatican City, Potala Palace, the Temple Mount, and Las Lajas. Group C comprises the Haramain station, the Quibdó cathedral in Chocó, Stonehenge, Elephantine, the AlUla skyline, and the Escher staircase. The coordinating session also covers two kinetic models, corrections, media and publication integration. Group A also includes accounting, kinetic Studio exports, mechanism videos and atlas curation. Group B includes cross-model connection checks, publication consistency review and main-paper material refinement. Group C includes portfolio figures, additional reference selection and publication preparation.
These are measured shared-session totals, not isolated construction costs for individual models. No per-model split is inferred, and unavailable individual costs are not treated as zero. Response identifiers are deduplicated across all four logs. Overlapping wall-clock intervals are expected for parallel work; their token counts represent distinct responses, not duplicate elapsed time.
\paragraph*{Tariff equivalents.} The following values (USD) apply the five published tariff snapshots from Section~\ref{supp:provider-prices} to the same recorded counts. They are counterfactual API equivalents, not invoices or experiments with those providers.
\begin{center}\small\setlength{\tabcolsep}{4pt}
\begin{tabularx}{\linewidth}{@{}Xrrrrr@{}}\toprule
Scope & Astra & Sonnet 5 & DS Flash & M2.7 & Luna\\\midrule
Coordination, kinetics and publication & 58.63 & 11.73--12.01 & 0.65 & 3.03--3.08 & 1.21\\
Six-model group A & 43.32 & 8.66--9.03 & 0.55 & 2.14--2.20 & 0.89\\
Six-model group B & 43.85 & 8.77--9.12 & 0.55 & 2.17--2.23 & 0.90\\
Six-model group C & 34.79 & 6.96--7.31 & 0.48 & 1.67--1.72 & 0.72\\
Total & 180.59 & 36.12--37.47 & 2.24 & 9.02--9.22 & 3.72\\
\bottomrule\end{tabularx}\end{center}
As in the tariff comparison, Sonnet and M2.7 ranges keep observed cache reads fixed and vary cache-write tokens from the recorded $W$ to $I-C$. This is a hypothetical surcharge scenario, not a confidence interval or a guarantee for migrated runs. The displayed equivalents use the flat snapshot rates; subscription fees, local rendering, tool fees, taxes, batch discounts, and context-dependent surcharges are excluded. Tokenizers, context limits, cache policies and output lengths may differ across providers.
The accounting includes completed responses within the stated phase and excludes subsequent work. Its response records do not overlap the separately reported refinement phase.

\clearpage\subsection*{Recorded effort for architectural refinements}
This accounting snapshot aggregates completed model responses from one coordinating session and three parallel design sessions. It includes research, construction, inspection, publication and accounting work recorded at the reporting cutoff; later responses are excluded.
Input $I$ includes cached input $C$ and cache writes $W$; $I-C-W$ is uncached input. Output $O$ includes the reported reasoning subset $R$. Total tokens are $I+O$; neither $C$, $W$, nor $R$ is added again.
\begin{center}\scriptsize\setlength{\tabcolsep}{3pt}
\begin{tabularx}{\linewidth}{@{}Xrrrrrr@{}}\toprule
Scope & Input $I$ & Cached $C$ & Writes $W$ & Output $O$ & Total & Reasoning $R$\\\midrule
Coordination and publication & 35\,599\,800 & 35\,120\,384 & 0 & 104\,073 & 35\,703\,873 & 44\,997\\
Refinement group A & 21\,092\,115 & 20\,698\,112 & 0 & 71\,369 & 21\,163\,484 & 24\,611\\
Refinement group B & 26\,386\,113 & 25\,746\,304 & 0 & 81\,790 & 26\,467\,903 & 24\,410\\
Refinement group C & 14\,754\,201 & 14\,310\,528 & 0 & 70\,986 & 14\,825\,187 & 24\,817\\
Total & 97\,832\,229 & 95\,875\,328 & 0 & 328\,218 & 98\,160\,447 & 118\,835\\
\bottomrule\end{tabularx}\end{center}
Group A covers TU Hamburg, Wartburg and the Leaning Tower of Pisa. Group B covers Mecca, the Prophet\textquotesingle{}s Mosque and Stonehenge, as well as independent attachment checks across the revised models and shared accounting. Group C covers the Haramain station and AlUla skyline. The coordinating session covers the Escher-inspired court, supervision, media generation and publication integration. 
These are measured shared-session totals, not isolated construction costs for individual models. No per-model split is inferred, and unavailable individual costs are not treated as zero. Response identifiers are deduplicated across all four logs. Overlapping wall-clock intervals are expected for parallel work; their token counts represent distinct responses, not duplicate elapsed time.
\paragraph*{Tariff equivalents.} The following values (USD) apply the five published tariff snapshots from Section~\ref{supp:provider-prices} to the same recorded counts. They are counterfactual API equivalents, not invoices or experiments with those providers.
\begin{center}\small\setlength{\tabcolsep}{4pt}
\begin{tabularx}{\linewidth}{@{}Xrrrrr@{}}\toprule
Scope & Astra & Sonnet 5 & DS Flash & M2.7 & Luna\\\midrule
Coordination and publication & 45.12 & 9.02--9.26 & 0.48 & 2.38--2.41 & 0.92\\
Refinement group A & 28.21 & 5.64--5.84 & 0.33 & 1.45--1.48 & 0.58\\
Refinement group B & 36.23 & 7.25--7.57 & 0.44 & 1.83--1.88 & 0.74\\
Refinement group C & 22.30 & 4.46--4.68 & 0.30 & 1.08--1.11 & 0.46\\
Total & 131.86 & 26.37--27.35 & 1.56 & 6.73--6.88 & 2.70\\
\bottomrule\end{tabularx}\end{center}
As in the tariff comparison, Sonnet and M2.7 ranges keep observed cache reads fixed and vary cache-write tokens from the recorded $W$ to $I-C$. This is a hypothetical surcharge scenario, not a confidence interval or a guarantee for migrated runs. The displayed equivalents use the flat snapshot rates; subscription fees, local rendering, tool fees, taxes, batch discounts, and context-dependent surcharges are excluded. Tokenizers, context limits, cache policies and output lengths may differ across providers.
These completed-response counts cover the specified refinement phase. Their response records do not overlap the preceding design-phase table; subsequent work is excluded.

\subsection*{Dome of the Rock geometry and presentation}
This phase covers the octagonal Dome of the Rock and its surrounding ensemble, three main-paper graphics, consistency checks and replacement media. The following response-level totals form a separate, non-overlapping accounting phase. They include shared coordination and publication work and are not isolated model-construction costs.
\begin{center}\scriptsize\setlength{\tabcolsep}{3pt}
\begin{tabularx}{\linewidth}{@{}Xrrr@{}}\toprule Scope & Input & Cached input & Output\\\midrule
Coordination and media & 10\,897\,513 & 10\,716\,928 & 26\,541\\
Temple geometry & 4\,403\,809 & 4\,254\,848 & 27\,095\\
Counts, geometry QA, atlas & 8\,204\,700 & 8\,033\,024 & 29\,094\\
Figure layout & 3\,057\,869 & 2\,973\,568 & 12\,294\\
Total & 26\,563\,891 & 25\,978\,368 & 95\,024\\
\bottomrule\end{tabularx}\end{center}
Cached input is a subset of input; total tokens equal input plus output. The same frozen tariff snapshots as Section~\ref{supp:provider-prices} are applied below as counterfactual equivalents, not invoices or quality comparisons.
\begin{center}\scriptsize\setlength{\tabcolsep}{3pt}
\begin{tabularx}{\linewidth}{@{}Xrrrrr@{}}\toprule Scope & Astra & Sonnet 5 & DS Flash & M2.7 & Luna\\\midrule
Coordination and media & 13.85 & 2.77--2.86 & 0.15 & 0.73--0.74 & 0.28\\
Temple geometry & 7.10 & 1.42--1.49 & 0.10 & 0.33--0.34 & 0.15\\
Counts, geometry QA, atlas & 11.20 & 2.24--2.33 & 0.13 & 0.57--0.58 & 0.23\\
Figure layout & 4.43 & 0.89--0.93 & 0.06 & 0.22 & 0.09\\
Total & 36.58 & 7.32--7.61 & 0.45 & 1.85--1.89 & 0.75\\
\bottomrule\end{tabularx}\end{center}
All prices are in USD. Cache-write ranges retain recorded cache reads and follow the preceding tariff comparison. Local rendering, tool fees, subscriptions, taxes and later responses are excluded. No per-model split is inferred.

\clearpage\subsection{Shared Construction Scopes and Allocation Estimates}\label{supp:allocation-scopes}

The eighteen subjects below were constructed in two shared agent contexts. Reference research, reusable construction routines and interleaved visual corrections span several models, so script execution timestamps cannot isolate their language-model costs. We therefore report the deduplicated response totals of each design scope and allocate one ninth of its input, cache and output counts to each member as an explicit estimate. The allocation describes accounting scope, not relative difficulty or isolated generation cost. Construction scopes end at model delivery; subsequent media and publication checks are assigned to coordination. Design coordination, part consolidation, document preparation and viewer development have separate accounting scopes. Local rendering does not itself consume language-model tokens.

\begin{center}\small\begin{tabularx}{\linewidth}{@{}Xrrr@{}}\toprule Scope & Input & Cached input & Output\\\midrule

Monuments and civic buildings & 16\,126\,594 & 15\,740\,032 & 65\,265\\

Landscapes, towers and infrastructure & 14\,043\,037 & 13\,647\,488 & 61\,441\\

Interactive viewer and independent checks & 16\,278\,782 & 15\,672\,832 & 59\,307\\

Coordination, consolidation and publication & 68\,954\,361 & 67\,816\,448 & 166\,692\\

\bottomrule\end{tabularx}\end{center}

\begin{center}\small\begin{tabularx}{\linewidth}{@{}Xrrrrr@{}}\toprule Scope & Astra & Sonnet 5 & DS Flash & M2.7 & Luna\\\midrule

Monuments and civic buildings & 22.87 & 4.57--4.77 & 0.29 & 1.14--1.17 & 0.47\\

Landscapes, towers and infrastructure & 20.68 & 4.14--4.33 & 0.27 & 1.01--1.04 & 0.43\\

Interactive viewer and independent checks & 24.70 & 4.94--5.24 & 0.35 & 1.19--1.24 & 0.51\\

Coordination, consolidation and publication & 87.53 & 17.51--18.07 & 0.95 & 4.61--4.70 & 1.78\\

\bottomrule\end{tabularx}\end{center}

\noindent Monetary entries are counterfactual USD equivalents under the same frozen tariff snapshot as the other tables. Cached input is included within input; these scopes do not imply equal provider performance.

\paragraph*{Monuments and civic buildings.} Temple of Poseidon at Cape Sounion; Palace of Culture and Science, Warsaw; Hassan II Mosque, Casablanca; Biete Ghiorgis, Lalibela; Chhatrapati Shivaji Maharaj Terminus, Mumbai; Taj Mahal, Agra; Casa Rosada, Buenos Aires; Old City Hall, Toronto; Saint Basil's Cathedral, Moscow.

\paragraph*{Landscapes, towers and infrastructure.} Neumayer Station II and Polarstern, Antarctica; Mosi-oa-Tunya / Victoria Falls; Amboseli National Park; Great Wall of China, Mountain Watchtowers; Oriental Pearl Tower, Shanghai; Two International Finance Centre, Hong Kong; Ilulissat Icefjord Centre; Temple of Kukulcan, Chichen Itza; Plan Obus, Algiers — Unbuilt Urban Vision.

\clearpage\subsection{Dedicated Refinement and Presentation Costs}\label{supp:polar-refinement-cost}

The Antarctic diorama combines Neumayer II and Polarstern in one subject. Its resource estimate includes the original allocated construction effort plus a dedicated, response-metered refinement scope. The table below separates that refinement from film assembly, gallery work and publication coordination. These latter scopes are not assigned to the station model. Local CAD rendering and local neural speech synthesis do not consume the language-model tokens reported here.

\begin{center}\small\begin{tabularx}{\linewidth}{@{}Xrrr@{}}\toprule Scope & Input & Cached input & Output\\\midrule

Antarctic diorama refinement & 8\,651\,708 & 8\,393\,600 & 35\,194\\

Film assembly and narration & 16\,921\,393 & 16\,541\,568 & 47\,420\\

Interactive gallery update & 7\,051\,267 & 6\,737\,920 & 23\,596\\

Coordination and publication & 15\,496\,353 & 15\,158\,912 & 39\,089\\

\bottomrule\end{tabularx}\end{center}

\begin{center}\small\begin{tabularx}{\linewidth}{@{}Xrrrrr@{}}\toprule Scope & Astra & Sonnet 5 & DS Flash & M2.7 & Luna\\\midrule

Antarctic diorama refinement & 12.73 & 2.55--2.68 & 0.17 & 0.62--0.64 & 0.26\\

Film assembly and narration & 22.71 & 4.54--4.73 & 0.27 & 1.16--1.19 & 0.46\\

Interactive gallery update & 11.05 & 2.21--2.37 & 0.16 & 0.53--0.55 & 0.23\\

Coordination and publication & 20.49 & 4.10--4.27 & 0.24 & 1.06--1.08 & 0.42\\

\bottomrule\end{tabularx}\end{center}

All price columns are hypothetical USD equivalents under the same fixed tariffs and cache conventions used throughout this supplement. They are neither invoices nor evidence of equal quality across providers. Cached input is a subset of input; reasoning is included in output. Each response is counted once within the recorded scope.

\noindent\textbf{Model total.} The combined Neumayer II and Polarstern estimate is 10.254 million tokens. It remains an estimate because its original shared-context allocation cannot be isolated retrospectively. This value, rather than the refinement subtotal alone, appears in the collection-wide model table.

\clearpage\subsection{Bonn Standalone Construction Scopes}\label{supp:bonn-costs}

The enlarged university, Langer Eugen and Post Tower were developed in separate agent contexts. The table reports their dedicated reference research, construction, geometric checks and visual iterations. The standalone models and the compact skyline components have distinct geometry and accounting scopes. No original skyline cost is added again to the standalone totals. Publication and packaging are separate completed-response scopes at the reporting cutoff.

\begin{center}\small\begin{tabularx}{\linewidth}{@{}Xrrr@{}}\toprule Scope & Input & Cached input & Output\\\midrule

Bonn · Langer Eugen & 3\,846\,798 & 3\,720\,064 & 25\,401\\

Bonn · Post Tower & 12\,007\,832 & 11\,774\,848 & 51\,446\\

Bonn · University \& Hofgarten & 7\,950\,386 & 7\,737\,088 & 42\,830\\

Coordination, media and publication & 8\,454\,274 & 8\,123\,136 & 29\,847\\

Document and source-package checks & 3\,632\,490 & 3\,501\,184 & 14\,157\\

Gallery preparation & 4\,100\,467 & 3\,985\,152 & 23\,359\\

\bottomrule\end{tabularx}\end{center}

\begin{center}\small\begin{tabularx}{\linewidth}{@{}Xrrrrr@{}}\toprule Scope & Astra & Sonnet 5 & DS Flash & M2.7 & Luna\\\midrule

Bonn · Langer Eugen & 6.26 & 1.25--1.31 & 0.09 & 0.29--0.30 & 0.13\\

Bonn · Post Tower & 16.68 & 3.34--3.45 & 0.20 & 0.84--0.86 & 0.34\\

Bonn · University \& Hofgarten & 12.01 & 2.40--2.51 & 0.16 & 0.58--0.60 & 0.25\\

Coordination, media and publication & 12.93 & 2.59--2.75 & 0.18 & 0.62--0.65 & 0.26\\

Document and source-package checks & 5.52 & 1.10--1.17 & 0.08 & 0.27--0.28 & 0.11\\

Gallery preparation & 6.31 & 1.26--1.32 & 0.09 & 0.30--0.31 & 0.13\\

\bottomrule\end{tabularx}\end{center}

Monetary columns give hypothetical USD equivalents under the same fixed tariff snapshot used throughout the supplement; they are not invoices or comparisons of provider quality. Cached input is included in input and reasoning in output. Local CAD rendering consumes compute time but no language-model tokens. The larger models have no BAS component measurements; retained skyline scores refer to the compact components specified in Section~\ref{supp:corpus-bas}.

\clearpage\subsection{Targeted Construction and Refinement Scopes}\label{supp:targeted-refinements}

The two enlarged standalone landmarks were constructed in one shared agent context. A second context handled Victoria Falls and the Amboseli elephant assemblies; a third handled the TUHH entrance detail, Haramain rolling stock and the KAUST Beacon. Source research, native construction, checks and visual iterations are included. Per-model entries in the collection table are equal allocations within each of these groups and are explicitly estimates. Earlier construction outside these scopes is excluded. Poseidon's standing-column inventory and geometry correction, ancillary editorial work and publication coordination share a separate scope that is not allocated to individual subjects.

\begin{center}\small\begin{tabularx}{\linewidth}{@{}Xrrr@{}}\toprule Scope & Input & Cached input & Output\\\midrule

Minster and Bayer Cross & 12\,698\,070 & 12\,448\,640 & 57\,276\\

Falls and Amboseli & 22\,404\,508 & 22\,122\,624 & 73\,178\\

TUHH, Haramain and Beacon & 8\,741\,378 & 8\,617\,856 & 27\,640\\

Poseidon, coordination and publication & 27\,530\,546 & 27\,097\,216 & 77\,402\\

Additional web preparation & 15\,268\,981 & 14\,993\,664 & 35\,840\\

\bottomrule\end{tabularx}\end{center}

\begin{center}\small\begin{tabularx}{\linewidth}{@{}Xrrrrr@{}}\toprule Scope & Astra & Sonnet 5 & DS Flash & M2.7 & Luna\\\midrule

Minster and Bayer Cross & 17.81 & 3.56--3.69 & 0.22 & 0.89--0.91 & 0.37\\

Falls and Amboseli & 28.60 & 5.72--5.86 & 0.31 & 1.50--1.52 & 0.59\\

TUHH, Haramain and Beacon & 11.24 & 2.25--2.31 & 0.12 & 0.59--0.60 & 0.23\\

Poseidon, coordination and publication & 35.30 & 7.06--7.28 & 0.39 & 1.85--1.88 & 0.72\\

Additional web preparation & 19.54 & 3.91--4.05 & 0.22 & 1.03--1.05 & 0.40\\

\bottomrule\end{tabularx}\end{center}

USD entries are hypothetical equivalents under the fixed tariff snapshot. Cached input is included in input and reasoning in output. Equal allocations describe accounting scopes rather than comparable model difficulty. Local CAD rendering uses compute time but no language-model tokens.

\clearpage
\begingroup\raggedbottom\clearpage
\section{Implemented Construction Techniques}\label{sec:technique-register}
\begingroup\setlength{\parindent}{0pt}\setlength{\parskip}{0.5em}
The authors extracted and organized 19 construction techniques that connect architectural features to part choices and assembly constraints. Each entry combines a principle, applications, a connection rule, candidate parts, and an implemented example from the model collection. The structured catalogue consolidates the construction knowledge used during design.

The original vector diagrams explain the principles schematically. The accompanying examples identify actual mating parts, connection axes, repeated assemblies, or calculated flexible profiles. Candidate parts describe the broader technique vocabulary; the example states which parts were used. CAD geometry establishes these construction choices, while material behavior and load capacity require separate assessment.

\textbf{Units.} One stud pitch equals 20 LDraw units (LDU), one plate height 8 LDU, and one brick height 24 LDU.
\endgroup
\par\medskip
\noindent Plate 1: Techniques 01, 02\par\smallskip
\begingroup\setlength{\parindent}{0pt}\setlength{\parskip}{0.3em}
\noindent\begin{minipage}{\linewidth}
{\large\mdseries 01. Half-Stud Offsets}\par
\smallskip
\begin{minipage}[t]{0.48\linewidth}\vspace{0pt}
\includegraphics[width=\linewidth]{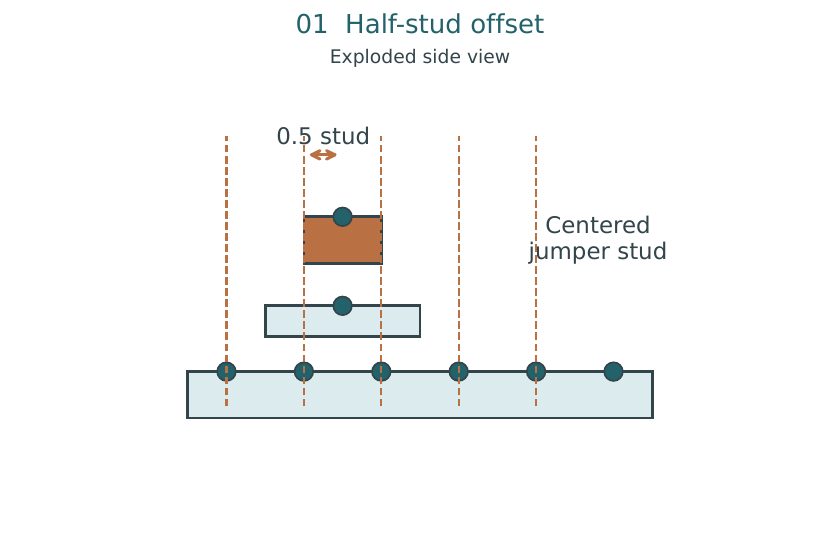}
\end{minipage}\hfill
\begin{minipage}[t]{0.49\linewidth}\vspace{0pt}\fontsize{9.2}{11.1}\selectfont\raggedright
\textbf{Principle.} A centred jumper stud shifts a connection axis by half a grid spacing.\par
\textbf{Applications.} Window axes, pilaster strips and small projections between regular stud lines.\par
\textbf{Connection rule.} A single-stud connection does not lock rotation; subsequent connections must accommodate the same offset.\par
\textbf{Candidate parts.} 15573, 87580, 34103, 65509, 3794\par
\end{minipage}\par\smallskip
{\fontsize{9.2}{11.1}\selectfont\raggedright\textbf{Model application: Walhalla · Interior Study.} Each of 24 jumpers 3794b carries a centred round plate 6141 and round tile 98138; all three axes coincide in x/z.\par
\textbf{Limitation.} The head sits on the central stud, offset by 10 LDU from the end-stud axes of the 1×2 grid.\par}
\end{minipage}\par
\vspace{0.45em}\noindent{\color{linecolor}\rule{\linewidth}{0.4pt}}\par\vspace{0.45em}
\noindent\begin{minipage}{\linewidth}
{\large\mdseries 02. Centring Odd Widths on Even Widths}\par
\smallskip
\begin{minipage}[t]{0.48\linewidth}\vspace{0pt}
\includegraphics[width=\linewidth]{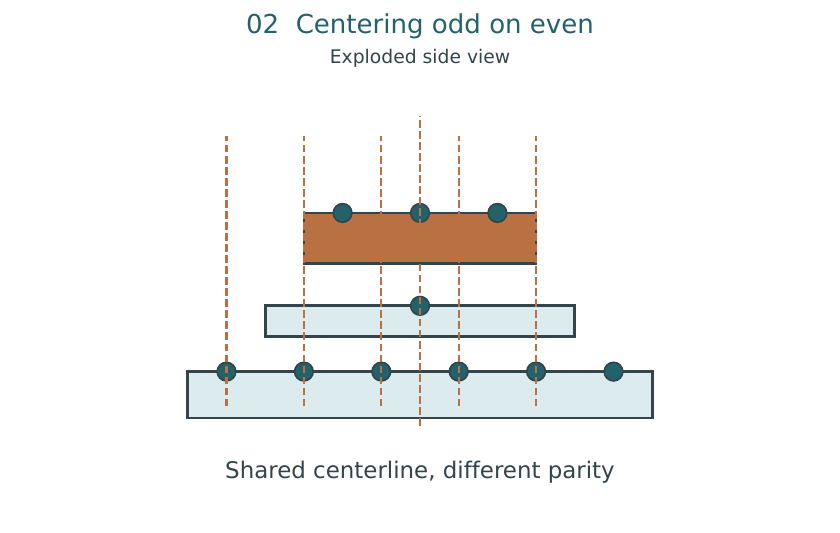}
\end{minipage}\hfill
\begin{minipage}[t]{0.49\linewidth}\vspace{0pt}\fontsize{9.2}{11.1}\selectfont\raggedright
\textbf{Principle.} A half-grid connection aligns the centre axes of odd and even stud widths.\par
\textbf{Applications.} Central windows, portals, spires and symmetric facade details.\par
\textbf{Connection rule.} Check centring along both axes; identical outer widths do not necessarily imply identical connection centres.\par
\textbf{Candidate parts.} 15573, 87580, 3794\par
\end{minipage}\par\smallskip
{\fontsize{9.2}{11.1}\selectfont\raggedright\textbf{Model application: Walhalla · Interior Study.} Twenty-four one-stud-wide heads are centred on two-stud-long jumper shoulders.\par
\textbf{Limitation.} This explicit 2-to-1 alignment demonstrates the parity principle; it does not imply additional architectural detail.\par}
\end{minipage}\par
\endgroup
\clearpage
\noindent Plate 2: Techniques 03, 04\par\smallskip
\begingroup\setlength{\parindent}{0pt}\setlength{\parskip}{0.3em}
\noindent\begin{minipage}{\linewidth}
{\large\mdseries 03. The Headlight Brick}\par
\smallskip
\begin{minipage}[t]{0.48\linewidth}\vspace{0pt}
\includegraphics[width=\linewidth]{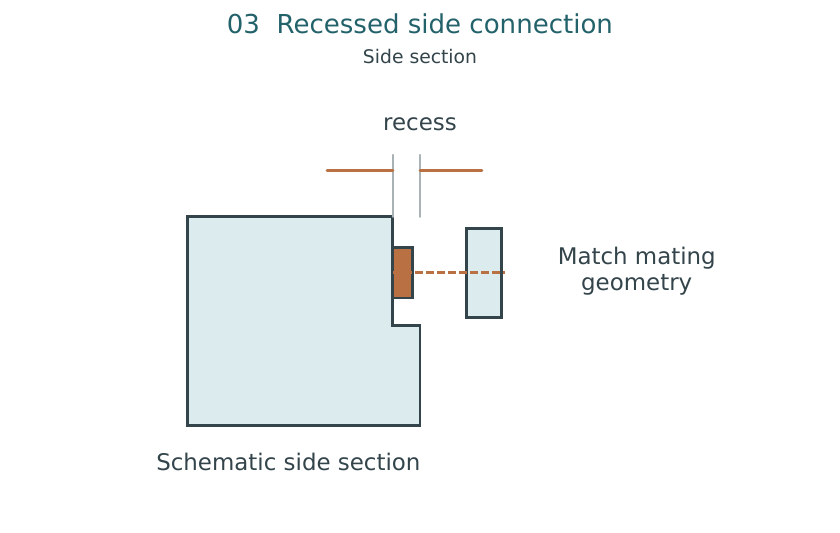}
\end{minipage}\hfill
\begin{minipage}[t]{0.49\linewidth}\vspace{0pt}\fontsize{9.2}{11.1}\selectfont\raggedright
\textbf{Principle.} A headlight brick combines a side connection with geometry recessed relative to the full stud grid.\par
\textbf{Applications.} Small cornices, brackets, lettering and window symbols.\par
\textbf{Connection rule.} Do not interchange 4070 and the ordinary side-stud brick 87087 without checking their geometry.\par
\textbf{Candidate parts.} 4070, 4081\par
\end{minipage}\par\smallskip
{\fontsize{9.2}{11.1}\selectfont\raggedright\textbf{Model application: Bonn skyline, university component (model 88).} Fourteen headlight bricks 4070 carry side-mounted 1×1 tiles 3070b; each pair has the documented offset (0,+10,-14) LDU.\par
\textbf{Limitation.} Side-mounted window symbols use the actual recessed headlight geometry; they are not open glazing.\par}
\end{minipage}\par
\vspace{0.45em}\noindent{\color{linecolor}\rule{\linewidth}{0.4pt}}\par\vspace{0.45em}
\noindent\begin{minipage}{\linewidth}
{\large\mdseries 04. The Single Stud as a Pivot}\par
\smallskip
\begin{minipage}[t]{0.48\linewidth}\vspace{0pt}
\includegraphics[width=\linewidth]{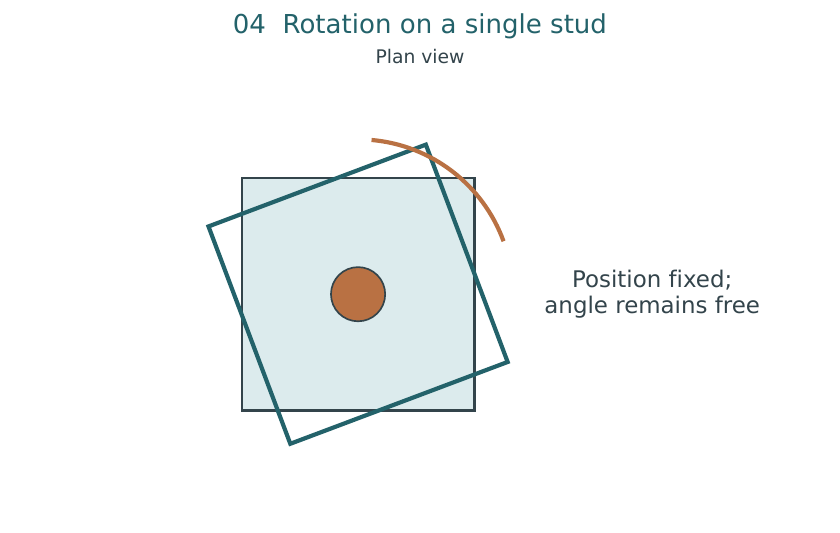}
\end{minipage}\hfill
\begin{minipage}[t]{0.49\linewidth}\vspace{0pt}\fontsize{9.2}{11.1}\selectfont\raggedright
\textbf{Principle.} A single cylindrical connection fixes position while permitting rotation about its axis.\par
\textbf{Applications.} Rotated houses, free paving patterns, roof structures and oblique campus wings.\par
\textbf{Connection rule.} Check swing clearance separately from angle retention; stud friction does not guarantee permanent orientation.\par
\textbf{Candidate parts.} 15573, 87580, 4073, 6141, 98138\par
\end{minipage}\par\smallskip
{\fontsize{9.2}{11.1}\selectfont\raggedright\textbf{Model application: Nennig · Lion Mosaic.} Three hundred and fifty-two square 3070b tiles rotate about the single studs of aligned 6141 round plates; their heights differ by 8 LDU.\par
\textbf{Limitation.} Stored tile angles are construction poses; friction and sustained angle retention have not been physically tested.\par}
\end{minipage}\par
\endgroup
\clearpage
\noindent Plate 3: Techniques 05, 06\par\smallskip
\begingroup\setlength{\parindent}{0pt}\setlength{\parskip}{0.3em}
\noindent\begin{minipage}{\linewidth}
{\large\mdseries 05. Pythagorean Grid Geometry}\par
\smallskip
\begin{minipage}[t]{0.48\linewidth}\vspace{0pt}
\includegraphics[width=\linewidth]{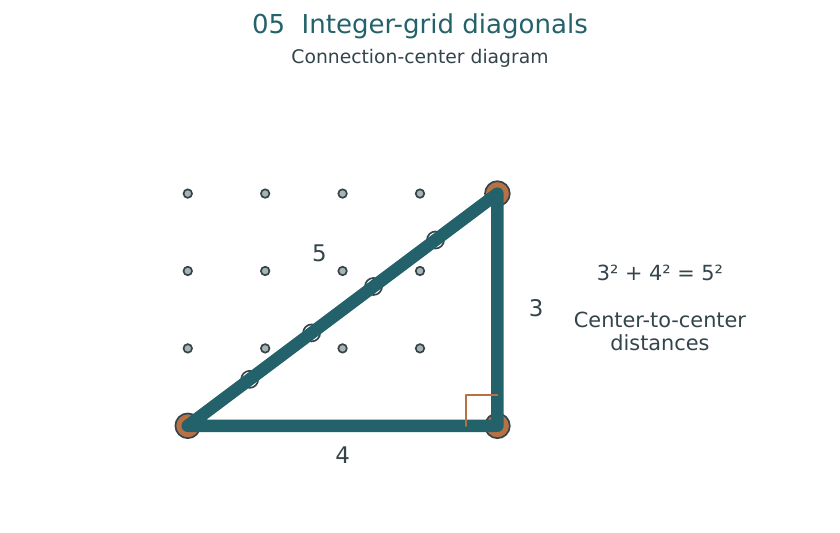}
\end{minipage}\hfill
\begin{minipage}[t]{0.49\linewidth}\vspace{0pt}\fontsize{9.2}{11.1}\selectfont\raggedright
\textbf{Principle.} Integer right triangles provide exact diagonal connection distances.\par
\textbf{Applications.} Diagonals, oblique wings and triangulated frameworks.\par
\textbf{Connection rule.} Calculate between connection centres; overall part length differs from hole or stud spacing.\par
\textbf{Candidate parts.} 2429, 2430, 3679, 3680\par
\end{minipage}\par\smallskip
{\fontsize{9.2}{11.1}\selectfont\raggedright\textbf{Model application: Tokyo Tower.} The lower legs contain explicit 3--4--5 triangles: a 60-LDU longitudinal offset, an 80-LDU transverse distance and a 100-LDU hole-centre diagonal.\par
\textbf{Limitation.} The hole-grid principle and standard rigid beams are documented; spatial adapters and load capacity remain unverified.\par}
\end{minipage}\par
\vspace{0.45em}\noindent{\color{linecolor}\rule{\linewidth}{0.4pt}}\par\vspace{0.45em}
\noindent\begin{minipage}{\linewidth}
{\large\mdseries 06. Hinges and Angle Control}\par
\smallskip
\begin{minipage}[t]{0.48\linewidth}\vspace{0pt}
\includegraphics[width=\linewidth]{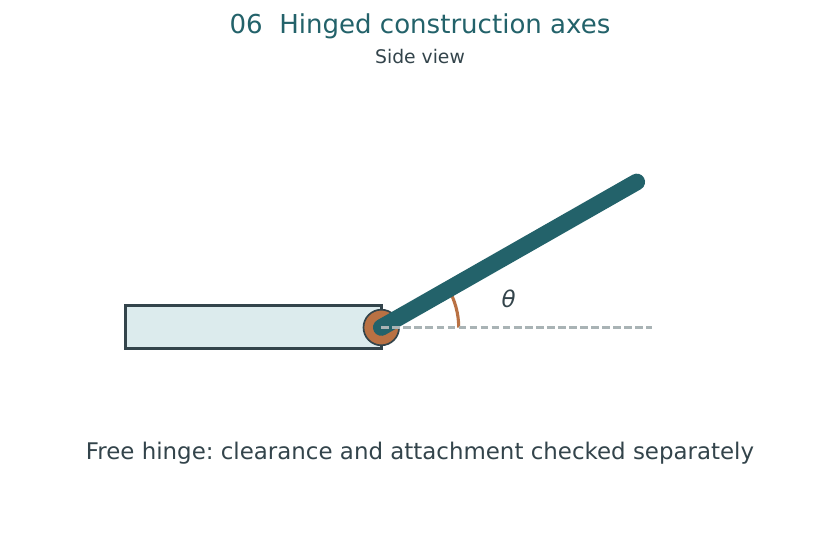}
\end{minipage}\hfill
\begin{minipage}[t]{0.49\linewidth}\vspace{0pt}\fontsize{9.2}{11.1}\selectfont\raggedright
\textbf{Principle.} Joints change the construction axis; indexed and freely rotating hinges impose different angle constraints.\par
\textbf{Applications.} Roof panels, spires, folded surfaces and flexible end supports.\par
\textbf{Connection rule.} Use indexed joints only at their permitted positions; friction and finger hinges may require additional locking.\par
\textbf{Candidate parts.} 44301, 44302, 2429, 2430, 3937, 3938, 4085\par
\end{minipage}\par\smallskip
{\fontsize{9.2}{11.1}\selectfont\raggedright\textbf{Model application: Zentrum Paul Klee · Flexible Roofs.} Seventy-eight standard 3937/3938 hinge pairs have coincident rotation centres and orient 78 clips 15712 along the calculated roof-end tangents.\par
\textbf{Limitation.} The implemented principle is a freely posed hinge. No 22.5-degree click grid or load-bearing detent is claimed.\par}
\end{minipage}\par
\endgroup
\clearpage
\noindent Plate 4: Techniques 07, 08\par\smallskip
\begingroup\setlength{\parindent}{0pt}\setlength{\parskip}{0.3em}
\noindent\begin{minipage}{\linewidth}
{\large\mdseries 07. Turntables as Defined-Axis Joints}\par
\smallskip
\begin{minipage}[t]{0.48\linewidth}\vspace{0pt}
\includegraphics[width=\linewidth]{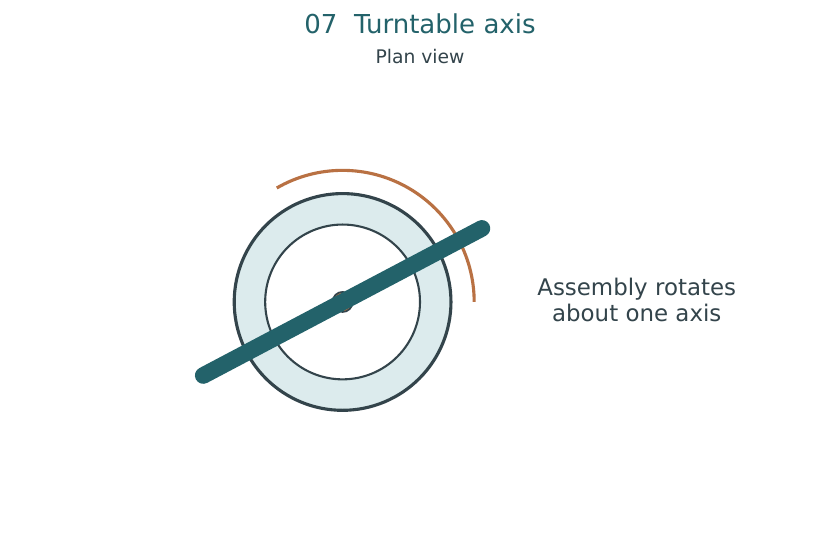}
\end{minipage}\hfill
\begin{minipage}[t]{0.49\linewidth}\vspace{0pt}\fontsize{9.2}{11.1}\selectfont\raggedright
\textbf{Principle.} A rotary part connects larger assemblies about a defined axis.\par
\textbf{Applications.} Rotated houses, theatre sectors and differing building orientations.\par
\textbf{Connection rule.} Check the pivot location, mating part and stack height; free rotation is not an angle lock.\par
\textbf{Candidate parts.} 3679, 3680, 60474, 61485\par
\end{minipage}\par\smallskip
{\fontsize{9.2}{11.1}\selectfont\raggedright\textbf{Model application: Historical Palmyra.} Nine coaxial 3680/3679 turntable pairs support radially rotated seating wedges. Top components and support plates share the sector angle, up to right-angle rotations in their local stud grids.\par
\textbf{Limitation.} Actual turntable axes and assembly orientations are documented; load transfer and friction have not been measured.\par}
\end{minipage}\par
\vspace{0.45em}\noindent{\color{linecolor}\rule{\linewidth}{0.4pt}}\par\vspace{0.45em}
\noindent\begin{minipage}{\linewidth}
{\large\mdseries 08. Side-Stud Connections}\par
\smallskip
\begin{minipage}[t]{0.48\linewidth}\vspace{0pt}
\includegraphics[width=\linewidth]{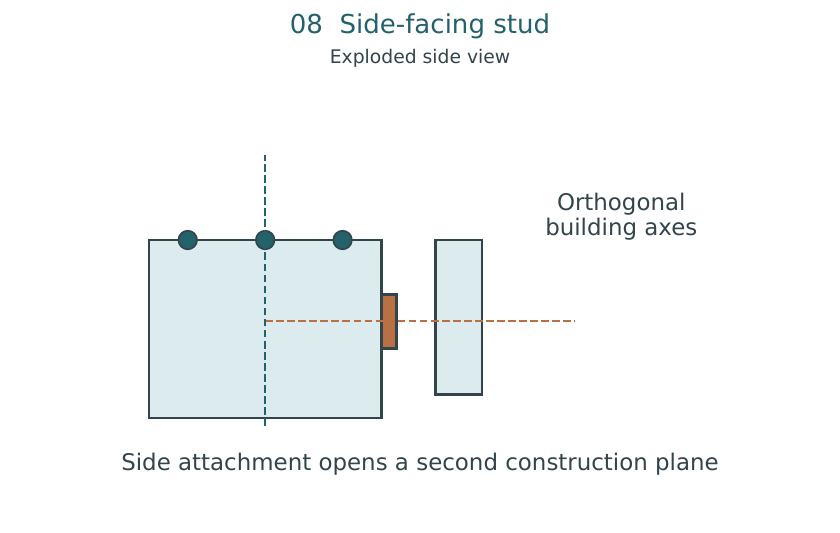}
\end{minipage}\hfill
\begin{minipage}[t]{0.49\linewidth}\vspace{0pt}\fontsize{9.2}{11.1}\selectfont\raggedright
\textbf{Principle.} A side stud supports a second construction plane at a right angle.\par
\textbf{Applications.} Applied reliefs, bay-window lattices, smooth wall surfaces and facade panels.\par
\textbf{Connection rule.} Check part type and side-stud height; distinguish flush surfaces from headlight offsets.\par
\textbf{Candidate parts.} 87087, 4733, 47905, 87580, 99206\par
\end{minipage}\par\smallskip
{\fontsize{9.2}{11.1}\selectfont\raggedright\textbf{Model application: Jeddah Skyline.} Forty-four side-stud bricks 87087 support 22 Roshan boxes made from 3004 pieces rotated by 90 degrees; 22 grille tiles 2412b form their fronts.\par
\textbf{Limitation.} The bays have actual side connections and volume; an exact reconstruction of a historical Roshan is not claimed.\par}
\end{minipage}\par
\endgroup
\clearpage
\noindent Plate 5: Techniques 09, 10\par\smallskip
\begingroup\setlength{\parindent}{0pt}\setlength{\parskip}{0.3em}
\noindent\begin{minipage}{\linewidth}
{\large\mdseries 09. Curved Walls as Hinged Polygons}\par
\smallskip
\begin{minipage}[t]{0.48\linewidth}\vspace{0pt}
\includegraphics[width=\linewidth]{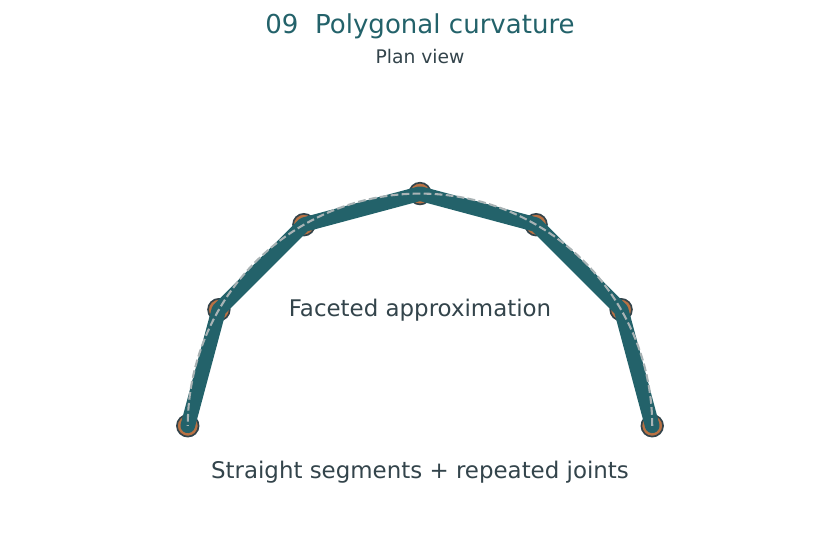}
\end{minipage}\hfill
\begin{minipage}[t]{0.49\linewidth}\vspace{0pt}\fontsize{9.2}{11.1}\selectfont\raggedright
\textbf{Principle.} Straight segments joined by repeated hinges form a closed or open polygonal curve.\par
\textbf{Applications.} Rotundas, drums, apses and polygonal castles.\par
\textbf{Connection rule.} Account for angles, actual hinge centres and closure error; angle alone does not determine radius.\par
\textbf{Candidate parts.} 2429, 2430, 44301, 44302, 3937, 3938, turntables\par
\end{minipage}\par\smallskip
{\fontsize{9.2}{11.1}\selectfont\raggedright\textbf{Model application: Castel del Monte.} Eight equal sides connect through eight 2429/2430 pairs at coincident corners, each turning 45 degrees; the stored polygon closure error is 0 LDU.\par
\textbf{Limitation.} The geometrically closed hinge ring is documented; small gaps and untested physical tolerances remain.\par}
\end{minipage}\par
\vspace{0.45em}\noindent{\color{linecolor}\rule{\linewidth}{0.4pt}}\par\vspace{0.45em}
\noindent\begin{minipage}{\linewidth}
{\large\mdseries 10. Bars as Struts}\par
\smallskip
\begin{minipage}[t]{0.48\linewidth}\vspace{0pt}
\includegraphics[width=\linewidth]{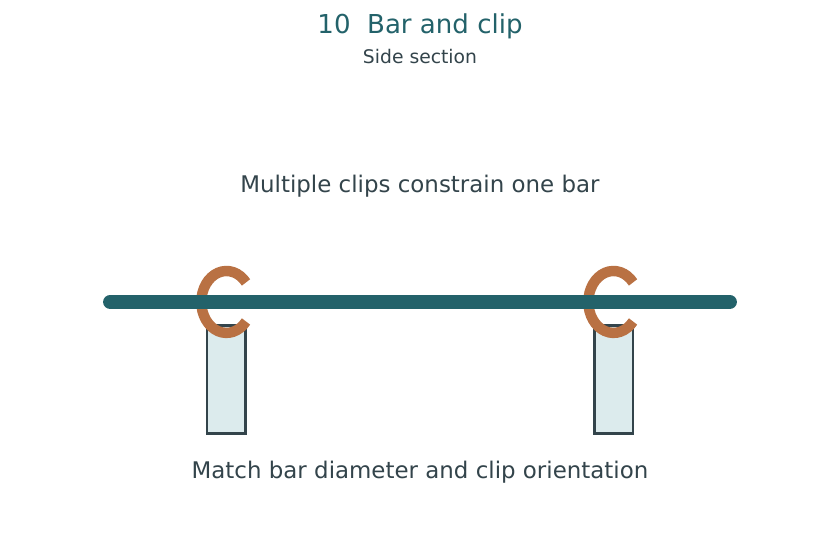}
\end{minipage}\hfill
\begin{minipage}[t]{0.49\linewidth}\vspace{0pt}\fontsize{9.2}{11.1}\selectfont\raggedright
\textbf{Principle.} A bar can be held by compatible clips at multiple positions along its length.\par
\textbf{Applications.} Railings, slender bracing, canopies and large window mullions.\par
\textbf{Connection rule.} Bars and flexible hoses have different diameters; check long compression members and clip orientations separately.\par
\textbf{Candidate parts.} 87994, 30374, 63965, 4085, 61252, 48729, 11090, 85861\par
\end{minipage}\par\smallskip
{\fontsize{9.2}{11.1}\selectfont\raggedright\textbf{Model application: Leverkusen Skyline.} Eight standard bars 87994 and 16 end clips 11090 form the diagonal Rhine-bridge struts; six transverse bars 30374 provide clip axes.\par
\textbf{Limitation.} Clip and bar poses are modelled; insertion depth and load transfer have not been established by a physical test.\par}
\end{minipage}\par
\endgroup
\clearpage
\noindent Plate 6: Techniques 11, 12\par\smallskip
\begingroup\setlength{\parindent}{0pt}\setlength{\parskip}{0.3em}
\noindent\begin{minipage}{\linewidth}
{\large\mdseries 11. Elastica Profiles}\par
\smallskip
\begin{minipage}[t]{0.48\linewidth}\vspace{0pt}
\includegraphics[width=\linewidth]{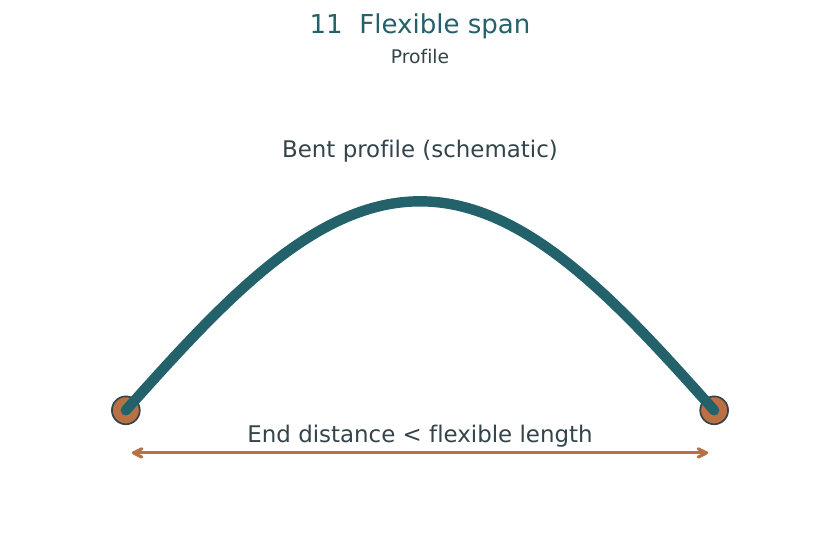}
\end{minipage}\hfill
\begin{minipage}[t]{0.49\linewidth}\vspace{0pt}\fontsize{9.2}{11.1}\selectfont\raggedright
\textbf{Principle.} An ideal elastic rod with shortened end separation forms an equilibrium curve rather than an arbitrary circular arc.\par
\textbf{Applications.} Roof ribs, greenhouse arches and continuous canopies.\par
\textbf{Connection rule.} Specify length, boundary conditions and material model; a shape equation is not a measurement of clamping force or creep resistance.\par
\textbf{Candidate parts.} 32580, 32199, 32200, 32201, 32202, 32235, 75c-series\par
\end{minipage}\par\smallskip
{\fontsize{9.2}{11.1}\selectfont\raggedright\textbf{Model application: Zentrum Paul Klee · Flexible Roofs.} Three elastica profiles explicitly calculated with elliptic integrals are each instantiated 13 times as 480-LDU-long 75c24 hoses.\par
\textbf{Limitation.} This establishes the geometric shape law and length preservation, not material-dependent forces, clamping capacity or creep behaviour.\par}
\end{minipage}\par
\vspace{0.45em}\noindent{\color{linecolor}\rule{\linewidth}{0.4pt}}\par\vspace{0.45em}
\noindent\begin{minipage}{\linewidth}
{\large\mdseries 12. Clamped and Hinged End Conditions}\par
\smallskip
\begin{minipage}[t]{0.48\linewidth}\vspace{0pt}
\includegraphics[width=\linewidth]{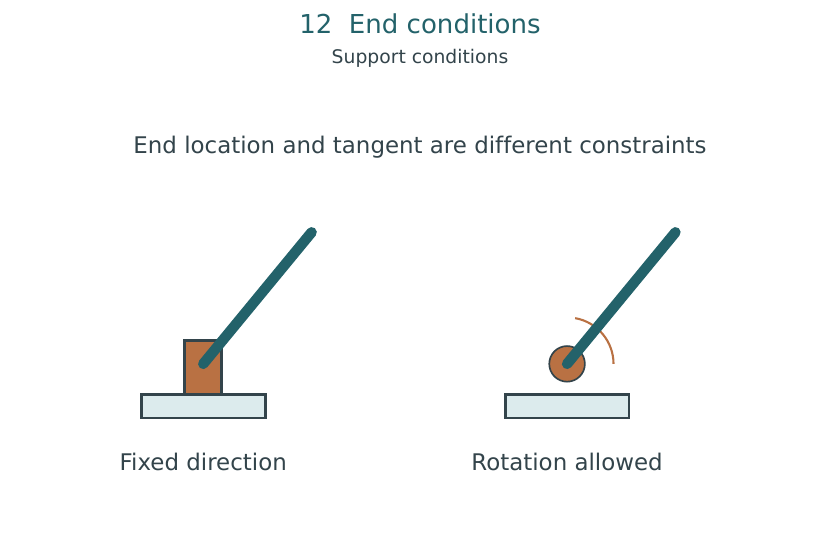}
\end{minipage}\hfill
\begin{minipage}[t]{0.49\linewidth}\vspace{0pt}\fontsize{9.2}{11.1}\selectfont\raggedright
\textbf{Principle.} End supports constrain position and either fix direction or permit rotation.\par
\textbf{Applications.} Flexible ribs with selected end tangents and controlled connections to supports.\par
\textbf{Connection rule.} Model the clamp, hinge axis and rod end together; a rotated CAD clip does not guarantee a freely rotating physical support.\par
\textbf{Candidate parts.} 4085, 11090, 85861, 3680, 6628, hinge-plus-clip\par
\end{minipage}\par\smallskip
{\fontsize{9.2}{11.1}\selectfont\raggedright\textbf{Model application: Zentrum Paul Klee · Flexible Roofs.} The end clips of 39 hoses are rotated on 78 actual hinge pairs to match the stored end tangents; clip pose and hinge centre are modelled together.\par
\textbf{Limitation.} The implementation provides articulated end alignment in CAD. Ideal free rotation under actual hose forces is not established.\par}
\end{minipage}\par
\endgroup
\clearpage
\noindent Plate 7: Techniques 13, 14\par\smallskip
\begingroup\setlength{\parindent}{0pt}\setlength{\parskip}{0.3em}
\noindent\begin{minipage}{\linewidth}
{\large\mdseries 13. Continuous Curvature}\par
\smallskip
\begin{minipage}[t]{0.48\linewidth}\vspace{0pt}
\includegraphics[width=\linewidth]{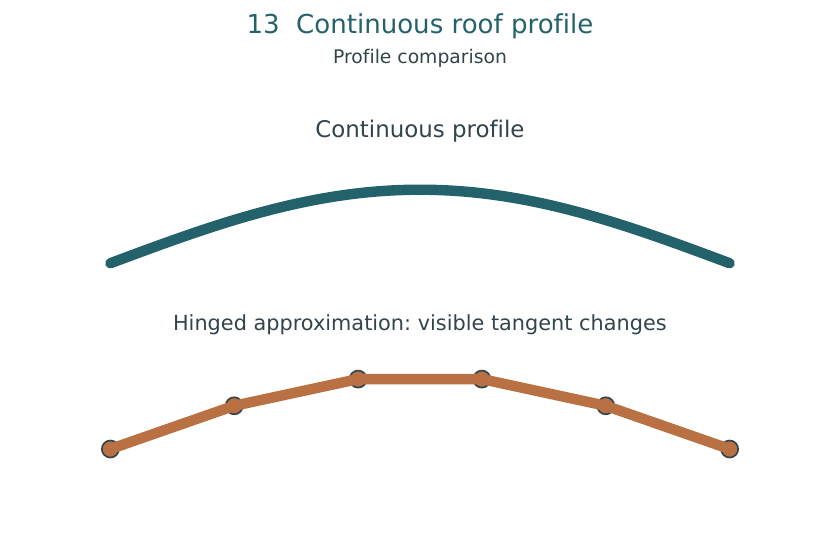}
\end{minipage}\hfill
\begin{minipage}[t]{0.49\linewidth}\vspace{0pt}\fontsize{9.2}{11.1}\selectfont\raggedright
\textbf{Principle.} A continuous flexible profile avoids the visible direction jumps of a coarse hinge chain.\par
\textbf{Applications.} Shell abstractions, Art Nouveau and Streamline contours.\par
\textbf{Connection rule.} Check continuity at segment boundaries and supports; tiled coverings can reintroduce edges.\par
\textbf{Candidate parts.} 75c-series, 32199..32235, 78c-series\par
\end{minipage}\par\smallskip
{\fontsize{9.2}{11.1}\selectfont\raggedright\textbf{Model application: Zentrum Paul Klee · Flexible Roofs.} Each of the 39 roof ribs is one continuously evaluated hose profile with 4001 elastica samples and short tangential clip-end segments.\par
\textbf{Limitation.} The evidence establishes continuous profile design rather than a coarse angle chain. It does not establish material equilibrium or continuity in other multi-segment roofs.\par}
\end{minipage}\par
\vspace{0.45em}\noindent{\color{linecolor}\rule{\linewidth}{0.4pt}}\par\vspace{0.45em}
\noindent\begin{minipage}{\linewidth}
{\large\mdseries 14. Rustication and Textured Masonry}\par
\smallskip
\begin{minipage}[t]{0.48\linewidth}\vspace{0pt}
\includegraphics[width=\linewidth]{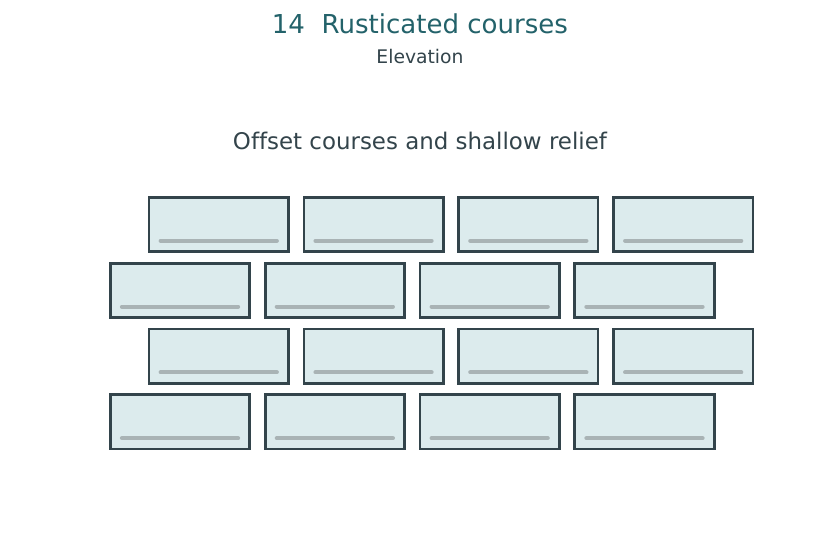}
\end{minipage}\hfill
\begin{minipage}[t]{0.49\linewidth}\vspace{0pt}\fontsize{9.2}{11.1}\selectfont\raggedright
\textbf{Principle.} Textured pieces create visible ashlar divisions below the coarse construction grid.\par
\textbf{Applications.} Plinths, terraces, bastions and stone facades.\par
\textbf{Connection rule.} Choose texture scale, bond and viewing distance; moulded ornament does not reproduce an archaeologically correct masonry bond.\par
\textbf{Candidate parts.} 98283, 6005, 3659, 30136, 15533\par
\end{minipage}\par\smallskip
{\fontsize{9.2}{11.1}\selectfont\raggedright\textbf{Model application: Pergamon · Acropolis.} A total of 1426 standard textured bricks 98283 form terrain terraces; the generator orients boundary pieces towards the visible terrace edge.\par
\textbf{Limitation.} The moulded ashlar texture is actually used; its pattern does not reconstruct a surveyed ancient masonry bond.\par}
\end{minipage}\par
\endgroup
\clearpage
\noindent Plate 8: Techniques 15, 16\par\smallskip
\begingroup\setlength{\parindent}{0pt}\setlength{\parskip}{0.3em}
\noindent\begin{minipage}{\linewidth}
{\large\mdseries 15. Dentils and Corbel Friezes}\par
\smallskip
\begin{minipage}[t]{0.48\linewidth}\vspace{0pt}
\includegraphics[width=\linewidth]{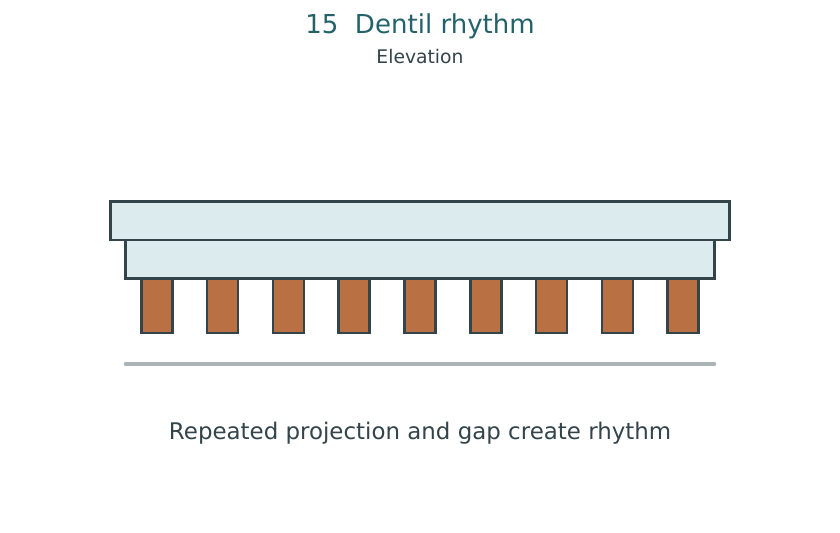}
\end{minipage}\hfill
\begin{minipage}[t]{0.49\linewidth}\vspace{0pt}\fontsize{9.2}{11.1}\selectfont\raggedright
\textbf{Principle.} Regularly repeated small projections create a cornice rhythm.\par
\textbf{Applications.} Classical eaves, corbel rows and characteristic shadow edges.\par
\textbf{Connection rule.} Check body width, pitch and attachment together; finer spacing must not cause part intersections.\par
\textbf{Candidate parts.} 4070, 99781, 3070b, 85861\par
\end{minipage}\par\smallskip
{\fontsize{9.2}{11.1}\selectfont\raggedright\textbf{Model application: Temple of Bacchus · Baalbek.} Ninety-four individual 3024 plates form the spaced dentils of the outer entablatures. They belong to three explicit cornice/dentil construction steps and lie at a common height.\par
\textbf{Limitation.} The repeated plate projections approximate the dentil rhythm; their simplified profiles do not reproduce carved ornament.\par}
\end{minipage}\par
\vspace{0.45em}\noindent{\color{linecolor}\rule{\linewidth}{0.4pt}}\par\vspace{0.45em}
\noindent\begin{minipage}{\linewidth}
{\large\mdseries 16. Mullions and Tracery}\par
\smallskip
\begin{minipage}[t]{0.48\linewidth}\vspace{0pt}
\includegraphics[width=\linewidth]{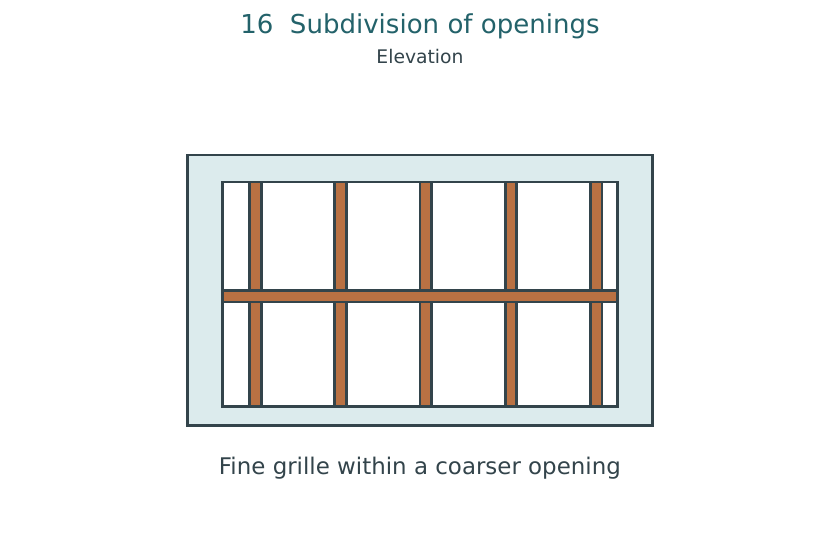}
\end{minipage}\hfill
\begin{minipage}[t]{0.49\linewidth}\vspace{0pt}\fontsize{9.2}{11.1}\selectfont\raggedright
\textbf{Principle.} Grilles, ladders, bars or repurposed shaped pieces subdivide an opening more finely than its outer grid.\par
\textbf{Applications.} Church windows, train sheds, rose windows and transparent facades.\par
\textbf{Connection rule.} Preserve open area and legible subdivision; identify how the insert is attached.\par
\textbf{Candidate parts.} 2412, 4175, 30055, 4085, 87994, 60583\par
\end{minipage}\par\smallskip
{\fontsize{9.2}{11.1}\selectfont\raggedright\textbf{Model application: Jeddah Skyline.} Twenty-two grille tiles 2412b subdivide the Roshan bays more finely than the outer stud grid. They occupy vertical front poses on 22 rotated 3004 bay bodies.\par
\textbf{Limitation.} A concrete lattice structure is attached to the bays; neither Gothic tracery nor transparent sightlines are claimed.\par}
\end{minipage}\par
\endgroup
\clearpage
\noindent Plate 9: Techniques 17, 18\par\smallskip
\begingroup\setlength{\parindent}{0pt}\setlength{\parskip}{0.3em}
\noindent\begin{minipage}{\linewidth}
{\large\mdseries 17. Microscale Column Orders}\par
\smallskip
\begin{minipage}[t]{0.48\linewidth}\vspace{0pt}
\includegraphics[width=\linewidth]{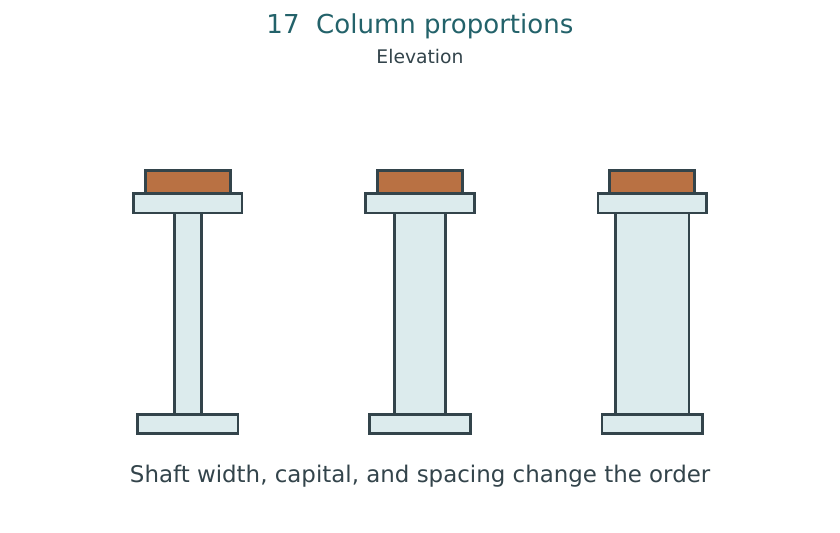}
\end{minipage}\hfill
\begin{minipage}[t]{0.49\linewidth}\vspace{0pt}\fontsize{9.2}{11.1}\selectfont\raggedright
\textbf{Principle.} Different round pieces and bars change a colonnade's slenderness and rhythm.\par
\textbf{Applications.} Porticoes, cloisters, galleries and small temple orders.\par
\textbf{Connection rule.} Compose base, shaft and capital consistently at scale; a thin shaft alone does not define a historical order.\par
\textbf{Candidate parts.} 3062, 85861, 87994, 30374, 64644, 30055, 2921\par
\end{minipage}\par\smallskip
{\fontsize{9.2}{11.1}\selectfont\raggedright\textbf{Model application: Historical Palmyra.} Each of the main colonnade's 28 columns comprises three coaxially stacked 3062b round bricks with a centred 3024 capital plate above.\par
\textbf{Limitation.} Round shafts, capitals and repetition are explicitly constructed; the reduced order does not exactly reconstruct historical capitals.\par}
\end{minipage}\par
\vspace{0.45em}\noindent{\color{linecolor}\rule{\linewidth}{0.4pt}}\par\vspace{0.45em}
\noindent\begin{minipage}{\linewidth}
{\large\mdseries 18. Balustrades and Parapets}\par
\smallskip
\begin{minipage}[t]{0.48\linewidth}\vspace{0pt}
\includegraphics[width=\linewidth]{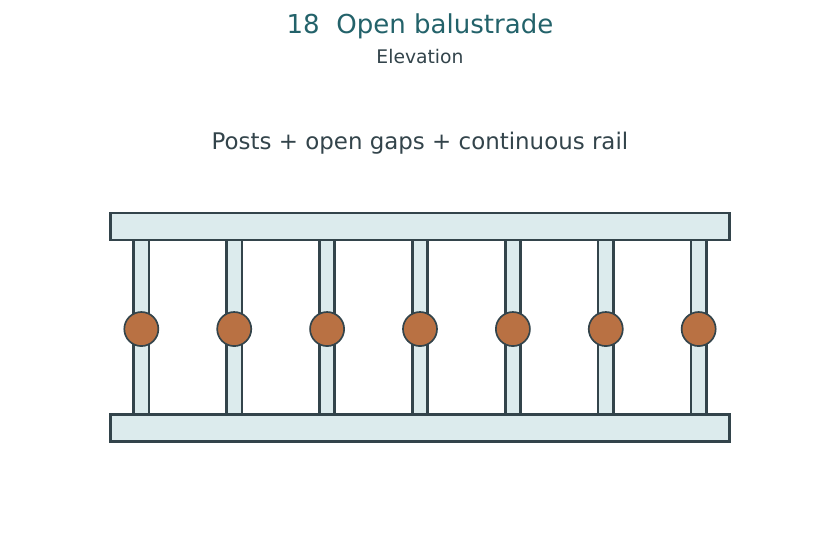}
\end{minipage}\hfill
\begin{minipage}[t]{0.49\linewidth}\vspace{0pt}\fontsize{9.2}{11.1}\selectfont\raggedright
\textbf{Principle.} Open parapets are perceived through alternating posts, voids and a continuous rail.\par
\textbf{Applications.} Roof balustrades, balconies, terraces and bridge railings.\par
\textbf{Connection rule.} Check clearances and connections between base, posts and rail; the silhouette depends on scale.\par
\textbf{Candidate parts.} 30055, 4073, 87994, 2412, 3070b\par
\end{minipage}\par\smallskip
{\fontsize{9.2}{11.1}\selectfont\raggedright\textbf{Model application: Tempietto · Rome.} Each of 16 radial parapet bays connects two 3062b balusters with one 3710 rail plate; the posts stand at ±30 LDU along the local rail axis.\par
\textbf{Limitation.} The open post-and-rail construction is documented; durability and material tolerances have not been physically tested.\par}
\end{minipage}\par
\endgroup
\clearpage
\noindent Plate 10: Techniques 19\par\smallskip
\begingroup\setlength{\parindent}{0pt}\setlength{\parskip}{0.3em}
\noindent\begin{minipage}{\linewidth}
{\large\mdseries 19. Shadow Joints through Colour}\par
\smallskip
\begin{minipage}[t]{0.48\linewidth}\vspace{0pt}
\includegraphics[width=\linewidth]{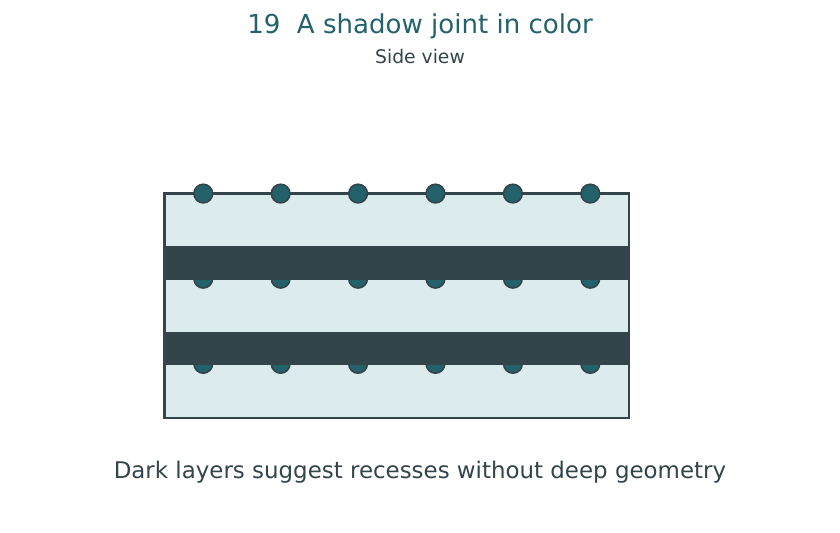}
\end{minipage}\hfill
\begin{minipage}[t]{0.49\linewidth}\vspace{0pt}\fontsize{9.2}{11.1}\selectfont\raggedright
\textbf{Principle.} Dark layers can suggest a joint or opening with little available depth.\par
\textbf{Applications.} Microscale ribbon windows, floor divisions and plinth accents.\par
\textbf{Connection rule.} Distinguish colour contrast from actual recesses; the impression varies with viewpoint and lighting.\par
\textbf{Candidate parts.} dark plates, dark tiles\par
\end{minipage}\par\smallskip
{\fontsize{9.2}{11.1}\selectfont\raggedright\textbf{Model application: Bonn skyline, Langer Eugen component (model 88).} Eighteen dark 3020 facade bands alternate at 8-LDU intervals with light-grey 3021/3022 floor edges; the complete repeat measures 16 LDU.\par
\textbf{Limitation.} Actual colour layering creates the window/joint symbol; neither a glass surface nor an equally deep geometric recess is claimed.\par}
\end{minipage}\par
\endgroup
\endgroup

\clearpage\section{Part Economy through Catalog-Constrained Consolidation}
\label{supp:part-consolidation}
A finely decomposed assembly can express architectural details while using more parts than its geometry requires. We test a conservative post-processing operation on the Arch of Constantine: replace compatible rectangular groups with fewer, larger catalog parts while freezing decorative and non-rectangular elements. The study uses the 3,003-part digital baseline associated with the physical demonstrator. The resulting 2,026-part candidate is a separate digital configuration; it is not the assembly shown in the physical photographs and does not add a subject to the collection.

\paragraph*{Admissible substitutions.}
Eligible instances are upright bricks, plates and tiles with orthogonal whole-stud footprints. We partition them by part class, color, height interval, architectural group and construction step. A textured masonry brick is eligible only when all four lateral sides of its rectangular body are covered by existing rectangular-body occupancy. Visible masonry reliefs, curved parts, arches, columns, hinges and side-mounted ornaments remain fixed. Within each connected footprint, a deterministic greedy cover places the largest fitting native catalog rectangle first; a replacement is accepted only if it uses fewer instances. Bricks, plates and tiles are never interchanged across classes. This is a feasible reduction heuristic, not an optimal packing result.

Let $A=F\cup E$ contain fixed instances $F$ and eligible instances $E$, and let $V_c(E)$ be the occupancy multiplicity of color $c$ on the one-stud by one-stud by one-plate body grid. Each accepted substitution $E\mapsto E'$ satisfies
\begin{equation}
 F'=F,\qquad V_c(E')=V_c(E)\ \forall c,\qquad |E'|<|E|\,.
\end{equation}
Thus the color-labelled rectangular body envelopes and the protected instances are preserved. This criterion does not assert equality of detailed underside meshes or clutch connections. Plate and tile seams can change. The catalog contains 11 ordinary brick types, 17 plate types and seven tile types, with both horizontal orientations allowed.

\begin{figure}[h]\centering
\includegraphics[width=\linewidth]{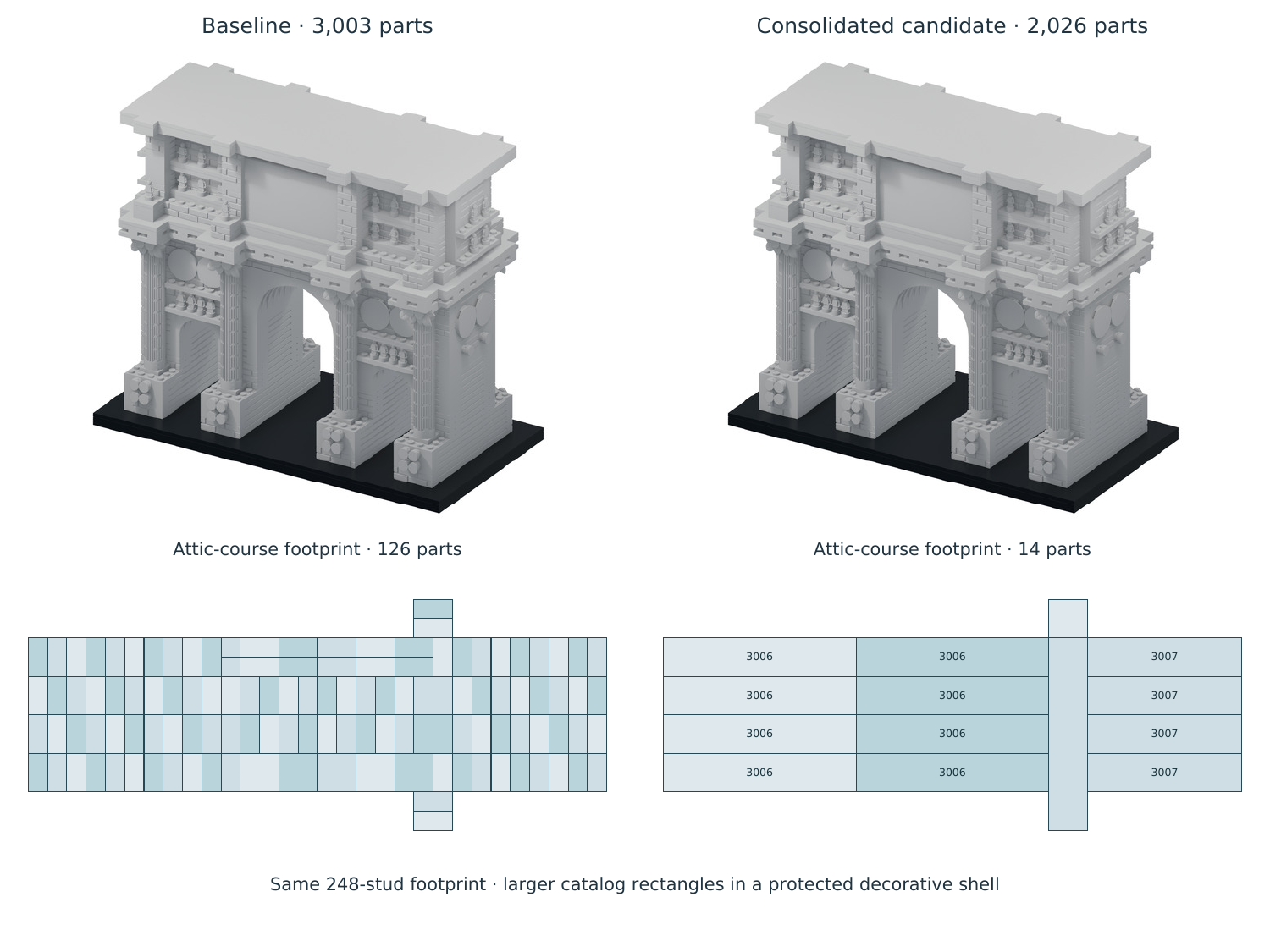}
\caption{Part consolidation on the Arch of Constantine. Top: matching native CAD views before and after reduction. Bottom: vector plan views of one eligible attic-course footprint, showing each part boundary. The outer occupancy is unchanged while internal subdivision becomes coarser. These are digital configurations; the physically realized example corresponds to the baseline.}\label{fig:part-consolidation}
\end{figure}

\begin{center}
\begin{tabular}{lrr}\toprule
Quantity & Baseline & Consolidated candidate\\\midrule
Total part instances & 3,003 & 2,026\\
Protected instances & 1,212 & 1,212\\
Protected textured masonry instances & 770 & 770\\
Repartitioned/eligible instances & 1,791 & 814\\
Part reduction & \multicolumn{2}{r}{977 parts (32.5\,\%)}\\\bottomrule
\end{tabular}
\end{center}
Ninety-six connected footprint substitutions reduce the count. For example, a 248-stud attic-course footprint changes from 126 small parts to 14 larger parts. Native renders from identical cameras retain the external architectural appearance (Fig.~\ref{fig:part-consolidation}); these illustrations complement the exact envelope and unchanged-instance checks rather than establish a new BAS measurement.

\paragraph*{Interpretation.}
The result demonstrates an addressable source of excessive part counts without suppressing visible architectural detail. It does not establish that the consolidated arrangement has equal stiffness, a valid build sequence, a purchasable color inventory, or globally minimal part count. Changed interfaces require renewed connection and physical review. The supplied candidate Studio file is labelled separately from the baseline, and baseline part counts remain in the portfolio tables. More general optimization should combine part count with connection compatibility, layer bonding, inventory and assembly-order constraints.

\clearpage

\clearpage
\section{Image and Illustration Credits}
\label{supp:image-rights}
Photographer, source and licence credits accompany the reference images. These images illustrate the architectural subjects; a displayed photograph is not necessarily the sole design input. Additional views, plans and contextual information may inform construction. Cropping for layout and any analytical overlays are identified where applicable.

The construction-technique diagrams and schematic plans are original illustrations. Brick-model images are CAD renderings; the Pantheon concept image is explicitly identified as generated. The Constantine measurement overlay is our annotation of the credited photograph; the adapted photographic panel is licensed under CC BY-SA 4.0.

Third-party photographs retain their stated licences, including ShareAlike terms where applicable, and are not covered by a blanket licence for the manuscript's original illustrations. Image licences concern the photographs; rights in depicted architecture, artworks and product designs are separate. Required author names and artwork credits are retained alongside the corresponding examples.

\clearpage
\section{Architectural Model Portfolio}\label{supp:portfolio}
\subsection*{Model Index}
\small
\begingroup\fontsize{8.2}{9.4}\selectfont\renewcommand{\arraystretch}{1.07}\setlength{\tabcolsep}{3pt}
\begin{tabularx}{\linewidth}{@{}r>{\raggedright\arraybackslash}Xrr@{\hspace{3mm}}r>{\raggedright\arraybackslash}Xrr@{}}\toprule No. & Subject & Parts & p. & No. & Subject & Parts & p.\\\midrule
01 & Stonehenge & 2552 & \pageref{model:63} & 51 & Old City Hall, Toronto & 3943 & \pageref{model:99}\\
02 & Giza · Pyramids, Sphinx and Nile & 828 & \pageref{model:3} & 52 & Hofbräuhaus am Platzl & 8974 & \pageref{model:73}\\
03 & Abu Simbel & 4586 & \pageref{model:1} & 53 & Früh am Dom & 4181 & \pageref{model:74}\\
04 & Elephantine & 2597 & \pageref{model:64} & 54 & Heinzelmännchen Fountain & 1795 & \pageref{model:75}\\
05 & Temple of Kukulcan, Chichen Itza & 4169 & \pageref{model:102} & 55 & Schottenhamel Festhalle & 5817 & \pageref{model:72}\\
06 & Lion Gate · Mycenae & 513 & \pageref{model:4} & 56 & Anhalter Bahnhof & 9742 & \pageref{model:18}\\
07 & Temple of Poseidon at Cape Sounion & 4458 & \pageref{model:86} & 57 & Mumbai CST & 3610 & \pageref{model:96}\\
08 & Pergamon Altar & 850 & \pageref{model:6} & 58 & Einstein Tower · Three Sizes & 6 / 34 / 321 & \pageref{model:10}\\
09 & Temple of Bacchus · Baalbek & 4456 & \pageref{model:32} & 59 & Bauhaus · Dessau & 968 & \pageref{model:36}\\
10 & Petra · Al-Khazneh & 614 & \pageref{model:7} & 60 & Unité d'Habitation · Marseille & 2094 & \pageref{model:15}\\
11 & Arch of Constantine & 3003 & \pageref{model:33} & 61 & Plan Obus, Algiers & 3851 & \pageref{model:103}\\
12 & Pantheon · Rome & 2797 & \pageref{model:34} & 62 & Zentrum Paul Klee · Flexible Roofs & 1196 & \pageref{model:16}\\
13 & Pont du Gard & 622 & \pageref{model:41} & 63 & Sydney Opera House & 1172 & \pageref{model:13}\\
14 & Circus Maximus · Rome & 2785 & \pageref{model:67} & 64 & Sluishuis · Amsterdam & 2717 & \pageref{model:12}\\
15 & Colosseum · Rome & 7047 & \pageref{model:68} & 65 & Centre Pompidou & 4599 & \pageref{model:43}\\
16 & Panathenaic Stadium · Athens & 7461 & \pageref{model:70} & 66 & Liège-Guillemins & 2905 & \pageref{model:17}\\
17 & Historical Palmyra & 2679 & \pageref{model:2} & 67 & Haramain High Speed Railway Station & 4745 & \pageref{model:58}\\
18 & Pergamon · Acropolis & 9688 & \pageref{model:5} & 68 & Los Angeles Convention Center & 9253 & \pageref{model:83}\\
19 & Byōdō-in · Phoenix Hall & 1163 & \pageref{model:37} & 69 & Ilulissat Icefjord Centre & 3786 & \pageref{model:101}\\
20 & Córdoba · Double Arcades & 203 & \pageref{model:38} & 70 & Neumayer II and Polarstern & 3488 & \pageref{model:87}\\
21 & Biete Ghiorgis, Lalibela & 2250 & \pageref{model:92} & 71 & Bayer Cross · Leverkusen & 1550 & \pageref{model:19}\\
22 & Speyer Cathedral · Eastern Group & 693 & \pageref{model:39} & 72 & Tokyo Tower & 1601 & \pageref{model:35}\\
23 & Chartres Cathedral & 709 & \pageref{model:40} & 73 & Tribune Tower · Chicago & 10994 & \pageref{model:84}\\
24 & Cologne Cathedral & 7247 & \pageref{model:11} & 74 & Commerzbank Tower · Frankfurt & 13282 & \pageref{model:85}\\
25 & Regensburg Cathedral & 7298 & \pageref{model:77} & 75 & Palace of Culture, Warsaw & 4171 & \pageref{model:88}\\
26 & Lucca Cathedral & 3050 & \pageref{model:62} & 76 & Oriental Pearl Tower, Shanghai & 1525 & \pageref{model:94}\\
27 & Saint Basil's Cathedral, Moscow & 8925 & \pageref{model:100} & 77 & Two IFC, Hong Kong & 2000 & \pageref{model:95}\\
28 & Quibdó & 2801 & \pageref{model:60} & 78 & Leaning Tower of Pisa & 523 & \pageref{model:59}\\
29 & Las Lajas Sanctuary & 4060 & \pageref{model:61} & 79 & Sydney Harbour Bridge & 953 & \pageref{model:20}\\
30 & Vatican & 2795 & \pageref{model:53} & 80 & Viaduc de Millau & 2717 & \pageref{model:21}\\
31 & Wittenberg Castle Church & 1826 & \pageref{model:57} & 81 & Tower Bridge & 2849 & \pageref{model:47}\\
32 & Tempietto · Rome & 1185 & \pageref{model:42} & 82 & Al Bahar Towers & 2753 & \pageref{model:48}\\
33 & Walhalla · Interior Study & 2226 & \pageref{model:8} & 83 & Cologne Kranhäuser & 8482 & \pageref{model:76}\\
34 & Castel del Monte & 2541 & \pageref{model:9} & 84 & Bonn · Bonn Minster & 5564 & \pageref{model:22}\\
35 & Le Mont-Saint-Michel & 3264 & \pageref{model:46} & 85 & Bonn · Langer Eugen & 4886 & \pageref{model:23}\\
36 & Wartburg & 10270 & \pageref{model:56} & 86 & Bonn · Post Tower & 7609 & \pageref{model:24}\\
37 & Makkah Grand Mosque & 3172 & \pageref{model:51} & 87 & Bonn · University \& Hofgarten & 5034 & \pageref{model:25}\\
38 & Prophet’s Mosque, Madinah & 1854 & \pageref{model:52} & 88 & Bonn Skyline & 1183 & \pageref{model:26}\\
39 & Hassan II Mosque, Casablanca & 2298 & \pageref{model:89} & 89 & Darmstadt Skyline & 896 & \pageref{model:29}\\
40 & Taj Mahal, Agra & 1859 & \pageref{model:97} & 90 & Leverkusen Skyline & 1054 & \pageref{model:31}\\
41 & Potala Palace & 3801 & \pageref{model:54} & 91 & Jeddah Skyline & 1652 & \pageref{model:30}\\
42 & Temple Mount / Haram al-Sharif & 4258 & \pageref{model:55} & 92 & KAUST · Science Skyline & 1429 & \pageref{model:27}\\
43 & Göttingen Academy & 8651 & \pageref{model:78} & 93 & KAUST Campus · Horseshoe & 3059 & \pageref{model:28}\\
44 & Gendarmenmarkt · Berlin & 10625 & \pageref{model:80} & 94 & AlUla & 7090 & \pageref{model:65}\\
45 & Reichstag · Berlin & 15013 & \pageref{model:81} & 95 & Great Wall of China & 4243 & \pageref{model:93}\\
46 & TU Darmstadt · Old Main Building & 1712 & \pageref{model:14} & 96 & Mosi-oa-Tunya / Victoria Falls & 6141 & \pageref{model:90}\\
47 & Hamburg University of Technology & 8041 & \pageref{model:49} & 97 & Amboseli National Park & 2281 & \pageref{model:91}\\
48 & TUHH Palmspeicher & 6337 & \pageref{model:71} & 98 & Nennig · Lion Mosaic & 6943 & \pageref{model:45}\\
49 & Bushuis, Kloveniersburgwal & 4203 & \pageref{model:50} & 99 & Le Corbusier LC4 & 109 & \pageref{model:44}\\
50 & Casa Rosada, Buenos Aires & 2218 & \pageref{model:98} & 100 & Escher-Inspired Courtyard & 1756 & \pageref{model:66}\\
\bottomrule\end{tabularx}
\par\endgroup\normalsize
\smallskip\noindent\small Part counts refer to individual instances in the complete model, including bases, landscape and supports, rather than distinct part types. Cutaway views retain the count of the complete model.\normalsize

\clearpage
\subsection*{01. Stonehenge -- Surviving Sarsens and Bluestones}\label{model:63}
\noindent\textbf{2\,552 Parts.} Complete native assembly, including landscape and supports.
\begin{center}\includegraphics[width=\linewidth]{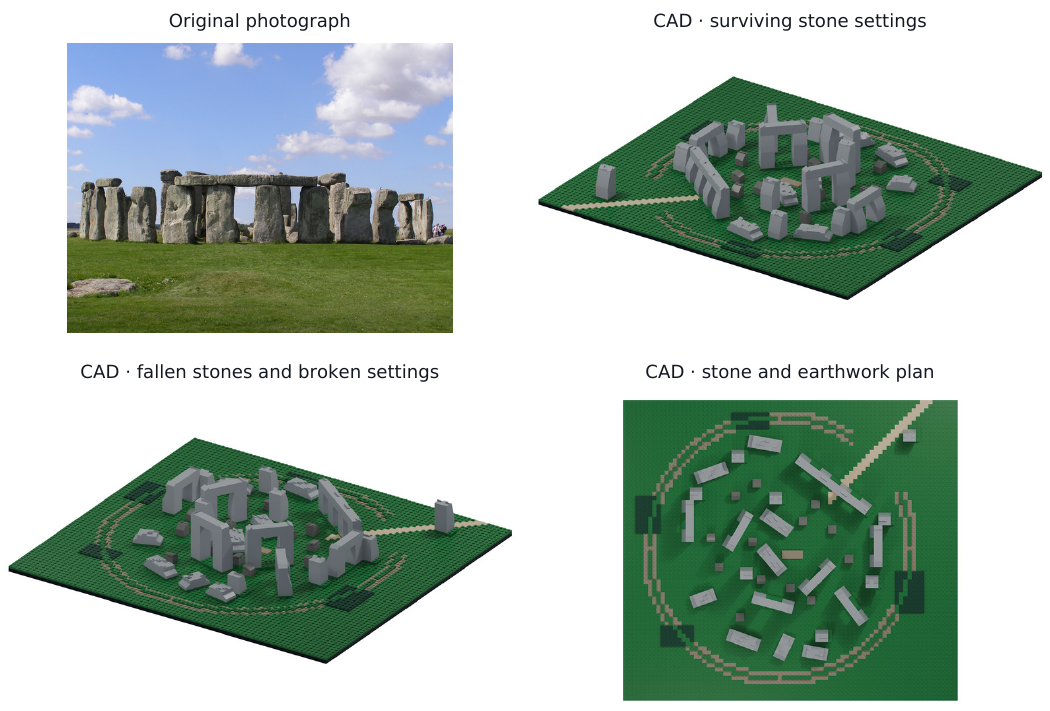}\end{center}
\noindent\textbf{Architecture and construction.} The surviving incomplete monument is represented by six outer lintels, including three adjoining northeastern spans on four shared uprights, and three complete inner trilithons around the open horseshoe. The tallest solitary remnant stands to the southwest. Tapered slopes, curved caps, small irregular bluestones and broken slabs differentiate the stone types. Turntable bearings locate the angled settings on the plate-built landscape.

\noindent\textbf{Abstraction and limitations.} This is a selective reconstruction of surviving relationships, not a numbered-stone metric survey. The northeastern arc is straightened into a bonded miniature run. Individual inclinations, fractures and landscape distances are simplified; brick joints do not reproduce prehistoric mortise-and-tenon details. The long northeastern run uses five bearings; the shorter angled settings need physical handling tests. Digital checks cover bearing alignment and potential intersections between settings, not load capacity.

\noindent Architectural references: \href{https://www.english-heritage.org.uk/visit/places/stonehenge/history-and-stories/history/description/}{English Heritage: surviving monument}.

\begingroup\footnotesize\raggedright\noindent\textbf{Image credits.} garethwiscombe; \href{https://creativecommons.org/licenses/by/2.0/}{CC BY 2.0}. \href{https://commons.wikimedia.org/wiki/File:Stonehenge2007\_07\_30.jpg}{Source}. Photograph shown in full. CAD views: our agent-generated native-part assembly. Different views need not share a display scale.\par\endgroup

\clearpage
\subsection*{02. Giza · Pyramids, Sphinx and Nile}\label{model:3}
\noindent\textbf{828 Parts.} 51.22 $\times$ 19.20 $\times$ 10.56 cm (W $\times$ D $\times$ H).

\begin{center}\includegraphics[width=\linewidth]{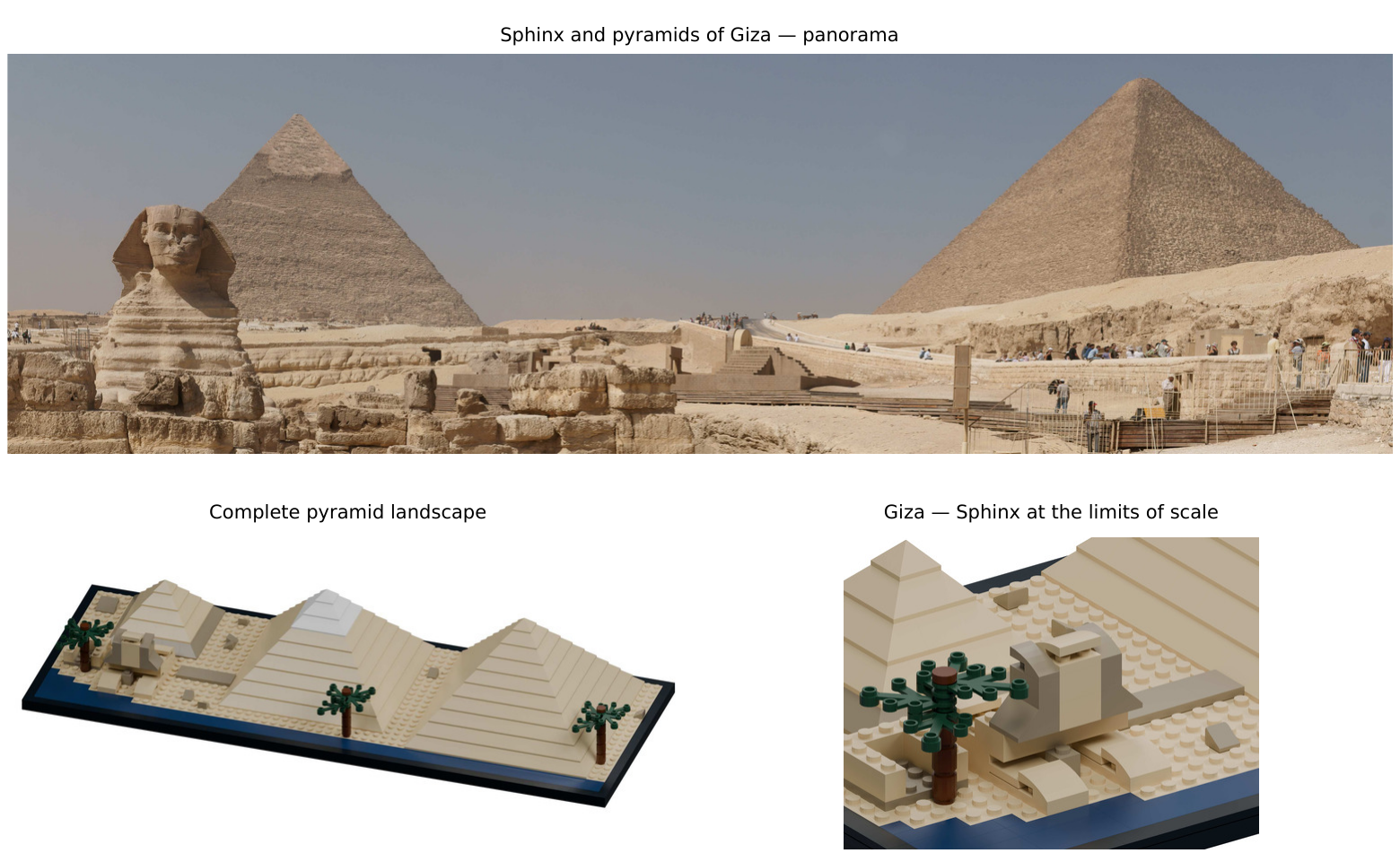}\end{center}
\noindent\textbf{Architecture, Abstraction and Limitations.} The three pyramids and Sphinx rely on a clear size hierarchy and the contrast between geometric masses and a reclining figure. Standard roof and corner slopes form the pyramid surfaces, while a few curved slopes abstract the Sphinx's body and head. The Nile is a landscape symbol. The Sphinx is a conspicuous failure case: at this very small scale, facial features, the head-to-body ratio and reclining posture are lost. The close-up deliberately exposes this deficiency; a recognizable pyramid landscape does not compensate for the unsuccessful figure.

\begingroup\raggedright\noindent\textbf{Construction.} Pyramid surfaces from standard slopes (parts 3039, 3045). Roof slopes also provide the pyramid faces. Sculptural Sphinx from curved slopes (parts 15068, 54200). Actual shaped pieces with limited anatomical legibility.\par\endgroup

\noindent1. Giza -- Sphinx as a Scale Limit. Close view of the existing 26-part Sphinx: forepaws, body and broad head silhouette remain highly abstracted. This detail documents a design failure; no anatomical or facial details have been added.

\begingroup\footnotesize\noindent\textbf{Image Credits.} kallerna; \href{https://creativecommons.org/licenses/by-sa/3.0}{CC BY-SA 3.0}. \href{https://commons.wikimedia.org/wiki/File:Sphinx\_and\_pyramids\_of\_Giza\_panorama.jpg}{Source 1}. CAD views: our agent-generated part assemblies. \par\endgroup

\clearpage
\subsection*{03. Abu Simbel}\label{model:1}
\noindent\textbf{4\,586 Parts.} 73.60 $\times$ 44.80 $\times$ 37.60 cm (W $\times$ D $\times$ H).

\begin{center}\includegraphics[width=\linewidth]{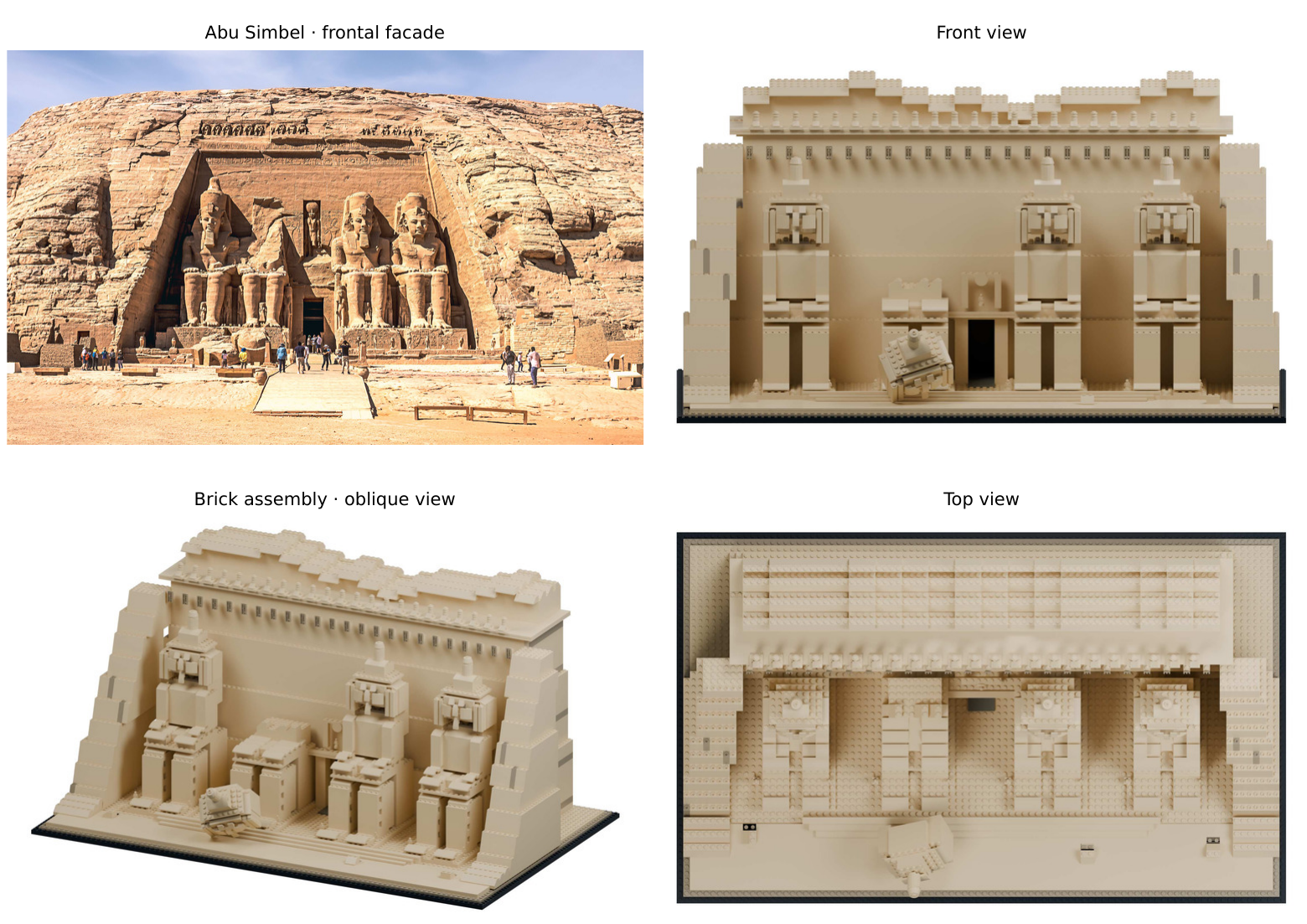}\end{center}
\noindent\textbf{Architecture, Abstraction and Limitations.} The Egyptian rock-cut temple is defined by four monumental seated figures, a narrow entrance and a sloping sandstone massif. Side studs, curved slopes and tall roof slopes shape the bodies and projecting rock flanks in the 4586-part model. Hieroglyphs, facial features and erosion remain sculptural interpretations rather than archaeological detail reconstructions.

\begingroup\raggedright\noindent\textbf{Construction.} Side-mounted body and facial details (parts 87087, 15068, 11477). Physiognomic similarity remains interpretive. Inclined rock flanks (parts 4460b, 3039). The inclined surfaces approximate the rock mass.\par\endgroup

\begingroup\footnotesize\noindent\textbf{Image Credits.} Yasser.mahmoud; \href{https://creativecommons.org/licenses/by-sa/4.0/}{CC BY-SA 4.0}. \href{https://commons.wikimedia.org/wiki/File:Abu\_Simbel\_Temple\_2022.jpg}{Source 1}. CAD views: our agent-generated part assemblies. \par\endgroup

\clearpage
\subsection*{Abu Simbel -- Construction Details}
\begin{center}\includegraphics[width=\linewidth]{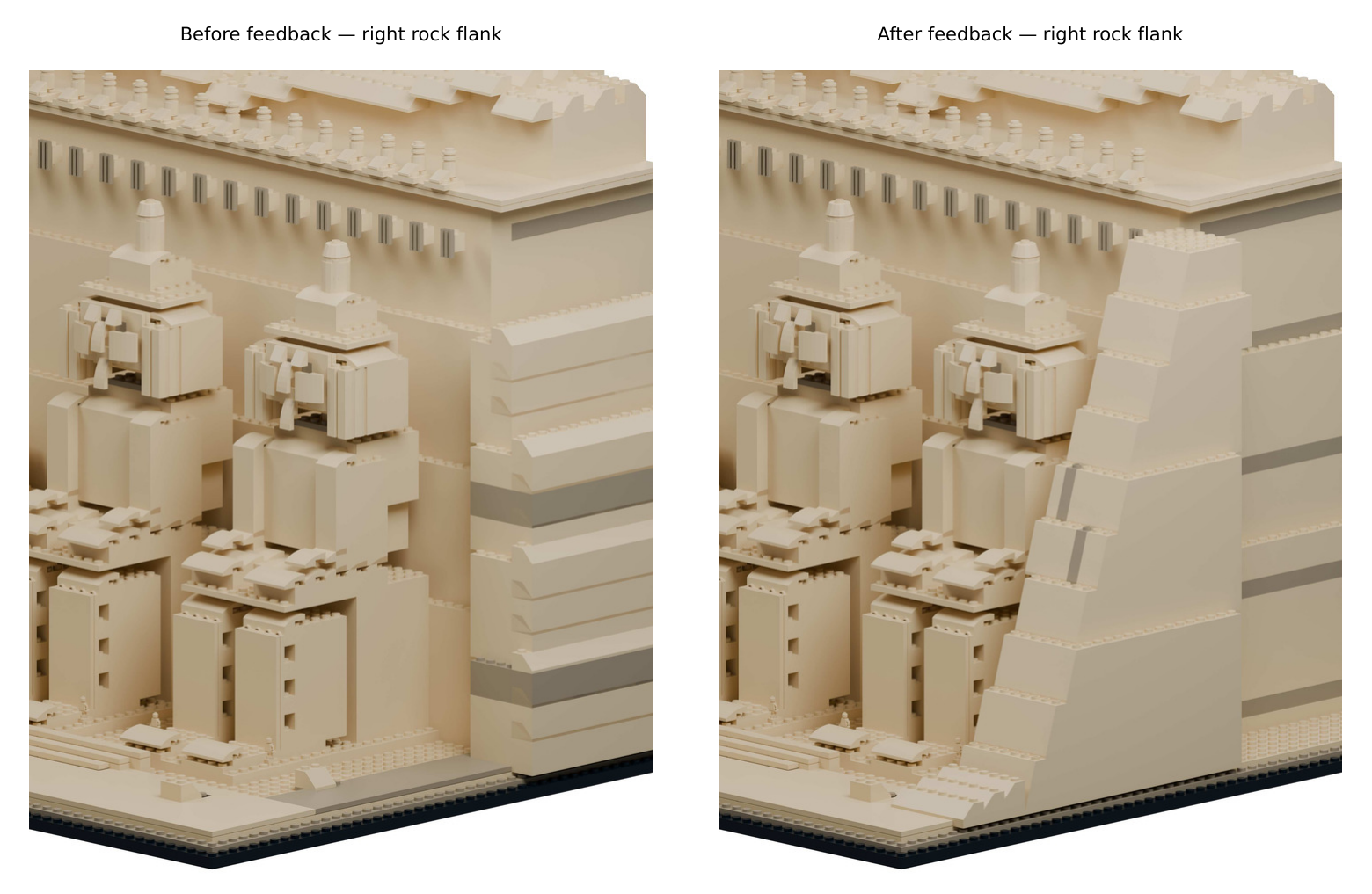}\end{center}
\noindent1. Before Feedback -- Right Rock Flank. The matched oblique view shows the original side wall and the adjacent colossus as a size reference.

\noindent2. After Feedback -- Right Rock Flank. Added sloping rocks enclose the temple facade. The revision increases the complete model by 40 parts (646 added and 606 removed placements).

\begingroup\footnotesize\noindent\textbf{Image Credits.} CAD views: our agent-generated part assemblies. \par\endgroup

\clearpage
\subsection*{04. Elephantine - Satet Temple and Nile Setting}\label{model:64}
\noindent\textbf{2\,597 Parts.} Complete native assembly, including landscape and supports.
\begin{center}\includegraphics[width=\linewidth]{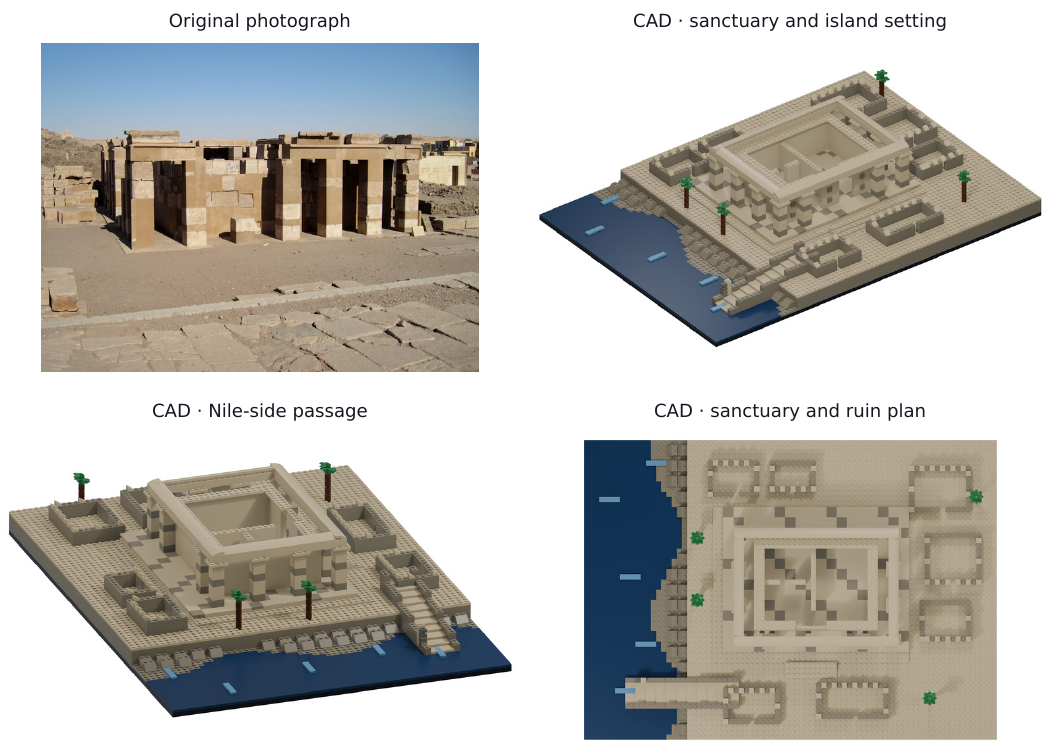}\end{center}
\noindent\textbf{Architecture and construction.} The reconstructed 18th-dynasty Satet sanctuary is represented with square piers, paired entrances, horizontal cornices and an incomplete roof exposing internal chambers. Contrasting native tiles suggest recovered relief blocks without depicting inscriptions. A stepped Nile shore, descending passage and low excavated wall courses place the sanctuary within an archaeological island setting. Open masonry shells and actual plate risers preserve real spatial depth.

\noindent\textbf{Abstraction and limitations.} The model follows this reconstruction's broad form, not the different Middle Kingdom temple. River, nilometer-inspired passage, ruins and palms are compressed explanatory context rather than exact survey coordinates or one historical date. The passage is not a calibrated measuring scale. Reliefs, structural stability and part-colour availability remain interpretive or untested.

\begingroup\footnotesize\raggedright\noindent\textbf{Image credits.} Olaf Tausch; \href{https://creativecommons.org/licenses/by/3.0/}{CC BY 3.0}. \href{https://commons.wikimedia.org/wiki/File:Assuan\_Elephantine\_Satistempel\_02.JPG}{Source}. Photograph shown in full. CAD views: our agent-generated native-part assembly. Different views need not share a display scale.\par\endgroup

\clearpage
\subsection*{05. Temple of Kukulcan, Chichen Itza}\label{model:102}
\noindent\textbf{4\,169 parts.} 51.2 $\times$ 51.2 $\times$ 22.1 cm (W $\times$ D $\times$ H). Maya–Toltec stepped temple pyramid

\begin{center}\includegraphics[width=\linewidth]{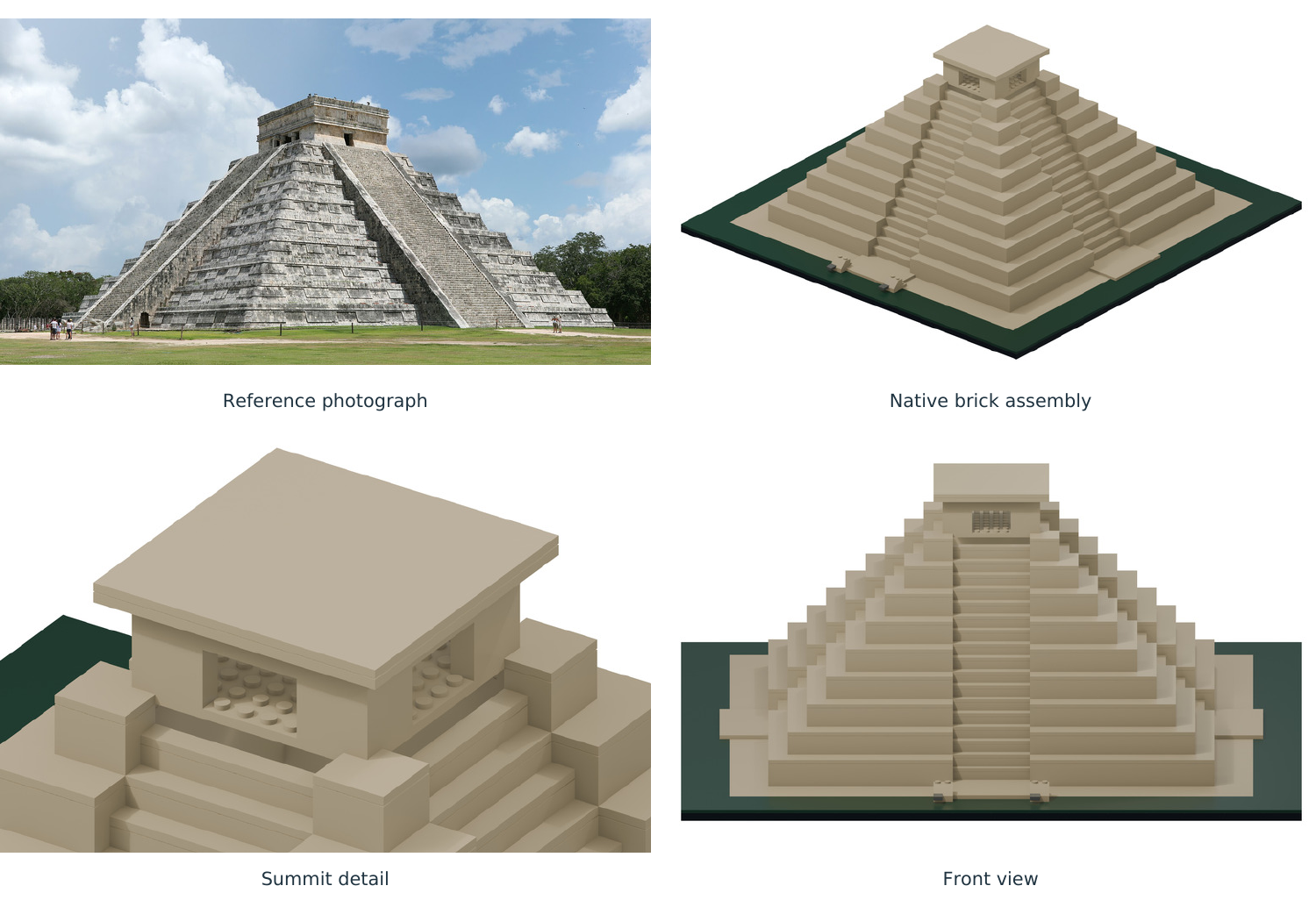}\end{center}
\noindent\textbf{Architecture and abstraction.} Nine receding terraces and four cardinal stairways. Open summit sanctuary and broad cornice. Serpent-head hints at the north stair foot.

\noindent\textbf{Construction.} Hollow masonry shells with crossing support webs. Fine plate stair risers and stepped balustrades. Native slopes for serpent-head abstraction.

\noindent\textbf{Reference inputs.} UNESCO documentation supplies the archaeological context, and a licensed photograph of El Castillo informs the nine terraces, four axial stairs and summit shrine. The displayed step count and serpent details are deliberate scale abstractions. \href{https://whc.unesco.org/en/list/483}{Source 1}. 

\noindent\textbf{Limitations.} The four stair flights are compressed to 18 displayed steps; they do not reproduce the 91 steps per side. Coarse one-stud terracing simplifies battered stone faces and sculptural serpent anatomy. Physical build and part-colour supply have not been tested.

\begingroup\footnotesize\raggedright\noindent\textbf{Image credit.} Daniel Schwen; \href{https://creativecommons.org/licenses/by-sa/4.0}{CC BY-SA 4.0}. \href{https://commons.wikimedia.org/wiki/File:Chichen\_Itza\_3.jpg}{Photograph source}. Proportional resizing; no scene alteration. CAD panels show native part geometry.\par\endgroup

\clearpage
\subsection*{06. Lion Gate · Mycenae}\label{model:4}
\noindent\textbf{513 Parts.} 22.40 $\times$ 9.60 $\times$ 20.00 cm (W $\times$ D $\times$ H).

\begin{center}\includegraphics[width=\linewidth]{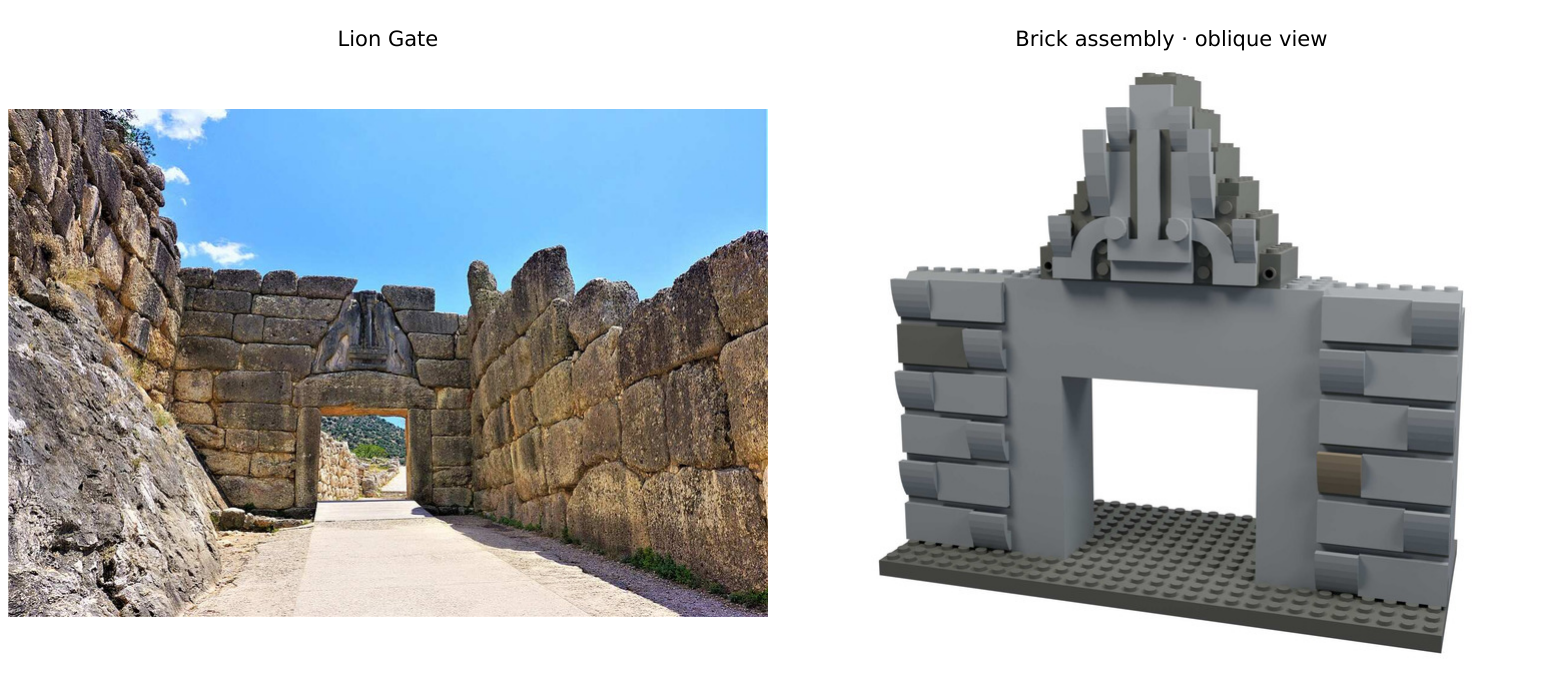}\end{center}
\noindent\textbf{Architecture, Abstraction and Limitations.} The Mycenaean gateway combines heavy jambs, an apparently monolithic lintel and a heraldic lion relief within a relieving triangle. A relief plane attached through side studs carries sloping and curved pieces for the two headless animals. Their anatomy is strongly simplified. The model reproduces neither the original Cyclopean masonry bond nor the monument's structural load path.

\begingroup\raggedright\noindent\textbf{Construction.} SNOT relief (part 87087). Side-mounted relief supports rather than a colour-only image.\par\endgroup

\begingroup\footnotesize\noindent\textbf{Image Credits.} Joyofmuseums; \href{https://creativecommons.org/licenses/by-sa/4.0}{CC BY-SA 4.0}. \href{https://commons.wikimedia.org/wiki/File:Lion\_Gate\_-\_Mycenae\_by\_Joy\_of\_Museums.jpg}{Source 1}. CAD views: our agent-generated part assemblies. \par\endgroup

\clearpage
\subsection*{07. Temple of Poseidon at Cape Sounion}\label{model:86}
\noindent\textbf{4\,458 parts.} 51.2 $\times$ 70.4 $\times$ 16.3 cm (W $\times$ D $\times$ H).
\begin{center}\includegraphics[width=\linewidth]{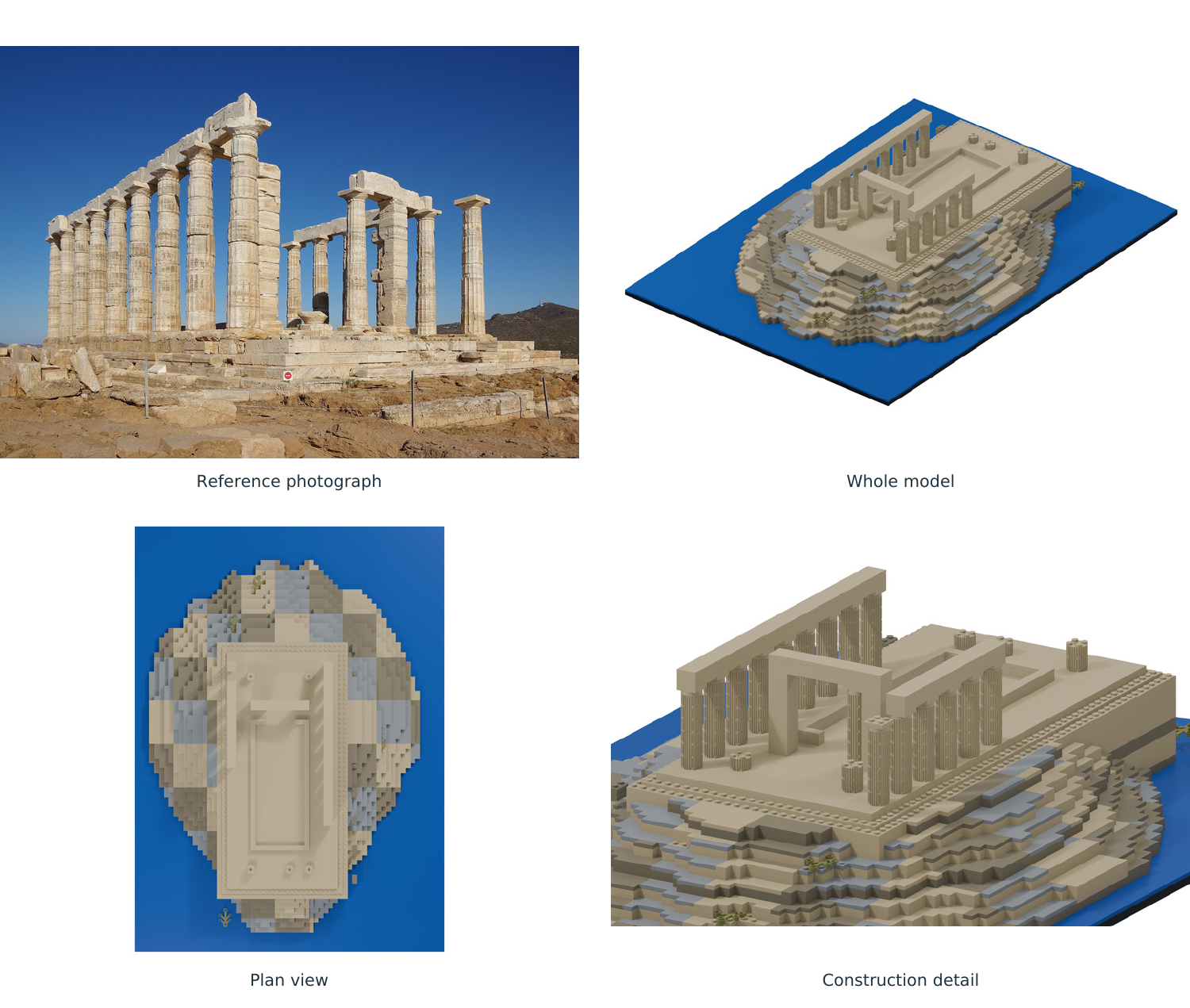}\end{center}
\noindent\textbf{Architecture and abstraction.} The surviving Doric colonnades rise from a tiled stylobate above a layered coastal headland. The model represents the present ruin rather than a complete ancient temple.

\noindent\textbf{Reference inputs.} A published archaeological inventory, the Perseus plan and aerial views were read together with multiple photographs. The standing round-column inventory is nine on the south side, six on the north side, and one in the pronaos: sixteen in total. Square antae and low broken stumps are not counted as standing round columns.

\noindent\textbf{Construction.} Fluted round bricks form the surviving shafts. Stepped capitals carry interrupted entablatures; square antae and a low cella wall distinguish the interior from the peristyle. Larger concealed courses consolidate the terrain beneath its irregular outline.

\noindent\textbf{Limits and checks.} The surviving-column count and side distribution are explicit, but the model is not a stone-by-stone survey. Temple and headland use different abstraction scales. Weathered profiles, fragments and archaeological chronology are simplified. Native identifiers, rigid transforms and export counts were checked. Digital checks do not substitute for a physical load test.

\begingroup\footnotesize\raggedright\noindent\textbf{Image credits.} Berthold Werner; \href{https://creativecommons.org/licenses/by-sa/3.0}{CC BY-SA 3.0}; \href{https://commons.wikimedia.org/wiki/File:Greece\_Cape\_Sounion\_BW\_2017-10-09\_10-12-43.jpg}{source}. Column inventory: Z. Theodoropoulou-Polychroniadis, \textit{Sounion Revisited} (2015), pp. 20--21. Photographs resized proportionally. Rendered views use the displayed native assembly.\par\endgroup

\clearpage
\subsection*{08. Pergamon Altar}\label{model:6}
\noindent\textbf{850 Parts.} 35.20 $\times$ 32.00 $\times$ 11.09 cm (W $\times$ D $\times$ H).

\begin{center}\includegraphics[width=\linewidth]{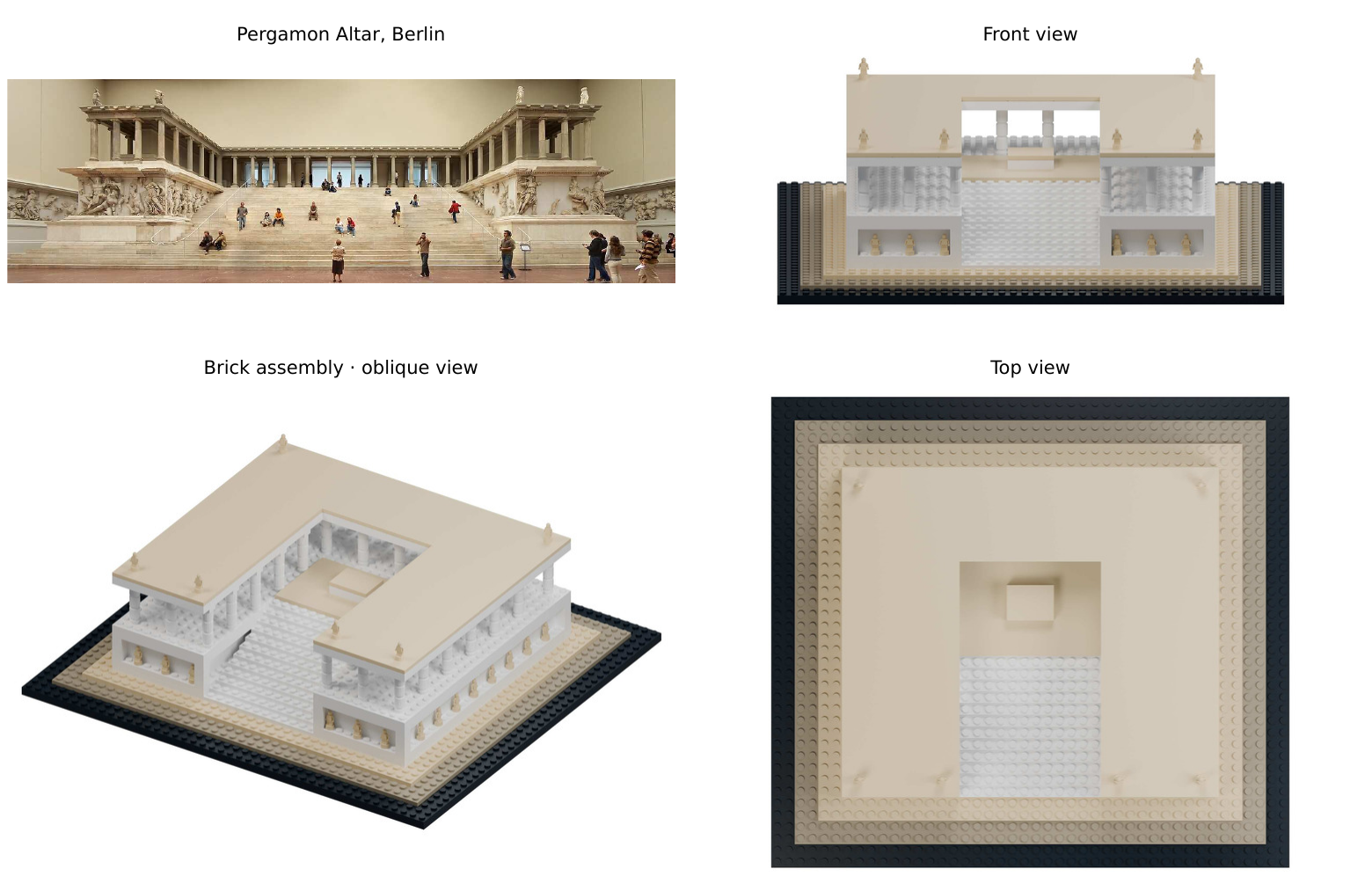}\end{center}
\noindent\textbf{Architecture, Abstraction and Limitations.} The Hellenistic altar is recognizable through its broad stair, projecting wings and open colonnade. Stepped plates, round-brick drums and miniature statuettes in recessed frieze panels reproduce this organization. The figures do not reconstruct the Gigantomachy, and the capitals lack fully developed Ionic volutes.

\begingroup\raggedright\noindent\textbf{Construction.} Column drums and capital layers (parts 3062b, 3024). Ionic volutes are omitted. Recessed statuette friezes (parts 90398, 6141). Small statuettes suggest the sculptural frieze.\par\endgroup

\begingroup\footnotesize\noindent\textbf{Image Credits.} Lestat (Jan Mehlich); \href{http://creativecommons.org/licenses/by-sa/3.0/}{CC BY-SA 3.0}. \href{https://commons.wikimedia.org/wiki/File:Berlin\_-\_Pergamonmuseum\_-\_Altar\_01.jpg}{Source 1}. CAD views: our agent-generated part assemblies. \par\endgroup

\clearpage
\subsection*{09. Temple of Bacchus · Baalbek}\label{model:32}
\noindent\textbf{4\,456 parts.} 32.0 $\times$ 51.2 $\times$ 25.3 cm (W $\times$ D $\times$ H). Roman Corinthian sanctuary; standing ruin

\begin{center}\includegraphics[width=\linewidth]{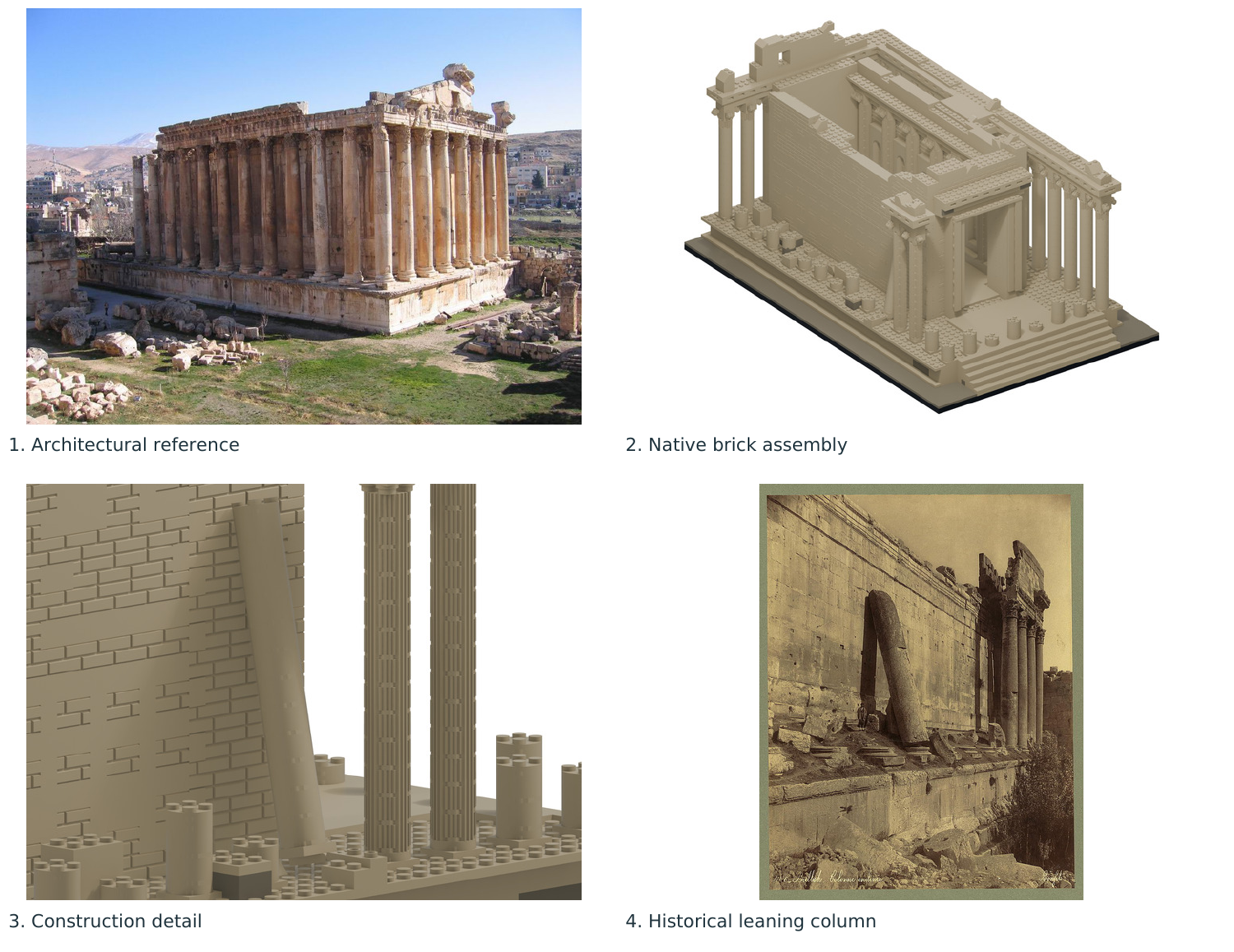}\end{center}
\noindent\textbf{Architecture and abstraction.} Historical south-side leaning column. Staggered 98283 relief masonry on exterior wall skins. Separate plain interior lining with retained niches. Preserved Corinthian scroll capitals, portal and coffer fragment.

\noindent\textbf{Construction.} Embossed masonry with a plain inner skin. Staggered bonded courses. Native finger hinge and rigidly inclined drum stack.

\noindent\textbf{Limitations.} Interpretive placement and lean, not a survey. Finger-hinge axis is explicit; clutch, upper bearing and long-term stability require a physical check. Masonry brick 98283 has moulding on both faces, so a separate plain inner lining provides the smooth interior.

The revision sequence in Section~\ref{supp:bacchus-sequence} ends with this assembly. Its BAS value is not inferred from stage S07\textquotesingle s score.

\begingroup\footnotesize\raggedright\noindent\textbf{Image credits.} Jan Hilgers; \href{http://creativecommons.org/licenses/by-sa/3.0/}{CC BY-SA 3.0}. \href{https://commons.wikimedia.org/wiki/File:Baalbek\_Baccustempel.jpg}{Source}. Maison Bonfils (Beirut, Lebanon), photographer; \href{https://commons.wikimedia.org/wiki/File:Balbek.\_Colonne\_inclin\%C3\%A9e\_-\_Bonfils.\_LCCN2004668104.jpg}{Public domain}. \href{https://commons.wikimedia.org/wiki/File:Balbek.\_Colonne\_inclin\%C3\%A9e\_-\_Bonfils.\_LCCN2004668104.jpg}{Source}. CAD views show native part geometry.\par\endgroup

\clearpage
\subsection*{10. Petra · Al-Khazneh}\label{model:7}
\noindent\textbf{614 Parts.} 24.00 $\times$ 12.80 $\times$ 28.00 cm (W $\times$ D $\times$ H).

\begin{center}\includegraphics[width=\linewidth]{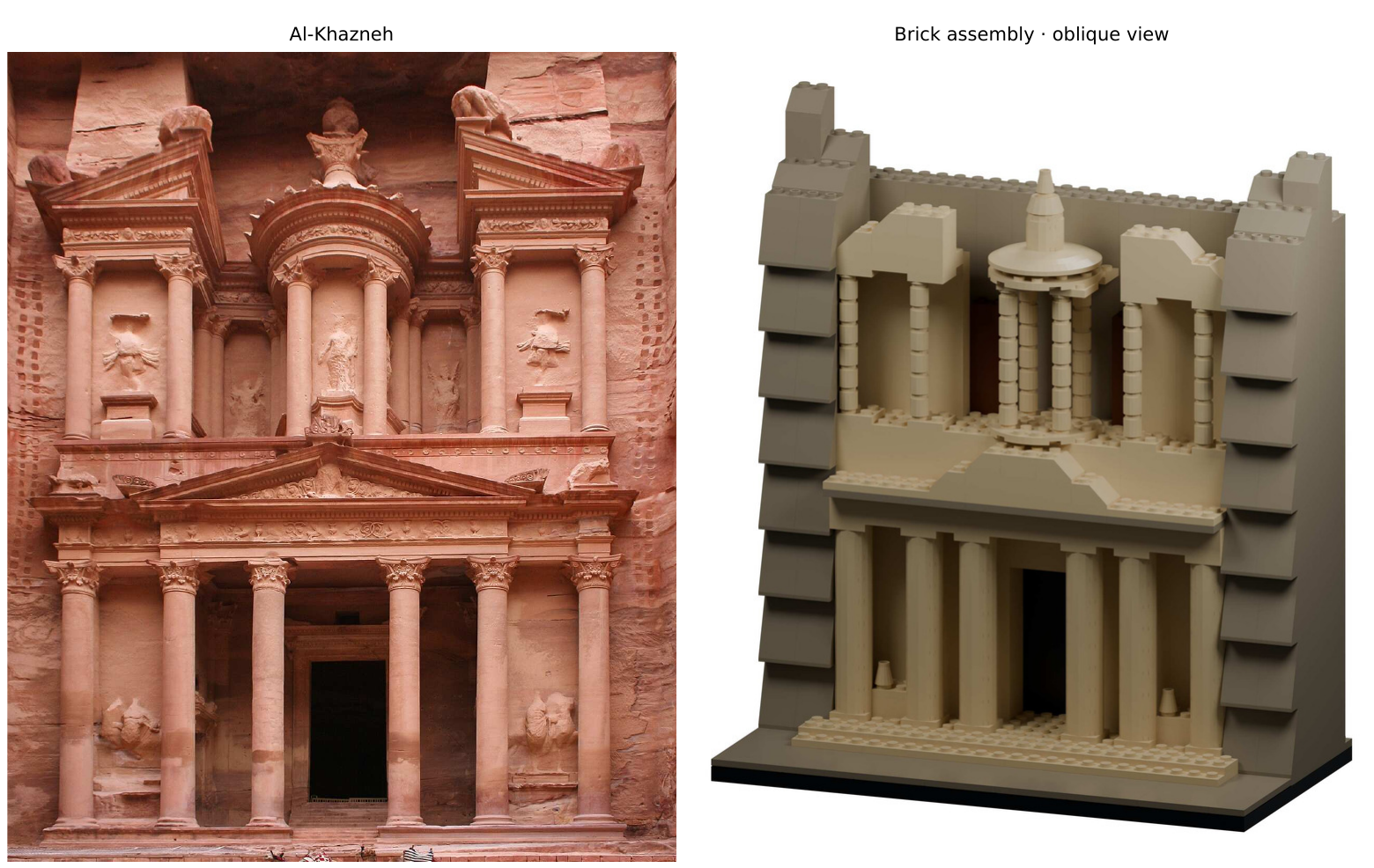}\end{center}
\noindent\textbf{Architecture, Abstraction and Limitations.} Al-Khazneh combines a classically articulated rock-cut facade with two column orders, a broken pediment and a central tholos. Round bricks, textured pieces and slopes form the portico, upper storey and urn against a deep rock recess. Dark backing suggests spatial shadow; fine Corinthian and figurative ornament is omitted.

\begingroup\raggedright\noindent\textbf{Construction.} Round columns and tholos (parts 3941, 3062b). The principle is transferred to larger round drums.\par\endgroup

\begingroup\footnotesize\noindent\textbf{Image Credits.} Al\_Khazneh\_Petra.jpg: Graham Racher from London, UK derivative work: MrPanyGoff; \href{https://creativecommons.org/licenses/by-sa/2.0}{CC BY-SA 2.0}. \href{https://commons.wikimedia.org/wiki/File:Treasury\_petra\_crop.jpeg}{Source 1}. CAD views: our agent-generated part assemblies. \par\endgroup

\clearpage
\subsection*{11. Arch of Constantine}\label{model:33}
\noindent\textbf{3\,003 Parts.} 28.80 $\times$ 14.40 $\times$ 24.00 cm (W $\times$ D $\times$ H).

\begin{center}\includegraphics[width=\linewidth]{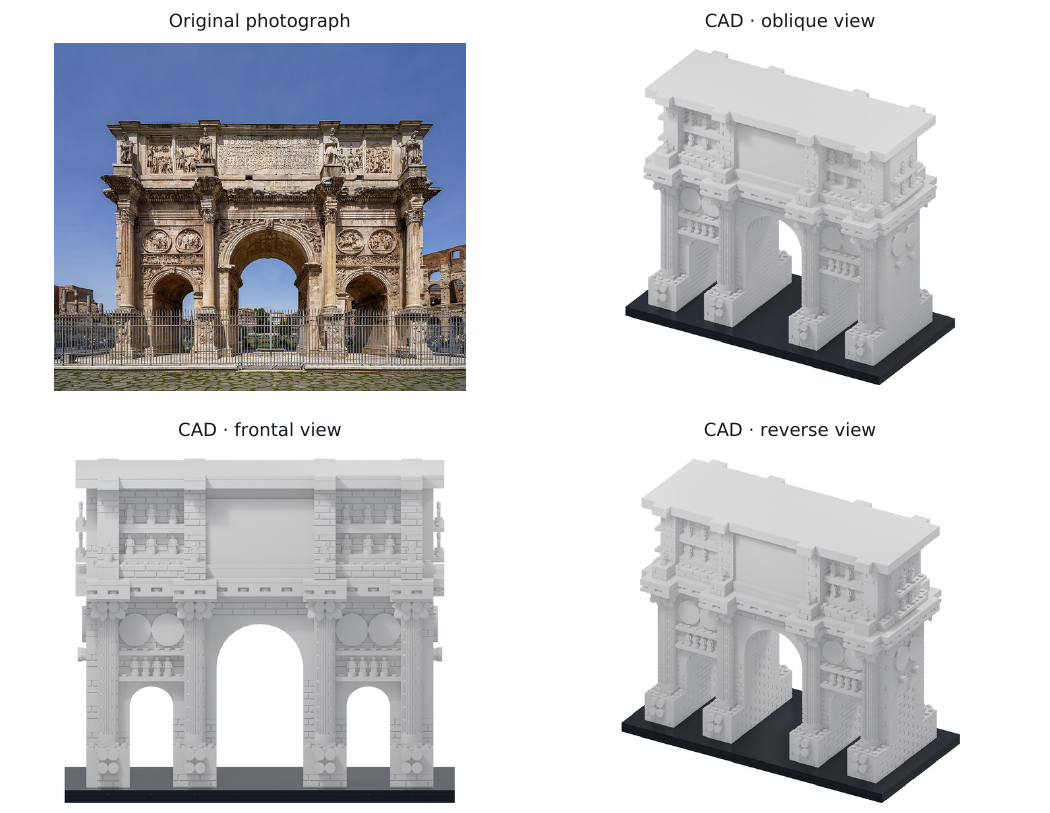}\end{center}
\noindent\textbf{Architecture, Abstraction and Limitations.} The Arch of Constantine is defined by three passageways, projecting columns, relief fields and a tall attic. Textured masonry bricks, standard arches, statuettes and side-mounted medallions articulate both main facades. White bricks emphasize the relief against a black display base; the inscription and reliefs are represented by unprinted or generic substitutes.

\begingroup\raggedright\noindent\textbf{Construction.} Textured rustication (part 98283). A total of 1620 textured bricks, including 426 in the masonry group. Side-mounted relief zone (part 87087). Side studs support reliefs; imagery remains generic.\par\endgroup

\begingroup\footnotesize\noindent\textbf{Image Credits.} NikonZ7II (Paris Orlando); \href{https://creativecommons.org/licenses/by-sa/4.0}{CC BY-SA 4.0}. \href{https://commons.wikimedia.org/wiki/File:Arch\_of\_Constantine\_(Rome)\_-\_South\_side,\_from\_Via\_triumphalis.jpg}{Source 1}. CAD views: our agent-generated part assemblies. \par\endgroup

\clearpage
\subsection*{12. Pantheon · Rome}\label{model:34}
\noindent\textbf{2\,797 parts.} 32.0 $\times$ 38.4 $\times$ 21.9 cm (W $\times$ D $\times$ H). Roman Corinthian portico and domed rotunda

\begin{center}\includegraphics[width=\linewidth]{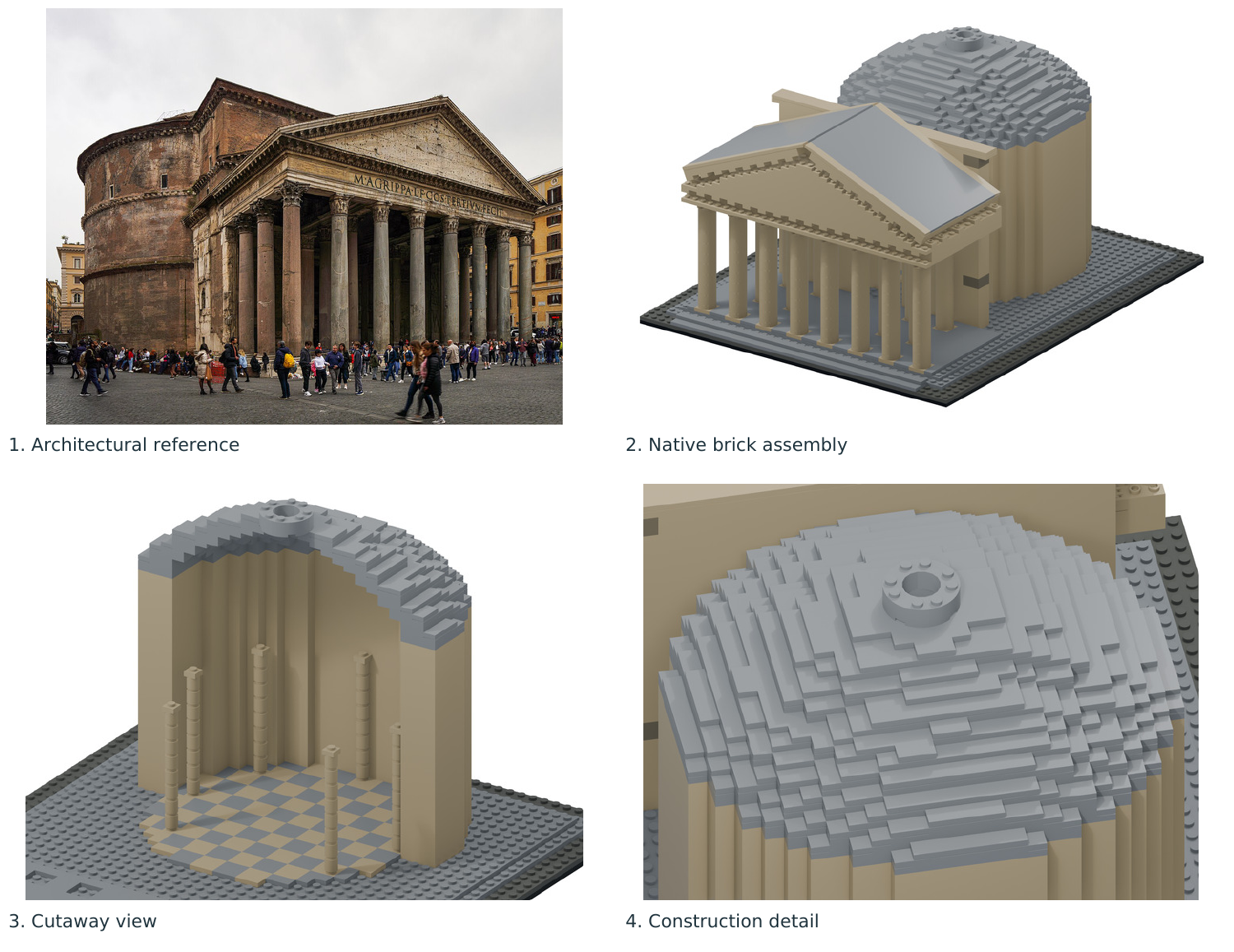}\end{center}
\noindent\textbf{Architecture and abstraction.} Hollow 20-stud interior chamber with floor and engaged orders. Thin annular dome with a real open oculus. Preserved sixteen-column portico and native articulated roof planes.

\noindent\textbf{Construction.} Bonded annular masonry. Overlapping corbelled plate rings. Finger-hinged portico roof.

\noindent\textbf{Limitations.} A stepped corbelled LEGO shell approximates the Roman dome; it does not reproduce concrete shell action or the complete coffer pattern. Thin-ring clutch and cumulative cantilever loads require a physical build. Plan and masonry discretization remain visible at this scale.

Section~\ref{supp:pantheon} reports BAS for the defined comparison states A--D. These portico-focused scores are not measurements of the hollow-dome assembly shown here.

\begingroup\footnotesize\raggedright\noindent\textbf{Image credits.} NikonZ7II; \href{https://creativecommons.org/licenses/by-sa/4.0}{CC BY-SA 4.0}. \href{https://commons.wikimedia.org/wiki/File:Pantheon\_(Rome)\_-\_Right\_side\_and\_front.jpg}{Source}. CAD views show native part geometry.\par\endgroup
\clearpage
\subsection*{Pantheon · Rome -- Portico Construction}
\begin{center}\includegraphics[width=\linewidth]{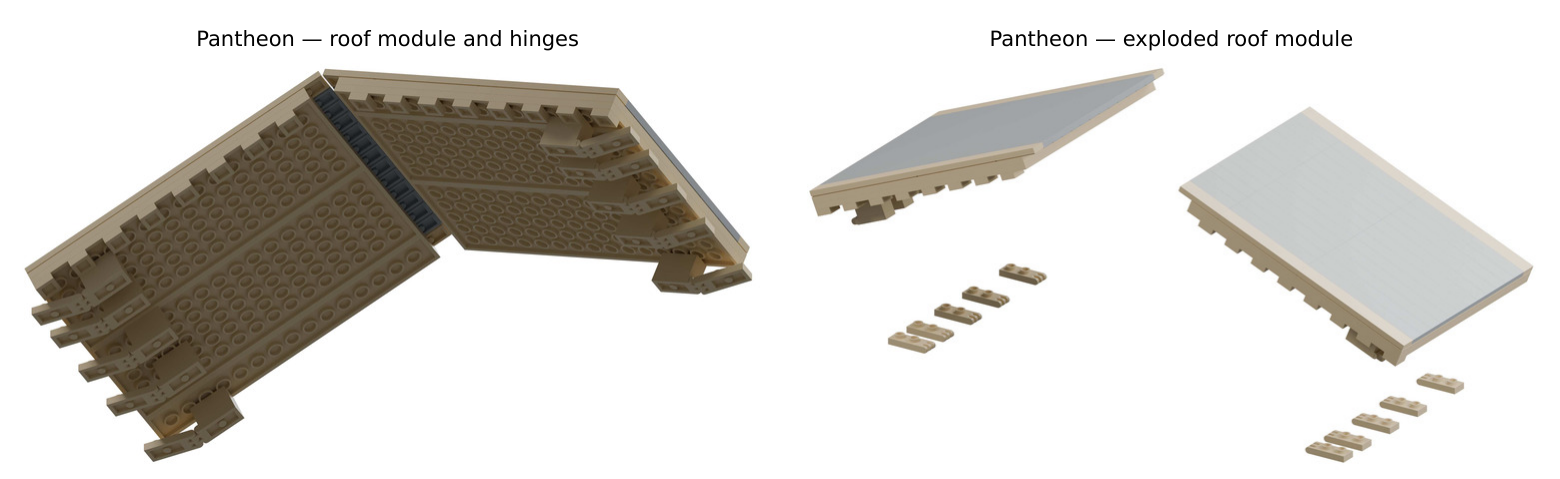}\end{center}
\noindent1. Pantheon -- Roof Module and Hinges. Underside construction view: the original roof module with ten hinge pairs is isolated and the remaining building is hidden. Parts retain their assembled positions.

\noindent2. Pantheon -- Exploded Roof Module. Exploded construction view: each roof half and its moving hinge components are shifted 5 studs sideways and 7 studs upwards. Fixed hinge halves remain in their original positions; the rest of the building is hidden. This is not an assembled configuration, and no parts have been added.

\begingroup\footnotesize\noindent\textbf{Image Credits.} CAD views: our agent-generated part assemblies. \par\endgroup

\clearpage
\subsection*{13. Pont du Gard}\label{model:41}
\noindent\textbf{622 Parts.} 38.40 $\times$ 12.80 $\times$ 16.00 cm (W $\times$ D $\times$ H).

\begin{center}\includegraphics[width=\linewidth]{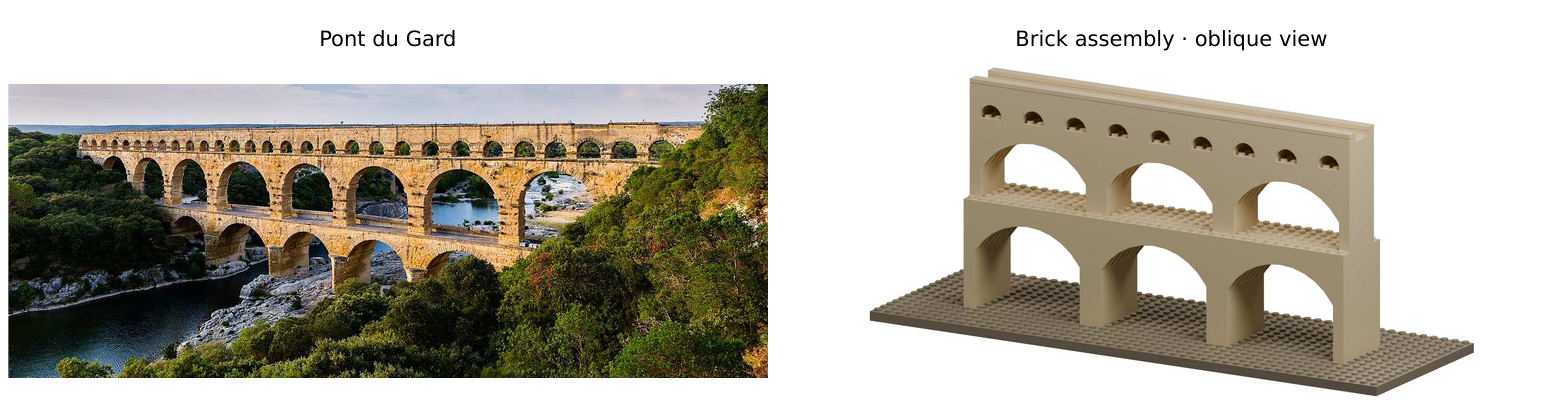}\end{center}
\noindent\textbf{Architecture, Abstraction and Limitations.} Pont du Gard is represented as a three-tier aqueduct with successively smaller arches. Standard arch bricks and interlocked plate courses form three large bays on the lower and middle levels and nine small upper bays. The model is explicitly a fragment rather than a reconstruction of the monument's full length.

\begingroup\raggedright\noindent\textbf{Construction.} Three-level arch rhythm (parts 3659, 6108). Thirty-six small and 30 large arch bricks in layered depths.\par\endgroup

\begingroup\footnotesize\noindent\textbf{Image Credits.} Benh LIEU SONG (Flickr); \href{https://creativecommons.org/licenses/by-sa/3.0}{CC BY-SA 3.0}. \href{https://commons.wikimedia.org/wiki/File:Pont\_du\_Gard\_BLS.jpg}{Source 1}. CAD views: our agent-generated part assemblies. \par\endgroup

\clearpage
\subsection*{14. Circus Maximus · Rome — Imperial Reconstruction}\label{model:67}
\noindent\textbf{2\,785 parts.} 99.2 $\times$ 35.2 $\times$ 8.3 cm (W $\times$ D $\times$ H). Architectural miniature.

\begin{center}\includegraphics[width=\linewidth]{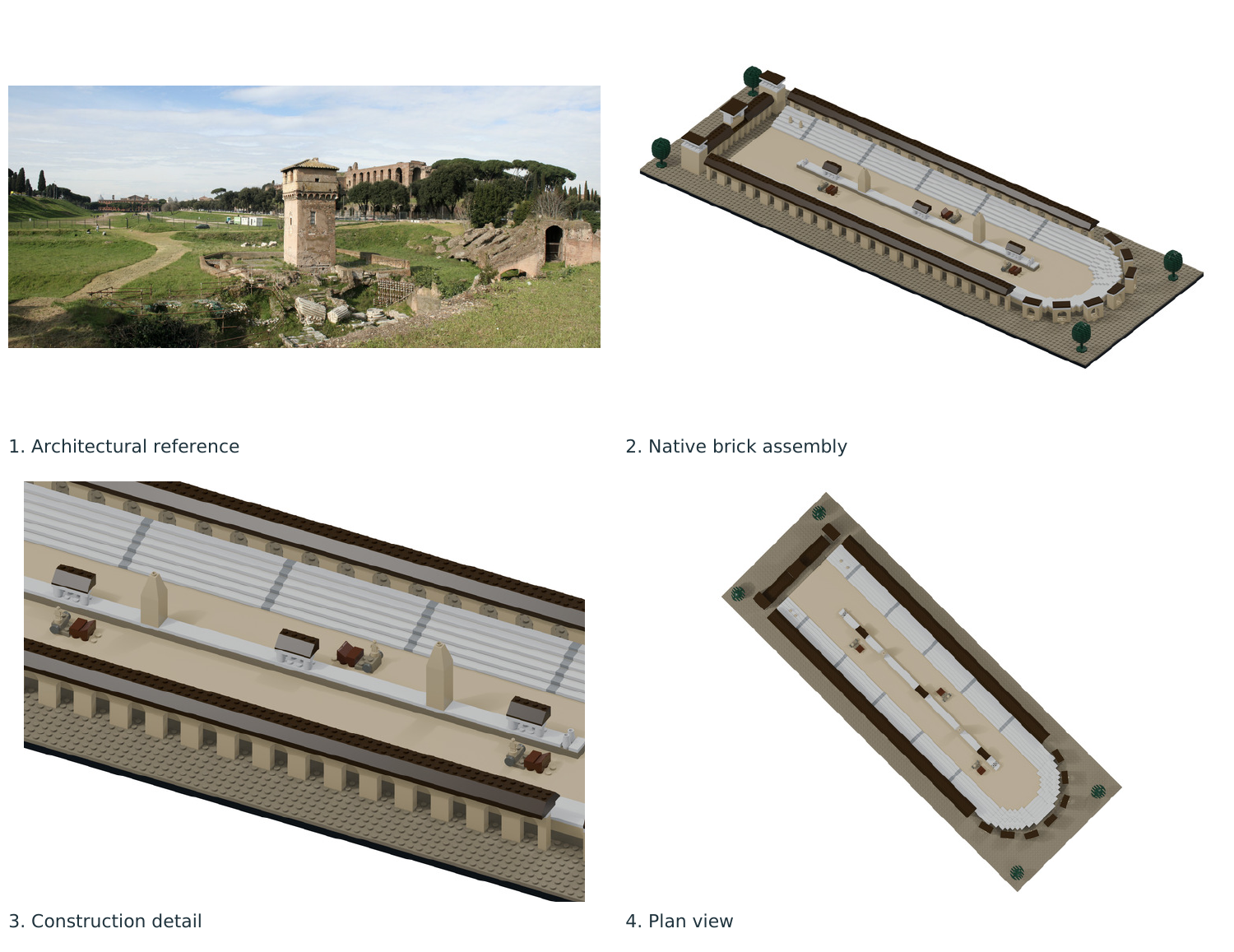}\end{center}
\noindent\textbf{Architecture and abstraction.} Long sand chariot track with a semicircular eastern end. Decorated central spina with two obelisk markers and shrines. Six continuous pale cavea terraces interrupted by stairs. Twelve starting gates, central loggia and paired end towers. Repeated outer arches with restrained terracotta roofs. Three subtle native chariot/horse emblems and four spectators near the starting loggia.

Interpretive late-imperial reconstruction, not a copy of the surviving grass-covered ruin. The two-obelisk spina represents the fourth century AD or later, not the Augustan circus.

\noindent\textbf{Construction.} Native 3659 arches and 3062b round columns. Seven curved-end bays use genuine 3680/3679 turntable pairs on fixed-grid foundations. Seating terraces are disjoint stud-grid plate regions with filled support beneath every row.

\noindent\textbf{Limitations.} Plan width and bay counts are compressed for readable brick-scale architecture; the 600$\times$140m published dimensions are not reproduced at survey scale. Obelisks and statuary are small native-part symbols; gate alignment and portico roofs are interpretive.

\begingroup\footnotesize\raggedright\noindent\textbf{Image credits.} Peter Clarke; perspective correction by Polymagou (2024 file revision); \href{https://creativecommons.org/licenses/by-sa/3.0/}{CC BY-SA 3.0}. \href{https://commons.wikimedia.org/wiki/File:Circus\_Maximus\_-\_panorama\_view.jpg}{Source}. Reference photographs show the present-day subject; historical superstructures may be interpretive. CAD views show native part geometry.\par\endgroup

\clearpage
\subsection*{15. Colosseum · Rome}\label{model:68}
\noindent\textbf{7\,047 parts.} 67.2 $\times$ 57.6 $\times$ 14.7 cm (W $\times$ D $\times$ H). Architectural miniature.

\begin{center}\includegraphics[width=\linewidth]{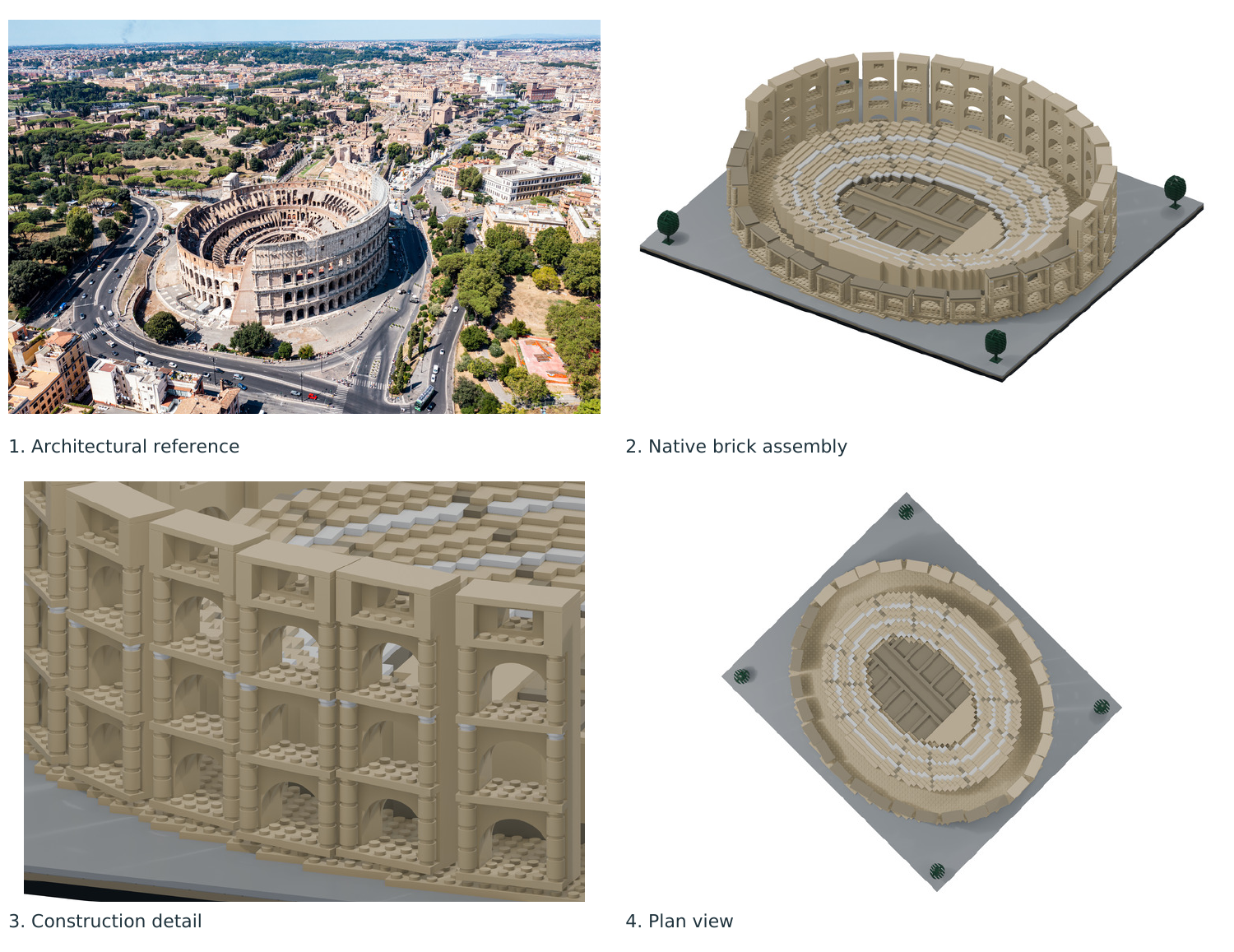}\end{center}
\noindent\textbf{Architecture and abstraction.} Elliptical travertine amphitheatre with three superimposed native-arch orders. Surviving tall northern exterior and lower southern cutaway edge. Upper attic with repeated square openings and projecting pilasters. Exposed hypogeum corridor lattice and a small restored arena patch. Twelve supported elliptical cavea rows and radial stair traces.

Interpretive present-day ruin ensemble: preserved outer arcades and open hypogeum are retained; cavea steps are diagrammatically regularized for legibility.

\noindent\textbf{Construction.} Thirty-two closely spaced six-stud arcade sectors each use genuine 3680/3679 turntable mounts on the stud-grid crepidoma. Native 3307 arches, 3062b pilasters, layered cornices and rectangular attic windows. Cavea follows disjoint stud-grid ellipse bands with complete bonded plate support.

\noindent\textbf{Limitations.} Thirty-two model sectors abstract the actual eighty-arch rhythm; order count and oval silhouette are retained. Densely spaced sectors retain narrow intentional joints; no unsupported glue-like connection is claimed between rotated modules.

\begingroup\footnotesize\raggedright\noindent\textbf{Image credits.} Kasa Fue; \href{https://creativecommons.org/licenses/by-sa/4.0/}{CC BY-SA 4.0}. \href{https://commons.wikimedia.org/wiki/File:Rom\_Colosseum\_Sept\_2021\_1.jpg}{Source}. Reference photographs show the present-day subject; historical superstructures may be interpretive. CAD views show native part geometry.\par\endgroup

\clearpage
\subsection*{16. Panathenaic Stadium · Athens — 1896 Olympic Venue}\label{model:70}
\noindent\textbf{7\,461 parts.} 102.4 $\times$ 51.2 $\times$ 7.0 cm (W $\times$ D $\times$ H). Architectural miniature.

\begin{center}\includegraphics[width=\linewidth]{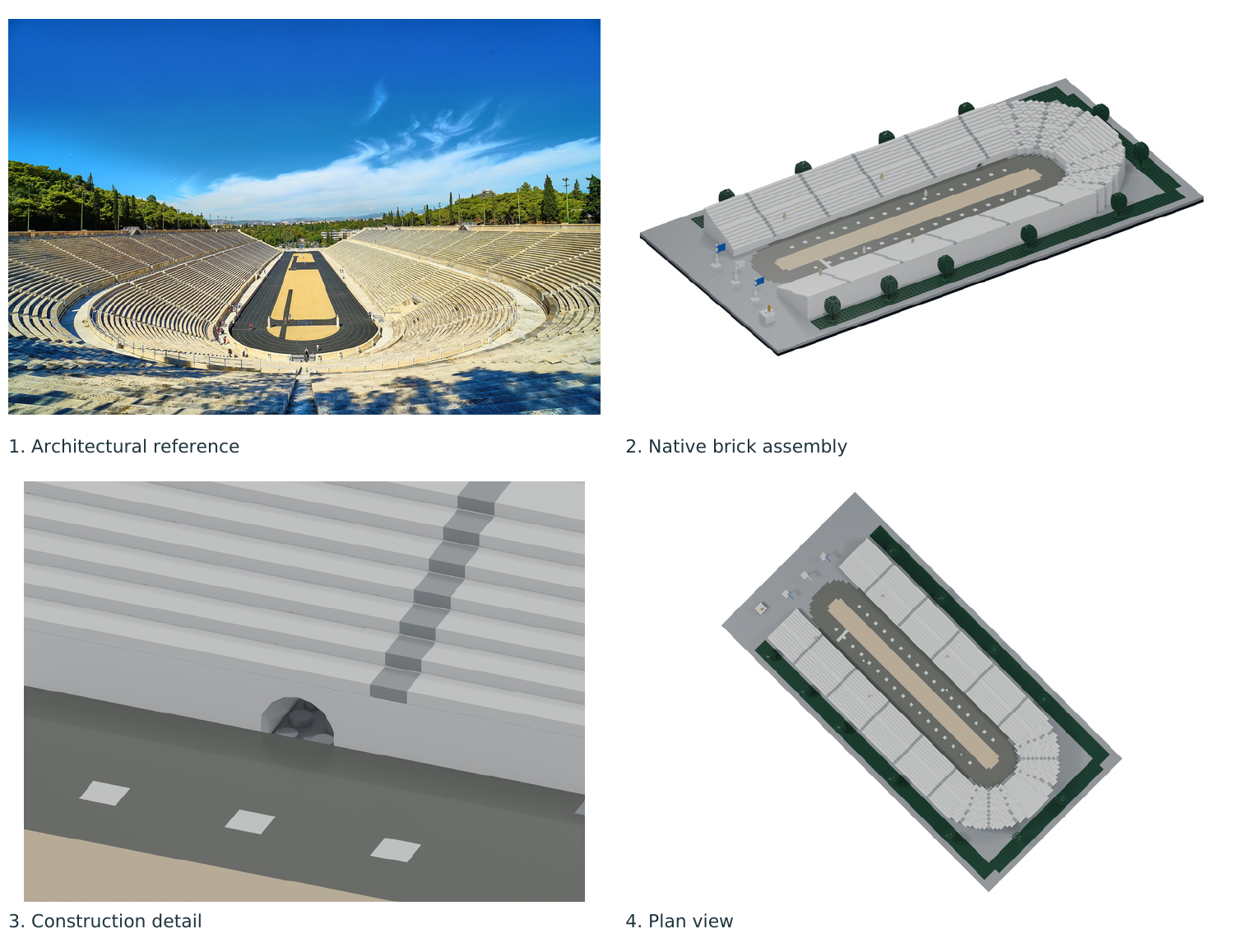}\end{center}
\noindent\emph{Architectural attribution:} \href{https://www.panathenaicstadium.gr/en/sigxrono-stadio-2/}{Anastasios Metaxas} (1896 reconstruction).\par

\noindent\textbf{Architecture and abstraction.} Long, unmistakably open horseshoe of white marble seating. Narrow athletics oval with a pale infield, start/finish trace and tiny runners. Two seating tiers divided by a wide continuous diazoma. Radial and straight stair aisles, a real arched athlete passage and open forecourt. Averoff memorial marker, restrained Greek-color flags and planted Ardittos margins.

Architectural interpretation of the modern restored marble stadium, recognizing its 1896 Olympic identity. Not a literal reconstruction of opening-day equipment or temporary decorations.

\noindent\textbf{Construction.} Fourteen disjoint U-shaped seat bands with bonded native brick/plate support. No rotated seating wedges, floating rows or overlapping radial modules. Native 3659 arch spans a real reserved corridor void.

\noindent\textbf{Limitations.} Seat-row count, track markings and relative widths are compressed; no survey or competition-certified track geometry is claimed. Flags are plain native blue/white symbols, not printed replicas of national or Olympic flags.

\begingroup\footnotesize\raggedright\noindent\textbf{Image credits.} George E. Koronaios; \href{https://creativecommons.org/publicdomain/zero/1.0/}{CC0 1.0}. \href{https://commons.wikimedia.org/wiki/File:The\_Panathenaic\_Stadium\_of\_Athens.jpg}{Source}. Reference photographs show the present-day subject; historical superstructures may be interpretive. CAD views show native part geometry.\par\endgroup

\clearpage
\subsection*{17. Historical Palmyra}\label{model:2}
\noindent\textbf{2\,679 Parts.} 76.80 $\times$ 51.20 $\times$ 9.28 cm (W $\times$ D $\times$ H).

\begin{center}\includegraphics[width=\linewidth]{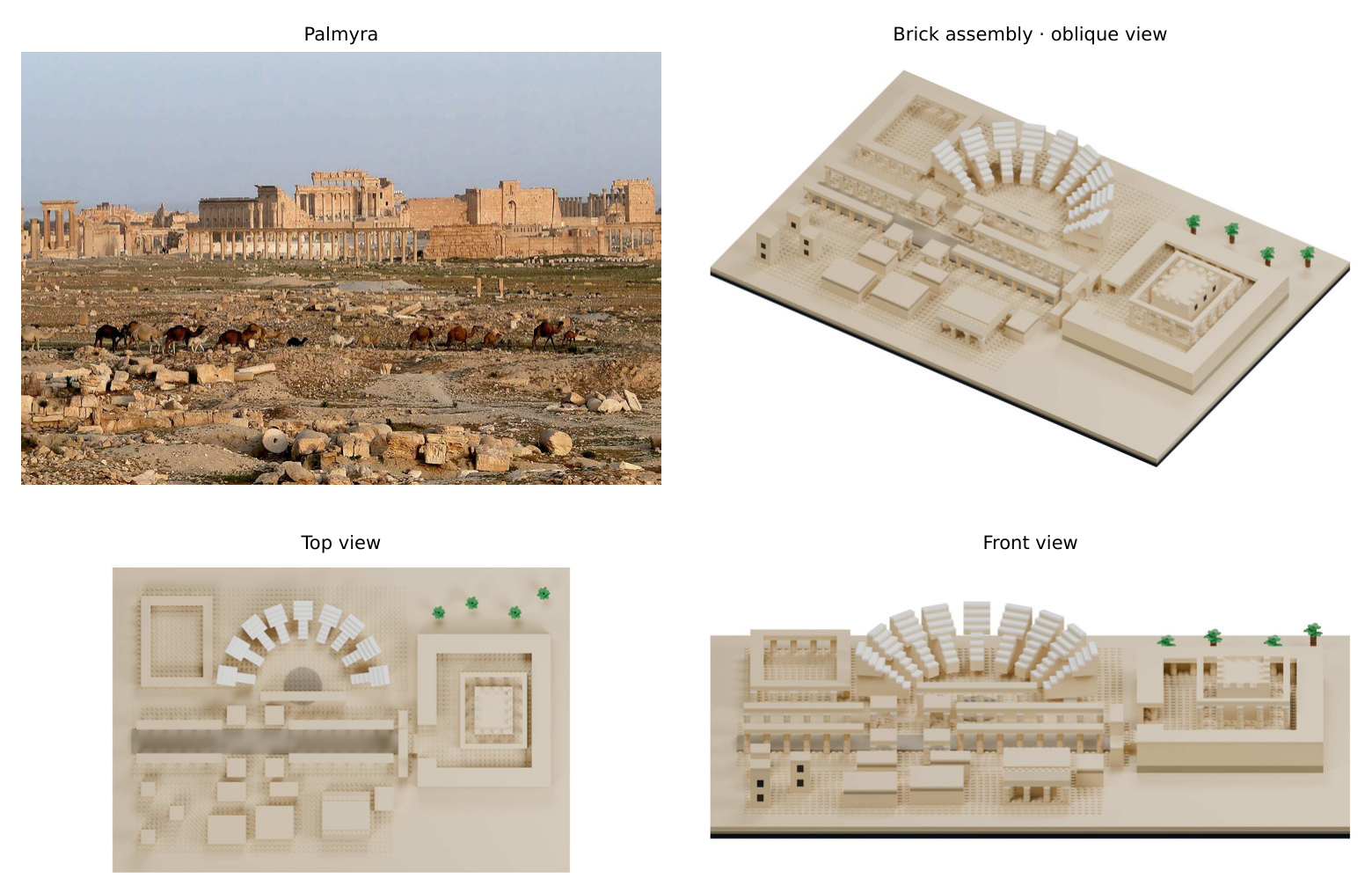}\end{center}
\noindent\textbf{Architecture, Abstraction and Limitations.} Palmyra combines a colonnaded street, tetrapylon, theatre and Sanctuary of Bel in an ancient urban composition. Round-brick columns and nine theatre sectors mounted on turntables convey the contrast between linear and radial spaces. This composite reconstruction straightens the street axis; it represents neither the present ruins nor a city plan from one consistent historical date.

\begingroup\raggedright\noindent\textbf{Construction.} Rotated theatre sectors (catalogue principle 7; parts 3679, 3680). The seating tiers are interpretive. Round-brick columns (catalogue principle 17; part 3062b). A stylized order without exact capitals.\par\endgroup

\noindent\textbf{Reference Scope.} The photograph shows archaeological remains; the model is a composite reconstruction of an intact historical city.

\begingroup\footnotesize\noindent\textbf{Image Credits.} Bernard Gagnon; \href{https://creativecommons.org/licenses/by-sa/3.0}{CC BY-SA 3.0}. \href{https://commons.wikimedia.org/wiki/File:Palmyra\_03.jpg}{Source 1}. CAD views: our agent-generated part assemblies. \par\endgroup

\clearpage
\subsection*{18. Pergamon · Acropolis}\label{model:5}
\noindent\textbf{9\,688 Parts.} 61.28 $\times$ 60.80 $\times$ 18.56 cm (W $\times$ D $\times$ H).

\begin{center}\includegraphics[width=\linewidth]{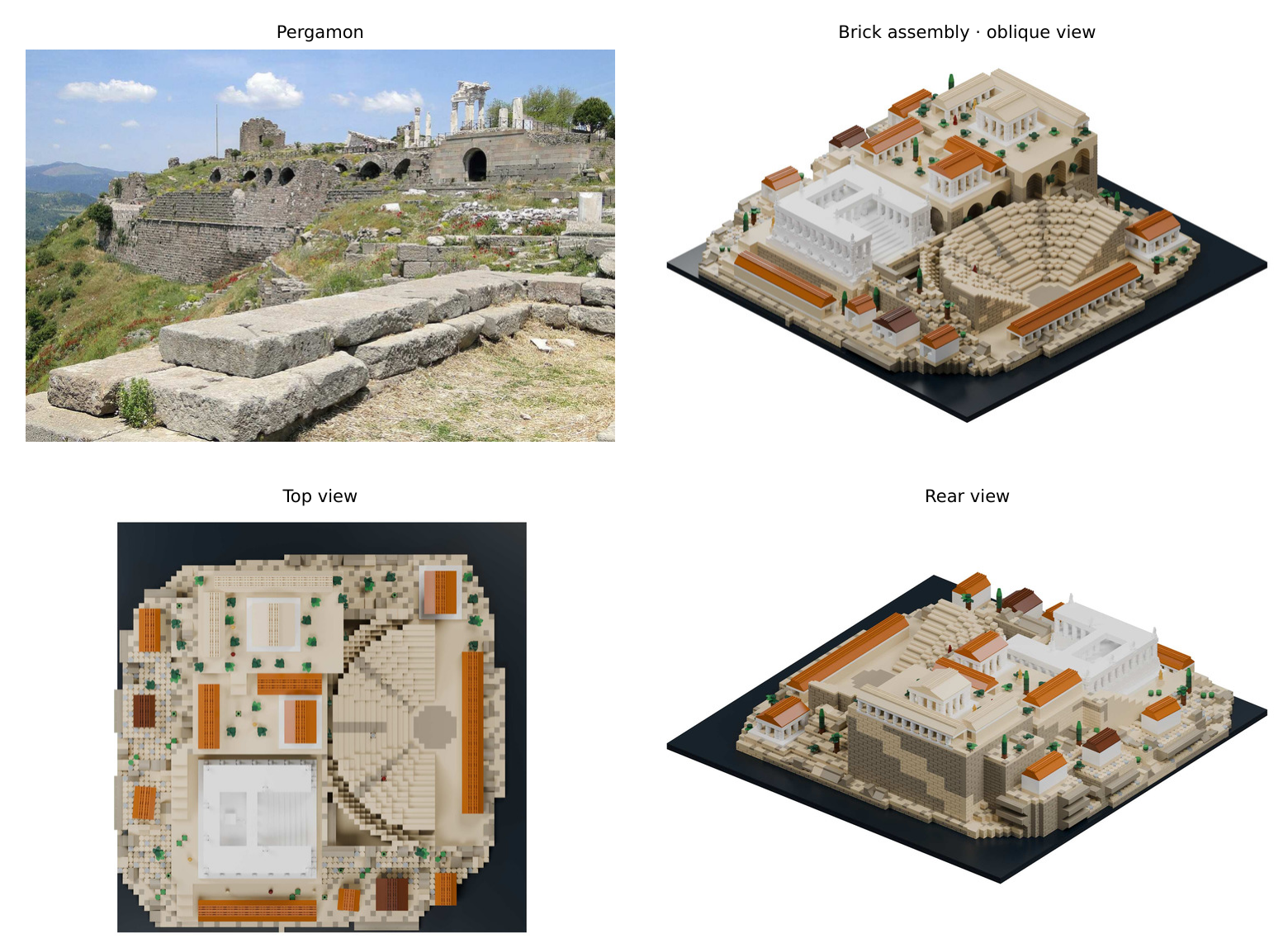}\end{center}
\noindent\textbf{Architecture, Abstraction and Limitations.} Pergamon's acropolis is represented as a terraced ancient city with a hillside theatre, stoas and a prominent altar. In the model, textured masonry bricks, continuous theatre tiers, round-brick columns and rotated house modules connect architecture and hillside. Monuments from different periods, an enlarged altar and compressed heights make this an interpretive city miniature.

\begingroup\raggedright\noindent\textbf{Construction.} Textured terraces and hillside masonry (catalogue principle 14; part 98283). Moulded ashlar texture does not reproduce archaeological masonry bonds. Rotated house modules (parts 3679, 3680). Six turntable pairs position the house modules. Small column orders (parts 3062b, 6141). Proportions are compressed at miniature scale.\par\endgroup

\noindent\textbf{Reference Scope.} The photograph shows present-day ruins; the model is an interpretation combining historical periods.

\begingroup\footnotesize\noindent\textbf{Image Credits.} Adam Jones from Kelowna, BC, Canada; \href{https://creativecommons.org/licenses/by-sa/2.0}{CC BY-SA 2.0}. \href{https://commons.wikimedia.org/wiki/File:Acropolis\_-\_Bergama\_(Pergamon)\_-\_Turkey\_-\_10\_(5747249729).jpg}{Source 1}. CAD views: our agent-generated part assemblies. \par\endgroup

\clearpage
\subsection*{Pergamon · Acropolis -- Construction Details}
\begin{center}\includegraphics[width=\linewidth]{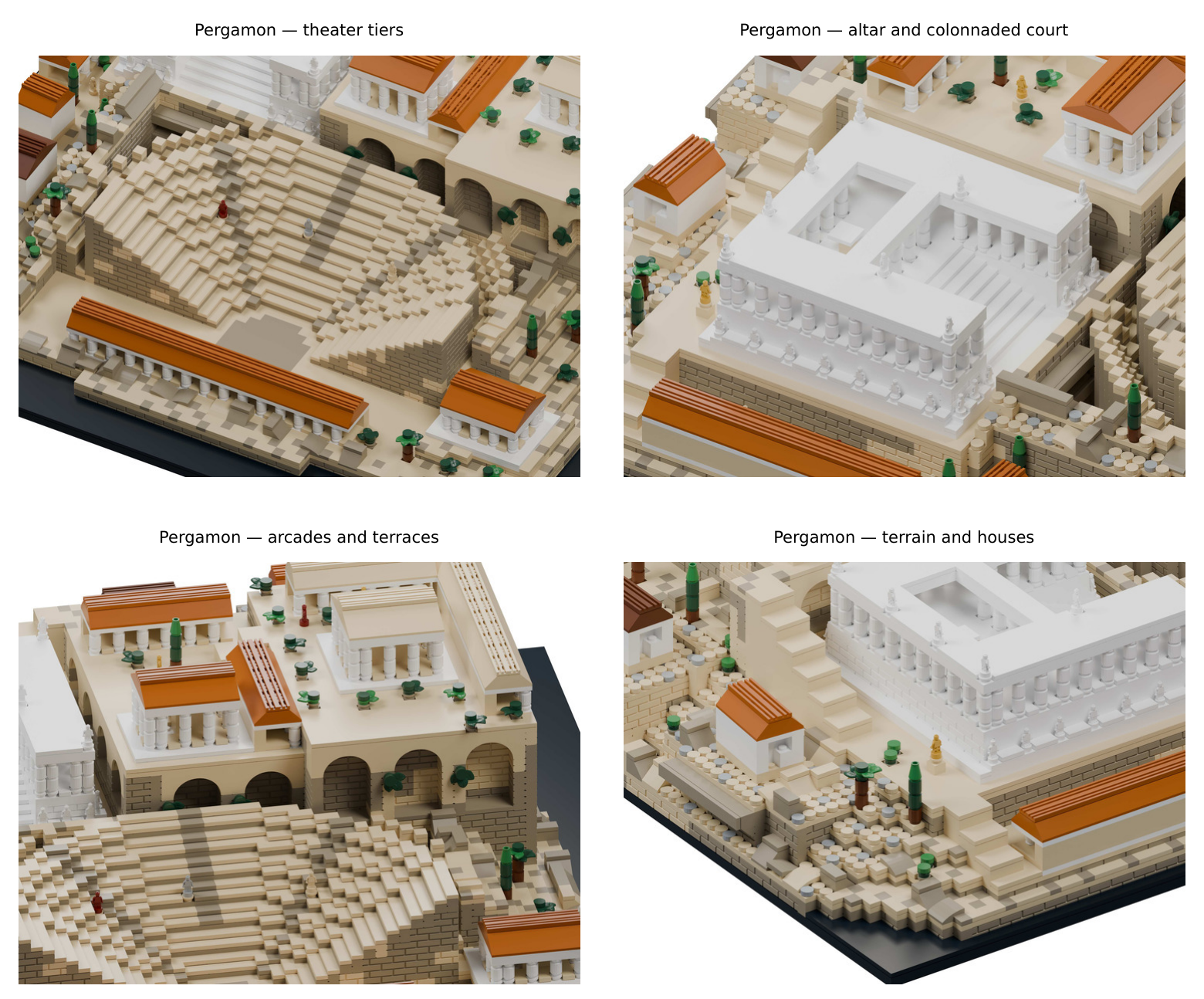}\end{center}
\noindent1. Pergamon -- Theatre Tiers. Close view of the theatre fan and stepped seating tiers.

\noindent2. Pergamon -- Altar and Colonnaded Courtyard. Close view of the existing altar assembly with staircase, colonnade and open courtyard.

\noindent3. Pergamon -- Arcades and Terraces. Oblique detail of the supporting terrace facade and arcades above the theatre.

\noindent4. Pergamon -- Terrain and Houses. Close view of stepped terrain, rock facets and small-scale housing.

\begingroup\footnotesize\noindent\textbf{Image Credits.} CAD views: our agent-generated part assemblies. \par\endgroup

\clearpage
\subsection*{19. Byōdō-in · Phoenix Hall}\label{model:37}
\noindent\textbf{1\,163 Parts.}

\begin{center}\includegraphics[width=\linewidth]{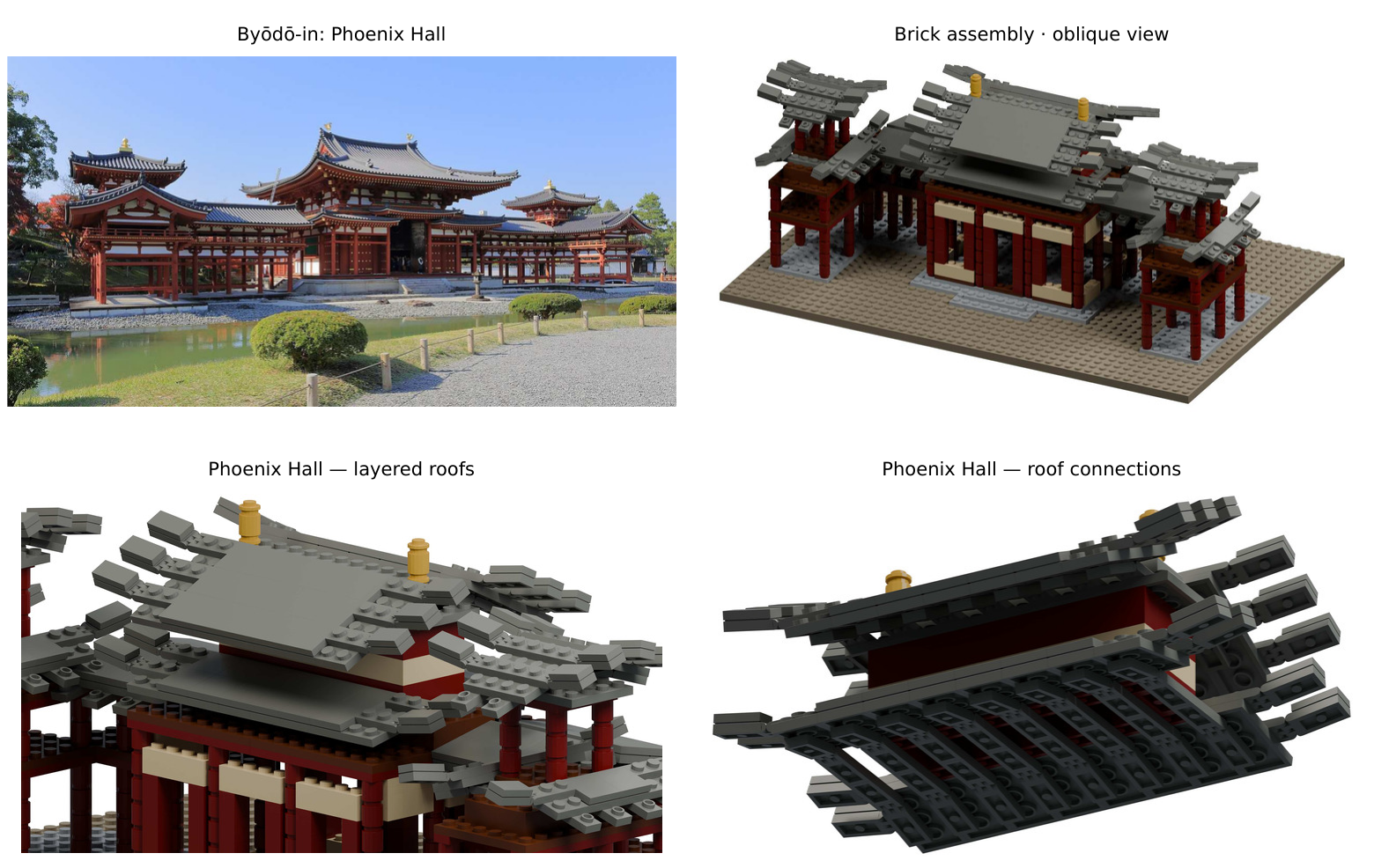}\end{center}
\noindent\textbf{Architecture, Abstraction and Limitations.} Phoenix Hall combines a central hall with extended covered wings and layered curved roof silhouettes. Standard finger hinges incline the roof panels and raise the eave tips, while round-brick columns carry the light galleries. Roof angles are selected model parameters, not surveyed reference angles or physically verified holding configurations.

\begingroup\raggedright\noindent\textbf{Construction.} Inclined roof panels and raised tips (parts 4275a, 4276b). Twenty-six pairs in hall-main and 120 in the complete model; no click locking.\par\endgroup

\noindent1. Phoenix Hall -- Roof Layers. Close view of the actual main and lean-to roof layers, stepped eaves and ridge.

\noindent2. Phoenix Hall -- Roof Connections. Underside construction view with the existing roof layers and intermediate structure isolated. The rest of the building is hidden.

\begingroup\footnotesize\noindent\textbf{Image Credits.} Martin Falbisoner; \href{https://creativecommons.org/licenses/by-sa/4.0}{CC BY-SA 4.0}. \href{https://commons.wikimedia.org/wiki/File:Phoenix\_Hall,\_Byodo-in,\_November\_2016\_-01.jpg}{Source 1}. CAD views: our agent-generated part assemblies. \par\endgroup

\clearpage
\subsection*{20. Córdoba · Double Arcades}\label{model:38}
\noindent\textbf{203 Parts.} 25.60 $\times$ 19.20 $\times$ 16.48 cm (W $\times$ D $\times$ H).

\begin{center}\includegraphics[width=\linewidth]{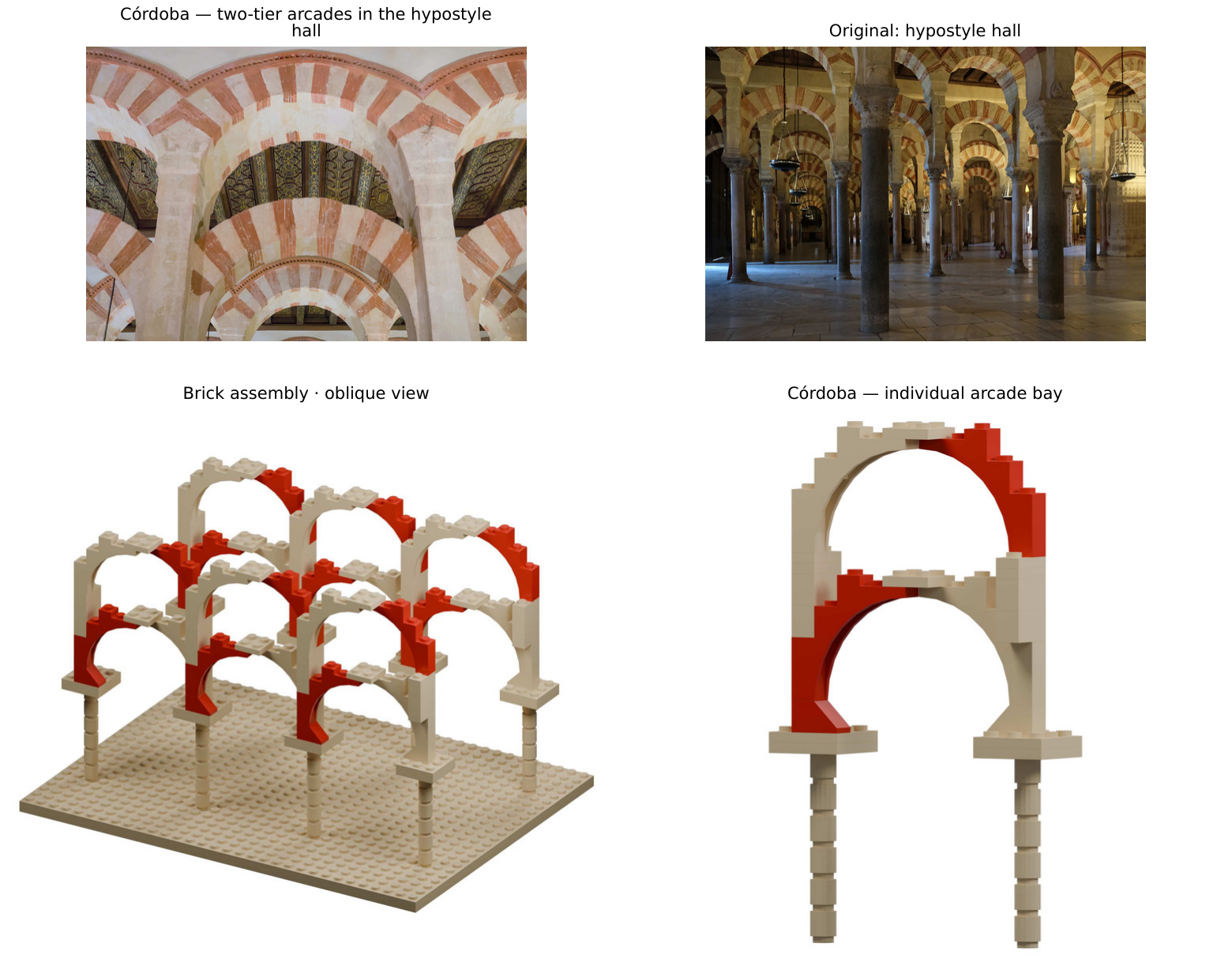}\end{center}
\noindent\textbf{Architecture, Abstraction and Limitations.} The Córdoba study shows two rows, each with three double-height arcade bays. Standard arch halves, contrasting colour segments and round-brick columns produce open double arcades. Broad colour blocks replace individual voussoirs, and spatial repetition is limited to a small hall fragment.

\begingroup\raggedright\noindent\textbf{Construction.} Standard open double arcades (part 2339). Twenty-four arch halves in two rows; colour segments are strongly coarsened.\par\endgroup

\noindent\textbf{Double-Arcade Joint}. The isolated bay reveals the lower horseshoe opening, upper arch and shared pier. The offset levels and alternating colours are visible without repeating the complete assembly.

\begingroup\footnotesize\noindent\textbf{Image Credits.} Benjamin Smith; \href{https://creativecommons.org/licenses/by-sa/4.0}{CC BY-SA 4.0}. \href{https://commons.wikimedia.org/wiki/File:C\%C3\%B3rdoba\_-\_Mezquita-Catedral\_-\_Interior\_-\_10.jpg}{Source 1}. kallerna; \href{https://creativecommons.org/licenses/by-sa/4.0/}{CC BY-SA 4.0}. \href{https://commons.wikimedia.org/wiki/File:Mezquita-catedral\_de\_C\%C3\%B3rdoba\_interior\_1.jpg}{Source 2}. CAD views: our agent-generated part assemblies. \par\endgroup

\clearpage
\subsection*{21. Biete Ghiorgis, Lalibela}\label{model:92}
\noindent\textbf{2\,250 parts.} 51.2 $\times$ 51.2 $\times$ 8.6 cm (W $\times$ D $\times$ H). Ethiopian medieval rock-hewn sacred architecture.

\begin{center}\includegraphics[width=\linewidth]{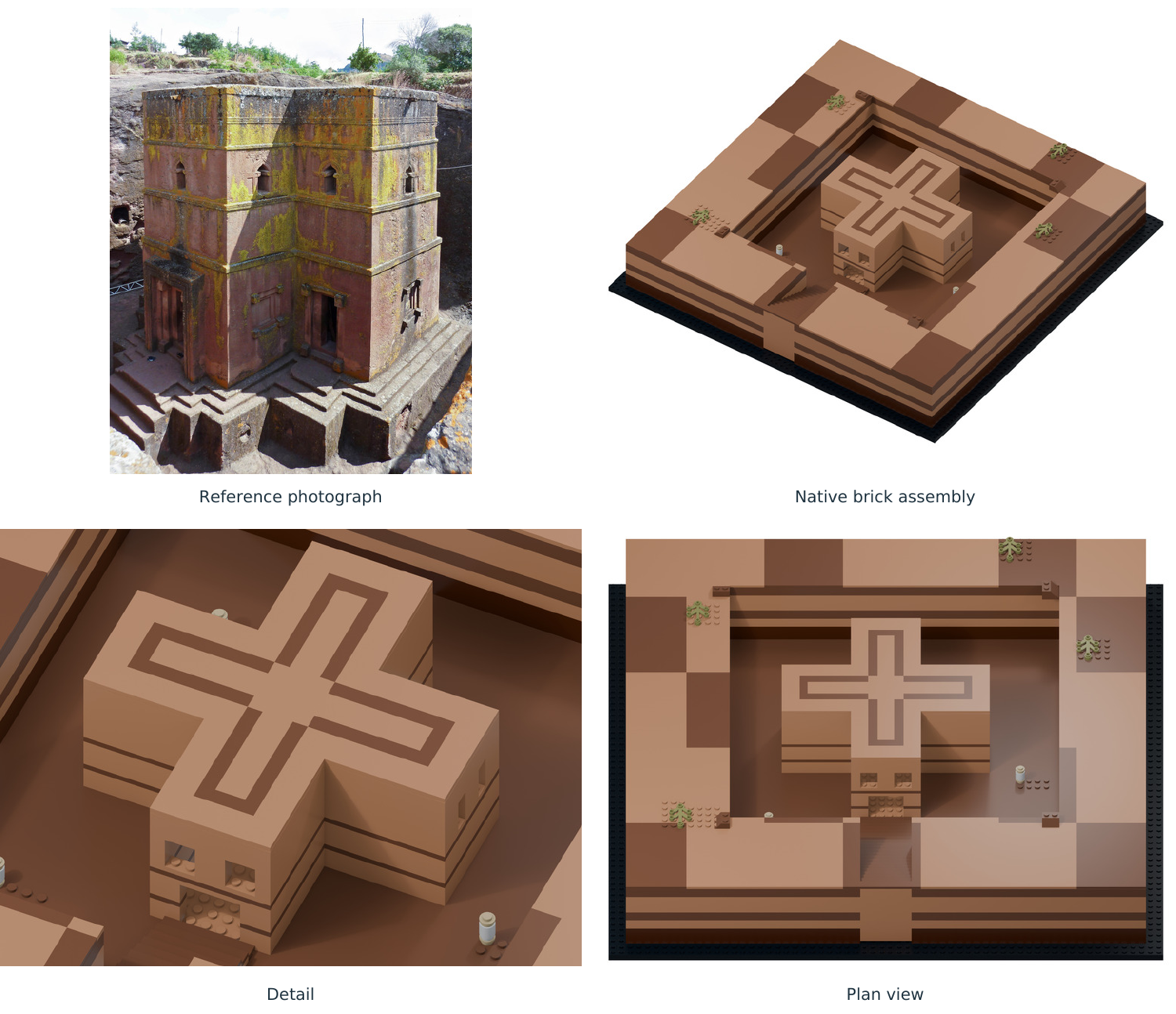}\end{center}
\noindent\textbf{Architecture and abstraction.} A deeply excavated courtyard surrounds an unmistakable cruciform monolith. The roof carries nested cross reliefs and the exterior has narrow high windows. A descending trench, warm red tuff and tiny pilgrims establish the excavation depth.

\noindent\textbf{Construction.} Native large brick terrain courses and open wall shells. Boolean construction on the stud grid forms the cross footprint and courtyard void. Inset tile contours model rock-carved roof reliefs.

\noindent\textbf{Reference inputs.} UNESCO description of monolithic excavation and Biete Ghiorgis cruciform plan. Licensed aerial and oblique reference photographs show the courtyard void, nested roof crosses, surface color and window pattern. \href{https://whc.unesco.org/en/list/18/}{Source 1}. \href{https://whc.unesco.org/en/activities/160/}{Source 2}. 

\noindent\textbf{Limitations.} The access trench is compressed and repositioned to make excavation legible from the display front. Roof relief is stepped at stud scale and interior decoration is omitted. This is a digital construction candidate; specialty connection and stability checks remain bounded.

\begingroup\footnotesize\raggedright\noindent\textbf{Image credit.} Bernard Gagnon; \href{https://creativecommons.org/licenses/by-sa/3.0}{CC BY-SA 3.0}. \href{https://commons.wikimedia.org/wiki/File:Bete\_Giyorgis\_03.jpg}{Photograph source}. Proportional resizing; no scene alteration. CAD panels show native part geometry.\par\endgroup

\clearpage
\subsection*{22. Speyer Cathedral · Eastern Group}\label{model:39}
\noindent\textbf{693 Parts.} 25.60 $\times$ 25.60 $\times$ 22.24 cm (W $\times$ D $\times$ H).

\begin{center}\includegraphics[width=\linewidth]{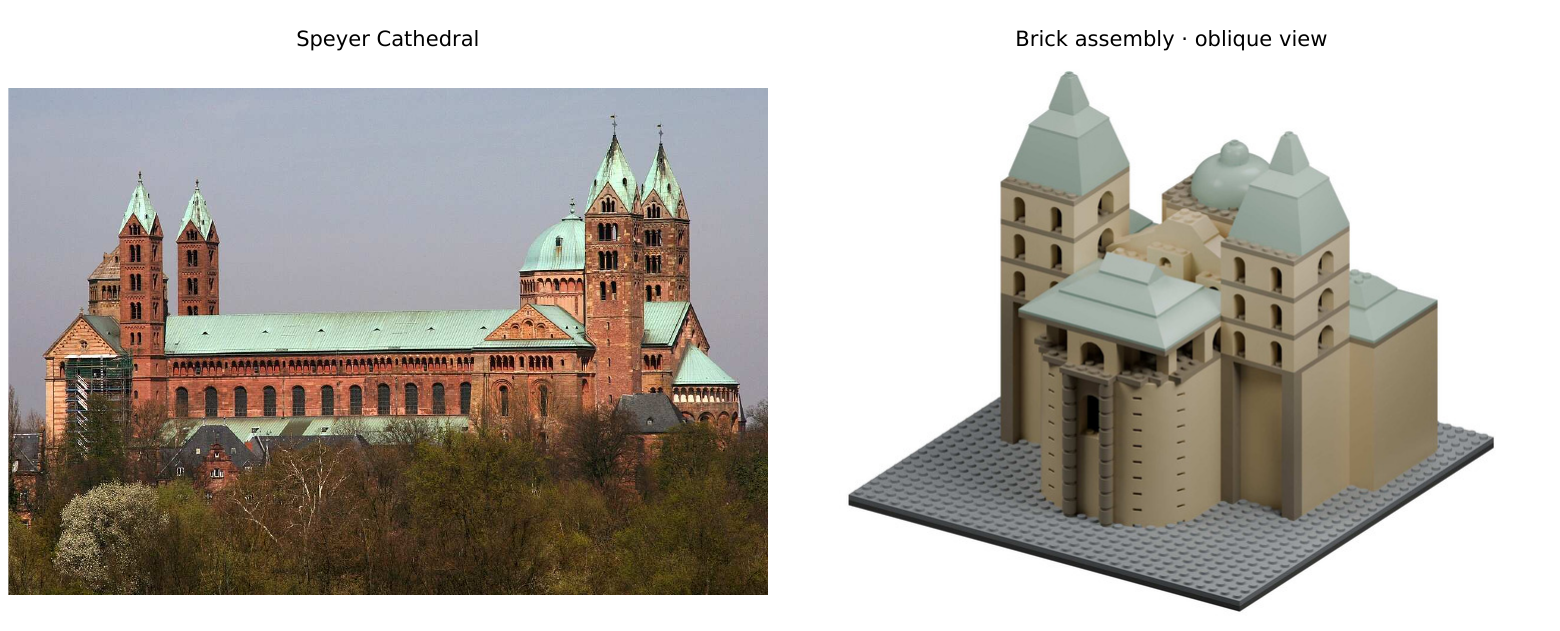}\end{center}
\noindent\textbf{Architecture, Abstraction and Limitations.} Speyer's Romanesque eastern group is articulated through its apse, dwarf gallery, eastern towers and crossing. Standard curved wall bricks, exposed round-arch pieces and differently inclined roof slopes differentiate these volumes. The fragment simplifies curvature, roof junctions and tower articulation. Its nave is substantially shorter than that of the original cathedral. The round-arch rhythm, apse and tower group remain recognizable, but correct stylistic cues do not imply correct overall proportions.

\begingroup\raggedright\noindent\textbf{Construction.} Standard curved apse walls (part 48092). Eighteen curved wall pieces, explicitly not a hinge polygon. Round-arched dwarf gallery (part 3659). Five arch bricks provide an open profile rather than black window symbols.\par\endgroup

\noindent\textbf{Reference Scope.} An overall or side view rather than a direct view of the eastern group.

\begingroup\footnotesize\noindent\textbf{Image Credits.} Sail over; \href{https://creativecommons.org/licenses/by-sa/3.0}{CC BY-SA 3.0}. \href{https://commons.wikimedia.org/wiki/File:Speyer\_dom\_11.jpg}{Source 1}. CAD views: our agent-generated part assemblies. \par\endgroup

\clearpage
\subsection*{23. Chartres Cathedral}\label{model:40}
\noindent\textbf{709 Parts.} 25.60 $\times$ 16.00 $\times$ 31.20 cm (W $\times$ D $\times$ H).

\begin{center}\includegraphics[width=\linewidth]{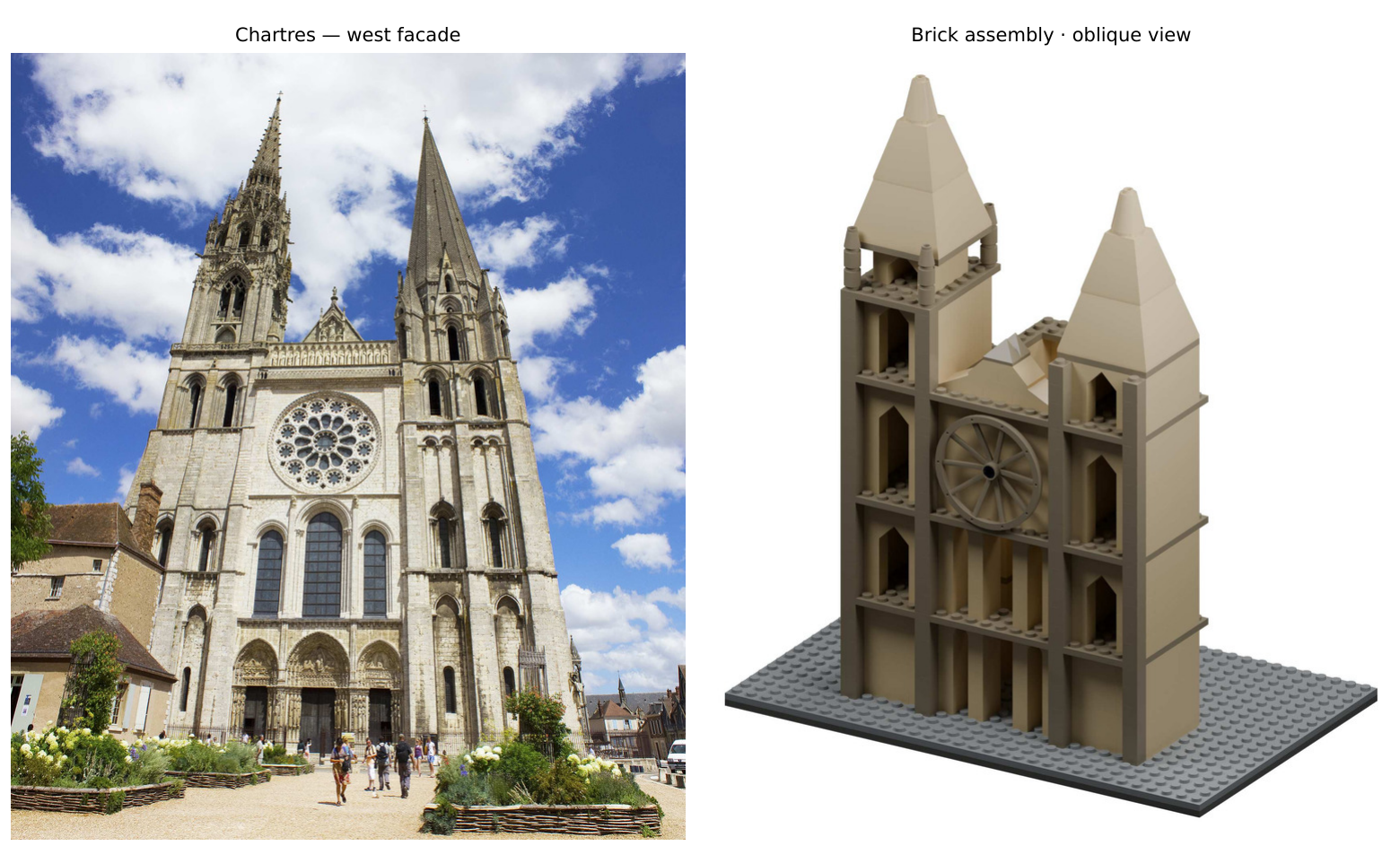}\end{center}
\noindent\emph{Architectural attribution:} \href{https://www.cathedrale-chartres.org/en/cathedrale/monument/an-exceptional-place/tour-of-the-choir/}{Jehan de Beauce} (north spire).\par

\noindent\textbf{Architecture, Abstraction and Limitations.} Chartres Cathedral's west facade is defined by three portals, a window group, a rose window and dissimilar towers. A wheel insert mounted on a Technic pin symbolizes the rose between actual openings and sloped pieces. Coarse tracery and similarly shaped pointed caps convey the historical differentiation of the towers only partially.

\begingroup\raggedright\noindent\textbf{Construction.} Pin-mounted rose-window insert (parts 2780, 33212). Repurposed shaped pieces rather than exact Gothic tracery. Differentiated spires (parts 3685, 3684a, 3942c). Most differentiation lies in the lower structures; the similar caps remain a limitation.\par\endgroup

\begingroup\footnotesize\noindent\textbf{Image Credits.} Dcconsta; \href{https://creativecommons.org/licenses/by-sa/3.0}{CC BY-SA 3.0}. \href{https://commons.wikimedia.org/wiki/File:Chartres\_cathedral\_(West\_fa\%C3\%A7ade).jpg}{Source 1}. CAD views: our agent-generated part assemblies. \par\endgroup

\clearpage
\subsection*{24. Cologne Cathedral}\label{model:11}
\noindent\textbf{7\,247 Parts.} 44.80 $\times$ 67.20 $\times$ 65.76 cm (W $\times$ D $\times$ H).

\begin{center}\includegraphics[width=\linewidth]{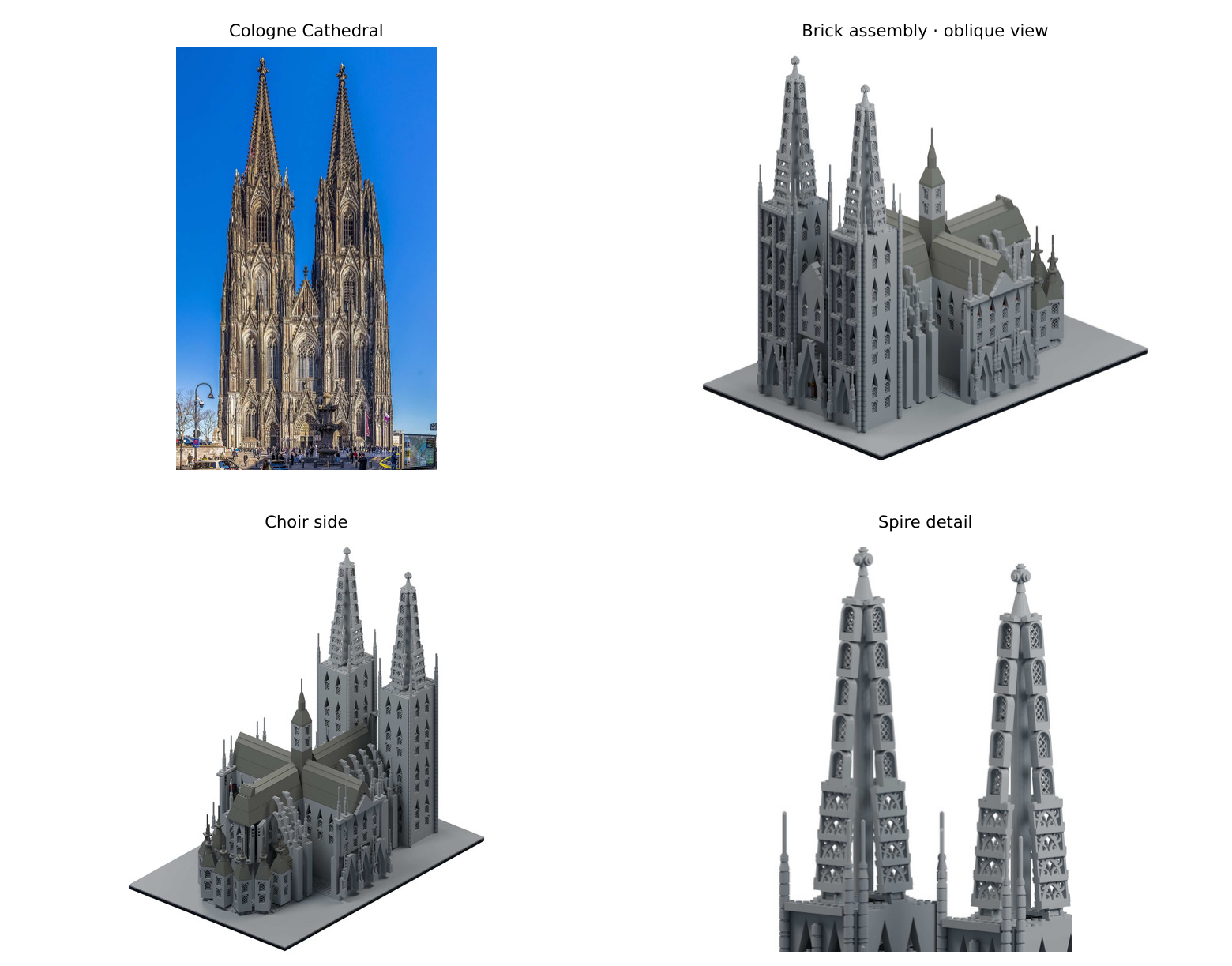}\end{center}
\noindent\emph{Architectural attribution:} \href{https://www.koelner-dom.de/erleben/geschichte}{Master Gerhard} (medieval design); Ernst Friedrich Zwirner and Richard Voigtel (nineteenth-century completion).\par

\noindent\textbf{Architecture, Abstraction and Limitations.} Cologne Cathedral is characterized by twin towers, openwork spires, lancet openings and a stepped ring of buttresses. The 7247-part model uses pointed-arch pieces and eight inclined lattice panels on roof hinges. The open silhouette is explicitly constructed, although spire-angle retention and physical stiffness have not been established.

\begingroup\raggedright\noindent\textbf{Construction.} Inclined lattice spire panels (parts 3937, 3938, 30046, 30044). Geometric poses; locking and stiffness remain unverified.\par\endgroup

\begingroup\footnotesize\noindent\textbf{Image Credits.} © Raimond Spekking / CC BY-SA 4.0 (via Wikimedia Commons); \href{https://creativecommons.org/licenses/by-sa/4.0}{CC BY-SA 4.0}. \href{https://commons.wikimedia.org/wiki/File:K\%C3\%B6lner\_Dom\_-\_Westfassade\_2022\_ohne\_Ger\%C3\%BCst-0968\_b.jpg}{Source 1}. CAD views: our agent-generated part assemblies. \par\endgroup

\clearpage
\subsection*{Cologne Cathedral -- Construction Details}
\begin{center}\includegraphics[width=\linewidth]{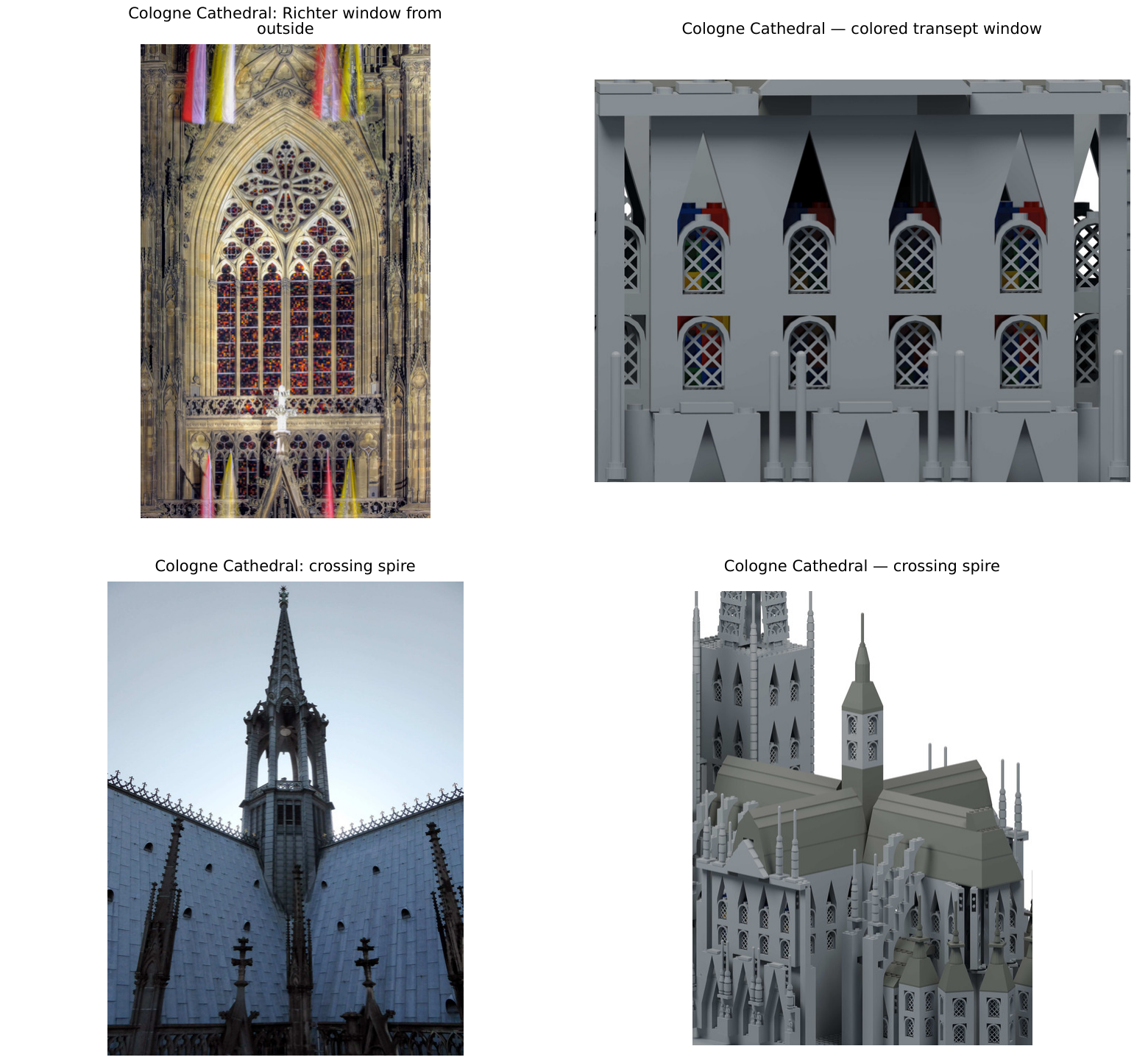}\end{center}

\noindent1. Cologne Cathedral -- Coloured Transept Window. Close view of the 48 existing transparent 1\(\times\)1 bricks in four colours behind the grey transept tracery.

\noindent2. Cologne Cathedral -- Crossing Spire. Close view of the distinct crossing spire and its junction with the intersecting roofs.

\begingroup\footnotesize\noindent\textbf{Image Credits.} © Raimond Spekking / CC BY-SA 4.0 (via Wikimedia Commons); \href{https://creativecommons.org/licenses/by-sa/4.0}{CC BY-SA 4.0}. \href{https://commons.wikimedia.org/wiki/File:K\%C3\%B6lner\_Dom\_-\_Richterfenster\_an\_der\_S\%C3\%BCdseite\_bei\_Nacht\_(7264-66).jpg}{Source 1}. Artwork: Gerhard Richter, Cathedral Window (2007). © 1971markus@wikipedia.de; \href{https://creativecommons.org/licenses/by-sa/4.0}{CC BY-SA 4.0}. \href{https://commons.wikimedia.org/wiki/File:K\%C3\%B6lner\_Dom\_-\_Vierungsturm.jpg}{Source 2}. CAD views: our agent-generated part assemblies. \par\endgroup

\clearpage
\subsection*{25. Regensburg Cathedral}\label{model:77}
\noindent\textbf{7\,298 parts.} 57.6 $\times$ 89.6 $\times$ 72.2 cm (W $\times$ D $\times$ H). French-influenced High Gothic cathedral with nineteenth-century completion of its twin west spires.

\begin{center}\includegraphics[width=\linewidth]{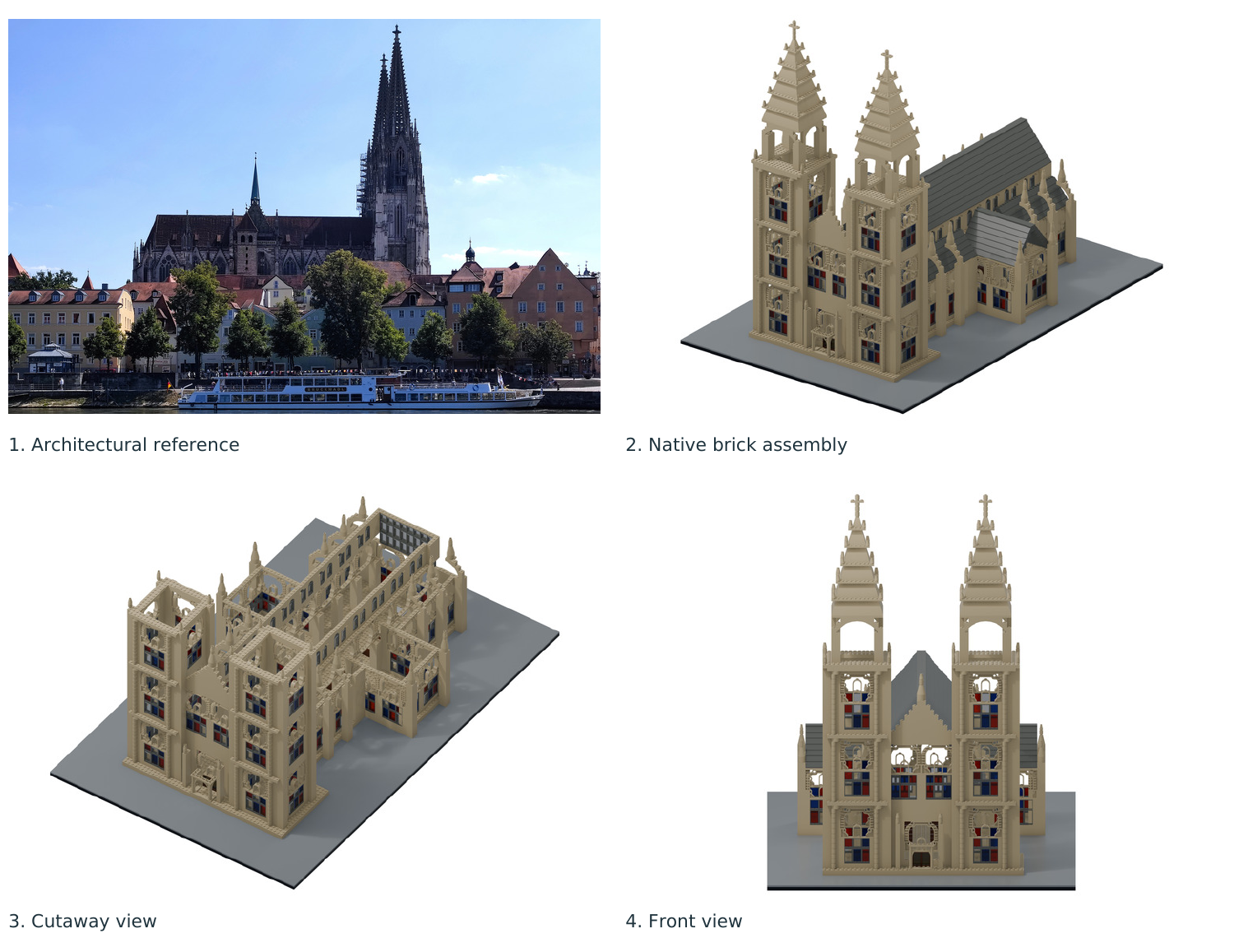}\end{center}
\noindent\textbf{Architecture and abstraction.} Twin tall spires with open belfries and solid stepped slope shells, collars and corner finials. Recessed western portal, paired traceried central lights and high gable. Cruciform nave, low aisles, deep eastern choir and projecting transept. Genuine transparent coloured window inserts, inner arcades and pews.

\noindent\textbf{Construction.} Native tall pointed arch element 30528, ornamented Gothic portal 30613 and flying arch 2339. Three-dimensional slope shells, stud-supported collars and corner crockets above hollow belfry stages. Stud-connected brick crosses and annular tower diaphragms.

\noindent\textbf{Limitations.} The solid stepped helms approximate the original open stone tracery through slope shells, collars and corner finials; they do not reproduce its openwork. The polygonal eastern termination is compressed to a squared choir in the model. Physical assembly and load capacity remain untested.

\begingroup\footnotesize\raggedright\noindent\textbf{Image credits.} Helmlechner; \href{https://creativecommons.org/publicdomain/zero/1.0/}{CC0 1.0}. \href{https://commons.wikimedia.org/wiki/File:Regensburger\_Dom\_002.jpg}{Source}. CAD views show native part geometry.\par\endgroup

\clearpage
\subsection*{26. Lucca Cathedral -- San Martino}\label{model:62}
\noindent\textbf{3\,050 Parts.} Complete native assembly, including landscape and supports.
\begin{center}\includegraphics[width=\linewidth]{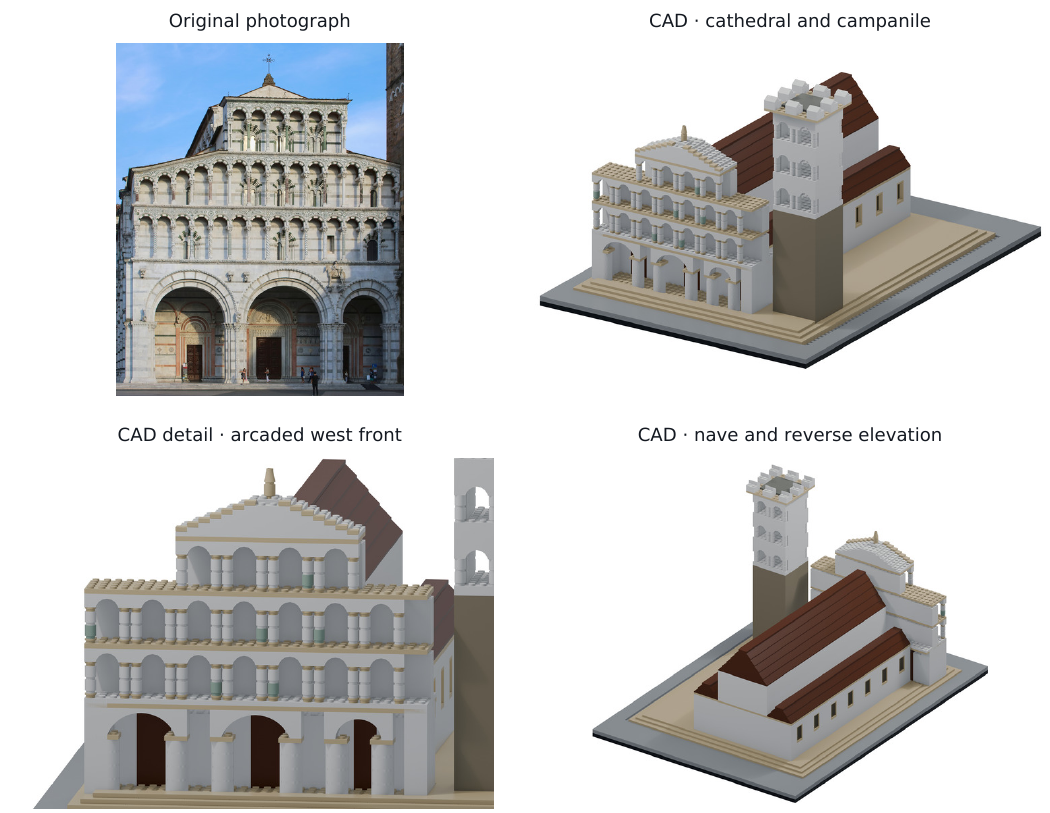}\end{center}
\noindent\emph{Architectural attribution:} \href{https://www.treccani.it/enciclopedia/guidetto\_\%28Dizionario-Biografico\%29/}{Guidetto} (1204 facade).\par

\noindent\textbf{Architecture and construction.} Lucca Cathedral's west front combines two broad portico arches with a narrower bay beside the campanile. Three stepped tiers of small colonnades, pale stone and green accents establish the facade's layered rhythm. Real openings separate columns from the wall behind them. A darker lower tower and pale belfry contrast with the long terracotta-roofed nave, using native arches, round columns, layered brick courses and supported slope courses.

\noindent\textbf{Abstraction and limitations.} Column patterns and marble inlay are abstracted rather than copied element by element. The reference photograph illustrates the facade, while architectural descriptions informed the whole church. Interior chapels, tombs and sanctuary furnishings are omitted. The connected digital assembly remains a design candidate and has not been physically built or tested.

\begingroup\footnotesize\raggedright\noindent\textbf{Image credits.} Ingo Mehling; \href{https://creativecommons.org/licenses/by-sa/4.0/}{CC BY-SA 4.0}. \href{https://commons.wikimedia.org/wiki/File:Lucca\_-\_Cathedral\_-\_Front.jpg}{Source}. Photograph shown in full. CAD views: our agent-generated native-part assembly. Different views need not share a display scale.\par\endgroup

\clearpage
\subsection*{27. Saint Basil's Cathedral, Moscow}\label{model:100}
\noindent\textbf{8\,925 parts.} 57.6 $\times$ 57.6 $\times$ 37.9 cm (W $\times$ D $\times$ H). Russian sixteenth-century ecclesiastical architecture with a central tent church and individually patterned onion-domed chapels.

\begin{center}\includegraphics[width=\linewidth]{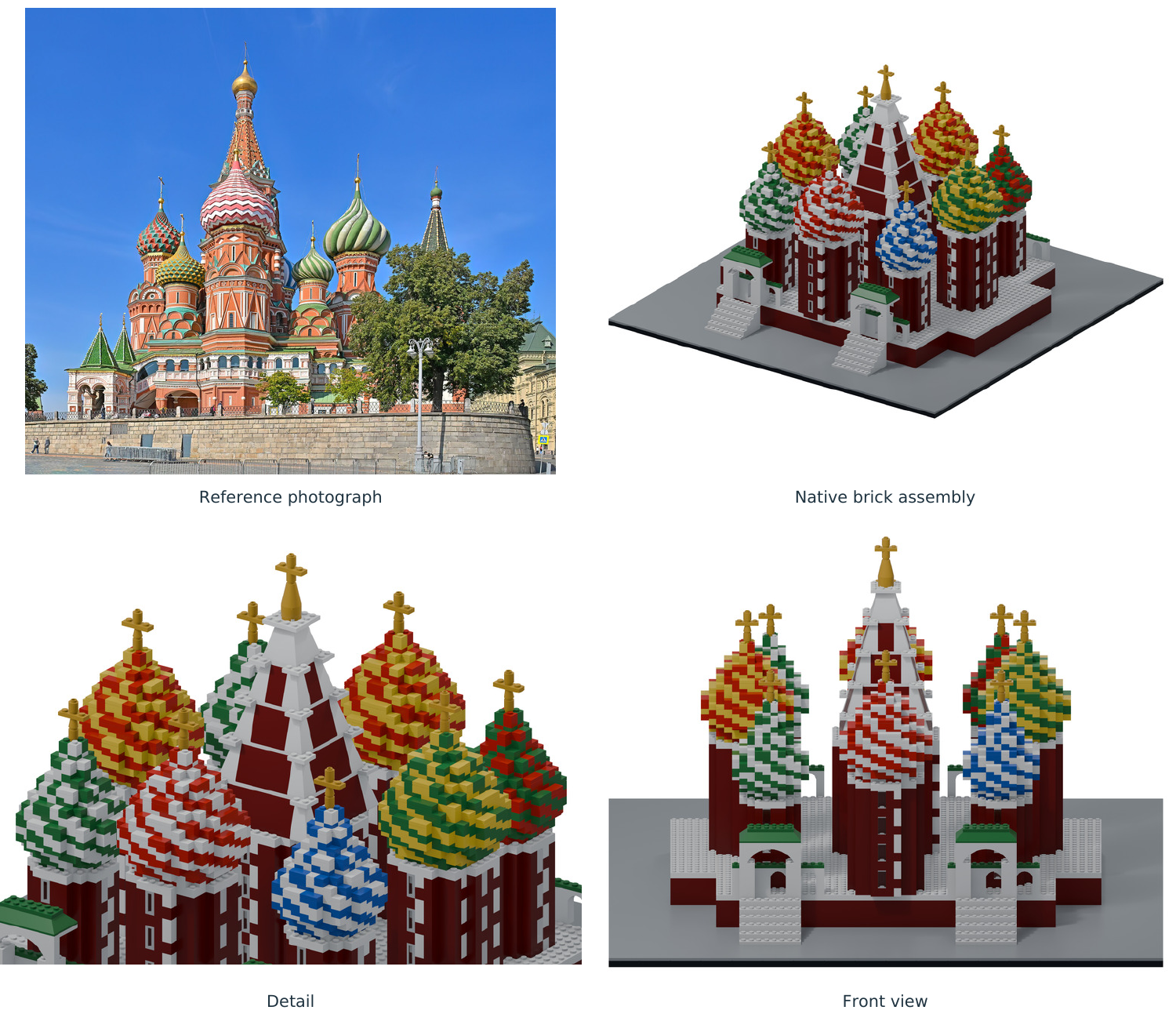}\end{center}
\noindent\textbf{Architecture and abstraction.} Nine distinct chapel masses rise from a shared red-and-white podium. Eight individually patterned onion domes surround a much taller tent spire. Ceremonial white staircases, arched galleries and contrasting green rooflets.

\noindent\textbf{Construction.} Hollow circular stud-grid wall shells and native transparent window bricks. Layered hollow onion shells with varying radius and real colored parts. Tall steep-slope corner and side pieces for the central tent.

\noindent\textbf{Reference inputs.} The State Historical Museum explains the nine original churches, central tent, galleries and polychrome architecture. Licensed oblique photographs establish the asymmetric dome colors and central spire hierarchy. \href{https://en.shm.ru/museum/hvb/}{Source 1}. \href{https://shm.ru/arkhitektura-i-zhivopis-pokrovskogo-sobora/}{Source 2}. 

\noindent\textbf{Limitations.} Polychrome dome patterns are scale-dependent approximations rather than identical ornament maps. The nine-chapel core is emphasized; later ancillary chapels and the separate bell tower are compressed out. Some ornamental ledges require physical fit review; no physical stability certification is claimed.

\begingroup\footnotesize\raggedright\noindent\textbf{Image credit.} Yuri D. K.; \href{https://creativecommons.org/licenses/by/4.0}{CC BY 4.0}. \href{https://commons.wikimedia.org/wiki/File:Moscow\_-\_2025\_-\_Daytime\_view\_of\_St.\_Basil\%27s\_Cathedral\_from\_Vasilyevsky\_Spusk.jpg}{Photograph source}. Proportional resizing; no scene alteration. CAD panels show native part geometry.\par\endgroup

\clearpage
\subsection*{28. Quibdó - Cathedral of Saint Francis of Assisi}\label{model:60}
\noindent\textbf{2\,801 Parts.} Complete native assembly, including landscape and supports.
\begin{center}\includegraphics[width=\linewidth]{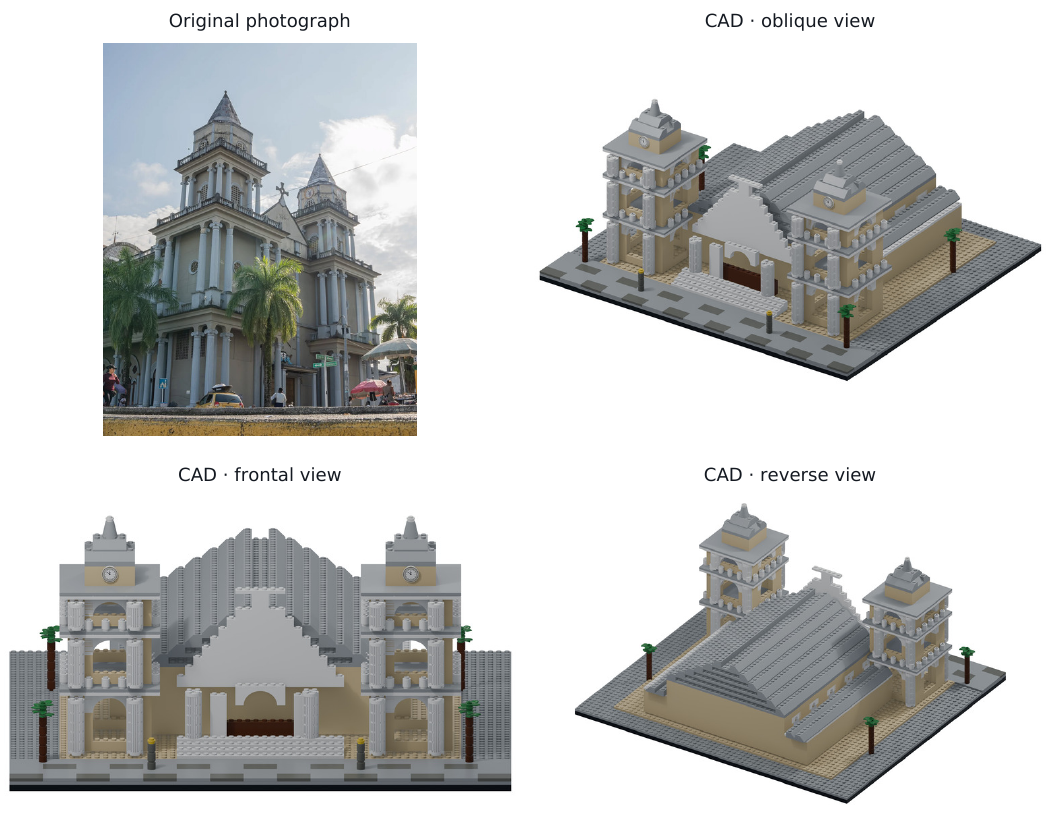}\end{center}
\noindent\textbf{Architecture and construction.} Quibdó's Cathedral of Saint Francis of Assisi is recognized through paired tiered bell towers, projecting balcony cornices and a central pediment and cross. Fluted native columns, real arches and open tower bays provide depth in the white facade. Grey pointed spires, printed clock motifs and a pitched nave roof complete the silhouette, with aisles, palms and a paved forecourt forming its immediate setting.

\noindent\textbf{Abstraction and limitations.} This is a photograph-led architectural interpretation, not a measured survey. Nave depth and the rear elevation are schematic. Railing spacing and column fluting are enlarged for readability, while the clock uses a generic installed print. Cross-bonded masonry and native roof slopes retain unscaled part geometry; physical stability and element-colour availability remain untested.

\begingroup\footnotesize\raggedright\noindent\textbf{Image credits.} Danialejo16; \href{https://creativecommons.org/licenses/by/4.0/}{CC BY 4.0}. \href{https://commons.wikimedia.org/wiki/File:Catedral\_de\_San\_Francisco\_de\_As\%C3\%ADs\_(Quibd\%C3\%B3).jpg}{Source}. Photograph shown in full. CAD views: our agent-generated native-part assembly. Different views need not share a display scale.\par\endgroup

\clearpage
\subsection*{29. Las Lajas Sanctuary -- Neo-Gothic Church across a Gorge}\label{model:61}
\noindent\textbf{4\,060 Parts.} Complete native assembly, including landscape and supports.
\begin{center}\includegraphics[width=\linewidth]{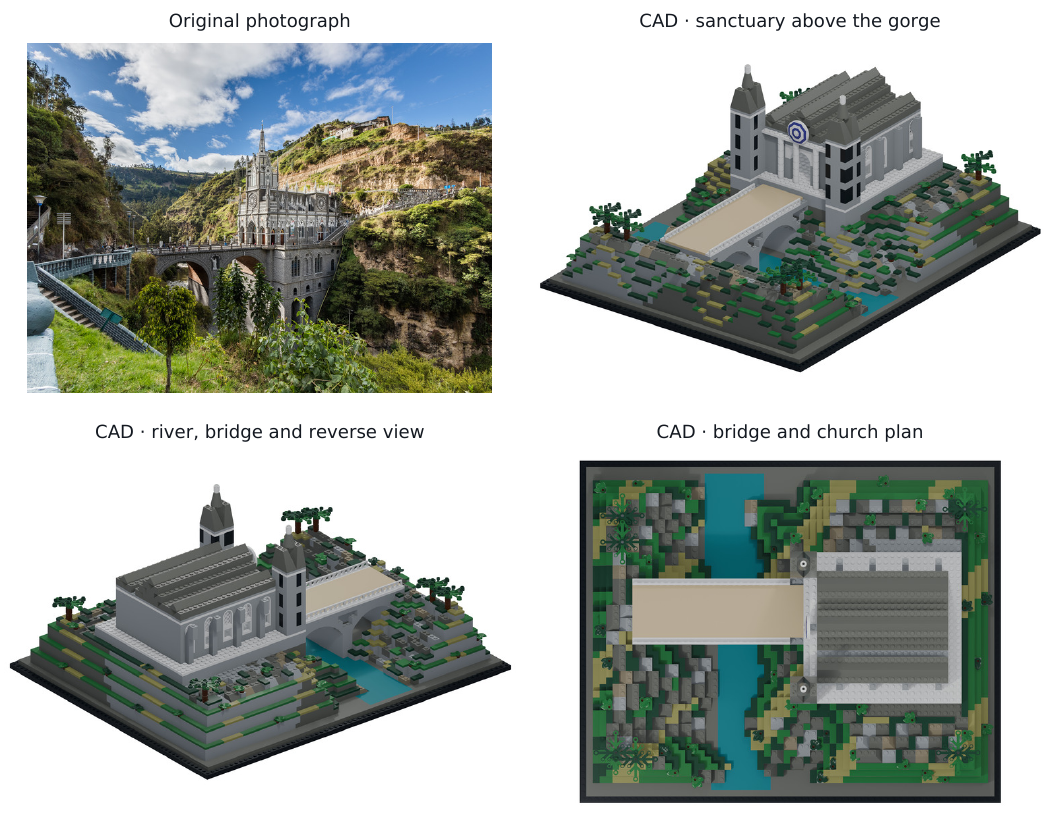}\end{center}
\noindent\textbf{Architecture and construction.} Las Lajas Sanctuary spans a steep green gorge with an elevated bridge approach beneath the church. Twin Gothic towers, tall grey spires, layered roofs and repeated buttresses identify the building above the landscape. Native long arches form genuine openings over the river and connect to staggered deck plates. Round columns and a side-mounted circular window articulate the facade, while tall roof slopes define the spires.

\noindent\textbf{Abstraction and limitations.} Canyon depth, bridge length and nave proportions are compressed into an exterior interpretation. The rock-face altar and church interior are absent. Native columns, slopes and window relief abstract intricate Gothic tracery and carving. The tall composition requires physical connection and stability review, particularly at the bridge piers and spires.

\begingroup\footnotesize\raggedright\noindent\textbf{Image credits.} Diego Delso, delso.photo; \href{https://creativecommons.org/licenses/by-sa/4.0/}{CC BY-SA 4.0}. \href{https://commons.wikimedia.org/wiki/File:Santuario\_de\_Las\_Lajas\%2C\_Ipiales\%2C\_Colombia\%2C\_2015-07-21\%2C\_DD\_21-23\_HDR\_alt.jpg}{Source}. Photograph shown in full. CAD views: our agent-generated native-part assembly. Different views need not share a display scale.\par\endgroup

\clearpage
\subsection*{30. Vatican -- Saint Peter's, Piazza and Sistine Chapel}\label{model:53}
\noindent\textbf{2\,795 Parts.} Complete native assembly, including landscape and supports.
\begin{center}\includegraphics[width=\linewidth]{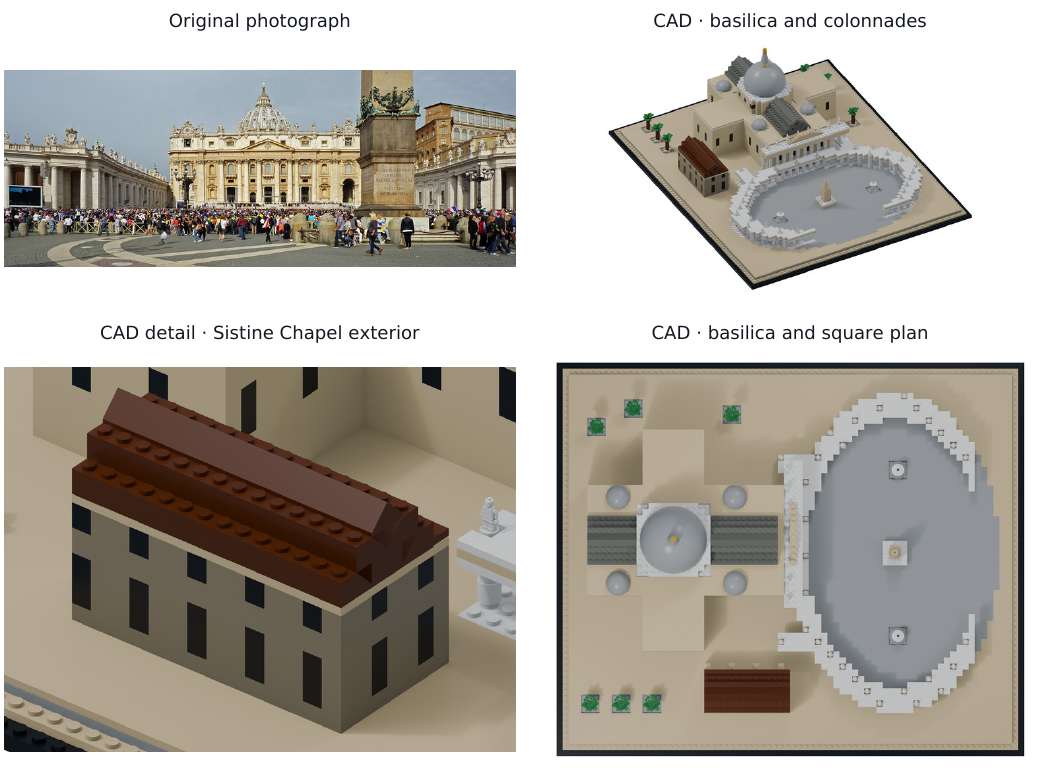}\end{center}
\noindent\emph{Architectural attribution:} \href{https://www.vatican.va/content/vatican/en/ra/cappella-sistina.html}{Giovannino de' Dolci and Baccio Pontelli} (Sistine Chapel); \href{https://virtual.basilicasanpietro.va/en/explore-the-basilica}{Michelangelo} (dome design); \href{https://www.basilicasanpietro.va/en/san-pietro/the-basilica}{Carlo Maderno and Gian Lorenzo Bernini} (facade and piazza, respectively).\par

\noindent\textbf{Architecture and construction.} Saint Peter's Basilica is arranged as a Latin-cross mass beneath a high grey dome. Its columned facade faces a compact square with paired curved colonnade arms, an obelisk and fountains. The Sistine Chapel remains a separate long block with a terracotta roof. Stud-aligned stepped curves carry round columns and statuettes. A native hemisphere on a supporting drum forms the dome, while roof slopes and embedded windows articulate the surrounding volumes.

\noindent\textbf{Abstraction and limitations.} The Sistine Chapel is placed on the wrong side of Saint Peter's when viewed from the piazza; its separation from the palace complex further simplifies the site layout. Urban distances, colonnade curvature and subsidiary chapels are compressed. The round dome abstracts the more elongated real profile. Only the Sistine Chapel exterior is represented; its painted interior is absent. The landscape is an architectural ensemble rather than a measured site plan. Native colours, connections and assembly sequence require physical review.

\begingroup\footnotesize\raggedright\noindent\textbf{Image credits.} Mariordo (Mario Roberto Durán Ortiz); \href{https://creativecommons.org/licenses/by-sa/4.0/}{CC BY-SA 4.0}. \href{https://commons.wikimedia.org/wiki/File:Panorama\_Saint\_Peter\_Basilica\_Vatican\_City\_05\_2018\_0343.jpg}{Source}. Photograph shown in full. CAD views: our agent-generated native-part assembly. Different views need not share a display scale.\par\endgroup

\clearpage
\subsection*{31. Wittenberg Castle Church -- Theses Door and domed tower}\label{model:57}
\noindent\textbf{1\,826 Parts.} Complete native assembly, including landscape and supports.
\begin{center}\includegraphics[width=\linewidth]{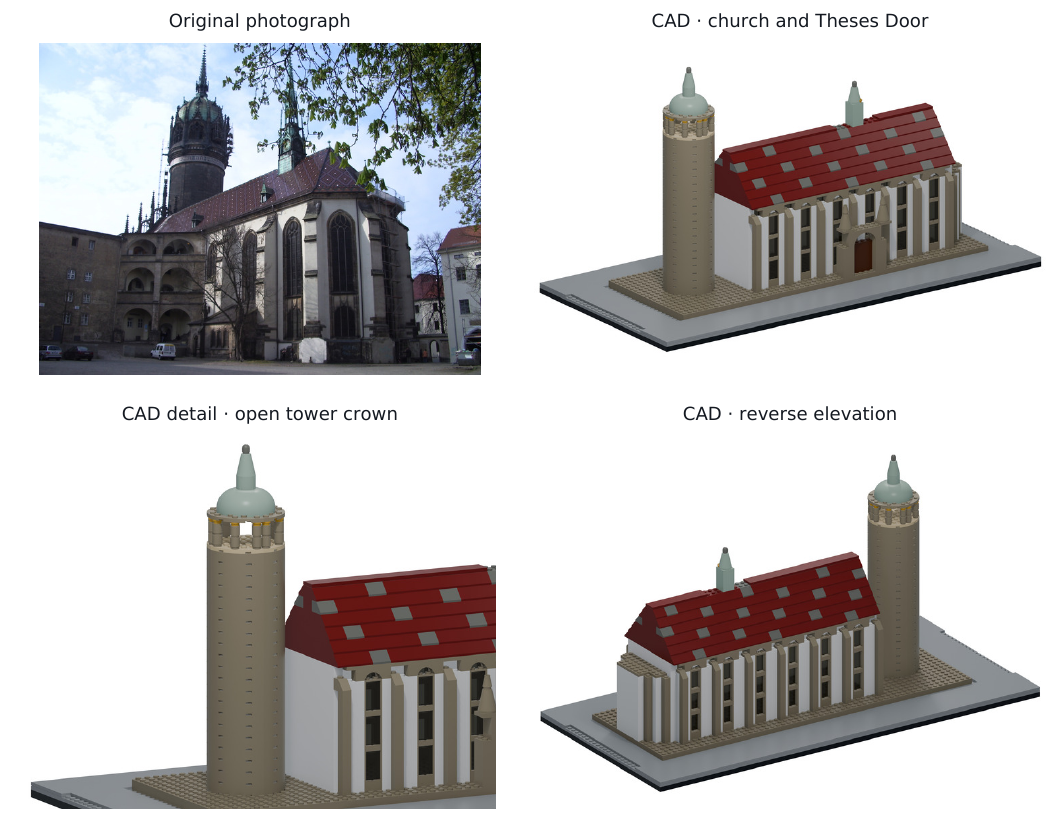}\end{center}
\noindent\textbf{Architecture and construction.} Tall narrow nave windows and projecting buttresses establish the Castle Church's long Gothic body. A round western tower rises to an open crown and copper-coloured dome; the red patterned roof and small roof rider complete its silhouette. The Theses Door is placed on the long north facade. Quarter-round bricks create the tower shell, with round columns aligned to its studs and native arches framing the windows.

\noindent\textbf{Abstraction and limitations.} The inscription band is represented only by colour and is not readable text. Gothic traceries and window heads are simplified, and the neighbouring castle is omitted to focus on the church. Supported slopes approximate the roof pattern. The assembly has not been physically built or tested.

\begingroup\footnotesize\raggedright\noindent\textbf{Image credits.} Chris06; \href{https://creativecommons.org/publicdomain/zero/1.0/}{CC0 1.0}. \href{https://commons.wikimedia.org/wiki/File:Schlosskirche\_Wittenberg.JPG}{Source}. Photograph shown in full. CAD views: our agent-generated native-part assembly. Different views need not share a display scale.\par\endgroup

\clearpage
\subsection*{32. Tempietto · Rome}\label{model:42}
\noindent\textbf{1\,185 Parts.}

\begin{center}\includegraphics[width=\linewidth]{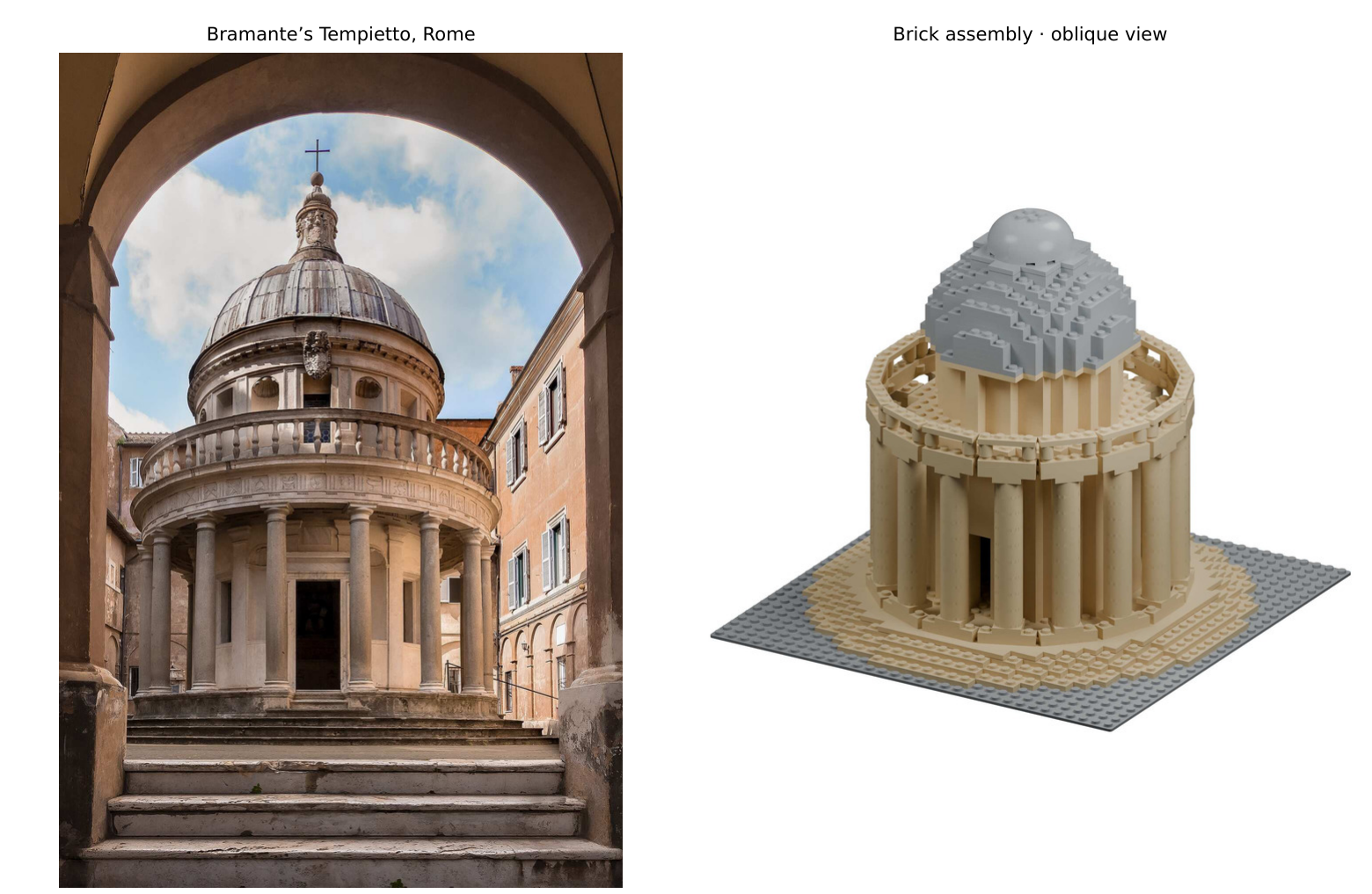}\end{center}
\noindent\emph{Architectural attribution:} \href{https://turismoroma.it/en/places/temple-bramante}{Donato Bramante}.\par

\noindent\textbf{Architecture, Abstraction and Limitations.} The Tempietto is defined by a central dome, a surrounding column order and a balustrade. Two standard hinge rings connect sixteen round-brick columns in a closed polygon around the cella. The ring's slight offset from the central grid and the stepped dome remain visible translation limits.

\begingroup\raggedright\noindent\textbf{Construction.} Sixteen-sided column rings (parts 2429, 2430). Sixteen hinge pairs at each of the lower and upper levels; a slightly offset central grid. Open balustrade (catalogue principle 18; parts 3062b, 3710). Thirty-two round bricks and 16 rails form a simplified parapet.\par\endgroup

\begingroup\footnotesize\noindent\textbf{Image Credits.} Herbert Weber, Hildesheim; \href{https://creativecommons.org/licenses/by-sa/4.0}{CC BY-SA 4.0}. \href{https://commons.wikimedia.org/wiki/File:Tempietto\_di\_Bramante02783.jpg}{Source 1}. CAD views: our agent-generated part assemblies. \par\endgroup

\clearpage
\subsection*{33. Walhalla · Interior Study}\label{model:8}
\noindent\textbf{2\,226 Parts.} 35.20 $\times$ 62.40 $\times$ 12.32 cm (W $\times$ D $\times$ H).

\begin{center}\includegraphics[width=\linewidth]{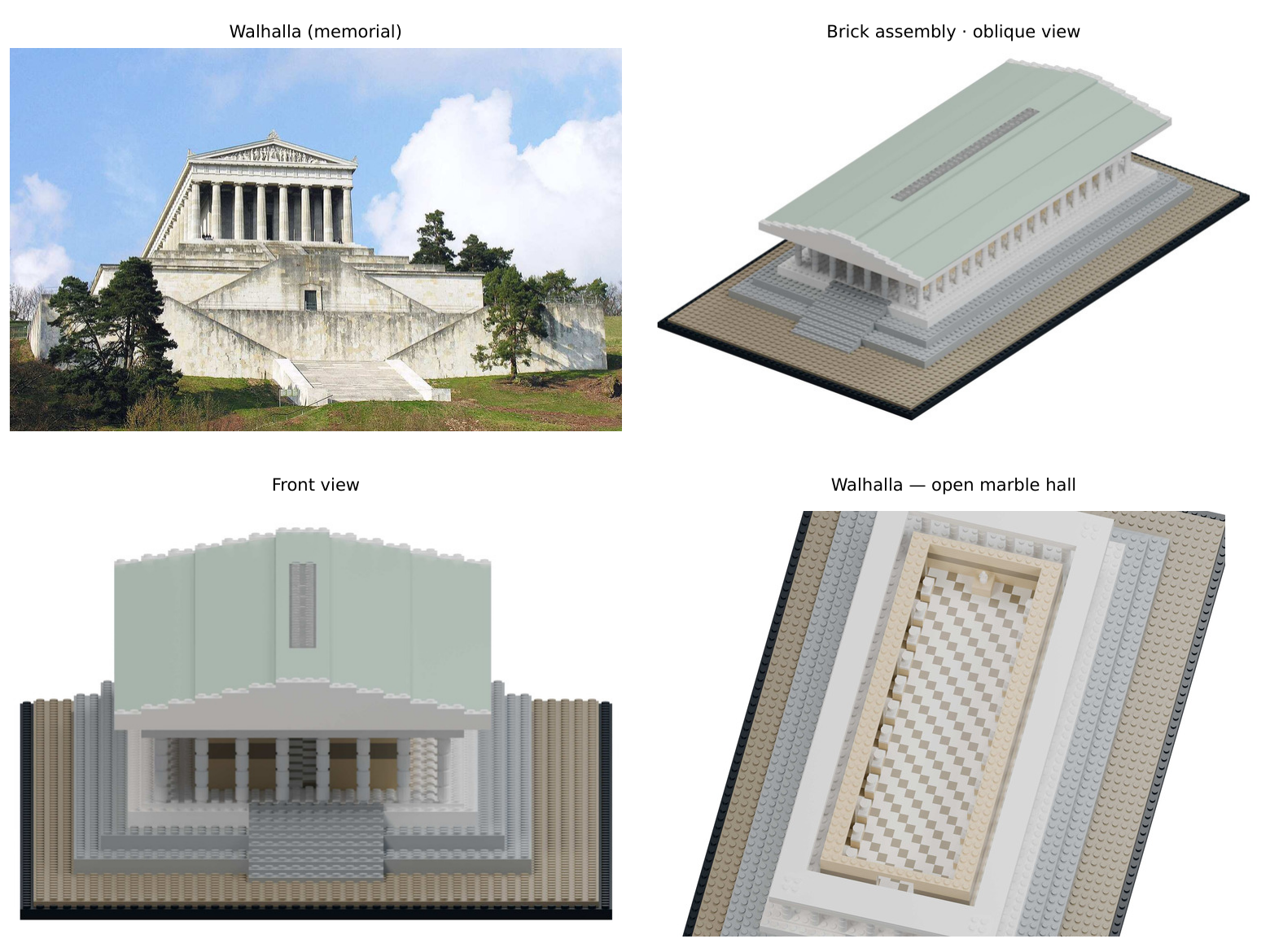}\end{center}
\noindent\emph{Architectural attribution:} \href{https://www.bayern.de/die-walhalla-erstrahlt-wieder-in-neuem-glanz/}{Leo von Klenze}.\par

\noindent\textbf{Exposed marble hall.} The overview includes both rows of busts and the end figure with only the roof assembly hidden.\par

\noindent\textbf{Architecture, Abstraction and Limitations.} Walhalla is a Neoclassical colonnaded temple on stepped terraces with an interior hall of busts. Round-brick columns, shallow roof slopes and jumper-centred busts accompany a separately modelled removable roof. The 24 busts are symbolic. Interior views rendered without the roof are explicitly identified as exposed model views.

\begingroup\raggedright\noindent\textbf{Construction.} Half-stud-centred busts (catalogue principles 1, 2; parts 3794b, 98138). Twenty-four abstracted busts without portrait likeness. Shallow removable temple roof (part 4515). The roof is removable; handling stiffness is untested.\par\endgroup

\begingroup\footnotesize\noindent\textbf{Image Credits.} Foto Wolfgang Pehlemann; \href{https://creativecommons.org/licenses/by-sa/3.0/de/deed.en}{Extended licence CC BY-SA 3.0 de}. \href{https://commons.wikimedia.org/wiki/File:Walhalla\_wie\_Parthenon\_zu\_Ehren\_bedeutender\_Personen\_-\_erbaut\_1842\_-\_K\%C3\%B6nig\_Ludwig\_I\_-\_Foto\_Wolfgang\_Pehlemann\_DSCN2430.jpg}{Source 1}. CAD views: our agent-generated part assemblies. \par\endgroup

\clearpage
\subsection*{Walhalla · Interior Study -- Construction Details}
\begin{center}\includegraphics[width=\linewidth]{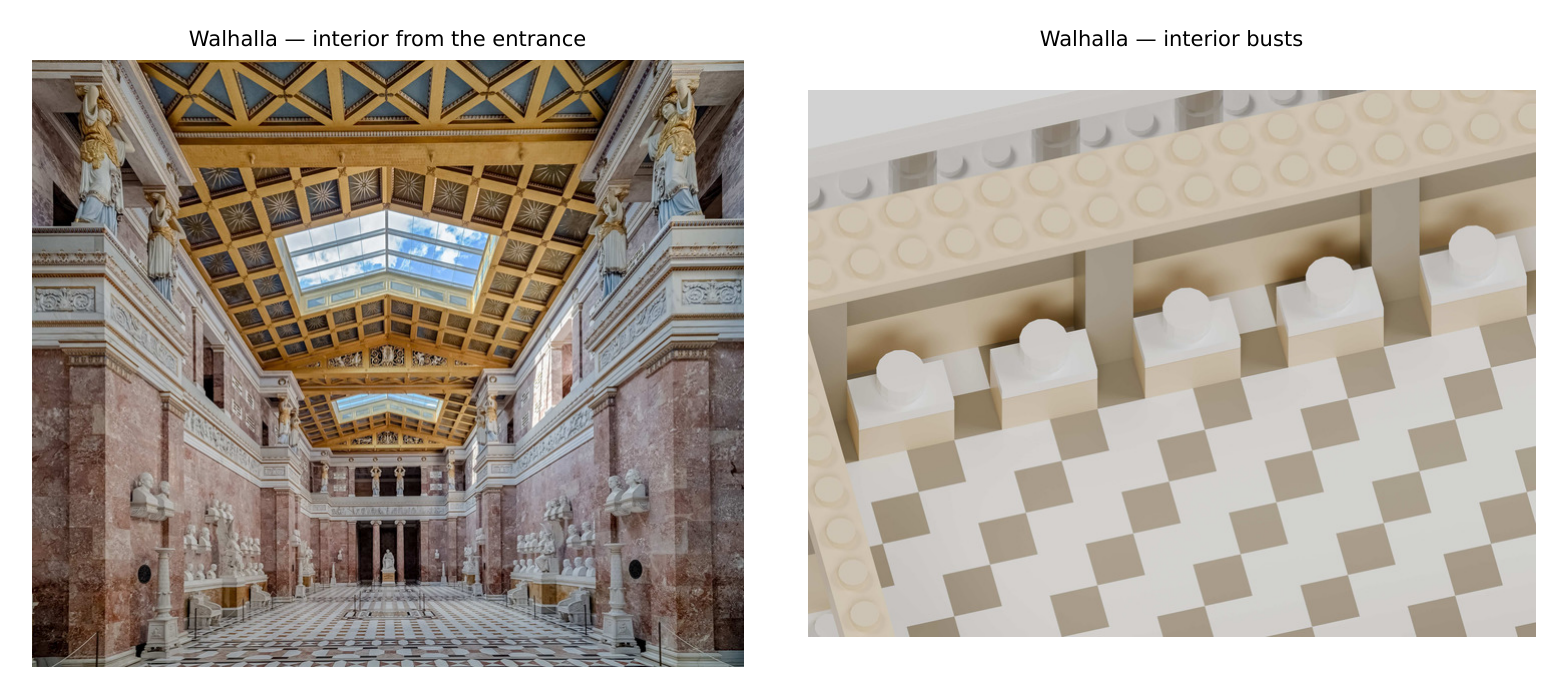}\end{center}
\noindent\textbf{Interior Busts}. Close view of abstracted busts on pedestals, with the existing roof hidden. A jumper, round plate and round tile form each miniature figure.

\begingroup\footnotesize\noindent\textbf{Image Credits.} GZagatta; published edit by Nightflyer; \href{https://creativecommons.org/licenses/by-sa/4.0}{CC BY-SA 4.0}. \href{https://commons.wikimedia.org/wiki/File:Walhalla\_Innenansicht.jpg}{Source 1}. CAD views: our agent-generated part assemblies. \par\endgroup

\clearpage
\subsection*{34. Castel del Monte}\label{model:9}
\noindent\textbf{2\,541 Parts.} 44.80 $\times$ 44.80 $\times$ 13.44 cm (W $\times$ D $\times$ H).

\begin{center}\includegraphics[width=\linewidth]{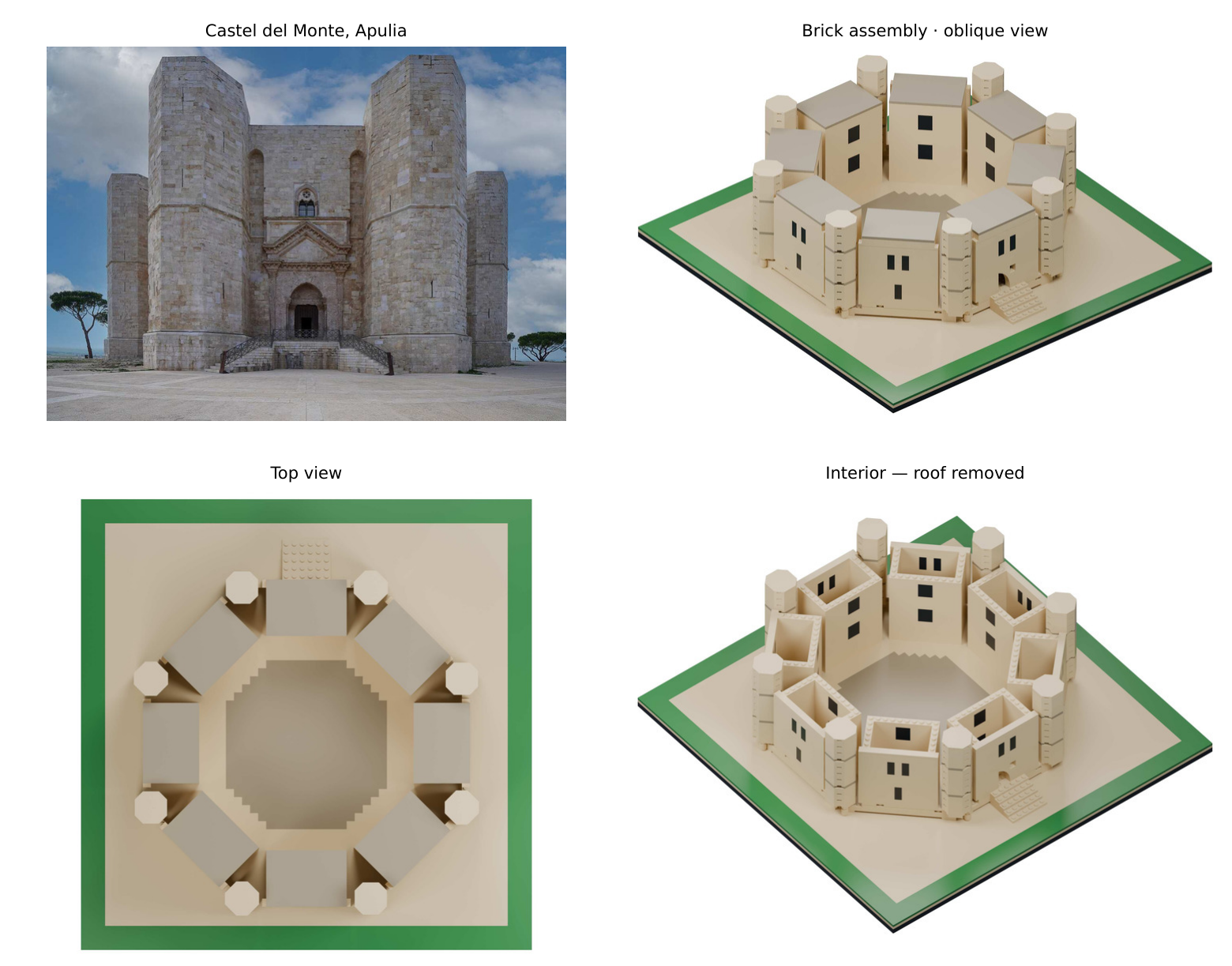}\end{center}
\noindent\textbf{Architecture, Abstraction and Limitations.} This medieval castle is defined by an octagonal plan, an inner courtyard and eight corner towers. Eight standard hinge pairs close the main ring, while faceted bricks shape the tower sections and jumpers offset the facade axes. Geometric closure of the hinge ring establishes neither seamless walls nor perfectly regular tower cross-sections.

\begingroup\raggedright\noindent\textbf{Construction.} Closed octagonal hinge ring (catalogue principle 9; parts 2429, 2430). A 45-degree articulated ring, not a click-hinge system or seamless masonry. Half-stud facade offsets (part 3794b). Facade and roof use separate grids.\par\endgroup

\begingroup\footnotesize\noindent\textbf{Image Credits.} ParisTaras; \href{https://creativecommons.org/licenses/by-sa/4.0}{CC BY-SA 4.0}. \href{https://commons.wikimedia.org/wiki/File:Castel\_del\_Monte\_-\_Andria.jpg}{Source 1}. CAD views: our agent-generated part assemblies. \par\endgroup

\clearpage
\subsection*{35. Le Mont-Saint-Michel}\label{model:46}
\noindent\textbf{3\,264 Parts.} 51.20 $\times$ 52.80 $\times$ 22.93 cm (W $\times$ D $\times$ H).

\begin{center}\includegraphics[width=\linewidth]{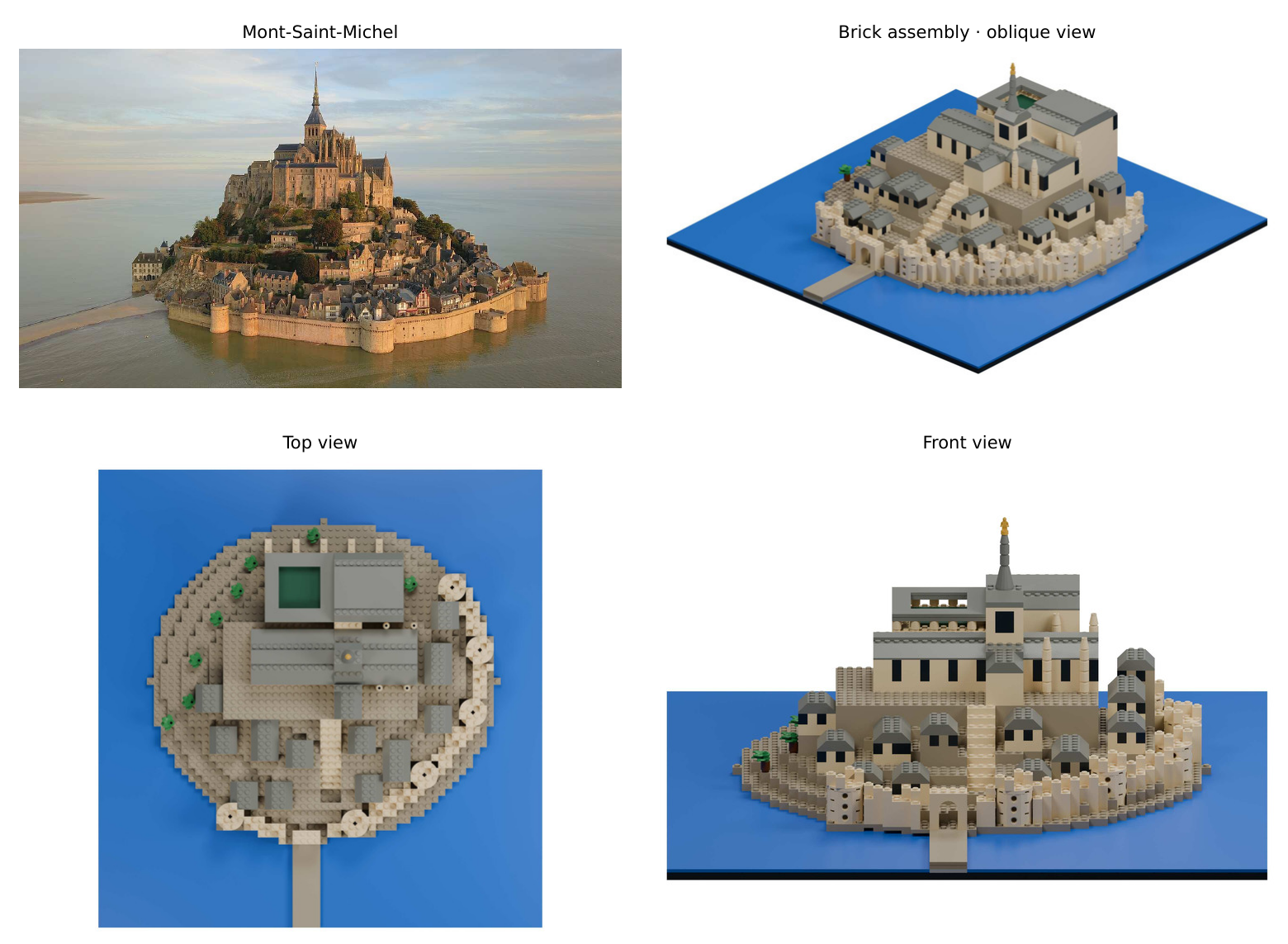}\end{center}
\noindent\textbf{Architecture, Abstraction and Limitations.} Mont-Saint-Michel condenses a fortified island settlement into a stepped village and monastic landscape below the prominent abbey church. Standard round bricks, separately inclined house roofs and an open cloister distinguish fortifications, dwellings and monastery. Simplified rock terraces, a shortened transept and smoothed abbey volumes reduce historical detail; the water represents a display setting rather than a surveyed tidal state.

\begingroup\raggedright\noindent\textbf{Construction.} Column rhythm in the open cloister (part 3062b). Eighteen round bricks in the monastery block create a reduced arcade order, not a reconstruction of all paired columns. Separate roof pitches and house roofs (parts 3039, 3298). Fifty-four 3039 pieces form village roofs; the church uses 12 pieces of 3039 and 20 of 3298.  Open gateway recess (part 3659). Two arch bricks frame the gateway opening.\par\endgroup

\noindent\textbf{Reference Scope.} Viewpoint and water level are not geometrically registered; the photograph contains much richer rock and facade detail.

\begingroup\footnotesize\noindent\textbf{Image Credits.} Amaustan; \href{https://creativecommons.org/licenses/by-sa/4.0}{CC BY-SA 4.0}. \href{https://commons.wikimedia.org/wiki/File:Mont-Saint-Michel\_vu\_du\_ciel.jpg}{Source 1}. CAD views: our agent-generated part assemblies. \par\endgroup

\clearpage
\subsection*{36. Wartburg -- ridge, courtyards and Romanesque Palas}\label{model:56}
\noindent\textbf{10\,270 Parts.} Complete native assembly, including landscape and supports.
\begin{center}\includegraphics[width=\linewidth]{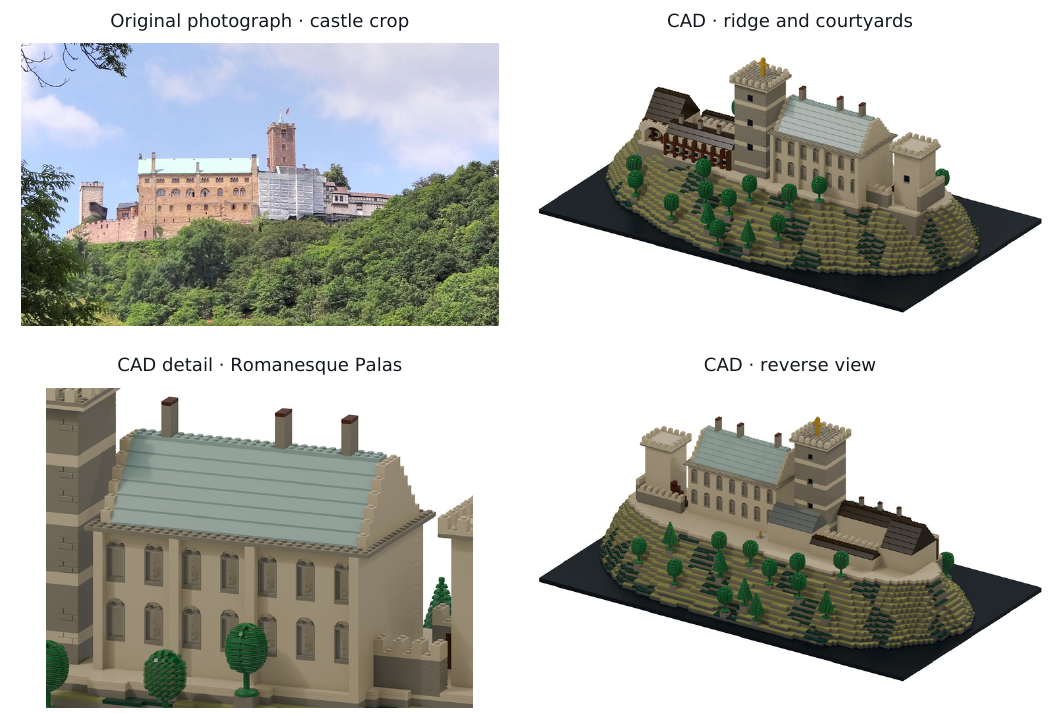}\end{center}
\noindent\emph{Architectural attribution:} \href{https://www.wartburg.de/gesichter-der-wartburg}{Hugo von Ritgen} (nineteenth-century restoration).\par

\noindent\textbf{Architecture and construction.} The castle occupies a pronounced wooded ridge with two successive courts. A tall main keep with a golden cross, a separate lower south tower and the Romanesque Palas establish a differentiated skyline. The main keep rises above the Palas roof. Recessed arched windows, narrow buttresses, a green roof, small chimneys, timber framing and a roofed gallery distinguish the buildings. Internal stud-connected supports carry the Palas floors. Interlocked contour courses form the terrain; tiled ledges and native trees soften its stepped surface.

\noindent\textbf{Abstraction and limitations.} The elongated arrangement follows the official site plan, but dimensions, rear elevations and historic ornament are compressed. The lower hotel and the wider mountain are omitted. Small gate and stair motifs are architectural abstractions rather than traversable minifigure interiors. Native export and selected overlap checks do not establish a complete connection graph, transport strength or physical stability.

\noindent Architectural references: \href{https://app.wartburg.de/lageplan}{Wartburg Foundation: site plan}.

\begingroup\footnotesize\raggedright\noindent\textbf{Image credits.} FotoFitti; \href{https://creativecommons.org/licenses/by-sa/3.0/}{CC BY-SA 3.0}. \href{https://commons.wikimedia.org/wiki/File:Eisenach\%2C\_Wartburg\_-\_panoramio\_\%2845\%29.jpg}{Source}. Display cropped around the castle; source unaltered. CAD views: our agent-generated native-part assembly. Different views need not share a display scale.\par\endgroup

\clearpage
\subsection*{37. Makkah -- Grand Mosque and Clock Tower Ensemble}\label{model:51}
\noindent\textbf{3\,172 Parts.} Complete native assembly, including landscape and supports.
\begin{center}\includegraphics[width=\linewidth]{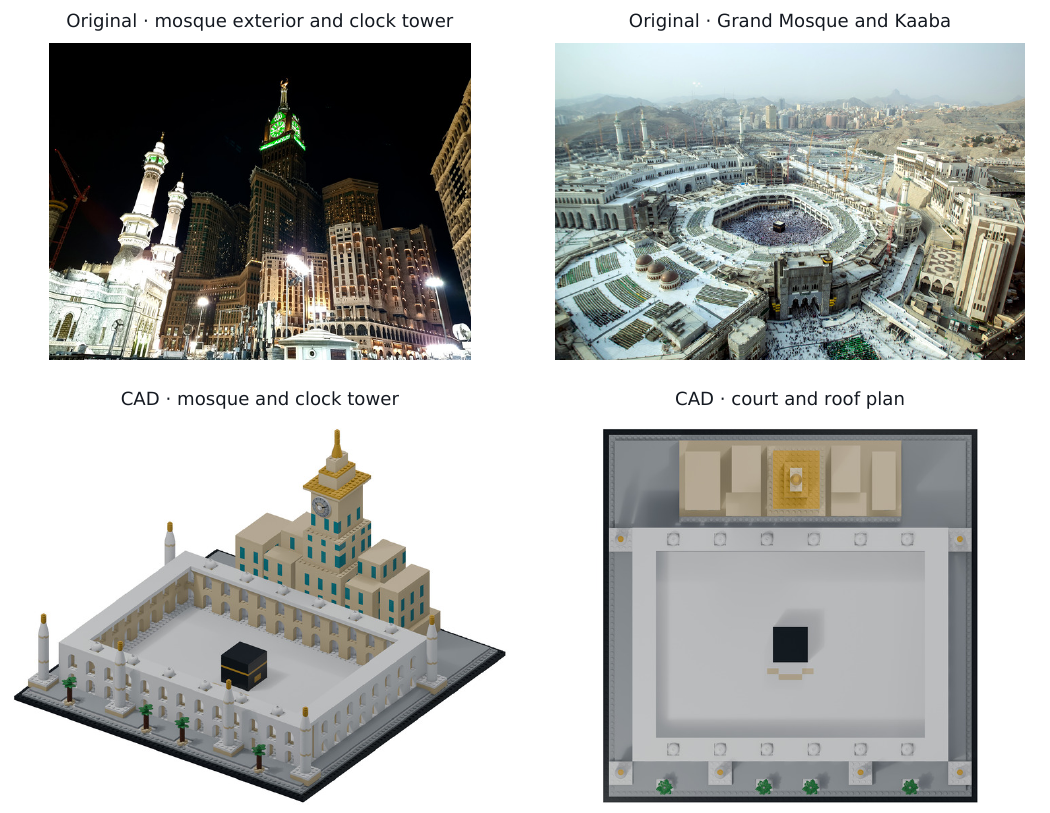}\end{center}
\noindent\textbf{Architecture and construction.} An open circumambulation court and the central Kaaba organize the mosque model, with repeated cream arcades, a white roofscape and selected perimeter minarets. Behind the mosque, the clock tower and subsidiary hotel masses establish the skyline. Native arches span paired piers, interlocked plates connect the aisle roofs, and round-brick shafts and concentric collars articulate the minarets. A printed clock dish is held on a structural side-stud bracket.

\noindent\textbf{Abstraction and limitations.} This is a compressed, partial contemporary ensemble centred on the Kaaba and selected arcades, with an enlarged clock tower establishing the skyline. It is neither a complete model of the much more extensive mosque nor a mapped historical phase. The six schematic minarets do not identify a documented geographical subset: the official current total is thirteen, so seven are not represented. \href{https://www.spa.gov.sa/N2518891}{Saudi Press Agency: minaret count}. Distances, court extent and relative landmark widths are adjusted for readability; the generic clock and coloured kiswa band do not reproduce religious lettering.

\begingroup\footnotesize\raggedright\noindent\textbf{Image credits.} Richard Mortel; \href{https://creativecommons.org/licenses/by/2.0/}{CC BY 2.0}. \href{https://commons.wikimedia.org/wiki/File:Exterior\_of\_the\_Grand\_Mosque\_of\_Makkah\%2C\_Saudi\_Arabia\_and\_the\_Clock\_Tower\_\%2852500933887\%29.jpg}{Source}. Photograph shown in full. Yasser Bakhsh / Saudipics.com; Colour correction by Nightflyer (2021 Commons version); \href{https://creativecommons.org/licenses/by-sa/4.0/}{CC BY-SA 4.0}. \href{https://commons.wikimedia.org/wiki/File:Great\_Mosque\_of\_Mecca1.jpg}{Source}. Photograph shown in full. CAD views: our agent-generated native-part assembly. Different views need not share a display scale.\par\endgroup

\clearpage
\subsection*{38. Madinah -- Prophet's Mosque}\label{model:52}
\noindent\textbf{1\,854 Parts.} Complete native assembly, including landscape and supports.
\begin{center}\includegraphics[width=\linewidth]{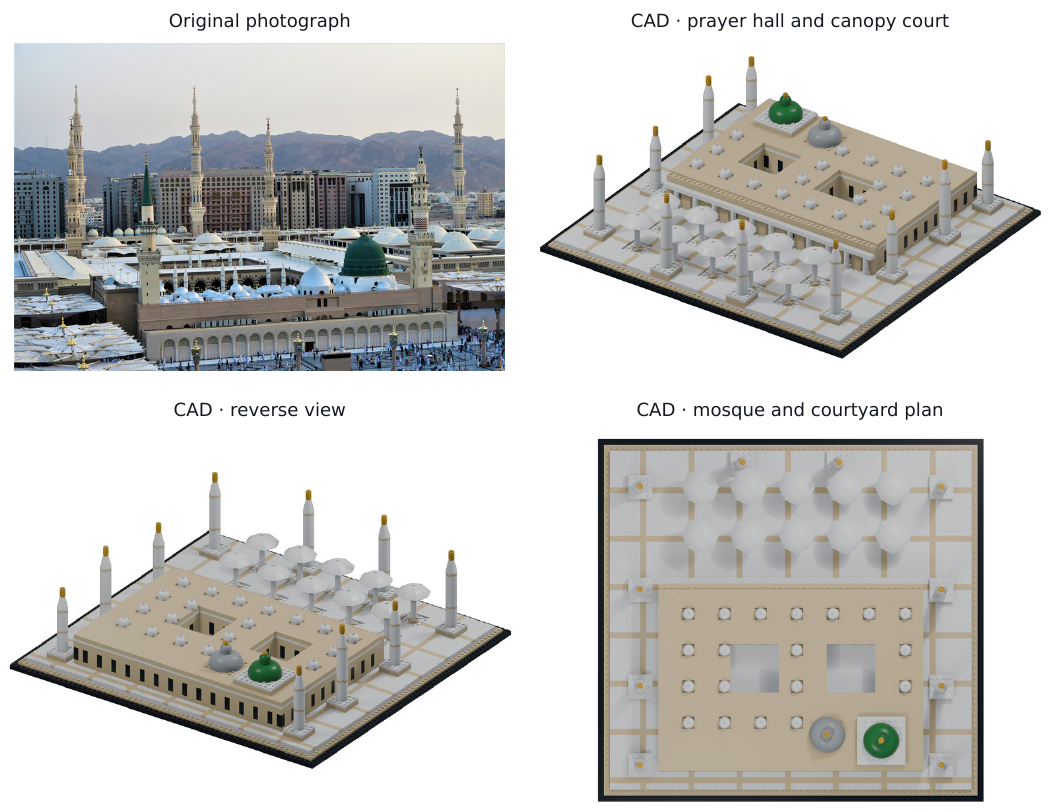}\end{center}
\noindent\textbf{Architecture and construction.} The Prophet's Mosque is represented by its extensive low prayer-hall roof, ten minarets, the Green Dome and the adjacent grey dome. A repeated canopy field and stone arcade bays organize the courtyard. Native rounded-corner bricks form the domes, while stud-and-bar connections carry the canopy pieces. Round shafts, concentric collars and tiled courtyard bands distinguish the vertical and horizontal architectural rhythms. The Green Dome covers the chamber at the southeastern side of the old mosque; it is retained in the southeastern part of the model prayer hall. In the plan view, north is at the top, east at the right, and the south/qibla edge at the bottom.

\noindent\textbf{Abstraction and limitations.} The location preserves the documented relative orientation of the chamber, Rawda and southern qibla edge (\href{https://saudipedia.com/en/the-prophet\%22s-mosque}{Saudipedia}), not surveyed distances between roof bays. The courtyard and roof plan are compressed; ten model canopies represent a much larger real system. Dome and minaret widths are enlarged for legibility. No tomb interiors or literal religious inscriptions are depicted. Structural stability remains physically untested.

\begingroup\footnotesize\raggedright\noindent\textbf{Image credits.} Konevi; \href{https://creativecommons.org/publicdomain/zero/1.0/}{CC0 1.0}. \href{https://commons.wikimedia.org/wiki/File:Al-Masjid\_An-Nabawi\_\%28Bird\%27s\_Eye\_View\%29.jpg}{Source}. Photograph shown in full. CAD views: our agent-generated native-part assembly. Different views need not share a display scale.\par\endgroup

\clearpage
\subsection*{39. Hassan II Mosque, Casablanca}\label{model:89}
\noindent\textbf{2\,298 parts.} 64.0 $\times$ 57.6 $\times$ 43.8 cm (W $\times$ D $\times$ H). Moroccan Islamic architecture, articulated through a square minaret, zellij accents, monumental arches and green roofs.

\begin{center}\includegraphics[width=\linewidth]{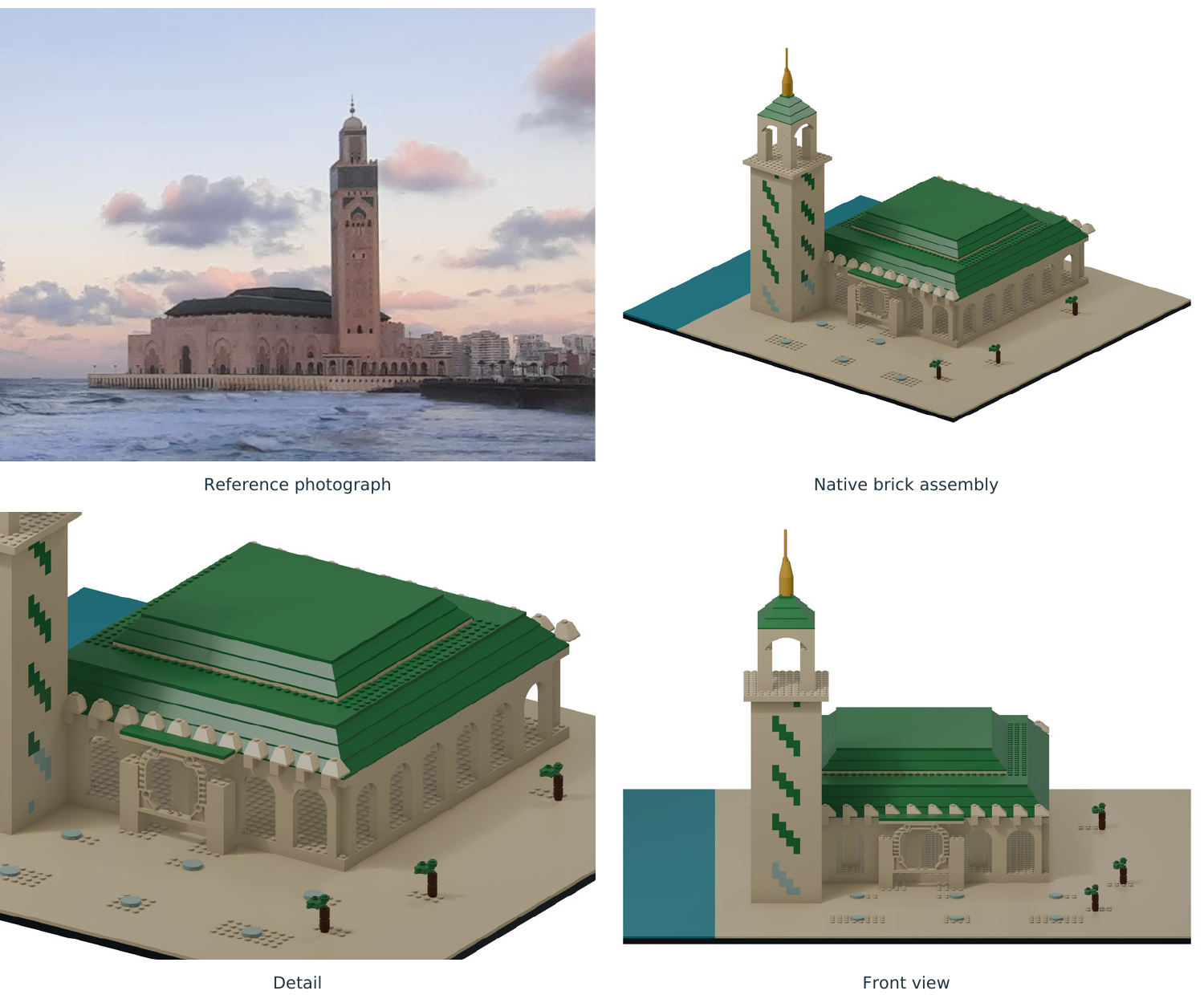}\end{center}
\noindent\emph{Architectural attribution:} \href{https://www.bouygues-construction.com/fr/activites/sports-tourisme-et-loisirs/lieux-de-culte/mosquee-hassan-ii}{Michel Pinseau}.\par

\noindent\textbf{Architecture and abstraction.} An exceptionally tall square minaret faces a low, richly articulated prayer hall. Real open arcades and the central entrance expose architectural depth. Atlantic water, cream esplanade and dark-green roof rhythm establish the coastal setting.

\noindent\textbf{Construction.} Large hollow native-brick shell with alternating color masonry for zellij-like lattice. Native tall pointed and rounded arch parts. Connected slope roof shells and a stepped square lantern.

\noindent\textbf{Reference inputs.} The mosque foundation describes its Atlantic setting, minaret and rectangular prayer hall. Licensed whole-building photographs inform minaret placement, roof colors and courtyard proportions. \href{https://www.fmh2.ma/en/history}{Source 1}. \href{https://mail.fmh2.ma/en/mosque/outbuildings/prayer-hall}{Source 2}. 

\noindent\textbf{Limitations.} The green-roof arrangement and zellij pattern are scale-dependent abstractions. The actual retractable roof, water installations and ornamental muqarnas are not reproduced. Perspective geometry is not a construction survey; physical stability remains untested.

\begingroup\footnotesize\raggedright\noindent\textbf{Image credit.} RIM 75; \href{https://creativecommons.org/licenses/by/4.0}{CC BY 4.0}. \href{https://commons.wikimedia.org/wiki/File:\%D9\%85\%D8\%B3\%D8\%AC\%D8\%AF\_\%D8\%A7\%D9\%84\%D8\%AD\%D8\%B3\%D9\%86\_\%D8\%A7\%D9\%84\%D8\%AB\%D8\%A7\%D9\%86\%D9\%8A.jpg}{Photograph source}. Cropped for framing; no scene alteration. CAD panels show native part geometry.\par\endgroup

\clearpage
\subsection*{40. Taj Mahal, Agra}\label{model:97}
\noindent\textbf{1\,859 parts.} 57.6 $\times$ 70.4 $\times$ 31.0 cm (W $\times$ D $\times$ H). Mughal funerary architecture with axial charbagh garden.

\begin{center}\includegraphics[width=\linewidth]{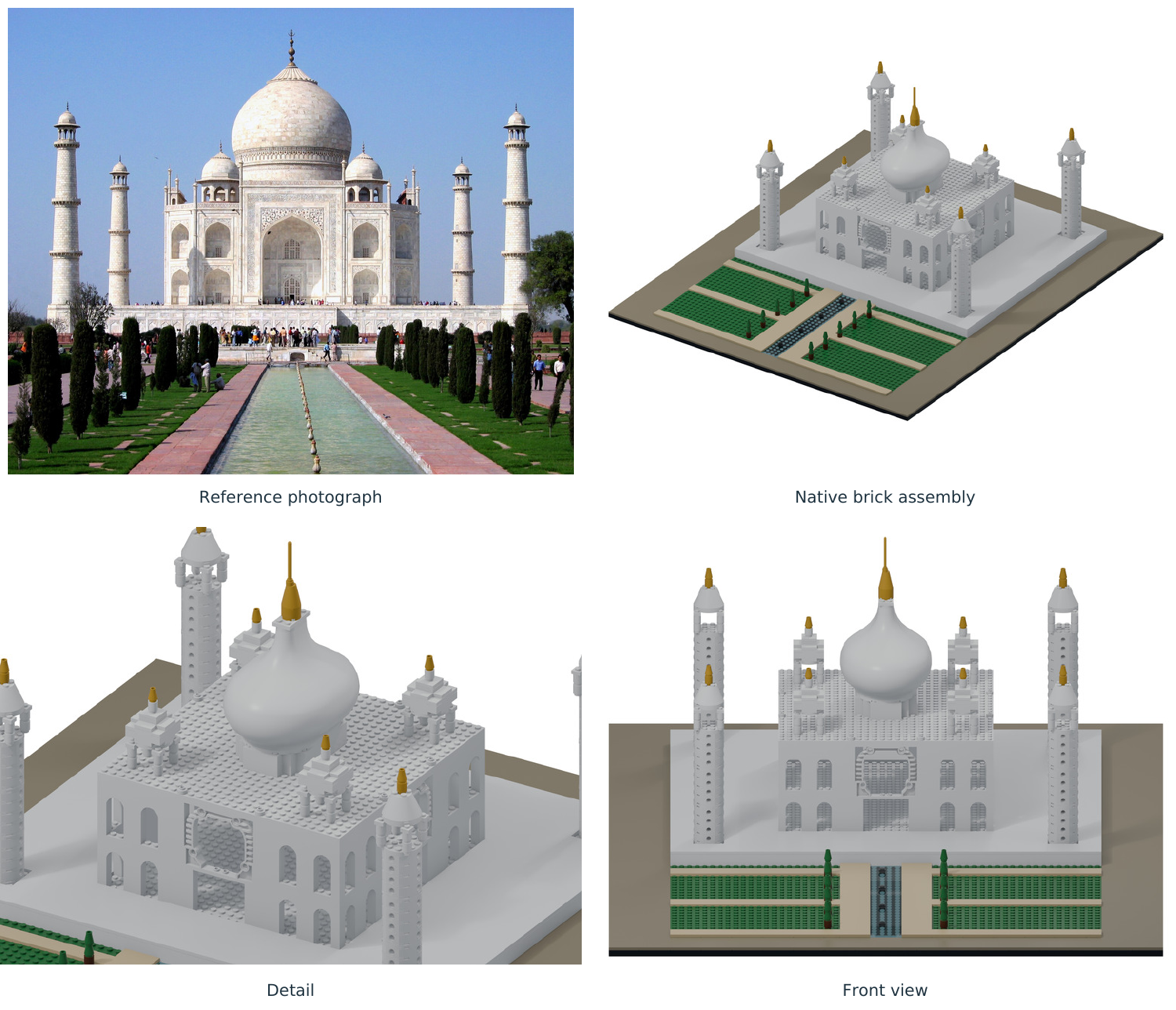}\end{center}
\noindent\emph{Architectural attribution:} \href{https://whc.unesco.org/en/list/252}{Ustad-Ahmad Lahori} (principal architect).\par

\noindent\textbf{Architecture and abstraction.} Symmetric white mausoleum with four genuine open central iwans. A hollow molded bulbous dome surrounded by four chhatris and four detached minarets. Axial turquoise reflecting pool, cypresses and pale marble platform.

\noindent\textbf{Construction.} Native tall pointed arches and smaller open arch registers. Two native 44511 half-onion shells form a genuinely hollow large central dome. Round native 4x4 minaret drums and balcony collars.

\noindent\textbf{Reference inputs.} UNESCO site description identifies the mausoleum, garden, minarets and material contrast. Two licensed frontal and oblique photographs inform the dome hierarchy, minaret collars, iwans and reflecting-pool composition. \href{https://whc.unesco.org/en/list/252/}{Source 1}. 

\noindent\textbf{Limitations.} Garden length and white terrace are compressed relative to the monument. Fine pietra dura, calligraphy and the chamfered marble corner geometry are abstracted. The central dome uses an oval native-part profile rather than the perfectly circular marble geometry; specialty clutch and stability require a physical trial.

\begingroup\footnotesize\raggedright\noindent\textbf{Image credit.} Dhirad, picture edited by J. A. Knudsen; \href{http://creativecommons.org/licenses/by-sa/3.0/}{CC BY-SA 3.0}. \href{https://commons.wikimedia.org/wiki/File:Taj\_Mahal\_in\_March\_2004.jpg}{Photograph source}. Proportional resizing; no scene alteration. CAD panels show native part geometry.\par\endgroup

\clearpage
\subsection*{41. Potala Palace -- Red and White Palaces on Red Mountain}\label{model:54}
\noindent\textbf{3\,801 Parts.} Complete native assembly, including landscape and supports.
\begin{center}\includegraphics[width=\linewidth]{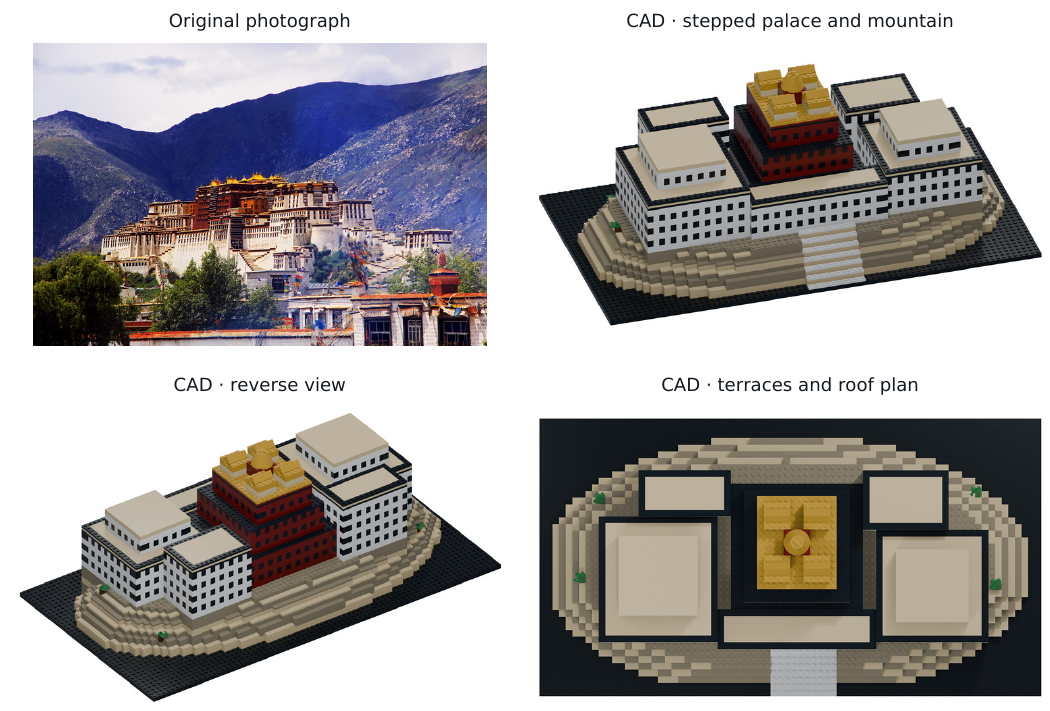}\end{center}
\noindent\textbf{Architecture and construction.} Broad white wings rise in successive terraces around the higher Red Palace, giving the Potala model a clear hierarchy on its layered mountain base. Small dark windows, black cornice bands and gold roof pavilions break up the large wall surfaces. Plate-connected setbacks bind the stepped masses, and native slopes form the pavilion roofs. Foreground stairs and sparse attached planting explain the approach through the terrain.

\noindent\textbf{Abstraction and limitations.} The model compresses the extensive palace and mountain into an exterior study. Stepped courses approximate the masonry batter; they do not reproduce its continuous incline. Interiors, paintings and exact topography are omitted. The gold finish and window colours are design choices whose commercial availability needs checking. Connectivity, collisions and physical stability remain to be reviewed.

\begingroup\footnotesize\raggedright\noindent\textbf{Image credits.} Yi ZHANG; \href{https://creativecommons.org/licenses/by-sa/4.0/}{CC BY-SA 4.0}. \href{https://commons.wikimedia.org/wiki/File:Potala\_PALACE.jpg}{Source}. Photograph shown in full. CAD views: our agent-generated native-part assembly. Different views need not share a display scale.\par\endgroup

\clearpage
\subsection*{42. Temple Mount / Haram al-Sharif -- Octagonal Dome Ensemble}\label{model:55}
\noindent\textbf{4\,258 Parts.} Complete native assembly, including landscape and supports.
\begin{center}\includegraphics[width=\linewidth]{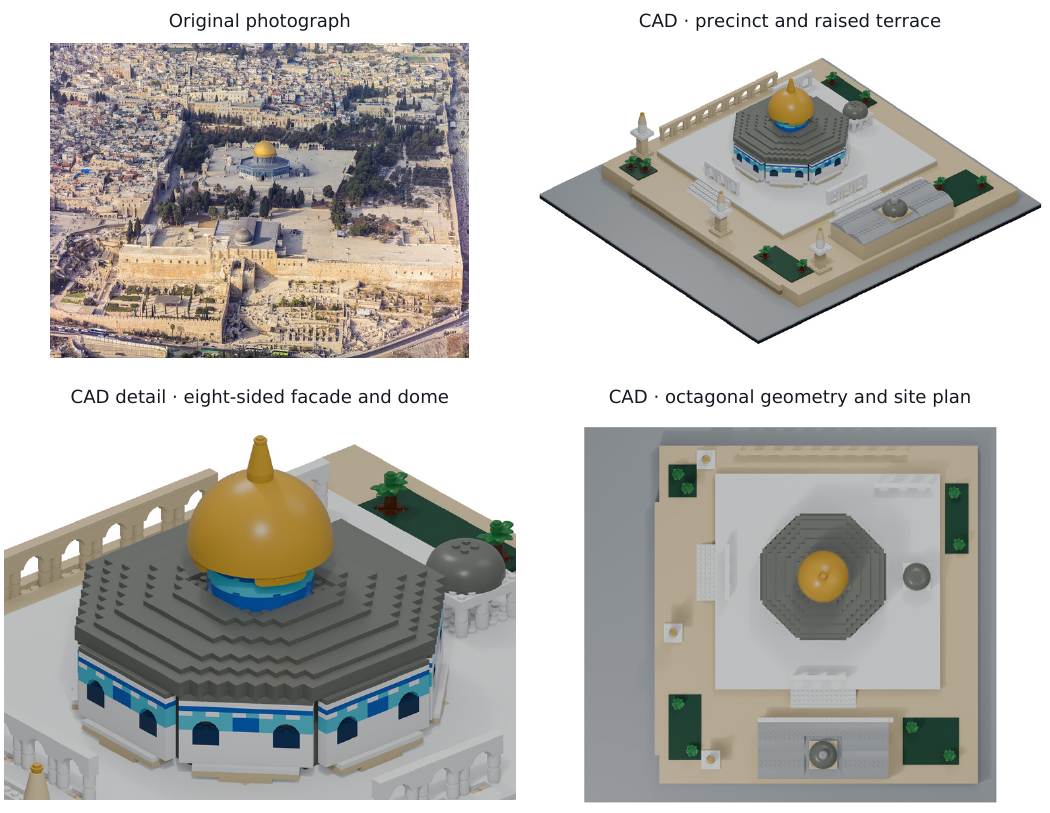}\end{center}
\noindent\textbf{Architecture and construction.} Eight distinct facade modules at 45-degree intervals give the Dome of the Rock a clearly octagonal outer body beneath a continuous stepped roof. Native turntable pairs support the rotated modules, while blue, turquoise and white courses abstract its tiled surfaces. A circular drum carries the gold dome. The building occupies a raised paved terrace with stairs and freestanding arcades; Al-Aqsa lies to the south, and the Western Wall faces the lower western plaza. Varied planting and smaller surrounding structures organize the open precinct.

\noindent\textbf{Abstraction and limitations.} The site is a selective architectural ensemble rather than a measured survey. Stud-grid attachment points introduce small deviations from a regular octagon, and the turntables require angular alignment during assembly. Distances, facade ornament and building proportions are compressed. Coloured bands suggest mosaics without reproducing inscriptions. The digital geometry and attachments have been inspected, but physical loads, clutch strength and part-colour availability remain untested.

\begingroup\footnotesize\raggedright\noindent\textbf{Image credits.} Andrew Shiva / Wikipedia; \href{https://creativecommons.org/licenses/by-sa/4.0/}{CC BY-SA 4.0}. \href{https://commons.wikimedia.org/wiki/File:Jerusalem-2013\%282\%29-Aerial-Temple\_Mount-\%28south\_exposure\%29.jpg}{Source}. Photograph shown in full. CAD views: our agent-generated native-part assembly. Different views need not share a display scale.\par\endgroup

\clearpage
\subsection*{43. Göttingen Academy}\label{model:78}
\noindent\textbf{8\,651 parts.} 83.2 $\times$ 43.2 $\times$ 30.7 cm (W $\times$ D $\times$ H). Late classical timber-framed garden house with later timber-framed wings.

\begin{center}\includegraphics[width=\linewidth]{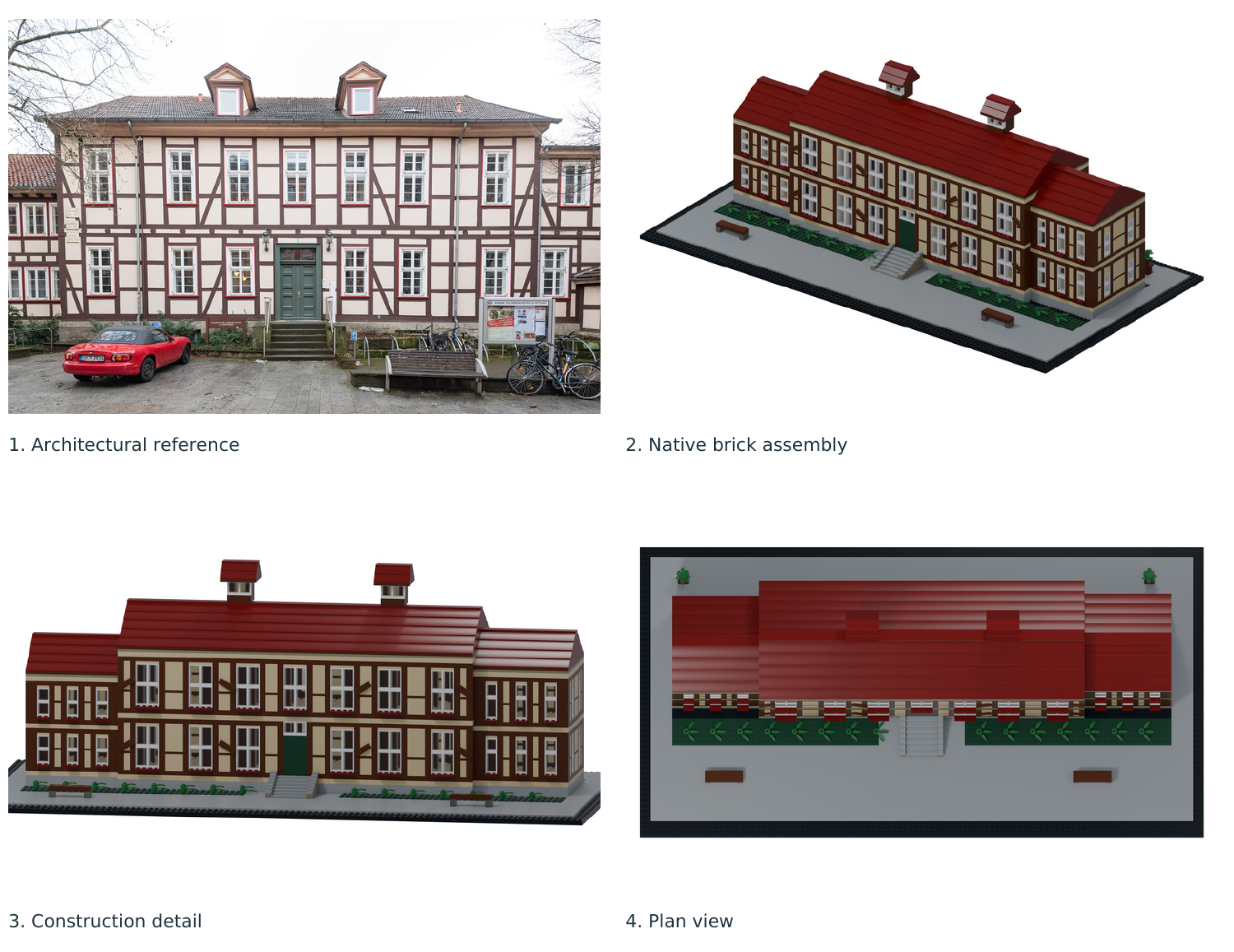}\end{center}
\noindent\textbf{Architecture and abstraction.} Seven main window axes and central green panel door. Dense brown post-and-rail grid set into cream infill, real recessed white sash frames and red sills. Lower side wings, symmetrical entrance stair and red slope-built roof. Two roof dormers, paved forecourt and planted garden edges.

\noindent\textbf{Construction.} Wall infill is built around exact glazing openings. Structural timber colors are integrated in ordinary plate courses rather than laid over solid walls. Two crossed plate layers tie each storey to internal posts.

\noindent\textbf{Limitations.} Diagonal braces use short side-stud-mounted timber tiles rather than continuous full-height structural beams. Dormers are placed near the ridge to retain native supported geometry; their exact eaves position is abstracted. Physical assembly and load capacity remain untested.

\begingroup\footnotesize\raggedright\noindent\textbf{Image credits.} Tilman2007; \href{https://creativecommons.org/licenses/by-sa/4.0}{CC BY-SA 4.0}. \href{https://commons.wikimedia.org/wiki/File:Theaterstra\%C3\%9Fe\_7\_G\%C3\%B6ttingen\_20180119\_002.jpg}{Source}. CAD views show native part geometry.\par\endgroup

\clearpage
\subsection*{44. Gendarmenmarkt · Berlin}\label{model:80}
\noindent\textbf{10\,625 parts.} 121.6 $\times$ 89.6 $\times$ 33.5 cm (W $\times$ D $\times$ H). An urban ensemble of Baroque domed towers and churches with Schinkel’s Greek Revival concert hall and the Neo-Baroque academy.

\begin{center}\includegraphics[width=\linewidth]{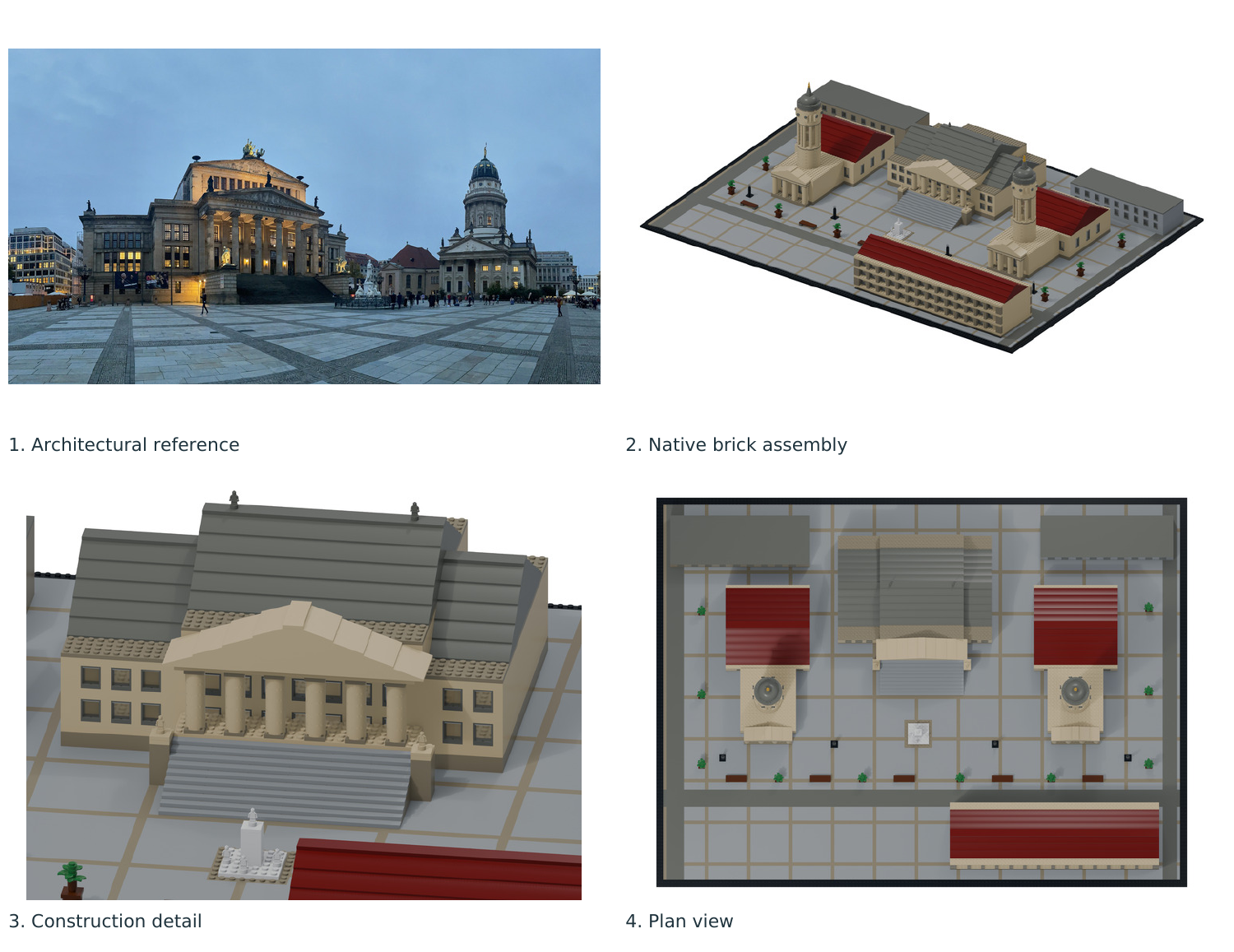}\end{center}
\noindent\emph{Architectural attribution:} \href{https://www.konzerthaus.de/en/konzerthaus/architecture/outside}{Karl Friedrich Schinkel} (Konzerthaus).\par

\noindent\textbf{Architecture and abstraction.} Two tall multi-stage cylindrical towers with genuine curved brick drums, open colonnades, circular oculus bands and elongated curved cupolas. A three-volume Konzerthaus, six-column portico, broad stair and layered pediments. Central white Schiller monument with four surrounding figures. Paved square with contrasting stone bands and street edges.

\noindent\textbf{Construction.} Native round-corner bricks and matching quarter-circle plates build cylindrical drums and circular cornices; side-stud bricks carry round oculus tiles. Four real dome-corner elements compose each curved cupola. Window frames are fitted into exact masonry openings.

\noindent\textbf{Limitations.} Display scale compresses streets and perimeter buildings; it is not a cadastral model. Church nave forms are simplified and more symmetrical than their distinct real footprints. Physical assembly and load capacity remain untested.

\begingroup\footnotesize\raggedright\noindent\textbf{Image credits.} Anil Öztas; \href{https://creativecommons.org/licenses/by-sa/4.0}{CC BY-SA 4.0}. \href{https://commons.wikimedia.org/wiki/File:Berlin\_(DE),\_Gendarmenmarkt\_--\_2021\_--\_9143.jpg}{Source}. CAD views show native part geometry.\par\endgroup

\clearpage
\subsection*{45. Reichstag · Berlin}\label{model:81}
\noindent\textbf{15\,013 parts.} 102.4 $\times$ 70.4 $\times$ 35.7 cm (W $\times$ D $\times$ H). Paul Wallot’s late nineteenth-century Neo-Renaissance parliament, with Norman Foster’s transparent modern dome.

\begin{center}\includegraphics[width=\linewidth]{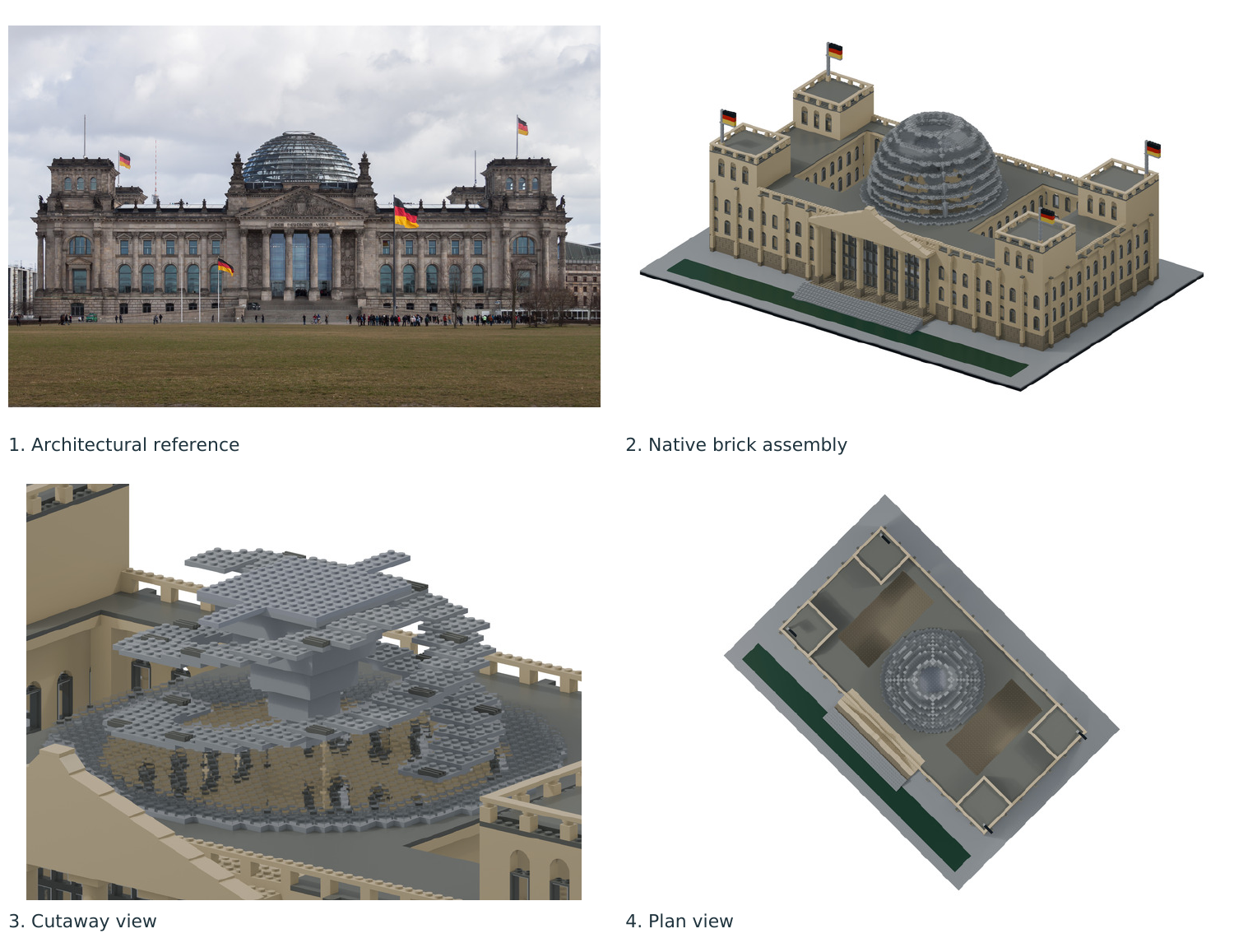}\end{center}
\noindent\emph{Architectural attribution:} \href{https://www.bundestag.de/blueprint/servlet/en/visittheBundestag/art/artists/foster\_inhalt-369938}{Paul Wallot} (original building); Norman Foster / Foster + Partners (conversion and glass dome).\par

\noindent\textbf{Architecture and abstraction.} Four corner pavilions, long rusticated elevations and a six-column western portico. Triangular pediment, deep glazed entrance and monumental shallow stair. Two open inner courtyards and a curved violet-seated plenary chamber. Genuinely hollow transparent ellipsoidal dome with an open oculus.

\noindent\textbf{Construction.} Native masonry-profile bricks, shallow arches, tall clear window pairs and round giant-order columns. Thin two-stud transparent shell courses with no volumetric glass filling. Stud-grid overlapping ramp treads with explicit structural support interpretation.

\noindent\textbf{Limitations.} The real 24 steel ribs are compressed to eight main visible rib directions. The real continuous 8 percent ramps are approximated by low plate-height steps and shortened to one turn. Physical assembly and load capacity remain untested.

\begingroup\footnotesize\raggedright\noindent\textbf{Image credits.} Ansgar Koreng; \href{https://creativecommons.org/licenses/by-sa/3.0/de/}{CC BY-SA 3.0 DE}. \href{https://commons.wikimedia.org/wiki/File:Reichstagsgebäude\_Westfassade.jpg}{Source}. CAD views show native part geometry.\par\endgroup

\clearpage
\subsection*{46. TU Darmstadt · Old Main Building}\label{model:14}
\noindent\textbf{1\,712 Parts.} 59.20 $\times$ 25.60 $\times$ 18.45 cm (W $\times$ D $\times$ H).

\begin{center}\includegraphics[width=\linewidth]{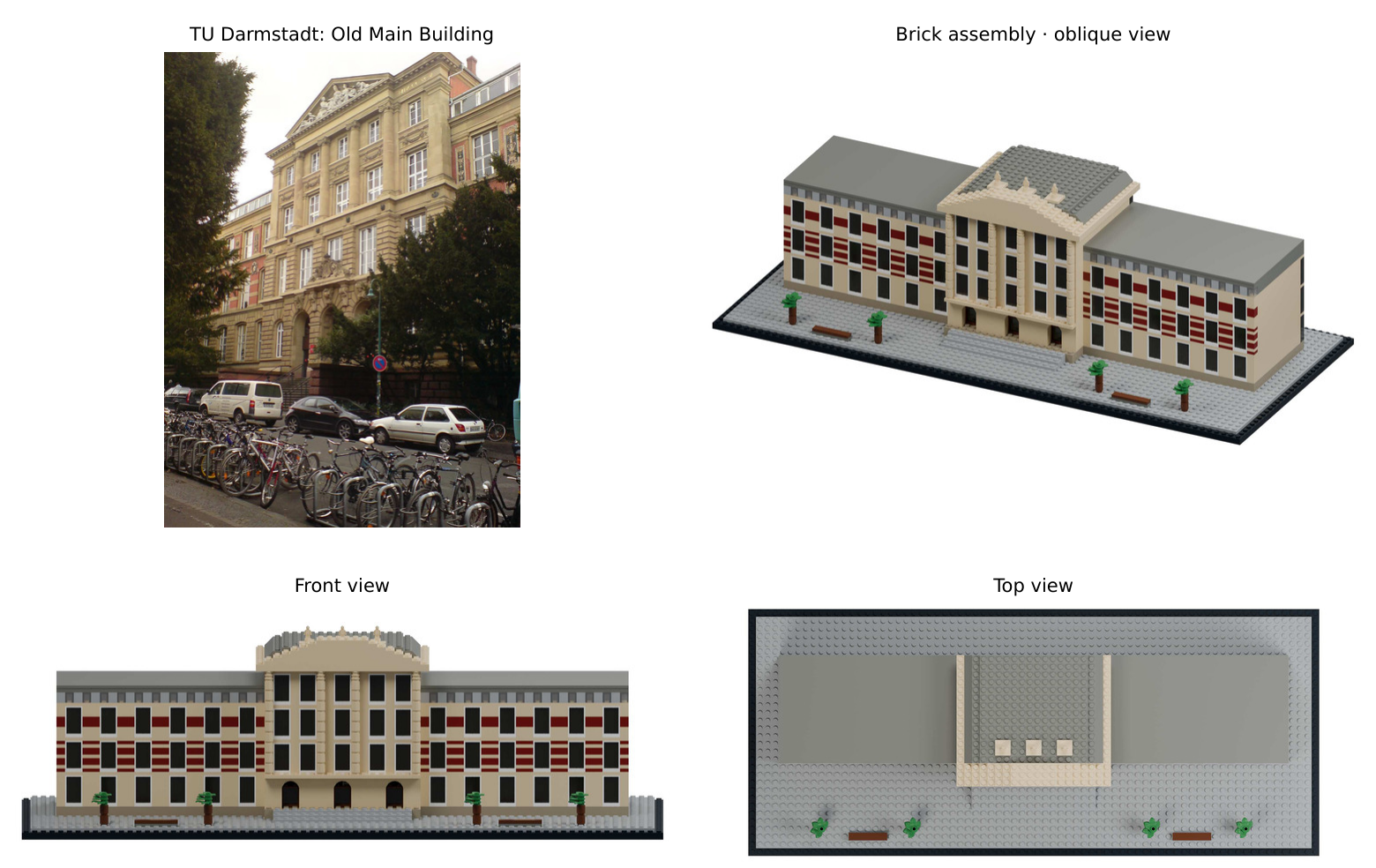}\end{center}
\noindent\emph{Architectural attribution:} \href{https://www.intern.tu-darmstadt.de/verwaltung/dez\_v/aktuelles\_v/news\_details\_de\_en\_4\_286720.de.jsp}{Heinrich Wagner} (1893--95 main building).\par

\noindent\textbf{Architecture, Abstraction and Limitations.} The Old Main Building S1|03 is represented by a Historicist facade with a central projection, three entrance arcades and contrasting wings. Standard arch bricks, window frames with inserts and round-brick pilasters establish the architectural articulation. Wings, building depth and the roof zone are compressed.

\begingroup\raggedright\noindent\textbf{Construction.} Standard window frames and inserts (parts 60593, 60602). Actual frame assemblies rather than a facade of dark tiles.\par\endgroup

\begingroup\footnotesize\noindent\textbf{Image Credits.} Tumaine (original uploader; own photograph); \href{http://creativecommons.org/licenses/by-sa/3.0/}{CC BY-SA 3.0}. \href{https://commons.wikimedia.org/wiki/File:Altes-hauptgeb\%C3\%A4ude-\_der-uni-darmstadt.JPG}{Source 1}. CAD views: our agent-generated part assemblies. \par\endgroup

\clearpage
\subsection*{47. Hamburg University of Technology — Building A}\label{model:49}
\noindent\textbf{8\,041 parts.} 86.4 $\times$ 35.2 $\times$ 25.6 cm (W $\times$ D $\times$ H).
\begin{center}\includegraphics[width=\linewidth]{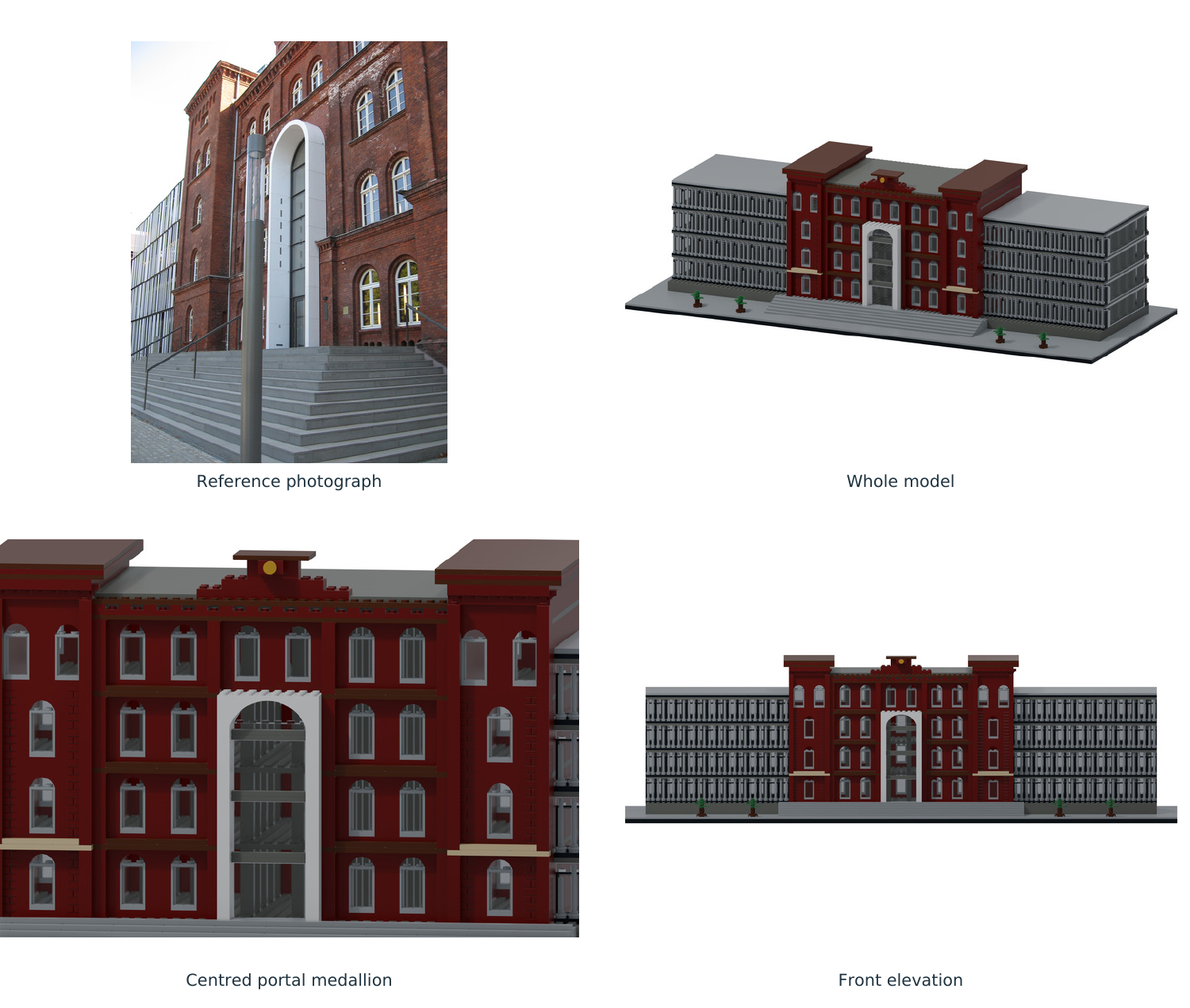}\end{center}
\noindent\emph{Architectural attribution:} \href{https://intranet.tuhh.de/presse/pressemitteilung\_einzeln.php?Lang=en\&id=7299}{gmp / Meinhard von Gerkan}: conversion and contemporary wings.\par

\noindent\textbf{Architecture and abstraction.} A symmetrical historic brick centre is framed by two lower contemporary glazed wings. Repeated arched windows, masonry bands and thin vertical facade fins distinguish the building phases. The golden medallion is centred precisely over the entrance.

\noindent\textbf{Reference inputs.} A front photograph and the architect's building description establish the symmetry and portal alignment. The gold tile is aligned with the portal axis using an actual half-stud offset connection.

\noindent\textbf{Construction.} An actual side-facing stud and a half-stud jumper align the round gold tile with the portal axis. The brick body, windows and both glazed wings retain their native geometry.

\noindent\textbf{Limits and checks.} Facade depth and return walls are compressed. Clock hands and the fine facade inscription are omitted. Alignment of this detail does not establish whole-model structural performance. Native identifiers, rigid transforms and export counts were checked. Digital checks do not substitute for a physical load test.

\begingroup\footnotesize\raggedright\noindent\textbf{Image credits.} Dennis Rowedder; \href{https://creativecommons.org/licenses/by-sa/3.0/}{CC BY-SA 3.0}; \href{https://commons.wikimedia.org/wiki/File:Hauptgeb\%C3\%A4ude\_der\_Technischen\_Universit\%C3\%A4t\_der\_Freien\_und\_Hansestadt\_Hamburg.JPG}{source}. Photographs resized proportionally. Rendered views use the displayed native assembly.\par\endgroup

\clearpage
\subsection*{48. TUHH Palmspeicher — Harburg Warehouse}\label{model:71}
\noindent\textbf{6\,337 parts.} 72.0 $\times$ 38.4 $\times$ 33.6 cm (W $\times$ D $\times$ H). Historic red-brick industrial warehouse adapted for university use.

\begin{center}\includegraphics[width=\linewidth]{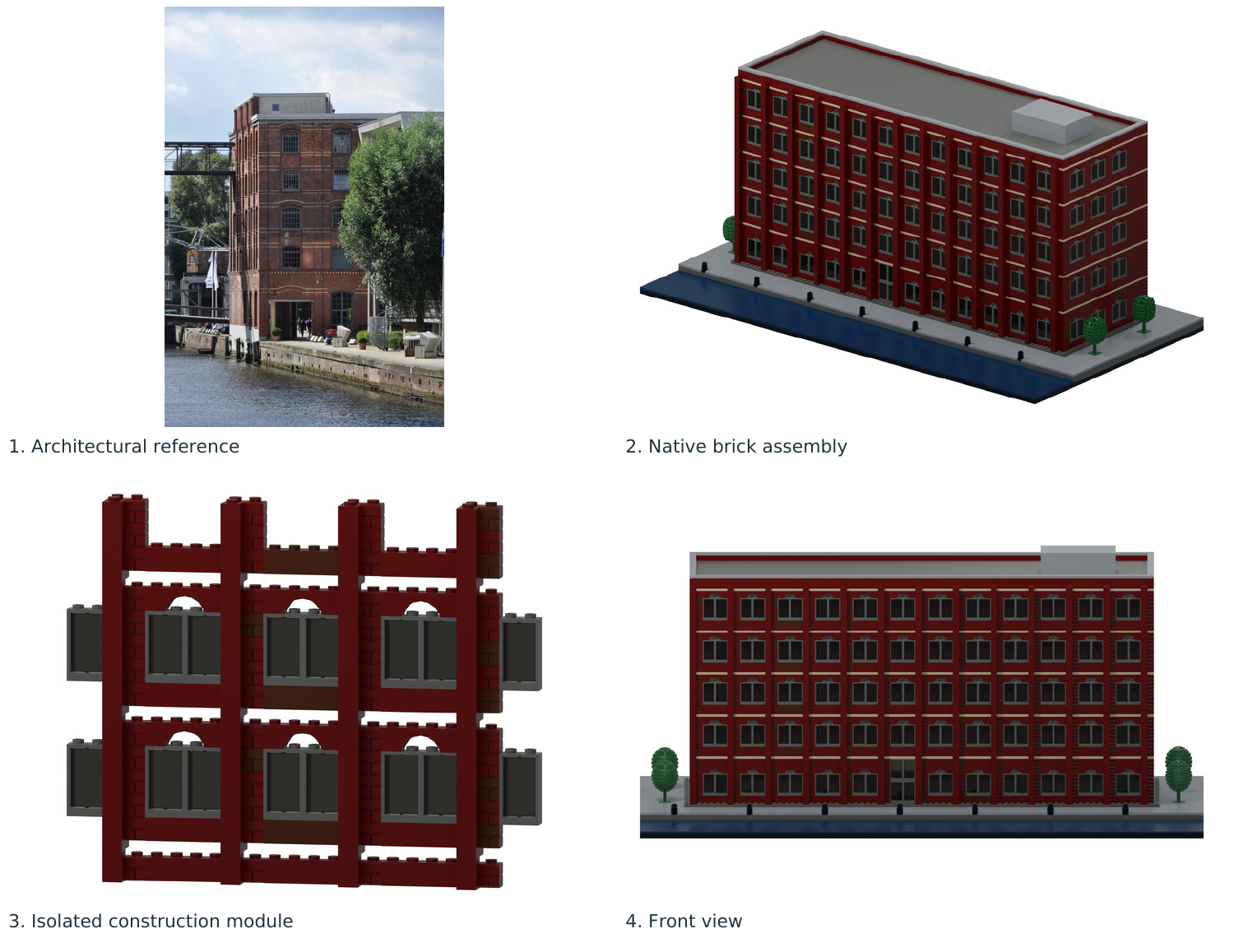}\end{center}
\noindent\textbf{Architecture and abstraction.} Five occupied levels with repeated paired dark window frames. Shallow arch lintels, red brick piers and thin pale sill courses. Long flat-roof silhouette and restrained roof service enclosure. Tiled waterfront promenade, quay edge, bollards and deciduous trees.

\noindent\textbf{Construction.} Native window frames with catalog glazing inserts. Native four-stud arch lintels. Two-layer cross-bonded floor diaphragms with dense interior posts.

\noindent\textbf{Limitations.} Facade bay count and width are compressed to the chosen display footprint. The adjoining modern buildings and high bridge are omitted.

\begingroup\footnotesize\raggedright\noindent\textbf{Image credits.} Ajepbah; \href{https://creativecommons.org/licenses/by-sa/3.0/de/deed.en}{CC BY-SA 3.0 de}. \href{https://commons.wikimedia.org/wiki/File:Harburger\_Schlo\%C3\%9Fstra\%C3\%9Fe\_22a\_(Hamburg-Harburg).1.26256.ajb.jpg}{Source}. Reference photographs show the present-day subject; historical superstructures may be interpretive. CAD views show native part geometry.\par\endgroup

\clearpage
\subsection*{49. Bushuis, Kloveniersburgwal -- Amsterdam}\label{model:50}
\noindent\textbf{4\,203 Parts.} Complete native assembly, including landscape and supports.
\begin{center}\includegraphics[width=\linewidth]{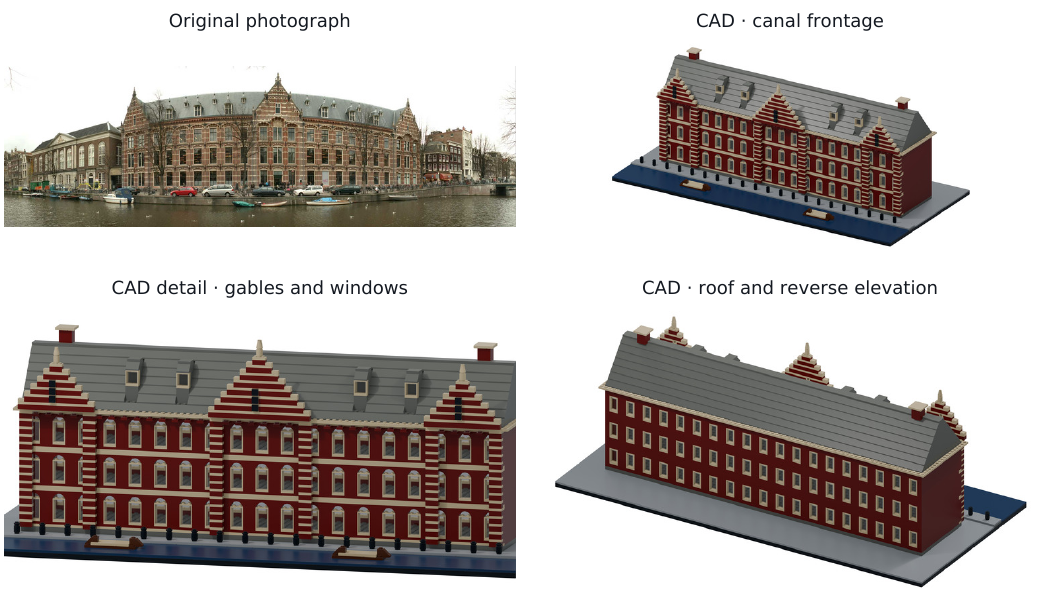}\end{center}
\noindent\textbf{Architecture and construction.} Three decorated gables, pale sandstone bands and repeated arched window heads identify the canal frontage of Amsterdam's Bushuis. Native slopes form the long roof and dormers, while layered bricks and small finials articulate the gable outlines. A canal-edge plinth, quay posts and two boats provide a compact urban setting. Floor plates tie together the masonry, and side studs carry the small gable-window motifs.

\noindent\textbf{Abstraction and limitations.} Window bays and dormers are compressed to the selected footprint. Small ornaments suggest the Neo-Renaissance sculpture without reproducing individual figures. The roof interior and boats are schematic, and the canal setting is a display composition. Physical assembly, stability and the availability of every element-colour combination remain unverified.

\begingroup\footnotesize\raggedright\noindent\textbf{Image credits.} Josh; \href{https://creativecommons.org/licenses/by-sa/3.0/}{CC BY-SA 3.0}. \href{https://commons.wikimedia.org/wiki/File:Bushuis-Adam-Kloveniersburggracht.jpg}{Source}. Photograph shown in full. CAD views: our agent-generated native-part assembly. Different views need not share a display scale.\par\endgroup

\clearpage
\subsection*{50. Casa Rosada, Buenos Aires}\label{model:98}
\noindent\textbf{2\,218 parts.} 70.4 $\times$ 44.8 $\times$ 22.4 cm (W $\times$ D $\times$ H). Eclectic Argentine civic architecture combining Italianate loggias and French-influenced roof forms.

\begin{center}\includegraphics[width=\linewidth]{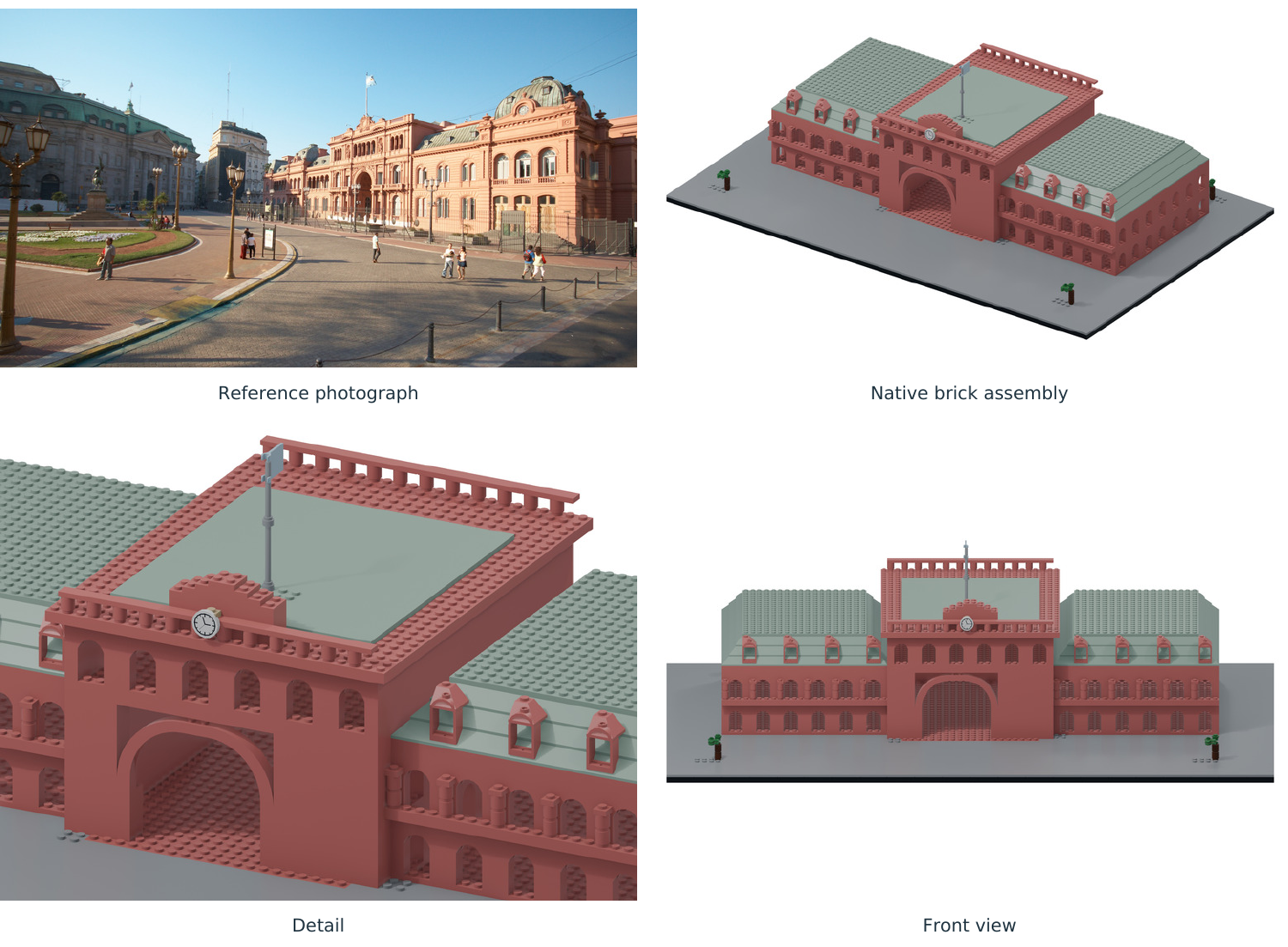}\end{center}
\noindent\emph{Architectural attribution:} \href{https://www.argentina.gob.ar/tamburini-y-la-casa-de-gobierno}{Francesco Tamburini} (central arch and unification of earlier buildings).\par

\noindent\textbf{Architecture and abstraction.} Warm pink twin wings joined by a deep monumental central arch. Repeated arched bays, projecting balcony line and an elevated central loggia. Green slate roof shells, dormers and a clock pediment facing Plaza de Mayo.

\noindent\textbf{Construction.} Native small arches and a large curved-top arch. Hollow masonry modules with large plate roof diaphragms. Double-convex native slopes, round balusters and framed dormers.

\noindent\textbf{Reference inputs.} The Argentine presidency history describes the unification of the former buildings through the central portico. Licensed broad facade photograph and architectural central-facade detail establish color and rhythm. \href{https://www.casarosada.gob.ar/international/argentine-government-house/history}{Source 1}. 

\noindent\textbf{Limitations.} The rear patios, eastward slope and asymmetry of the real building are compressed. The roof uses a stepped hip shell to suggest the mansard profile. Sculptural heraldry, tracery and exact flag artwork are abstracted; no physical test claimed.

\begingroup\footnotesize\raggedright\noindent\textbf{Image credit.} Taken by the uploader, w:es:Usuario:Barcex; \href{https://creativecommons.org/licenses/by-sa/3.0}{CC BY-SA 3.0}. \href{https://commons.wikimedia.org/wiki/File:Buenos\_Aires\_-\_Monserrat\_-\_Casa\_Rosada\_-\_20090829.jpg}{Photograph source}. Proportional resizing; no scene alteration. CAD panels show native part geometry.\par\endgroup

\clearpage
\subsection*{51. Old City Hall, Toronto}\label{model:99}
\noindent\textbf{3\,943 parts.} 64.0 $\times$ 54.4 $\times$ 44.2 cm (W $\times$ D $\times$ H). Richardsonian Romanesque civic architecture.

\begin{center}\includegraphics[width=\linewidth]{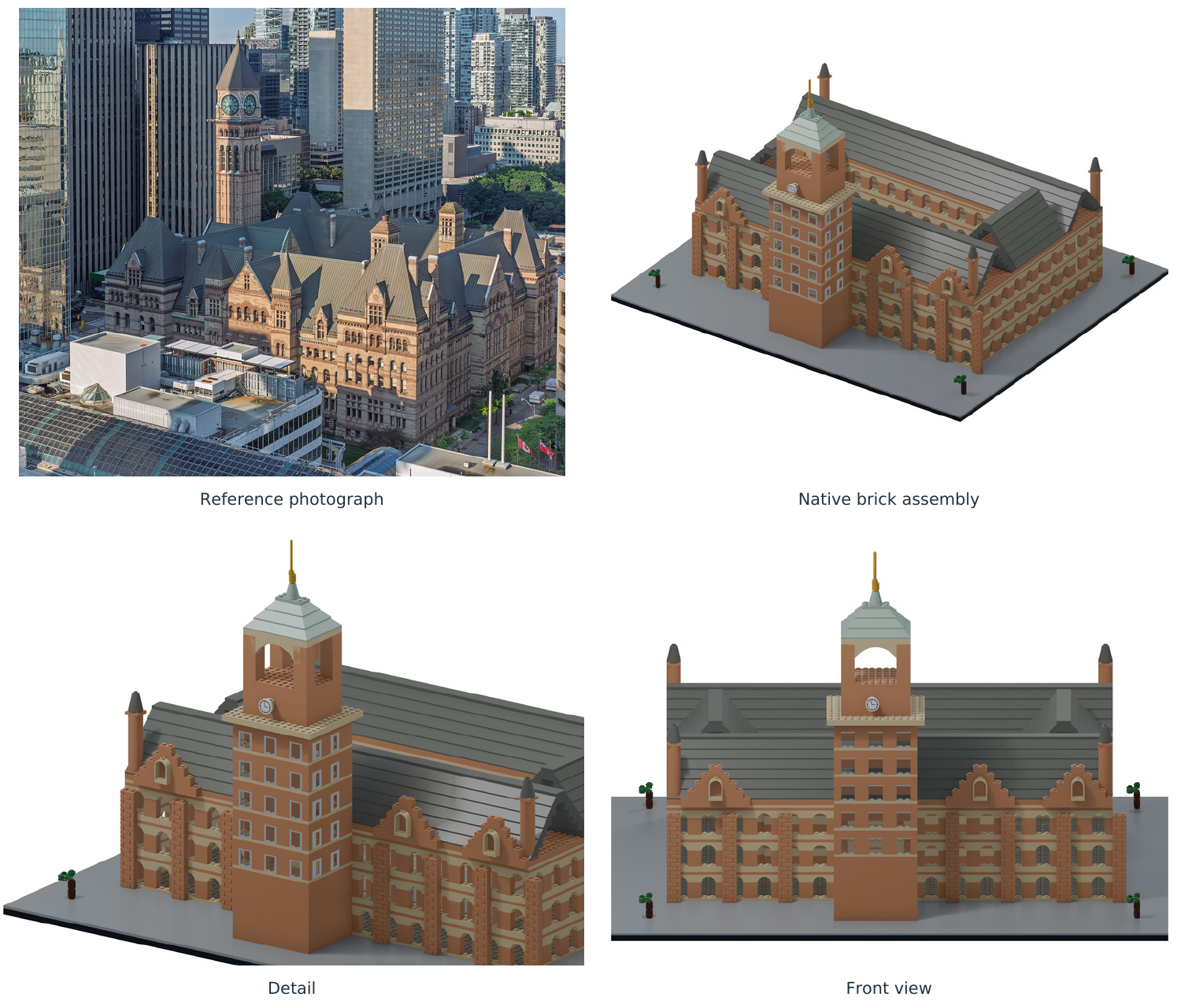}\end{center}
\noindent\emph{Architectural attribution:} \href{https://www.toronto.ca/explore-enjoy/festivals-events/old-city-hall-events/visiting-old-city-hall/}{E. J. Lennox}.\par

\noindent\textbf{Architecture and abstraction.} Asymmetric clock tower dominates a quadrangular courthouse around an open court. Warm sandstone, pale arch bands and deep loggias. A varied slate roofline includes steep gables and round corner turrets.

\noindent\textbf{Construction.} Hollow courtyard plan and real native arch openings. Native textured masonry bricks for rustication. Slope-shell roofs, small molded turrets and printed clock face.

\noindent\textbf{Reference inputs.} Toronto municipal architecture history identifies E. J. Lennox and Richardsonian Romanesque influence. Licensed aerial-oblique photographs inform the roof court, clock tower position and corner-gable rhythm. \href{https://www.toronto.ca/explore-enjoy/history-art-culture/online-exhibits/web-exhibits/web-exhibits-architecture-infrastructure/a-city-of-architects/}{Source 1}. 

\noindent\textbf{Limitations.} Stone grotesques and detailed asymmetries are symbolically represented. Courtyard proportions and tower footprint are compressed. Physical stability and all decorative specialty joints have not been certified.

\begingroup\footnotesize\raggedright\noindent\textbf{Image credit.} ArildV; \href{https://creativecommons.org/licenses/by-sa/4.0}{CC BY-SA 4.0}. \href{https://commons.wikimedia.org/wiki/File:Old\_Toronto\_City\_Hall\_August\_2017\_03.jpg}{Photograph source}. Proportional resizing; no scene alteration. CAD panels show native part geometry.\par\endgroup

\clearpage
\subsection*{52. Hofbräuhaus am Platzl — Munich}\label{model:73}
\noindent\textbf{8\,974 parts.} 80.0 $\times$ 62.4 $\times$ 33.5 cm (W $\times$ D $\times$ H). Munich Neo-Renaissance beer palace, with arcaded street frontage, ornamented gables and projecting oriel.

\begin{center}\includegraphics[width=\linewidth]{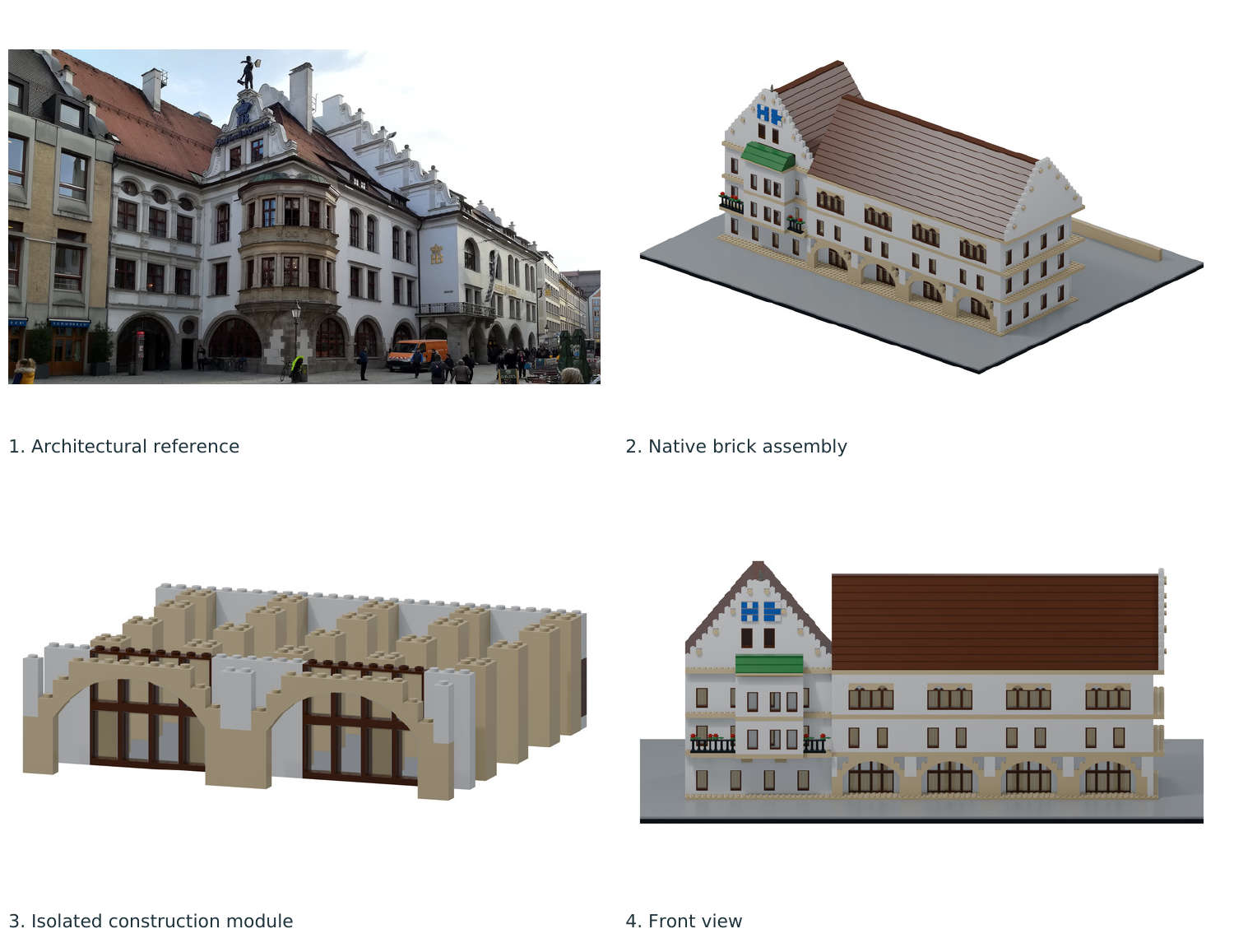}\end{center}
\noindent\emph{Architectural attribution:} \href{https://www.muenchen.de/sehenswuerdigkeiten/bauwerke-und-denkmaeler/hofbraeuhaus}{Max Littmann} (1896--97 building).\par

\noindent\textbf{Architecture and abstraction.} Street-front arcade with recessed glazing and repeated upper windows. Pale plaster, brown window frames, stone-coloured arches and steep reddish roof. Projecting oriel, small flower balcony and shaped Renaissance gables. A compressed sheltered beer garden with benches, chestnut trees and fountain.

\noindent\textbf{Construction.} Native twelve-stud arches with recessed glazing. Paired catalog window frames with matching glazing inserts. Cross-bonded floor diaphragms and concealed interior supports.

\noindent\textbf{Limitations.} The rear courtyard plan is compressed and simplified, not a measured reconstruction of every building wing. The projecting oriel is rectangular rather than reproducing every rounded or polygonal surface.

\begingroup\footnotesize\raggedright\noindent\textbf{Image credits.} H.Helmlechner; \href{https://creativecommons.org/licenses/by-sa/4.0}{CC BY-SA 4.0}. \href{https://commons.wikimedia.org/wiki/File:Hofbr\%C3\%A4uhaus\_am\_Platzl\_M\%C3\%BCnchen.jpg}{Source}. Reference photographs show the present-day subject; historical superstructures may be interpretive. CAD views show native part geometry.\par\endgroup

\clearpage
\subsection*{53. Früh am Dom · Historic Brauhaus Frontage}\label{model:74}
\noindent\textbf{4\,181 parts.} 51.2 $\times$ 32.0 $\times$ 33.4 cm (W $\times$ D $\times$ H). Historic Cologne town-house frontage: a pale stepped-gable house adjoining a classical sandstone restaurant facade.

\begin{center}\includegraphics[width=\linewidth]{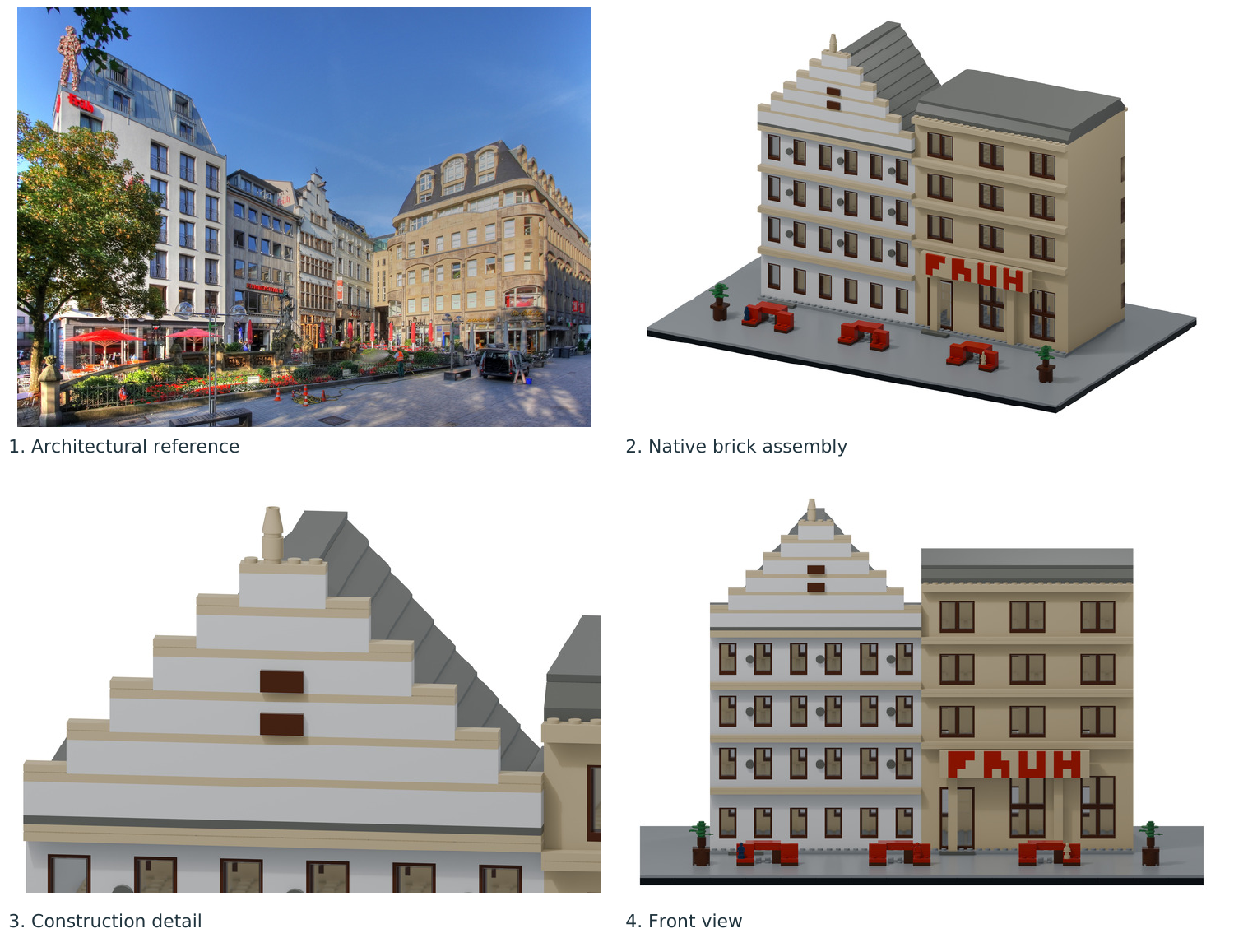}\end{center}
\noindent\textbf{Architecture and abstraction.} Stepped front gable and slate roof. Six slender mullioned bays across the older house. Three broader paired window bays in the neighbouring classical facade. Red brick-built FRUH lettering, cafe furniture and planted barrel tubs.

\noindent\textbf{Construction.} Genuine fitted 60593/60602 window frames and panes. Cross-bonded plates and explicit internal floor piers. Native 45-degree roof slopes.

\noindent\textbf{Limitations.} The irregular full property and rear rooms are compressed; rear windows are a consistent architectural completion, not a measured survey. Lettering is a block-brick FRUH approximation without umlaut or proprietary typeface.

\begingroup\footnotesize\raggedright\noindent\textbf{Image credits.} Raimond Spekking; \href{https://creativecommons.org/licenses/by-sa/4.0}{CC BY-SA 4.0}. \href{https://commons.wikimedia.org/wiki/File:Fr\%C3\%BCh\_Brauhaus\_K\%C3\%B6ln\_-\_Gesamtansicht\_(4602-04).jpg}{Source}. Reference photographs show the present-day subject; historical superstructures may be interpretive. CAD views show native part geometry.\par\endgroup

\clearpage
\subsection*{54. Heinzelmännchen Fountain · Cologne}\label{model:75}
\noindent\textbf{1\,795 parts.} 83.2 $\times$ 35.2 $\times$ 25.4 cm (W $\times$ D $\times$ H). Late nineteenth-century narrative fountain: a long carved stone wall, double staircase and an open ornamental canopy over the tailor’s wife.

\begin{center}\includegraphics[width=\linewidth]{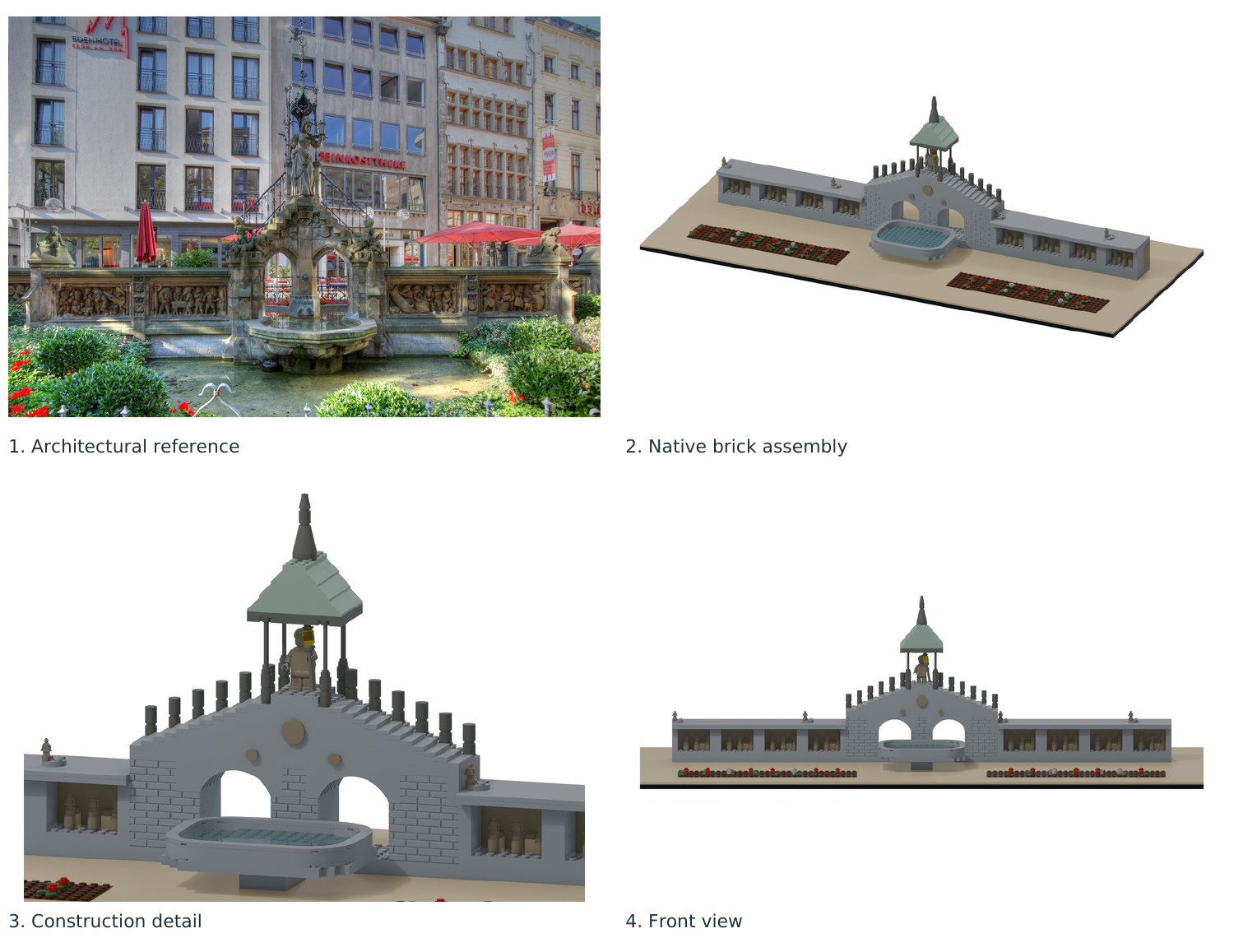}\end{center}
\noindent\emph{Architectural attribution:} \href{https://www.koelntourismus.de/kunst-kultur/sehenswuerdigkeiten/detail/heinzelmaennchenbrunnen}{Heinrich Renard} (architect) and Edmund Renard (sculptor).\par

\noindent\textbf{Architecture and abstraction.} Eight recessed narrative panels with small trade-figure abstractions. Opposed stairs over paired native arches. Larger central tailor’s-wife figure beneath a slender open canopy. Projecting curved stone basin with recessed water. Planted foreground with red and pink flowers.

\noindent\textbf{Construction.} Native 3308 arches bearing on full-height piers. Cross-bonded plinth and supported stepped stair flights. 90398 statuettes as miniature carved figures.

\noindent\textbf{Limitations.} Craft narratives and inscriptions are conveyed by figures and relief rhythm, not a literal reproduction of every carved scene. Stair railings and the iron canopy are reduced to connected balusters, thin antenna supports and a compact roof; fine metal scrollwork is omitted.

\begingroup\footnotesize\raggedright\noindent\textbf{Image credits.} Raimond Spekking; \href{https://creativecommons.org/licenses/by-sa/4.0}{CC BY-SA 4.0}. \href{https://commons.wikimedia.org/wiki/File:Heinzelm\%C3\%A4nnchenbrunnen\_-\_Gesamtansicht\_(4064-66).jpg}{Source}. Reference photographs show the present-day subject; historical superstructures may be interpretive. CAD views show native part geometry.\par\endgroup

\clearpage
\subsection*{55. Schottenhamel Festhalle — Oktoberfest}\label{model:72}
\noindent\textbf{5\,817 parts.} 67.2 $\times$ 57.6 $\times$ 26.4 cm (W $\times$ D $\times$ H). Bavarian festival hall with chalet-like gable frontage, timber balcony, white infill and a broad temporary tent roof.

\begin{center}\includegraphics[width=\linewidth]{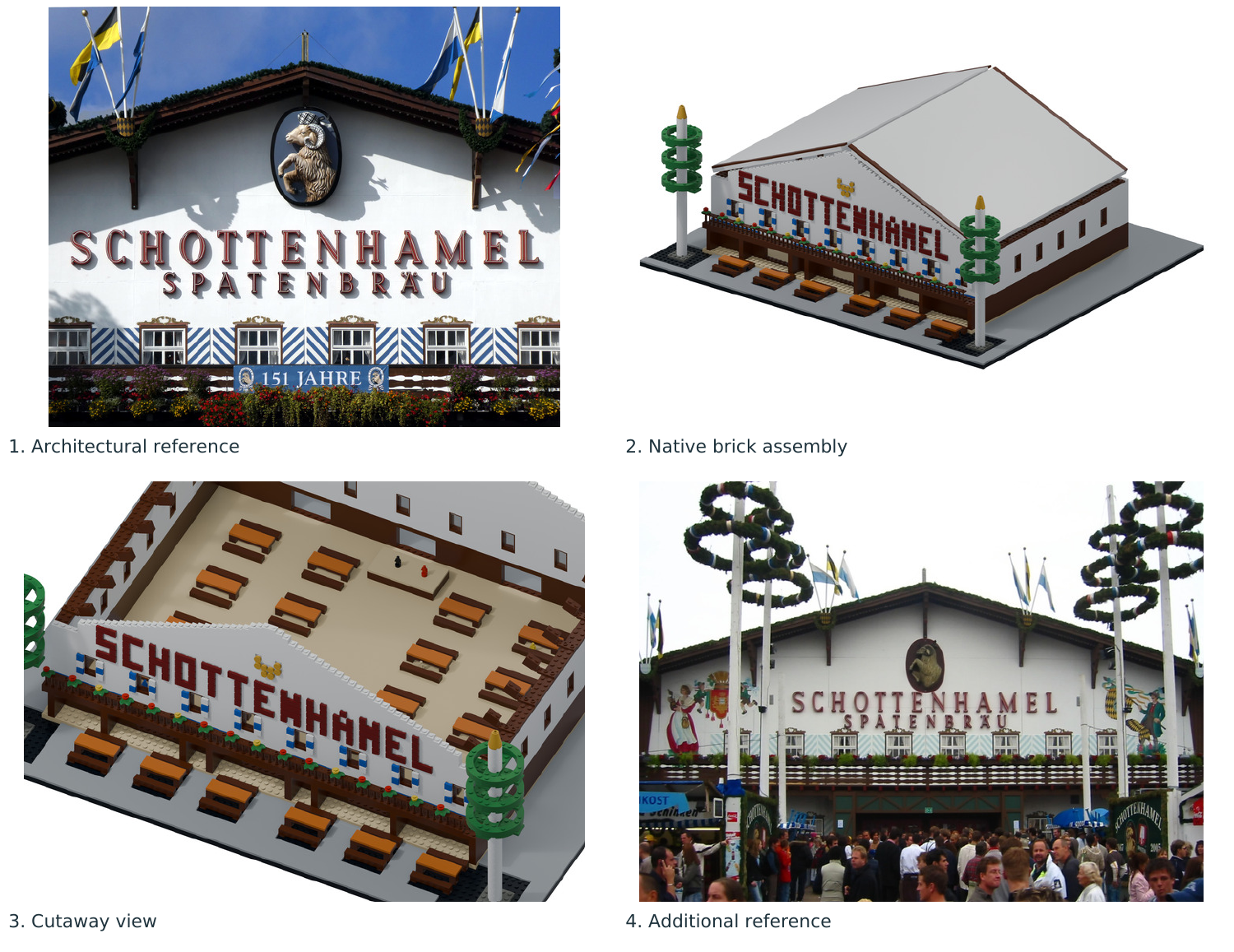}\end{center}
\noindent\textbf{Architecture and abstraction.} Broad white gable with raised brick-built Schottenhamel name. Raised front windows with native blue-white shutters, brown wooden balcony and flowers. Two tall white poles with three green festival wreaths each. Two native hinged white roof panels expose benches, tables and a bandstand.

\noindent\textbf{Construction.} Sixteen native 4275b/4276b finger-hinge pairs with exact shared axes. Two-layer bonded plate roof panels, tiled on top. Headlight brick and tile lettering.

\noindent\textbf{Limitations.} Tent depth and interior seating count are compressed. Painted human figures and the ornate ram emblem are abstracted; lettering is blockier than the real serif type.

\begingroup\footnotesize\raggedright\noindent\textbf{Image credits.} Renardo la vulpo; \href{https://creativecommons.org/licenses/by-sa/4.0}{CC BY-SA 4.0}. \href{https://commons.wikimedia.org/wiki/File:M\%C3\%BCnchen,\_Oktoberfest,\_151\_Jahre\_Schottenhamel,\_1.jpeg}{Source}. Andreas Steinhoff; \href{https://commons.wikimedia.org/wiki/File:Oktoberfest\_2005\_-\_Schottenhamel\_-\_front.jpg}{Attribution}. \href{https://commons.wikimedia.org/wiki/File:Oktoberfest\_2005\_-\_Schottenhamel\_-\_front.jpg}{Source}. Reference photographs show the present-day subject; historical superstructures may be interpretive. CAD views show native part geometry.\par\endgroup

\clearpage
\subsection*{56. Anhalter Bahnhof · Historical Reconstruction}\label{model:18}
\noindent\textbf{9\,742 Parts.} 102.40 $\times$ 140.80 $\times$ 44.06 cm (W $\times$ D $\times$ H).

\begin{center}\includegraphics[width=\linewidth]{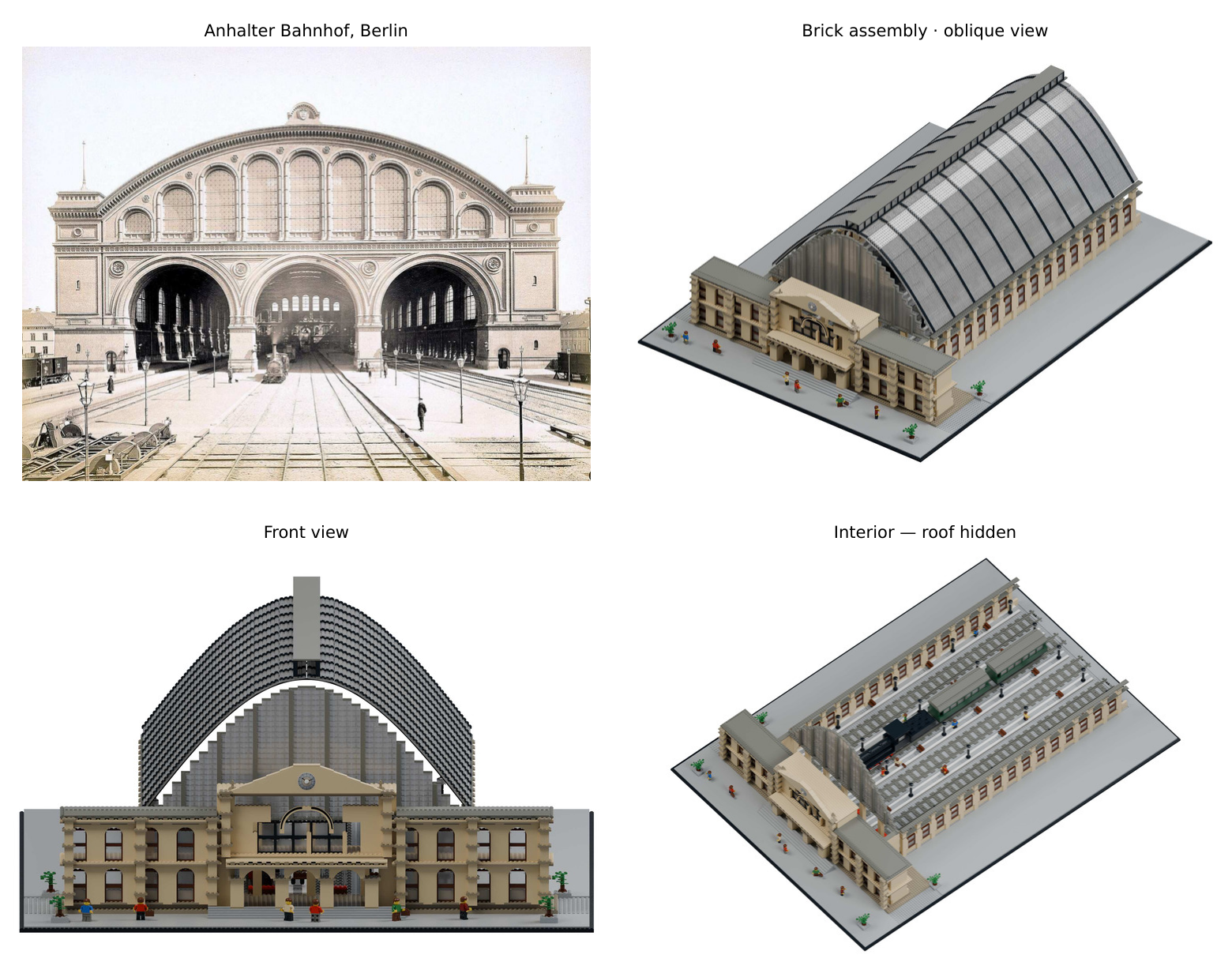}\end{center}
\noindent\emph{Architectural attribution:} \href{https://denkmaldatenbank.berlin.de/daobj.php?obj\_dok\_nr=09031114}{Franz Schwechten} (1876--80 station building).\par

\noindent\textbf{Architecture, Abstraction and Limitations.} Historical Anhalter Bahnhof combines a monumental entrance facade with a large glazed iron train shed. The minifigure scene includes the hall end wall, standard window frames and roof-arch segments formed from 24L hoses. The shortened station and static steam train form a display composition rather than an operational railway model.

\begingroup\raggedright\noindent\textbf{Construction.} Flexible train-shed roof arches (24L flexible hoses). Static hose poses; the roof framework requires prototype verification.\par\endgroup

\begingroup\footnotesize\noindent\textbf{Image Credits.} Hermann Rückwardt; Public domain. \href{https://commons.wikimedia.org/wiki/File:Anhalter\_Bahnhof,\_1881.jpg}{Source 1}. CAD views: our agent-generated part assemblies. \par\endgroup

\clearpage
\subsection*{57. Chhatrapati Shivaji Maharaj Terminus, Mumbai}\label{model:96}
\noindent\textbf{3\,610 parts.} 80.0 $\times$ 51.2 $\times$ 33.8 cm (W $\times$ D $\times$ H). Victorian Gothic Revival fused with Indian palatial architecture.

\begin{center}\includegraphics[width=\linewidth]{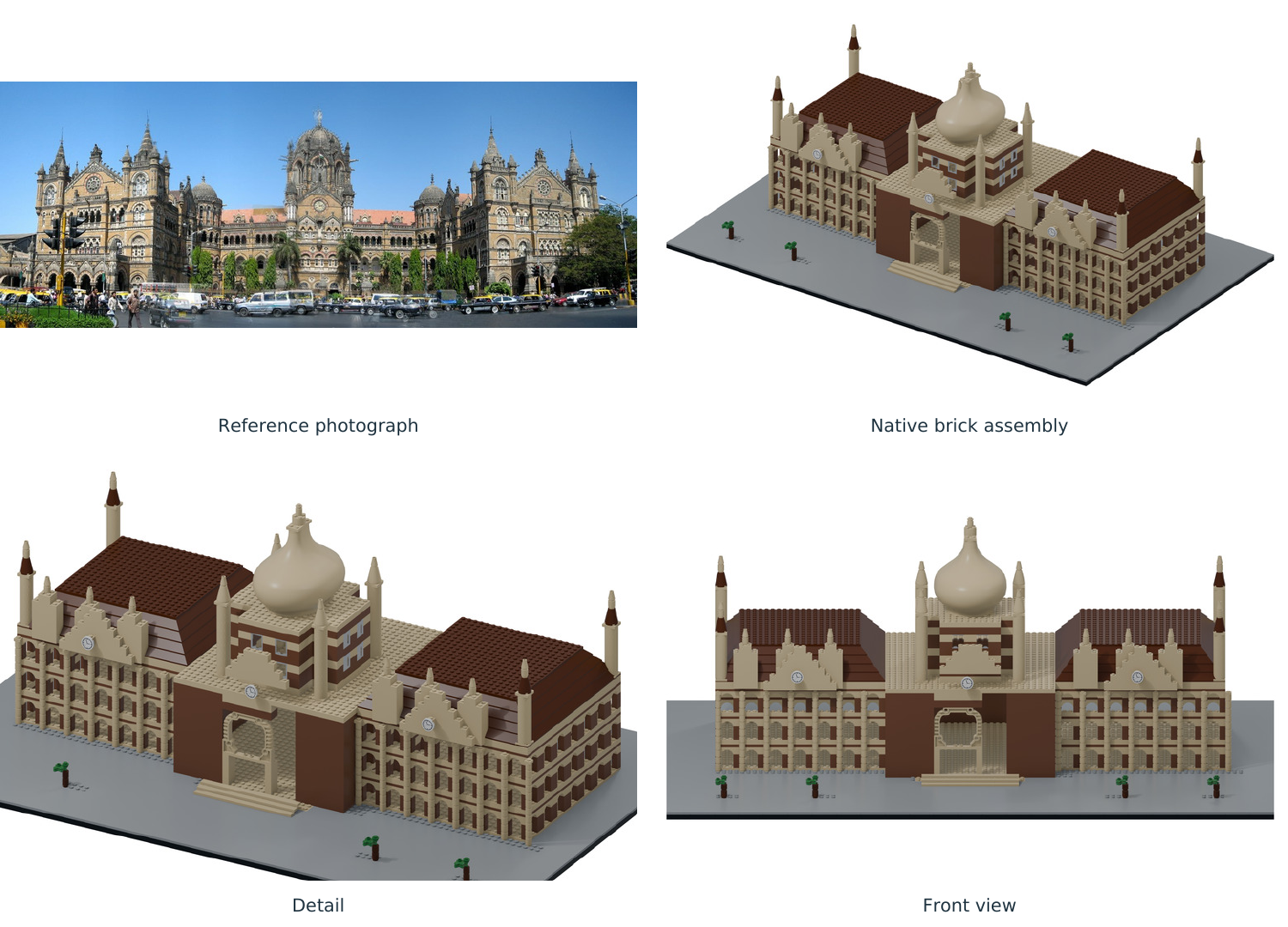}\end{center}
\noindent\emph{Architectural attribution:} \href{https://whc.unesco.org/en/list/945}{F. W. Stevens}.\par

\noindent\textbf{Architecture and abstraction.} A long polychrome arcaded facade is organized around a tall octagonal clock pavilion. The stone dome, corner turrets and dense pinnacles create the station silhouette. Deep central entry and open gallery registers contrast with the roof mass.

\noindent\textbf{Construction.} Native arches, round turrets and steep pointed finials. A hollow octagonal drum and genuine native hollow half-onion dome shells. Plate diaphragms and larger masonry pieces in hidden supports.

\noindent\textbf{Reference inputs.} UNESCO describes the Victorian Gothic and Indian architectural synthesis, dome, turrets, pointed arches and irregular plan. Licensed front and overall exterior images supply facade color, central dome and roof hierarchy. \href{https://whc.unesco.org/en/list/945/}{Source 1}. \href{https://culture.gov.in/chhatrapati-shivaji-terminus-formerly-victoria-terminus}{Source 2}. 

\noindent\textbf{Limitations.} The station plan is compressed into its best-known main frontage and returns; track sheds are omitted. Round small arches abstract the finest pointed tracery at this scale. Sculptural figures and the oval molded dome profile are abstractions rather than surveyed reproductions; physical stability remains untested.

\begingroup\footnotesize\raggedright\noindent\textbf{Image credit.} fish-bone; \href{https://creativecommons.org/licenses/by-sa/2.0}{CC BY-SA 2.0}. \href{https://commons.wikimedia.org/wiki/File:Victoria\_Terminus,\_Mumbai.jpg}{Photograph source}. Proportional resizing; no scene alteration. CAD panels show native part geometry.\par\endgroup

\clearpage
\subsection*{58. Einstein Tower · Three Sizes}\label{model:10}
\begin{center}\includegraphics[width=\linewidth]{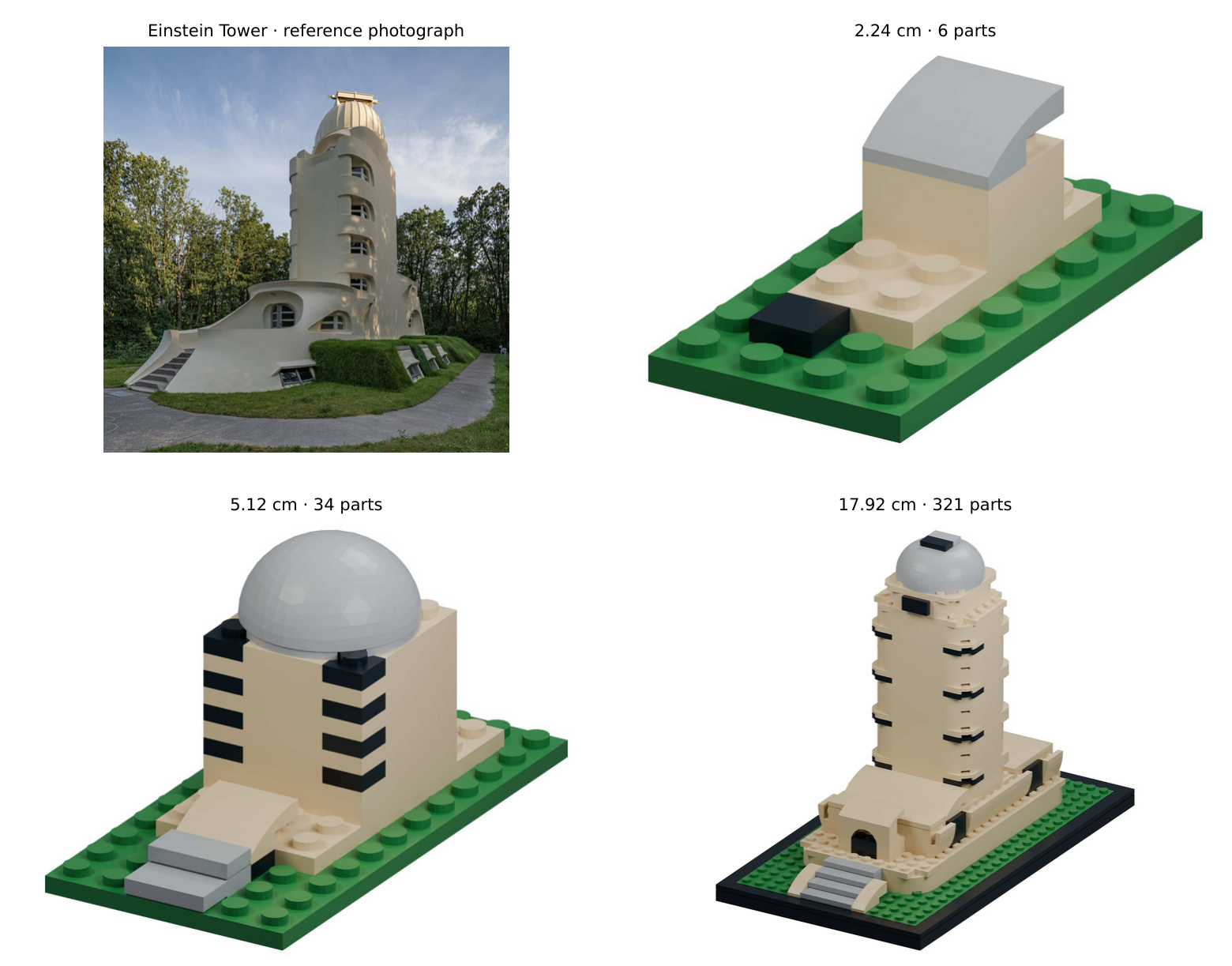}\end{center}
\noindent\emph{Architectural attribution:} \href{https://www.aip.de/de/institute/locations/einstein-tower/}{Erich Mendelsohn}.\par

\noindent\textbf{Three Sizes, One Subject.} Heights of 2.24 / 5.12 / 17.92 cm and 6 / 34 / 321 parts. Each view fills its panel to support shape comparison; the views do not share a display scale. Increasing size permits stronger mass articulation, a more distinct entrance and a differentiated crown. Sections~\ref{supp:einstein-protocol} and~\ref{supp:einstein-example} give the measurement protocol and component scores.\par

\begingroup\footnotesize\noindent\textbf{Image Credits.} A.Savin, Wikipedia; \href{https://artlibre.org/licence/lal/en/}{Free Art License 1.3}. \href{https://commons.wikimedia.org/wiki/File:Potsdam\_Telegrafenberg\_asv2023-09\_img4.jpg}{Source 1}. CAD views: our agent-generated part assemblies. \par\endgroup

\clearpage
\subsection*{59. Bauhaus · Dessau}\label{model:36}
\noindent\textbf{968 Parts.} 38.40 $\times$ 32.00 $\times$ 12.16 cm (W $\times$ D $\times$ H).

\begin{center}\includegraphics[width=\linewidth]{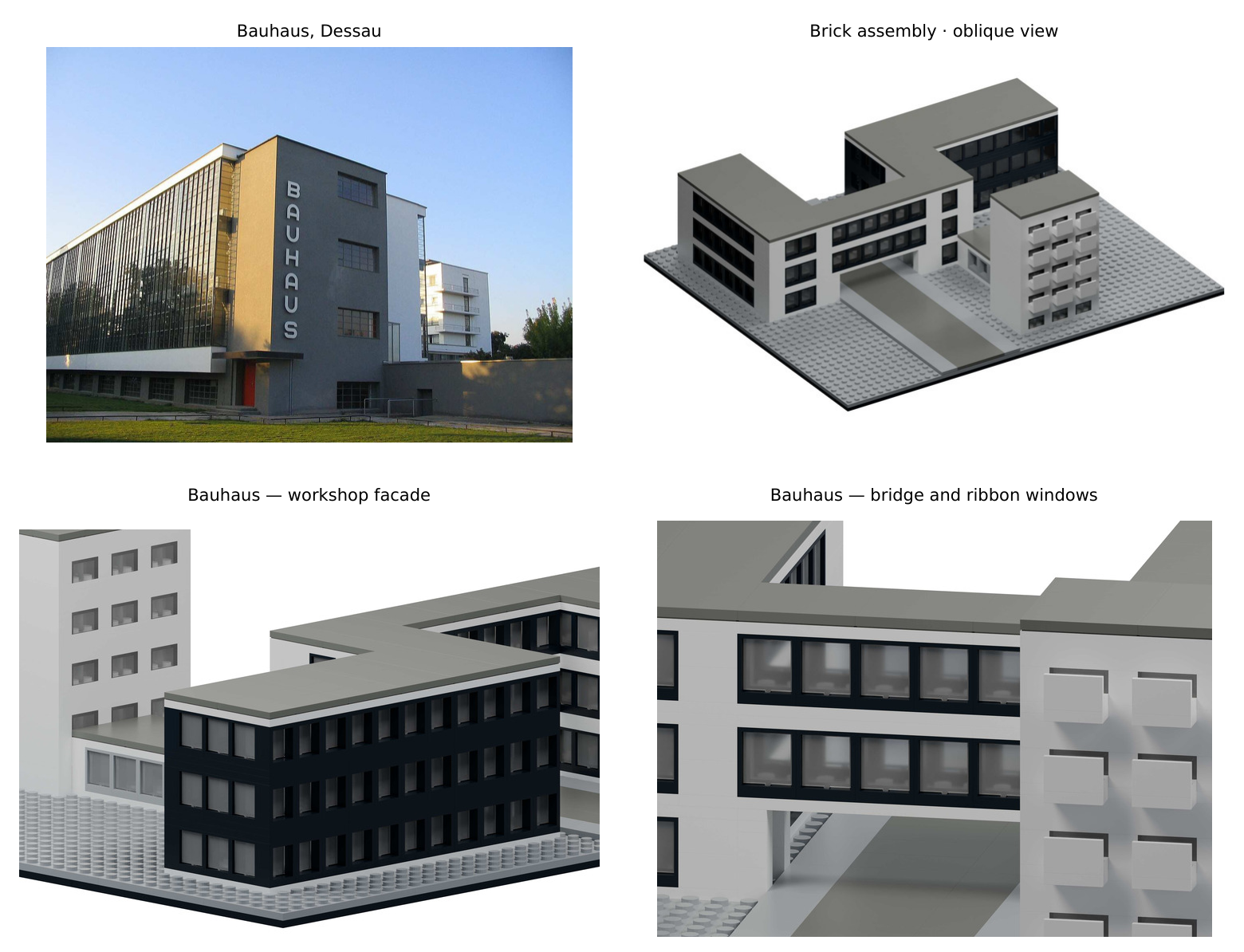}\end{center}
\noindent\emph{Architectural attribution:} \href{https://bauhaus-dessau.de/en/venues/bauhaus-building/}{Walter Gropius and his office}.\par

\noindent\textbf{Architecture, Abstraction and Limitations.} Bauhaus Dessau is characterized by asymmetric volumes, a bridge over open space and workshop glazing. Standard window frames with transparent inserts form a coarsened grid within five named volumes. The model preserves the spatial topology, while heights, facade divisions and bridge dimensions remain miniature design choices.

\begingroup\raggedright\noindent\textbf{Construction.} Standard transparent facade modules (parts 60592, 60601). One hundred and sixty-one frame/insert assemblies in the complete model; coarser than the actual curtain wall.\par\endgroup

\noindent1. Bauhaus -- Workshop Facade. Close view of the existing window frames and inserts of the workshop facade.

\noindent2. Bauhaus -- Bridge and Ribbon Window. Detail of the existing bridge wing with its ribbon window and elevated passage.

\begingroup\footnotesize\noindent\textbf{Image Credits.} Cethegus (original uploader; own photograph, 2005); Public domain. \href{https://commons.wikimedia.org/wiki/File:Bauhaus-Dessau\_main\_building.jpg}{Source 1}. CAD views: our agent-generated part assemblies. \par\endgroup

\clearpage
\subsection*{60. Unité d'Habitation · Marseille}\label{model:15}
\noindent\textbf{2\,094 Parts.} 46.40 $\times$ 17.60 $\times$ 18.72 cm (W $\times$ D $\times$ H).

\begin{center}\includegraphics[width=\linewidth]{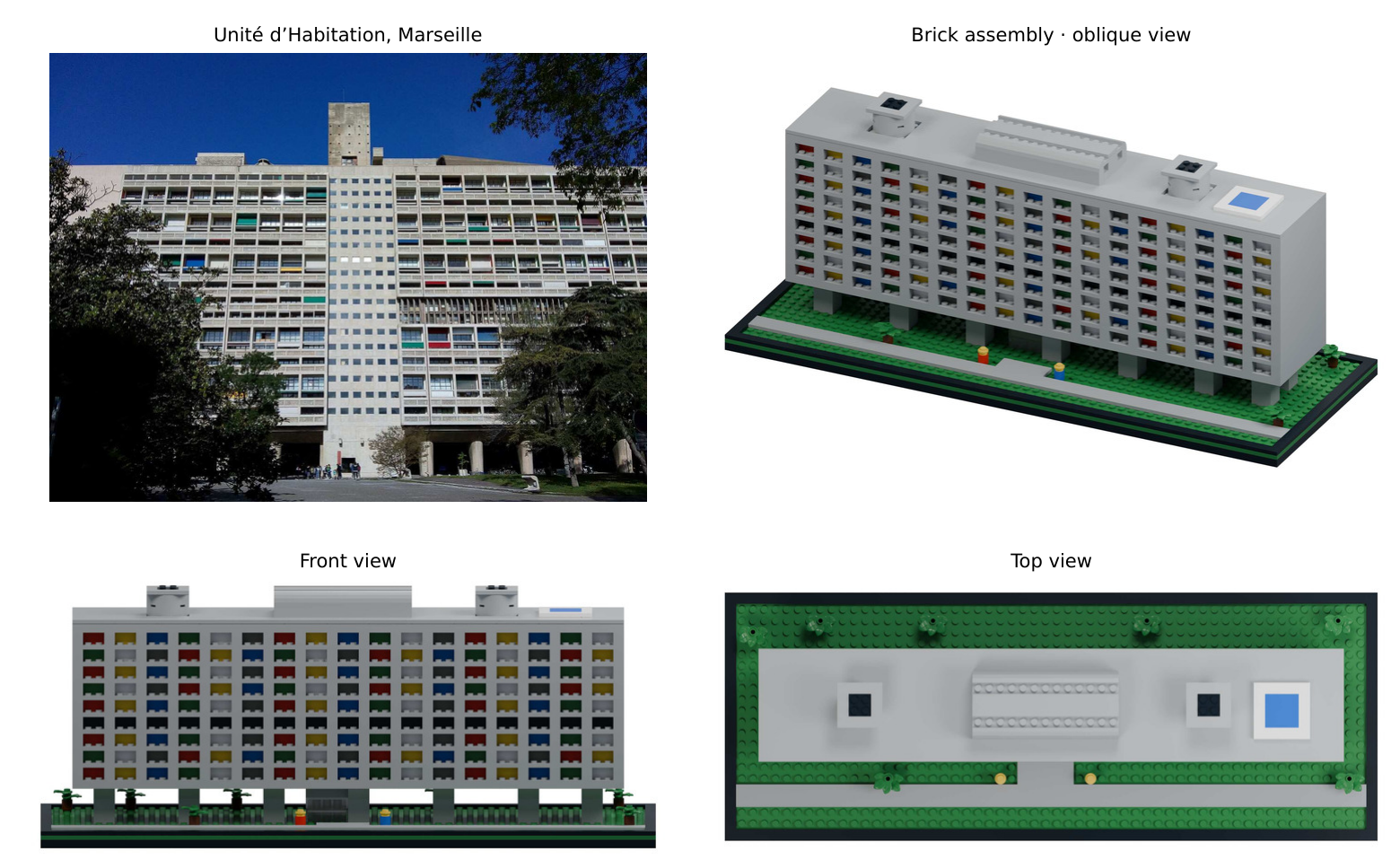}\end{center}
\noindent\emph{Architectural attribution:} \href{https://www.fondationlecorbusier.fr/oeuvre-architecture/realisations-unite-dhabitation-marseille-france-1945-1952/}{Le Corbusier and his atelier}.\par

\noindent\textbf{Architecture, Abstraction and Limitations.} The Unité presents an elongated residential slab on pilotis, deep coloured loggias and an independent roofscape. Inverted slopes spread the column heads, stacked facade fields create actual recesses, and curved slopes form the roof vault. Nine facade bands abstract the rhythm rather than reproduce the exact storey count or colour arrangement.

\begingroup\raggedright\noindent\textbf{Construction.} Splayed pilotis heads (part 3660). Twenty-eight inverted slopes in CAD; no load verification. Deep coloured loggias (parts 3005, 3035, 3036). Transfer of recess and void principles, not a bracket technique. Vaulted rooftop structures (parts 6091, 85080). Moulded curvature rather than a free-form shell.\par\endgroup

\begingroup\footnotesize\noindent\textbf{Image Credits.} Iantomferry; \href{https://creativecommons.org/licenses/by-sa/4.0/}{CC-BY-SA-4.0}. \href{https://en.wikipedia.org/wiki/File:Unit\%C3\%A9\_d\%27habitation\_Marseille,\_France.jpg}{Source 1}. CAD views: our agent-generated part assemblies. \par\endgroup

\clearpage
\subsection*{61. Plan Obus, Algiers — Unbuilt Urban Vision}\label{model:103}
\noindent\textbf{3\,851 parts.} 70.4 $\times$ 44.8 $\times$ 12.8 cm (W $\times$ D $\times$ H). Unbuilt modernist urban megastructure, Le Corbusier and Pierre Jeanneret, Algiers studies of the 1930s

\begin{center}\includegraphics[width=\linewidth]{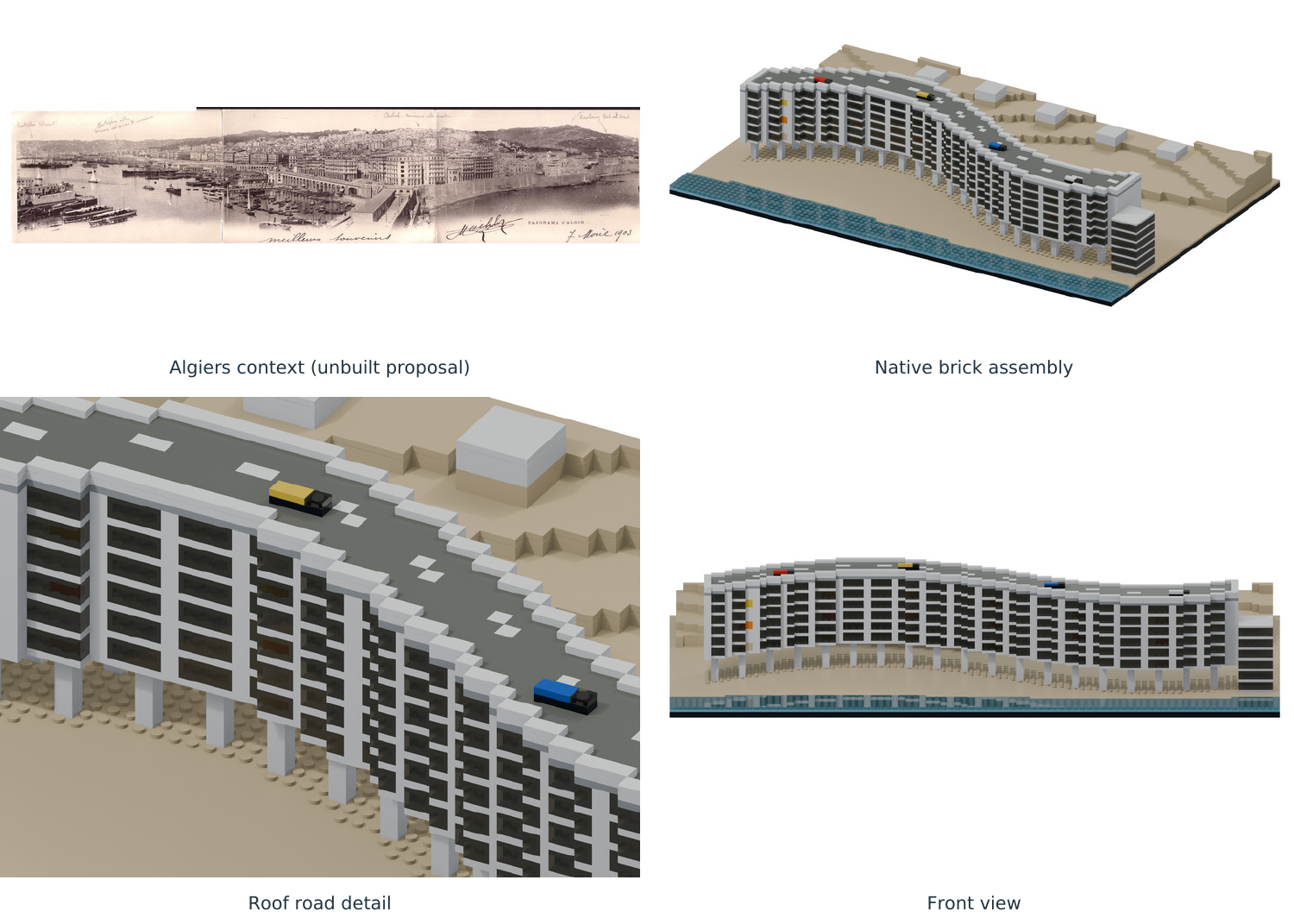}\end{center}
\noindent\emph{Architectural attribution:} \href{https://www.fondationlecorbusier.fr/oeuvre-architecture/projets-urbanisme-projets-abch-alger-algerie-1930/}{Le Corbusier and Pierre Jeanneret}: unbuilt proposal.\par

\noindent\textbf{Architecture and abstraction.} Long curving inhabited viaduct above open pilotis. A continuous road with microcars runs on the roof. Repeated dwelling cells and selective infill colours.

\noindent\textbf{Construction.} Bonded plate bands trace a stud-grid sinusoidal plan. Hollow cellular facade with native transparent window bricks. Separate open support level and tiled roof road make the programme readable.

\noindent\textbf{Reference inputs.} Fondation Le Corbusier project documentation informs the unbuilt inhabited viaduct and its rooftop road. The licensed historic panorama supplies Algiers city context only; it does not depict the proposal or directly determine the model geometry. \href{https://www.fondationlecorbusier.fr/oeuvre-architecture/projets-urbanisme-projets-abch-alger-algerie-1930/}{Source 1}. 

\noindent\textbf{Limitations.} This is an interpretive visualization of an unbuilt proposal, not a reconstruction of an existing city or an endorsed urban intervention. The long geographic extent is severely compressed; housing cells, height and curvature summarize the concept rather than a particular archival drawing. Original foundation drawings are copyrighted and are cited for research only; the licensed Algiers photograph is contextual and does not show the proposal.

\begingroup\footnotesize\raggedright\noindent\textbf{Image credit.} Unknown photographer; ETH-Bibliothek Zürich, Bildarchiv, Fel\_034342-RE, c. 1903; \href{https://commons.wikimedia.org/wiki/File:Alger\_Panorama\_Fel\_034342-RE.jpg}{Public domain}. \href{https://commons.wikimedia.org/wiki/File:Alger\_Panorama\_Fel\_034342-RE.jpg}{Photograph source}. Proportional resizing; no scene alteration. CAD panels show native part geometry.\par\endgroup

\clearpage
\subsection*{62. Zentrum Paul Klee · Flexible Roofs}\label{model:16}
\noindent\textbf{1\,196 Parts.} 68.80 $\times$ 32.00 $\times$ 8.33 cm (W $\times$ D $\times$ H).

\begin{center}\includegraphics[width=\linewidth]{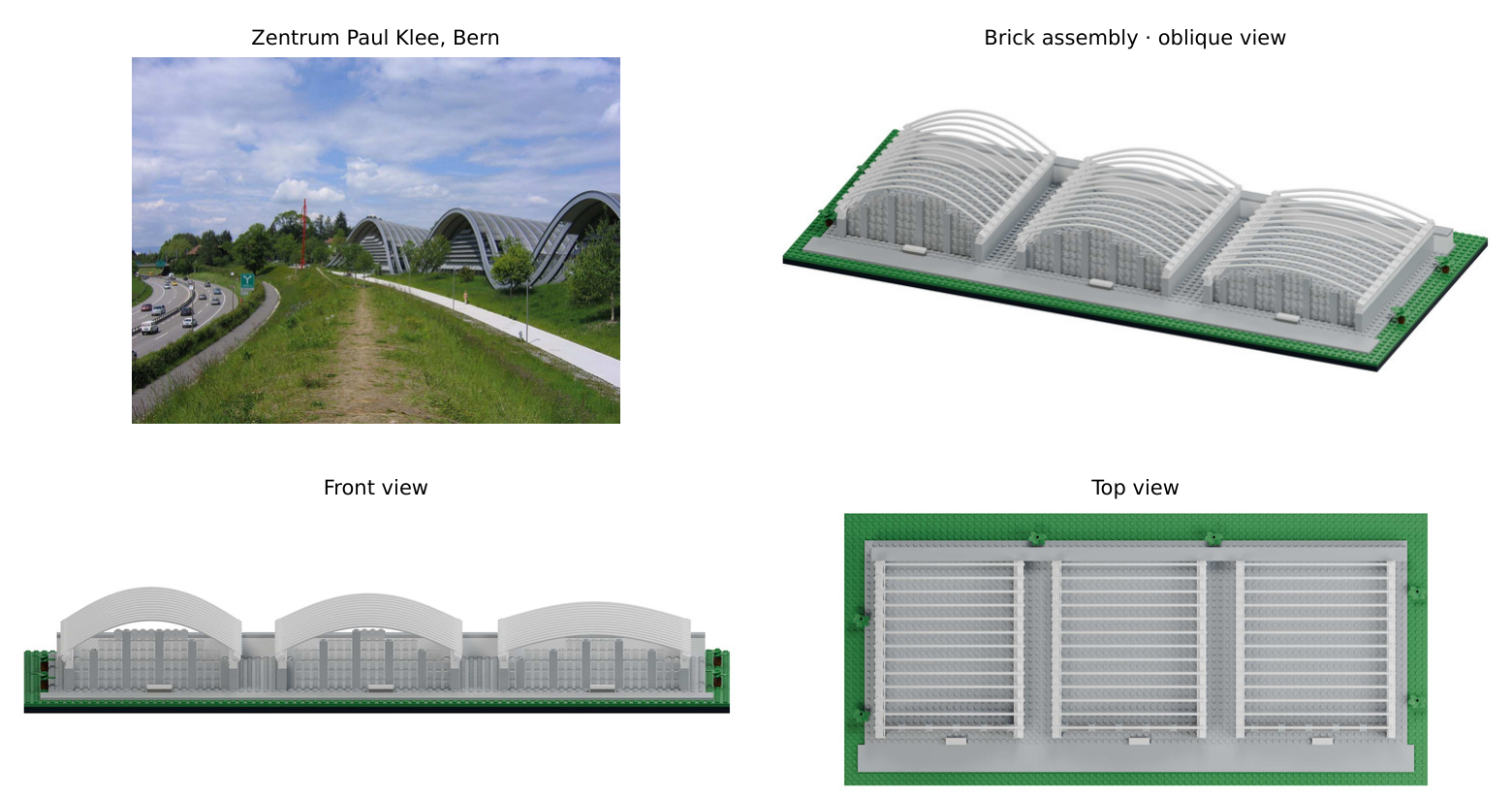}\end{center}
\noindent\emph{Architectural attribution:} \href{https://www.zpk.org/en/about-us/architecture}{Renzo Piano}.\par

\noindent\textbf{Architecture, Abstraction and Limitations.} Zentrum Paul Klee is interpreted as three roof waves of different heights within a landscape. Each wave uses thirteen uncut 24L hoses in geometrically length-preserving profiles between hinge-aligned clips. The open ribs substitute for the continuous roof skin; material stress and sustained holding force are not established.

\begingroup\raggedright\noindent\textbf{Construction.} Length-preserving flexible roof ribs (catalogue principles 11, 13; 24L hoses). Elastica geometry without material or creep simulation. Tangent-aligned clip hinges (catalogue principles 6, 12; parts 3937, 3938, 15712). Seventy-eight hinge pairs/clips for 39 hoses.\par\endgroup

\begingroup\footnotesize\noindent\textbf{Image Credits.} Norbert Aepli, Switzerland; \href{https://creativecommons.org/licenses/by/2.5}{CC BY 2.5}. \href{https://commons.wikimedia.org/wiki/File:Zentrum\_Paul\_Klee\_Bern\_17.JPG}{Source 1}. CAD views: our agent-generated part assemblies. \par\endgroup

\clearpage
\subsection*{63. Sydney Opera House}\label{model:13}
\noindent\textbf{1\,172 Parts.} 38.40 $\times$ 35.20 $\times$ 15.05 cm (W $\times$ D $\times$ H).

\begin{center}\includegraphics[width=\linewidth]{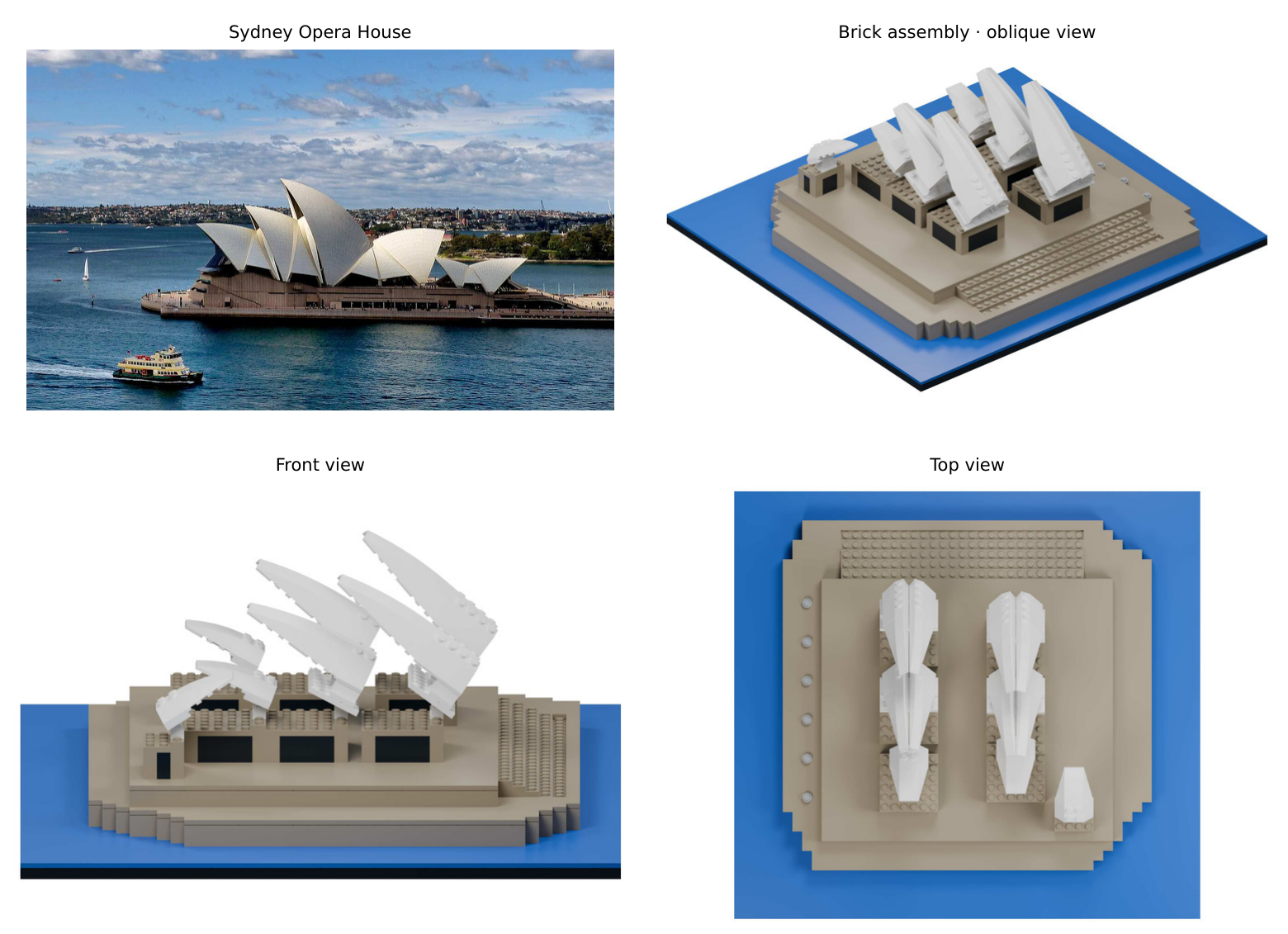}\end{center}
\noindent\emph{Architectural attribution:} \href{https://www.sydneyoperahouse.com/our-story/jorn-utzon}{Jørn Utzon} (original design and shells); \href{https://www.sydneyoperahouse.com/our-story/peter-hall-and-completion-opera-house}{Peter Hall and team} (completion and interiors).\par

\noindent\textbf{Architecture, Abstraction and Limitations.} The Opera House is recognizable through two parallel auditorium groups and its rising white roof shells. Fifteen standard hinge pairs combine roof inclination and transverse folding of paired curved wedges. The shells are a sculptural approximation rather than an exact common spherical geometry or a physically secured hinge configuration.

\begingroup\raggedright\noindent\textbf{Construction.} Roof wedges folded about two axes (parts 3937, 3938). Fifteen hinge pairs in the complete model; angle retention is untested.\par\endgroup

\begingroup\footnotesize\noindent\textbf{Image Credits.} Bernard Spragg. NZ from Christchurch, New Zealand; \href{http://creativecommons.org/publicdomain/zero/1.0/deed.en}{CC0}. \href{https://commons.wikimedia.org/wiki/File:Sydney\_Australia.\_(21339175489).jpg}{Source 1}. CAD views: our agent-generated part assemblies. \par\endgroup

\clearpage
\subsection*{64. Sluishuis · Amsterdam}\label{model:12}
\noindent\textbf{2\,717 Parts.} 36.80 $\times$ 36.80 $\times$ 16.16 cm (W $\times$ D $\times$ H).

\begin{center}\includegraphics[width=\linewidth]{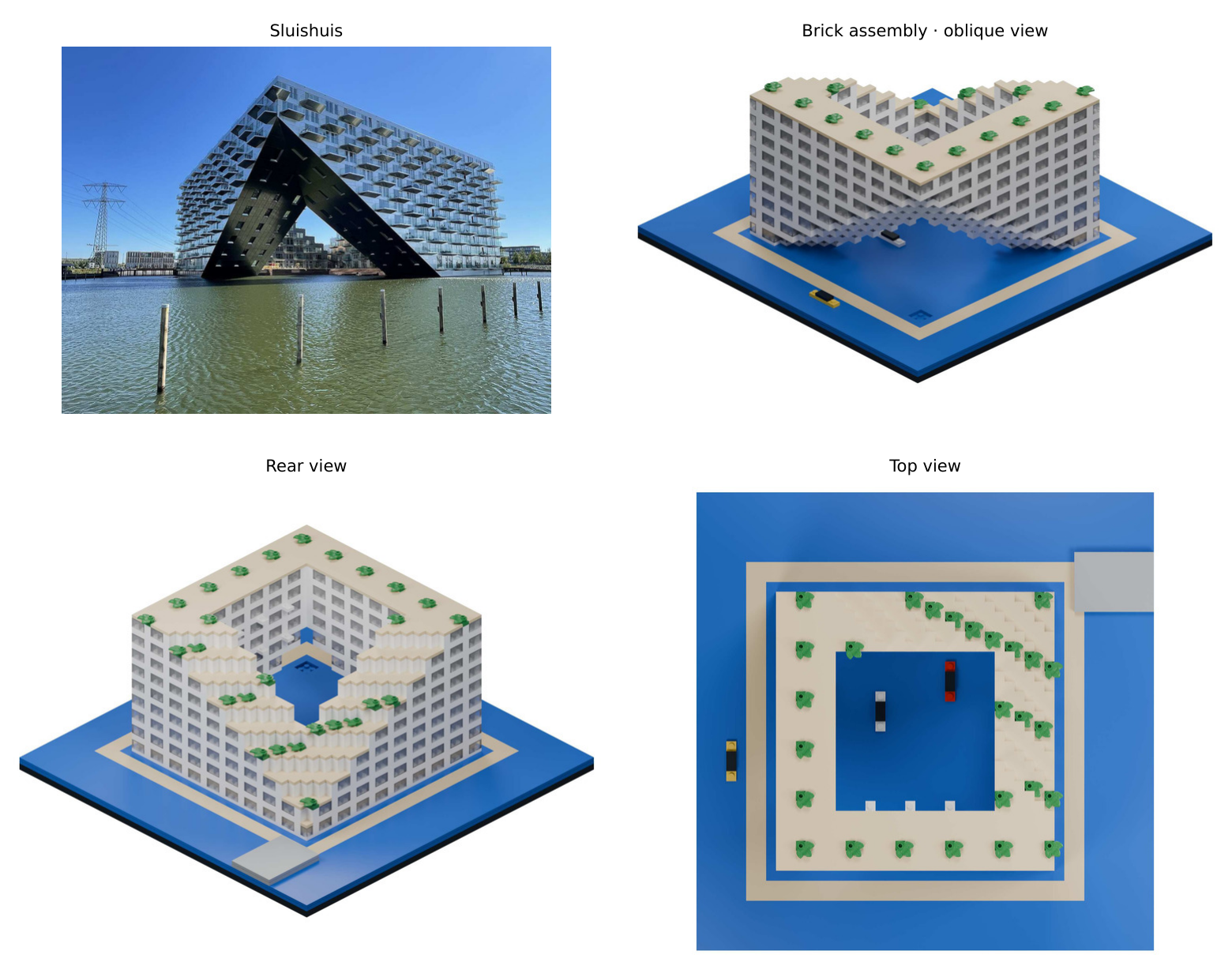}\end{center}
\noindent\emph{Architectural attribution:} \href{https://www.vanrossumbv.nl/projecten/sluishuis/}{BIG and Barcode Architects}.\par

\noindent\textbf{Architecture, Abstraction and Limitations.} Sluishuis combines an enclosed residential block with one corner lifted above the water and a terraced opposite side. White floor bands, transparent window courses and recessed balconies abstract its contemporary sculptural form. Its open waterfront corner is supported by the surrounding building mass in the digital model; physical load capacity has not been measured.

\begingroup\raggedright\noindent\textbf{Construction.} Offset storeys and actual transparent windows (parts 3004, 3005, 3710). The storeys contain 335 transparent 3004 and 75 transparent 3005 pieces, creating a continuous glazed facade.\par\endgroup

\begingroup\footnotesize\noindent\textbf{Image Credits.} Hay Kranen; \href{https://creativecommons.org/licenses/by/4.0}{CC BY 4.0}. \href{https://commons.wikimedia.org/wiki/File:Sluishuis.jpg}{Source 1}. CAD views: our agent-generated part assemblies. \par\endgroup

\clearpage
\subsection*{65. Centre Pompidou}\label{model:43}
\noindent\textbf{4\,599 Parts.} 70.40 $\times$ 43.20 $\times$ 20.66 cm (W $\times$ D $\times$ H).

\begin{center}\includegraphics[width=\linewidth]{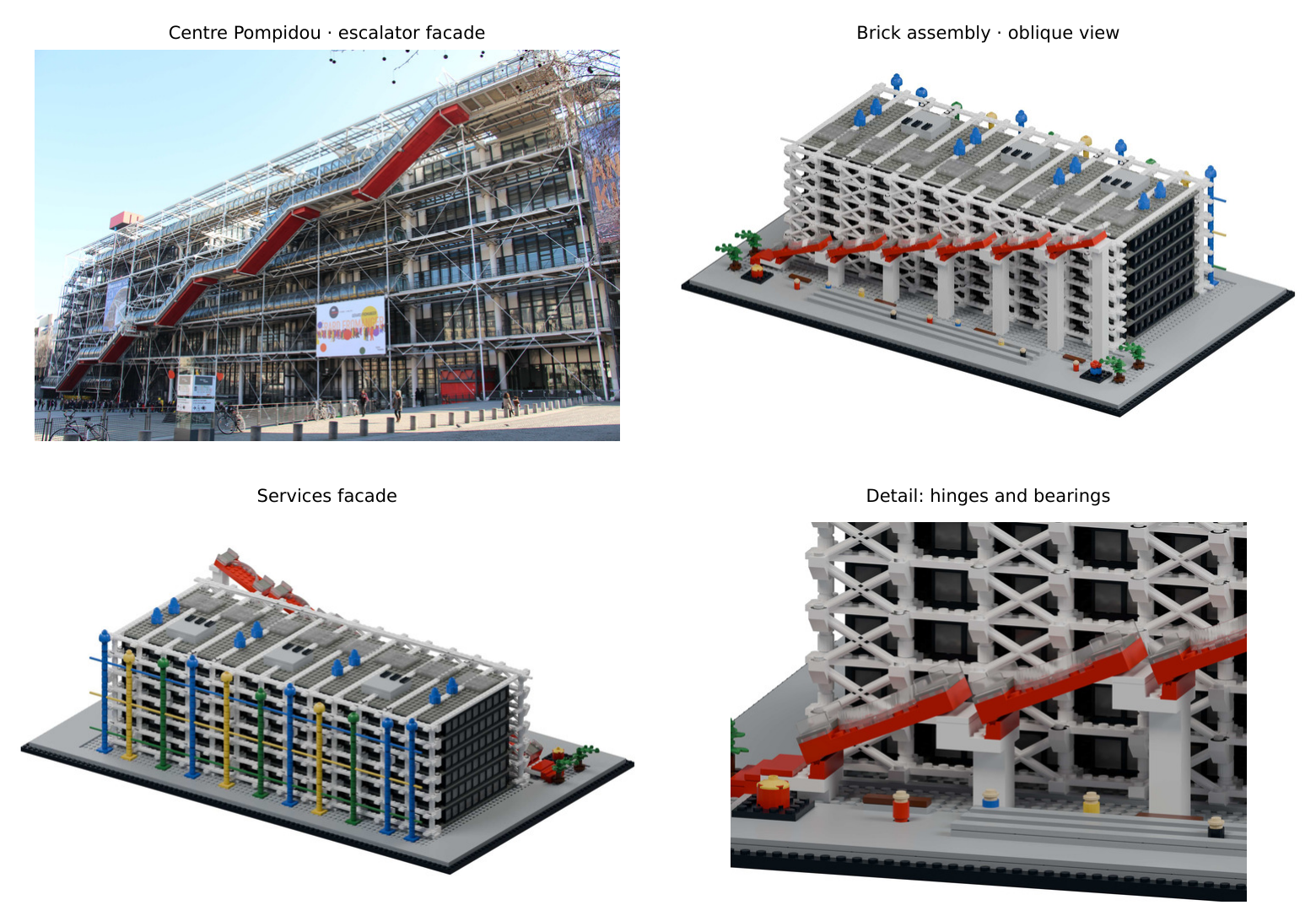}\end{center}
\noindent\emph{Architectural attribution:} \href{https://www.centrepompidou.fr/en/offre-aux-professionnels/enseignants/dossiers-ressources-sur-lart/larchitecture-du-centre-pompidou/architectes-et-ingenieurs}{Renzo Piano and Richard Rogers}; Gianfranco Franchini co-authored the competition proposal.\par

\noindent\textbf{Architecture, Abstraction and Limitations.} Centre Pompidou is recognizable through its external skeleton, coloured services and red escalator enclosure. Six inclined plate runs sit on standard hinge pairs and upper brackets and carry curved transparent windscreens. The escalator is a static assembly. The extra columns below the escalator are absent from the actual building. They support the digital assembly but distort the open circulation space below it.

\begingroup\raggedright\noindent\textbf{Construction.} Hinged escalator runs (parts 3937, 3938). Twelve pairs, two per run across six static runs. Curved transparent escalator enclosure (parts 62360, 3035, 3020). Six standard windscreens on connected plates. External services (parts 30374, 85861, 87087). Standard bars, perforated plates and side studs; not every connection is certified.\par\endgroup

\begingroup\footnotesize\noindent\textbf{Image Credits.} Fred Romero; \href{https://creativecommons.org/licenses/by/2.0}{CC BY 2.0}. \href{https://commons.wikimedia.org/wiki/File:Paris\_-\_Centre\_Georges\_Pompidou.jpg}{Source 1}. CAD views: our agent-generated part assemblies. \par\endgroup

\clearpage
\subsection*{Centre Pompidou -- Additional Reference Images}
\begin{center}\includegraphics[width=\linewidth]{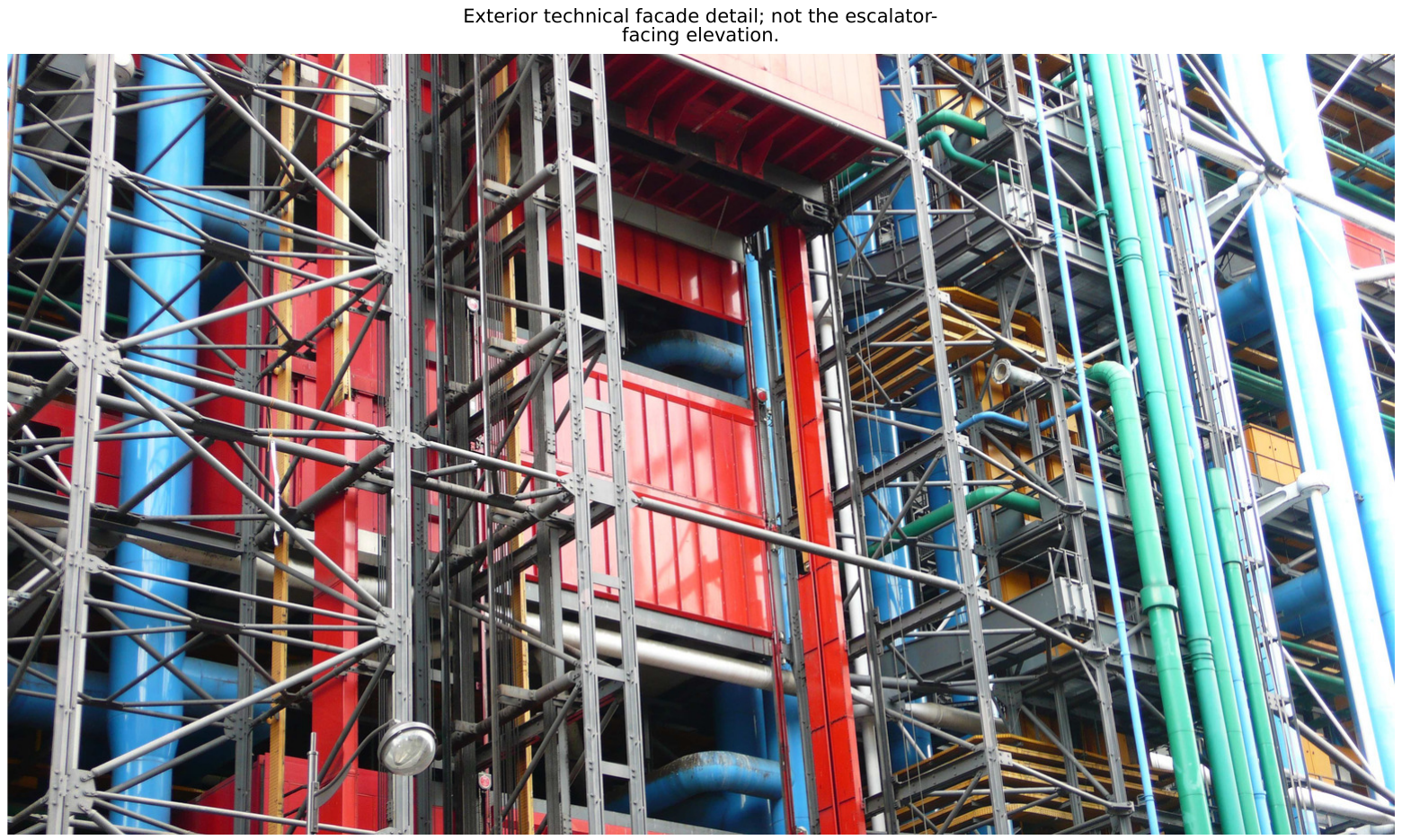}\end{center}
This photograph shows the technical services on the opposite facade from the external escalator.

\begingroup\footnotesize\noindent\textbf{Image Credits.} Reinraum; \href{https://creativecommons.org/licenses/by-sa/3.0/}{Cc-by-sa-3.0}. \href{https://en.wikipedia.org/wiki/File:Pompidou\_Centre\_building\_technology.jpg}{Source 1}. \par\endgroup

\clearpage
\subsection*{66. Liège-Guillemins}\label{model:17}
\noindent\textbf{2\,905 Parts.} 57.60 $\times$ 44.80 $\times$ 15.07 cm (W $\times$ D $\times$ H).

\begin{center}\includegraphics[width=\linewidth]{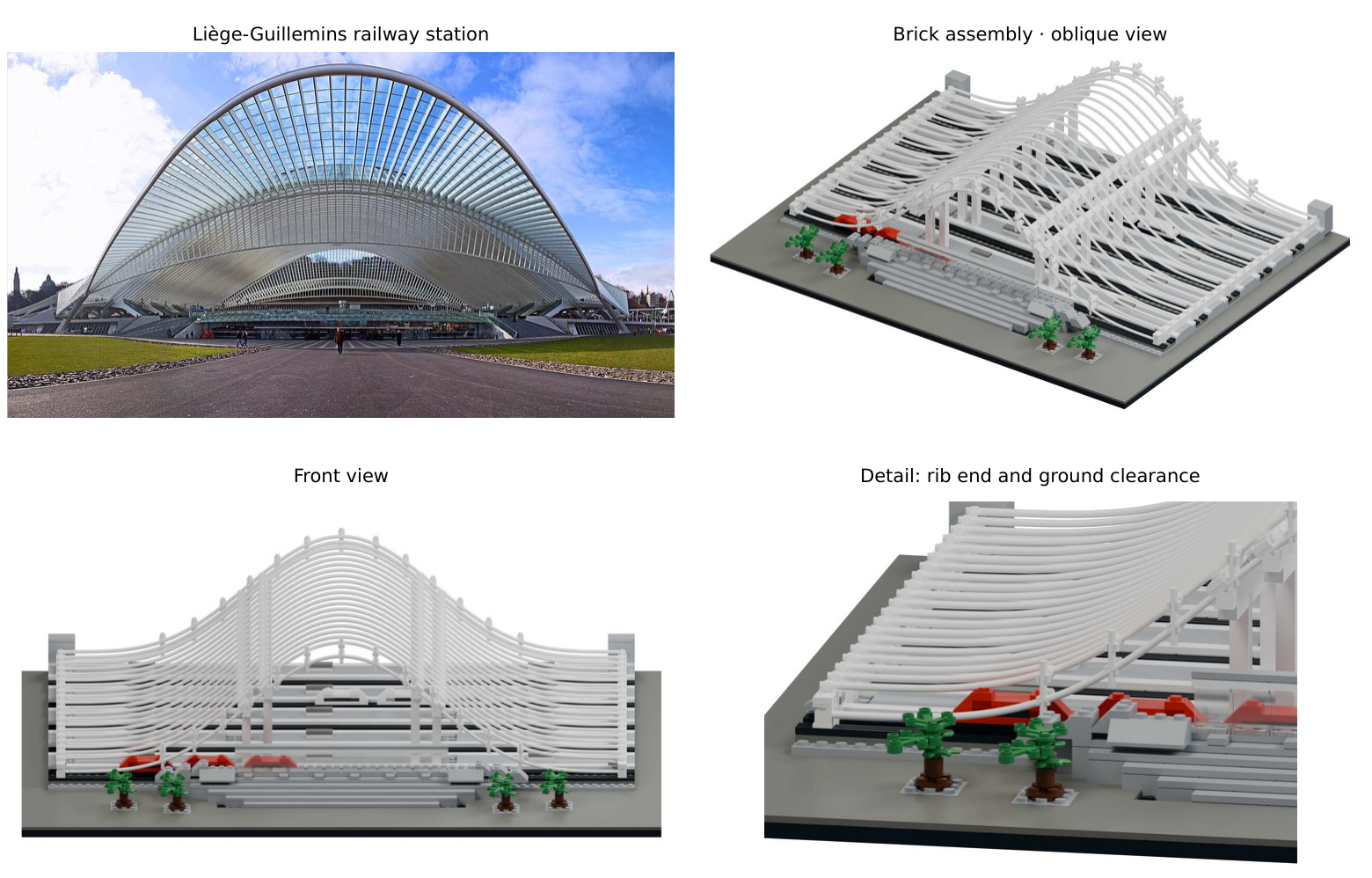}\end{center}
\noindent\emph{Architectural attribution:} \href{https://calatrava.com/projects/guillemins-tgv-railway-station-liege.html}{Santiago Calatrava}.\par

\noindent\textbf{Architecture, Abstraction and Limitations.} Liège-Guillemins is characterized by flowing white roof ribs, a large span and its city-facing frontage. The model contains twenty ribs, each formed from three 24L hoses with explicit hinge and clip supports. The ribs terminate above the base; their free elastic equilibrium remains unverified. The authors manually reviewed the final digital model.

\begingroup\raggedright\noindent\textbf{Construction.} Continuous flexible roof ribs (part 75c24). Sixty standard 75c24 hoses in 20 ribs; free elastica equilibrium is not established. Hinged end supports with clips (parts 3937, 3938, 15712). One hundred and twenty pairs/clips; bending equilibrium and clamping remain physically unresolved.\par\endgroup

\begingroup\footnotesize\noindent\textbf{Image Credits.} Bert Kaufmann from Roermond, Netherlands; \href{https://creativecommons.org/licenses/by/2.0}{CC BY 2.0}. \href{https://commons.wikimedia.org/wiki/File:Li\%C3\%A8ge\_Luik\_L\%C3\%BCttich\_(4411635751).jpg}{Source 1}. CAD views: our agent-generated part assemblies. \par\endgroup

\clearpage
\subsection*{67. Haramain High Speed Railway Station}\label{model:58}
\noindent\textbf{4\,745 parts.} 65.6 $\times$ 54.4 $\times$ 17.0 cm (W $\times$ D $\times$ H).
\begin{center}\includegraphics[width=\linewidth]{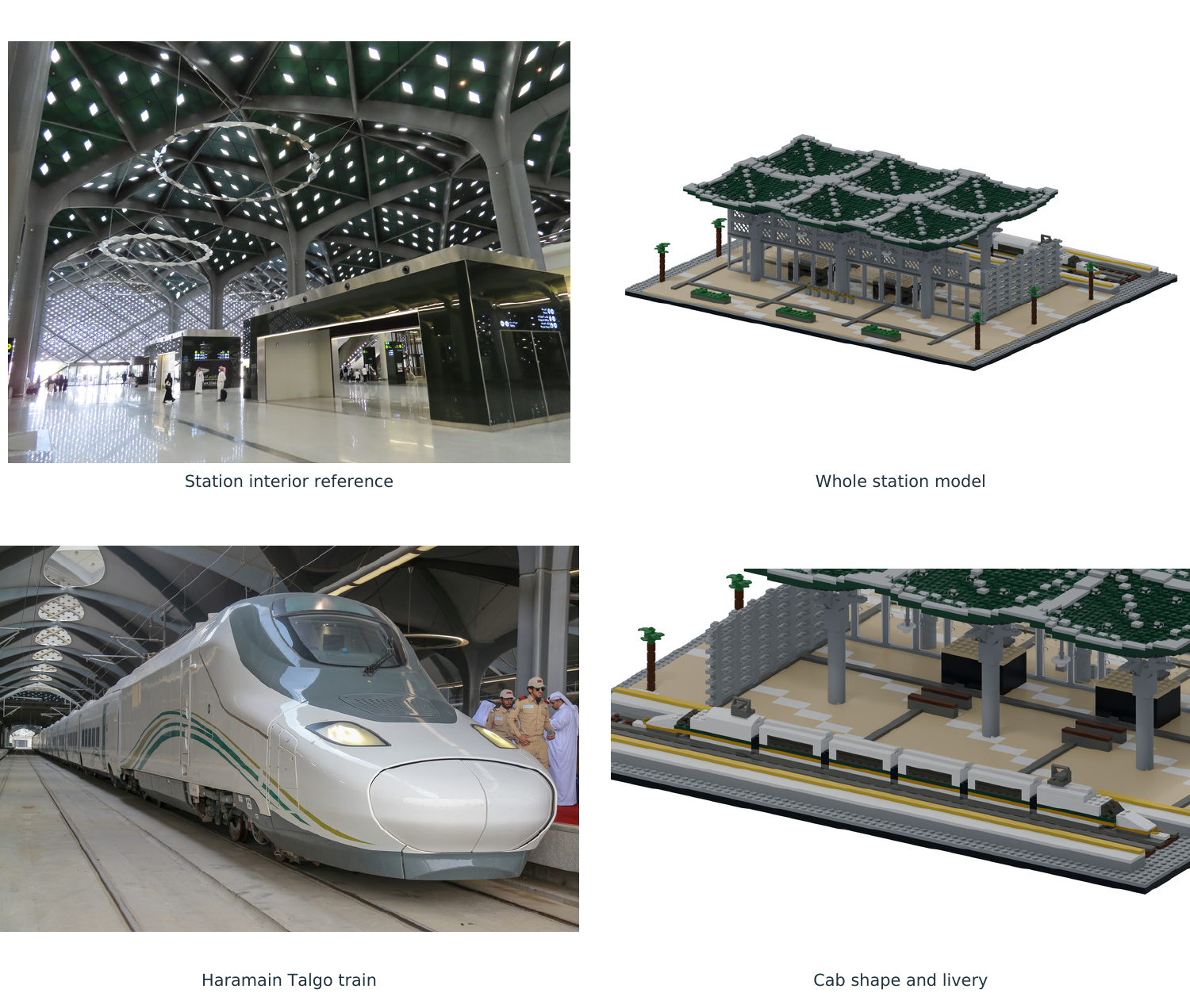}\end{center}
\noindent\emph{Architectural attribution:} \href{https://priedemann.net/en/projects/projectdb/haramain-high-speed-rail-station}{Foster + Partners} (architecture), with Buro Happold (engineering); the model abstracts the Haramain station family.\par

\noindent\textbf{Architecture and abstraction.} Repeated roof bays and platform canopies frame a shortened Haramain train. Its low elongated driving cab, raised windscreen and white, green and gold livery characterize the Talgo 350-derived rolling stock.

\noindent\textbf{Reference inputs.} Talgo's description of the Haramain train and a licensed photograph guide the driving-cab silhouette, raised dark windscreen and livery. Station references establish the roof and platform rhythm.

\noindent\textbf{Construction.} Shallow wedge slopes form the elongated nose; a steeper dark slope defines the windscreen. Curved roof tiles, small pantograph motifs and articulated-looking gaps distinguish the coaches and power cars. Layered colored plates establish the livery.

\noindent\textbf{Limits and checks.} The train is abbreviated to two power cars and four coaches rather than a complete service consist. Wheelsets, coach articulation and the exact nose surface are scale abstractions; the train is a static architectural accessory. Native identifiers, rigid transforms and export counts were checked. Digital checks do not substitute for a physical load test.

\begingroup\footnotesize\raggedright\noindent\textbf{Image credits.} amanderson2; \href{https://creativecommons.org/licenses/by/2.0/}{CC BY 2.0}; \href{https://commons.wikimedia.org/wiki/File:Haramain\_High\_Speed\_Railway\_Station\_Interior\_2022.jpg}{source}. Glory20 (upload; EXIF: Yasser Bakhsh); \href{https://creativecommons.org/licenses/by-sa/4.0/}{CC BY-SA 4.0}; \href{https://commons.wikimedia.org/wiki/File:\%D9\%82\%D8\%B7\%D8\%A7\%D8\%B1\_\%D8\%A7\%D9\%84\%D8\%AD\%D8\%B1\%D9\%85\%D9\%8A\%D9\%86\_\%D8\%A7\%D9\%84\%D8\%B4\%D8\%B1\%D9\%8A\%D9\%81\%D9\%8A\%D9\%86.jpg}{source}. Photographs resized proportionally. Rendered views use the displayed native assembly.\par\endgroup

\clearpage
\subsection*{68. Los Angeles Convention Center}\label{model:83}
\noindent\textbf{9\,253 parts.} 102.4 $\times$ 72.3 $\times$ 19.8 cm (W $\times$ D $\times$ H). Late-modern convention complex: 1971 West Hall and James Ingo Freed / Pei Cobb Freed with Gruen Associates 1993 expansion, with green glazed lobby towers and exposed white latticework.

\begin{center}\includegraphics[width=\linewidth]{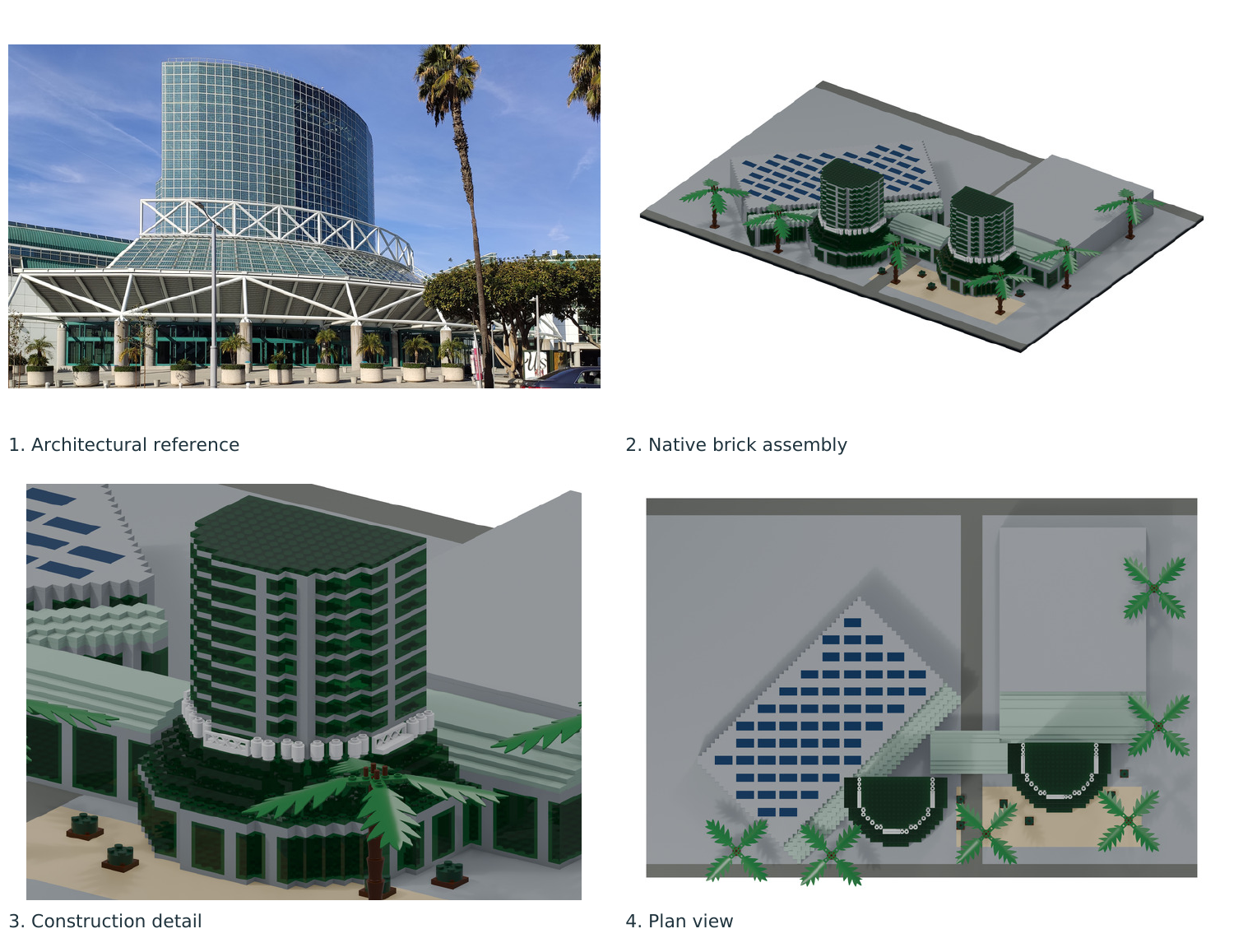}\end{center}
\noindent\emph{Architectural attribution:} \href{https://www.laconventioncenter.com/news/detail/the-los-angeles-convention-center-celebrates-the-first-50-years}{Charles Luckman} (1971 West Hall); \href{https://www.pcf-p.com/about/james-ingo-freed/}{James Ingo Freed / Pei Cobb Freed \& Partners, with Gruen Associates} (1993 expansion).\par

\noindent\textbf{Architecture and abstraction.} Diagonally oriented South Hall contrasted with the rectangular West Hall. Two D-shaped tall green glazed lobby towers with open interiors. Broad stepped glazed entrance canopies and attached white lattice bands. Low connecting concourse, Petree/Galaxy meeting blocks and curved green roof ribbons.

\noindent\textbf{Construction.} Polygonal hall floor masks build a diagonal architectural layout while keeping all bricks on the native stud grid. Double cross-bonded roof decks and internal post grids give the broad exhibition halls explicit support. Transparent native 1x1/1x2 glass masonry with pale mullions, without solid blocks behind glazing.

\noindent\textbf{Limitations.} The model represents the 1971/1993 West and South Hall ensemble, excluding proposed modernization. Curved towers and roofs are sampled on the one-stud and one-plate grid; the original smooth glass skin and steel space frames are simplified. Physical assembly and load capacity remain untested.

\begingroup\footnotesize\raggedright\noindent\textbf{Image credits.} Américo Toledano; \href{https://creativecommons.org/licenses/by-sa/4.0/}{CC BY-SA 4.0}. \href{https://commons.wikimedia.org/wiki/File:Los\_Angeles\_-\_Convention\_Center\_003.jpg}{Source}. CAD views show native part geometry.\par\endgroup

\clearpage
\subsection*{69. Ilulissat Icefjord Centre}\label{model:101}
\noindent\textbf{3\,786 parts.} 64.0 $\times$ 38.4 $\times$ 6.4 cm (W $\times$ D $\times$ H). Contemporary landscape architecture by Dorte Mandrup

\begin{center}\includegraphics[width=\linewidth]{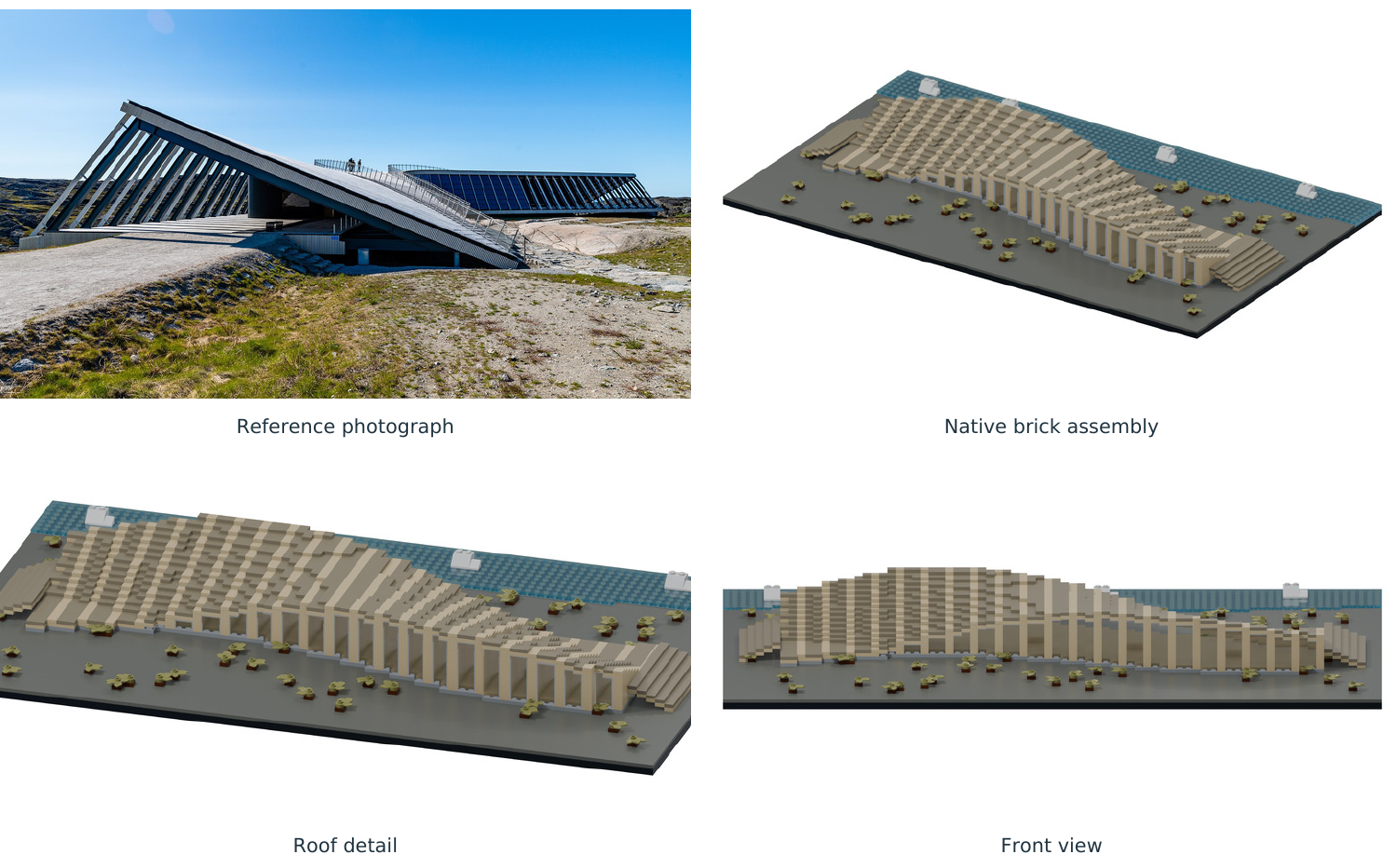}\end{center}
\noindent\emph{Architectural attribution:} \href{https://isfjordscentret.gl/en/about-us/architecture/}{Dorte Mandrup}.\par

\noindent\textbf{Architecture and abstraction.} Long gently curved and twisted public roof/boardwalk. Pale timber frame rhythm and transparent long facades. Low arrival ramps and partially open exhibition floor.

\noindent\textbf{Construction.} Stud-grid sampling of a doubly curved roof using native plates and tiles. Repeated vertical timber rib sections beneath a thin deck. Transparent masonry wall bands and separate native roof modules.

\noindent\textbf{Reference inputs.} Dorte Mandrup’s project description and a licensed exterior photograph inform the twisted public roof, repeated frame rhythm and glazed facade. The model samples the roof on the stud and plate grid rather than reproducing the original set of individually shaped frames. \href{https://dortemandrup.dk/work/ilulissat-icefjord-centre-greenland}{Source 1}. 

\noindent\textbf{Limitations.} The real 52 individually shaped steel frames are abstracted into a smaller rhythm of stud-grid timber-coloured ribs. The warped roof has visible plate-level steps; glazing inclination is simplified. Sparse roof deck support and ramps require connection and load review in a physical build.

\begingroup\footnotesize\raggedright\noindent\textbf{Image credit.} Christoph Strässler from Oberdorf BL, Schweiz; \href{https://creativecommons.org/licenses/by-sa/2.0}{CC BY-SA 2.0}. \href{https://commons.wikimedia.org/wiki/File:Ilulissat\_Isfjordscenter,\_Greenland\_(54067577094).jpg}{Photograph source}. Proportional resizing; no scene alteration. CAD panels show native part geometry.\par\endgroup

\clearpage
\subsection*{70. Neumayer Station II and Polarstern}\label{model:87}
\noindent\textbf{3\,488 parts.} 76.8 $\times$ 51.2 $\times$ 24.3 cm (W $\times$ D $\times$ H). Antarctic research infrastructure and icebreaker.

\begin{center}\includegraphics[width=\linewidth]{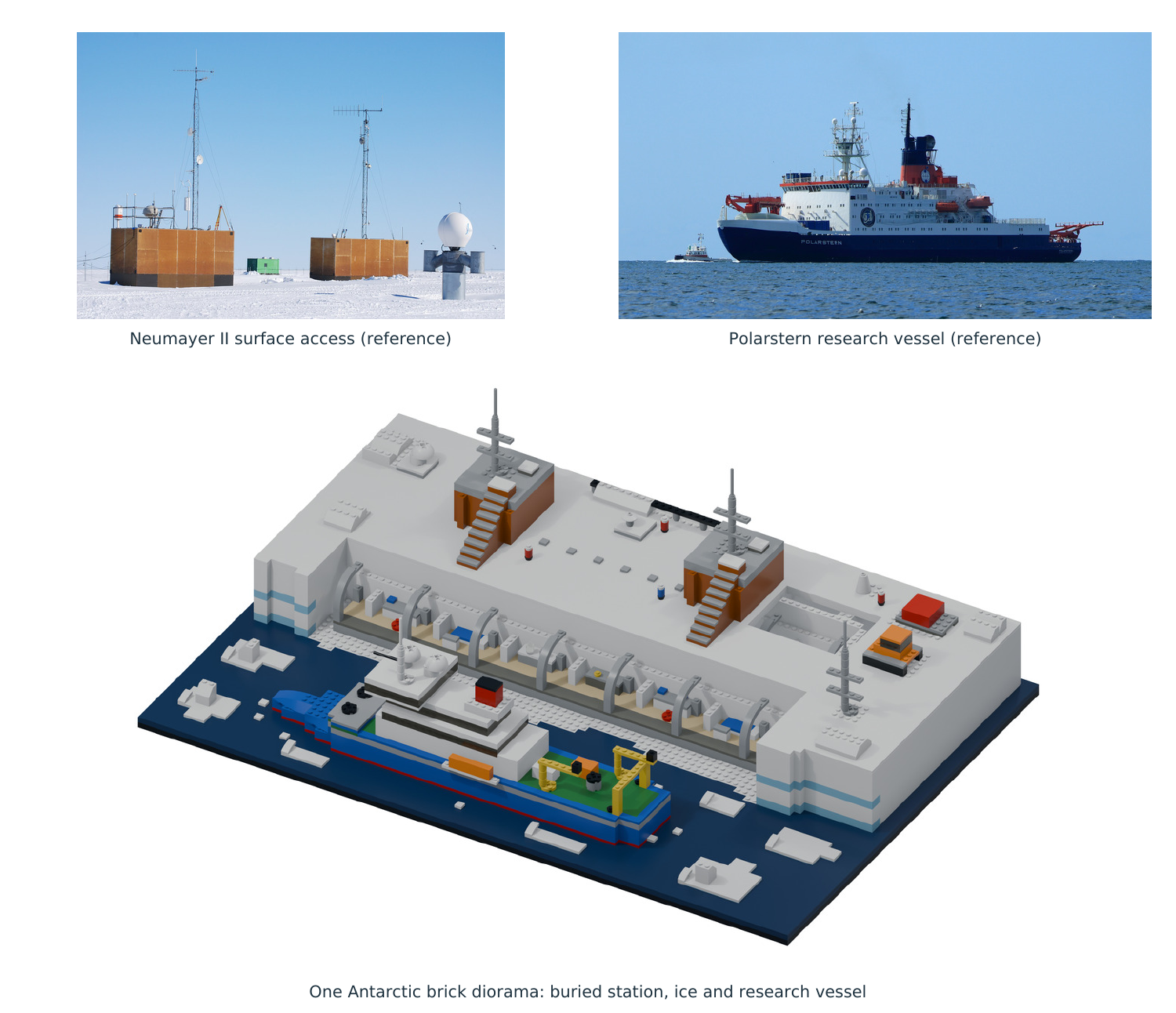}\end{center}
\noindent\textbf{Scene and abstraction.} The two buried station tubes, orange roof-entry access housings and surface instruments identify Neumayer II. Polarstern, sea ice, a shelf edge and field equipment extend the station into one explanatory research diorama. Ship and station share this subject entry; their relative scale and coastal proximity are deliberately compressed, not a geographic reconstruction.

\noindent\textbf{Reference inputs.} AWI station descriptions and multiple 2008 surface photographs inform the buried-tube concept, roof access and antenna arrangement. Vessel photographs inform the blue hull, white superstructure, deck equipment and research-vessel silhouette. The exposed rooms are schematic; the diorama is not inferred from one photograph. \href{https://epic.awi.de/id/eprint/28579/1/Polarforsch2006\_1-2\_6.pdf}{Source 1}. \href{https://epic.awi.de/28578/1/Polarforsch2006\_1-2\_5.pdf}{Source 2}. \href{https://www.awi.de/en/fleet-stations/research-vessel-and-cutter/research-vessel-and-icebreaker-polarstern.html}{Source 3}. 

\begingroup\footnotesize\raggedright\noindent\textbf{Image credits.} Station: Felix Riess; \href{https://creativecommons.org/licenses/by-sa/3.0/de/deed.en}{CC BY-SA 3.0 de}; \href{https://commons.wikimedia.org/wiki/File:Neumayer\_Station\_II\_2008-02\_8.jpg}{source}. Vessel: Bruce McAdam from Reykjavík, Iceland; \href{https://creativecommons.org/licenses/by-sa/2.0}{CC BY-SA 2.0}; \href{https://commons.wikimedia.org/wiki/File:Polarstern\_arriving\_at\_Reykjav\%C3\%ADk.jpg}{source}. Proportional resizing. CAD panels show native part geometry.\par\endgroup
\clearpage\subsection*{Neumayer II and Polarstern: Construction Details}
\begin{center}\includegraphics[width=\linewidth]{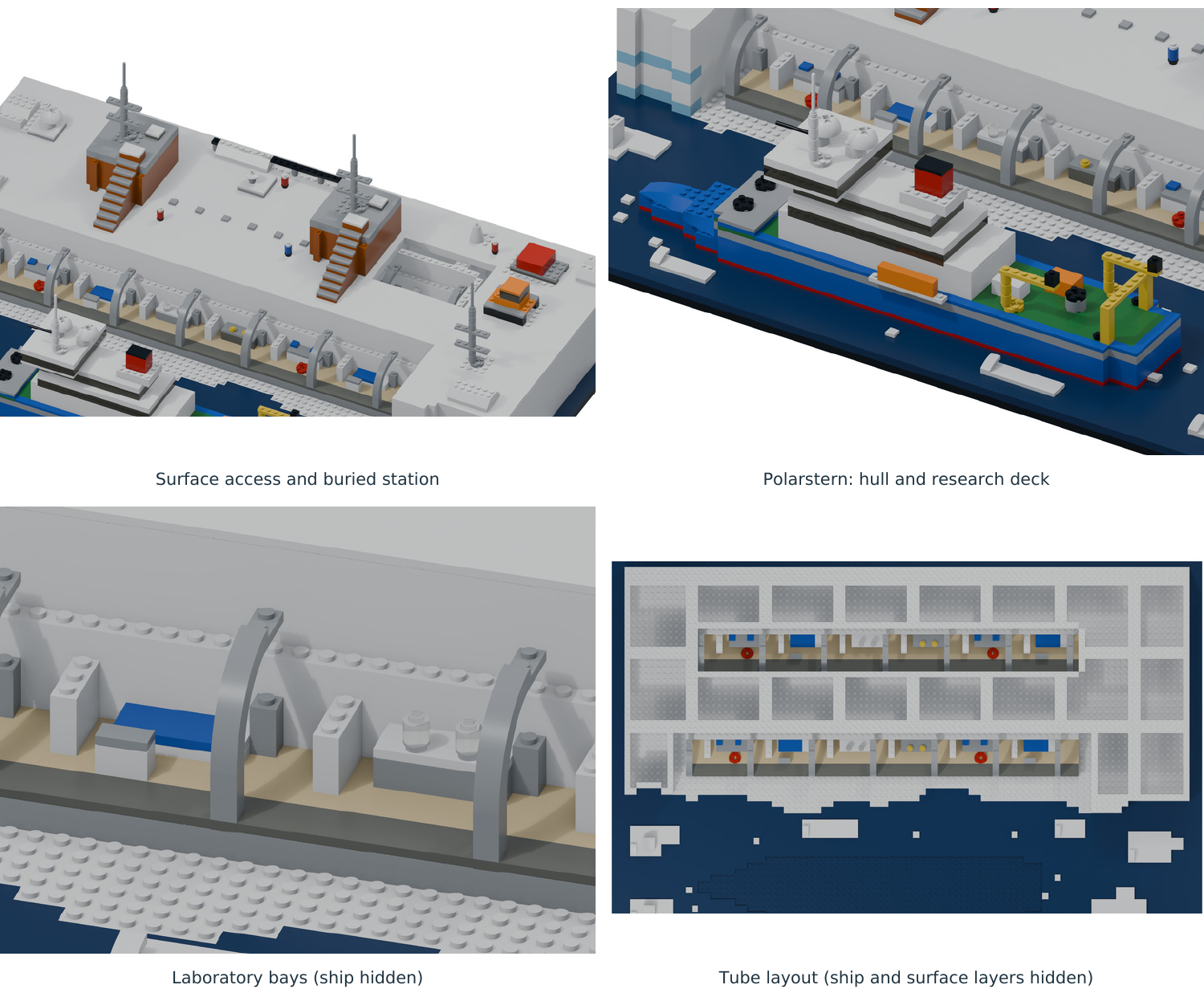}\end{center}
\noindent\textbf{Construction choices.} Bonded long plates and perimeter webs support a hollow snow landscape, reserving small parts for visible detail. Native curved-top arches form repeated steel tunnel ribs; the longitudinal section is physically open in the delivered assembly. Stud-grid hull sections taper to a bow; stepped deckhouses, contrasting transparent window bands and native cylindrical equipment distinguish the supply ship. Translucent ice accents and sloped snow shoulders break up the shelf boundary while remaining attached to the native base.

\noindent\textbf{Digital sections.} The open station face belongs to the delivered native assembly. The laboratory-bay view additionally hides the foreground ship. The plan view hides the ship, snow caps and surface equipment to expose the buried tubes and hollow support structure. These visibility changes illustrate the same assembly; the main view shows the complete delivered diorama.

\noindent\textbf{Limits.} This is Neumayer Station II, the 1992–2009 buried station, not the elevated Neumayer Station III. Station, ice shelf and ship are intentionally brought together in one explanatory diorama. Their proximity and relative scale are compressed; this is not a geographic site survey or a literal photograph of one visit. The opened tube, roof gaps and furnished rooms are interpretive sectional devices; detailed room arrangements, exact tube curvature and station burial depth are not engineering reconstructions. The full transverse storage tube and garage trench are omitted. Polarstern refers to the research icebreaker commissioned in 1982, not its planned successor. Ship equipment and deck layouts are selectively abstracted.

\clearpage
\subsection*{71. Bayer Cross · Leverkusen}\label{model:19}
\noindent\textbf{1\,550 parts.} 48.0 $\times$ 20.8 $\times$ 61.3 cm (W $\times$ D $\times$ H).
\begin{center}\includegraphics[width=\linewidth]{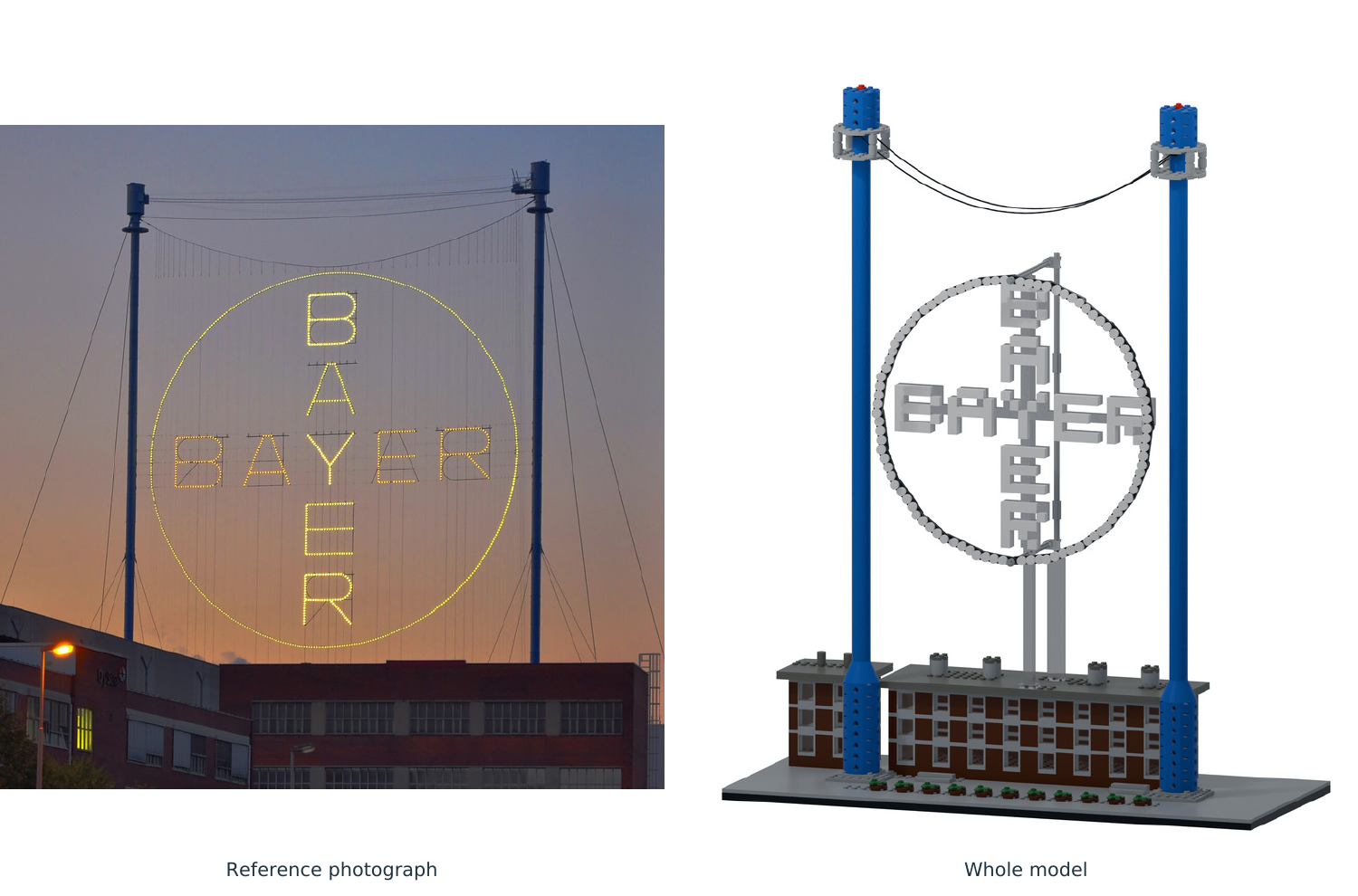}\end{center}
\noindent\textbf{Architecture and reference inputs.} Photographs and Bayer's description establish two 118-metre masts and a suspended circular sign of 51 metres diameter. The model preserves this scale relationship, crossing BAYER lettering and industrial setting at a larger scale than the compact Leverkusen skyline (model~90).

\noindent\textbf{Construction.} A 24-sided ring uses native thin Technic beams and half-pins, with 94 round white lamp caps. Two interlocked plate webs support the symmetric 29 by 29-stud word cross. A rear axle mast and perpendicular bearings carry the ring independently of the decorative cords. Shaft elements, access decks and window frames articulate the surrounding structure.

\noindent\textbf{Limitations and checks.} The visible rear display support substitutes for the real suspended cable system. Letter shapes are quantized abstractions, without functional illumination; the industrial base is contextual rather than surveyed. Cord-end retention, specialty-part interfaces and tall-model stability require prototype testing. Native identifiers, rigid transforms and export counts were checked; these checks do not establish physical load capacity. The compact skyline component remains a distinct assembly with its own proportions and measurements.

\begingroup\footnotesize\raggedright\noindent\textbf{Image credit.} H005; \href{https://commons.wikimedia.org/wiki/File:Bayer-Kreuz.jpg}{public domain; source}. Photograph resized proportionally. The CAD view uses the displayed native assembly.\par\endgroup

\clearpage
\subsection*{72. Tokyo Tower}\label{model:35}
\noindent\textbf{1\,601 Parts.} 41.60 $\times$ 41.60 $\times$ 79.28 cm (W $\times$ D $\times$ H).

\begin{center}\includegraphics[width=\linewidth]{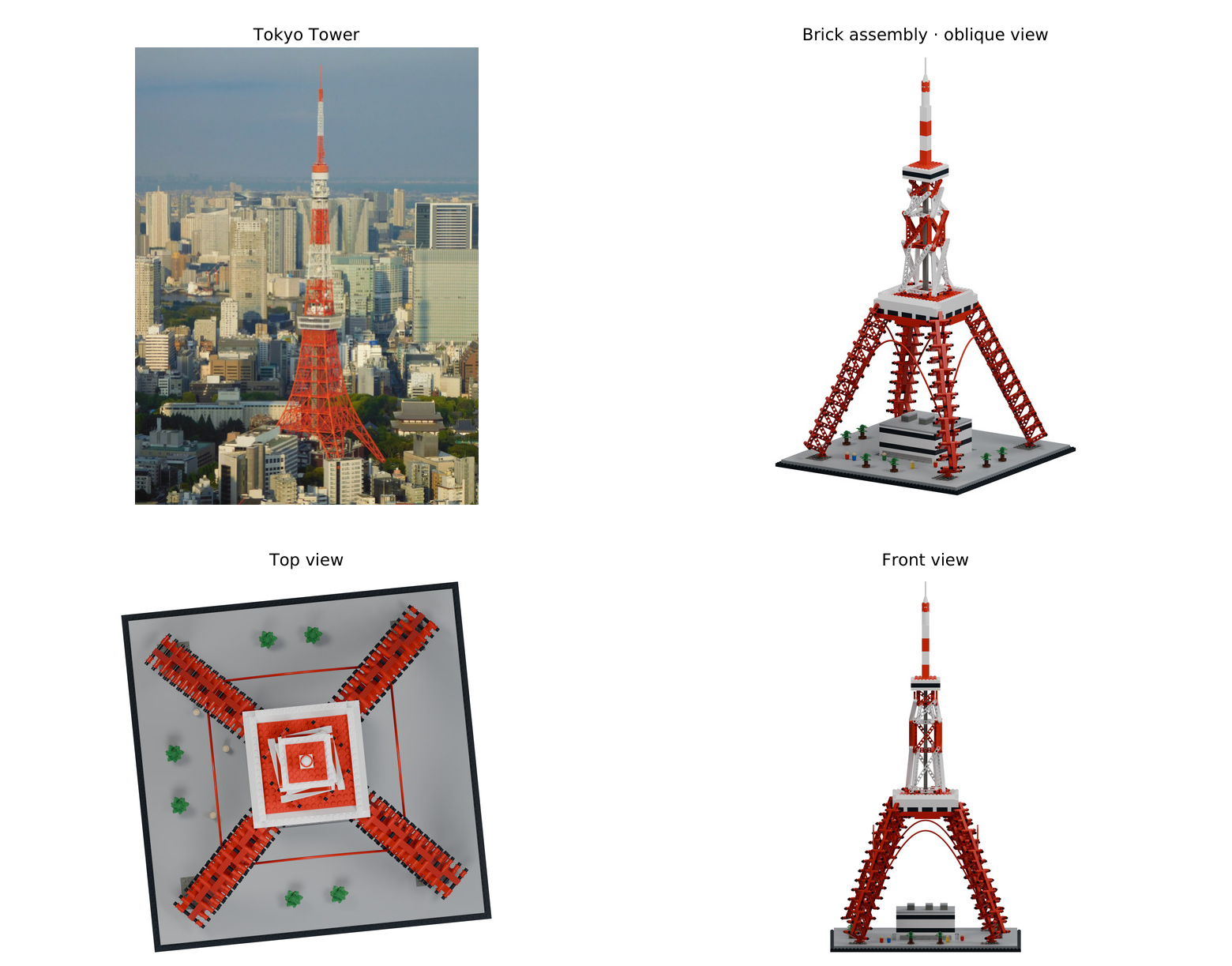}\end{center}
\noindent\emph{Architectural attribution:} \href{https://gallery.tokyotower.co.jp/en/}{Tachu Naito}.\par

\noindent\textbf{Architecture, Abstraction and Limitations.} Tokyo Tower is recognizable through four splayed lattice legs, arch openings and two platforms. Standard Technic beams form triangular bays, and the shaft tapers in steps. The lower structure is judged plausibly buildable by manual inspection. In the middle shaft between the two platforms, however, some members lack supporting connections: that portion cannot be built as drawn and requires a different connection layout. Exact hole spacings alone do not establish a connected, stable assembly.

\begingroup\raggedright\noindent\textbf{Construction.} Integer lattice diagonals (catalogue principle 5; parts 32316, 32524, 32063, 3706). The 3--4--5 principle in the Technic hole grid defines beam lengths; the middle shaft still needs spatial adapters and attachment points.\par\endgroup

\begingroup\footnotesize\noindent\textbf{Image Credits.} Akonnchiroll; \href{https://creativecommons.org/licenses/by-sa/4.0}{CC BY-SA 4.0}. \href{https://commons.wikimedia.org/wiki/File:Tokyo\_Tower\_2023.jpg}{Source 1}. CAD views: our agent-generated part assemblies. \par\endgroup

\clearpage
\subsection*{Tokyo Tower -- Construction Details}
\begin{center}\includegraphics[width=\linewidth]{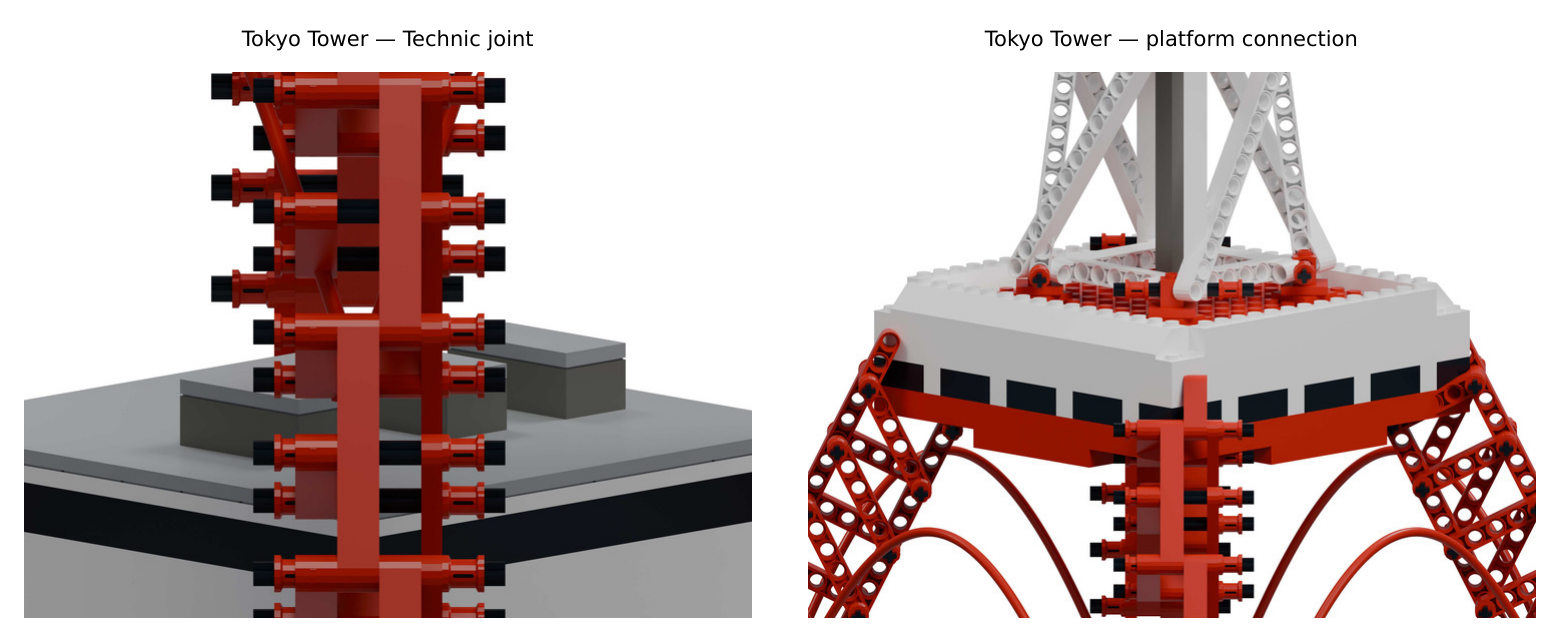}\end{center}
\noindent1. Tokyo Tower -- Technic Joint. Close view of an existing lower lattice joint made of axles, bushes and Technic beams.

\noindent2. Tokyo Tower -- Platform Connection. Detail of the main platform and the transition between the lower and upper structures.

\begingroup\footnotesize\noindent\textbf{Image Credits.} CAD views: our agent-generated part assemblies. \par\endgroup

\clearpage
\subsection*{73. Tribune Tower · Chicago}\label{model:84}
\noindent\textbf{10\,994 parts.} 51.2 $\times$ 43.2 $\times$ 83.2 cm (W $\times$ D $\times$ H). Neo-Gothic skyscraper with limestone piers, traceried setbacks and Rouen-inspired flying-buttress crown, Howells \& Hood, 1925.

\begin{center}\includegraphics[width=\linewidth]{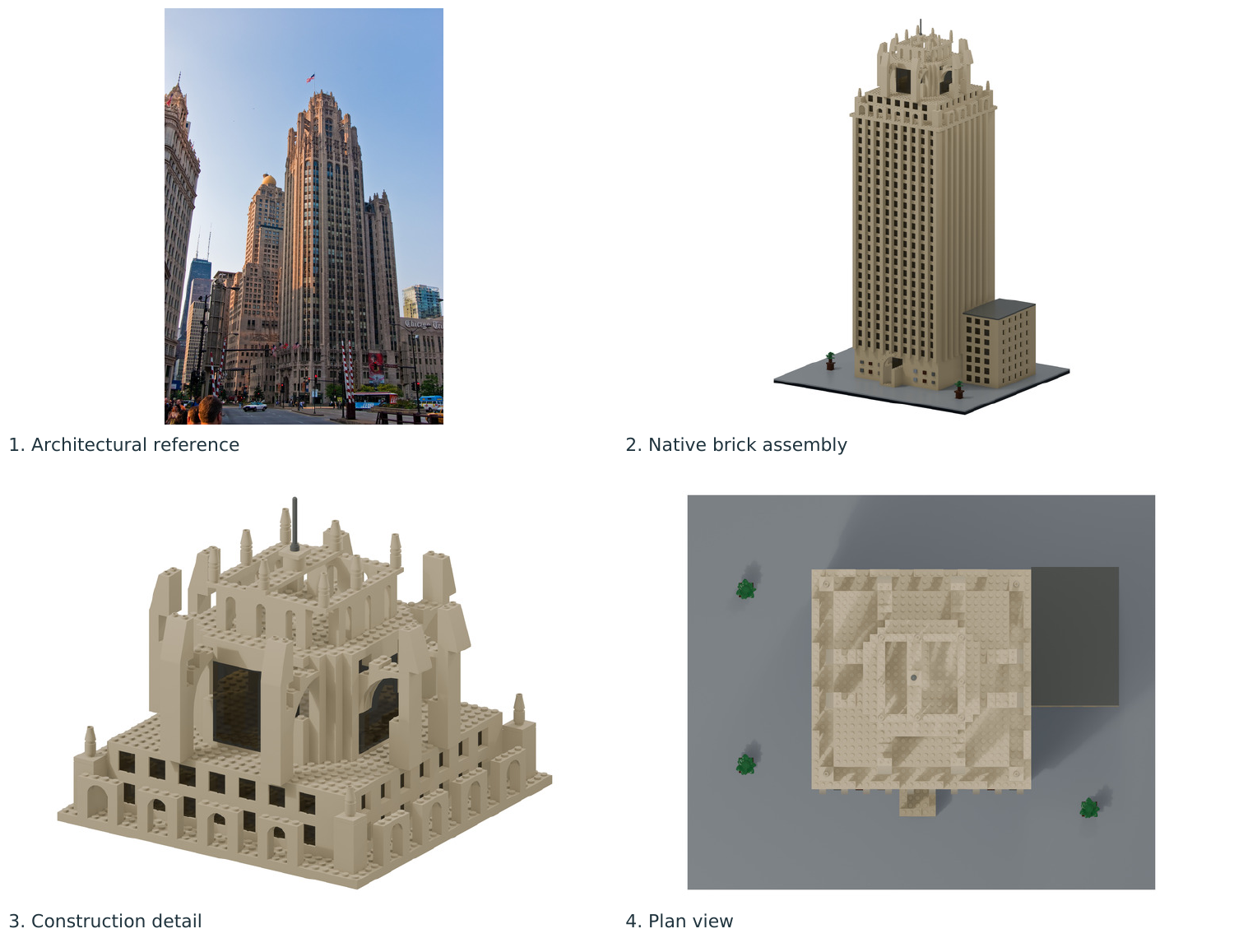}\end{center}
\noindent\emph{Architectural attribution:} \href{https://www.architecture.org/online-resources/buildings-of-chicago/tribune-tower}{John Mead Howells and Raymond Hood}.\par

\noindent\textbf{Architecture and abstraction.} Tall pale limestone shaft with strong projecting vertical piers and fitted dark window panes. Deep arched Michigan Avenue entrance and street-level court. Layered setbacks and four corner finials. Eight open flying-buttress assemblies surrounding a smaller central tower.

\noindent\textbf{Construction.} Native 60592 window frames with correctly co-located 60601 glazing; no masonry fills the window bay. One-stud projecting pilasters tie through every native floor slab. Real 2339 arches span between 2x2 buttress piers and the central crown.

\noindent\textbf{Limitations.} Facade bay count and floor count are compressed to the display module; window apertures are rectangular beneath the simplified Gothic gallery. Fine limestone carvings, gargoyles and inscriptions are simplified. Twelve native mounted tiles evoke the embedded stone collection without claiming an exact labelled inventory. Physical assembly and load capacity remain untested.

\begingroup\footnotesize\raggedright\noindent\textbf{Image credits.} Antoine Taveneaux; \href{https://creativecommons.org/licenses/by-sa/3.0/}{CC BY-SA 3.0}. \href{https://commons.wikimedia.org/wiki/File:Tribune\_Tower6.jpg}{Source}. CAD views show native part geometry.\par\endgroup

\clearpage
\subsection*{74. Commerzbank Tower · Frankfurt}\label{model:85}
\noindent\textbf{13\,282 parts.} 51.2 $\times$ 41.6 $\times$ 90.2 cm (W $\times$ D $\times$ H). High-tech ecological skyscraper, Foster + Partners, 1997.

\begin{center}\includegraphics[width=\linewidth]{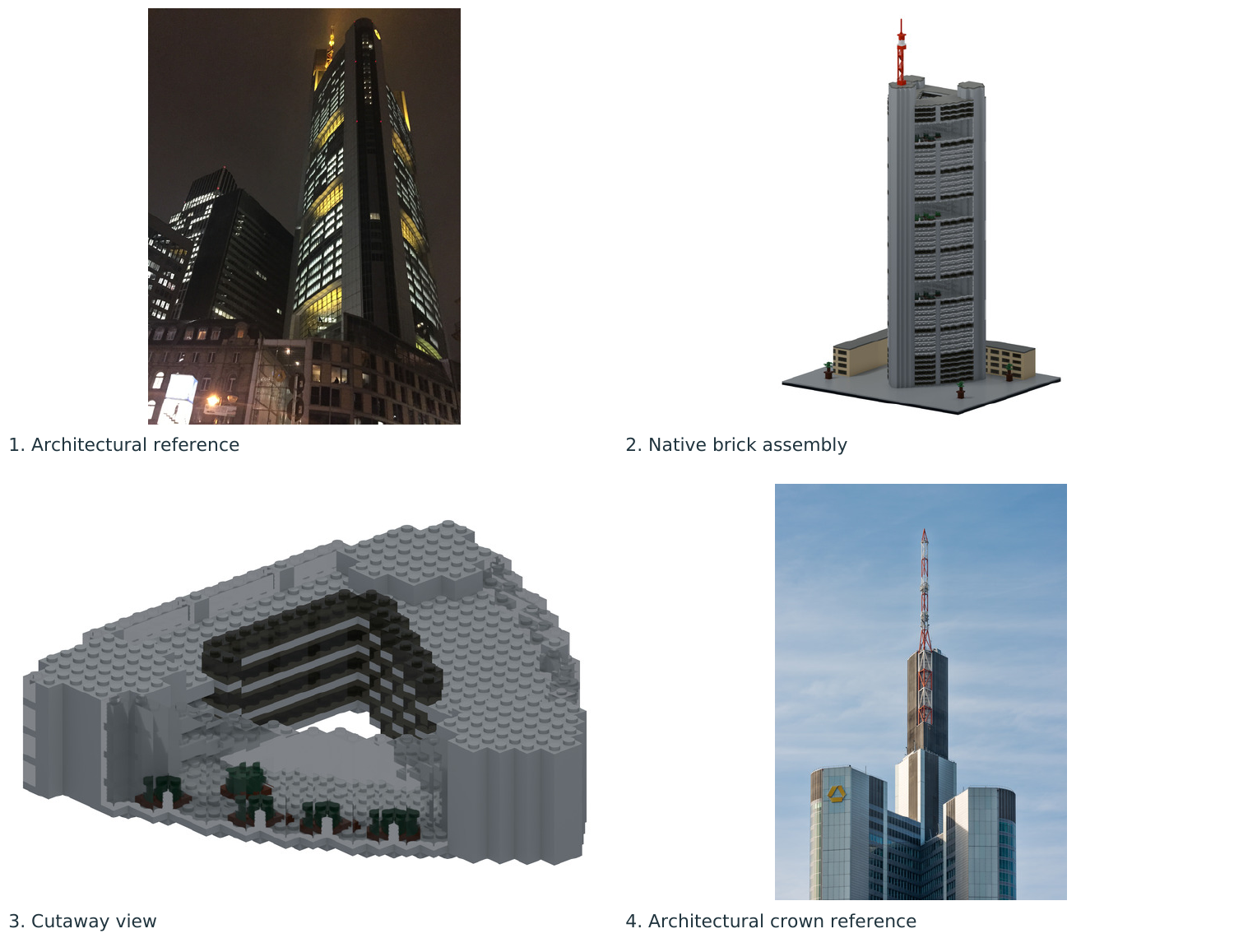}\end{center}
\noindent\emph{Architectural attribution:} \href{https://www.commerzbank.de/konzern/newsroom/pressemitteilungen/buerogebaeude.html}{Norman Foster / Foster + Partners}.\par

\noindent\textbf{Architecture and abstraction.} Triangular plan with gently bowed perimeter wings and three pale rounded corner cores. 53 fine facade courses; nine four-storey garden volumes stagger around the three elevations. Open central triangular atrium and transparent internal facade. Unequal roof lobes, high service blade, red-and-white lattice mast and needle tip.

\noindent\textbf{Construction.} One-stud stepped sampling of three curved facade wings; all structural courses remain on the native clutch grid. Cross-bonded native plate diaphragms connect three full-height brick service cores. Transparent 1x1 and 1x2 masonry curtain walls; sky-garden floors intentionally omitted between planted base and overhead transfer floor.

\noindent\textbf{Limitations.} Curved facades are approximated on a one-stud grid; the real smooth glazing is not reproduced exactly. Floor pitch, garden positions and the low city block are composed for readable LEGO proportions, not a survey-accurate construction set. Physical assembly and load capacity remain untested.

\begingroup\footnotesize\raggedright\noindent\textbf{Image credits.} Atelier Ralf Majewska; \href{https://creativecommons.org/licenses/by/3.0/}{CC BY 3.0}. \href{https://commons.wikimedia.org/wiki/File:Commerzbank\_Frankfurt.jpg}{Source}. Norbert Nagel / Wikimedia Commons; \href{https://creativecommons.org/licenses/by-sa/3.0/}{CC BY-SA 3.0}. \href{https://commons.wikimedia.org/wiki/File:2015-03-04\_Top\_of\_Commerzbank\_Tower\_Frankfurt\_Main\_Hesse\_Germany.jpg}{Source}. CAD views show native part geometry.\par\endgroup

\clearpage
\subsection*{75. Palace of Culture and Science, Warsaw}\label{model:88}
\noindent\textbf{4\,171 parts.} 51.2 $\times$ 51.2 $\times$ 66.9 cm (W $\times$ D $\times$ H). Socialist Realist skyscraper with Polish Renaissance-inspired parapets.

\begin{center}\includegraphics[width=\linewidth]{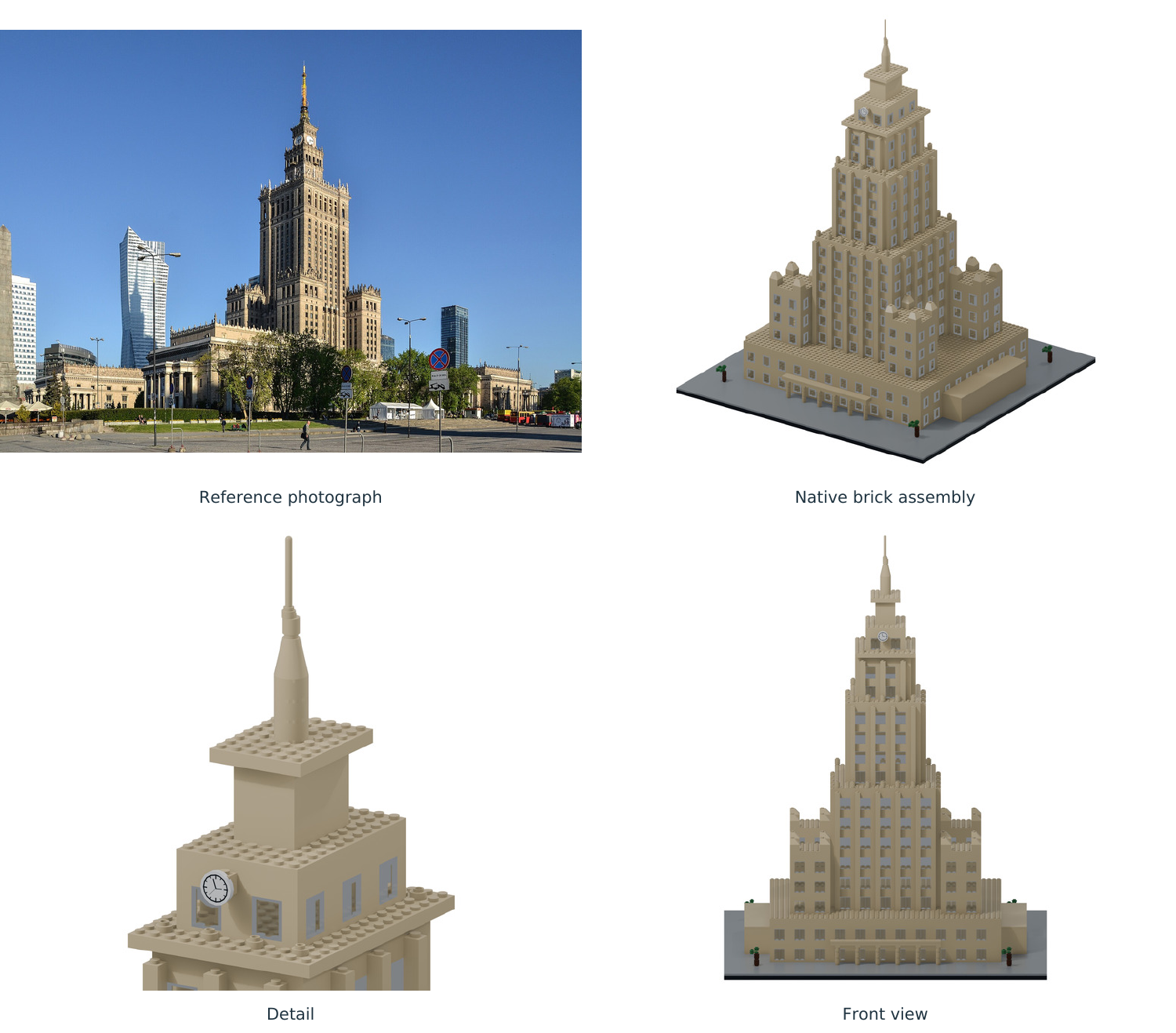}\end{center}
\noindent\emph{Architectural attribution:} \href{https://go2warsaw.pl/en/the-most-interesting-examples-of-socialist-realist-architecture-in-warsaw/}{Lev Rudnev} (building design team lead).\par

\noindent\textbf{Architecture and abstraction.} Four low wings and stepped podium frame a tall central tower. Repeated deep window rhythm, stepped shoulders and a narrow clock crown. Long antenna spire and miniature portico establish the Warsaw silhouette.

\noindent\textbf{Construction.} Hollow fenestrated native-brick shells instead of solid tower infill. Larger native plate diaphragms at setbacks. Round column ribs, slope crowns and a printed clock tile.

\noindent\textbf{Reference inputs.} Operator history and technical information identify the stepped tower and clock crown. Licensed full-height front-oblique photograph supplies proportions and wing hierarchy. \href{https://pkin.pl/en/history/}{Source 1}. \href{https://pkin.pl/informacje-o-pkin/}{Source 2}. 

\noindent\textbf{Limitations.} Broad site wings are compressed; sculptural allegories and decorative parapets are abstracted. Clock face is a standard printed element rather than a reproduction of the Warsaw dial. No physical stability or complete specialty connection certification is claimed.

\begingroup\footnotesize\raggedright\noindent\textbf{Image credit.} Pudelek; \href{https://creativecommons.org/licenses/by-sa/4.0}{CC BY-SA 4.0}. \href{https://commons.wikimedia.org/wiki/File:Palace\_of\_Culture\_and\_Science,\_Warsaw\_(by\_Pudelek).jpg}{Photograph source}. Proportional resizing; no scene alteration. CAD panels show native part geometry.\par\endgroup

\clearpage
\subsection*{76. Oriental Pearl Tower, Shanghai}\label{model:94}
\noindent\textbf{1\,525 parts.} 35.2 $\times$ 35.2 $\times$ 47.7 cm (W $\times$ D $\times$ H). Late-20th-century broadcasting tower and spherical observation architecture

\begin{center}\includegraphics[width=\linewidth]{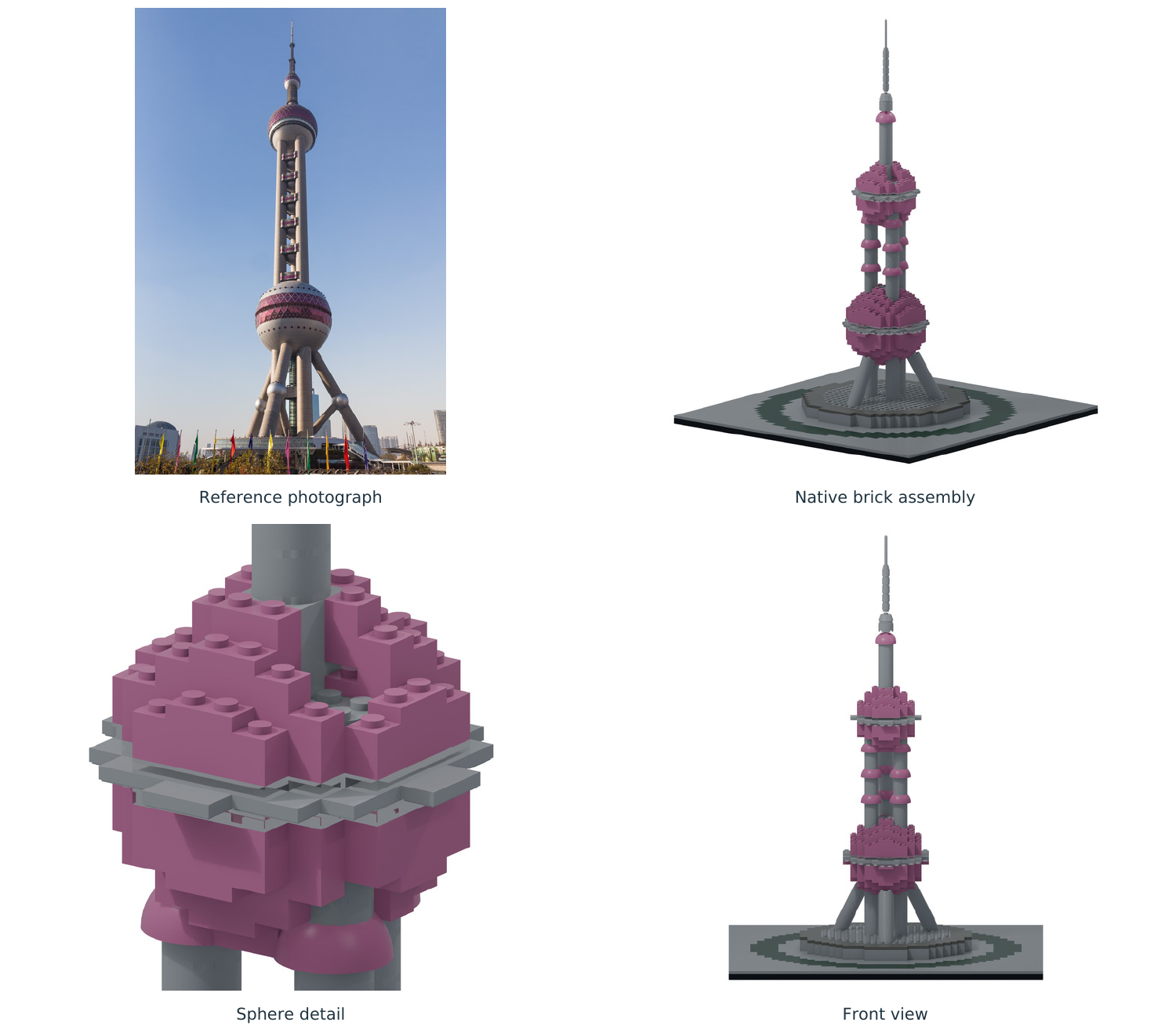}\end{center}
\noindent\emph{Architectural attribution:} \href{https://doi.org/10.2749/101686696780495473}{East China Architectural Design \& Research Institute}; Jiang Huancheng, chief structural engineer.\par

\noindent\textbf{Architecture and abstraction.} Two differently sized rose-toned spherical observation decks. Three slender grey shafts and diagonal podium braces. Small hotel pearls and a fine upper antenna.

\noindent\textbf{Construction.} Hollow spherical shells assembled from bonded native plate annuli. Cross diaphragms tie shells to a central studded support. Native round bricks and small hemispheres articulate shafts and secondary spheres.

\noindent\textbf{Reference inputs.} Shanghai municipal visitor information and a licensed full-height photograph inform the hierarchy of observation spheres, supporting shafts and antenna. Part selection abstracts the curved surfaces and the smaller intermediate spheres. \href{https://english.shanghai.gov.cn/en-ScenicSpots/20231205/19a5f5184eca45728fd57a4d4c8efc61.html}{Source 1}. 

\noindent\textbf{Limitations.} Sphere curvature is stepped at plate resolution rather than a continuous skin. The numerous real smaller spheres are selectively represented; opaque and clear colours summarize the facade pattern. Diagonal braces are presented as a mechanical positioning candidate and require final connector/strength validation.

\begingroup\footnotesize\raggedright\noindent\textbf{Image credit.} Dmitry A. Mottl; \href{https://creativecommons.org/licenses/by-sa/4.0}{CC BY-SA 4.0}. \href{https://commons.wikimedia.org/wiki/File:Oriental\_Pearl\_Tower\_in\_Shanghai.jpg}{Photograph source}. Proportional resizing; no scene alteration. CAD panels show native part geometry.\par\endgroup

\clearpage
\subsection*{77. Two International Finance Centre, Hong Kong}\label{model:95}
\noindent\textbf{2\,000 parts.} 28.8 $\times$ 25.6 $\times$ 60.8 cm (W $\times$ D $\times$ H). Cesar Pelli skyscraper with tapered octagonal shaft and split crown

\begin{center}\includegraphics[width=\linewidth]{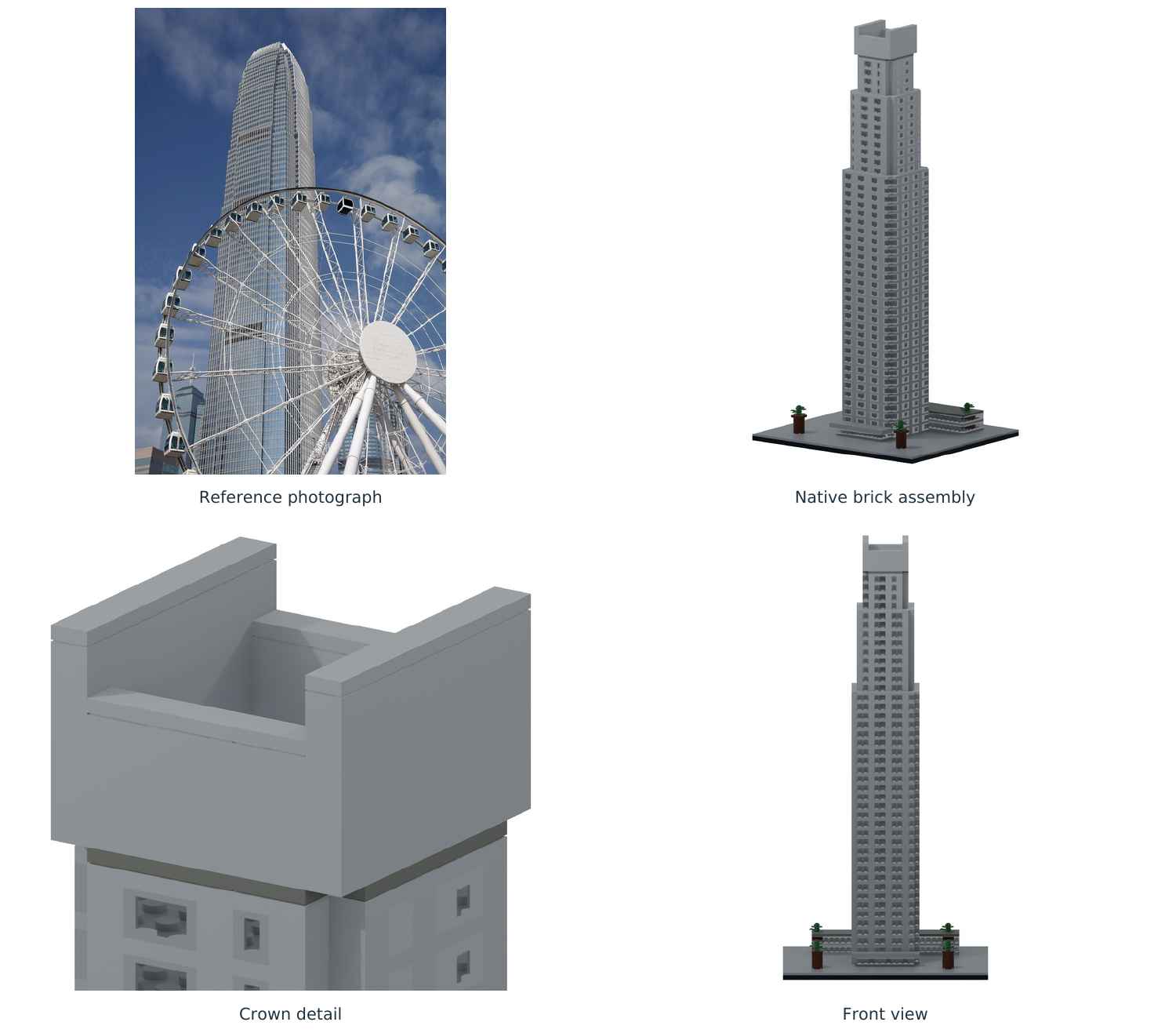}\end{center}
\noindent\emph{Architectural attribution:} \href{https://hkie.org.hk/ea/en/project/89}{César Pelli \& Associates and Rocco Design} (architectural design).\par

\noindent\textbf{Architecture and abstraction.} Slender ribbed glass shaft with two upper setbacks. Clipped corner plan and continuous pale vertical facade ribs. Four differentiated finial walls frame an open service crown.

\noindent\textbf{Construction.} Hollow native translucent curtain wall around a narrow solid core. Bonded plate diaphragms and alternating tiling directions. Native plate and brick stepped finials retain an editable construction.

\noindent\textbf{Reference inputs.} The IFC operator and engineering project descriptions identify the tower; a licensed exterior photograph informs its taper, clipped corners, vertical ribs and split crown. The displayed facade bands summarize the building rather than reproduce its floor count. \href{https://ifc.com.hk/en/about-us/}{Source 1}. \href{https://www.jrp-group.com/en/projects/detail/158/}{Source 2}. 

\noindent\textbf{Limitations.} The 43 displayed facade bands abstract the real floor count. Corners and the taper are discretized; the city context is intentionally abbreviated. The tall assembly and glazing require a physical stability check; current colour availability is unverified.

\begingroup\footnotesize\raggedright\noindent\textbf{Image credit.} Choinowski; \href{https://creativecommons.org/licenses/by-sa/4.0}{CC BY-SA 4.0}. \href{https://commons.wikimedia.org/wiki/File:Two\_International\_Finance\_Centre\_in\_Hong\_Kong\_in\_2016.jpg}{Photograph source}. Proportional resizing; no scene alteration. CAD panels show native part geometry.\par\endgroup

\clearpage
\subsection*{78. Leaning Tower of Pisa -- hinged circular gallery model}\label{model:59}
\noindent\textbf{523 Parts.} Complete native assembly, including landscape and supports.
\begin{center}\includegraphics[width=\linewidth]{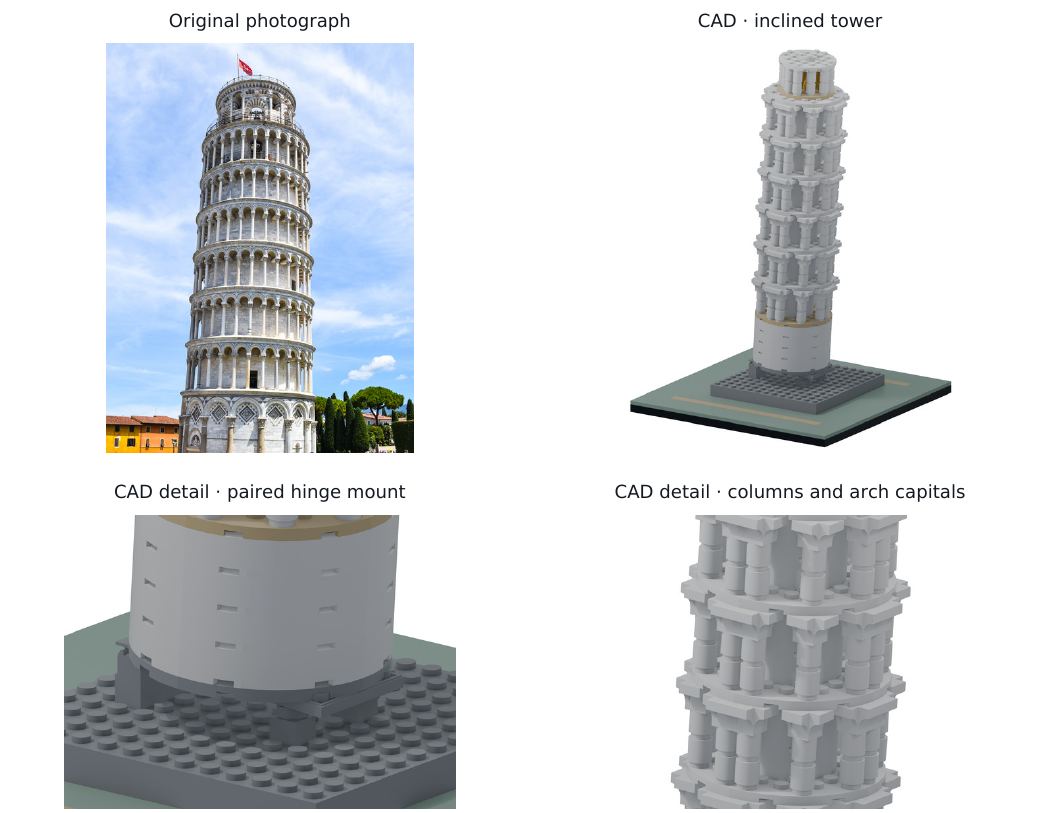}\end{center}
\noindent\textbf{Architecture and construction.} Quarter-round bricks form a continuous tilted shell with six open gallery levels around an inner cylinder and a smaller upper belfry. Columns follow the studs of circular plates, and native half-arches suggest the capitals. Two coaxial hinge pairs locate the base; two inverted smooth tiles provide real underside bearing surfaces against lowered fixed stops. The detail view shows the mounting region without hiding parts; the complete tower remains in the exported model.

\noindent\textbf{Abstraction and limitations.} The eight-stud diameter simplifies the number and ornament of the arcade openings; the entry portal and interior stair are omitted. The lean is a discrete display configuration, not a measured reconstruction of the monument. Digital checks confirm matching hinge axes and contact at two stop edges without local penetration. They do not measure clutch force, material deformation, bearing stress or stability under handling; a physical test is still needed.

\begingroup\footnotesize\raggedright\noindent\textbf{Image credits.} Julian Lupyan; \href{https://creativecommons.org/publicdomain/zero/1.0/}{CC0 1.0}. \href{https://commons.wikimedia.org/wiki/File:Leaning\_Tower\_of\_Pisa\%2C\_2023.jpg}{Source}. Photograph shown in full. CAD views: our agent-generated native-part assembly. Different views need not share a display scale.\par\endgroup

\clearpage
\subsection*{79. Sydney Harbour Bridge}\label{model:20}
\noindent\textbf{953 Parts.} 60.80 $\times$ 24.00 $\times$ 23.31 cm (W $\times$ D $\times$ H).

\begin{center}\includegraphics[width=\linewidth]{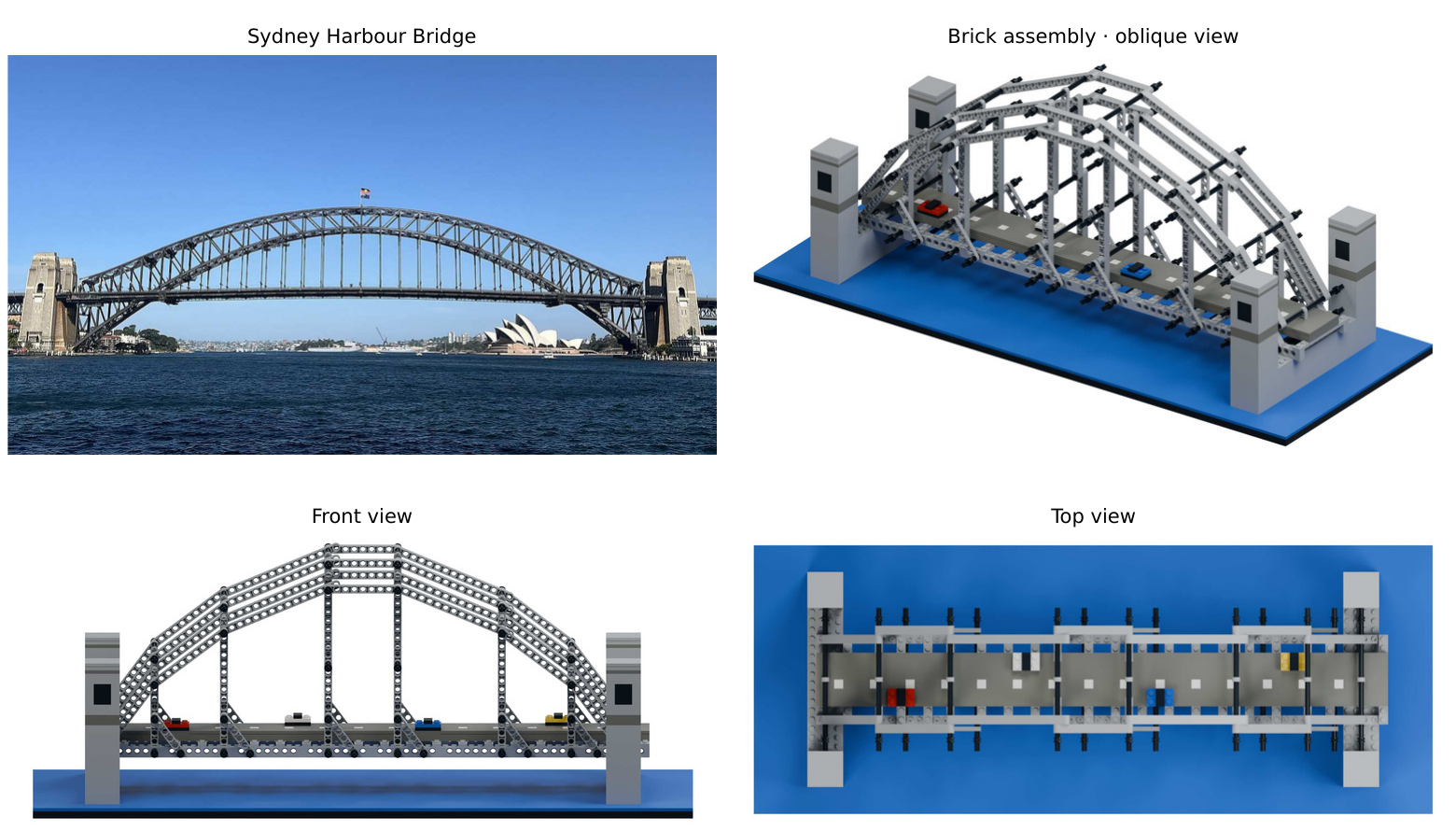}\end{center}
\noindent\emph{Architectural attribution:} \href{https://apps.environment.nsw.gov.au/dpcheritageapp/ViewHeritageItemDetails.aspx?ID=5045703}{J. J. C. Bradfield} (general scheme) and Ralph Freeman (detailed engineering).\par

\noindent\textbf{Architecture, Abstraction and Limitations.} Sydney Harbour Bridge is represented as an open arch structure with hangers, a deck and four pylons. Standard Technic beams, transverse axles and exact integer hole spacings form polygonal twin ribs. The coarse arch polygon and untested transverse bracing do not establish bridge load capacity.

\begingroup\raggedright\noindent\textbf{Construction.} Integer Technic triangles (parts 32525, 32278, 32063). A principle transferred from stud spacing to the hole grid; no load verification.\par\endgroup

\begingroup\footnotesize\noindent\textbf{Image Credits.} Servite et contribuere; \href{http://creativecommons.org/publicdomain/zero/1.0/deed.en}{CC0}. \href{https://commons.wikimedia.org/wiki/File:Sydney\_Harbour\_Bridge-16\_October\_2025.jpg}{Source 1}. CAD views: our agent-generated part assemblies. \par\endgroup

\clearpage
\subsection*{80. Viaduc de Millau}\label{model:21}
\noindent\textbf{2\,717 Parts.} 112.00 $\times$ 20.80 $\times$ 20.92 cm (W $\times$ D $\times$ H).

\begin{center}\includegraphics[width=\linewidth]{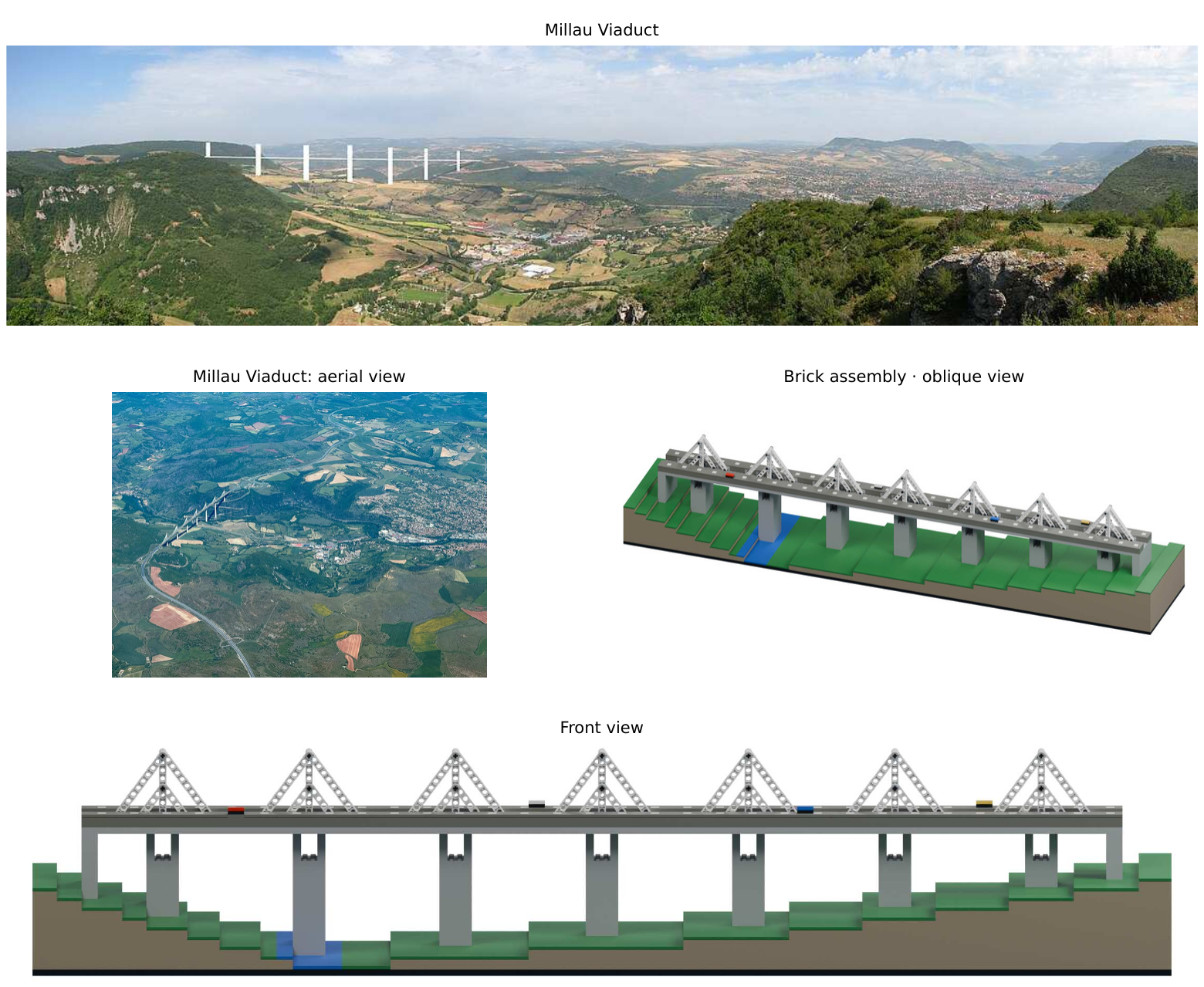}\end{center}
\noindent\emph{Architectural attribution:} \href{https://inventaire.patrimoines.laregion.fr/dossier/IA12101023}{Norman Foster} (architecture) and Michel Virlogeux (engineering).\par

\noindent\textbf{Architecture, Abstraction and Limitations.} Millau is represented as a cable-stayed viaduct with seven piers and a slender valley crossing. Rigid Technic struts in 3--4--5 and 6--8--10 arrangements sit on transverse axles above a slotted deck. They symbolize tension cables; the original deck inclination and actual cable mechanics are not reproduced.

\begingroup\raggedright\noindent\textbf{Construction.} Pythagorean diagonal struts (parts 32525, 32063, 3706). Rigid beams symbolize cables; cable tension is not calculated.\par\endgroup

\begingroup\footnotesize\noindent\textbf{Image Credits.} Vincent; Public domain. \href{https://commons.wikimedia.org/wiki/File:Viaduc\_de\_Millau\_1\_censored.jpg}{Source 1}. kallerna; \href{https://creativecommons.org/licenses/by-sa/4.0}{CC BY-SA 4.0}. \href{https://commons.wikimedia.org/wiki/File:Millau\_aerial\_2.jpg}{Source 2}. CAD views: our agent-generated part assemblies. \par\endgroup

\clearpage
\subsection*{81. Tower Bridge - Opening Bascules}\label{model:47}
\noindent\textbf{2\,849 Parts.} Complete native assembly, including landscape and supports.
\begin{center}\includegraphics[width=\linewidth]{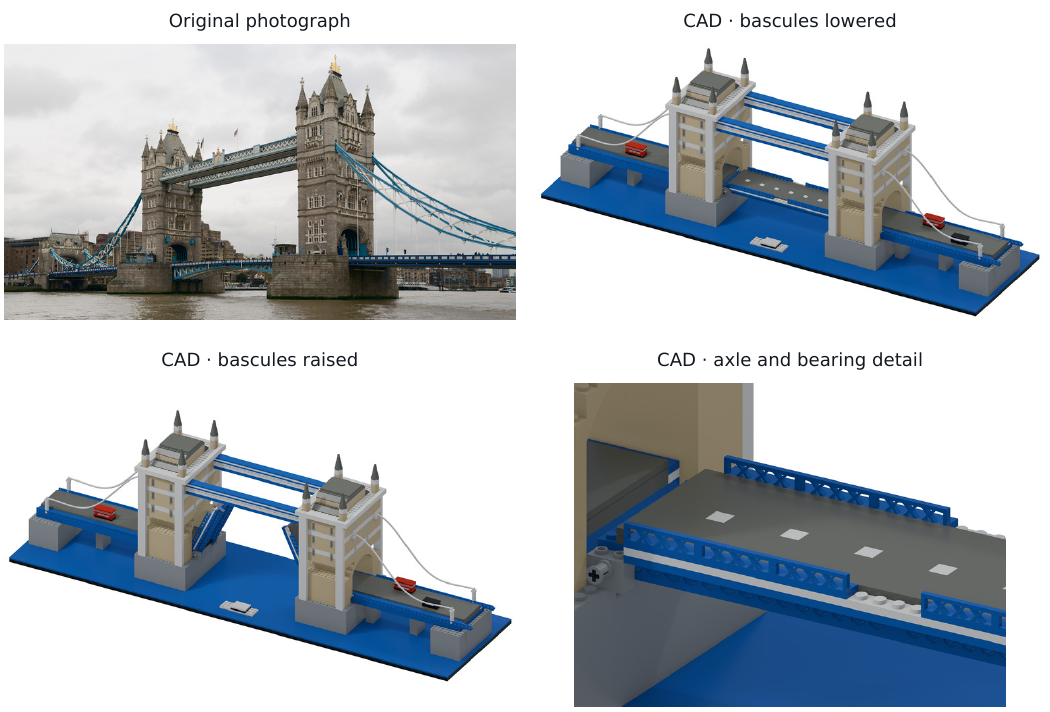}\end{center}
\noindent\emph{Architectural attribution:} \href{https://archives.parliament.uk/collections/getrecord/GB61\_HC\_CL\_PB\_6\_plan1885\_109}{Horace Jones} (architecture) and John Wolfe Barry (engineering).\par

\noindent\textbf{Architecture and construction.} Twin masonry towers, elevated lattice walkways and pale suspension motifs establish the Victorian bridge silhouette. The central roadway is divided into two real moving leaves, shown both lowered and raised. Native axles, bearing bricks and retaining bushes locate the pivots; the detail view exposes this construction rather than concealing it behind the towers.

\noindent\textbf{Abstraction and limitations.} The leaves move manually and independently. There is no motor, coupled drive or demonstrated torque transmission through circular beam holes. The 65-degree lift is a model choice. Decorative hoses do not carry the approach decks, and small clearance gaps reveal the hinges. Vehicles must be kept off moving leaves. Loaded operation and physical stability remain untested.

\begingroup\footnotesize\raggedright\noindent\textbf{Image credits.} Victor Gleim (ViseMoD); \href{https://creativecommons.org/licenses/by-sa/3.0/}{CC BY-SA 3.0}. \href{https://commons.wikimedia.org/wiki/File:Tower\_Bridge\_Pano.jpg}{Source}. Photograph shown in full. CAD views: our agent-generated native-part assembly. Different views need not share a display scale.\par\endgroup

\clearpage
\subsection*{82. Al Bahar Towers - Articulated Shading Facades}\label{model:48}
\noindent\textbf{2\,753 Parts.} Complete native assembly, including landscape and supports.
\begin{center}\includegraphics[width=\linewidth]{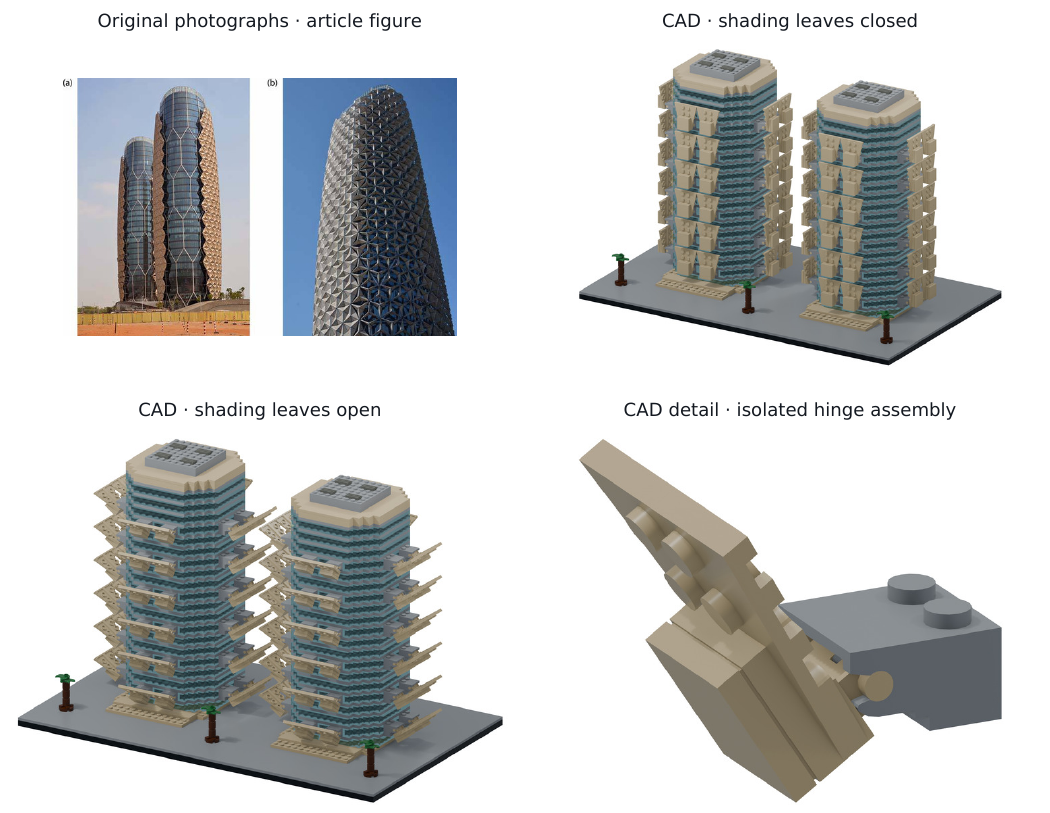}\end{center}
\noindent\emph{Architectural attribution:} \href{https://www.arup.com/globalassets/downloads/arup-journal/the-arup-journal-2013-issue-2.pdf}{Aedas} (architecture) and Arup (engineering and responsive facade).\par

\noindent\textbf{Architecture and construction.} The twin towers combine rounded polygonal footprints, blue glazing and repeated tan triangular screens. Their changing envelope is interpreted with native wing plates carried by individual hinge pairs. The closed and open states retain the same parts and expose the change in screen orientation. The isolated hinge detail hides surrounding building parts to reveal the bearing and its attachment.

\noindent\textbf{Abstraction and limitations.} The model demonstrates independently hinged triangular shutters. Its kinematic structure is substantially different from the real folding umbrella system: it does not reconstruct the original linkage, folding path, coordinated drive or solar control. The geometric resemblance of closed screens must not be interpreted as mechanical fidelity. It is a generic kinetic-facade prototype rather than a working scale reconstruction of the Al Bahar mechanism. Hinge holding and physical loads remain untested.

\begingroup\footnotesize\raggedright\noindent\textbf{Image credits.} Terry Boake, reproduced in Shady Attia (2017), Fig. 1; \href{https://creativecommons.org/licenses/by/4.0/}{CC BY 4.0 (article license; photo credited to Terry Boake)}. \href{https://doi.org/10.5339/connect.2017.qgbc.6}{Source}. Photograph shown in full. CAD views: our agent-generated native-part assembly. Different views need not share a display scale.\par\endgroup

\clearpage
\subsection*{83. Cologne Kranhäuser · South, Centre and North}\label{model:76}
\noindent\textbf{8\,482 parts.} 83.2 $\times$ 46.4 $\times$ 22.7 cm (W $\times$ D $\times$ H). Contemporary structural expressionism: the three crane-like buildings on Cologne’s Rheinauhafen, with twin upper bars, deep transfer floors and glazed front supports.

\begin{center}\includegraphics[width=\linewidth]{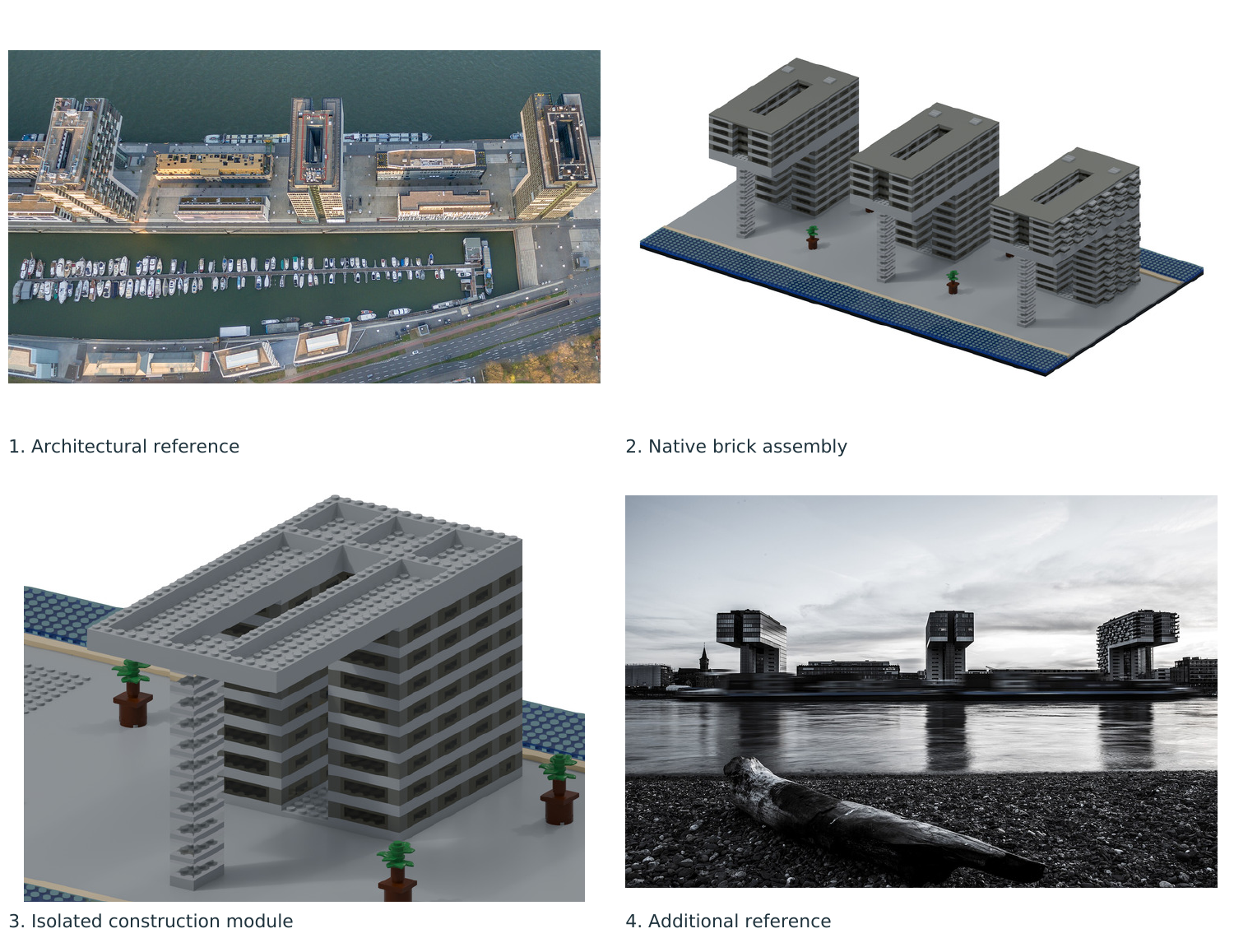}\end{center}
\noindent\emph{Architectural attribution:} \href{https://www.koelntourismus.de/kunst-kultur/sehenswuerdigkeiten/detail/kranhaeuser}{Hadi Teherani / BRT and Alfons Linster}.\par

\noindent\textbf{Architecture and abstraction.} Three distinct positions and recognisable inverted-L silhouettes. Paired projecting upper bars with open central roof courts. Thin glazed supports below the forward transfer deck. Closely related office facades contrasted with the northern residential balcony relief. Rhine and harbour-side water, paved quay and planted gaps.

\noindent\textbf{Construction.} 16-stud native 2465 transfer beams with cross-bonded plate caps. Two rear load paths and an explicit front glass-masonry support per house. Narrow native transparent bricks/plates form curtain-wall bays.

\noindent\textbf{Limitations.} The riverfront spacing and quay context are compressed; this is not a cadastral site model. The two office houses are intentionally close architectural siblings. Their modest model-level roof equipment variations should not be read as a surveyed mechanical-services plan.

\begingroup\footnotesize\raggedright\noindent\textbf{Image credits.} dronepicr; \href{https://creativecommons.org/licenses/by/2.0}{CC BY 2.0}. \href{https://commons.wikimedia.org/wiki/File:K\%C3\%B6lner\_Kranh\%C3\%A4user\_Rheinauhafen\_(33198452153).jpg}{Source}. Fynn Korsen; \href{https://creativecommons.org/licenses/by-sa/2.0}{CC BY-SA 2.0}. \href{https://commons.wikimedia.org/wiki/File:Kranh\%C3\%A4user\_Cologne\_-\_Flickr\_-\_fkorsen.jpg}{Source}. Reference photographs show the present-day subject; historical superstructures may be interpretive. CAD views show native part geometry.\par\endgroup

\clearpage
\subsection*{84. Bonn · Bonn Minster}\label{model:22}
\noindent\textbf{5\,564 parts.} 51.2 $\times$ 70.4 $\times$ 50.1 cm (W $\times$ D $\times$ H).
\begin{center}\includegraphics[width=\linewidth]{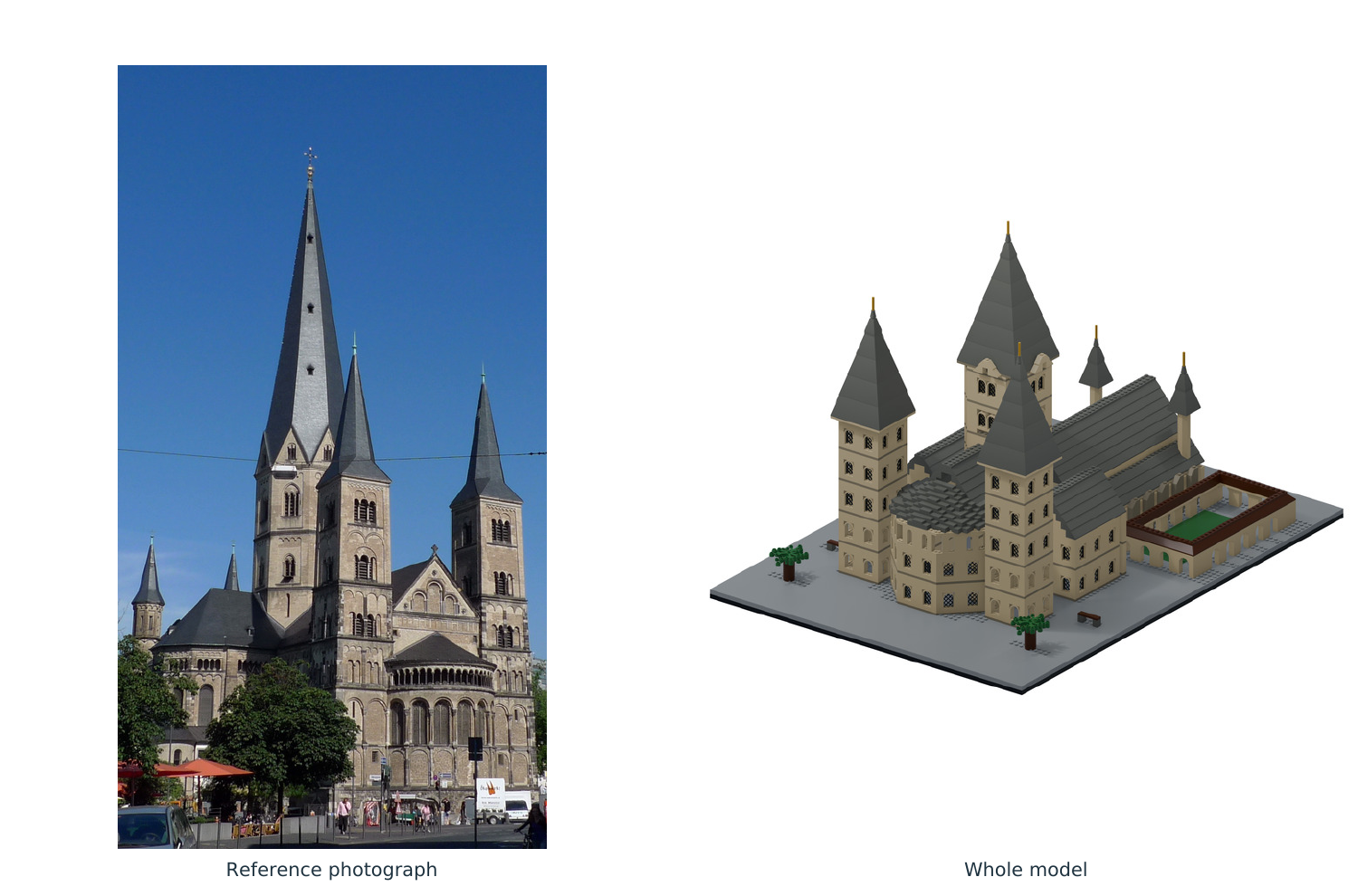}\end{center}
\noindent\textbf{Architecture and abstraction.} A long Romanesque basilica is articulated by a central crossing tower, four flanking towers, a stepped choir and a semicircular apse. The attached cloister and the surrounding tiled forecourt make the building legible as a complete complex.

\noindent\textbf{Reference inputs.} Multiple exterior photographs and architectural descriptions inform the tower hierarchy, the relationship of nave and choir, the eastern dwarf gallery and the cloister. The larger standalone model is distinct from the compact landmark in the Bonn skyline.

\clearpage
\subsection*{Bonn · Bonn Minster: Construction Details}
\begin{center}\includegraphics[width=\linewidth]{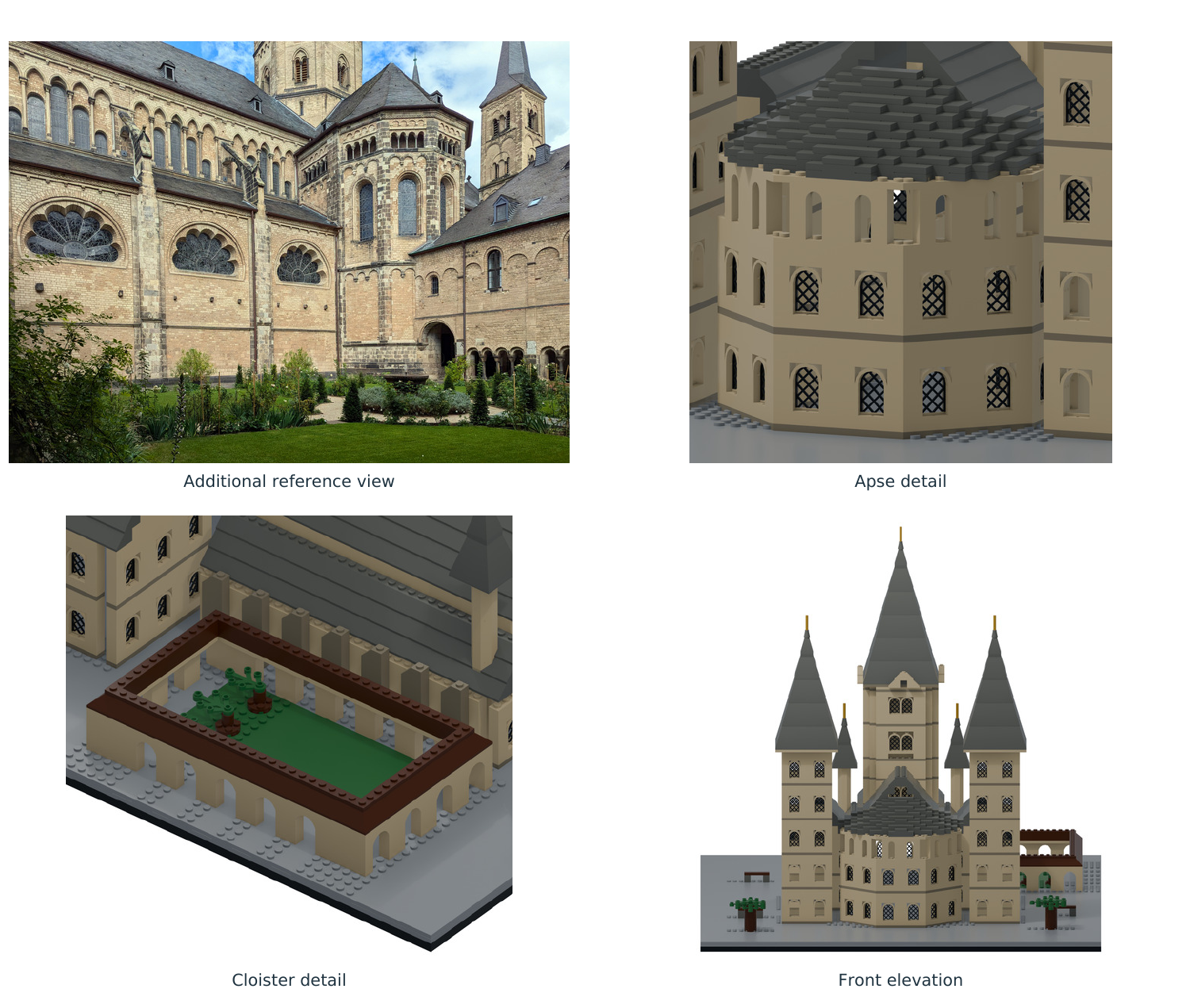}\end{center}
\noindent\textbf{Construction.} Native rounded frames and lattice inserts paired with real arch bricks. Hollow wall perimeters and native 75-degree slope shells. Octagonal crossing-tower footprint with clipped corners and true window voids. Repeated tiny arch modules in the dwarf gallery and open cloister. Native masonry unions and larger hidden plate courses reduce unnecessary part count.

\noindent\textbf{Limits and checks.} The gallery and apse are faceted approximations; exact curvature, sculpture and Gothic tracery are abstracted. The steep spires use four primary native slope facets rather than reproducing every slate ridge. The courtyard layout is compressed to fit the display base. Author inspection identifies an additional spatial error: the cloister is placed on the wrong side of the church. Its recognisable arcade vocabulary therefore does not establish a correct site arrangement. Targeted feedback specifying the cloister side and its relation to the nave could guide a subsequent spatial revision. Part/color availability, all specialty-part contact interfaces and physical stability are not certified; no physical prototype is claimed. Native identifiers, rigid transforms and export counts were checked. Digital checks do not substitute for a physical load test.

\noindent\textbf{Collection scope.} The compact component in the Bonn skyline (model 88) is retained as a distinct assembly. Its proportions and component scores are not measurements of this larger standalone design.

\begingroup\footnotesize\raggedright\noindent\textbf{Image credits.} Hans Weingartz; \href{https://creativecommons.org/licenses/by-sa/2.0/de/deed.en}{CC BY-SA 2.0 de}; \href{https://commons.wikimedia.org/wiki/File:Bonner\_M\%C3\%BCnster\_2010-07-07.jpg}{source}. Gerd Eichmann; \href{https://creativecommons.org/licenses/by/4.0/}{CC BY 4.0}; \href{https://commons.wikimedia.org/wiki/File:Bonn-Muenster-356-Kreuzgang-2024-gje.jpg}{source}. Photographs resized proportionally. Rendered views use the displayed native assembly.\par\endgroup

\clearpage
\subsection*{85. Bonn · Langer Eugen}\label{model:23}
\noindent\textbf{4\,886 parts.} 32.0 $\times$ 25.6 $\times$ 49.6 cm (W $\times$ D $\times$ H). Enlarged standalone architectural model.

\begin{center}\includegraphics[width=\linewidth]{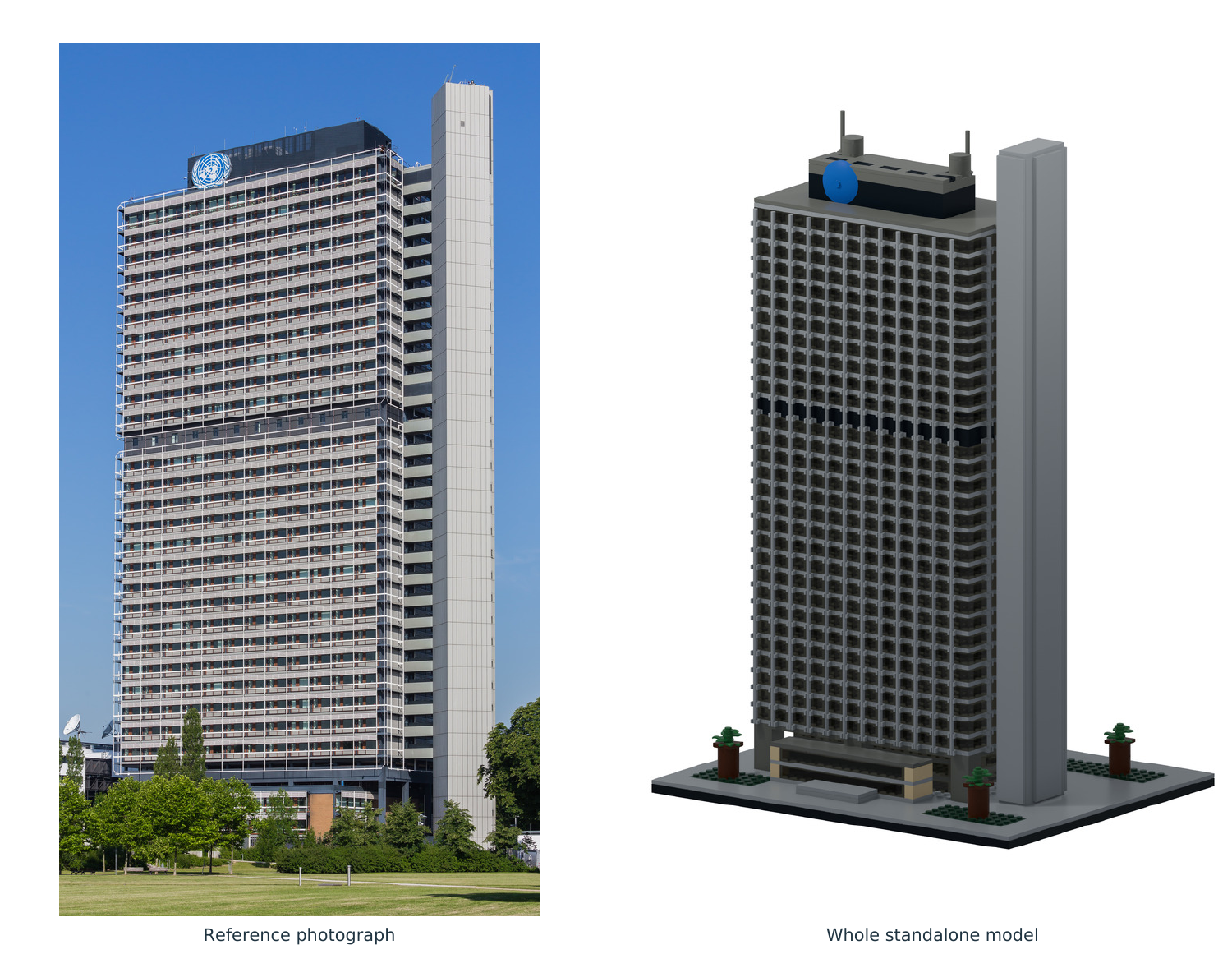}\end{center}
\noindent\emph{Architectural attribution:} \href{https://international.bonn.de/international-profile/united-nations-in-bonn/un-campus.php?loc=en}{Egon Eiermann}.\par

\noindent\textbf{Architecture and abstraction.} A broad glazed office slab stands beside a much narrower pale circulation volume. Thirty horizontal courses, a contrasting technical belt and roof plant preserve the repeated facade structure. The recessed ground floor and freestanding piers distinguish the base from the tower above.

\noindent\textbf{Reference inputs.} Four photographs, including the completed tower, Rhine elevation, side view and aerial context, were combined with BBR and LVR architectural descriptions to establish the relative widths, depth, technical belt and roof. \href{https://www.museum-der-1000-orte.de/bauwerke/bauwerk/un-hochhaus-langer-eugen}{Source 1}. \href{https://www.kuladig.de/Objektansicht/O-21102-20111109-3}{Source 2}. 

\noindent\textbf{Collection scope.} The compact component in the Bonn skyline (model 88) remains a separate assembly; its BAS annotations do not measure this larger model.
\clearpage
\subsection*{Bonn · Langer Eugen: Construction Details}
\begin{center}\includegraphics[width=\linewidth]{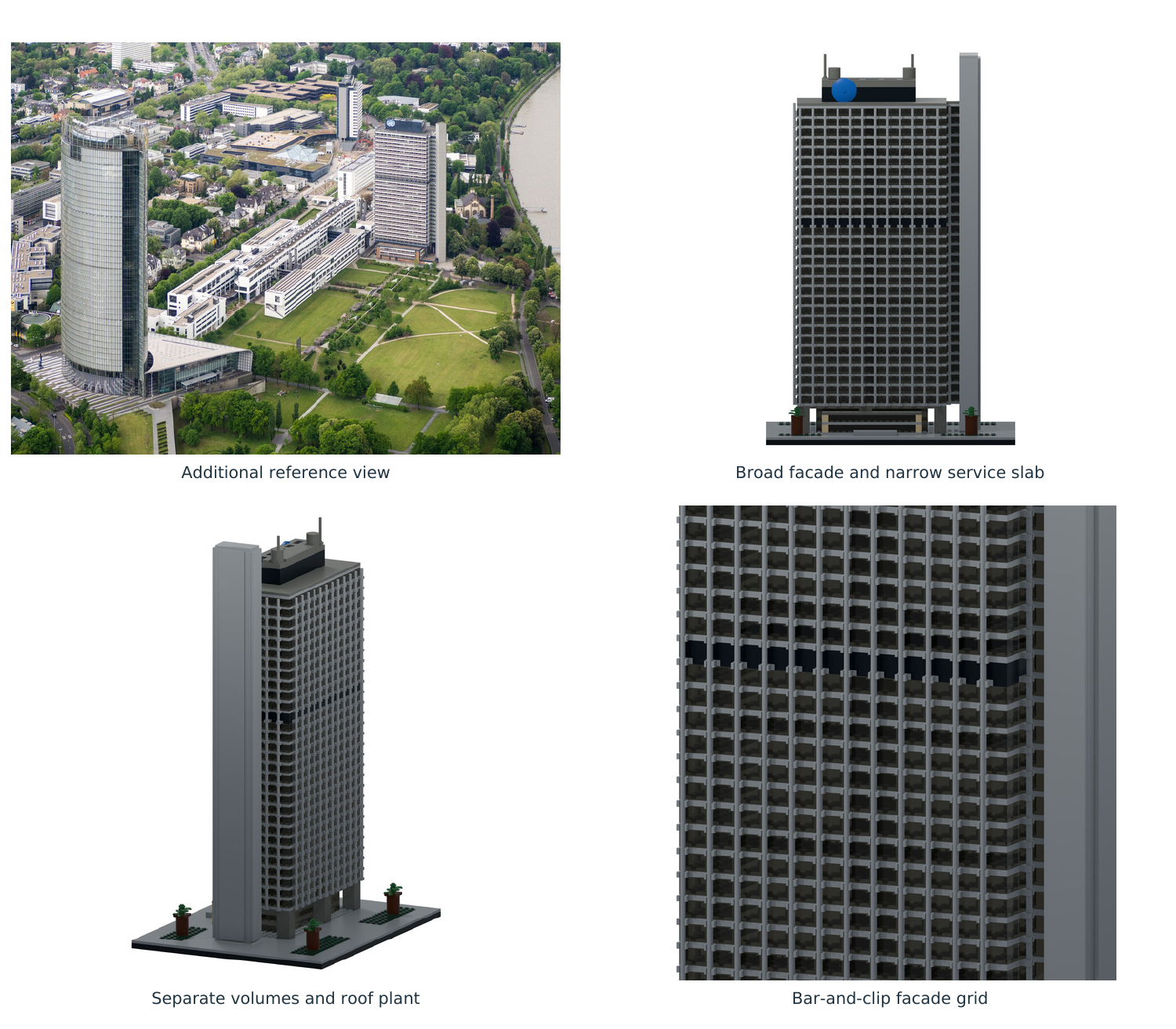}\end{center}
\noindent\textbf{Construction.} Hollow floor rings and intermittent ribs support transparent wall courses. Native bar-and-clip assemblies describe the fine vertical grid; side-mounted tiles form the pale service slab. Longer bricks and plates consolidate concealed structure while small parts are concentrated on visible details.

\noindent\textbf{Limits and checks.} The facade courses are an architectural abstraction rather than an exact floor survey. Fine sunshade lamellae, window-frame profiles and the printed UN emblem are simplified. The tall shell and clip connections have not been physically load tested. Native part identifiers, rigid transforms and duplicate placements were checked; a bounded body-envelope audit does not establish complete clutch connectivity or physical stability.

\begingroup\footnotesize\raggedright\noindent\textbf{Image credits.} Eckhard Henkel; \href{https://creativecommons.org/licenses/by-sa/3.0/de/deed.en}{CC BY-SA 3.0 de}; \href{https://commons.wikimedia.org/wiki/File:2014-06-12\_Langer\_Eugen,\_Bonn\_IMG\_1704.jpg}{source}. barit; \href{https://creativecommons.org/licenses/by-sa/2.0}{CC BY-SA 2.0}; \href{https://commons.wikimedia.org/wiki/File:Bonn-Gronau\_Post\_Tower\_Sch\%C3\%BCrmann-Bau\_Langer\_Eugen\_Luftaufnahme\_2015-05.jpg}{source}. Reference photographs proportionally resized. CAD views show the same native assembly.\par\endgroup

\clearpage
\subsection*{86. Bonn · Post Tower}\label{model:24}
\noindent\textbf{7\,609 parts.} 44.8 $\times$ 33.6 $\times$ 56.5 cm (W $\times$ D $\times$ H). Enlarged standalone architectural model.

\begin{center}\includegraphics[width=\linewidth]{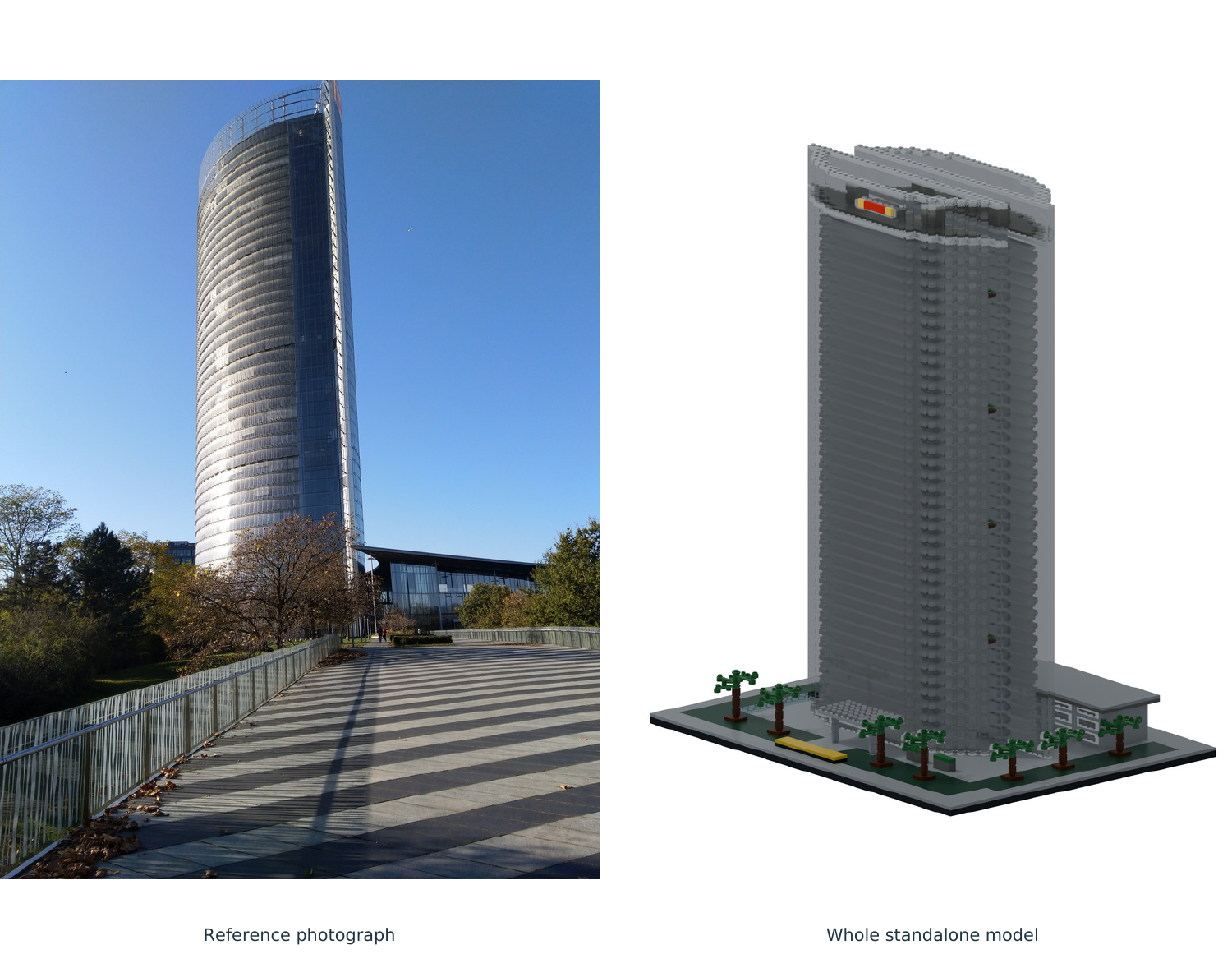}\end{center}
\noindent\emph{Architectural attribution:} \href{https://www.post-bonn.de/post-tower}{Helmut Jahn}.\par

\noindent\textbf{Architecture and abstraction.} Two curved glass wings are offset around a narrow central slot. Repeated horizontal floor edges, connecting sky gardens and an open glazed crown make the split oval section legible from several directions.

\noindent\textbf{Reference inputs.} Architectural descriptions and multiple photographs establish the split and shifted oval, connecting sky gardens, glass wingwalls and roof crown. The model interprets these relationships rather than reconstructing a measured engineering plan. \href{https://jahn.studio/work/deutsche-post/}{Source 1}. \href{https://www.wernersobek.com/projects/post-tower/}{Source 2}. 

\noindent\textbf{Collection scope.} The compact component in the Bonn skyline (model 88) remains a separate assembly; its BAS annotations do not measure this larger model.
\clearpage
\subsection*{Bonn · Post Tower: Construction Details}
\begin{center}\includegraphics[width=\linewidth]{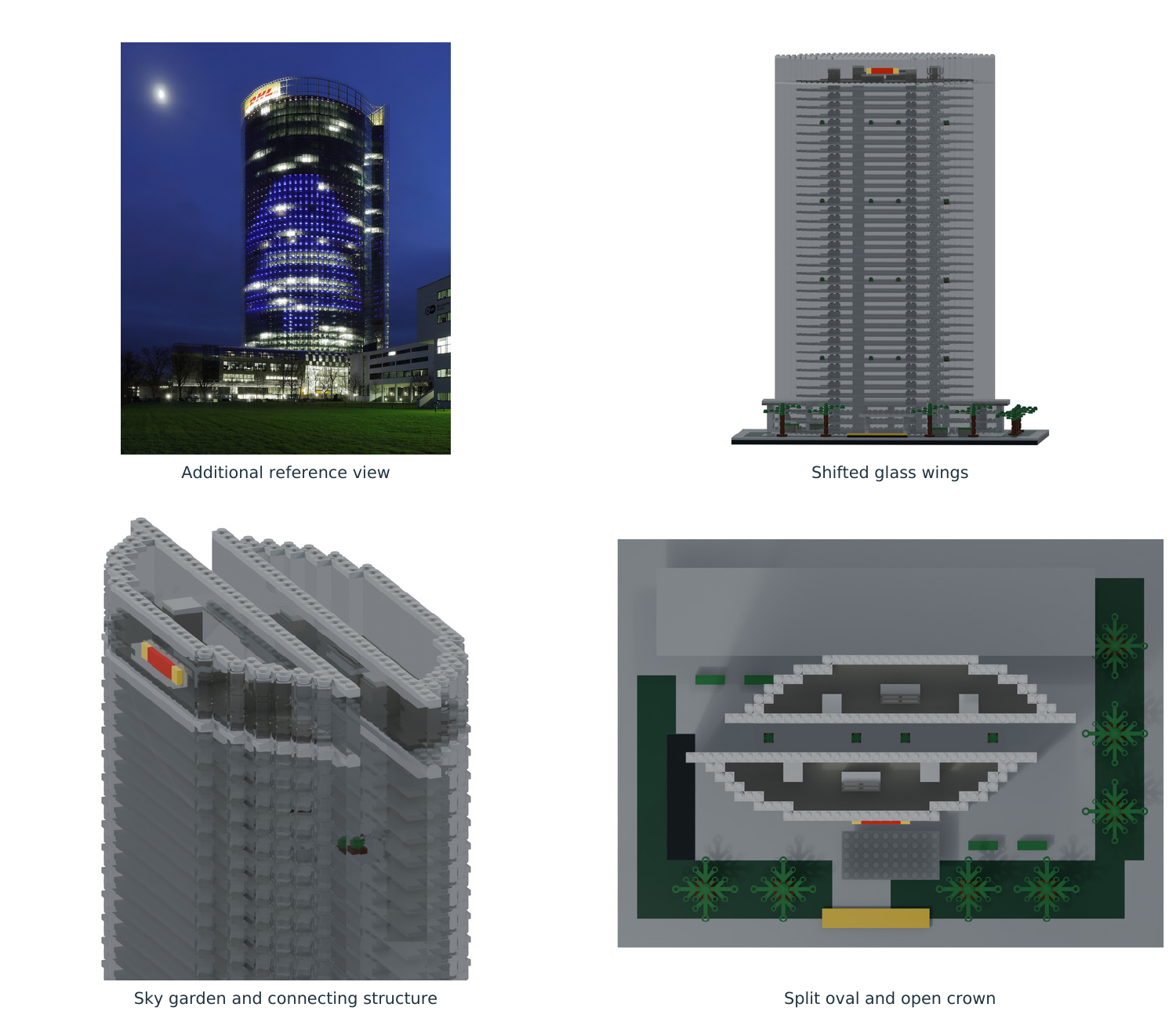}\end{center}
\noindent\textbf{Construction.} Rounded native bricks soften a stepped shallow ellipse. Thin clear floor diaphragms connect the transparent outer walls. Native crossover plates bridge the atrium and seat into both wings; larger plates consolidate the concealed floor structure.

\noindent\textbf{Limits and checks.} The smooth curtain wall is discretized on the stud grid. Clear plastic abstracts the building's double glass skin and its fine shingling. Floor bands, crown and landscape are selectively simplified; tall-shell stability remains to be tested physically. Native part identifiers, rigid transforms and duplicate placements were checked; a bounded body-envelope audit does not establish complete clutch connectivity or physical stability.

\begingroup\footnotesize\raggedright\noindent\textbf{Image credits.} Lakkus; \href{https://creativecommons.org/licenses/by-sa/4.0/}{CC BY-SA 4.0}; \href{https://commons.wikimedia.org/wiki/File:Post\_Tower\_Bonn\_von\_Osten.jpg}{source}. Martin Falbisoner; \href{https://creativecommons.org/licenses/by-sa/4.0/}{CC BY-SA 4.0}; \href{https://commons.wikimedia.org/wiki/File:Post\_Tower\_Bonn,\_December\_2017.jpg}{source}. Reference photographs proportionally resized. CAD views show the same native assembly.\par\endgroup

\clearpage
\subsection*{87. Bonn · University \& Hofgarten}\label{model:25}
\noindent\textbf{5\,034 parts.} 76.8 $\times$ 40.0 $\times$ 24.8 cm (W $\times$ D $\times$ H). Enlarged standalone architectural model.

\begin{center}\includegraphics[width=\linewidth]{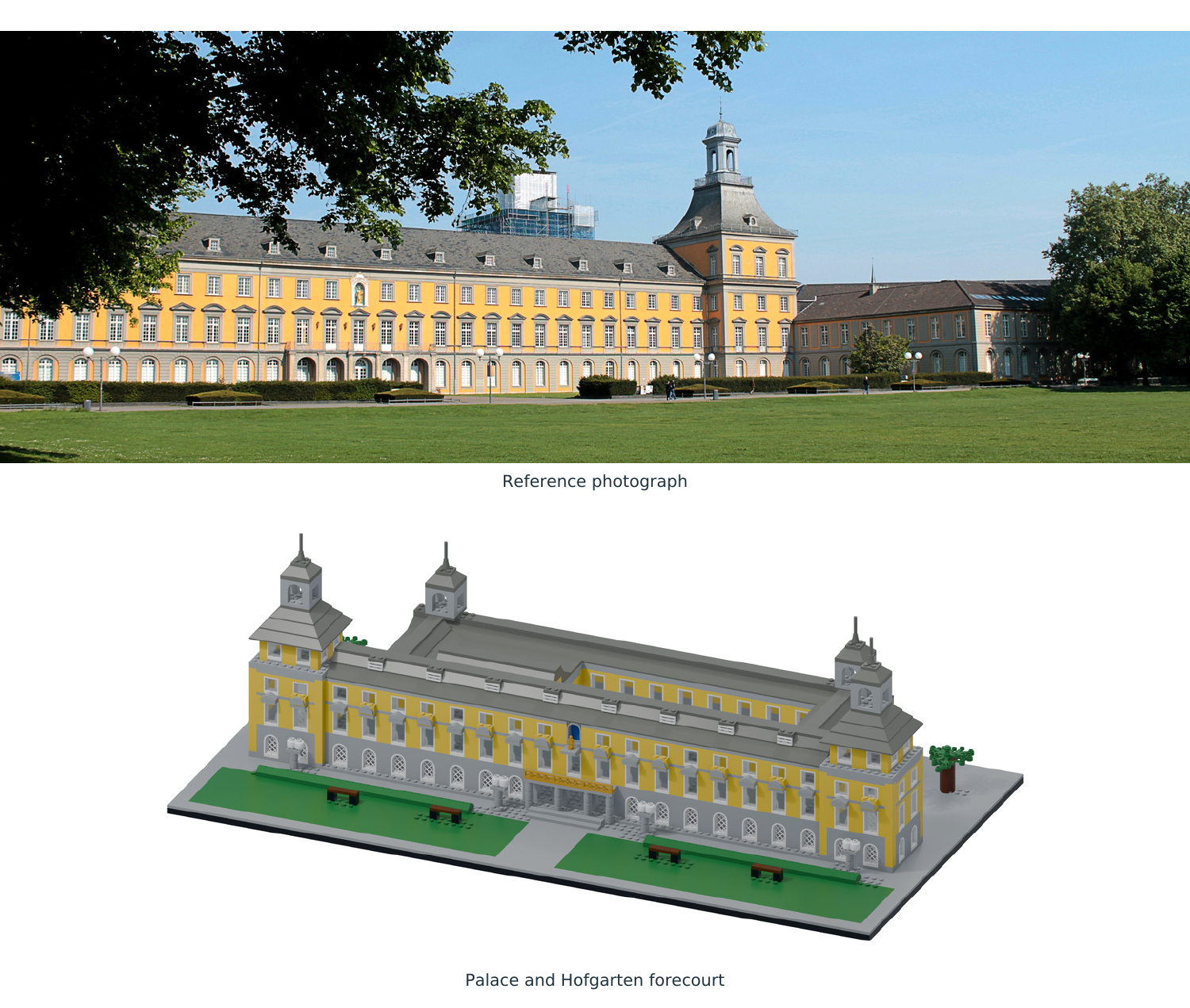}\end{center}
\noindent\emph{Architectural attribution:} \href{https://baukunst-nrw.de/objekte/2736-residenzschloss-universitaet-bonn}{Enrico Zuccalli; Robert de Cotte} (palace design; Hofgarten-front enlargement).\par

\noindent\textbf{Architecture and abstraction.} The former Electoral Palace is represented by its long yellow Hofgarten front, three articulated window storeys and taller terminal pavilions. A continuous slate-coloured roof, dormers, open lanterns and a restrained central entrance preserve the hierarchy of the Baroque facade. An open arcaded courtyard is visible at the rear.

\noindent\textbf{Reference inputs.} Hofgarten facade photographs, university floor-plan information and city architectural descriptions informed the facade hierarchy, entrance, roofscape and rear court. Multiple views guide the reconstruction; no single photograph defines all hidden geometry. \href{https://www.bonn.de/bonn-erleben/besichtigen-entdecken/ehemaliges-kurfuerstliches-schloss-hauptgebaeude-der-universitaet-bonn.php}{Source 1}. \href{https://www.uni-bonn.de/de/studium/medien-studium/medien-organisation-des-studiums/medien-campus/hauptgebaeude.pdf}{Source 2}. 

\noindent\textbf{Collection scope.} The compact component in the Bonn skyline (model 88) remains a separate assembly; its BAS annotations do not measure this larger model.
\clearpage
\subsection*{Bonn · University \& Hofgarten: Construction Details}
\begin{center}\includegraphics[width=\linewidth]{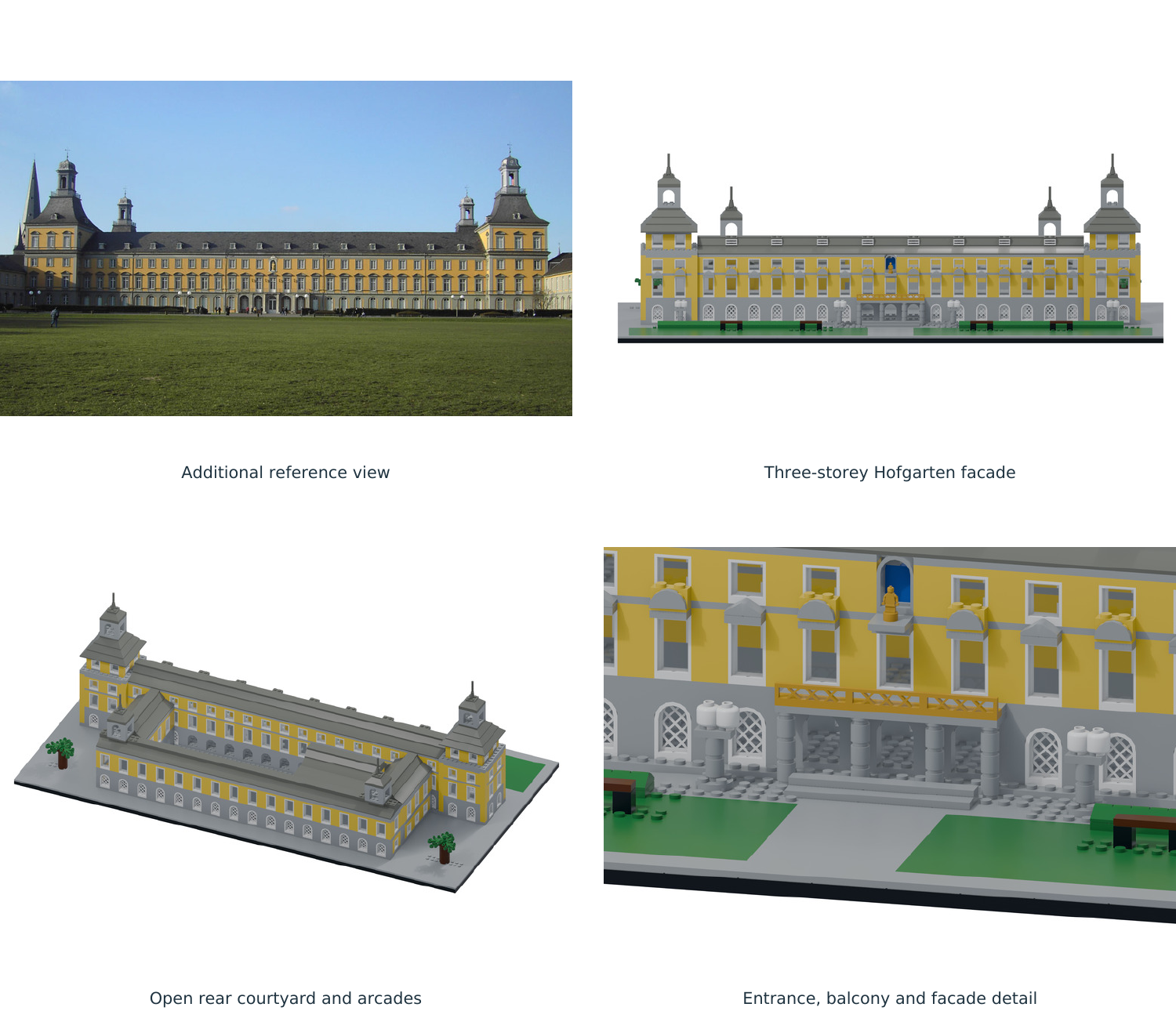}\end{center}
\noindent\textbf{Construction.} Native window frames and arches form openings rather than dark applied patches. Side-stud assemblies articulate dormers and the central niche; stepped roof slopes, open column lanterns and bonded plate courses provide the finer architectural rhythm. Courtyard galleries remain open.

\noindent\textbf{Limits and checks.} The front preserves the principal facade hierarchy, but the overall footprint is insufficiently rectangular and the rear towers lie too close to the centre. Additional plan and rear views, combined with targeted feedback, could guide correction of these spatial errors. Facade bays and courtyard depth are compressed to keep the complete display manageable. Interior rooms, window mouldings and sculpture are schematic. The model is a larger architectural miniature, not a minifigure-scale building or an exact measured reconstruction. Native part identifiers, rigid transforms and duplicate placements were checked; a bounded body-envelope audit does not establish complete clutch connectivity or physical stability.

\begingroup\footnotesize\raggedright\noindent\textbf{Image credits.} Detlef Huhn; \href{https://creativecommons.org/licenses/by-sa/4.0}{CC BY-SA 4.0}; \href{https://commons.wikimedia.org/wiki/File:Das\_ehemalige\_kurf\%C3\%BCrstliches\_Schloss\_und\_der\_Hofgarten\_in\_Bonn.jpg}{source}. Qualle; \href{https://creativecommons.org/licenses/by-sa/3.0}{CC BY-SA 3.0}; \href{https://commons.wikimedia.org/wiki/File:UniversitaetBonn.jpg}{source}. The overview photograph is cropped to emphasize the facade; other photographs are proportionally resized. CAD views show the same native assembly.\par\endgroup

\clearpage
\subsection*{88. Bonn Skyline}\label{model:26}
\noindent\textbf{1\,183 Parts.} 57.60 $\times$ 14.40 $\times$ 24.96 cm (W $\times$ D $\times$ H).

\begin{center}\includegraphics[width=\linewidth]{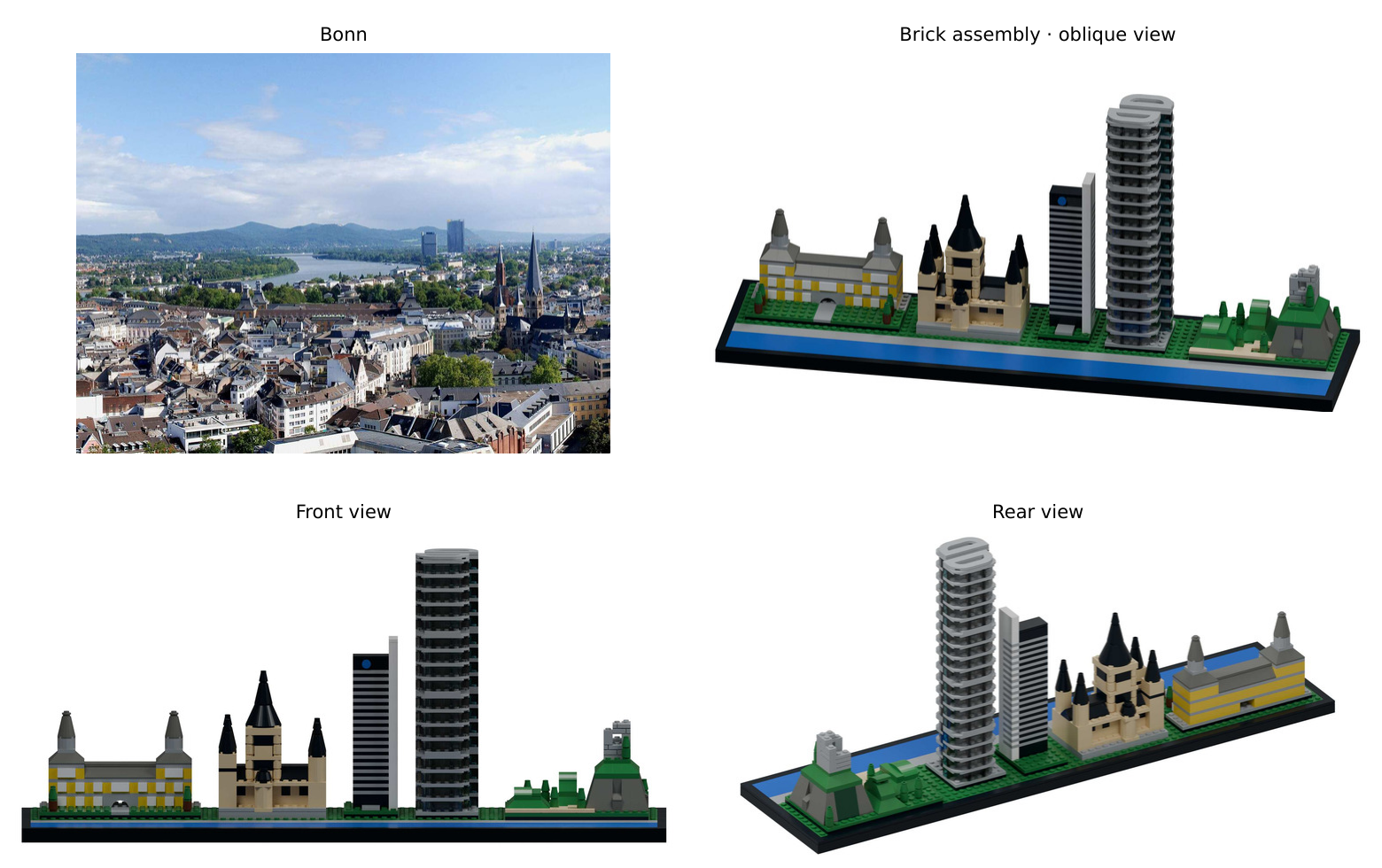}\end{center}
\noindent\emph{Architectural attribution:} \href{https://international.bonn.de/international-profile/united-nations-in-bonn/un-campus.php?loc=en}{Egon Eiermann} (Langer Eugen), \href{https://www.post-bonn.de/post-tower}{Helmut Jahn} (Post Tower), and \href{https://baukunst-nrw.de/objekte/2736-residenzschloss-universitaet-bonn}{Enrico Zuccalli / Robert de Cotte} (Electoral Palace phases).\par

\noindent\textbf{Architecture, Abstraction and Limitations.} The Bonn skyline combines the palace, minster, Langer Eugen, Post Tower and Drachenfels in a city portrait. Compact landmark modules use curved pieces, side attachments and plate layering. They are distinct from the enlarged standalone assemblies in models 84--87. Distances and scales are adjusted compositionally; Drachenfels is not in central Bonn. Within this skyline, Langer Eugen's dark main facade is too narrow. The ensemble preserves landmarks but not all building proportions.

\begingroup\raggedright\noindent\textbf{Construction.} Reused Post Tower curvature module (parts 3063b, 79491). The skyline retains its compact Post Tower component; model 86 presents a separate, larger assembly.\par\endgroup

\noindent\textbf{Reference Scope.} The panorama provides geographic context, not a matched comparison of all individual modules.

\begingroup\footnotesize\noindent\textbf{Image Credits.} Matthias Zepper; \href{https://creativecommons.org/licenses/by-sa/3.0}{CC BY-SA 3.0}. \href{https://commons.wikimedia.org/wiki/File:General\_view\_over\_bonn\_(cropped).jpg}{Source 1}. CAD views: our agent-generated part assemblies. \par\endgroup

\clearpage
\subsection*{89. Darmstadt Skyline}\label{model:29}
\noindent\textbf{896 Parts.} 67.20 $\times$ 17.60 $\times$ 17.92 cm (W $\times$ D $\times$ H).

\begin{center}\includegraphics[width=\linewidth]{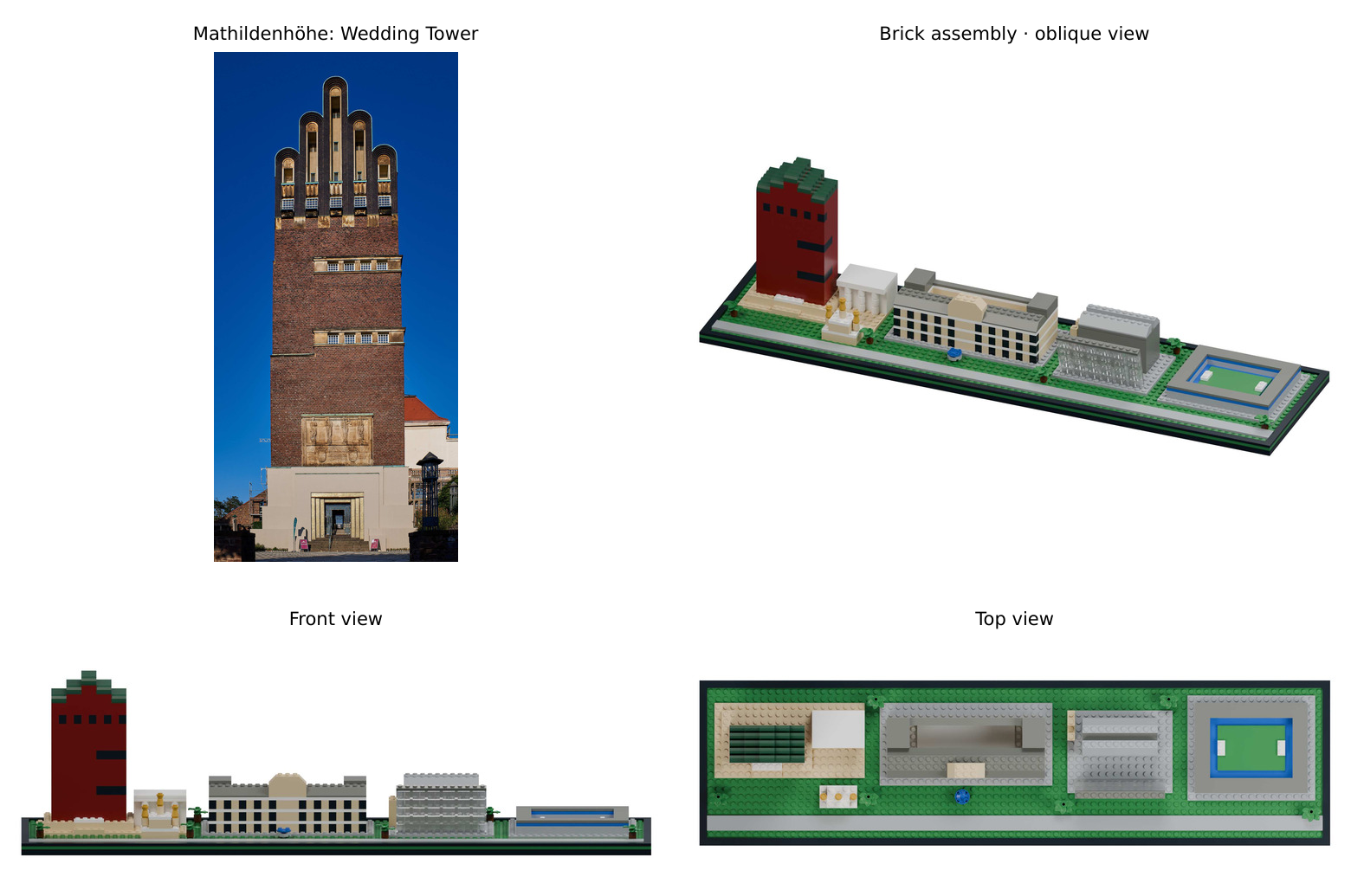}\end{center}
\noindent\emph{Architectural attribution:} \href{https://www.darmstadt.de/kultur/stadtgeschichte/stadtarchiv/stadtgeschichte-entdecken/ausstellung-stueck-fuer-stueck/die-unesco-weltkulturerbe-urkunde-der-mathildenhoehe}{Joseph Maria Olbrich} (Wedding Tower); \href{https://www.darmstadtium.de/das-darmstadtium/news-und-pressemeldungen/news/10-jahre-erfahrung-10-jahre-vertrauen-10-jahre-darmstadtium}{Talik Chalabi and Paul Schröder} (darmstadtium).\par

\noindent\textbf{Architecture, Abstraction and Limitations.} The Darmstadt skyline combines the Wedding Tower, Russian Chapel, Residential Palace, darmstadtium and stadium. Curved slopes articulate the five tower fingers, and standard hinges incline the darmstadtium's glazed frontage. The freely composed sequence is not a city plan; the photograph of Mathildenhöhe covers only part of the landmark selection.

\begingroup\raggedright\noindent\textbf{Construction.} Inclined glazed frontage (parts 3937, 3938). A 14-degree pose; holding force is untested.\par\endgroup

\begingroup\footnotesize\noindent\textbf{Image Credits.} Tilman2007; \href{https://creativecommons.org/licenses/by-sa/4.0}{CC BY-SA 4.0}. \href{https://commons.wikimedia.org/wiki/File:Mathildenh\%C3\%B6he,\_Hochzeitsturm\_Darmstadt\_20200902\_004.jpg}{Source 1}. CAD views: our agent-generated part assemblies. \par\endgroup

\clearpage
\subsection*{Darmstadt Skyline -- Additional Reference Images}
\begin{center}\includegraphics[width=\linewidth]{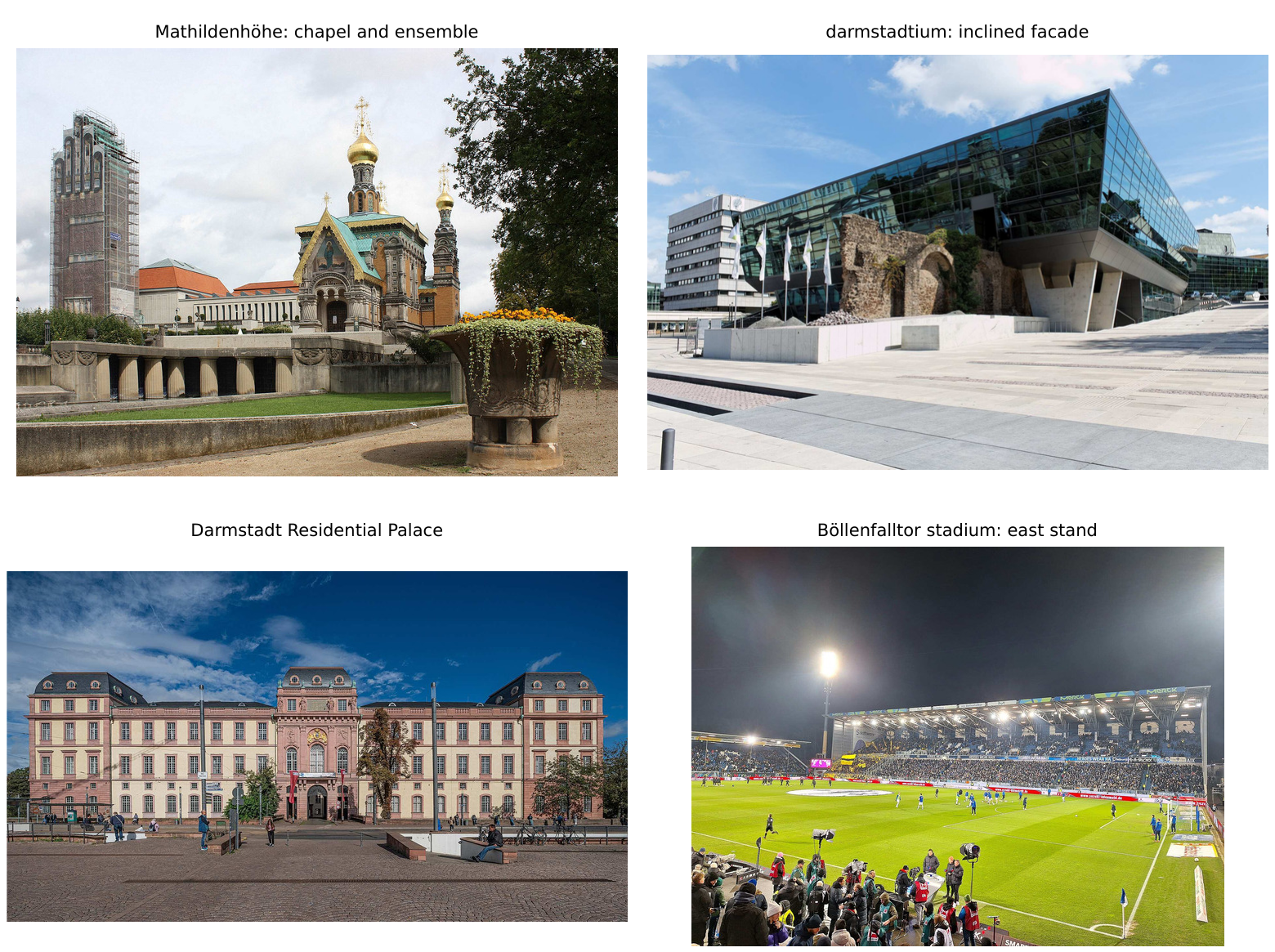}\end{center}
The component references show the Mathildenhöhe ensemble, the inclined darmstadtium facade, the palace and the football stadium.

\begingroup\footnotesize\noindent\textbf{Image Credits.} Dguendel; \href{https://creativecommons.org/licenses/by-sa/4.0}{CC BY-SA 4.0}. \href{https://commons.wikimedia.org/wiki/File:Darmstadt,\_Mathildenh\%C3\%B6he,\_Hochzeitsturm,\_Ausstellungsgeb\%C3\%A4ude\_und\_russische\_Kapelle.jpg}{Source 1}. Nicolas17; \href{https://creativecommons.org/licenses/by-sa/2.0/de/deed.en}{CC BY-SA 2.0 de}. \href{https://commons.wikimedia.org/wiki/File:Darmstadtium\_(Darmstadt).jpg}{Source 2}. A.Savin, Wikipedia; \href{https://artlibre.org/licence/lal/en/}{FAL}. \href{https://commons.wikimedia.org/wiki/File:Darmstadt\_Residenzschloss\_asv2024-09\_img1.jpg}{Source 3}. ThorBjörn64; \href{https://creativecommons.org/licenses/by-sa/4.0}{CC BY-SA 4.0}. \href{https://commons.wikimedia.org/wiki/File:Gegengerade\_des\_Stadions\_am\_B\%C3\%B6llenfalltor\_in\_Darmstadt\_gegen\_Dortmund\_am\_13.\_Januar\_2024.jpg}{Source 4}. \par\endgroup

\clearpage
\subsection*{90. Leverkusen Skyline}\label{model:31}
\noindent\textbf{1\,054 Parts.} 64.00 $\times$ 20.80 $\times$ 21.60 cm (W $\times$ D $\times$ H).

\begin{center}\includegraphics[width=\linewidth]{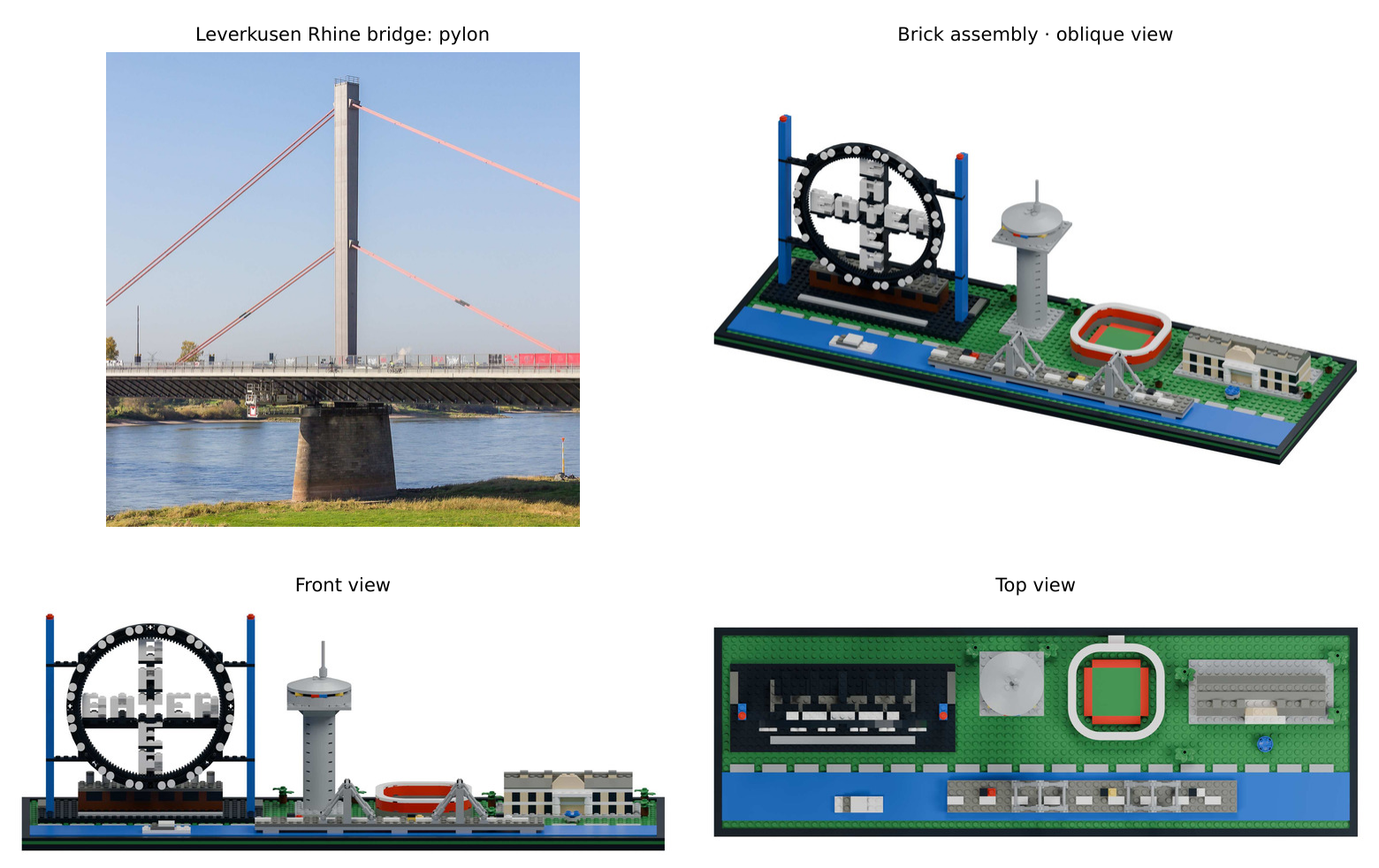}\end{center}
\noindent\textbf{Architecture, Abstraction and Limitations.} The Leverkusen composition combines the Bayer Cross, Bürrig water tower, BayArena, Morsbroich and Rhine bridge. Standard ring segments, inverted slopes, rounded corner pieces and bar--clip struts distinguish the landmarks. The bridge photograph documents only one component, and the decorative struts do not establish a load-bearing cable system.

\begingroup\raggedright\noindent\textbf{Construction.} Bar--clip bridge struts (catalogue principle 10; parts 11090, 30374, 87994). Decorative struts; insertion depths have not been physically checked.\par\endgroup

\begingroup\footnotesize\noindent\textbf{Image Credits.} © Raimond Spekking / CC BY-SA 4.0 (via Wikimedia Commons); \href{https://creativecommons.org/licenses/by-sa/4.0}{CC BY-SA 4.0}. \href{https://commons.wikimedia.org/wiki/File:Rheinbr\%C3\%BCcke\_Leverkusen-2797.jpg}{Source 1}. CAD views: our agent-generated part assemblies. \par\endgroup

\clearpage
\subsection*{Leverkusen Skyline -- Additional Reference Images}
\begin{center}\includegraphics[width=\linewidth]{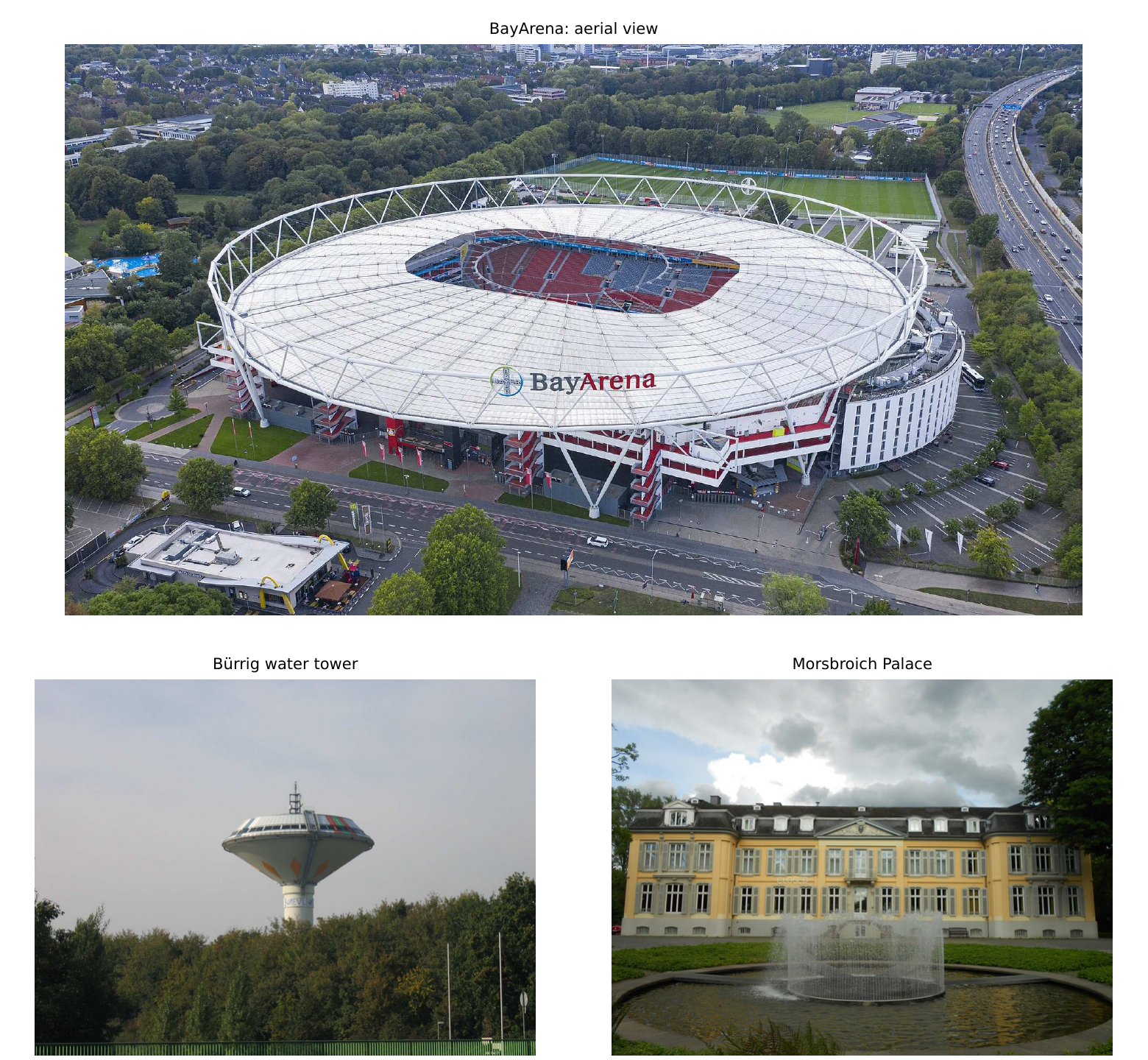}\end{center}
The component references show the Bürrig water tower, BayArena and Morsbroich museum. The bridge is shown on the model page; the Bayer Cross photograph appears with its standalone model (model~71).

\begingroup\footnotesize\noindent\textbf{Image Credits.} Arne Müseler / www.arne-mueseler.com; \href{https://creativecommons.org/licenses/by-sa/3.0/de/deed.en}{CC BY-SA 3.0 de}. \href{https://commons.wikimedia.org/wiki/File:Bayarena\_Leverkusen\_2020.jpg}{Source 1}. A.Savin; \href{https://creativecommons.org/licenses/by-sa/3.0}{CC BY-SA 3.0}. \href{https://commons.wikimedia.org/wiki/File:Lev-wasserturm.jpg}{Source 2}. Marcin-Janek; \href{https://creativecommons.org/licenses/by/3.0}{CC BY 3.0}. \href{https://commons.wikimedia.org/wiki/File:Schloss\_Morsbroich.jpg}{Source 3}. \par\endgroup

\clearpage
\subsection*{91. Jeddah Skyline}\label{model:30}
\noindent\textbf{1\,652 Parts.} 89.60 $\times$ 24.00 $\times$ 31.52 cm (W $\times$ D $\times$ H).

\begin{center}\includegraphics[width=\linewidth]{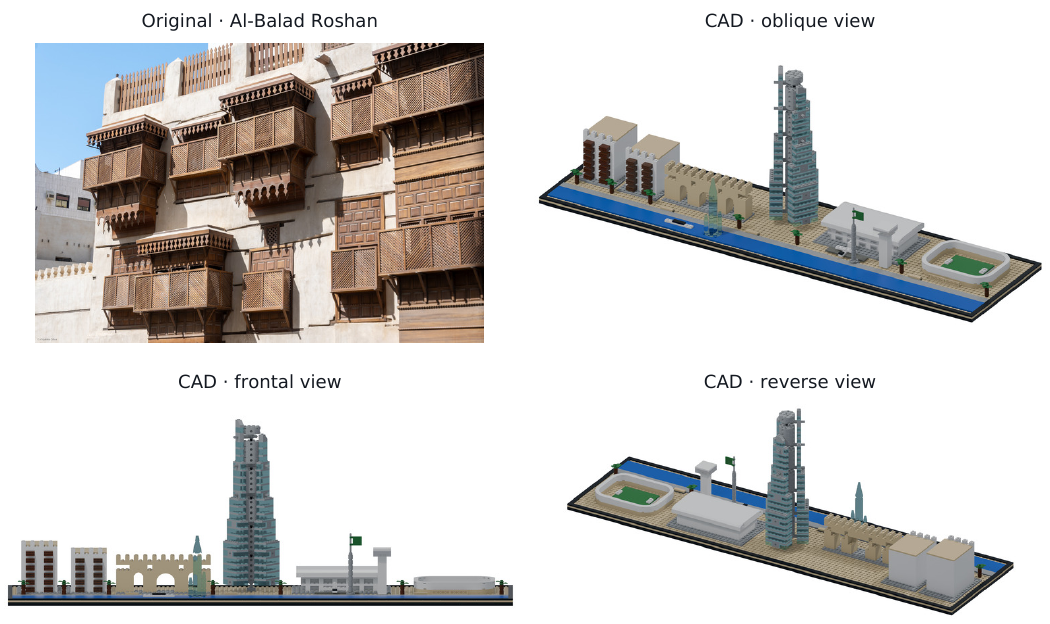}\end{center}
\noindent\emph{Architectural attribution:} \href{https://www.smithgill.com/work/jeddah\_tower/}{Adrian Smith + Gordon Gill Architecture} (Jeddah Tower only).\par

\noindent\textbf{Architecture, Abstraction and Limitations.} The Jeddah skyline combines Roshan houses and a city gate with the intended completed form of Jeddah Tower, the airport terminal and stadium. Side studs support actual projecting lattice bays, while standard three-way Technic connectors define the tower's 120-degree wings. The compressed composition is not a surveyed city view and does not imply that Jeddah Tower is complete.

\begingroup\raggedright\noindent\textbf{Construction.} SNOT Roshan bays with lattice fronts (catalogue principles 8, 16; parts 87087, 2412b). Forty-four side-stud bricks and 22 grille tiles form actual projecting bays. Three-wing 120-degree Technic core (parts 57585, 6538b, 4519). The connectors set the three-wing plan.\par\endgroup

\begingroup\footnotesize\noindent\textbf{Image Credits.} Photographs cropped for consistent framing. xiquinhosilva; \href{https://creativecommons.org/licenses/by/4.0}{CC BY 4.0}. \href{https://commons.wikimedia.org/wiki/File:Old\_Jeddah\_-\_55362178648.jpg}{Source 1}. CAD views: our agent-generated part assemblies. \par\endgroup

\noindent\textbf{Additional landmarks.} A trans-light-blue round-part stack abstracts King Fahd\textquotesingle s Fountain; a green flag marks the Jeddah Flagpole. The fountain is a static symbol rather than simulated water. The flag omits lettering. The mast is a former world record holder; Cairo has since exceeded it. BAS evaluates the Jeddah Tower region, not these landscape symbols.

\clearpage
\subsection*{Jeddah -- Fountain and Flagpole}
\begin{center}\includegraphics[width=\linewidth]{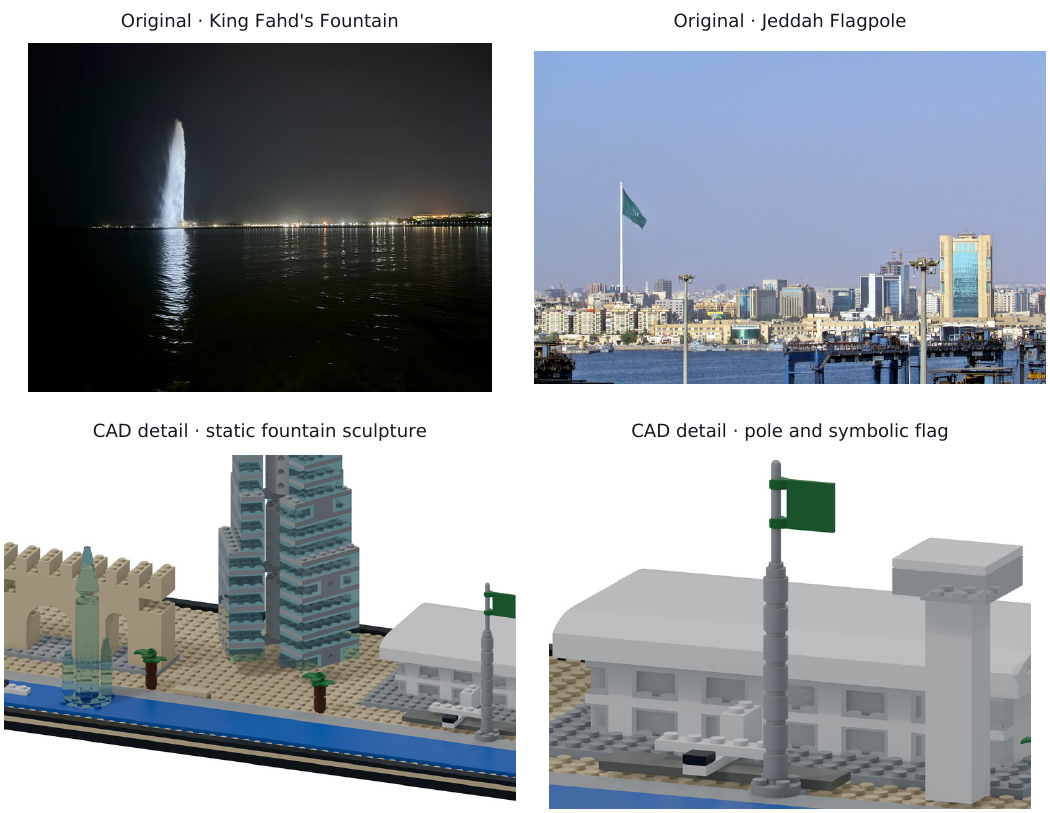}\end{center}
\noindent\textbf{Landmark construction.} Close views reveal the stacked transparent elements and the mast\textquotesingle s brick attachment. Positions, relative sizes, and distances from neighboring buildings are compressed for display; the model does not reproduce water dynamics or the flag\textquotesingle s inscription.

\begingroup\footnotesize\raggedright\noindent\textbf{Image credits.} Commons user Hokkii (username transliterated; see source); \href{https://creativecommons.org/publicdomain/zero/1.0/}{CC0}. \href{https://commons.wikimedia.org/wiki/File:King\_Fahd\%E2\%80\%99s\_Fountain\_2025.jpg}{Source}. Gregor Rom; \href{https://creativecommons.org/licenses/by-sa/4.0/}{CC BY-SA 4.0}. \href{https://commons.wikimedia.org/wiki/File:Jeddah\_Fahne.JPG}{Source}. Photographs shown in full. CAD details: our agent-generated native-part assembly.\par\endgroup

\clearpage
\subsection*{Jeddah Skyline -- Additional Reference Images}
\begin{center}\includegraphics[width=\linewidth]{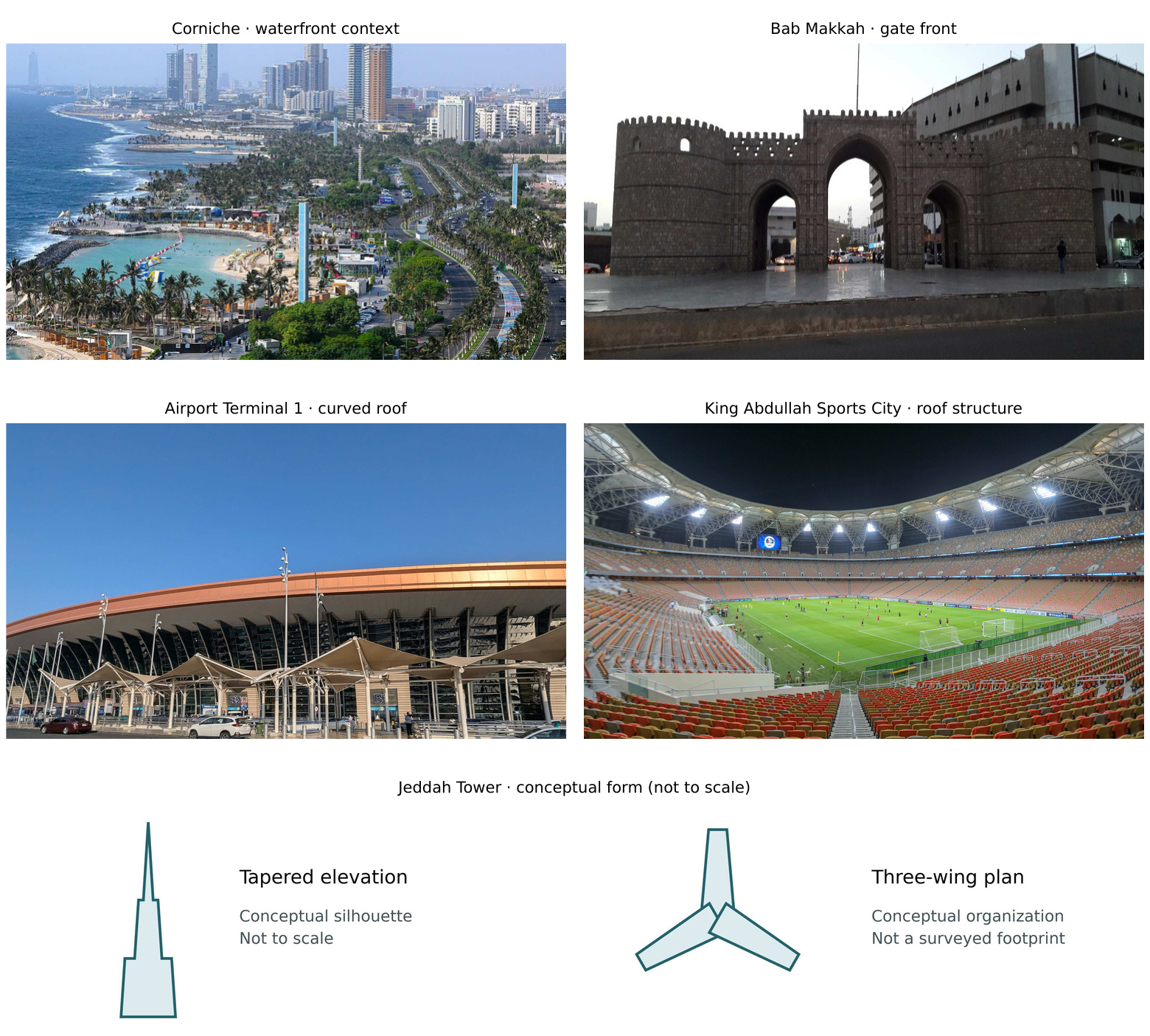}\end{center}
The waterfront, city gate, airport terminal and stadium provide distinct component references. The Jeddah Tower panel is an original schematic of the planned form, not a photograph of a completed building or a scale drawing.

\begingroup\footnotesize\noindent\textbf{Image Credits.} Photographs cropped for consistent framing. Saudi Press Agency (SPA); \href{https://creativecommons.org/licenses/by-sa/4.0}{CC BY-SA 4.0}. \href{https://commons.wikimedia.org/wiki/File:\%D8\%A7\%D9\%84\%D9\%88\%D8\%A7\%D8\%AC\%D9\%87\%D8\%A9\_\%D8\%A7\%D9\%84\%D8\%A8\%D8\%AD\%D8\%B1\%D9\%8A\%D8\%A9\_\%D9\%81\%D9\%8A\_\%D9\%85\%D8\%AF\%D9\%8A\%D9\%86\%D8\%A9\_\%D8\%AC\%D8\%AF\%D8\%A9\_\%D8\%BA\%D8\%B1\%D8\%A8\_\%D8\%A7\%D9\%84\%D8\%B3\%D8\%B9\%D9\%88\%D8\%AF\%D9\%8A\%D8\%A9\_(2025)\_(cropped).jpg}{Source 1}. Tahir mq; \href{https://creativecommons.org/licenses/by-sa/4.0}{CC BY-SA 4.0}. \href{https://commons.wikimedia.org/wiki/File:Bab\_Makkah\_7.jpg}{Source 2}. Tweenet; \href{https://creativecommons.org/licenses/by-sa/4.0}{CC BY-SA 4.0}. \href{https://commons.wikimedia.org/wiki/File:JED-Outside-Terminal1.jpg}{Source 3}. saudipics; \href{https://creativecommons.org/licenses/by-sa/4.0}{CC BY-SA 4.0}. \href{https://commons.wikimedia.org/wiki/File:Jawhara\_Stadium.jpg}{Source 4}. Authors; Original analytical diagram. \href{https://smithgill.com/work/jeddah\_tower/}{Source 5}. \par\endgroup

\clearpage
\subsection*{92. KAUST · Science Skyline}\label{model:27}
\noindent\textbf{1\,429 parts.} 80.0 $\times$ 24.0 $\times$ 27.9 cm (W $\times$ D $\times$ H).
\begin{center}\includegraphics[width=\linewidth]{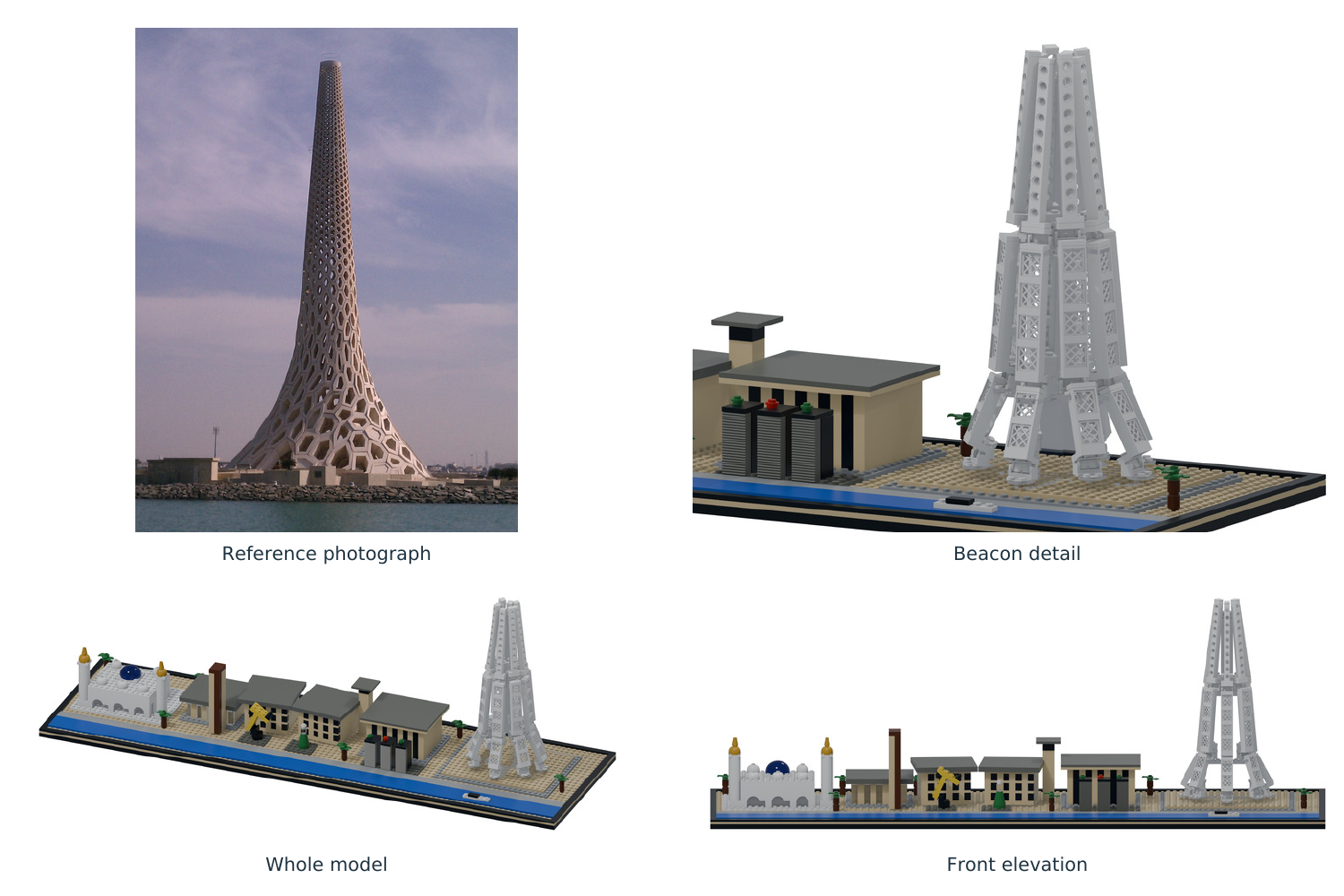}\end{center}
\noindent\emph{Architectural attribution:} \href{https://www.hok.com/projects/view/king-abdullah-university-of-science-and-technology-2/}{HOK} (academic campus); \href{https://www.uapcompany.com/projects/al-fanar-beacon}{Daniel Tobin / UAP} (Beacon design).\par

\noindent\textbf{Architecture and abstraction.} Campus buildings, the mosque and laboratory blocks share a shoreline composition with the Beacon and enlarged scientific symbols. The Beacon has a splayed porous foot, a much narrower upper body and an open truncated crown.

\noindent\textbf{Reference inputs.} Multiple campus and Beacon photographs inform the relative widths of the base, shaft and crown. Scientific motifs such as the robot arm, flask and servers are deliberate semantic enlargements.

\noindent\textbf{Construction.} Window frames with diamond lattice panes form the porous foot. Perforated Technic bricks articulate the upper shell, with half-stud jumpers aligning the facets. Turntables and hinge bearings set their inward inclinations, while a transparent radial support and central spine connect the differently oriented panels.

\noindent\textbf{Limits and checks.} The Beacon uses a stepped faceted lattice rather than reproducing every opening in its irregular screen. Its taper and relative height are interpreted within the compressed skyline. BAS annotations concern the laboratory blocks, not the Beacon. Native identifiers, rigid transforms and export counts were checked. Digital checks do not substitute for a physical load test.

\clearpage
\subsection*{KAUST: Campus References}
\begin{center}\includegraphics[width=\linewidth]{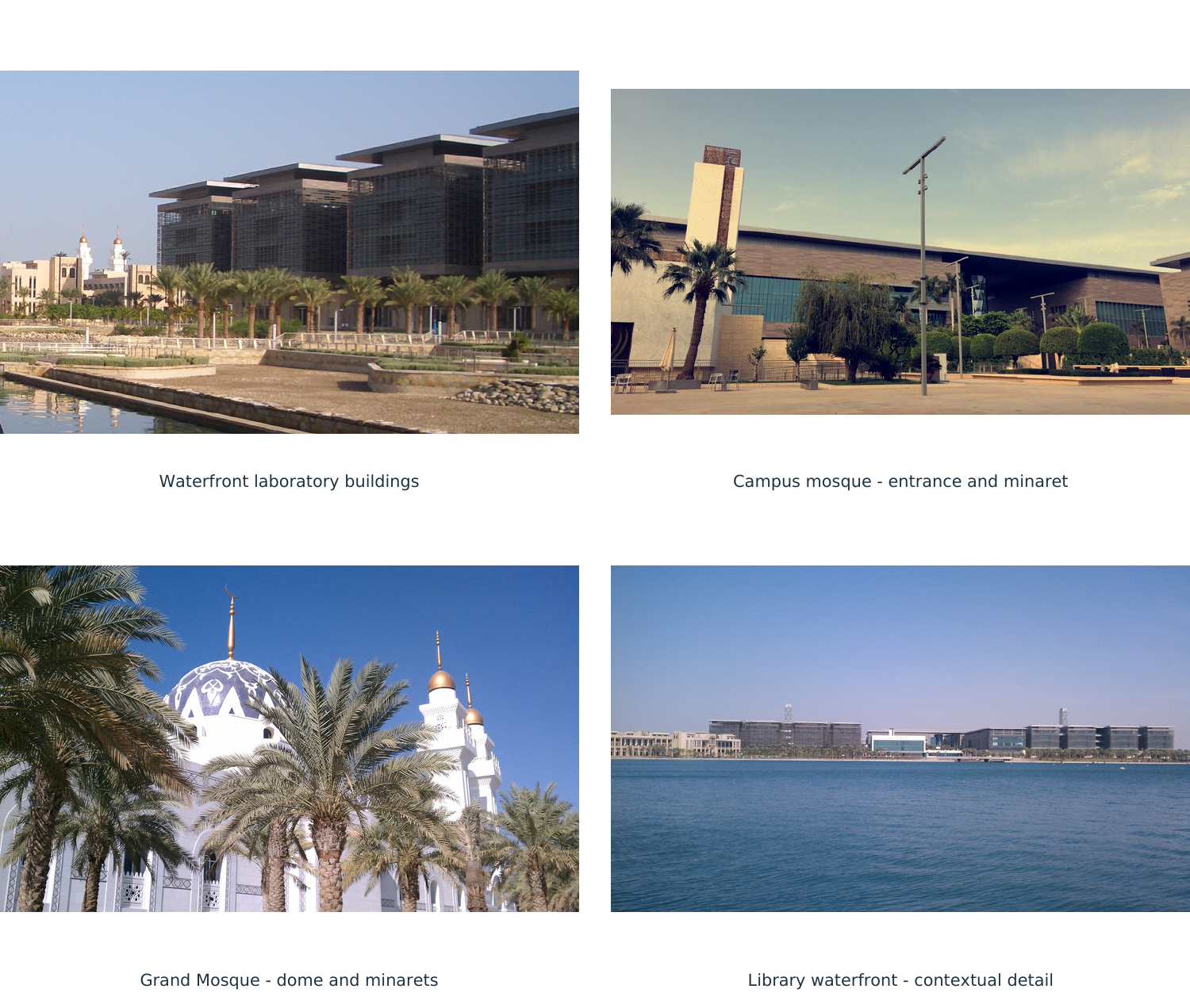}\end{center}
The campus photographs document the waterfront laboratories, mosque and library context represented alongside the Beacon. The composition combines distinct views and selectively enlarged scientific motifs.

\begingroup\footnotesize\raggedright\noindent\textbf{Image credits.} Arbitrarily0; \href{https://creativecommons.org/licenses/by-sa/3.0}{CC BY-SA 3.0}; \href{https://commons.wikimedia.org/wiki/File:KAUST\_beacon.jpg}{source}. A. T. Service; \href{https://creativecommons.org/licenses/by-sa/3.0}{CC BY-SA 3.0}; \href{https://commons.wikimedia.org/wiki/File:KAUST\_laboratory\_buildings\_and\_town\_mosque.jpg}{source}. Mohammed Alwelyee; \href{https://creativecommons.org/licenses/by-sa/4.0}{CC BY-SA 4.0}; \href{https://commons.wikimedia.org/wiki/File:KAUST\%27s\_campus\_with\_the\_mosque\_appearing\_on\_the\_left.jpg}{source}. Arbitrarily0; \href{https://creativecommons.org/licenses/by-sa/3.0}{CC BY-SA 3.0}; \href{https://commons.wikimedia.org/wiki/File:King\_Abdullah\_Grand\_Mosque\_1.jpg}{source}. Arbitrarily0; \href{https://creativecommons.org/licenses/by-sa/3.0}{CC BY-SA 3.0}; \href{https://commons.wikimedia.org/wiki/File:KAUST\_campus\_2013.jpg}{source}. The Beacon photograph is cropped to emphasize the tower; campus photographs are proportionally resized. Rendered views use the displayed native assembly.\par\endgroup

\clearpage
\subsection*{93. KAUST Campus · Horseshoe}\label{model:28}
\noindent\textbf{3\,059 Parts.} 64.00 $\times$ 51.20 $\times$ 4.64 cm (W $\times$ D $\times$ H).

\begin{center}\includegraphics[width=\linewidth]{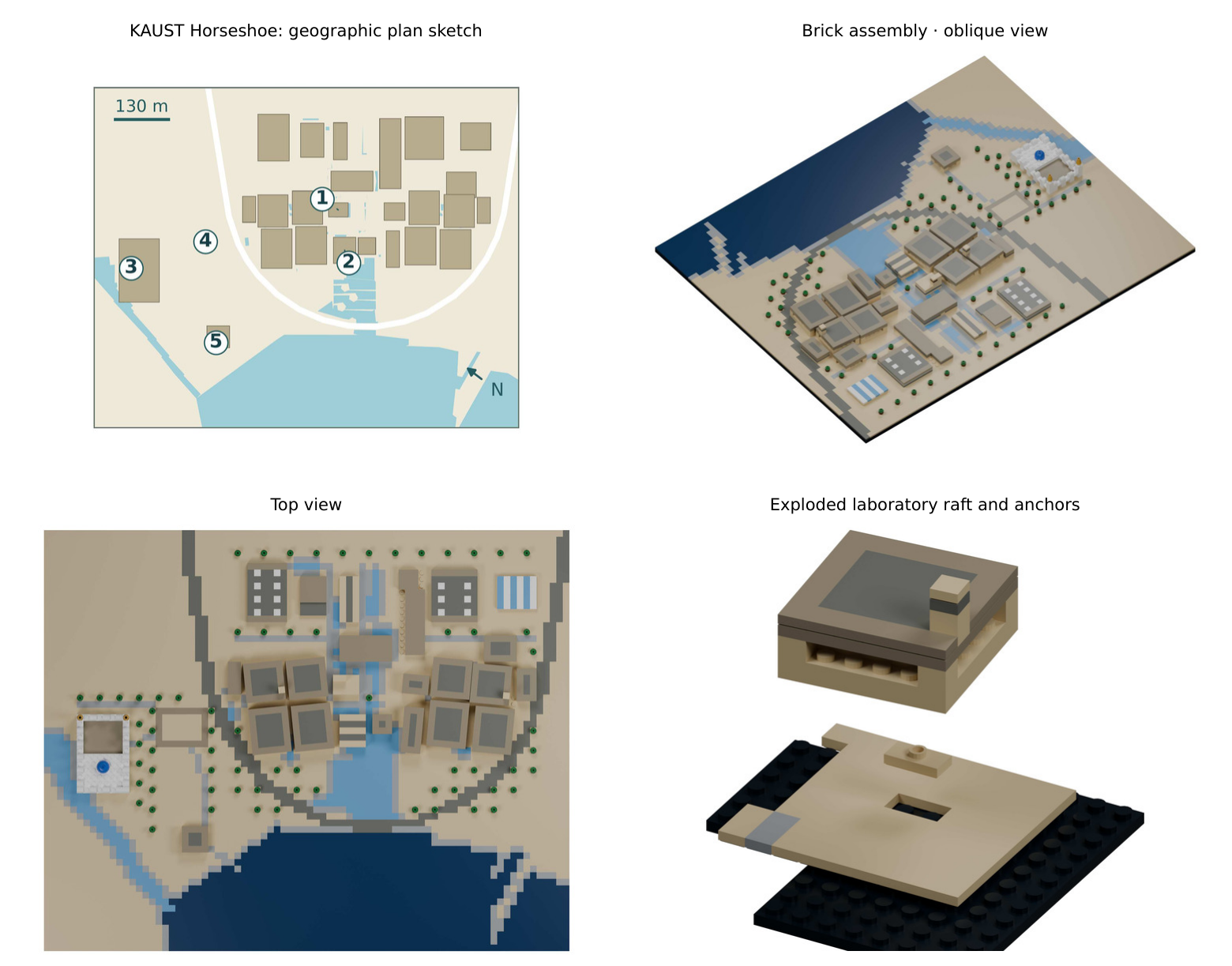}\end{center}
\noindent\emph{Architectural attribution:} \href{https://www.hok.com/projects/view/king-abdullah-university-of-science-and-technology-2/}{HOK} (academic campus).\par

\noindent\textbf{Exploded connection detail.} The separated laboratory raft and anchor pieces illustrate the offset connection; this panel is an explanatory subassembly, not the assembled campus.\par

\noindent\textbf{Plan Marker Legend.} 1 Campus Mosque; 2 KAUST Library; 3 Grand Mosque; 4 Discovery Square; 5 Harbor Library. Numbers identify places in the schematic plan, not image numbers.\par

\noindent The north arrow and scale apply to the schematic map, not the CAD view. Photographs of these buildings appear with the KAUST science skyline (model~92, p.~\pageref{model:27}).\par

\noindent\textbf{Architecture, Abstraction and Limitations.} The KAUST Horseshoe is interpreted as a spatial campus composition of laboratory groups, library, water and mosques. Ten laboratory rafts sit on single studs above rotated two-layer platforms oriented according to the site plan. Rotation angles are not positively locked, and continuous connections between the shade-roof modules remain unresolved.

\begingroup\raggedright\noindent\textbf{Construction.} Laboratory rafts on single studs (part 3794b). A freely chosen rotation angle without positive locking.\par\endgroup

\begingroup\footnotesize\noindent\textbf{Image Credits.} Authors; geographic facts: KAUST GIS; Original analytical diagram. \href{https://gis.kaust.edu.sa/server/rest/services/2025Jan/BASEMAP\_20437/MapServer}{Source 1}. CAD views: our agent-generated part assemblies. \par\endgroup

\clearpage
\subsection*{94. AlUla - Hegra, Maraya and Elephant Rock}\label{model:65}
\noindent\textbf{7\,090 Parts.} Complete native assembly, including landscape and supports.
\begin{center}\includegraphics[width=\linewidth]{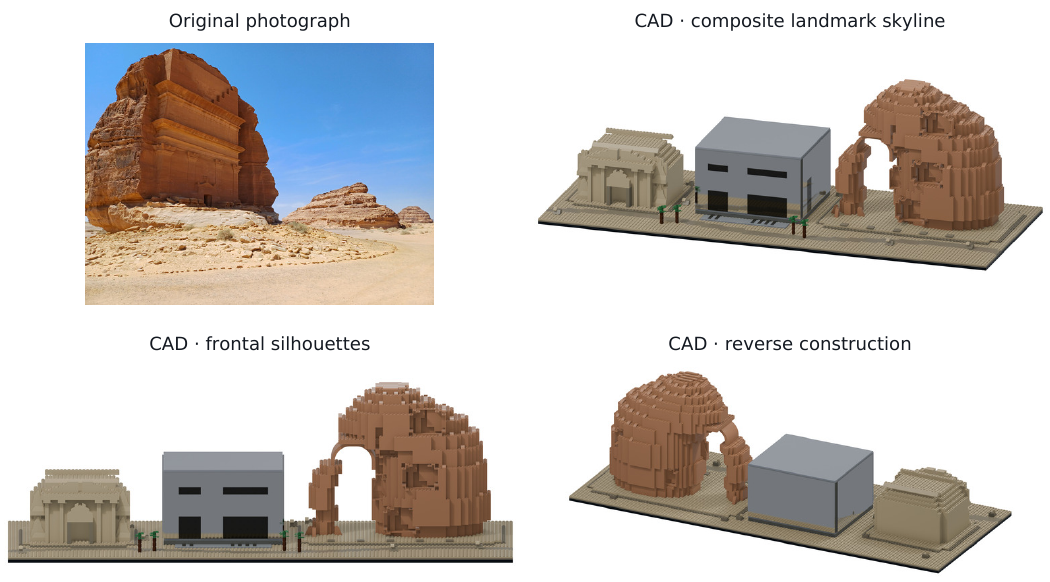}\end{center}
\noindent\emph{Architectural attribution:} \href{https://www.gioforma.com/progetti/maraya-concert-hall/}{Giò Forma and Black Engineering}: Maraya; the tomb and natural rock are separate landmarks.\par

\noindent\textbf{Architecture and construction.} The composition juxtaposes the stepped Hegra tomb facade, the rectilinear mirrored Maraya hall and a dominant Elephant Rock. The rock uses rounded masonry cross-sections, outward-facing sculpted rock elements and varied supported caps around an open arch and narrower trunk. Native metallic tiles represent the Maraya envelope, with darker entrance and window bands. Heights above local terrain coordinate the landmarks: Elephant Rock is approximately 2.40 times the tomb facade and 1.98 times Maraya, consistent with the selected reference heights.

\noindent\textbf{Abstraction and limitations.} This is a curated skyline of separate places, not their actual geographical arrangement. Height relations are coordinated, while footprints, distances, natural erosion and the exact rock silhouette remain simplified. Maraya uses metallic brick surfaces rather than literal mirrors or photographic textures. The large rock needs a physical structural and handling review; digital native geometry and local support checks alone do not establish its load capacity.

\noindent Architectural references: \href{https://www.experiencealula.com/en/places-to-go/elephant-rock}{Elephant Rock}, \href{https://www.gapprogetti.eu/progetti/maraya-concert-hall-al-ula/}{Maraya project}.

\begingroup\footnotesize\raggedright\noindent\textbf{Image credits.} Radosław Botev / Fundacja Nomos; \href{https://creativecommons.org/licenses/by/3.0/pl/}{CC BY 3.0 Poland}. \href{https://commons.wikimedia.org/wiki/File:Qasr\_al-Farid.jpg}{Source}. Photograph shown in full. CAD views: our agent-generated native-part assembly. Different views need not share a display scale.\par\endgroup

\clearpage
\subsection*{AlUla -- Maraya and Elephant Rock (continued)}
\begin{center}\includegraphics[width=\linewidth]{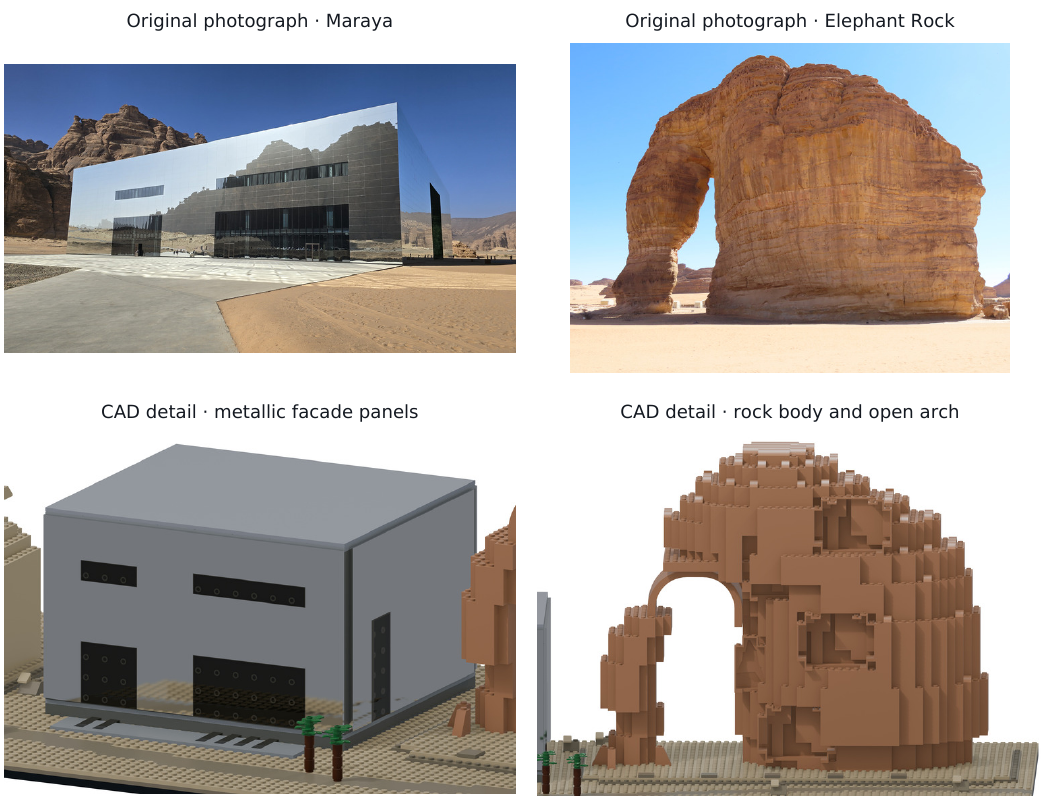}\end{center}
\noindent\textbf{Additional skyline references.} Maraya contrasts a precise rectangular envelope with the surrounding sandstone. Native metallic tiles on side-stud connections represent its mirrored facade; no photographic texture is mapped onto the model. Elephant Rock combines a broad rounded body, sculpted rock elements, a narrower trunk and a real arch opening. Heights above their local terrain are coordinated: Elephant Rock is about 2.40 times the Hegra tomb facade and 1.98 times Maraya, close to the reference ratios of 52/22 and 52/26. These relations do not imply a common surveyed ground plan: the three distant sites are juxtaposed in one skyline. Erosion, individual facade joints and entrances remain abstracted. Both detail views use the same complete 7,090-part native assembly.

\begingroup\footnotesize\raggedright\noindent\textbf{Image credits.} Z thomas; \href{https://creativecommons.org/licenses/by/4.0/}{CC BY 4.0}. \href{https://commons.wikimedia.org/wiki/File:Maraya\_Concert\_Hall\_20260130\_1.jpg}{Source}. Uhooep; \href{https://creativecommons.org/licenses/by-sa/4.0/}{CC BY-SA 4.0}. \href{https://commons.wikimedia.org/wiki/File:Elephant\_rock,\_Al-\%27Ula.jpg}{Source}. Photographs shown in full. CAD details show the complete assembly with camera framing only; no geometry is hidden.\par\endgroup

\clearpage
\subsection*{95. Great Wall of China, Mountain Watchtowers}\label{model:93}
\noindent\textbf{4\,243 parts.} 64.0 $\times$ 38.4 $\times$ 13.8 cm (W $\times$ D $\times$ H). Ming-period mountain fortifications; interpretive scene

\begin{center}\includegraphics[width=\linewidth]{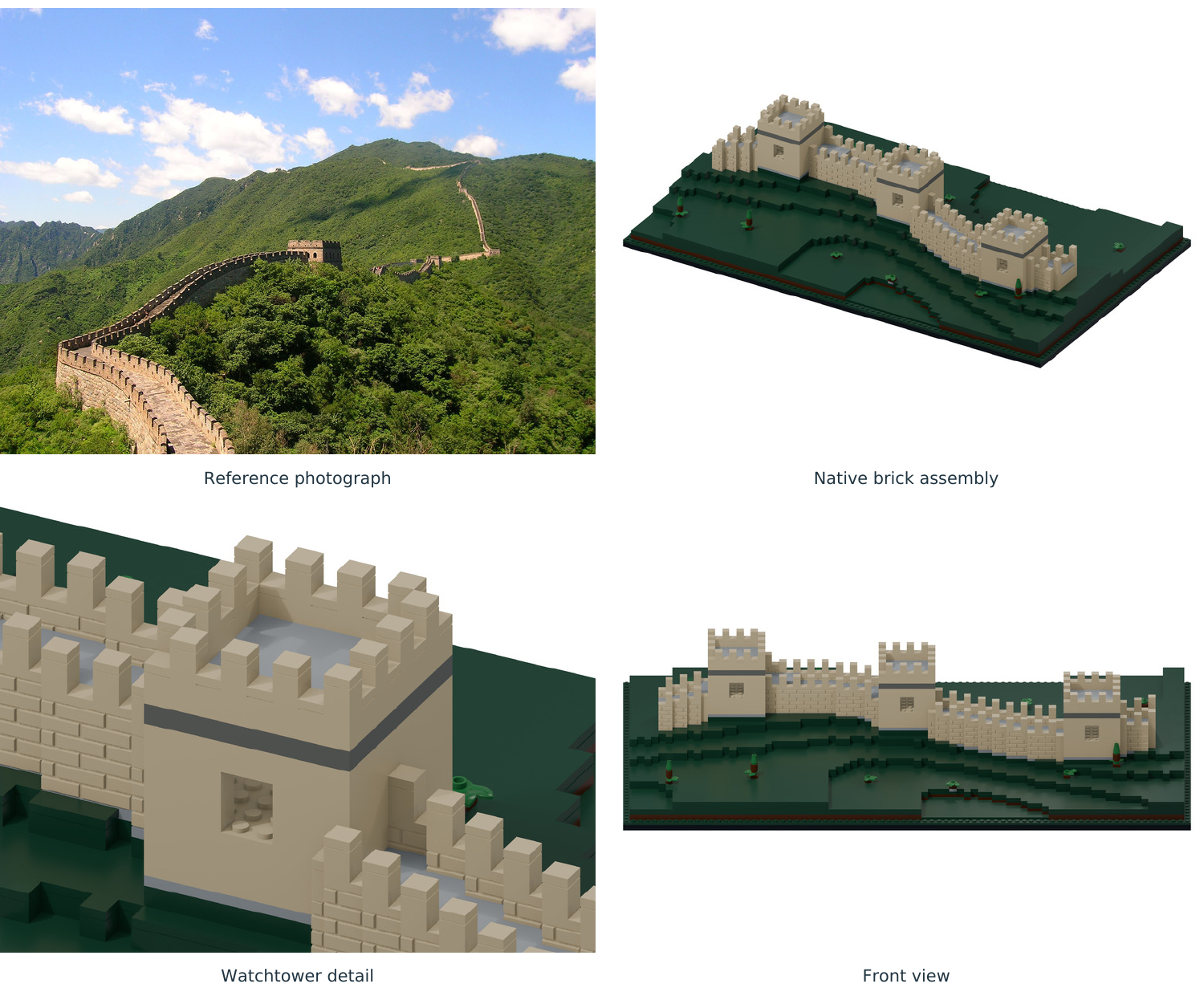}\end{center}
\noindent\textbf{Architecture and abstraction.} Winding stepped wall follows a mountain ridge. Three crenellated watchtowers with hollow rooms and visible openings. Pale masonry contrasts with a layered green landscape.

\noindent\textbf{Construction.} A bonded native masonry ribbon follows a stud-grid curve and changing elevation. Large plate/brick terrain shell with sparse webs. Native 1x2 masonry-textured bricks, one-stud battlements and small leaf elements carry fine-scale cues.

\noindent\textbf{Reference inputs.} UNESCO documentation provides the fortification context, while licensed Mutianyu photographs inform the watchtower, parapet and ridge motifs. The scene combines these recurring features rather than reconstructing a surveyed chain of towers. \href{https://whc.unesco.org/en/list/438}{Source 1}. 

\noindent\textbf{Limitations.} The composition is inspired by mountain sections such as Mutianyu; it is not a measured reconstruction of one exact chain of towers. The curving plan and ridge are quantized to the stud and plate grid. Physical stability and decorative attachment details require prototype testing.

\begingroup\footnotesize\raggedright\noindent\textbf{Image credit.} Velatrix; \href{http://creativecommons.org/publicdomain/zero/1.0/deed.en}{CC0}. \href{https://commons.wikimedia.org/wiki/File:Great\_Wall\_of\_China\_July\_2006.JPG}{Photograph source}. Proportional resizing; no scene alteration. CAD panels show native part geometry.\par\endgroup

\clearpage
\subsection*{96. Mosi-oa-Tunya / Victoria Falls}\label{model:90}
\noindent\textbf{6\,141 parts.} 64.3 $\times$ 51.2 $\times$ 17.8 cm (W $\times$ D $\times$ H).
\begin{center}\includegraphics[width=\linewidth]{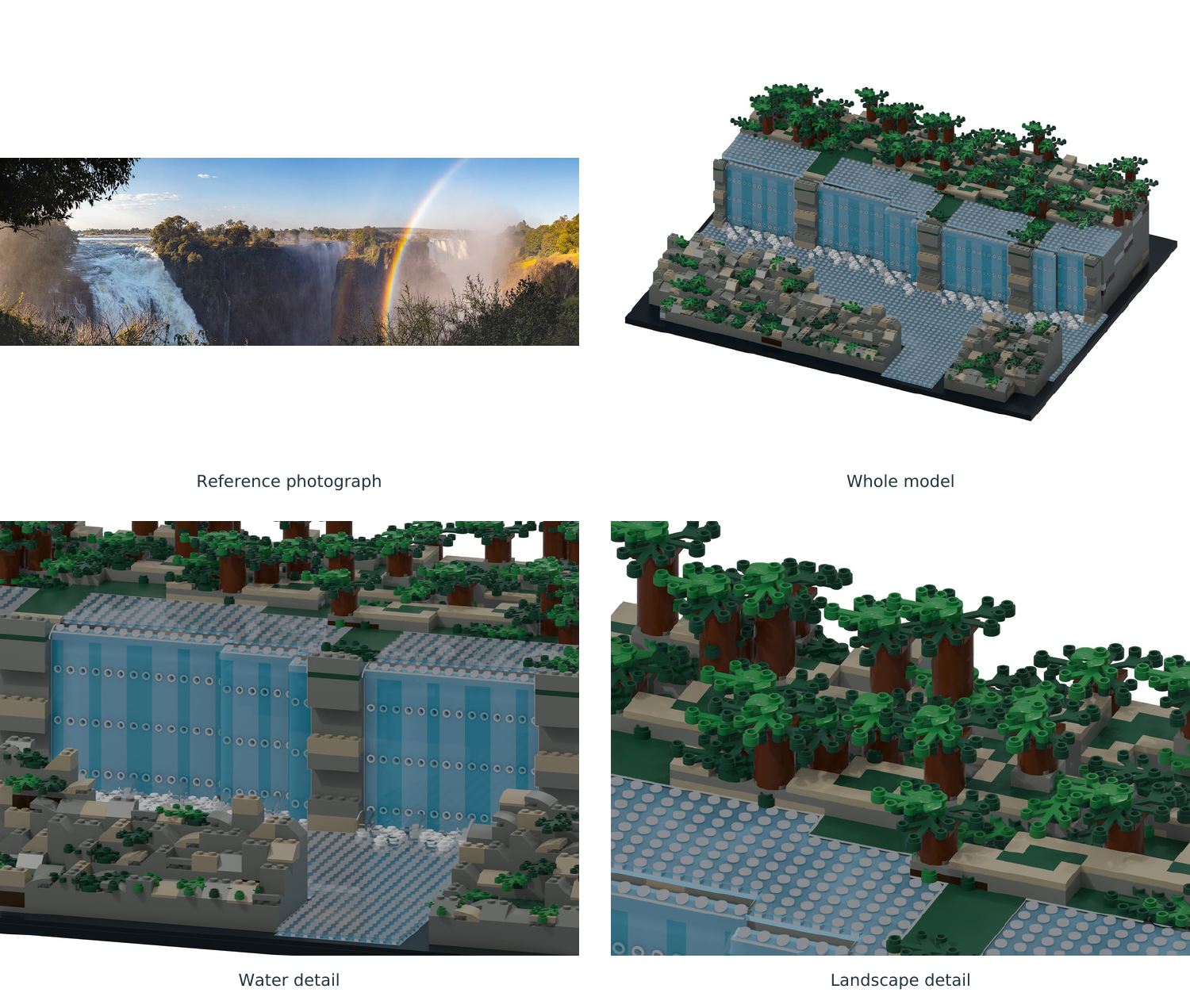}\end{center}
\noindent\textbf{Architecture and abstraction.} The wide upstream river breaks over a basalt lip into a narrow, deep gorge. Interrupted sheets of transparent water, a pale mist zone, planted ledges and an uneven cliff skyline distinguish the falls from a simple blue wall.

\noindent\textbf{Reference inputs.} UNESCO descriptions and photographs from several viewpoints guide the relationship of river, precipice, gorge and vegetation. The model is a compositional landscape miniature rather than a geographic survey.

\noindent\textbf{Construction.} Clear and transparent-blue native SNOT tiles on light-blue side-stud support columns form continuous water ribbons; curved clear slopes turn the lip. Hollow interlocked cliff skins with transverse support webs and periodic full bonding plates. Native slopes at irregular ledges, tiled water and overlapped stud-connected leaf canopies.

\noindent\textbf{Limits and checks.} The falls and gorge are compressed in depth and selectively widened for visibility. Transparent elements symbolize flowing water and mist; they do not simulate fluid motion. Individual cascades and vegetation are deliberately stylized. Native identifiers, rigid transforms and export counts were checked. Digital checks do not substitute for a physical load test.

\begingroup\footnotesize\raggedright\noindent\textbf{Image credits.} Diego Delso; \href{https://creativecommons.org/licenses/by-sa/4.0}{CC BY-SA 4.0}; \href{https://commons.wikimedia.org/wiki/File:Cataratas\_Victoria,\_Zambia-Zimbabue,\_2018-07-27,\_DD\_30-34\_PAN.jpg}{source}. Photographs resized proportionally. Rendered views use the displayed native assembly.\par\endgroup

\clearpage
\subsection*{97. Amboseli National Park}\label{model:91}
\noindent\textbf{2\,281 parts.} 51.2 $\times$ 38.4 $\times$ 9.3 cm (W $\times$ D $\times$ H).
\begin{center}\includegraphics[width=\linewidth]{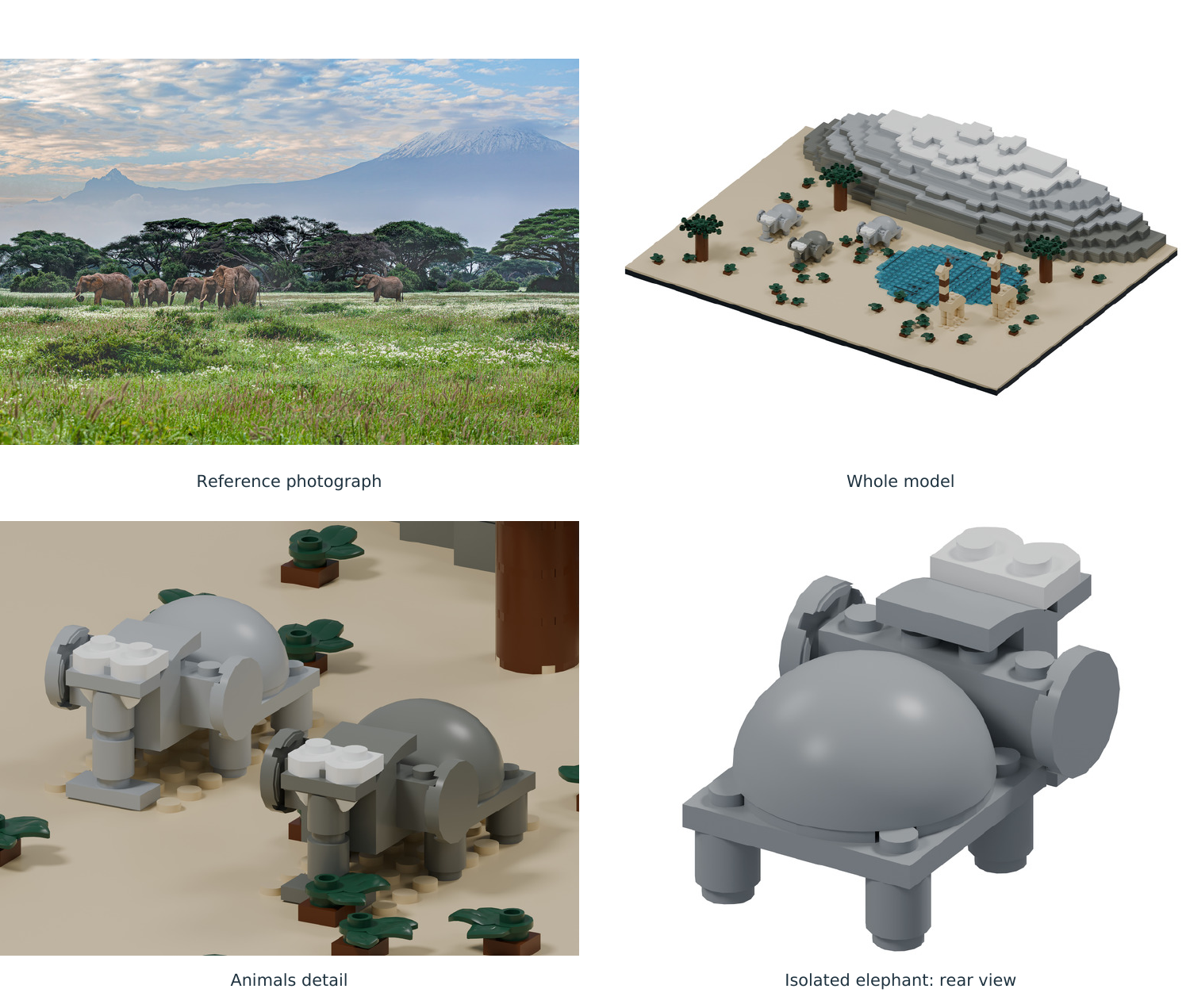}\end{center}
\noindent\textbf{Architecture and abstraction.} Elephants and giraffes occupy a savanna and wetland scene beneath umbrella acacias, with Kilimanjaro represented as a distant backdrop. The elephants have balanced left and right body parts, a continuous curved back and a closed hindquarter.

\noindent\textbf{Reference inputs.} Kenya Wildlife Service descriptions and a licensed Amboseli photograph establish the wetland, acacias and characteristic wildlife. Kilimanjaro is shown as a distant mountain across the border in Tanzania.

\noindent\textbf{Construction.} Smooth native dome elements enclose the elephant bodies without exposed roof cavities. Four paired round legs, centered jumpers and matched side-stud ear attachments establish bilateral symmetry. The scene retains native leaf canopies, tiled savanna and a forced-perspective mountain relief.

\noindent\textbf{Limits and checks.} The animals are stylized silhouettes, not anatomical reconstructions. Landscape distances and the relative scales of animals, trees and mountain are compressed. Native identifiers, rigid transforms and export counts were checked. Digital checks do not substitute for a physical load test.

\begingroup\footnotesize\raggedright\noindent\textbf{Image credits.} Ninaras; \href{https://creativecommons.org/licenses/by/4.0}{CC BY 4.0}; \href{https://commons.wikimedia.org/wiki/File:Amboseli\_National\_Park\_and\_Mt.\_Kilimanjaro.jpg}{source}. Photographs resized proportionally. Rendered views use the displayed native assembly.\par\endgroup

\clearpage
\subsection*{98. Nennig · Lion Mosaic}\label{model:45}
\noindent\textbf{6\,943 Parts.} 64.00 $\times$ 64.00 $\times$ 2.24 cm (W $\times$ D $\times$ H).

\begin{center}\includegraphics[width=\linewidth]{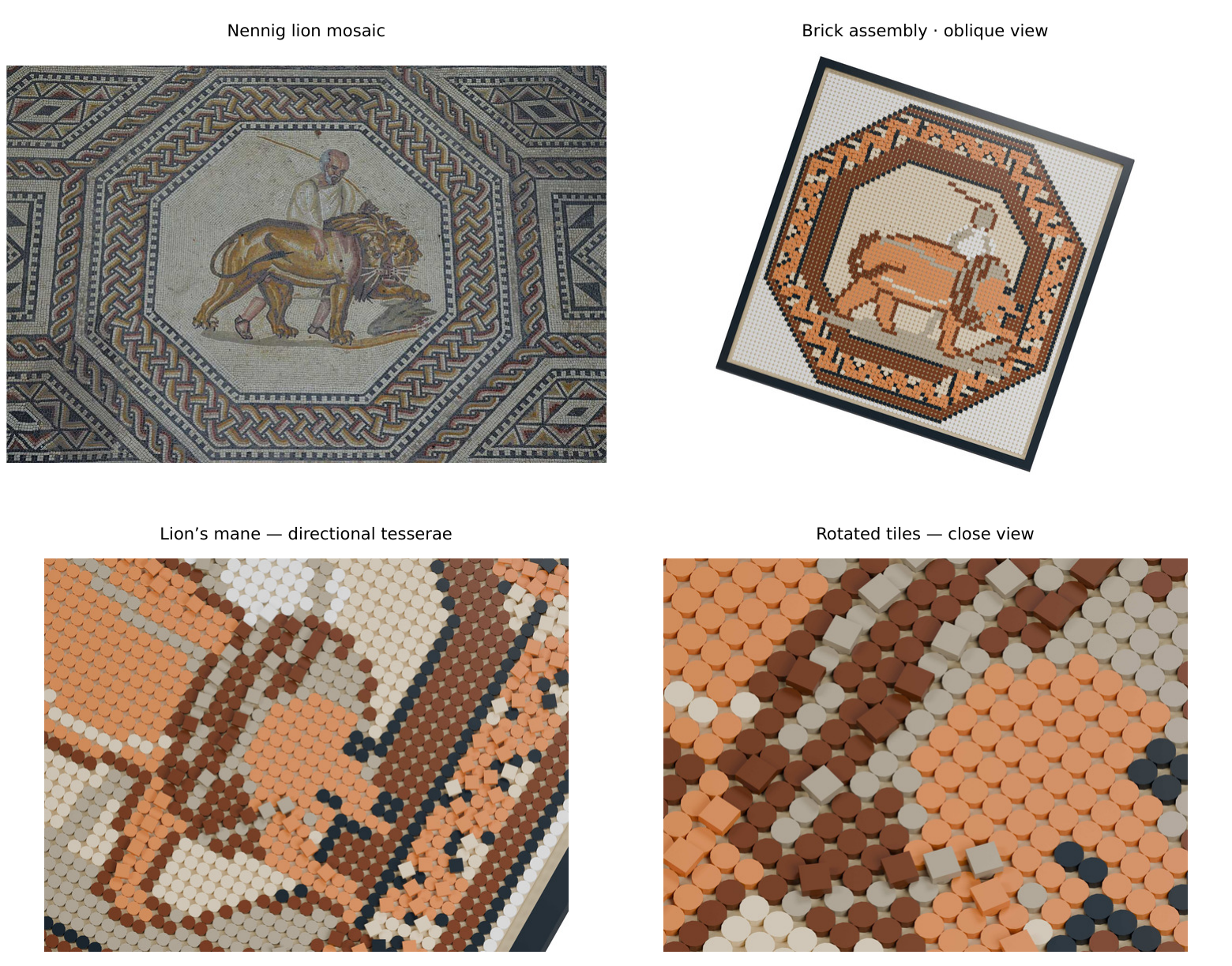}\end{center}
\noindent\textbf{Architecture, Abstraction and Limitations.} The Nennig lion mosaic is an architectural material and ornament study. Round background tesserae and square tiles individually rotated on round plates follow the mane, tail and braided border. Raised contour pieces produce a relief rather than the flat ancient floor; this is not a functional model.

\begingroup\raggedright\noindent\textbf{Construction.} Rotated tesserae on single studs (catalogue principle 4; parts 6141, 3070b). Three hundred and fifty-two round plates and 352 square tiles create a relief rather than a flat floor.\par\endgroup

\noindent1. Lion Mane -- Oriented Tesserae. Tight view of the mane: raised square tiles follow its contours over a field of round tesserae.

\noindent2. Rotated Tiles -- Close Detail. Detail of the rotated 1\(\times\)1 square tiles on round studs; the height offset from the round background remains visible.

\begingroup\footnotesize\noindent\textbf{Image Credits.} Carole Raddato from FRANKFURT, Germany; \href{https://creativecommons.org/licenses/by-sa/2.0}{CC BY-SA 2.0}. \href{https://commons.wikimedia.org/wiki/File:Medallion\_depicting\_a\_resentful\_lion\_being\_led\_away\_by\_his\_aged\_keeper,\_the\_gladiator\_mosaic\_at\_the\_Roman\_villa\_in\_Nennig,\_Germany\_(9291685628).jpg}{Source 1}. CAD views: our agent-generated part assemblies. \par\endgroup

\clearpage
\subsection*{99. Le Corbusier · LC4 Chaise Longue}\label{model:44}
\noindent\textbf{109 Parts.} 15.62 $\times$ 8.00 $\times$ 9.61 cm (W $\times$ D $\times$ H).

\begin{center}\includegraphics[width=\linewidth]{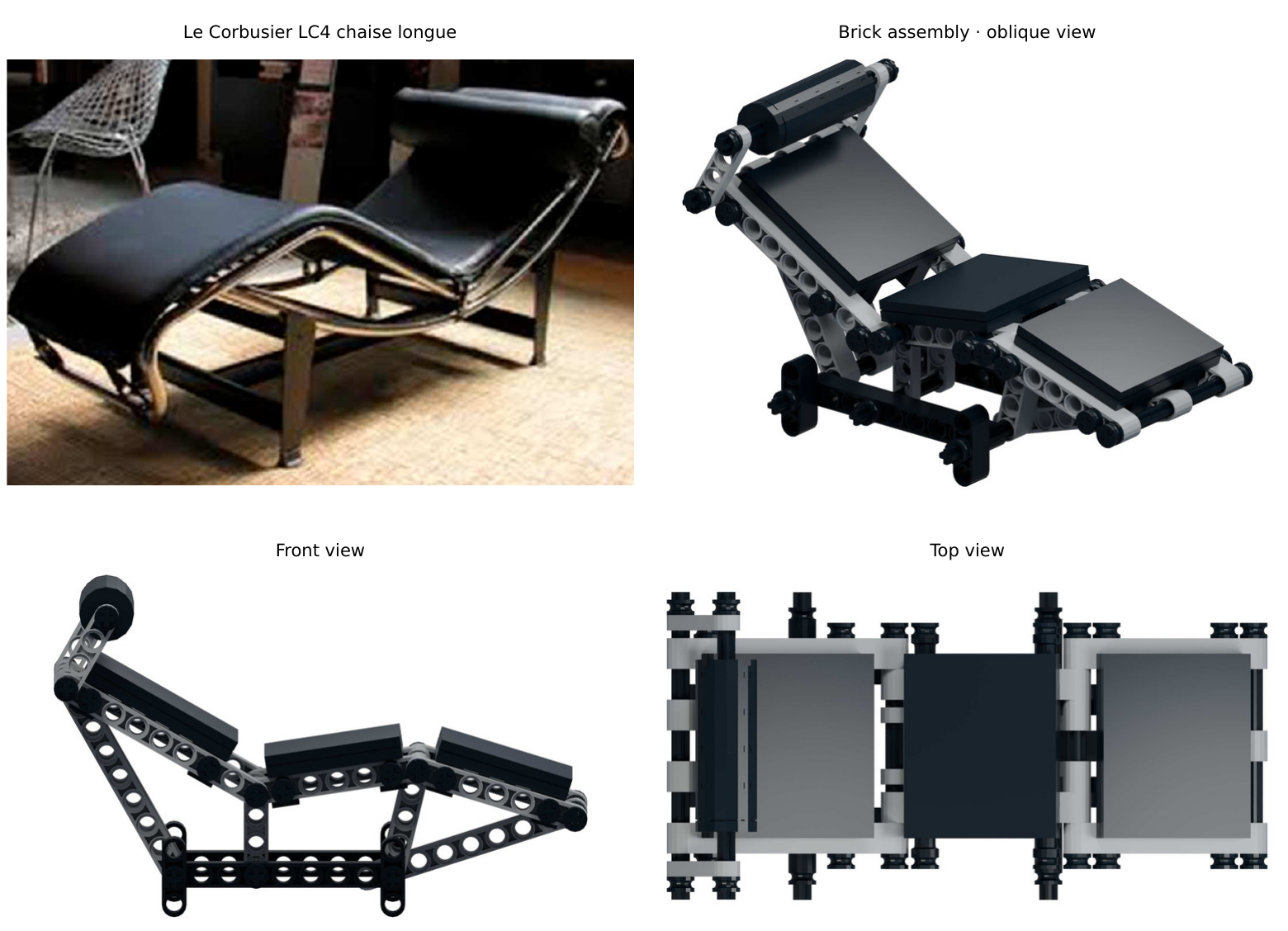}\end{center}
\noindent\emph{Architectural attribution:} \href{https://www.cassina.com/gb/en/products/lc4-durable.html}{Le Corbusier, Pierre Jeanneret and Charlotte Perriand} (furniture design).\par

\noindent\textbf{Architecture, Abstraction and Limitations.} The LC4 chaise longue is a Modernist furniture and form study related to architecture. Technic triangles, shared transverse axles and a cylindrical headrest translate the tubular frame and segmented upholstery. The position is fixed and the original sliding adjustment is omitted; this example is not presented as a general functional study.

\begingroup\raggedright\noindent\textbf{Construction.} Technic frame and shared transverse axles (parts 32524, 32316, 3707, 3737). The seat frame rests in a fixed position.\par\endgroup

\begingroup\footnotesize\noindent\textbf{Image Credits.} Vivienda-mansión la roche; \href{https://creativecommons.org/licenses/by-sa/3.0}{CC BY-SA 3.0}. \href{https://commons.wikimedia.org/wiki/File:LC4,\_chaise\_longue.png}{Source 1}. CAD views: our agent-generated part assemblies. \par\endgroup

\clearpage
\subsection*{100. Escher-Inspired Relativity Courtyard}\label{model:66}
\noindent\textbf{1\,756 Parts.} Complete native assembly, including landscape and supports.
\begin{center}\includegraphics[width=\linewidth]{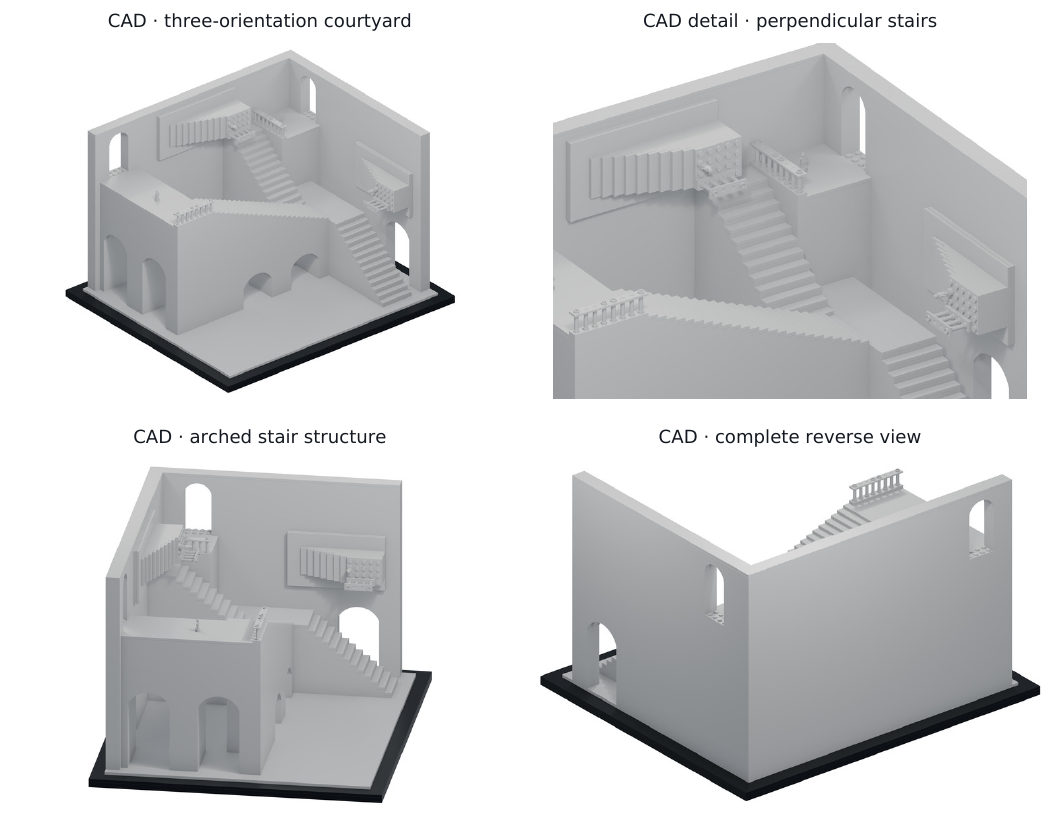}\end{center}
\noindent\textbf{Architecture and construction.} A white architectural courtyard on a black tiled plinth interprets Escher-like conflicting local up directions. A long tiled stair crosses real arch openings, turns through a low landing and returns to an upper gallery. Two additional stairs are mounted on perpendicular walls with paired rows of native side-stud bricks. Open balustrades, tall arched doors and small white figures make three orthogonal orientation systems legible. Every view retains the same full native assembly.

\noindent\textbf{Abstraction and limitations.} This is a sculptural interpretation inspired by \href{https://escherinhetpaleis.nl/en/about-escher/masterpieces/relativity}{Relativity}, not a reconstruction of a real building or an impossible closed ascending staircase. The unusual walking directions are suggested by the orientation of stairs and figures, while the construction itself remains ordinary three-dimensional geometry. The two mounting rows on each wall locate the rigid side assemblies; their clutch strength, handling and transport stability still require a physical build.

\begingroup\footnotesize\raggedright\noindent\textbf{Image credits.} CAD views: our agent-generated native-part assembly. No Escher artwork is reproduced.\par\endgroup